\documentclass[twoside,11pt]{article}

\usepackage[preprint]{jmlr2e}
\newif\ifarxiv \arxivtrue
\usepackage{amsmath,amssymb,amsfonts,mathrsfs}
\usepackage{mathtools}
\usepackage{bm}
\usepackage{booktabs}
\usepackage{array}
\usepackage{multirow}
\usepackage{graphicx}
\usepackage{xcolor}
\usepackage{enumitem}

\newtheorem{assumption}[theorem]{Assumption}

\allowdisplaybreaks[2]
\newcommand{\E}{\mathbb{E}}
\newcommand{\Prob}{\mathbb{P}}
\newcommand{\Var}{\operatorname{Var}}
\newcommand{\Cov}{\operatorname{Cov}}
\newcommand{\tr}{\operatorname{tr}}
\newcommand{\diag}{\operatorname{diag}}
\newcommand{\R}{\mathbb{R}}
\newcommand{\T}{\top}
\newcommand{\norm}[1]{\lVert #1\rVert}
\newcommand{\abs}[1]{\lvert #1\rvert}
\newcommand{\opnorm}[1]{\lVert #1\rVert_{\mathrm{op}}}
\newcommand{\frob}[1]{\lVert #1\rVert_{F}}
\newcommand{\trnorm}[1]{\lVert #1\rVert_{\mathrm{tr}}}
\newcommand{\Lnorm}[2]{\lVert #1\rVert_{L^{#2}}}
\newcommand{\dtv}{d_{\mathrm{TV}}}
\newcommand{\Normal}{\mathcal{N}}
\newcommand{\ind}{\mathbf{1}}

\newcommand{\CV}{\mathrm{CV}}

\newcommand{\Errfold}{\mathrm{Err}_{\mathrm{fold}}}
\newcommand{\Errw}{\mathrm{Err}_{w}}
\newcommand{\ErrXY}{\mathrm{Err}_{XY}}
\newcommand{\Dinf}[1]{D_{#1}}
\newcommand{\infl}{\rho^{2}}

\newcommand{\betastar}{\beta_{\star}}
\newcommand{\betahat}{\widehat{\beta}}
\newcommand{\eps}{\varepsilon}
\newcommand{\aspect}{\kappa}
\newcommand{\sigen}{\alpha}

\newcommand{\dfone}{\mathrm{df}_{1}}
\newcommand{\dftwo}{\mathrm{df}_{2}}
\newcommand{\deltahat}{\widehat{\delta}}
\newcommand{\calK}{\mathcal{K}}
\newcommand{\crefined}{c_{\mathrm{ref}}}
\newcommand{\hlev}{\bar{h}}

\newcommand{\Un}{U_{n}}
\newcommand{\vn}{v_{n}}

\newcommand{\ltr}{\ell}
\newcommand{\prox}{\operatorname{prox}}
\newcommand{\Psic}{\Psi_{c}}
\newcommand{\aL}{a_{L}}
\newcommand{\calA}{\mathcal{A}}
\newcommand{\gap}{\mathrm{gap}}
\newcommand{\Cstar}{C_{\star}}
\newcommand{\df}{\mathrm{df}}
\newcommand{\clip}{\operatorname{clip}}

\newcommand{\vsig}{\varsigma}
\newcommand{\Ebar}{\overline{\E}}
\newcommand{\fsize}{f}

\makeatletter
\@ifundefined{ifarxiv}{\newif\ifarxiv \arxivfalse}{}
\makeatother
\newcommand{\OAone}{\ifarxiv Appendices~A to~E\else Online Appendix~1\fi}
\newcommand{\OAtwo}{\ifarxiv Appendix~F\else Online Appendix~2\fi}
\newcommand{\OAsec}[1]{\ifarxiv Appendix~\ref{#1}\else Online Appendix~1, Section~\ref{#1}\fi}
\newcommand{\OAtwosec}[1]{\ifarxiv Appendix~\ref{#1}\else Online Appendix~2, Section~\ref{#1}\fi}
\newcommand{\inOAone}{\ifarxiv\else\ of Online Appendix~1\fi}
\newcommand{\inOAtwo}{\ifarxiv\else\ of Online Appendix~2\fi}

\ShortHeadings{Variance of Cross-Validation: Exact Laws}{Pintelas}
\firstpageno{1}

\begin{document}

\title{The Variance of Cross-Validation in the Proportional Regime:\\ Exact Laws and Critical Learners}

\author{\name Emmanuel Pintelas \email e.pintelas@unipi.gr \\
       \addr Department of Statistics and Insurance Science\\
       University of Piraeus\\
       GR 18534 Piraeus, Greece}

\editor{}

\maketitle

\begin{abstract}%
The usual standard error of $K$-fold cross-validation treats the $n$ held-out losses as independent. They are
not: losses in different folds are coupled through shared training points. When the effective
number of parameters is proportional to $n$, this can change the variance at leading order. We compute the
change. For smooth convex losses and isotropic Gaussian designs the excess variance is a squared sensitivity times an
amplification factor, as in a subcritical branching process. For unpenalised absolute and quantile losses with Gaussian
data the process is critical: under squared evaluation the excess has a limit as $n\to\infty$ for each fixed $K$, and these
limits grow like $K^{1/3}$. Every learner obeys a sharp bound of order $K$. For ridge with a fixed penalty the
excess variance is $4R^{2}\delta(1-\delta)^{2}/(1-s\delta)^{3}$ up to $O(n^{-1/2})$, uniformly in $K$, also for non-Gaussian
designs; $R$ is the risk, $s=(K-2)/(K-1)$, and $\delta$ is an index estimated without labels. For Gaussian data we prove
a central limit theorem and asymptotic coverage of a corrected interval. In two pre-registered real-data studies the
correction removed most of the variance error, except for squared loss under heavy tails, but both failed their
coverage criterion.
\end{abstract}


\clearpage
\tableofcontents

\section{Introduction}\label{sec:intro}

Cross-validation is how most models are assessed and compared \citep{stone1974crossvalidatory,arlot2010survey}. The
estimate comes with an error bar, the standard deviation of the $n$ held-out losses divided by
$\sqrt{n}$, and decisions are taken on that bar, such as the one-standard-error rule for choosing a penalty
\citep{breiman1984classification,hastie2009elements} or a paired test between two models. The formula behind the bar assumes that the held-out losses are independent. They are not: two points in
different folds are each predicted by a model that was trained on the other point.

No unbiased estimator of the variance of $K$-fold
cross-validation exists \citep{bengio2004no}, and corrections have been proposed on heuristic grounds
\citep{nadeau2003inference}. It is also known when the problem disappears. If removing one training point changes a
held-out loss by much less than $n^{-1/2}$, the cross-validation error is asymptotically a sum of independent terms and the naive standard error is right \citep{bayle2020crossvalidation,austern2025asymptotics}.
What has been missing is the value of the effect when that stability fails; a concurrent preprint bounds its order
\citep{zou2026stability}. Stability can fail when the number of parameters is of the order of the sample size. For ridge
regression with noisy labels it fails when the \emph{effective} number of parameters is of that order.

This paper computes the effect. The starting point is an exact identity \citep{kumar2013near}: the covariance of two
held-out losses in different folds is the expectation of a product of two \emph{cross-influences}, the change in the held-out loss of each point when the other point joins the training set (Proposition~\ref{prop:identity}). We write
$\infl$ for the ratio of the true variance of the cross-validation error, around the average risk of the fold models,
to the variance that the naive formula assumes. The naive standard error is too small by the factor $\rho$. In survey
sampling a ratio like $\infl$ is called a design effect \citep{kish1965survey}.

\paragraph{Results.} The results are listed by importance; the paper presents them in the order of difficulty. Sections~\ref{sec:smooth} and~\ref{sec:critical} can be read directly after Section~\ref{sec:setting}.
\begin{enumerate}
\item \emph{A mechanism: amplification through shared points} (Section~\ref{sec:smooth}). Take an M-estimator with a
smooth convex loss, with or without a ridge penalty, and an isotropic Gaussian design. The missing part of the
variance is a squared sensitivity times an \emph{amplification factor} $1/(1-s\,\Gamma/\kappa)$, uniformly in the number
of folds $K$ (Theorems~\ref{thm:smooth} and~\ref{thm:smooth-unpen}). Here $\kappa$ is the number of parameters per training
point, $s=(K-2)/(K-1)$ is the fraction of training points that two fold models share, and $\Gamma$ measures how strongly a
shared point passes influence on. The factor is a geometric series, as in a subcritical branching process.
\item \emph{Losses without curvature are critical} (Section~\ref{sec:critical}). For losses without curvature, that is
piecewise-linear losses such as the absolute and quantile losses, this process is critical if there is no penalty. For least absolute deviations and quantile
regression, without intercept, with Gaussian design and noise, and for a smooth evaluation loss such as the square, we prove that $\infl$ has an explicit limit for every fixed $K$
(Theorem~\ref{thm:lad}); the absolute loss as evaluation loss is not covered. For the squared evaluation loss this limit grows like $(K-1)^{1/3}$ (Corollary~\ref{cor:lad-growth}).
A ridge penalty of size $\lambda$ stops the growth at a level of order $1/\lambda$, after a number of folds of order
$\lambda^{-3}$ (Theorem~\ref{thm:lad-ridge}). At leave-one-out we conjecture, with a derivation and numerical
evidence, that $\infl$ grows like $n^{1/3}$: the error of leave-one-out is then of order $n^{-1/3}$, and the naive
standard error is short by a factor of order $n^{1/6}$ (Conjecture~\ref{conj:lad-loo}).
\item \emph{What holds for every learner} (Section~\ref{sec:structure}). For any rule that ignores the order of its
training points, $\infl-1$ is a weighted sum of \emph{interaction orders}, the numbers of training points that act jointly on a
held-out loss (Theorem~\ref{thm:spectrum}). This gives a sharp bound of order $K$, attained by an explicit rule (Corollary~\ref{cor:universal}). With two folds and Gaussian
data, the limiting inflation of every regression rule that respects rotations and regression shifts, and has bounded moments,
depends on the rule only through its risk (Theorem~\ref{thm:twofold}).
\item \emph{Ridge regression: everything explicit} (Section~\ref{sec:ridge}). For ridge with a fixed penalty, a design
with a general covariance built from independent entries that have eight moments, and dimension $p\le\gamma n$,
\[
 n\,\Var\bigl(\CV-\Errfold\bigr)
 \;=\; \underbrace{2R^{2}+c_{4}(\eps)+\calK}_{\text{what the naive formula assumes}}
 \;+\;\underbrace{4R^{2}\,\frac{\delta(1-\delta)^{2}}{(1-s\delta)^{3}}}_{\text{what it misses}}
 \;+\;O\bigl(n^{-1/2}\bigr),
\]
uniformly from $K=2$ to $K=n$ (Theorem~\ref{thm:ridge}). Here $R$ is the limiting risk, $c_{4}(\eps)$ and $\calK$ are
kurtosis terms that vanish for Gaussian data, and the \emph{index} $\delta\in[0,1)$ is an effective number of parameters per
training point. For Gaussian data $\infl=1+2\delta(1-\delta)^{2}/(1-s\delta)^{3}$,
and $(1+\delta)/(1-\delta)$ at leave-one-out. With $\delta=0.4$ and ten folds the standard error is short by the factor
$1.44$, and a nominal $95$ percent interval covers, in the limit, $83$ percent of the time. For a fixed $K$ and Gaussian data this
limit is close to known results on two ridge fits; what the theorem adds is the rate, the uniformity up to
leave-one-out, and designs that are not Gaussian.
\item \emph{Normality without stability, and a corrected interval} (Section~\ref{sec:inference}). For ridge the
standardised error is asymptotically normal, in total variation and at rate $n^{-1/2}$ uniformly in $K$ for Gaussian
data (Theorem~\ref{thm:clt}), although, when $\delta$ stays away from zero, the statistic is
not close in mean square to a sum of independent terms, one per data point. The index
$\delta$ is estimated from the hat matrix of one fold model, without labels. The corrected interval has asymptotically
exact coverage for Gaussian data, and for smooth images of Gaussian entries when $K=n$ or $K=o(n^{1/2})$ (Theorem~\ref{thm:coverage}).
\end{enumerate}

\paragraph{Evidence and limits.}
Simulations agree with each law (Section~\ref{sec:experiments}). On fifteen real data sets we ran two pre-registered studies; the
criteria were fixed, hashed and time-stamped before the study runs, but not deposited with a third party. In the first study the ratio of
the measured to the assumed variance is $1.17$ on average for the naive formula, and $1.04$ and $1.005$ for our two
corrections. In the second it falls from $1.15$ to $0.99$ for the absolute loss. For the squared loss the variance
criterion of the second study failed, because of two data sets with heavy-tailed residuals. Both studies also \emph{failed} their registered
coverage criterion. In the settings where the naive interval covers less than $0.92$, the corrected intervals covered $0.82$ to $0.83$ in the first study and, for the absolute loss, $0.904$ and $0.906$ in the second, where
$0.93$ was required. For the squared loss in the second study they covered about $0.71$. The main reason, found after the fact, is that with heavy-tailed losses the estimated standard error
moves together with the error, which no variance formula repairs; it does not explain the whole gap. With a penalty tuned on the same folds the
effect remained: on five data sets of the first study (without the two with very heavy tails, a split made afterwards) the true standard deviation was
about $14$ percent above the naive one.

Five limits should be stated at once. All theorems on fitted models assume a well-specified linear model without intercept and a penalty fixed in
advance; a penalty tuned on the same folds, and classification, are not covered. The target is the average risk of the fold models; only at leave-one-out do our
results also cover the risk of the model fitted on all the data. The theorems for M-estimators assume a
Gaussian design, isotropic if there is a penalty, and those without a penalty need fewer parameters than training points. For losses without curvature
the growth law is proved with the sample size tending to infinity first and the number of folds second, and it rests on
a published Gaussian comparison theorem; the leave-one-out law is a conjecture. The constant in our central limit theorem is far too large for numerical use.

\paragraph{Relation to earlier work.}
The identity is known, and so is the limit of the overlap of two ridge fits on overlapping samples
\citep{patil2023bagging}. That covariances between folds need not vanish in this regime is known for a cross-fitted
treatment effect \citep{jiang2025new}. For M-estimators the single-model equations are classical
\citep{elkaroui2013robust,donoho2016high,elkaroui2018impact,thrampoulidis2018precise}, and the equation for two fits on
overlapping samples is recent \citep{bellec2026resampling,koriyama2026precise}. Our step from smooth to non-smooth losses
uses the ridge-smoothing idea of \citet{bellec2025error}. A concurrent preprint obtains the leave-one-out variance, and an interval with
asymptotic coverage, for unpenalised logistic regression \citep{park2026single}; we claim no priority for the leave-one-out case.
Section~\ref{sec:related} gives a fuller account.
All proofs are in \OAone, and the experimental details in \OAtwo.

\section{Setting and the Exact Identity}
\label{sec:setting}

\subsection{Data, Folds and Targets}
\label{sec:setting-data}

\paragraph{Data and folds.} The data $z_1,\dots,z_n$ are independent with a common law. In regression, $z_i=(x_i,y_i)$
with $x_i\in\R^p$ and $y_i\in\R$. The indices $\{1,\dots,n\}$ are split into $K$ folds $F_1,\dots,F_K$, with
$2\le K\le n$. The split does not depend on the data. The training set of fold $k$ is
$T_k=\{1,\dots,n\}\setminus F_k$. In the main text the folds have equal size $n/K$. Folds whose sizes differ by at most
one are covered by part~(iii) of Theorem~\ref{thm:ridge} and treated in \OAsec{app:ridge}. Two numbers appear
throughout:
\begin{equation}
m=n\Bigl(1-\frac1K\Bigr),\qquad s=\frac{K-2}{K-1}.
\label{eq:setting-ms}
\end{equation}
The first is the size of a training set. The second is the fraction of its points that a training set shares with
another one. For two folds $s=0$; for leave-one-out, $K=n$, $s=(n-2)/(n-1)$.

\paragraph{Loss and fold models.} A learning rule turns the points of $T_k$ into a fold model $\widehat f_k$. Let
$L(z;h)$ be the evaluation loss of a predictor $h$ at the point $z$, for example $L(z;h)=(y-h(x))^2$. The risk of a fixed
predictor is $R(h)=\E L(z;h)$, where $z$ is a new point. Put $g(z;h)=L(z;h)-R(h)$. For $i\in F_k$ the \emph{centred
held-out loss} is $g_i=g(z_i;\widehat f_k)$.
The cross-validation estimate is the average of the $n$ held-out losses,
$\CV=\frac1n\sum_{k=1}^K\sum_{i\in F_k}L(z_i;\widehat f_k)$.

\paragraph{Three targets.} The estimate $\CV$ can be compared with several quantities:
\begin{equation*}
\Errfold=\frac1K\sum_{k=1}^K R(\widehat f_k),\qquad
\Errw=\sum_{k=1}^K\frac{\abs{F_k}}{n}\,R(\widehat f_k),\qquad
\ErrXY=R(\widehat f),
\end{equation*}
where $\widehat f$ is the model fitted on all the data. The first two are equal when the folds have equal size. All three
are risks of fitted models, so they are random. They differ from the expected risk of the learning rule;
\citet{bates2024crossvalidation} study what this means for the reading of cross-validation.

We work with $\Errfold$, for three reasons. First, $\CV-\Errw=\frac1n\sum_i g_i$ and each $g_i$ has mean zero. So for
equal folds $\CV-\Errfold$ is pure evaluation noise, without a bias due to the smaller training size. Second, for this
target the naive standard error is known to be right for stable learners
\citep{bayle2020crossvalidation,austern2025asymptotics}. If it fails, the reason is the dependence between the held-out
losses. Third, at leave-one-out the target may be replaced by $\ErrXY$, at least for ridge regression
(Corollary~\ref{cor:loo}). For a fixed number of folds it may not, because the model fitted on $n$
points is better trained.

\paragraph{The naive standard error.} The usual error bar is $s_n/\sqrt n$, with
$s_n^2=\frac1n\sum_{k=1}^K\sum_{i\in F_k}(L(z_i;\widehat f_k)-\CV)^2$.
It treats the $n$ held-out losses as independent observations. It aims at $\E g^2$, the common value of $\E g_i^2$ (for
unequal folds, the average of $\E g_i^2$ over $i$). For ridge regression with Gaussian data, or with entries that are smooth images of Gaussians,
its consistency is Lemma~\ref{lem:naive}. The
question is how far $n\Var(\CV-\Errfold)$ is from $\E g^2$.

\subsection{The Identity}
\label{sec:setting-identity}

The losses of two different folds are dependent, since each point of one fold is a training point of the other fold's
model. The effect of one point on the loss at another is measured by a \emph{cross-influence}. Let $i\in F_k$ and $j\in F_l$ with $k\ne l$. Let $h$ be any predictor computed from the points
of $T_k\setminus\{j\}$, and $h'$ any predictor computed from the points of $T_l\setminus\{i\}$. Define
\begin{equation}
\Dinf{j}g(z_i)=g(z_i;\widehat f_k)-g(z_i;h),\qquad
\Dinf{i}g(z_j)=g(z_j;\widehat f_l)-g(z_j;h').
\label{eq:setting-crossinf}
\end{equation}
The natural choice for $h$ is the fold model refitted without $z_j$. Then $\Dinf{j}g(z_i)$ is the effect of the training
point $z_j$ on the centred loss of the held-out point $z_i$.

\begin{proposition}[Exact identity]
\label{prop:identity}
Let $z_1,\dots,z_n$ be independent with a common law, let the folds have any sizes, and let each $\widehat f_k$ be
computed from $\{z_t:t\in T_k\}$ by any measurable rule. Assume that all the losses above have finite second
moments.
\begin{enumerate}[label=(\alph*),leftmargin=*]
\item \emph{(Within a fold.)} $\E g_i=0$ for every $i$, and $\E[g_ig_j]=0$ for $i\ne j$ in the same fold.
\item \emph{(Across folds.)} For $i$ and $j$ in different folds,
$\Cov(g_i,g_j)=\E\bigl[\Dinf{j}g(z_i)\,\Dinf{i}g(z_j)\bigr]$.
\item \emph{(Variance.)} Consequently
\begin{equation*}
n\Var(\CV-\Errw)=\frac1n\sum_{i=1}^n\E g_i^2
+\frac1n\sum_{k\ne l}\,\sum_{i\in F_k}\sum_{j\in F_l}\E\bigl[\Dinf{j}g(z_i)\,\Dinf{i}g(z_j)\bigr].
\end{equation*}
\item \emph{(Equal folds.)} Suppose in addition that the folds have equal size, that the same rule is used for every fold,
and that the output of the rule does not depend on the order of its training points. Then $\E g_i^2$ is the same for all
$i$, $\Cov(g_i,g_j)$ is the same for all pairs in different folds, and
\begin{equation}
n\Var(\CV-\Errfold)=\E g^2+m\,\E\bigl[\Dinf{j}g(z_i)\,\Dinf{i}g(z_j)\bigr]
\label{eq:identity}
\end{equation}
for any $i,j$ in different folds.
\end{enumerate}
\end{proposition}

The first term of \eqref{eq:identity} is what the naive standard error estimates. The second, the
\emph{cross term}, is what it misses. Its size is the subject of this paper. Part~(d) needs a rule that ignores the order of
its training points. Every learner studied in this paper does, apart from counter-examples such as the rule of Corollary~\ref{cor:universal}(c).
Without this property the covariances of different pairs can differ, and a formula with a single cross term fails.

The identity is known. The split of the variance into a within-fold and a between-fold part goes back to
\citet{kale2011crossvalidation}. The product form of the covariance is Lemma~5 of \citet{kumar2013near}, whose Lemma~4 is
the split. They replace a training point by an independent copy where we delete it. A proof is in \OAsec{app:structure}, for completeness.

\subsection{The Inflation Factor}
\label{sec:setting-inflation}

We measure the error of the naive variance by the ratio
\begin{equation}
\infl=\frac{n\Var(\CV-\Errfold)}{\E g^2}=1+\frac{m\,\Cov(g_i,g_j)}{\E g^2},
\label{eq:setting-infl}
\end{equation}
where the second form is \eqref{eq:identity}, with $i$ and $j$ in different folds. We call $\infl-1$ the
\emph{excess}. The true standard deviation of $\CV-\Errfold$ is $\rho$ times the naive one. The
correlated partners of a point are the $m$ points of the \emph{other} folds. So a correlation of order $1/m$, too small to be
seen in a scatter plot, still changes the variance by a constant factor.

\paragraph{Orders of magnitude.} When is the cross term as large as the naive term? By the Cauchy--Schwarz inequality and
the symmetry between pairs, $\abs{m\,\Cov(g_i,g_j)}\le m\,\E[(\Dinf{j}g(z_i))^2]$. In a smooth model with a fixed number of parameters, one training point moves a held-out loss by an amount of order $1/m$.
The right side is then of order $1/m$, and the naive standard error is right to first order. The cross term can be of
order one only if one training point moves a held-out loss by an amount of order $m^{-1/2}$ at least. This can happen
in the \emph{proportional regime}, where $p$ is of the order of $n$: if enough directions of the design matter, one point moves the coefficients a little
in many directions at once, and a new point $x_i$ adds these amounts up.

\section{Interaction Orders, a Sharp Bound, and Two Folds}
\label{sec:structure}

This section gives three results on the cross term of \eqref{eq:identity} that do not depend on a particular
learner: a sum over the orders of interaction of the held-out loss, a sharp bound for all learners, and a law for two folds,
valid for a large class of regression rules. The proofs are in \OAsec{app:structure}.

\subsection{Interaction Orders}
\label{sec:structure-orders}

In this subsection and the next, the learning rule is deterministic, its output does not depend on the order of the
training points, and it is the same for every fold. The folds have equal size $\fsize=n/K$, so that $m=(K-1)\fsize$ and
$sm=(K-2)\fsize$. The loss and the law of the points are arbitrary, with $0<\E g^2<\infty$.

Let $z_0$ be a test point and let $T=\{z_1,\dots,z_m\}$ be a training set. The centred held-out loss is a function
$g(z_0;T)$ of $m+1$ independent points. For a set $S$ of $d$ training points, define
\begin{equation}
g^{(d)}(z_0;z_S)=\sum_{A\subseteq S}(-1)^{\abs{S}-\abs{A}}\,\E\bigl[g(z_0;T)\,\big|\,z_0,z_A\bigr].
\label{eq:structure-component}
\end{equation}
This is the part of the loss that needs the test point and all $d$ points of $S$ together. It is the component of the classical decomposition of \citet{hoeffding1948class}; see also \citet{efron1981jackknife}. We
call $d$ the \emph{interaction order}. The loss $g(z_0;T)$ is the sum of its components over all sets $S\subseteq T$, and
different components are uncorrelated. No component without the test point appears, because $\E[g(z_0;T)\mid T]=0$.

Two sequences of numbers describe the decomposition. The \emph{variance share} of order $d$ is
\begin{equation*}
v_d=\binom md\frac{\E\bigl[g^{(d)}(z_0;z_1,\dots,z_d)^2\bigr]}{\E g^2},\qquad \sum_{d=0}^m v_d=1.
\end{equation*}
The \emph{swap correlation} of order $d\ge1$ compares a component with itself after the test point and one of its training
points have been exchanged:
\begin{equation*}
\theta_d=\frac{\E\bigl[g^{(d)}(z_0;z_1,z_2,\dots,z_d)\;g^{(d)}(z_1;z_0,z_2,\dots,z_d)\bigr]}
{\E\bigl[g^{(d)}(z_0;z_1,\dots,z_d)^2\bigr]}\in[-1,1],
\end{equation*}
with $\theta_d=0$ if the denominator is zero.

\begin{theorem}[Interaction decomposition]
\label{thm:spectrum}
Under the conditions stated at the start of this subsection, for all $n$ and $K$,
\begin{equation}
\infl-1=\sum_{d=1}^{m}d\,w_d\,v_d\,\theta_d,\qquad
w_d=\prod_{r=0}^{d-2}\frac{sm-r}{m-1-r},
\label{eq:spectrum}
\end{equation}
where the empty product is one, so that $w_1=1$. The factors satisfy $0\le w_d\le1$. For leave-one-out, $w_d=1$ for every
$d$. For fixed $K$ and $m\to\infty$, $w_d\to s^{d-1}$ for every fixed $d$, and the difference between the sum in \eqref{eq:spectrum} and
$\sum_{d=1}^m d\,s^{d-1}v_d\theta_d$ tends to zero.
\end{theorem}

The theorem is exact at every sample size. To see why, take two held-out points $z_i$ and $z_j$ in different folds.
A component of $g_i$ and a component of $g_j$ are correlated only if they involve the same set of points. This set must
contain both $z_i$ and $z_j$, and its other $d-1$ points must lie in both training sets. The factor $w_d$ is the
probability that $d-1$ points, drawn at random from the $m-1$ points of $T_k\setminus\{j\}$, all do. The theorem does not
say that $v_d$ and $\theta_d$ converge as $n$ grows.

Three readings will be used later. First, two folds share no training point, so only the order $d=1$ survives and
$\infl-1=v_1\theta_1$. Second, for a fixed number of large folds only interaction orders up to a multiple of
$1/(1-s)=K-1$ matter. Third, for leave-one-out the factors $w_d$ do not damp the high orders, and $\infl-1=\sum_{d=1}^{m}d\,v_d\,\theta_d$. If the swap
correlations are equal to one, this is the mean interaction order of the held-out loss.
A recent preprint \citep{oconnell2026theory} also applies the decomposition to
cross-validation, for the variance around the mean. We are not aware of an earlier statement of the bound that follows.

\subsection{A Sharp Bound for All Learners}
\label{sec:structure-bound}

Since $v_d\ge0$, $\sum_dv_d=1$ and $\abs{\theta_d}\le1$, the sum in \eqref{eq:spectrum} is at most its largest
coefficient.

\begin{corollary}[Sharp universal bound]
\label{cor:universal}
\begin{enumerate}[label=(\alph*),leftmargin=*]
\item Under the conditions of Theorem~\ref{thm:spectrum},
\begin{equation}
\abs{\infl-1}\le b(K,\fsize),\qquad
b(K,\fsize)=\max_{1\le d\le m}d\,w_d .
\label{eq:sharp-bound}
\end{equation}
For every $K$ and $\fsize$ there are a rule and a loss with $\infl=1+b(K,\fsize)$.
\item For leave-one-out $b(K,1)=K-1=n-1$. For a fixed fold size $\fsize\ge2$ and $K\to\infty$,
$b(K,\fsize)=(K-1)(1-1/\fsize)^{\fsize-1}(1+o(1))$. For fixed $K\ge3$ and $\fsize\to\infty$, $b(K,\fsize)\to(K-1)\bigl(1-1/(K-1)\bigr)^{K-2}$, which is close to $(K-1)/e$ when $K$ is large. For two folds $b(2,\fsize)=1$.
\item For an arbitrary measurable rule and arbitrary folds, $\infl\le K$, where $\CV$ is centred at $\Errw$ and $\E g^2$ is averaged over
the points if the folds are unequal. For every $K$ and every common fold size there is a rule, dependent on the order of its training points, with
$\infl=K$.
\end{enumerate}
\end{corollary}

For ten folds, for example, $b(K,\fsize)$ falls from $9$ at $\fsize=1$ to $3.69$ at $\fsize=10$ and $3.51$ as $\fsize\to\infty$ (Table~\ref{tab:a-sharp-bound}\inOAone). The bound in (a) is attained by a \emph{parity rule}. The labels are
independent fair signs, and the rule predicts a multiple of the sum, over all sets of $d$ training points, of the product
of their labels. Under squared loss $v_d=\theta_d=1$ for one order $d$, which can be chosen. The rule is artificial, but it settles what can be proved for all learners: no bound that is uniform over learners
can be much better than linear in $K$. Even the order of growth in $K$ is not universal, since mixtures of parity rules
attain every growth exponent in $[0,1]$ (\OAsec{app:universal}). Linear growth is not restricted to artificial rules
either: least squares reaches $1+\frac{8}{27}(K-1)$ when the aspect ratio $p/m$ moves with $K$
(Section~\ref{sec:ridge-law} and Corollary~\ref{cor:squared}). The next
sections therefore use the structure of the learner.

\subsection{Two Folds}
\label{sec:structure-twofold}

With two folds the training sets are disjoint and only the order $d=1$ contributes. In linear regression with Gaussian data,
symmetry then determines the cross term. We take the squared evaluation loss and $K=2$, so $n=2m$. The data satisfy
\begin{equation*}
x_t\sim\Normal(0,I_p),\qquad y_t=x_t^\T\betastar+\eps_t,\qquad \eps_t\sim\Normal(0,\sigma^2)\ \text{independent of }x_t,\qquad \sigma^2>0,\ p\ge3.
\end{equation*}
A rule maps a training set $T$ of $m$ points to $\betahat_T\in\R^p$, with error $e_T=\betahat_T-\betastar$. It may have
these properties.
\begin{enumerate}[label=(E\arabic*),start=0,leftmargin=*]
\item \emph{(Order.)} $\betahat_T$ does not depend on the order of the training points.
\item \emph{(Rotations.)} Replacing every $x_t$ by $Ox_t$, with $O$ orthogonal, replaces $\betahat_T$ by $O\betahat_T$.
\item \emph{(Regression equivariance.)} Replacing every $y_t$ by $y_t+x_t^\T v$, with $v\in\R^p$, replaces $\betahat_T$ by
$\betahat_T+v$. (This requires $p\le m$.)
\end{enumerate}
The moment condition is that there are constants $\underline{\aspect}>0$, $M_4$ and $M_8$, not depending on $m$, with
\begin{equation}
p\ge\underline{\aspect}\,m,\qquad \E\norm{e_T}^8\le M_8,\qquad \E(x_t^\T e_T)^4\le M_4\quad(t\in T).
\label{eq:structure-moments}
\end{equation}

\begin{theorem}[Two folds]
\label{thm:twofold}
Let $K=2$, let the data be as above, and assume (E0), (E1) and \eqref{eq:structure-moments}. Let $i$ and $j$ be in different folds.
\begin{enumerate}[label=(\roman*),leftmargin=*]
\item If (E2) holds, then
\begin{equation}
m\Cov(g_i,g_j)=4\sigma^4\,\frac pm+\mathrm{rem}_m .
\label{eq:structure-twofold}
\end{equation}
\item Suppose instead that $\betastar=0$, and that the fitted value $\widehat y_t=x_t^\T\betahat_T$ is absolutely
continuous in $\eps_t$ with $\E\abs{\partial\widehat y_t/\partial\eps_t}<\infty$. Let
$\df=\E\sum_{t\in T}\partial\widehat y_t/\partial y_t$ be the degrees of freedom of the rule. Then
\begin{equation}
m\Cov(g_i,g_j)=4\sigma^4\,\frac{\df^2}{pm}+\mathrm{rem}_m .
\label{eq:structure-twofold-df}
\end{equation}
\end{enumerate}
In both parts $\abs{\mathrm{rem}_m}\le C/m$, where $C$ depends on $\underline{\aspect}$, $M_4$ and $M_8$ only.

Consequently, in part~(i), if $p/m\to\aspect\in(0,1)$ and $\sigma^2+\norm{e_T}^2$ converges in $L^2$ to a constant $R$, then
\begin{equation}
\infl-1\to\frac{2\aspect\,\sigma^4}{R^2}.
\label{eq:structure-twofold-limit}
\end{equation}
\end{theorem}

Part~(i) says that the cross term is the same for all rules of the class, up to $O(1/m)$. The two-fold inflation depends on
the learner only through the limit $R$ of its risk, which enters through the naive term $\E g^2\to2R^2$. A larger risk goes with a
smaller inflation. For least squares $R=\sigma^2/(1-\aspect)$ and the limit is $2\aspect(1-\aspect)^2$. Neither continuity
nor convexity of the rule is assumed. The properties (E0), (E1) and (E2) hold for least squares, Huber's estimator, least
absolute deviations and quantile regression, if the minimiser is unique. The moment condition
\eqref{eq:structure-moments} must be checked for each rule. For least absolute deviations it rests on
Lemma~\ref{lem:e-lad-moments}\inOAone.

Part~(ii) covers rules that shrink, at zero signal only. For ridge regression with a nonzero signal,
\eqref{eq:structure-twofold-df} is false, because the bias of the fit also contributes. The continuity assumption cannot be
dropped: a rule that switches between least squares and zero after a preliminary test is a counter-example
(\OAsec{app:twofold}). Both proofs use the Gaussian law of the noise. For Laplace noise the simulated cross term of least absolute
deviations is $0.550$ (standard error $0.009$), against $1.000$ from \eqref{eq:structure-twofold} ($n=400$, $p=50$).

The proof uses (E1) to reduce the cross term to $(4m/p)\,(\E[\eps_t\,x_t^\T e_T])^2$ plus the remainder. This
expectation equals $\sigma^2p/m$ in part~(i), by (E2) and a shift of the Gaussian noise, and $\sigma^2\df/m$ in part~(ii), by
Gaussian integration by parts.

\paragraph{More than two folds.} Higher orders then enter, and symmetry alone is no longer enough. The results of the next sections can be read back
into \eqref{eq:spectrum}, as a heuristic. For ridge regression with Gaussian data and an isotropic design, \eqref{eq:ratio-gauss} is the series with
$v_d\theta_d=(1-\delta)^2(d+1)\delta^d$, where $\delta<1$ is the index of Section~\ref{sec:ridge}. For unpenalised losses without curvature the derivations of
Section~\ref{sec:critical} suggest a decay like $d^{-5/3}$ only. Then $\sum_dd\,v_d\theta_d$ diverges. The factors $w_d$ cut the sum off near $d=K-1$, and
the inflation grows like $K^{1/3}$.

\section{Ridge Regression: The Variance Law}
\label{sec:ridge}

For ridge regression with the squared loss the missing term of \eqref{eq:identity} has a closed form in the
proportional regime. The fold models are
$\betahat_k=(\frac1m\sum_{t\in T_k}x_tx_t^\T+\lambda I)^{-1}\frac1m\sum_{t\in T_k}x_ty_t$,
the evaluation loss is $L(z;\beta)=(y-x^\T\beta)^2$, and $\betahat$ is the ridge fit on all the data, with $n$ in place
of $m$ and the same $\lambda$. All proofs of this section are in \OAsec{app:ridge}.

\subsection{Assumptions and the Fixed Point}
\label{sec:ridge-assumptions}

\begin{assumption}
\label{ass:ridge}
\begin{enumerate}[label=(R\arabic*),leftmargin=*,itemsep=1pt,topsep=2pt]
\item \emph{(Design.)} $x_i=\Sigma^{1/2}\zeta_i$, where $\zeta_1,\dots,\zeta_n$ are independent with a common law on $\R^p$.
The coordinates of $\zeta_1$ are independent, with mean $0$, variance $1$ and
$\E\zeta_{1a}^8\le\nu_8$ for every $a$. The matrix $\Sigma$ is deterministic, symmetric and positive semi-definite, with
$\opnorm{\Sigma}\le r_{\max}$.
\item \emph{(Dimension.)} $p\le\gamma n$.
\item \emph{(Labels.)} $y_i=x_i^\T\betastar+\eps_i$ with $\norm{\betastar}\le C_\beta$. The noise variables $\eps_i$ are
independent with a common law, independent of the design, with $\E\eps_i=0$, $\E\eps_i^2=\sigma^2$ and
$\E\eps_i^4<\infty$.
\item \emph{(Penalty.)} $\lambda>0$ is fixed.
\end{enumerate}
\end{assumption}

The design need not be Gaussian. No lower bound on the spectrum of $\Sigma$ and no limiting spectral law is needed, and
$\sigma=0$ is allowed. In this section $C$ denotes a constant that depends only on
$(r_{\max},\gamma,\lambda,C_\beta,\sigma^2,\nu_8,\E\eps^4)$, and never on $n$, $p$, $K$ or the partition.

The law is expressed through a few deterministic quantities. For $q=1,2$ let
$\mathrm{df}_q(\mu)=\tr\bigl[\Sigma^q(\Sigma+\mu I)^{-q}\bigr]$. Let $\mu>0$ be the unique solution of the first equation below, and
define $\delta$ by the second:
\begin{equation}
\mu\Bigl(1-\frac{\dfone(\mu)}{m}\Bigr)=\lambda,\qquad\qquad \delta=\frac{\dftwo(\mu)}{m}.
\label{eq:fixed-point}
\end{equation}
Existence, uniqueness and the bound $0\le\delta\le1-\lambda/\mu<1$ are proved in Lemma~\ref{lem:b-fixed}\inOAone. Next, let
\begin{equation}
B=\mu^2\,\betastar^\T\Sigma(\Sigma+\mu I)^{-2}\betastar,\qquad\qquad R=\frac{\sigma^2+B}{1-\delta}.
\label{eq:ridge-BR}
\end{equation}

In high dimension a ridge fit with penalty $\lambda$ behaves like a ridge fit with the larger
penalty $\mu$ on the population covariance. The number $B$ is the energy of its bias, and $R$ is the limiting risk of a
fold model. The \emph{index} $\delta$ is an effective number of fitted parameters, $\dftwo(\mu)$, per
training point. It is zero when the fit has no freedom, and it approaches one near interpolation. For
$\Sigma=I$ and $\aspect=p/m$ everything is explicit:
\begin{equation}
\mu=\frac{\aspect+\lambda-1+\sqrt{(\aspect+\lambda-1)^2+4\lambda}}{2},\qquad
\delta=\frac{\aspect}{(1+\mu)^2},\qquad B=\frac{\mu^2\norm{\betastar}^2}{(1+\mu)^2}.
\label{eq:ridge-isotropic}
\end{equation}
For a small penalty $\delta$ is close to $p/m$ if $p<m$, and close to $m/p$ if $p>m$. A larger penalty makes it smaller.

Fourth moments enter through two numbers. The first is $c_4(\eps)=\E\eps^4-3\sigma^4$. The second is the design-kurtosis term
\begin{equation}
\calK=\sum_{a=1}^p(\nu_{4,a}-3)\,\bar u_a^4,\qquad \nu_{4,a}=\E\zeta_{1a}^4,\qquad
\bar u=\mu\,\Sigma^{1/2}(\Sigma+\mu I)^{-1}\betastar .
\label{eq:ridge-kurt}
\end{equation}
Up to its sign, $\bar u$ is the limiting bias of a fold model in the basis where the design has independent entries, and
$\norm{\bar u}^2=B$. Both $c_4(\eps)$ and $\calK$ vanish for Gaussian data.

\subsection{The Law}
\label{sec:ridge-law}

\begin{theorem}[Variance of $K$-fold cross-validation for ridge]
\label{thm:ridge}
Let Assumption~\ref{ass:ridge} hold. Then, for all $n$, all $p\le\gamma n$, and all $2\le K\le n$ with folds of equal size,
\begin{equation}
n\Var(\CV-\Errfold)=\bigl[\,2R^2+c_4(\eps)+\calK\,\bigr]
+\frac{4R^2\,\delta(1-\delta)^2}{(1-s\delta)^3}+O(n^{-1/2}).
\label{eq:ridge-law}
\end{equation}
The error term is at most $Cn^{-1/2}$ in absolute value, so \eqref{eq:ridge-law} is uniform in $K$ from $2$ to $n$, for fixed
$\lambda$. Moreover:
\begin{enumerate}[label=(\roman*),leftmargin=*,itemsep=1pt,topsep=2pt]
\item \emph{(The naive term.)} $\bigl|\E g^2-\bigl(2R^2+c_4(\eps)+\calK\bigr)\bigr|\le Cn^{-1/2}$.
\item \emph{(One pair.)} If $i$ and $j$ are in different folds, then
$\bigl|m\Cov(g_i,g_j)-4R^2\delta(1-\delta)^2/(1-s\delta)^3\bigr|\le Cn^{-1/2}$.
If they are in the same fold, $\Cov(g_i,g_j)=0$.
\item \emph{(Unequal folds and the two targets.)} Let the fold sizes differ by at most one, keep the definitions
\eqref{eq:setting-ms} of $m$ and $s$, and let each fold model be normalised by the size of its own training set. Then
$\Lnorm{\Errw-\Errfold}{2}\le C/n$. The law \eqref{eq:ridge-law} holds for
$\Errw$ and for $\Errfold$, part~(i) holds for the average of $\E g_i^2$ over $i$, and part~(ii) holds as stated.
\end{enumerate}
\end{theorem}

The bracket is the naive part: the variance of a squared residual whose own
variance is $R$, corrected for kurtosis. The second term is the limit of the cross term. Both are of order one when
$\delta$ and $\sigma^2+B$ stay away from zero, although the covariance of a
single pair is only of order $1/n$. The second term depends on $\Sigma$, the penalty
and the aspect ratio only through $R$ and $\delta$.

\begin{corollary}[Ratio to the naive variance]
\label{cor:ratio}
Let the assumptions of Theorem~\ref{thm:ridge} hold, and let $v_0=2R^2+c_4(\eps)+\calK$. Suppose that $v_0\ge c>0$, and
let $C$ depend also on $c$. Then there is a number $n_0$, which depends only on $c$ and on the constants in $C$, such that for all $n\ge n_0$
\begin{equation}
\infl=1+\frac{4\,\delta(1-\delta)^2}{(2+k_r)(1-s\delta)^3}+O(n^{-1/2}),\qquad k_r=\frac{c_4(\eps)+\calK}{R^2}.
\label{eq:ridge-ratio}
\end{equation}
For a Gaussian design and Gaussian noise, $k_r=0$ and $\infl=\infl(\delta,K)+O(n^{-1/2})$ with
\begin{equation}
\infl(\delta,K)=1+\frac{2\,\delta(1-\delta)^2}{(1-s\delta)^3}.
\label{eq:ratio-gauss}
\end{equation}
\end{corollary}

The number $k_r$ is the limiting excess kurtosis of a held-out residual. Heavier tails lower the ratio, since they increase the
naive part and leave the limit of the cross term unchanged. The condition on $v_0$ is mild, because
$v_0\ge\Var(\eps^2)+4\sigma^2B+4\delta(\sigma^2+B)^2$ always holds.

\begin{table}[t]
\centering
\begin{tabular}{@{}c@{\quad}ccc@{\qquad}ccc@{\qquad}ccc@{}}
\toprule
 & \multicolumn{3}{c}{$\delta=0.2$\qquad\ } & \multicolumn{3}{c}{$\delta=0.4$\qquad\ } & \multicolumn{3}{c}{$\delta=0.6$}\\
$K$ & $\infl$ & $\rho$ & cov. & $\infl$ & $\rho$ & cov. & $\infl$ & $\rho$ & cov.\\
\midrule
$2$  & $1.26$ & $1.12$ & $0.920$ & $1.29$ & $1.13$ & $0.916$ & $1.19$ & $1.09$ & $0.927$\\
$5$  & $1.42$ & $1.19$ & $0.900$ & $1.84$ & $1.36$ & $0.852$ & $2.15$ & $1.47$ & $0.818$\\
$10$ & $1.46$ & $1.21$ & $0.895$ & $2.08$ & $1.44$ & $0.826$ & $2.89$ & $1.70$ & $0.751$\\
$n$  & $1.50$ & $1.22$ & $0.890$ & $2.33$ & $1.53$ & $0.801$ & $4.00$ & $2.00$ & $0.673$\\
\bottomrule
\end{tabular}
\caption{The inflation factor $\infl(\delta,K)$ of \eqref{eq:ratio-gauss} for Gaussian data, its square root $\rho$, and the
limiting coverage $2\Phi(1.96/\rho)-1$ (columns ``cov.''; $\Phi$ is the standard normal distribution function) of the naive interval with nominal level $0.95$ for the target
$\Errfold$. The row $K=n$ uses the limit $s=1$.}
\label{tab:ridge-rho}
\end{table}

Table~\ref{tab:ridge-rho} evaluates \eqref{eq:ratio-gauss}. The coverage rests on the asymptotic normality proved in Section~\ref{sec:inference}, not on
Theorem~\ref{thm:ridge} alone. For fixed $K$ the largest value of $\infl(\delta,K)$ is $1+\frac{8}{27}(K-1)$, attained at
$\delta=(K-1)/(K+1)$. So in the Gaussian limit two folds never cost more than a factor $1.14$ on the standard error, while five
folds can cost $1.48$ and ten folds $1.91$.

\begin{corollary}[Leave-one-out and the model fitted on all the data]
\label{cor:loo}
Let Assumption~\ref{ass:ridge} hold and let $K=n$. Then:
\begin{enumerate}[label=(\alph*),leftmargin=*,itemsep=1pt,topsep=2pt]
\item $\Lnorm{\Errfold-\ErrXY}{2}\le C/n$;
\item $\displaystyle n\,\E(\CV-\ErrXY)^2=2R^2+c_4(\eps)+\calK+\frac{4R^2\,\delta}{1-\delta}+O(n^{-1/2})$, where $\mu$, $\delta$, $B$,
$R$ and $\calK$ may be computed with $m=n-1$ or with $m=n$;
\item if $v_0\ge c>0$, let $C$ depend also on $c$. For all $n$ larger than a number that depends only on $c$ and on the constants in $C$,
the ratio $n\,\E(\CV-\ErrXY)^2/\E g^2$ equals $1+4\delta/\{(2+k_r)(1-\delta)\}+O(n^{-1/2})$. For a Gaussian design and Gaussian noise this
is $(1+\delta)/(1-\delta)+O(n^{-1/2})$.
\end{enumerate}
\end{corollary}

At leave-one-out the statement therefore concerns the risk of the model that is actually used. It must not be extended
to a fixed number of folds, where $\Errfold-\ErrXY$ contains the difference between the risks at training sizes $m$ and $n$. We claim no
priority for the leave-one-out factor. A concurrent preprint of \citet{park2026single} gives a corrected
variance for the realised risk of unpenalised logistic regression, and their formula, applied formally to
least squares, gives the same factor $(1+\delta)/(1-\delta)$.

The kurtosis of the design matters only when a single coordinate carries a visible part of the bias, since
$\abs{\calK}\le\max_a\abs{\nu_{4,a}-3}\,\norm{\bar u}_\infty^2\,B$. For example, $\calK=-2B^2$ if $\Sigma=I$, $\betastar$ lies on the
first coordinate axis and the design consists of independent signs.

\subsection{A Refined Cross Term}
\label{sec:ridge-refined}

The error in \eqref{eq:ridge-law} is additive, so the theorem says little about
the cross term when $\delta$ is of order $n^{-1/2}$ or smaller. The next statement has a smaller error. Let
$J=\Sigma(\Sigma+\mu I)^{-1}$ and $E_{\bar u}=\bar u\bar u^\T+\diag\bigl((\nu_{4,a}-3)\,\bar u_a^2\bigr)_{a\le p}$
and, for an overlap $o\in[0,1]$,
\begin{equation}
\crefined(o)=\frac{4(\sigma^2+B)^2\,\delta}{(1-o\delta)^3}
+\frac{8(\sigma^2+B)}{m(1-o\delta)^2}\tr\bigl(E_{\bar u}J^2\bigr)
+\frac4m\tr\bigl(JE_{\bar u}JE_{\bar u}\bigr).
\label{eq:ridge-cref}
\end{equation}
Since $\sigma^2+B=(1-\delta)R$, the first term at $o=s$ is the cross term of \eqref{eq:ridge-law}.

\begin{proposition}[Refined cross term]
\label{prop:refined}
Let Assumption~\ref{ass:ridge} hold and let the fold sizes differ by at most one.
(a) With $\E g^2$ the average of $\E g_i^2$ over $i$,
\begin{equation*}
\bigl|\,n\Var(\CV-\Errw)-\E g^2-\crefined(s)\bigr|\le C\,(1+\tr\Sigma)\,n^{-3/2},
\end{equation*}
and $\abs{m\Cov(g_i,g_j)-\crefined(s)}\le C(1+\tr\Sigma)n^{-3/2}$ for $i,j$ in different folds.
(b) For all $o\in[0,1]$, $\bigl|\crefined(o)-4(\sigma^2+B)^2\delta/(1-o\delta)^3\bigr|\le C/m$.
(c) If $\nu_{4,a}\ge3$ for every $a$, then $\crefined(o)\ge4(\sigma^2+B)^2\,\dftwo(\mu)/m$ for all $o\in[0,1]$. For $o=0$ and any
fourth moments, $\crefined(0)\ge4\sigma^4\,\dftwo(\mu)/m$.
\end{proposition}

The error is small \emph{relative to the cross term} when $(1+\tr\Sigma)/(n^{1/2}\dftwo(\mu))\to0$ and
$\crefined(s)$ has a lower bound as in part~(c), with $\sigma^2+B$ (respectively $\sigma^2$) bounded away from zero. A bounded
$\dftwo(\mu)$ alone is not enough (Remark~\ref{rem:b-informative}\inOAone). Under these conditions, if $\dftwo(\mu)\to\infty$, the
first term of \eqref{eq:ridge-cref} is the leading one. If instead $p$ and $\Sigma\ne0$ are fixed, the cross term is at most of
order $1/n$, and the naive variance is right to first order if $v_0$ is bounded below.

\subsection{Stability, and Why Earlier Theorems Do Not Apply}
\label{sec:ridge-stability}

Several theorems on the naive standard error rest on the stability of the learner. For ridge it can be computed.

\begin{proposition}[Stability of the centred loss]
\label{prop:stability}
Let Assumption~\ref{ass:ridge} hold, let the fold sizes differ by at most one and let $n\ge16$. Let $i\in F_k$ and $j\in T_k$. Let
$\Dinf{j}g(z_i)$ be the change of the centred loss at $z_i$ when $z_j$ is added to the training set $T_k\setminus\{j\}$, with
the normalisation $m$ and the penalty unchanged. Let $\Dinf{j}'g(z_i)$ be the same quantity with an independent copy
$z_j'$ of $z_j$ in place of $z_j$. Then
\begin{align}
\Bigl|\,m\,\E\bigl[(\Dinf{j}g(z_i))^2\bigr]-\frac{4R^2\delta}{1-\delta}\Bigr|&\le Cn^{-1/2},
\label{eq:ridge-stab-delete}\\
\Bigl|\,m\,\E\bigl[(\Dinf{j}g(z_i)-\Dinf{j}'g(z_i))^2\bigr]-\frac{8R^2\delta}{1-\delta}\Bigr|&\le Cn^{-1/2}.
\label{eq:ridge-stab-replace}
\end{align}
If $\delta$ and $\sigma^2+B$ are bounded away from zero, then
\begin{equation}
\frac{\Cov(g_i,g_j)}{\E[(\Dinf{j}g(z_i))^2]}=\Bigl(\frac{1-\delta}{1-s\delta}\Bigr)^3+O(n^{-1/2}).
\label{eq:ridge-stab-ratio}
\end{equation}
\end{proposition}

The first quantity is the delete-one stability. The second is the replace-one stability, used in the
papers below. We write $\mathrm{ls}$ for the expectation in \eqref{eq:ridge-stab-replace}, and also for its analogue for a general rule.

\paragraph{Comparison with stability-based results.} Let $\delta$ and $\sigma^2+B$ be bounded away from zero, so that $n\,\mathrm{ls}$
is bounded away from zero for large $n$. The proof of Theorem~1 of \citet{kumar2013near} bounds the covariance $\Cov(g_i,g_j)$ by the loss
stability $\mathrm{ls}$. For equal folds
and every rule of Proposition~\ref{prop:identity}(d) the factor can be halved,
\begin{equation}
\Cov(g_i,g_j)\le\tfrac12\,\mathrm{ls},
\label{eq:ridge-half-bound}
\end{equation}
as we show after Remark~\ref{rem:b-kumar}\inOAone. Ridge at leave-one-out attains this bound in the limit, by
\eqref{eq:ridge-stab-ratio}. \citet{bayle2020crossvalidation} prove a central limit theorem for $\CV-\Errfold$ with the naive
variance. Their Theorem~2 asks that $\mathrm{ls}$ be of smaller order than $\sigma_n^2/n$, where $\sigma_n^2$ is a variance that
is bounded here. This fails. The weaker conditions of their Theorem~3 fail as well, for every $K$ (Remark~\ref{rem:b-bayle}\inOAone).
To see why, let $h_n^{(1)}(z)$ and $h_n^{(2)}(z)$ be the losses at a new point $z$ of two fits on disjoint training sets of size
$m$, and let $\Var_z$ be the variance over $z$. Then
\begin{equation}
\Var_z\bigl(h_n^{(1)}(z)-h_n^{(2)}(z)\bigr)-4R^2\,\delta(2-\delta)\;\longrightarrow\;0\qquad\text{in }L^1 .
\label{eq:ridge-bayle3}
\end{equation}
\citet{austern2025asymptotics} assume that replacing one training point changes the loss by $o(n^{-1/2})$ in $L^2$, and this fails
too (Remark~\ref{rem:b-austern}\inOAone). These conditions are sufficient, not necessary, so their failure does not by itself show that the naive
variance is wrong; Theorem~\ref{thm:ridge} does. The results
agree where they meet: when $\delta\to0$ the stability is of smaller order than $1/n$ and the cross term vanishes.

\subsection{What the Theorem Does Not Say}
\label{sec:ridge-limits}

\emph{The target} is $\Errfold$. For a fixed number of folds nothing is claimed about $\ErrXY$ or about the expected risk. The
sign of the correction can change with the target: for ridge in fixed dimension and a
deterministic target, \citet{austern2025asymptotics} find a correction that is typically negative.
\emph{The penalty} is fixed, and not chosen from the data. Our bound for the constant $C$ blows up as
$\lambda\to0$, so neither the ridgeless limit nor minimum-norm interpolation is covered.
\emph{The cross term} is identified by \eqref{eq:ridge-law} only when $\delta$ and $\sigma^2+B$ are bounded away from zero. For $\delta$ this requires $p$ of the
order of $n$ and enough eigenvalues of $\Sigma$ that are not small.
\emph{The model} is linear with independent, homoscedastic noise, and has no intercept.

\subsection{Idea of the Proof}
\label{sec:ridge-idea}

The statements with numbers of the form B.x are in \OAone. The second moment of one centred loss is a direct computation (Proposition~\ref{prop:b-second}). For the
expected product of two cross-influences,
take $i\in F_k$ and $j\in F_l$ with $k\ne l$, and remove both points from both training sets. Let
$M_1,M_2$ be the resolvents $(\frac1m\sum_tx_tx_t^\T+\lambda I)^{-1}$ of the two reduced fits, and $e_1,e_2$ their errors, estimate minus
$\betastar$. Adding $z_j$ to the first fit is a rank-one update, so $\Dinf{j}g(z_i)$ has an exact formula
(Lemma~\ref{lem:b-crossinf}). Its leading term is linear in the change of the coefficients, a multiple of
$M_1x_j$. Averaging the product of the two leading terms over $z_i$ and $z_j$ gives
\begin{equation}
m\,\E\bigl[\Dinf{j}g(z_i)\,\Dinf{i}g(z_j)\bigr]\approx
4\,\E\Bigl[\bigl(\sigma^2+e_1^\T\Sigma e_2\bigr)^2\;
\frac{\tr(\Sigma M_1\Sigma M_2)}{m(\mu/\lambda)^2}\Bigr].
\label{eq:ridge-reduction}
\end{equation}
The first factor is the squared covariance of the residuals of the two fits at a new point. The second measures how far the
two fits respond to a new training point in the same directions.
Let $t_s$ be the limit of the second factor for two fits that share a fraction $s$ of their rows. For disjoint rows the
resolvents are independent, and the limit is $\delta$. For overlapping rows one takes the shared rows out one at a time.
Together they return the same trace multiplied by $s\delta$. So
\begin{equation*}
t_s=\delta+s\delta\,t_s,\qquad\text{that is}\qquad t_s=\frac{\delta}{1-s\delta}=\delta\bigl(1+s\delta+(s\delta)^2+\cdots\bigr).
\end{equation*}
An effect passes from one fit to the other through a chain of shared training points, and each link
multiplies it by $s\delta$. The residual covariance obeys the same recursion with starting value $\sigma^2+B=(1-\delta)R$, so
its limit is $(1-\delta)R/(1-s\delta)$. It enters squared, and the trace contributes one more denominator. This explains the cube in
\eqref{eq:ridge-law}. The law is uniform up to $K=n$ because $1-s\delta\ge\lambda/\mu$ (Remark~\ref{rem:b-uniform}). The
rate is discussed in Remark~\ref{rem:b-rate}; we do not claim that it is optimal.

The limit of the overlap of two ridge fits is not new: it is contained in \citet[Theorem~6]{patil2023bagging}, who also cover the
ridgeless case. We add an $L^2$ error of order $m^{-1/2}$, uniformly over deterministic index sets with any overlap, without
a lower bound on the spectrum or a limiting spectral law (Propositions~\ref{prop:b-two} and~\ref{prop:b-resid}), and the
product with its cube (Proposition~\ref{prop:b-product}).

\section{Ridge Regression: Normality and Corrected Intervals}
\label{sec:inference}

An interval for $\Errfold$ needs two more facts: a normal limit, and an estimate of the variance. The proofs are in \OAsec{app:clt}. Throughout, $K$ divides $n$ and $2\le K\le n$, so all folds
have the same size and $K=n$ is leave-one-out. We study $\Un=\sqrt n\,(\CV-\Errfold)$, which has mean zero, and its variance
$\vn^2$. We write $\rho_n^2=\vn^2/\E g^2$ for the inflation factor $\infl$ of \eqref{eq:setting-infl} when its dependence on $n$ matters.

\subsection{A Central Limit Theorem Without Stability Conditions}
\label{sec:inf-clt}

The model and the size conditions are those of Section~\ref{sec:ridge}: $x_i=\Sigma^{1/2}\zeta_i$, $y_i=x_i^\T\betastar+\eps_i$,
$\opnorm{\Sigma}\le r_{\max}$, $\norm{\betastar}\le C_\beta$, $p\le\gamma n$ and a fixed $\lambda>0$. In addition
$\eps_i=\sigma\xi_i$ with $\sigma>0$. These conditions are in force in every
statement below.

\begin{assumption}
\label{ass:clt}
The coordinates of $\zeta_1,\dots,\zeta_n$ and $\xi_1,\dots,\xi_n$ are independent, and one of the following holds.
\begin{itemize}[leftmargin=2.6em,itemsep=1pt,topsep=3pt]
\item[(G)] (Gaussian data) All these coordinates are standard normal.
\item[(L)] (Smooth images of Gaussians) The $a$th coordinate of $\zeta_i$ has the law of $u_a(G)$, for $a=1,\dots,p$, and $\xi_i$ has
the law of $u_0(G)$, with $G$ standard normal. The functions $u_0,\dots,u_p$ are twice continuously differentiable with
$\abs{u_a'}\le c_1$ and $\abs{u_a''}\le c_2$. They may depend on the column $a$ but not on the row $i$. All coordinates have mean $0$
and variance $1$, and $\varpi=\Var(\xi_1^2)>0$.
\end{itemize}
\end{assumption}

Under (L) the points are independent and identically distributed. The class contains, for example, uniform entries, and
more generally laws on a compact interval with a continuously differentiable density that is bounded below there. It excludes Rademacher and
other discrete laws, and all laws with tails heavier than Gaussian. In both cases Assumption~\ref{ass:ridge} holds. Below, $C$ is a constant that
depends only on $(\lambda,r_{\max},C_\beta,\sigma,\gamma)$, and under (L) also on $(c_1,c_2,\varpi)$. It never depends on $n$, $p$, $K$ or the
partition.

\begin{theorem}[Gaussian data]
\label{thm:clt}
Let {\upshape(G)} hold. For all $n$, all $p\le\gamma n$ and all $K\in\{2,\dots,n\}$ that divide $n$,
\begin{equation}
\label{eq:inf-clt}
\dtv\bigl(\Un/\vn,\;\Normal(0,1)\bigr)\le C\,n^{-1/2}.
\end{equation}
Moreover, let $q_n=\bar e^{\,\T}\Sigma\,\bar e$, where $\bar e=\E\betahat_k-\betastar$ is the mean error of a fold model. Then
\begin{equation}
\label{eq:inf-lower}
\vn^2\ge 2(\sigma^2+q_n)^2 ,
\end{equation}
and the constant in~\eqref{eq:inf-clt} can be taken as $C=C_1/(\sigma^2+q_n)^2$, where $C_1$ depends only on
$(\lambda,r_{\max},C_\beta,\gamma)$ and on an upper bound for $\sigma$.
\end{theorem}

The error of cross-validation is thus asymptotically normal, with the same rate for two folds and for leave-one-out. No lower
bound on $p/n$ or on the eigenvalues of $\Sigma$ is needed. By the second part, the bound does not
blow up for small noise as long as the bias of the fold models stays away from zero. The theorem is not a finite-sample
guarantee: the constant that the proof gives is far too large to be of practical use (Remark~\ref{rem:c-degrees}\inOAone).

\begin{theorem}[Smooth images of Gaussians]
\label{thm:clt-smooth}
Let {\upshape(L)} hold. Then, for all $n$ and all $p\le\gamma n$,
\begin{equation}
\label{eq:inf-clt-smooth}
\dtv\bigl(\Un/\vn,\;\Normal(0,1)\bigr)\le
\begin{cases}
C\,(1+K)\,n^{-1/2} & \text{for every $K$ that divides $n$,}\\[2pt]
C\,n^{-1/2} & \text{for $K=n$.}
\end{cases}
\end{equation}
\end{theorem}

This covers every fixed $K$, every $K=o(n^{1/2})$, and leave-one-out. It says nothing
when $K<n$ is of order $n^{1/2}$ or larger. Outside the class (L), for example for Rademacher entries or
heavy-tailed noise, asymptotic normality is open (\OAsec{app:clt-open}).

\paragraph{Why no stability condition is needed.} The usual route to a normal limit replaces $g_i$ by a function of
$z_i$ alone. This works under stability conditions \citep{bayle2020crossvalidation,austern2025asymptotics}. When $\delta$ stays away from zero,
the effect of a single training point is too large (Proposition~\ref{prop:stability}), and for Gaussian data no sum of
functions of the single points approximates $\Un$ in mean square (Remark~\ref{rem:c-nonlinear}\inOAone). But $\Un$ is a smooth function of independent Gaussian variables. The second-order Poincar\'e inequality
of \citet[Theorem 2.2 of the arXiv version]{chatterjee2009fluctuations} then asks for a gradient of order one and a Hessian of order $n^{-1/2}$ in
\emph{operator} norm. Both hold for every $K$, because all folds can be differentiated jointly through one resolvent
(Lemma~\ref{lem:c-shortcut}\inOAone). Under (L) there is one more term, built from the gradient in a single data point. Our bound of it
gives the factor $1+K$ in \eqref{eq:inf-clt-smooth}; at leave-one-out a separate argument removes this factor (Lemma~\ref{lem:c-pointgrad}\inOAone).

\subsection{Estimating the Two Parts of the Variance}
\label{sec:inf-est}

Recall that $s_n^2=n^{-1}\sum_i(r_i^2-\CV)^2$ is the naive estimate of $\E g^2$, where $r_i=y_i-x_i^\T\betahat_k$, $i\in F_k$, are the held-out
residuals. Let $\widehat k=n^{-1}\sum_i r_i^4/\CV^2-3$ be their (uncentred) excess kurtosis.

\begin{lemma}[Naive variance]
\label{lem:naive}
Let {\upshape(G)} or {\upshape(L)} hold. For every $K$ that divides $n$,
\begin{equation*}
\E\abs{s_n^2-\E g^2}\le Cn^{-1/2},\qquad
\E\abs{\CV-\E R(\betahat_1)}\le Cn^{-1/2},\qquad
\Var R(\betahat_1)\le C/n .
\end{equation*}
Moreover $2+\widehat k=s_n^2/\CV^2$ exactly. Under {\upshape(G)}, $\E g^2=2\,\E R(\betahat_1)^2$ and $\widehat k\to0$ in probability.
\end{lemma}

So $s_n^2$ estimates its own target well, but this target is not $\vn^2$.
The index $\delta=\dftwo(\mu)/m$ involves the unknown $\Sigma$, but it can be read off the hat matrix of one fold model. Let $X_k$ be the
$m\times p$ matrix of the training inputs of fold $k$, let $H_k=X_k(X_k^\T X_k+m\lambda I)^{-1}X_k^\T$, and put
\begin{equation}
\label{eq:delta-hat}
\deltahat=\frac{\widehat b_2-\widehat a^{\,2}}{1-2\widehat a+\widehat b_2},\qquad
\widehat a=\frac{\tr(H_k)}{m},\qquad \widehat b_2=\frac{\tr(H_k^2)}{m}.
\end{equation}

\begin{lemma}[Label-free index]
\label{lem:index}
Let the design satisfy {\upshape(R1)} of Assumption~\ref{ass:ridge}, with $\E\zeta_{1a}^4\le\nu_4$ for every $a$. Then
$0\le\deltahat<1$ and $\E\abs{\deltahat-\delta}\le C'n^{-1/4}$, where $C'$ depends only on $(\lambda,r_{\max},\gamma,\nu_4)$. The same holds
for the average of $\deltahat$ over the folds.
\end{lemma}

The estimate costs one eigenvalue decomposition per fold. The exponent $1/4$ is not sharp: in our simulations the error falls like $1/n$.

\paragraph{The closed form.} We replace $R$ by $\CV$ and $\delta$ by $\deltahat$ in the cross term of Theorem~\ref{thm:ridge}, and add
the naive variance:
\begin{equation}
\label{eq:V-hat}
\widehat V=s_n^2+4\,\CV^2\,\frac{\deltahat(1-\deltahat)^2}{(1-s\deltahat)^3}
=s_n^2\left\{1+\frac{4}{2+\widehat k}\,\frac{\deltahat(1-\deltahat)^2}{(1-s\deltahat)^3}\right\},\qquad s=\frac{K-2}{K-1}.
\end{equation}
The second, \emph{multiplicative} form is Corollary~\ref{cor:ratio} with estimated index and kurtosis.
The corrected interval is $\CV\pm z\,(\widehat V/n)^{1/2}$, where $z$ is a normal quantile, for example $1.96$ for the level $0.95$. For Gaussian data one may also set $\widehat k=0$ in the second form.

\paragraph{Other evaluation losses.} Ridge models may be judged by a function $L$ of the residual other than the square. Then $\CV$ is the mean of the
$L(r_i)$, $s_n^2$ is their sample variance, and the analogue of~\eqref{eq:V-hat} is
\begin{equation}
\label{eq:inf-general}
\widehat V_L=s_n^2+\Bigl(\frac1n\sum_{i=1}^n L'(r_i)\,r_i\Bigr)^{2}\frac{\deltahat(1-\deltahat)^2}{(1-s\deltahat)^3}.
\end{equation}
If $L'$ is Lipschitz, $\Sigma=I$, and the design and the noise are Gaussian, its population version is Theorem~\ref{thm:smooth}
specialised to least-squares training (Remark~\ref{rem:c-losses}\inOAone). For the absolute loss, whose derivative jumps, \eqref{eq:inf-general} is a formal extension
supported by simulation: in six settings the mean of $\widehat V_L$ divided by the measured variance lies between $0.976$ and $1.041$
(Table~\ref{tab:app-phase0}\inOAtwo). We have no coverage theorem for any loss other than the square.

\paragraph{The cross-influence estimator.} The second estimator does not use the ridge law. It imitates the cross term
$m\,\E[\Dinf{j}g(z_i)\,\Dinf{i}g(z_j)]$ of Proposition~\ref{prop:identity}. For $i\in F_k$ and $j\in T_k$ let $A_{ij}$ be the
change of the held-out loss at $z_i$ when $z_j$ enters the training set of fold $k$. With $W_{ij}=x_i^\T(X_k^\T X_k+m\lambda I)^{-1}x_j$,
the Sherman--Morrison formula \citep{sherman1950adjustment} gives
\begin{equation*}
A_{ij}=L(r_i)-L(r_i+\Delta_{ij}),\qquad
\Delta_{ij}=W_{ij}\,\frac{y_j-x_j^\T\betahat_k}{1-W_{jj}} .
\end{equation*}
This is exact when the fit without $z_j$ keeps the penalty $m\lambda$. The estimator sums over ordered pairs:
\begin{equation}
\label{eq:cross-est}
\widehat V_{\mathrm{cross}}=s_n^2+\frac1n\sum_{\substack{(i,j):\ i,j\text{ in}\\ \text{different folds}}}A_{ij}A_{ji}.
\end{equation}
It applies to every learner that ignores the order of its training points and whose leave-one-point-out predictions can be
computed, such as kernel ridge regression. The raw changes $A_{ij}$ differ from the centred influences
$\Dinf{j}g(z_i)$ by the unknown change of the risk $R(\betahat_k)$, which leaves a
bias. A heuristic count, supported by simulation, says that the bias vanishes as $n$ grows (Remark~\ref{rem:c-cross}\inOAone). We have not proved consistency, and Theorem~\ref{thm:coverage} does not cover $\widehat V_{\mathrm{cross}}$.

\subsection{Coverage}
\label{sec:inf-coverage}

\begin{theorem}[Coverage]
\label{thm:coverage}
Let {\upshape(G)} hold. The following bounds are uniform in $z>0$ and in the $K$ that divide $n$.
\begin{enumerate}[label=(\roman*),leftmargin=2.2em,itemsep=2pt,topsep=3pt]
\item (Naive interval)
\begin{equation*}
\Bigl|\,\Prob\bigl(\abs{\CV-\Errfold}\le z\,s_n/\sqrt n\bigr)-\bigl(2\Phi(z/\rho_n)-1\bigr)\Bigr|\le Cn^{-1/4},
\end{equation*}
and $\abs{\rho_n^2-\infl(\delta,K)}\le Cn^{-1/2}$, with $\infl(\delta,K)$ from~\eqref{eq:ratio-gauss}.
\item (Corrected interval) With $\widehat V$ from~\eqref{eq:V-hat},
\begin{equation*}
\Bigl|\,\Prob\bigl(\abs{\CV-\Errfold}\le z\,(\widehat V/n)^{1/2}\bigr)-\bigl(2\Phi(z)-1\bigr)\Bigr|\le Cn^{-1/8}.
\end{equation*}
The same bound holds with $s_n^2\,\infl(\deltahat,K)$ in place of $\widehat V$.
\item (Leave-one-out) For $K=n$, $\sqrt n(\CV-\ErrXY)/\vn$ converges in distribution to $\Normal(0,1)$, with Kolmogorov distance at most $Cn^{-1/3}$. Parts
{\upshape(i)} and {\upshape(ii)} hold with $\ErrXY$ in place of $\Errfold$.
\end{enumerate}
Let {\upshape(L)} hold instead, and put $d_n=n^{-1/2}$ if $K=n$ and $d_n=(1+K)n^{-1/2}$ if $K<n$.
Then the displayed bound of {\upshape(i)} holds with the error $C(n^{-1/4}+d_n)$, and that of {\upshape(ii)}, for $\widehat V$, with the error
$C(n^{-1/8}+d_n)$. The ratio satisfies
$\rho_n^2=1+4\delta(1-\delta)^2/\{(2+k_r)(1-s\delta)^3\}+O(n^{-1/2})$, with $k_r$ as in Corollary~\ref{cor:ratio}.
\end{theorem}

For Gaussian data the limiting coverage of the naive interval is that of Table~\ref{tab:ridge-rho}. Part (ii) says that~\eqref{eq:V-hat} repairs it asymptotically. Under (L) the bounds are
informative for $K=n$ and for $K=o(n^{1/2})$, and only the interval with $\widehat V$ is claimed. The one with $\infl(\deltahat,K)$ does not
have the nominal coverage in the limit when $k_r$ and $\delta$ are both bounded away from $0$. Part (iii) is claimed under (G) only, and it is special to
leave-one-out; for fixed $K$ we claim nothing about $\ErrXY$. The rates $n^{-1/4}$ and $n^{-1/8}$ are not sharp.
A penalty chosen on the same folds is not covered.

\paragraph{Finite samples.} The corrected interval under-covers at moderate $n$. In simulations with seven Gaussian settings, nominal level
$0.95$ and $\lambda=0.1$, it falls short by $3.5$ to $4.3$ percentage points at $n=50$, by $1.7$ to $2.5$ points at $n=100$ and by
$1.0$ to $1.3$ points at $n=200$ (Table~\ref{tab:inf-coverage}\inOAone). The
estimation of $\delta$ does not seem to be the cause: in a setting where both were computed, the coverage of the interval with $\infl(\deltahat,K)$ changes by at most $0.002$ if the true $\delta$ is used.
Two natural causes, which we did not separate, are the positive skewness of $\Un$ and the randomness of $s_n^2$, which moves together with $\CV$.
On real data with heavy-tailed losses the second appears to matter much more (Section~\ref{sec:exp-real}).

\section{Smooth Convex Losses}
\label{sec:smooth}

We now leave least squares. This section gives the limit of $n\Var(\CV-\Errfold)$ when the fold models minimise a smooth convex
loss, with or without a ridge penalty. For least squares it gives back the closed form of Section~\ref{sec:ridge}.

\subsection{Setting}
\label{sec:smooth-setting}

The folds have equal size, so $K$ divides $n$. As before, $m=n(1-1/K)$ and $s=(K-2)/(K-1)$. The data follow the linear model
$y_t=x_t^\T\betastar+\eps_t$, where the noise $\eps_t$ is independent of $x_t$. Let $\ltr$ be a \emph{training loss} with derivative
$\psi=\ltr'$, called the score. For a set $T$ of points,
\begin{equation}
\betahat_T=\arg\min_{b\in\R^p}\Bigl\{\sum_{t\in T}\ltr(y_t-x_t^\T b)+\frac{m\lambda}{2}\norm b^2\Bigr\},
\qquad e_T=\betahat_T-\betastar .
\label{eq:smooth-fit}
\end{equation}
The fold models are $\betahat_k=\betahat_{T_k}$. A refit without one point keeps the constant $m\lambda$. The held-out losses are
$L(y_i-x_i^\T\betahat_k)$, where the \emph{evaluation loss} $L$ may differ from $\ltr$.

\begin{assumption}
\label{ass:smooth}
\begin{enumerate}[label=(A\arabic*),leftmargin=*,itemsep=1pt,topsep=2pt]
\item \emph{(Design.)} The $x_t$ are independent $\Normal(0,I_p)$ vectors.
\item \emph{(Noise.)} The $\eps_t$ are independent with a common law, all moments are finite, and $\Prob(\eps\ne0)>0$.
\item \emph{(Training loss.)} $\ltr$ is convex and twice continuously differentiable, with $\ltr\ge\ltr(0)=0$ and
$\psi(u)\ne0$ for $u\ne0$. Moreover $0\le\psi'\le M_1$, and $\psi'$ is Lipschitz with constant $M_2$.
\item \emph{(Penalty and aspect ratio.)} $p/m\to\aspect$, and one of three cases holds:
\begin{enumerate}[label=(\Alph*),leftmargin=*,topsep=1pt,itemsep=0pt]
\item[(P)] a ridge penalty: $\lambda>0$ is fixed and $\aspect\in(0,\infty)$;
\item[(U)] no penalty and a strongly convex loss: $\lambda=0$, $\psi'\ge c_{\min}>0$ and $\aspect\in(0,1)$;
\item[(B)] no penalty and a bounded score: $\lambda=0$, $\abs\psi\le M_0$, $\psi'(u)>0$ for every $u$, and $\aspect\in(0,1)$.
\end{enumerate}
\item \emph{(Signal.)} $\betastar$ is deterministic and $\norm{\betastar}^2\to\sigen^2\in[0,\infty)$.
\item \emph{(Evaluation loss.)} $L$ is differentiable, $L'$ is Lipschitz, and $\Var L(\eps+aZ)>0$ for every $a>0$, where
$Z\sim\Normal(0,1)$ is independent of $\eps$.
\end{enumerate}
\end{assumption}

The noise need not be symmetric, centred or continuous. Squared loss is covered under (P) and (U). The pseudo-Huber loss
$\eta^2(\sqrt{1+u^2/\eta^2}-1)$ and the log-cosh loss are covered under (P)
and (B), and under (U) after adding a positive multiple of $u^2$. Huber's loss \citep{huber1964robust} and the absolute and quantile losses are \emph{not}
covered as training losses; Section~\ref{sec:critical} treats them by smoothing. As evaluation losses, the squared, pseudo-Huber and Huber losses are allowed. The absolute and zero-one losses are not.

\subsection{The Limit Objects}
\label{sec:smooth-objects}

For $c\ge0$ the \emph{proximal map} $\prox_c(u)$ is the unique $r$ with $r+c\,\psi(r)=u$. The \emph{effective score} is
\begin{equation}
\Psic(u)=u-\prox_c(u)=c\,\psi(\prox_c(u)),\qquad
0\le\Psic'=\frac{c\,\psi'(\prox_c)}{1+c\,\psi'(\prox_c)}\le\frac{cM_1}{1+cM_1}<1 .
\label{eq:smooth-prox}
\end{equation}
If the residual of a point was $u$ before the point joined the training set, it is about $\prox_c(u)$ after, and $\Psic(u)$ is the
part that the fit has absorbed.

Let $W=\eps+\tau Z$, with $Z\sim\Normal(0,1)$ independent of $\eps$. The first two equations determine a pair $(\tau,c)$ in $(0,\infty)^2$:
\begin{align}
\E\bigl[\Psic'(W)\bigr]+\lambda c&=\aspect, \label{eq:P1}\\
\E\bigl[\Psic(W)^2\bigr]+\frac{(\lambda c)^2\sigen^2}{\aspect}&=\aspect\,\tau^2 . \label{eq:P2}
\end{align}
Here $\tau^2$ is the limit of $\norm{e_T}^2$ for one fold model, and $c$ is the limit of the trace of the inverse Hessian of
\eqref{eq:smooth-fit}. So $W$ has the limit law of the residual of one fold model at a new point.

For two fold models we need a pair of residuals. For $0\le q\le\tau^2$ let $(G_1,G_2)$ be a centred Gaussian pair, independent of
$\eps$, with variances $\tau^2$ and covariance $q$, and let $W_a=\eps+G_a$ for $a=1,2$. The third equation determines the \emph{overlap} $q_s$:
\begin{equation}
\aspect\,q_s=s\,\E\bigl[\Psic(W_1)\Psic(W_2)\bigr]_{q=q_s}+\frac{(\lambda c)^2\sigen^2}{\aspect}.
\label{eq:P3}
\end{equation}
It is the limit of $e_{T_k}^\T e_{T_l}$ for $k\ne l$. The law of cross-validation is written with three functionals:
\begin{equation}
\Gamma(q)=\E\bigl[\Psic'(W_1)\Psic'(W_2)\bigr],\qquad
\aL(q)=\E\bigl[L'(W_1)\Psic(W_2)\bigr],\qquad V_L=\Var L(W).
\label{eq:smooth-functionals}
\end{equation}
We call $\aL$ the \emph{cross sensitivity}. We also write $\Gamma_1=\Gamma(\tau^2)=\E[\Psic'(W)^2]$.

Under (A1) to (A5) the system \eqref{eq:P1}--\eqref{eq:P2} has exactly one solution, and \eqref{eq:P3} has exactly one solution
$q_s$ in $[0,\tau^2]$ for each $s\in[0,1]$. It is continuous and non-decreasing in $s$, with $q_1=\tau^2$. Existence for
\eqref{eq:P1}--\eqref{eq:P2} is part of Proposition~\ref{prop:d-one}\inOAone. The rest is proved in
\OAsec{app:d-limit}; for the cases without penalty the argument is completed in \OAsec{app:d-unpen}. We also use the bound
\begin{equation}
\Gamma(q)\le\Gamma_1\le\frac{cM_1}{1+cM_1}\,(\aspect-\lambda c)<\aspect\qquad\text{for }0\le q\le\tau^2 .
\label{eq:smooth-gamma-bound}
\end{equation}

\paragraph{What is known.} The equations are not new. The system \eqref{eq:P1}--\eqref{eq:P2} for one fit is due to
\citet{elkaroui2013robust}. The overlap equation \eqref{eq:P3} is in \citet{bellec2026resampling} without penalty, and in
\citet{koriyama2026precise} for penalised estimators. We prove these limits again under Assumption~\ref{ass:smooth}. The factor $1/(1-s\Gamma(q_s)/\aspect)$ below can also be read off from the
derivative of the fixed-point map of \citet{bellec2026resampling}. What we add is the law for the variance of cross-validation, uniformly in the number of folds.

\subsection{The Law}
\label{sec:smooth-law}

\begin{theorem}[Smooth convex loss with a ridge penalty]
\label{thm:smooth}
Let Assumption~\ref{ass:smooth} hold with case~\textup{(P)}. Let $K=K_n\in\{2,\dots,n\}$ divide $n$, with $(K-2)/(K-1)\to s\in[0,1]$, and
let $i,j$ be in different folds. Then
\begin{align}
m\,\E\bigl[\Dinf{j}g(z_i)\,\Dinf{i}g(z_j)\bigr]&\longrightarrow\frac{\aL(q_s)^2}{\aspect-s\Gamma(q_s)},
\qquad\qquad \E g^2\longrightarrow V_L, \label{eq:smooth-cross}\\
n\Var(\CV-\Errfold)&\longrightarrow V_L+\frac{\aL(q_s)^2}{\aspect-s\Gamma(q_s)}, \label{eq:smooth-law}\\
\infl&\longrightarrow\infl_{\infty}(\aspect,s):=1+\frac{\aL(q_s)^2}{(\aspect-s\Gamma(q_s))\,V_L}. \label{eq:smooth-ratio}
\end{align}
The convergence is uniform in the number of folds. If $p/n\to\gamma\in(0,\infty)$ and $\aspect_K=(p/n)K/(K-1)$, $s_K=(K-2)/(K-1)$, then
\begin{equation}
\sup_{2\le K\le n,\ K\mid n}\bigl|\infl-\infl_{\infty}(\aspect_K,s_K)\bigr|\longrightarrow0,
\label{eq:smooth-uniform}
\end{equation}
and the same holds for the cross term in \eqref{eq:smooth-cross} and for the variance in \eqref{eq:smooth-law}, with their limits
evaluated at $(\aspect_K,s_K)$.
\end{theorem}

\begin{theorem}[Smooth convex loss without penalty]
\label{thm:smooth-unpen}
Let Assumption~\ref{ass:smooth} hold with case~\textup{(U)} or case~\textup{(B)}. Then \eqref{eq:smooth-cross}, \eqref{eq:smooth-law} and
\eqref{eq:smooth-ratio} hold with $\lambda=0$. For every $\aspect_{\max}<1$, the uniform statements of Theorem~\ref{thm:smooth} hold with the
supremum restricted to the $K$ with $\aspect_K\le\aspect_{\max}$.
\end{theorem}

The naive variance thus misses a term of order one, for every number of folds
up to leave-one-out. The signal enters only through $\sigen^2$, and not at all without penalty. The noise enters through its
whole law. The proofs are in \OAsec{app:smooth}.

The scope is limited. There is no rate, no limiting distribution
and no estimator of $\infl_\infty$, so the theorems alone do not give a confidence interval. The Gaussian design matters: for
elliptical designs the system itself changes \citep{elkaroui2018impact}, and the law is false in general. Noise that is
independent of $x$ excludes classification.

\subsection{Interpretation: Influence Passed on Through Shared Points}
\label{sec:smooth-interpretation}

The cross term in \eqref{eq:smooth-law} is a product of two factors:
\begin{equation}
\frac{\aL(q_s)^2}{\aspect-s\Gamma(q_s)}=\frac{\aL(q_s)^2}{\aspect}\;\calA(s),\qquad
\calA(s)=\frac{1}{1-s\Gamma(q_s)/\aspect}=\sum_{r=0}^\infty\Bigl(\frac{s\,\Gamma(q_s)}{\aspect}\Bigr)^r .
\label{eq:smooth-amplification}
\end{equation}
The first factor is the direct effect. The point $z_j$ moves the fold model that evaluates $z_i$, the point $z_i$ moves the
model that evaluates $z_j$, and $\aL$ measures how much each held-out loss reacts.

We call $\calA(s)$ the \emph{amplification factor}. A new point changes the residuals of the other training points a little. Each of
them then pulls on the fit a little differently, and so passes the influence on. A passage counts for the covariance only if it
happens in both fold models, that is, through a point that they share. This gives the factor $s$. The two responses of the shared
point have slopes $\Psic'(W_1)$ and $\Psic'(W_2)$, and this gives the factor $\Gamma(q_s)/\aspect$. The term of index $r$ in the
geometric series collects the influence that has passed through $r$ shared points. The sum is the expected total size of a
branching process with $s\Gamma(q_s)/\aspect$ offspring per individual on average.

The process is subcritical, because $\Gamma(q_s)/\aspect<1$. The bound \eqref{eq:smooth-gamma-bound} shows two separate reasons.
Since $\psi'$ is bounded, $\Psic'<1$, so no point passes on all the influence that it receives. And a ridge penalty replaces
$\aspect$ by the smaller number $\aspect-\lambda c$. For least absolute deviations without penalty both reasons are absent, and the
mean number of offspring reaches one at $s=1$ (Section~\ref{sec:critical}).

\subsection{Consequences}
\label{sec:smooth-consequences}

\begin{corollary}[Squared evaluation loss]
\label{cor:squared}
Let the assumptions of Theorem~\ref{thm:smooth} or~\ref{thm:smooth-unpen} hold with $L(u)=u^2$ and $\E\eps=0$. Put $\sigma^2=\E\eps^2$ and
$c_4(\eps)=\E\eps^4-3\sigma^4$.
\begin{enumerate}[label=(\alph*),leftmargin=*,itemsep=1pt,topsep=2pt]
\item \emph{(General noise.)} $\aL(q)=2\bigl(\E[\eps\Psic(W)]+q(\aspect-\lambda c)\bigr)$ and $V_L=2(\sigma^2+\tau^2)^2+c_4(\eps)$.
\item \emph{(Gaussian noise.)} With $c_{12}=(\sigma^2+q_s)/(\sigma^2+\tau^2)$, the correlation of the residuals of two fold models at a new point,
\begin{equation}
\infl_{\infty}(\aspect,s)=1+\frac{2(\aspect-\lambda c)^2\,c_{12}^2}{\aspect-s\Gamma(q_s)} .
\label{eq:smooth-gauss}
\end{equation}
\item \emph{(Least squares with ridge.)} For $\ltr(u)=u^2/2$ the limit is $\infl_\infty=1+4\delta(1-\delta)^2/\{(2+k_r)(1-s\delta)^3\}$, where
$k_r=c_4(\eps)/R^2$, and $\delta$, $B$, $R$ are given by \eqref{eq:ridge-isotropic} and \eqref{eq:ridge-BR} with $\sigen^2$ in place of
$\norm{\betastar}^2$. For Gaussian noise this is \eqref{eq:ratio-gauss}.
\end{enumerate}
\end{corollary}

Part (c) recovers the closed form of Section~\ref{sec:ridge} (Theorem~\ref{thm:ridge}) for an isotropic Gaussian design, by a
different proof and without a rate. It also allows $\lambda=0$ when $\aspect<1$, and then $\delta=\aspect$. One factor
$1/(1-s\delta)$ is the amplification. The other two come from the overlap, because $\sigma^2+q_s=(\sigma^2+B)/(1-s\delta)$.

\begin{corollary}[A bound uniform in $K$]
\label{cor:bound}
Under the assumptions of Theorem~\ref{thm:smooth} or~\ref{thm:smooth-unpen}, for every $s\in[0,1]$,
\begin{equation*}
\infl_{\infty}(\aspect,s)-1\le(1+cM_1)\,\frac{\tau^2\,\E[L'(W)^2]}{V_L}.
\end{equation*}
For $L(u)=u^2$ and $\E\eps=0$ this gives $\infl_{\infty}(\aspect,s)\le\infl_{\infty}(\aspect,1)\le3+2cM_1$. Here $c\le\aspect/\lambda$ in case~\textup{(P)} and
$c\le\aspect/(c_{\min}(1-\aspect))$ in case~\textup{(U)}.
\end{corollary}

For a fixed smooth loss the ratio is thus bounded, however many folds are used. Section~\ref{sec:critical} shows that no bound
holds for all smooth losses at once.

\begin{corollary}[Leave-one-out and the model fitted on all the data]
\label{cor:smooth-loo}
Under the assumptions of Theorem~\ref{thm:smooth} or~\ref{thm:smooth-unpen}, let $K=n$, so that $\aspect=\lim p/n$ and $s=1$.
\begin{enumerate}[label=(\alph*),leftmargin=*,itemsep=1pt,topsep=2pt]
\item $\displaystyle\infl\to1+\frac{(\E[L'(W)\Psic(W)])^2}{(\aspect-\Gamma_1)V_L}$. For the squared evaluation loss and centred Gaussian noise the limit is
$1+2(\aspect-\lambda c)^2/(\aspect-\Gamma_1)$, which is $(1+\delta)/(1-\delta)$ for least squares with ridge.
\item Let $\ErrXY$ be the risk of the model fitted on all $n$ points, with penalty constant $n$ or $n-1$ in place of $m$. Then
$\Errfold-\ErrXY=O(1/n)$ in every $L^k$, and $n\,\E(\CV-\ErrXY)^2$ has the same limit as $n\Var(\CV-\Errfold)$.
\end{enumerate}
\end{corollary}

So for leave-one-out, but not for a fixed number of folds, the law concerns the model that the user keeps. For unpenalised logistic
regression, which our assumptions exclude, the preprint of \citet{park2026single} gives a variance of the same form, and we claim no
priority for leave-one-out.

\begin{corollary}[Small aspect ratio]
\label{cor:smallkappa}
Let $\lambda=0$, in case \textup{(U)} or~\textup{(B)}, let $L(u)=u^2$ and let the noise be centred Gaussian. Fix the training loss and the
law of $\eps$. As $\aspect\to0$, uniformly in $s\in[0,1]$, $\infl_{\infty}(\aspect,s)=1+2\aspect+o(\aspect)$.
\end{corollary}

So without penalty the relative excess is $2p/m$ to first order, whatever the loss. The limit is first $n\to\infty$ and then $\aspect\to0$. It says nothing about sequences
with $p/n\to0$. Extensions are in \OAsec{app:d-corollaries}.

\begin{corollary}[Monotonicity]
\label{cor:monotone}
\begin{enumerate}[label=(\alph*),leftmargin=*,itemsep=1pt,topsep=2pt]
\item Under the assumptions of Theorem~\ref{thm:smooth} or~\ref{thm:smooth-unpen}, let $L$ be convex and $\aL(0)\ge0$. Then $s\mapsto\infl_{\infty}(\aspect,s)$ is non-decreasing on
$[0,1]$ for fixed $\aspect$. The condition $\aL(0)\ge0$ holds for $L(u)=u^2$ when $\E\eps=0$, and also when $\ltr$ and $L$ are both even.
\item For fixed $p/n$, the map $K\mapsto\infl_{\infty}(\aspect_K,s_K)$ need not be monotone. For least squares without penalty, centred Gaussian noise and $p/n=0.2$ it
equals $1.288$, $1.479$, $1.524$, $1.520$, $1.511$, $1.505$ for $K=2,3,5,10,20,50$, and $1.500$ for $K=n$.
\end{enumerate}
\end{corollary}

Part (a) keeps the training size $m$ fixed. A user who changes $K$ at fixed $n$ changes $m$ as well, and the two
effects can compete.

\subsection{General Covariance}
\label{sec:smooth-gencov}

\begin{proposition}[General covariance without penalty]
\label{prop:gencov}
Let $x_t=\Sigma^{1/2}\zeta_t$ with $\zeta_t\sim\Normal(0,I_p)$ and $\Sigma$ positive definite, and let $\lambda=0$. Then the centred losses $g_i$ and $\CV-\Errfold$ have the same joint law
as in the isotropic model with $\betastar=0$. Consequently Theorem~\ref{thm:smooth-unpen} holds without \textup{(A5)}, with the same limits, for every sequence of
positive definite matrices $\Sigma=\Sigma_n$ and every sequence of vectors $\betastar$.
\end{proposition}

\begin{remark}[With a ridge penalty]
\label{rem:smooth-ridge-general}
With a penalty, a formal derivation, which is not a proof, suggests that the law keeps its form: $\tau$, $c$ and $q_s$ solve a modified
system with an effective penalty $\mu$, and
\begin{equation}
m\,\E\bigl[\Dinf{j}g(z_i)\,\Dinf{i}g(z_j)\bigr]\approx\frac{\aL(q_s)^2}{\aspect_\Sigma-s\Gamma(q_s)},\qquad
\aspect_\Sigma=\frac{\dfone(\mu)^2}{m\,\dftwo(\mu)} .
\label{eq:smooth-gencov}
\end{equation}
The derivation and a simulation are in \OAsec{app:d-gencov}. For least squares this is a theorem: \eqref{eq:smooth-gencov}
then gives the cross term of Theorem~\ref{thm:ridge}, which also covers non-Gaussian designs.
\end{remark}

\subsection{Idea of the Proof}
\label{sec:smooth-idea}

By the identity \eqref{eq:identity} it is enough to find the limits of $\E g^2$ and of the cross term. We sketch the second one under (P).

First, the response of the fit to one point. Let $\tilde r_j$ be the residual of $z_j$ under the fit without $z_j$, and let $S^-$ be
the Hessian of that fit. As in \citet{elkaroui2018impact}, adding $z_j$ moves the fit by $\psi(\prox_c(\tilde r_j))\,(S^-)^{-1}x_j$, up
to a smaller error. The first-order effect on the held-out loss at $z_i$ is the main term of $\Dinf{j}g(z_i)$.

Second, factorisation over the two points. Let $A_1$ and $A_2$ be the inverse Hessians of the two fold models, both computed
without $z_i$ and $z_j$. Given all the other data, $z_i$ and $z_j$ are independent, and $A_1$, $A_2$ are fixed. The conditional mean
of the product of the two main terms is $a_i\,a_j\,\tr(A_1A_2)+O(m^{-2})$, where $a_i$ and $a_j$ both converge to $\aL(q_s)/c$.

Third, the two-model trace. Write $\tr A_2=\tr(A_1S_1A_2)$ with $S_1=A_1^{-1}$, and expand $S_1$ over the training points of the
first model. Removing a point changes a Hessian by one rank-one term, up to a small error, because $\psi'$ is Lipschitz. A point of the first model alone then contributes $\Psic'(W_1)$, and a shared point
contributes $\Psic'(W_1)(1-\Psic'(W_2))$. With \eqref{eq:P1}, the sum gives $m\tr(A_1A_2)\to c^2/(\aspect-s\Gamma(q_s))$, and
\eqref{eq:smooth-cross} follows.

Sums over training points are replaced by expectations through a law of large numbers for leave-one-out quantities
(Lemma~\ref{lem:d-lln}\inOAone). The limits are then identified by the uniqueness of the solution, which gives no rate. Without penalty the Hessian has no deterministic
lower bound, but outside a very rare event it is at least a constant times $m$ (\OAsec{app:d-unpen}).

\section{Non-Smooth Losses and Critical Learners}
\label{sec:critical}

Section~\ref{sec:smooth} needs a derivative $\psi'$ that is Lipschitz, because the proof follows the Hessian of the fit when a point is added or
removed. Huber's loss has a score with corners. The absolute and quantile losses have no useful Hessian at all. This section extends the law to
such losses for a fixed number of folds, and shows that losses without curvature behave differently when the number of folds is large.

\subsection{From Smooth to Non-Smooth Losses}
\label{sec:critical-ridge}

\begin{assumption}
\label{ass:nonsmooth}
The training loss and the noise satisfy the following.
\begin{enumerate}[leftmargin=2.2em,itemsep=1pt,topsep=2pt]
\item[(C)] \emph{(Training loss.)} $\ltr$ is convex and Lipschitz, with $\ltr(0)=0$ and $\ltr(u)>0$ for $u\ne0$.
\item[(N)] \emph{(Noise at the kinks.)} $\Prob(\eps\in\mathcal N_{\ltr})=0$, where $\mathcal N_{\ltr}$ is the countable set of points at which $\ltr$ is not differentiable.
\end{enumerate}
\end{assumption}

Huber's loss satisfies (C), and also (N), because it has no kink. Condition (C) also holds for the \emph{two-slope} losses
\begin{equation}
\ltr(u)=\omega_+\max(u,0)+\omega_-\max(-u,0),\qquad \omega_+,\omega_->0 .
\label{eq:critical-twoslope}
\end{equation}
The choice $\omega_+=\omega_-=1$ is least absolute deviations. The choice $\omega_+=\nu$, $\omega_-=1-\nu$ is quantile regression at level $\nu$
\citep{koenker1978regression}, here without an intercept. For two-slope losses (N) says that $\Prob(\eps=0)=0$.

The limit objects of Section~\ref{sec:smooth-objects} keep their meaning. The proximal map is now
$\prox_c(u)=\arg\min_r\{\ltr(r)+(u-r)^2/(2c)\}$, and $\Psic(u)=u-\prox_c(u)$ is still non-decreasing and $1$-Lipschitz. So $\Psic'$ exists
almost everywhere, which is enough because $W$ has a density. For a two-slope loss, $\Psic(u)$ is $u$ clipped to $[-c\,\omega_-,c\,\omega_+]$.

The passage from smooth to non-smooth losses rests on a comparison of two rules on the same data. Write
$\vn=\{n\Var(\CV-\Errfold)\}^{1/2}$ and $N_n=(\E g^2)^{1/2}$, so that $\infl=\vn^2/N_n^2$.

\begin{lemma}[Exchange inequality]
\label{lem:exchange}
Let $z_1,\dots,z_n$ be i.i.d., with $K$ fixed folds of equal size. Let $A$ and $B$ be two learning rules, each using the same map on every fold.
If they are randomised, let the pair of their randomisations be independent of the data. Let the evaluation loss have a finite mean at each fold model,
and let the centred held-out losses $g_i^A$, $g_i^B$ have finite second moments. Then, with $D=g_1^A-g_1^B$,
\begin{equation}
\abs{\vn^A-\vn^B}\le(K\,\E D^2)^{1/2},\qquad \abs{N_n^A-N_n^B}\le(\E D^2)^{1/2}.
\label{eq:critical-exchange}
\end{equation}
\end{lemma}

The lemma needs no smoothness and no model for the data. Within a fold the differences are uncorrelated, and the Cauchy--Schwarz
inequality over the $K$ folds gives the factor $K$. For one rule this is the argument of \citet{blum1999beating}. This factor is
why the theorems below are for a fixed number of folds.

\begin{theorem}[Non-smooth loss with a ridge penalty]
\label{thm:nonsmooth-ridge}
Let \textup{(A1)}, \textup{(A2)}, \textup{(A4)} in case~\textup{(P)}, \textup{(A5)} and \textup{(A6)} of Assumption~\ref{ass:smooth} hold, and let
Assumption~\ref{ass:nonsmooth} replace \textup{(A3)}. Let $K\ge2$ be fixed, $s=(K-2)/(K-1)$, and $n\to\infty$ along multiples of $K$.
Then \eqref{eq:P1}--\eqref{eq:P2} has exactly one solution $(\tau,c)$ in $(0,\infty)^2$, \eqref{eq:P3} has exactly one solution
$q_s$, with $0\le q_s<\tau^2$, and
\begin{equation}
\E g^2\to V_L,\qquad
n\Var(\CV-\Errfold)\to V_L+\frac{\aL(q_s)^2}{\aspect-s\Gamma(q_s)},\qquad
\infl\to1+\frac{\aL(q_s)^2}{(\aspect-s\Gamma(q_s))\,V_L}.
\label{eq:critical-ridge-law}
\end{equation}
\end{theorem}

This is the law of Theorem~\ref{thm:smooth}, written with the non-smooth score. It covers the Huber, absolute and quantile losses, but
$K$ is fixed, and there is no uniformity in $K$. Noise with an atom at a kink is treated in Proposition~\ref{prop:e-atoms}\inOAone.

\paragraph{Idea of the proof.} With a ridge penalty the objective is $m\lambda$-strongly convex. So if two losses satisfy
$\sup\abs{\ltr_1-\ltr_2}\le r$, their fits satisfy $\norm{\betahat^1-\betahat^2}^2\le2r/\lambda$ for \emph{every} data set. We smooth $\ltr$ a little,
apply Theorem~\ref{thm:smooth} to the smooth loss, carry the result back with Lemma~\ref{lem:exchange}, and let the smoothing tend to zero.

\subsection{Which Losses Are Critical}
\label{sec:critical-criterion}

By \eqref{eq:smooth-amplification}, the growth of the limit in $K$ is governed by the amplification factor $\calA(s)$ at $s=(K-2)/(K-1)$.

\begin{theorem}[Criterion; a statement about the limit law]
\label{thm:criterion}
Let $\ltr$ be convex and $\lambda\ge0$. Fix $\aspect>0$, with $\aspect<1$ if $\lambda=0$, and suppose that \eqref{eq:P1}--\eqref{eq:P2}
has a solution with $\tau>0$ and $c>0$. Let $\calA(s)=\aspect/(\aspect-s\Gamma(q_s))$ with $s=(K-2)/(K-1)$.
\begin{enumerate}[label=(\alph*),leftmargin=*,itemsep=1pt,topsep=2pt]
\item The supremum over the number of folds is
\begin{equation}
\sup_{K\ge2}\calA(s)=\frac{\aspect}{\lambda c+\E[\Psic'(W)(1-\Psic'(W))]} .
\label{eq:critical-sup}
\end{equation}
It is infinite if and only if $\lambda=0$ and $\ltr''=0$ almost everywhere. If $\ltr'$ is piecewise $C^1$ with finitely many pieces, the second condition
means that $\ltr$ is piecewise linear.
\item There is a finite constant $C$, which depends on the loss, on $\lambda$, on $\aspect$, on the law of the noise and, if $\lambda>0$, on $\sigen$, such that $\calA(s)\le C\,(K-1)^{1/3}$ for all $K\ge2$.
\end{enumerate}
\end{theorem}

The overlap $q_s$ exists for every convex loss (Lemma~\ref{lem:e-overlap}\inOAone). The theorem concerns the limit formula at a fixed aspect ratio $p/m$. It becomes a statement
about an estimator only where a limit theorem is available, and it says nothing about leave-one-out.

We call a learner \emph{critical} if $\calA(s)$ is unbounded in $K$. In the language of Section~\ref{sec:smooth-interpretation}, the branching process then has one offspring per
individual on average at $s=1$. The reason is visible in \eqref{eq:critical-sup}. Without a penalty and without curvature, $\Psic'$ is $0$ or $1$. A training point is either
interpolated (its residual sits at a kink of the loss), and then it passes the whole influence on, or it passes on nothing. Corners in the score are not enough: Huber's loss has a bounded factor, because it is curved near zero.
Part~(b) says that $1/3$ is the largest possible growth exponent. It uses an isoperimetric inequality of \citet{borell1985geometric}. Without penalty, piecewise-linear losses with finitely many kinks attain it (Lemma~\ref{lem:e-asymptote} and \eqref{eq:e-3-1}\inOAone).

\subsection{Least Absolute Deviations and Quantile Regression}
\label{sec:critical-lad}

We now remove the penalty. The limit objects for $\lambda=0$ carry the index $0$. For Gaussian noise they are explicit. Let $R_0=\sigma^2+\tau_0^2$. For least absolute deviations,
\begin{equation}
z_0=\Phi^{-1}\Bigl(\frac{1+\aspect}2\Bigr),\quad
\mathsf g(z)=\E\min(Z^2,z^2),\quad
\tau_0^2=\frac{\sigma^2\,\mathsf g(z_0)}{\aspect-\mathsf g(z_0)},\quad
c_0=z_0\sqrt{R_0} .
\label{eq:critical-lad-objects}
\end{equation}
Let $(W_1,W_2)$ be a centred Gaussian pair with variances $R_0$ and covariance $\sigma^2+q$. Let $\Pi_0(q)=\Prob(\abs{W_1}<c_0,\,\abs{W_2}<c_0)$, and let $q_s^0$ be the root of
$\aspect q=s\,\E[\clip_{c_0}(W_1)\clip_{c_0}(W_2)]$, where $\clip_c(u)$ is $u$ clipped to $[-c,c]$.

\begin{theorem}[No penalty, fixed number of folds]
\label{thm:lad}
Let the training loss be a two-slope loss \eqref{eq:critical-twoslope} without penalty, with any measurable choice of the minimiser, the same on every fold. Let \textup{(A1)} and
\textup{(A6)} hold, let $\eps_t\sim\Normal(0,\sigma^2)$ with $\sigma>0$, let $\betastar$ be arbitrary, and let $p/m\to\aspect\in(0,1)$. Let $K\ge2$ be fixed and $n\to\infty$ along multiples of $K$.
Then \eqref{eq:critical-ridge-law} holds with $\lambda=0$, and the system \eqref{eq:P1}--\eqref{eq:P3} has exactly one solution at $\lambda=0$. In particular, for least absolute deviations and
$L(u)=u^2$,
\begin{equation}
\infl\longrightarrow\infl_0(\aspect,s):=1+\frac{2\aspect\,c_{12}^2}{1-s\,\Pi_0(q_s^0)/\aspect},\qquad
c_{12}=\frac{\sigma^2+q_s^0}{\sigma^2+\tau_0^2},\qquad s=\frac{K-2}{K-1}.
\label{eq:lad-formula}
\end{equation}
The proof takes one external result as given: the convex Gaussian min-max theorem, in the form stated by \citet{thrampoulidis2018precise}.
\end{theorem}

This is a statement about the estimator, not about a smooth approximation of it. By regression equivariance (Remark~\ref{rem:e-lad}\inOAone), it also holds for $x_t\sim\Normal(0,\Sigma)$
with any positive definite $\Sigma$. At $K=2$ it agrees with Theorem~\ref{thm:twofold}. It does not cover an intercept, non-Gaussian noise, the absolute loss as evaluation loss, or a
number of folds that grows with $n$ at a stated rate. For a level $\nu\ne1/2$ the fit without intercept does not estimate the conditional quantile; the theorem describes the variance all the same.

\paragraph{Idea of the proof.} We add a ridge penalty centred at $\betastar$, which is allowed in a proof, and apply Theorem~\ref{thm:nonsmooth-ridge} to the penalised fit. The errors $e_\lambda$ and $e_0$ of the
penalised and the unpenalised fit satisfy $\norm{e_\lambda-e_0}^2\le\norm{e_0}^2-\norm{e_\lambda}^2$ for every data set.
This inequality and the use of a small ridge penalty are due to \citet{bellec2025error} and earlier work cited there. The min-max theorem
\citep{thrampoulidis2015regularized,thrampoulidis2018precise} shows that $\norm{e_0}\to\tau_0$, and the limit of $\norm{e_\lambda}$ tends to $\tau_0$ as $\lambda\to0$. So the two
fits are close, and Lemma~\ref{lem:exchange} transfers the law.

\begin{corollary}[Growth in the number of folds]
\label{cor:lad-growth}
In the setting of Theorem~\ref{thm:lad} let $L(u)=u^2$. Let $f_0$ be the density of $\Normal(0,R_0)$ and put
\begin{equation}
F_1=f_0(c_0\,\omega_+)+f_0(-c_0\,\omega_-),\qquad \Cstar=\Cstar(\aspect)=\frac{2\,\tau_0F_1}{3\sqrt\pi\,\aspect}.
\label{eq:critical-cstar}
\end{equation}
If $p/m\to\aspect$ with the same $\aspect\in(0,1)$ for every $K$, then
\begin{equation}
\lim_{K\to\infty}\ \lim_{n\to\infty}\ \frac{\infl-1}{(K-1)^{1/3}}=\frac{4\aspect}{3}\,\Cstar(\aspect)^{-2/3} .
\label{eq:growth}
\end{equation}
If instead $p/n\to\gamma\in(0,1)$, then for $K>1/(1-\gamma)$ the inner limit exists, and the same holds with $\gamma$ in place of $\aspect$ on the right. In both cases $\sup_K\lim_n\infl=\infty$.
\end{corollary}

The order of the limits matters: first $n$, then $K$. There is also some sequence $K_n\to\infty$ along which $\infl$ grows at this rate, but the proof does not tell how slow it must be. The relative error of the asymptote is of order $(K-1)^{-2/3}$. For least absolute deviations with $p/m=0.25$ the asymptotic excess is $19$ percent too high at $K=10$, so for moderate $K$ one should use \eqref{eq:lad-formula}.

\begin{table}[t]
\centering
\small
\begin{tabular}{@{}llcccccc@{}}
\toprule
 & Learner & $K=2$ & $5$ & $10$ & $20$ & $50$ & $\sup_K$ \\
\midrule
$p/m=0.25$ & least squares & $1.281$ & $1.524$ & $1.598$ & $1.633$ & $1.653$ & $1.667$ \\
 & least absolute deviations & $1.219$ & $1.535$ & $1.767$ & $2.031$ & $2.478$ & $\infty$ \\
\addlinespace
$p/n=0.25$ & least squares & $1.250$ & $1.658$ & $1.678$ & $1.675$ & $1.671$ & $1.678$ \\
 & least absolute deviations & $1.162$ & $1.637$ & $1.857$ & $2.097$ & $2.518$ & $\infty$ \\
\bottomrule
\end{tabular}
\caption{Limits of $\infl$ as $n\to\infty$, without penalty, for Gaussian noise and the squared evaluation loss. In the upper block $p/m=0.25$ for every $K$. In the lower block $p/n=0.25$ for every $K$, so $\aspect=0.25\,K/(K-1)$.}
\label{tab:critical-values}
\end{table}

Table~\ref{tab:critical-values} compares the limits. With five folds the two learners are close, with ten the difference is visible, and with fifty it is large. For few folds the order can be reversed, and more strongly at a larger aspect ratio: for $p/m=0.5$ and $K=5$ the limit is $1.827$ for least absolute deviations and $2.024$ for least squares.

\subsection{A Small Penalty, or a Little Smoothing, Caps the Growth}
\label{sec:critical-cap}

The distance of a learner from criticality is measured by $\gap=1/\calA(1)=(\aspect-\Gamma_1)/\aspect$.

\begin{theorem}[Two-slope loss with a small ridge penalty]
\label{thm:lad-ridge}
Let the training loss be a two-slope loss with penalty $\lambda>0$. Let \textup{(A1)} and \textup{(A5)} hold, let the noise be $\Normal(0,\sigma^2)$ with $\sigma>0$, let $L(u)=u^2$, and let $p/m\to\aspect\in(0,1)$, the same for every $K$.
Then $r_\lambda(K):=\lim_{n}\infl$ exists for every fixed $K\ge2$. Let $c_\lambda$ be the value of $c$ in \eqref{eq:P1}--\eqref{eq:P2}, and let $c_0$ and $\Cstar$ be as above.
\begin{enumerate}[label=(\alph*),leftmargin=*,itemsep=1pt,topsep=2pt]
\item As $\lambda\to0$, $r_\lambda(K)$ tends to the limit without penalty in Theorem~\ref{thm:lad}, for every $K$.
\item $r_\lambda(K)$ is non-decreasing in $K$, and $\sup_Kr_\lambda(K)=1+2(\aspect-\lambda c_\lambda)^2/(\lambda c_\lambda)$. This is finite, and equal to
$\{2\aspect^2/(c_0\lambda)\}(1+o(1))$ as $\lambda\to0$.
\item Here $\gap=\lambda c_\lambda/\aspect$. Put $K_\star(\lambda)=\Cstar^2/\gap^3=\Cstar^2(\aspect/c_0)^3\lambda^{-3}(1+o(1))$. For every $\vartheta>0$ there are $\varpi>0$, $K_0$ and $\lambda_\star>0$ such that, for all $\lambda\le\lambda_\star$,
\begin{align*}
\Bigl|\frac{r_\lambda(K)-1}{\frac{4\aspect}3\Cstar^{-2/3}(K-1)^{1/3}}-1\Bigr|&\le\vartheta\quad\text{if }K_0\le K-1\le\varpi K_\star(\lambda),\\
\Bigl|\frac{r_\lambda(K)-1}{2\aspect/\gap}-1\Bigr|&\le\vartheta\quad\text{if }K-1\ge K_\star(\lambda)/\varpi .
\end{align*}
\end{enumerate}
\end{theorem}

So the ratio first grows as if there were no penalty. Beyond a number of folds of order $\lambda^{-3}$, which is an order of magnitude and not a sharp point, it saturates at a level of order $1/\lambda$. The limit in
$n$ is taken first, so the statement presupposes $n$ much larger than $\lambda^{-3}$.

\paragraph{The same picture for smooth losses.} The growth is not a peculiarity of kinks. Take the pseudo-Huber loss of Section~\ref{sec:smooth-setting} divided by $\eta$, that is $\sqrt{\eta^2+u^2}-\eta$, with a ridge penalty $\lambda$,
Gaussian noise, $L(u)=u^2$ and a fixed $\aspect\in(0,1)$. As $(\eta,\lambda)\to(0,0)$, the limits given by Theorem~\ref{thm:smooth} tend to those of least absolute deviations, for every fixed $K$. Moreover
$\gap=(\lambda c_0/\aspect+\Lambda\,\eta^{2/3})(1+o(1))$ with an explicit constant $\Lambda$. The factor $\calA(s)$ follows the critical growth until $K$ reaches the order $\gap^{-3}$, and then saturates at $1/\gap$
(Theorem~\ref{thm:e-approach}\inOAone, a statement about the limit law). So no bound on $\infl_\infty$ holds uniformly over smooth losses. Along suitable sequences of smooth learners with $K_j\to\infty$ and $n_j\to\infty$, $\infl-1$ is asymptotic to $\frac{4\aspect}3\Cstar^{-2/3}K_j^{1/3}$ (Corollary~\ref{cor:e-approach}\inOAone).

\subsection{Leave-One-Out: a Conjecture}
\label{sec:critical-loo}

At leave-one-out Lemma~\ref{lem:exchange} gives nothing, because its factor $K$ equals $n$. We have a derivation and simulations (Section~\ref{sec:exp-nonsmooth}), but no proof. Let $W'$ be an independent copy of $W=\eps+\tau_0Z$, let $\Psic$ be taken at $c=c_0$, and put
$a=L'(W)\Psic(W)$ and $a'=L'(W')\Psic(W')$. Define
\begin{equation}
\chi_L=\frac{(2\aspect\tau_0^2)^{1/3}\;\E\bigl[a\,a'\,\{\Psic(W)^2+\Psic(W')^2\}^{-1/3}\bigr]}{(\E a)^2} .
\label{eq:critical-chi}
\end{equation}

\begin{conjecture}[Leave-one-out]
\label{conj:lad-loo}
Let the training loss be a two-slope loss without penalty, with isotropic Gaussian design and Gaussian noise. Let $K=n$ and $p/n\to\aspect\in(0,1)$. Let $L$ be as in \textup{(A6)}, or the training loss itself. Then
\begin{equation}
\infl-1\;\sim\;\chi_L\;\frac{(\E a)^2}{\aspect V_L}\;\frac23\,\Cstar^{-2/3}\,n^{1/3}.
\label{eq:loo-law}
\end{equation}
For least absolute deviations and $L(u)=u^2$ the right side is $\chi(\aspect)\,\frac{4\aspect}3\Cstar^{-2/3}n^{1/3}$, with $\chi=0.978$, $0.946$, $0.892$ at $\aspect=0.1$, $0.25$, $0.5$.
\end{conjecture}

If this is right, the error of leave-one-out is of order $n^{-1/3}$ and not $n^{-1/2}$, and the naive standard error is too small by a factor of order $n^{1/6}$. The exponent is the one obtained by
putting $K=n$ in \eqref{eq:growth}, but the constant is smaller, by the factor $\chi_L$.

\paragraph{Where it comes from.} Two leave-one-out models differ by two training points only, so we need the response of the fit to one point. Suppose the fit moves by a vector of length $h$. The residuals move by about $h$,
and a fraction of order $h$ of the points enters or leaves the interpolated set. For each of them the change of the residual times the change of the score
is of order $h^2$, so the sum is of order $m\,h^3$. It must balance what the added points contribute. For any convex loss
without penalty there is an exact identity of this kind. Evaluated with Gaussian shifts it gives the law
\begin{equation}
c_3\,m\,h^3=\sum_{j}\Psic(\tilde r_j)^2,\qquad c_3=\sqrt{2/\pi}\;F_1/3 ,
\label{eq:critical-tilt}
\end{equation}
where the sum runs over the points that the two fits do not share, and $\tilde r_j$ is the residual of such a point before it is added. So one point moves the fit by order $n^{-1/3}$, and not $n^{-1/2}$ as for a smooth loss.
We assume that the law holds from a positive fraction of the points down to a single one, and that the increments of the response are stationary and isotropic. Neither assumption is proved. With large folds the sum
runs over many points and is close to its mean, which gives back \eqref{eq:growth}. At leave-one-out it has two terms, which are correlated with the weights $a$ and $a'$. This is the factor $\chi_L$.

\paragraph{When the growth is visible.} For small $\aspect$ the noise level cancels, $\chi\to1$, and \eqref{eq:loo-law} for least absolute deviations and squared evaluation becomes $\infl-1\approx2.56\,\aspect^{4/3}n^{1/3}=2.56\,p^{4/3}/n$. If the conjecture holds, the effect thus needs $p$ of order $n^{3/4}$ or more, and it vanishes for fixed $p$, as classical theory requires. By this formula $\infl$ reaches $2$ at $n\approx6.0\times10^6$, $3.7\times10^5$, $9.5\times10^3$ and $6.0\times10^2$ for $p/n=0.01$, $0.02$, $0.05$ and $0.10$.

\paragraph{What we do not claim.} We claim no normal intervals at leave-one-out. In the simulations with $p=n/4$ the error $\CV-\Errfold$ is skewed to the right, with skewness $0.60$ (standard error $0.09$) at $n=100$, and $0.26$ $(0.14)$ and $0.40$ at $n=800$ in two programs. For the hinge loss without penalty, in the non-separable regime, we conjecture growth like $K^{1/3}$, but we have neither derived nor simulated it.

\paragraph{In practice.} With the usual five or ten folds, least absolute deviations is not much worse than least squares. With many folds its naive error bar gets worse as $K$ grows (Corollary~\ref{cor:lad-growth}, for fixed $K$ and large $n$), while for least squares it levels off. At leave-one-out our simulations and Conjecture~\ref{conj:lad-loo} say the same.

\section{Experiments}
\label{sec:experiments}

Throughout, the target is $\Errfold$ and the simulated ratio is $\infl=n\,\E(\CV-\Errfold)^2/\E g^2$, with averages over
independent replications. A number in parentheses is a Monte Carlo standard error (s.e.). All runs were made on one laptop. Settings, estimators, further tables and figures, and
both registrations are in \OAtwo.

\subsection{Synthetic Checks of the Ridge Law}
\label{sec:exp-ridge}

We simulated ridge regression in $970$ settings, with about $721{,}000$ replications in total. They vary the sample size ($40$
to $1600$), the ratio $p/n$ ($0.05$ to $3$), the number of folds, the penalty, the spectrum of $\Sigma$, the signal, and the laws of
the design and the noise. The risks of the fold models are exact. The index $\delta$ comes from~\eqref{eq:fixed-point}, so
nothing is fitted. The predictions were written to a file before the main run; some of the qualitative ones were wrong (\OAtwosec{app:exp-ridge}).

\begin{figure}[t]
\centering
\includegraphics[width=0.74\textwidth]{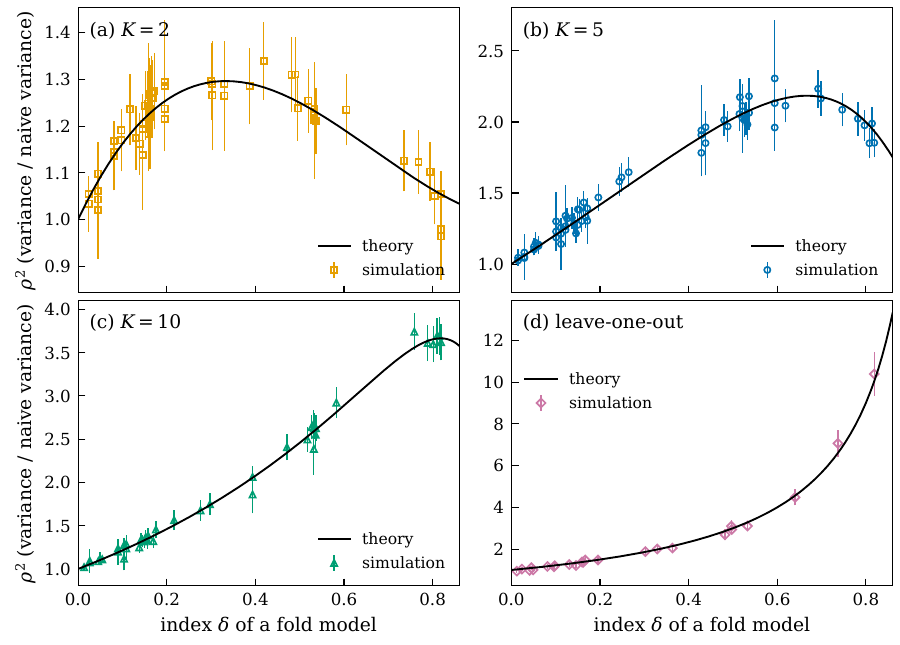}
\caption{Simulated inflation factor $\infl$ of ridge cross-validation against the index $\delta$ of a fold model (Gaussian isotropic
design, $n\ge 400$, signal strength one, penalties $0.01$ to $1$, $186$ settings with at least $300$ replications). Bars show $\pm2$ standard errors. The curves are the Gaussian form of
Corollary~\ref{cor:ratio} and, for leave-one-out, $(1+\delta)/(1-\delta)$. The vertical scales differ.}
\label{fig:ridge-law}
\end{figure}

Figure~\ref{fig:ridge-law} shows the Gaussian isotropic settings with $n\ge400$, signal strength one and $K\in\{2,5,10,n\}$. Of these $186$ settings, $176$ lie within two standard errors
of the curve. With the other signals and numbers of folds it is $245$ of $258$. Over the $201$ settings with $n\ge400$, $K\ge3$, $0.01\le\lambda\le1$ and $\delta\le0.9$, the mean ratio of
simulated to predicted $\infl$ is $1.000$. For non-Gaussian noise the kurtosis term of Corollary~\ref{cor:ratio} is needed. With
Laplace noise the Gaussian form is too high, with a mean ratio of $0.91$, and the kurtosis term brings it to $1.005$. The
consequence for intervals is as predicted: over the $105$ settings of the figure with $K=5$ or $10$, the naive $95$ percent interval covers $0.862$ on
average, and the interval corrected with the theoretical $\delta$ covers $0.943$ (Figure~\ref{fig:ridge-coverage}\inOAtwo).

The law is not accurate everywhere. With a tiny penalty near the interpolation threshold it needs large samples: for $\lambda=10^{-4}$, $p=n$ and $K=10$ the ratio of simulated to predicted $\infl$ is $0.62$ at $n=40$ and $0.97$ at $n=400$. It
fails for a design with infinite fourth moments. It is about three percent too high for eigenvalues proportional to $1/k$, and the cross term
is up to $35$ percent above its limit at $n=200$ in two settings where a large signal sits on one coordinate of a heavy-tailed
design.

\subsection{Smooth and Non-Smooth Training Losses}
\label{sec:exp-nonsmooth}

\paragraph{Smooth losses.} We simulated pseudo-Huber, log-cosh and mixed quadratic losses in $19$ settings, with five noise laws and
four evaluation losses. All agree with the law~\eqref{eq:smooth-law} within two standard errors. For one leave-one-out setting
this refers to the mean of eight runs, the first of which was $2.7$ standard errors low. The noise law matters: for Laplace noise, $K=5$ and squared evaluation we measured
$1.080$ $(0.027)$, the law gives $1.104$, and with Gaussian noise it would give $1.327$.
At $n=200$ and close to interpolation the cross term can be up to $16$ percent above its limit (\OAtwosec{app:exp-nonsmooth}).

\begin{figure}[t]
\centering
\includegraphics[width=0.9\textwidth]{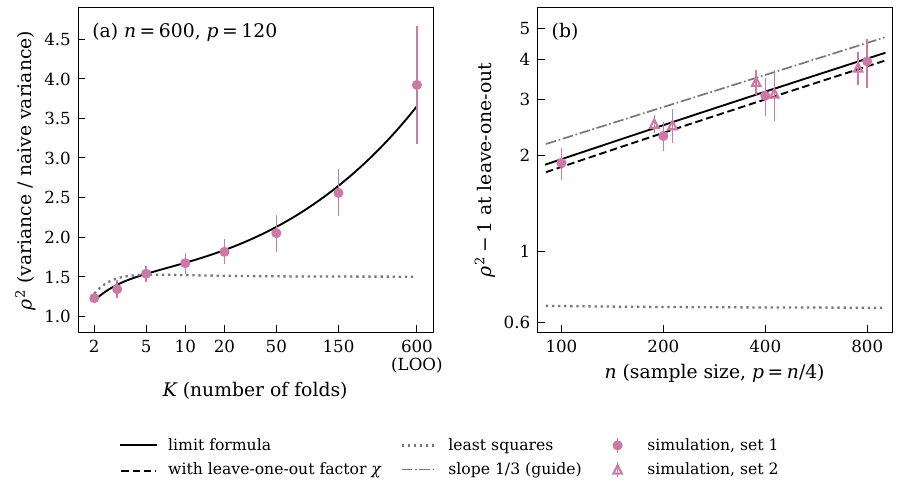}
\caption{Least absolute deviations, squared evaluation loss. (a) Inflation factor $\infl$ against the number of folds, $n=600$, $p=120$.
(b) Excess $\infl-1$ at leave-one-out against $n$, with $p=n/4$, on logarithmic axes. ``Limit formula'' is~\eqref{eq:lad-formula}, evaluated
in (b) at $K=n$; the dashed curve in (b) multiplies its excess by $\chi=0.946$. The grey lines are the values for least squares and a guide of slope
$1/3$. The two sets of simulations come from separate programs; set 2 is shifted horizontally. Bars show $\pm2$ standard errors.}
\label{fig:lad-growth}
\end{figure}

\paragraph{Least absolute deviations at fixed $K$.} By Theorem~\ref{thm:lad}
$\infl$ tends to~\eqref{eq:lad-formula} for each fixed $K$. At $n=600$ the simulated ratio (Figure~\ref{fig:lad-growth}(a)) grows from $1.229$ $(0.028)$ at $K=2$ to $2.559$ $(0.149)$ at $K=150$, while the value for least squares stays near $1.5$ from $K=5$ on. All
points are within $1.1$ standard errors of the formula. A more precise method estimates the cross term alone. For
$5\le K\le50$ its mean ratio to the formula is $1.002$ $(0.011)$.

\paragraph{Leave-one-out.} Here $K$ grows with $n$, and no theorem applies. Figure~\ref{fig:lad-growth}(b) shows that the ratio keeps
growing. It is $2.894$ $(0.108)$, $3.300$ $(0.119)$, $4.073$ $(0.211)$ and $4.936$ $(0.348)$ at $n=100$, $200$, $400$ and $800$, against
$1.67$ for least squares at every size. A power law fitted to the more precise estimates of $\infl-1$, for $n$ from $100$ to $1600$, has exponent $0.324$ $(0.006)$. Within the fitted families,
these data reject purely logarithmic growth, but not a quadratic in $\log n$. They are consistent with the exponent $1/3$ of
Conjecture~\ref{conj:lad-loo} without determining it: with a free additive constant, exponents from about $0.25$ to $0.40$ fit almost equally well, while $0.15$ and $0.50$ are rejected.
They cannot exclude a ratio that levels off at a much larger $n$, as it does for a Huber loss with a small threshold.

The conjecture also says that the limit formula is slightly too high at $K=n$: its excess over one must be multiplied by a factor $\chi<1$, equal to
$0.946$ for $p=n/4$ and to $0.892$ for $p=n/2$. The measured ratios to the formula fall from $1.027$ $(0.012)$ at $n=100$ to $0.952$ $(0.018)$ at
$n=1600$ for $p=n/4$, and are $0.923$ $(0.011)$ at $n=400$ for $p=n/2$. For $p=n/4$ a second program gives $0.990$ $(0.013)$ at $n=800$ and $0.938$ $(0.022)$ at $n=1600$. This is mild support for the factor at these two aspect ratios, and does not exclude a return to one at much larger $n$. For $p=n/10$ and $n=800$
the ratios in two programs are $1.001$ $(0.010)$ and $1.030$ $(0.013)$, where $\chi=0.978$. This case gives no support.

\begin{figure}[t]
\centering
\includegraphics[width=0.82\textwidth]{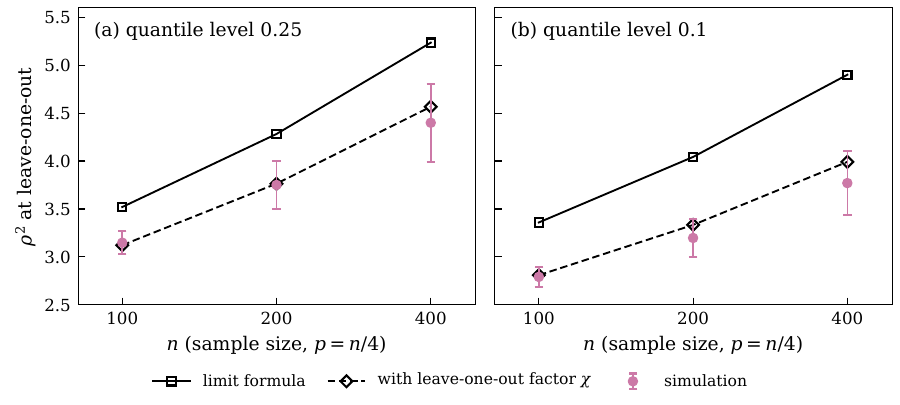}
\caption{Quantile regression at leave-one-out, evaluated by its own quantile loss, for $p=n/4$ and Gaussian noise. Circles are direct simulations
of cross-validation with bars of $\pm2$ standard errors. Squares are the limit formula at $K=n$. Diamonds are the values~\eqref{eq:exp-chi} with the
factor $\chi_L$, which contain no fitted constant. Runs at $n=800$ with only $200$ replications are too noisy to discriminate and are not drawn (Table~\ref{tab:app-quantile}\inOAtwo).}
\label{fig:blind-test}
\end{figure}

\paragraph{A test of the factor without fitted constants.} The factor is a small correction for the absolute loss and a large one for other quantile levels.
An early experiment on quantile regression at levels $0.25$ and $0.1$ had found simulated ratios $11$ to $23$ percent below the limit formula at leave-one-out. Later the derivation behind Conjecture~\ref{conj:lad-loo} was extended to a general evaluation loss $L$. It predicts
\begin{equation}
\label{eq:exp-chi}
\infl\approx1+\chi_L\,(\infl_{\mathrm{lim}}-1),
\end{equation}
where $\infl_{\mathrm{lim}}$ is the limit in~\eqref{eq:critical-ridge-law} with $\lambda=0$, evaluated at $\aspect=p/(n-1)$ and $s=(n-2)/(n-1)$, and $\chi_L$ is defined in~\eqref{eq:critical-chi}. For the
quantile loss and $p=n/4$, $\chi_L$ is $0.842$ at level $0.25$ and $0.767$ at level $0.1$. This is not a blind test: the simulated values were known
when the prediction was written down. But the prediction follows from the same derivation and has no constant that could be fitted to them. The six simulated values in Figure~\ref{fig:blind-test} are $4$ to $11$ standard errors below the limit formula and within $1.4$ standard errors of~\eqref{eq:exp-chi}.

A second simulation is more precise and uses new code. It measured the ratio of $\infl-1$ to $\infl_{\mathrm{lim}}-1$ directly. At $n=800$ it is
$0.845$ $(0.011)$ at level $0.25$ and $0.751$ $(0.010)$ at level $0.1$, so a ratio of one is excluded. At level $0.1$ the
values extrapolated to infinite $n$ lie between $0.730$ $(0.015)$ and $0.747$ $(0.008)$, about $2.5$ standard errors below the predicted $0.767$. The factor therefore describes these data to within about five percent, and we do not claim that it is exact.

\subsection{Real Data}
\label{sec:exp-real}

We ran two pre-registered studies on real regression data, and both failed their coverage criterion. Both criteria
concern the set $B$ defined below, on which the naive interval fails, and required a coverage of at least $0.93$. In the first study the corrected intervals covered $0.82$ to $0.83$. In the second, the cross-influence interval for the absolute loss covered $0.906$ ($0.890$ without the centring described below). The corrections do repair most of the error in the \emph{variance}, except for the squared loss on heavy-tailed data.

\paragraph{Design.} The first study uses seven OpenML data sets \citep{vanschoren2014openml} and the squared loss. The second uses eight further data sets, chosen by a mechanical rule, with
the squared and the absolute loss. The learners are ridge regression on the raw features, on $300$ and on $1000$ random Fourier features \citep{rahimi2007random}, and kernel ridge regression, each with a small and a large
fixed penalty. With $n\in\{200,500,1000\}$ and $K\in\{5,10\}$ this gives $48$ settings per data set and loss, each with $400$ resamples. A reservoir of $10{,}000$ rows, never used for training,
gives the risk of every fold model. In this subsection $R$ is not a risk: it is the variance of $\CV-\Errfold$ divided by the mean variance that a method assumes, so $R=1$ is
ideal. The set $B$ collects the settings where the naive $95$ percent interval covers less than $0.92$ (through rounding, also eight settings of the second study at exactly $0.92$). ``Closed form'' is the variance~\eqref{eq:V-hat}, or~\eqref{eq:inf-general} for the absolute loss, and ``cross-influence'' is~\eqref{eq:cross-est}.

The criteria of each study were written to a local file, which was hashed and time-stamped on the day, before any labelled run on the rows used in the study. Neither file was deposited with a third party. The second
was written after the results of the first were known. By then a tail screen had been computed on $2000$ pilot rows of each new data set, which were then excluded. An exploratory round on four other data sets, where the Gaussian form of the ratio fitted
badly, had led us to prefer~\eqref{eq:V-hat} (\OAtwosec{app:exp-data}). A registered screen flagged all seven data sets of the first study for violated assumptions, so that study tests the formulas outside the model of the theorems.
Coverage is computed after removing the mean of $\CV-\Errfold$ over the resamples, as registered. Without this it is about half a point lower in the first study and, on $B$,
up to four points lower in the second. Table~\ref{tab:criteria} gives every criterion with its outcome. The exact wording, the results at level $0.90$ and all deviations
are in \OAtwo, Sections~\ref{app:exp-prereg1} to~\ref{app:exp-outcome}.

\begin{table}[t]
\centering
\footnotesize
\setlength{\tabcolsep}{3pt}
\begin{tabular}{@{}llll@{}}
\toprule
 & Registered requirement & Result (closed form; cross-influence) & Verdict \\
\midrule
\multicolumn{4}{@{}l}{\emph{First study, squared loss}}\\
C1 & coverage on $B$ in $[0.93,0.97]$ & $0.824$; $0.831$ & \textbf{fail} \\
C2 & mean of $R$ in $[0.90,1.10]$, rms of $R-1\le0.15$ & $1.037$, $0.146$; $1.005$, $0.100$ & pass \\
C3 & width on $B$ in $[0.90,1.10]$ & $0.834$ & \textbf{fail} \\
C4 & no harm: coverage in $[0.93,0.98]$ & $0.949$ & pass \\
C5 & on $B$: as close to $0.95$ as competitors, narrower & narrower, but less close & \textbf{fail} \\
C6 & closed form better than multiplicative form & met, but the forms nearly coincide & vacuous \\
\addlinespace
\multicolumn{4}{@{}l}{\emph{Second study, squared loss (sq.) and absolute loss (abs.)}}\\
Q1 & sq.: mean of $R$ near $1$, rms of $R-1$ at most $0.20$; $0.15$ & $1.051$, $0.455$; $1.020$, $0.430$ & \textbf{fail} \\
Q2 & abs.: the same bounds & $0.993$, $0.098$; $0.985$, $0.084$ & pass \\
Q3 & sq., light tails: coverage on $B$ at least $0.93$ & cross-influence, log scale: $0.907$ & missed \\
Q4 & abs.: coverage on $B$ at least $0.93$ & cross-influence: $0.906$ & \textbf{fail} \\
Q5 & no harm: coverage in $[0.935,0.97]$ & cross-influence: $0.952$ for both losses & pass \\
Q6 & width on $B$ at most $1.15$ and below Nadeau--Bengio & cross-influence: $0.71$ (sq.); $0.92$ (abs.) & pass \\
\bottomrule
\end{tabular}
\caption{The registered criteria for $K=5$ and $10$, at nominal level $0.95$. Means of $R$ are geometric, rms is the root mean square, and widths are relative to the interval with the true standard deviation. ``No harm'' refers to the settings where the
naive interval covers at least $0.93$. Q3 was registered as descriptive and expected to miss. At leave-one-out the first study also failed C1 and C3 and passed C4; C2 failed for the closed form
and passed for the cross-influence estimator.}
\label{tab:criteria}
\end{table}

\begin{figure}[t]
\centering
\includegraphics[width=0.74\textwidth]{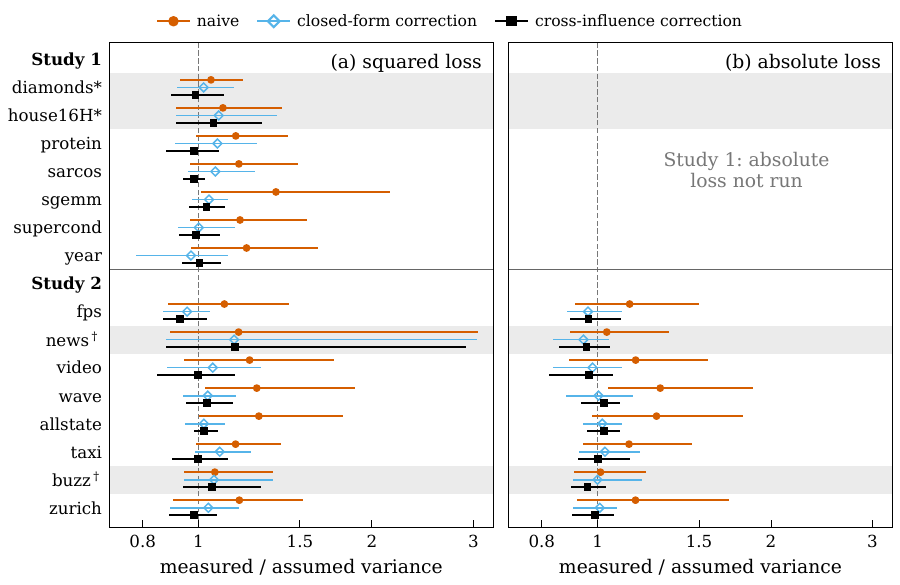}
\caption{Ratio $R$ of measured to assumed variance by data set, for the squared loss (a) and the absolute loss (b). Markers are geometric means over the $48$ settings of a
data set. Lines span the $10$th to $90$th percentile of the settings; they are not standard errors. Shaded data sets have heavy-tailed residuals ($\dagger$ by the
registered screen of the second study; $*$ identified after seeing the results of the first).}
\label{fig:real-variance}
\end{figure}

\paragraph{The variance.} Figure~\ref{fig:real-variance} shows $R$ by data set. In the first study its geometric mean is $1.174$ for the naive
formula, $1.037$ for the closed form and $1.005$ for the cross-influence estimator. The root mean square of $R-1$ falls from $0.359$ to $0.146$ and $0.100$. In
the second study, with the absolute loss, this root mean square falls from $0.334$ to $0.098$ and $0.084$. With the squared loss the variance criterion failed because of two data sets, news and buzz, marked as heavy-tailed by the registered screen. On the other six it is $0.123$ and $0.085$.

\paragraph{The coverage.} Coverage fails mostly on heavy-tailed data sets. For the squared loss the cross-influence interval covers $0.66$ on house16H, $0.79$ on diamonds, $0.38$ on news and $0.55$ on buzz. On the other eleven data sets it covers between $0.92$ and $0.95$, except on
wave, where it covers $0.85$. Over all of $B$ it covers $0.716$ for the squared loss in the second study. With the absolute loss, news and buzz rise to $0.87$ and the other six data sets cover between $0.94$ and $0.95$. Heavy tails do not explain everything: without house16H and diamonds, a post hoc split, the interval covers only $0.925$ on $B$ in the first study.

\paragraph{Diagnosis (post hoc).} The average variance is not the main problem, since the interval with the true standard deviation covers $0.951$ in the first study. The
problem is that the estimated standard error moves together with the error. Their correlation is $0.88$ on house16H and diamonds and $0.67$ on
the other five data sets. A sample that happens to miss the rare large losses has a small $\CV$ and a small standard error at once. The misses
are therefore one-sided. On house16H and diamonds the closed-form interval lies below $\Errfold$ in $27.6$ percent of the resamples and above it in $0.6$ percent. 

\paragraph{Wider intervals.} On set $B$ the interval of \citet{nadeau2003inference} covers better than the cross-influence interval, and it is wider. In the first study the coverages are $0.872$ and $0.831$, with widths $1.36$ and
$0.85$. For the absolute loss in the second they are $0.948$ and $0.906$, with widths $1.39$ and $0.92$. Nested cross-validation \citep{bates2024crossvalidation}, run in $36$ settings of $B$ in the first study, covers
$0.826$ against $0.797$ and is also wider.

\paragraph{A tuned penalty.} We also tuned the penalty on the same folds, outside the criteria and outside the theory. The index is then small, with median $0.11$ in the first study. On its five data sets other than house16H and diamonds, $R$ is
$1.29$, $1.10$ and $1.04$ for the naive formula, the closed form and the cross-influence estimator. So the true standard deviation is about $14$ percent larger than the naive one. With the small fixed penalty the naive $R$ is $1.43$ there, and with the large one $1.03$. In the second study the tuned naive $R$ is $1.15$ (squared loss, without news and buzz).

\subsection{Comparing Two Models}
\label{sec:exp-two}

This extension is derived and simulated, but \emph{not} proved (\OAtwosec{app:exp-two}). The difference of two losses is again a loss, so Proposition~\ref{prop:identity}
applies to it, and the cross-influence estimator can be used unchanged. We tested the null hypothesis that the
fold models of the two learners have equal realised risks on average, at nominal level $0.05$ and $n=300$. For pairs of ridge fits and for two disjoint blocks of features, the
naive paired test with $K\ge5$ rejects in $10$ to $18$ percent of the replications. For nested feature sets it rejects in $23$ percent ($K=5$) and $27$ percent
($K=10$). With the cross-influence estimator the rate is between $2.7$ and $6.7$ percent in all $13$ cells (s.e.\ up to $2.0$ points). The corrected
test is not valid for equal \emph{expected} risks, which is often the question in practice. There its rate for ridge pairs is up to $13$ percent at $K=2$ and at most $1.3$ percent at $K\ge5$. We did not study power.

\section{Related Work}
\label{sec:related}

\paragraph{The variance of cross-validation.}
\citet{bengio2004no} describe the covariance matrix of the held-out losses by three numbers and prove that no unbiased
estimator of the variance exists from a single run. \citet{nadeau2003inference} inflate the naive variance by a factor that
depends only on the sizes of the training and test sets, with a heuristic argument. In our setting it also depends on the learner. \citet{markatou2005analysis} give moment approximations for the sample mean
and for linear regression in fixed dimension. In an expansion of \citet{burman1989comparative} for linear
regression, reported by \citet{arlot2010survey}, the number of folds enters only at order $n^{-2}$.

Closed forms of the variance exist in special models. \citet{arlot2016choice} compute the exact variance of the cross-validation criterion
for least-squares density estimation. Their formula concerns the criterion itself, not its distance to $\Errfold$. For linear
discriminant analysis with a known covariance matrix, \citet{zollanvari2011analytic} give expressions for the first two moments of error estimators, leave-one-out included, when the dimension grows in proportion to the sample size. \citet{sivula2025uncertainty} show, for
two Bayesian linear models compared by leave-one-out, that the usual standard error can be far too small.

The identity of Proposition~\ref{prop:identity} is not new (Section~\ref{sec:setting-identity}); see also
\citet{lei2025modern}. \citet{kumar2013near} bound the covariance by the loss stability. We compute it instead.

\paragraph{Limit theorems and intervals.}
\citet{bayle2020crossvalidation} and \citet{austern2025asymptotics} prove central limit theorems for $\CV-\Errfold$ in which
the naive variance is the right one. Both rest on stability conditions, which ridge regression
violates by a constant when the index $\delta$ and $\sigma^2+B$ stay away from zero (Section~\ref{sec:ridge-stability}).

\citet{bates2024crossvalidation} ask what cross-validation estimates. They show by simulation that naive intervals can cover
poorly, and they propose nested cross-validation, which refits the model many times and aims at the risk of the final model.
\citet{cai2025bootstrapping} bootstrap the cross-validation estimate. Our correction needs no additional fit, but its target is
$\Errfold$. It reaches $\ErrXY$ only for leave-one-out. \citet{iyengar2024crossvalidation} compare such intervals in fixed
dimension. \citet{bayle2026relative} show that a comparison of two stable learners can itself be unstable.
\citet{nachum2026minimax} prove a minimax lower bound for $K$-fold cross-validation. Closest to us in spirit is
\citet{jiang2025new}. In the proportional regime, they prove a central limit theorem for a cross-fitted
estimator of a treatment effect, in which the covariances created by cross-fitting do not vanish. Their training sets are
disjoint and their target is not a risk.

\paragraph{Cross-validation in high dimension.}
Most of this literature asks whether the estimate is close to the risk. For ridge regression,
\citet{patil2021uniform} prove that leave-one-out and generalised cross-validation \citep{golub1979generalized} are consistent,
uniformly in the penalty, and \citet{patil2022estimating} extend this to the distribution of the out-of-sample error. For $K$ fixed
the smaller training sets leave a bias; \citet{han2026distribution} bound its effect on a tuned ridge penalty. Approximate
leave-one-out avoids the refits \citep{rahnamarad2020scalable,wilson2020approximate,stephenson2020approximate}, also with
non-smooth losses or penalties \citep{wang2018approximate,auddy2024approximate}. \citet{rahnamarad2020error} and \citet{zou2025theoretical} bound the mean squared error of leave-one-out by a constant over
$n$, \citet{xu2021consistent} obtain the rate $n^{-1/2}$ up to logarithmic factors, and \citet{avelin2026concentration} prove
concentration inequalities. These are upper bounds, which do not give the limit of
$n\Var(\CV-\Errfold)$.

\paragraph{Proportional asymptotics and overlapping samples.}
The limiting risk of ridge regression is known from \citet{dicker2016ridge}, \citet{dobriban2018high} and
\citet{hastie2022surprises}, and \citet{li2021asymptotic} study the fluctuations of the risk of a single minimum-norm fit. Our
proofs need two fits that share part of their data. That situation was first studied for bagging and subsampling
\citep{lejeune2020implicit,du2023subsample,patil2023generalized,clarte2024analysis,bellec2025corrected}. For two overlapping ridge fits the limit is
in \citet{patil2023bagging}; Section~\ref{sec:ridge-idea} says what we add.

For M-estimators, the equations that describe a single fit were found by \citet{elkaroui2013robust} and \citet{bean2013optimal},
and proved by \citet{donoho2016high}, \citet{elkaroui2018impact} and \citet{thrampoulidis2018precise}, the last with the
convex Gaussian min-max theorem of \citet{thrampoulidis2015regularized}.
\citet{bellec2025error} estimate the error of a robust M-estimator from the data. The overlap equation \eqref{eq:P3} is due to
\citet{bellec2026resampling} for unpenalised robust and logistic regression, and \citet{koriyama2026precise} treat bagged
M-estimators with a penalty. What we add are the variance
laws: Theorem~\ref{thm:smooth} for smooth losses, and Theorem~\ref{thm:lad} for least absolute deviations and quantile regression, without intercept, at a fixed number of folds. We have not found them in the refereed literature.

\paragraph{Non-smooth criteria.}
In the cube-root asymptotics of \citet{kim1990cube} an estimator converges at the rate $n^{-1/3}$. The exponent $1/3$ of Section~\ref{sec:critical} has a different origin: the training points that become interpolated, or stop being so, when the fit moves a little. The delete-one jackknife is inconsistent for non-smooth statistics such as sample quantiles
\citep{shao1989general}, and \citet{elkaroui2018bootstrap} observe in simulations that the jackknife variance is erratic for
least absolute deviations in high dimension. In statistical physics, \citet{franz2019critical} describe a critical phase of the
perceptron with a linear cost, with different exponents; we claim no connection.

\paragraph{Concurrent preprints.}
We found no refereed version of the following preprints as of December 2026, and no claim of this paper rests on them.
\citet{zou2026stability} bound the bias and the variance of $K$-fold cross-validation for smooth, strongly convex problems in
the proportional regime, and give a lower bound of order $1/n$ for ridge regression, with unspecified constants.
\citet{park2026single} derive a corrected variance and an interval with asymptotic coverage for the risk of an unpenalised
logistic fit with Gaussian predictors. Their variance has the same form as ours for leave-one-out (Section~\ref{sec:smooth-consequences}). \citet{fava2026cross} proves a central limit theorem for cross-fitted averages whose variance includes the
correlation between folds, under a locality condition. It may apply to ridge regression with fixed $K$, but it gives no value of the correlation and does not reach leave-one-out in our regime. \citet{oconnell2026theory} expand the variance of cross-validation in
Hoeffding components, and show that $K$ does not matter at first order when the higher-order terms are negligible, which is not
the case in our regime. \citet{xu2026crossvalidation} compare procedures with similar performance in fixed dimension, and
\citet{nachum2025structure} decompose the mean squared error of cross-validation into stability and covariance terms.

\section{Discussion and Open Problems}\label{sec:discussion}

\paragraph{What to do in practice.}
For a ridge-type learner the correction costs one hat matrix. Compute the index $\deltahat$ of \eqref{eq:delta-hat} from
the training inputs of one fold model, and use the corrected variance \eqref{eq:V-hat} instead of $s_n^2$. With five or ten folds and
$\deltahat$ between $0.2$ and $0.4$ the standard error grows, for Gaussian data, by a factor between $1.19$ and $1.44$; when $\deltahat$ is
small nothing changes, and the classical theory applies. The correction
estimates the variance; it does not guarantee coverage. A user who needs coverage more than a short interval should prefer the wider
interval of \citet{nadeau2003inference}, which covered better in both studies. With heavy-tailed losses every interval we tried fell
short, because the standard error moves together with the error, and a better variance does not remove this. The absolute loss reduced
the problem and did not remove it. Error bars from many folds should not be trusted for losses without curvature
unless the ridge penalty is substantial. At leave-one-out this advice rests on simulations and a conjecture.

\paragraph{What the paper does not do.}
The penalty is fixed in every theorem; a penalty tuned on the same folds is covered only by experiments. We say nothing
about the expected risk, or about the risk of the model fitted on all the data when the number of folds is fixed. The
theorems for M-estimators assume a Gaussian design, isotropic if there is a penalty, no intercept, and regression rather than classification.

\paragraph{Open problems.}
\begin{enumerate}[itemsep=1pt,topsep=2pt]
\item \emph{Leave-one-out for losses without curvature.} Prove or refute Conjecture~\ref{conj:lad-loo}: growth like
$n^{1/3}$ with the factor $\chi$. The same question is open for a number of folds that grows with $n$ at a stated rate, and so is
the asymptotic normality of the error.
\item \emph{Beyond the Gaussian design.} For M-estimators without a penalty a general covariance is covered (Proposition~\ref{prop:gencov}). With a ridge penalty we have only a derivation, and for non-Gaussian designs nothing.
\item \emph{A tuned penalty.} When the penalty is chosen on the same folds, is the law at the selected penalty the law
of Theorem~\ref{thm:ridge} at its limit? In our studies (squared loss, data sets without heavy tails) the measured variance was $5$ to $10$ percent above the closed form
there, against $3$ percent at fixed penalties.
\item \emph{Classification.} The zero-one loss, and the hinge loss as a training loss, for which we only conjecture a
critical behaviour.
\item \emph{Natural learners with other growth rates.} The bound of Corollary~\ref{cor:universal} is attained by an
artificial rule. Rules with a
hard selection step, such as trees or best-subset selection, are the natural candidates for something else.
\item \emph{Intervals under heavy tails.} A corrected variance is necessary for a valid interval and it is not
sufficient. Combining it with a studentisation that resists skewness is open.
\item \emph{A usable constant} in the central limit theorem, and normality for discrete designs.
\end{enumerate}

\acks{This work received no funding. The author declares no competing interests.

The author used the AI assistant Claude (Anthropic) to improve language and readability, as well as to assist with literature searches. After using this tool, the author reviewed and edited the content as needed and assumes full responsibility for the entire content of the manuscript.}

\appendix
\numberwithin{theorem}{section}
\numberwithin{equation}{section}
\numberwithin{figure}{section}
\numberwithin{table}{section}
\clearpage
\section*{Guide to the Proofs\ifarxiv\ in Appendices~A to~E\fi}
\ifarxiv\phantomsection\addcontentsline{toc}{section}{Guide to the Proofs in Appendices~A to~E}\fi

The table lists, for each main statement of the paper, where its proof is, the results of \OAone{} that the proof uses
directly, and the published theorems that it takes from elsewhere. Standard tools, such as the Cauchy--Schwarz, Efron--Stein and
Gaussian Poincar\'e inequalities, are not listed. The proofs of the interaction decomposition, of the two-fold law, of the ridge law
and of the laws for smooth losses start from or use Proposition~\ref{prop:identity}, which is proved in Section~\ref{app:identity}.

\paragraph{Shortest paths.}
For the ridge law, read the plan in Section~\ref{app:b-plan}, then Sections~\ref{app:b-crossinf}, \ref{app:b-products},
\ref{app:b-naive} and~\ref{app:b-theorem}, and take the results of Sections~\ref{app:b-fixed} to~\ref{app:b-resid} as given at first.
For smooth losses, read the plan at the start of Section~\ref{app:smooth}, then Section~\ref{app:d-trace}, where the
amplification factor appears, and Section~\ref{app:d-crossinf}, and take the results of Sections~\ref{app:d-tools}
to~\ref{app:d-two} as given at first. For least absolute deviations, read Section~\ref{app:e7-exchange}, the closed forms and
Lemma~\ref{lem:e-kg} at the start of Section~\ref{app:e7-small}, and Section~\ref{app:e7-lad}, and take Theorem~\ref{thm:e-cgmt},
Proposition~\ref{prop:e-two-slope} and Lemmas~\ref{lem:e-prox}, \ref{lem:e-fresh}, \ref{lem:e-kinks}
and~\ref{lem:e-lad-moments} as given at first.
\newpage

\begin{center}
\footnotesize
\setlength{\tabcolsep}{4pt}
\begin{tabular}{@{}>{\raggedright\arraybackslash}p{0.17\textwidth}>{\raggedright\arraybackslash}p{0.17\textwidth}>{\raggedright\arraybackslash}p{0.38\textwidth}>{\raggedright\arraybackslash}p{0.2\textwidth}@{}}
\toprule
Statement & Proof & Results used directly & External results \\
\midrule
Theorem~\ref{thm:spectrum}, Corollary~\ref{cor:universal} & Sections~\ref{app:spectrum}, \ref{app:universal}, from page~\pageref{app:spectrum} & Proposition~\ref{prop:identity}; Lemma~\ref{lem:a-damping} & Hoeffding decomposition \\
\addlinespace
Theorem~\ref{thm:twofold} & Section~\ref{app:twofold}, page~\pageref{app:twofold} & Proposition~\ref{prop:a-twofold} & Stein's lemma \\
\addlinespace
Theorem~\ref{thm:ridge} & Section~\ref{app:b-theorem}, page~\pageref{app:b-theorem} & Propositions~\ref{prop:b-product}, \ref{prop:b-resid}, \ref{prop:b-second}, \ref{prop:b-kurt}; Lemmas~\ref{lem:b-apriori}, \ref{lem:b-risk-stab} (Step~8, with Proposition~\ref{prop:b-product-refined}, proves Proposition~\ref{prop:refined}(a)) & none \\
\addlinespace
Theorem~\ref{thm:clt} & Section~\ref{app:clt-gauss}, page~\pageref{app:clt-gauss} & Propositions~\ref{prop:c-variance}, \ref{prop:c-hessian}; Remarks~\ref{rem:c-degrees}, \ref{rem:c-second-form} & Theorem~\ref{thm:c-chatterjee}; norm bound for Gaussian matrices \\
\addlinespace
Theorem~\ref{thm:clt-smooth} & Section~\ref{app:clt-smooth}, page~\pageref{app:clt-smooth} & as for Theorem~\ref{thm:clt}, and Lemma~\ref{lem:c-pointgrad} & Theorem~\ref{thm:c-chatterjee}; bounds for sub-Gaussian matrices \\
\addlinespace
Theorem~\ref{thm:coverage} & Section~\ref{app:clt-coverage}, page~\pageref{app:clt-coverage} & Theorems~\ref{thm:ridge}, \ref{thm:clt}, \ref{thm:clt-smooth}; Corollaries~\ref{cor:ratio}, \ref{cor:loo}; Propositions~\ref{prop:c-variance}, \ref{prop:b-resid}; Lemmas~\ref{lem:naive}, \ref{lem:index}, \ref{lem:b-fixed} & none further \\
\addlinespace
Theorem~\ref{thm:smooth} & Section~\ref{app:d-crossinf}, page~\pageref{app:d-crossinf} & Propositions~\ref{prop:d-limit}, \ref{prop:d-one}, \ref{prop:d-two}, \ref{prop:d-trace}; Lemmas~\ref{lem:d-apriori}, \ref{lem:d-crossinf}, \ref{lem:d-factor} & classical tools of Section~\ref{app:d-tools} \\
\addlinespace
Theorem~\ref{thm:smooth-unpen} & Section~\ref{app:d-unpen}, page~\pageref{app:d-unpen} & the proofs of Sections~\ref{app:d-apriori} to~\ref{app:d-crossinf}, changed as listed in (N5) to (N14); Lemmas~\ref{lem:d-eig}, \ref{lem:d-events}, \ref{lem:d-rare} & as above \\
\addlinespace
Theorem~\ref{thm:nonsmooth-ridge} & Section~\ref{app:e7-ridge}, page~\pageref{app:e7-ridge} & Theorem~\ref{thm:smooth}; Lemmas~\ref{lem:exchange}, \ref{lem:e-two-losses}, \ref{lem:e-fresh}, \ref{lem:e-smoothing}, \ref{lem:e-pair}; Propositions~\ref{prop:d-one}, \ref{prop:e-system} & none further \\
\addlinespace
Theorem~\ref{thm:criterion} & Sections~\ref{app:e-criterion}, \ref{app:e-exponent}, from page~\pageref{app:e-criterion} & Proposition~\ref{prop:e-criterion}; Lemmas~\ref{lem:e-overlap}, \ref{lem:e-asymptote} & Borell's inequality \\
\addlinespace
Theorem~\ref{thm:lad-ridge} & Section~\ref{app:e7-small}, page~\pageref{app:e7-small} & Proposition~\ref{prop:e-two-slope}, which uses Theorem~\ref{thm:nonsmooth-ridge} & none further \\
\addlinespace
Theorem~\ref{thm:lad}, Corollary~\ref{cor:lad-growth} & Section~\ref{app:e7-lad}, page~\pageref{app:e7-lad} & Proposition~\ref{prop:e-two-slope}; Lemmas~\ref{lem:exchange}, \ref{lem:e-fresh}, \ref{lem:e-lad-moments}, \ref{lem:e-ridge-close} (which uses Lemma~\ref{lem:e-near-min}); closed forms of Section~\ref{app:e7-small}; Lemma~\ref{lem:e-kinks} for the corollary & Theorem~\ref{thm:e-cgmt} \\
\bottomrule
\end{tabular}
\end{center}

\ifarxiv\else\tableofcontents\fi
\clearpage

\section{Proofs for Sections~\ref{sec:setting} and~\ref{sec:structure}}\label{app:structure}

\paragraph{Notation.}
The notation is that of Section~\ref{sec:setting}. The points $z_1,\dots,z_n$ are independent with a common law, $F_k$ is
the $k$-th fold, $T_k$ is its training set, and $\widehat f_k$ is the fold model computed from $T_k$. We write
$g_i=g(z_i;\widehat f_k)$ for the centred held-out loss of $i\in F_k$. In the case of equal folds, $\fsize=n/K$ is the
fold size, $m=(K-1)\fsize$ is the size of a training set, and two training sets share $sm=m-\fsize$ points, where
$s=(K-2)/(K-1)$. For a regression rule, $\betahat_T$ is the vector of coefficients fitted on the training set $T$.
Section~\ref{app:identity} proves the exact identity. The later subsections prove the results of
Section~\ref{sec:structure}.

\subsection{Proof of Proposition~\ref{prop:identity}}\label{app:identity}

\paragraph{Setting and notation.}
The points $z_1,\dots,z_n$ are independent with a common law. The sets $F_1,\dots,F_K$ form a partition of
$\{1,\dots,n\}$, and $T_k$ is the complement of $F_k$. We write $\widehat f_k$ for a predictor computed from
$\{z_t:t\in T_k\}$ by any measurable rule. The loss $L$ satisfies $\E L(z_i;\widehat f_k)^2<\infty$ for $i\in F_k$.
For a predictor $h$ we put $R(h)=\E[L(z;h)\mid h]$, where $z$ is a fresh point, and $g(z;h)=L(z;h)-R(h)$. We also put
$R_k=R(\widehat f_k)$, $g_i=g(z_i;\widehat f_k)$ for $i\in F_k$, and $\Errw=\sum_k(\abs{F_k}/n)R_k$.

For the pairs in different folds, let $i\in F_k$ and $j\in F_l$ with $k\ne l$. Let $h$ be any predictor computed from
$\{z_t:t\in T_k\setminus\{j\}\}$ and $h'$ any predictor computed from $\{z_t:t\in T_l\setminus\{i\}\}$, with
$\E L(z_i;h)^2$ and $\E L(z_j;h')^2$ finite. The cross-influences are
\[
\Dinf{j}g(z_i)=g(z_i;\widehat f_k)-g(z_i;h),\qquad \Dinf{i}g(z_j)=g(z_j;\widehat f_l)-g(z_j;h').
\]

\begin{proof}\textbf{of Proposition~\ref{prop:identity}.}
Fix $i$ and $j$ with $i\ne j$. Write $\mathcal{Z}_{ij}$ for the collection of all the data points except $z_i$ and
$z_j$.

\medskip
\noindent\textbf{Part (a): pairs in the same fold.}
Let $i$ be in $F_k$. The predictor $\widehat f_k$ is a function of $\{z_t:t\in T_k\}$, and $T_k$ does not contain $i$.

So $z_i$ is independent of $\widehat f_k$, and $\E[L(z_i;\widehat f_k)\mid z_t,\,t\ne i]=R_k$.

Hence $\E[g_i\mid z_t,\,t\ne i]=0$, and in particular $\E g_i=0$.

If $j\ne i$ is in the same fold $F_k$, then $g_j$ is a function of $z_j$ and of $\{z_t:t\in T_k\}$. None of these is
$z_i$. So
\[
\E[g_ig_j]=\E\bigl[g_j\,\E[g_i\mid z_t,\,t\ne i]\bigr]=0.
\]

\medskip
\noindent\textbf{Part (b): pairs in different folds.}

\emph{Step 1 (decomposition).} Put $a_i=g(z_i;h)$ and $b_i=\Dinf{j}g(z_i)$. Then $g_i=a_i+b_i$.
Put $a_j=g(z_j;h')$ and $b_j=\Dinf{i}g(z_j)$. Then $g_j=a_j+b_j$. All four variables are square integrable.

\emph{Step 2 (what depends on what).} The set $T_k\setminus\{j\}$ contains neither $i$ nor $j$, so $h$ is a function of
$\mathcal{Z}_{ij}$. Hence $a_i$ is a function of $(z_i,\mathcal{Z}_{ij})$.
In the same way $a_j$ is a function of $(z_j,\mathcal{Z}_{ij})$.
The set $T_l$ contains $i$ and does not contain $j$, so $\widehat f_l$ is a function of $(z_i,\mathcal{Z}_{ij})$.
In the same way $\widehat f_k$ is a function of $(z_j,\mathcal{Z}_{ij})$.

\emph{Step 3.} We have $\E[a_i\mid z_j,\mathcal{Z}_{ij}]=0$. Indeed, $z_i$ is independent of $(z_j,\mathcal{Z}_{ij})$,
$h$ is a function of $\mathcal{Z}_{ij}$, and $g(\cdot\,;h)$ is centred given $h$.
By symmetry $\E[a_j\mid z_i,\mathcal{Z}_{ij}]=0$.

\emph{Step 4.} We have $\E[b_j\mid z_i,\mathcal{Z}_{ij}]=0$. Indeed, $b_j=g(z_j;\widehat f_l)-a_j$. The point $z_j$ is
independent of $(z_i,\mathcal{Z}_{ij})$ and $\widehat f_l$ is a function of $(z_i,\mathcal{Z}_{ij})$, so
$\E[g(z_j;\widehat f_l)\mid z_i,\mathcal{Z}_{ij}]=0$. And $\E[a_j\mid z_i,\mathcal{Z}_{ij}]=0$ by Step~3. By symmetry
$\E[b_i\mid z_j,\mathcal{Z}_{ij}]=0$.

\emph{Step 5.} Three products have mean zero:
\begin{align*}
\E[a_ia_j]&=\E\bigl[a_j\,\E[a_i\mid z_j,\mathcal{Z}_{ij}]\bigr]=0,
 &&\text{because $a_j$ is a function of $(z_j,\mathcal{Z}_{ij})$;}\\
\E[a_ib_j]&=\E\bigl[a_i\,\E[b_j\mid z_i,\mathcal{Z}_{ij}]\bigr]=0,
 &&\text{because $a_i$ is a function of $(z_i,\mathcal{Z}_{ij})$;}\\
\E[b_ia_j]&=\E\bigl[a_j\,\E[b_i\mid z_j,\mathcal{Z}_{ij}]\bigr]=0,
 &&\text{because $a_j$ is a function of $(z_j,\mathcal{Z}_{ij})$.}
\end{align*}

\emph{Step 6.} Therefore
\[
\E[g_ig_j]=\E[a_ia_j]+\E[a_ib_j]+\E[b_ia_j]+\E[b_ib_j]=\E[b_ib_j].
\]
This says that $\E[g_ig_j]=\E\bigl[\Dinf{j}g(z_i)\,\Dinf{i}g(z_j)\bigr]$.

\medskip
\noindent\textbf{Part (c): the sum.}
We have $\CV-\Errw=(1/n)\sum_ig_i$. So
\[
n\,\E(\CV-\Errw)^2=\frac1n\sum_i\E g_i^2+\frac1n\sum_{i\ne j}\E[g_ig_j].
\]
By part (a) the pairs in the same fold contribute zero. By part (b) a pair in different folds contributes
$\E[\Dinf{j}g(z_i)\,\Dinf{i}g(z_j)]$. Hence
\begin{equation}\label{eq:b-2-1}
n\,\E(\CV-\Errw)^2=\frac1n\sum_i\E g_i^2
 +\frac1n\sum_{k\ne l}\sum_{i\in F_k}\sum_{j\in F_l}\E\bigl[\Dinf{j}g(z_i)\,\Dinf{i}g(z_j)\bigr].
\end{equation}

Since $\E g_i=0$ by part (a), we have $\E(\CV-\Errw)=0$. So the left side of~\eqref{eq:b-2-1} is
$n\Var(\CV-\Errw)$.

\medskip
\noindent\textbf{Part (d): equal folds.}
Here all the folds have the same size, the same rule is used for every fold, and this rule is invariant under
permutations of its training points. Its output does not depend on the order in which the points are given.

\emph{Step 1 (a permutation of the indices).} Let $\pi$ be a permutation of $\{1,\dots,n\}$ that maps every fold onto a
fold: for each $k$ there is $k'$ with $\pi(F_k)=F_{k'}$. Then $\pi(T_k)=T_{k'}$. Let $z^\pi$ be the data set whose
$t$-th point is $z_{\pi(t)}$. The points are i.i.d., so $z^\pi$ has the same law as $z$.

\emph{Step 2 (effect on the centred losses).} Take $t\in F_k$. For the data set $z^\pi$, the fold model of fold $k$ is
the rule applied to the points $\{z_{\pi(u)}:u\in T_k\}=\{z_v:v\in T_{k'}\}$. The rule is the same for all folds and
does not depend on the order of its training points. So this is the fold model $\widehat f_{k'}$ of the data set $z$.
The held-out point is $z_{\pi(t)}$, and $\pi(t)$ is in $F_{k'}$. Hence $g_t(z^\pi)=g_{\pi(t)}(z)$, for every $t$.

\emph{Step 3.} Since $z^\pi$ and $z$ have the same law,
\[
\E[g_ig_j]=\E[g_i(z^\pi)\,g_j(z^\pi)]=\E[g_{\pi(i)}\,g_{\pi(j)}],\qquad \E g_i^2=\E g_{\pi(i)}^2.
\]

\emph{Step 4 (transitivity).} Let $(i,j)$ and $(i',j')$ be two pairs of points in different folds: $i\in F_k$,
$j\in F_l$ with $k\ne l$, and $i'\in F_{k'}$, $j'\in F_{l'}$ with $k'\ne l'$. All the folds have the same number of
points. So there is a permutation $\pi$ with $\pi(F_k)=F_{k'}$, $\pi(i)=i'$, $\pi(F_l)=F_{l'}$, $\pi(j)=j'$, which maps
the remaining folds onto the remaining folds. By Step~3, $\E[g_ig_j]=\E[g_{i'}g_{j'}]$. In the same way
$\E g_i^2=\E g_{i'}^2$ for all $i,i'$. Since $\E g_i=0$, these statements are also statements about
$\Cov(g_i,g_j)$.

\emph{Step 5.} The number of ordered pairs in different folds is $n^2-K(n/K)^2=n^2(1-1/K)$, and $\Errw=\Errfold$.
With part (b) and part (c) this gives the equal-fold formula
\[
n\Var(\CV-\Errfold)=\E g^2+m\,\E\bigl[\Dinf{j}g(z_i)\,\Dinf{i}g(z_j)\bigr]
\]
for any $i,j$ in different folds, where $\E g^2$ is the common value of $\E g_i^2$ and $m=n(1-1/K)$. This
is~\eqref{eq:identity}.
\end{proof}

\paragraph{Without permutation invariance part (d) can fail.}
Take $n=K=3$. Let the labels $y_1,y_2,y_3$ be i.i.d.\ with mean $0$, variance $1$ and a finite fourth moment. There are
no features, the loss is the squared difference between the label and the prediction, and the rule is ``predict the
label of the first training point''.

Then $\widehat f_1=y_2$ and $\widehat f_2=\widehat f_3=y_1$. So
\[
g_1=y_1^2-1-2y_1y_2,\qquad g_2=y_2^2-1-2y_1y_2,\qquad g_3=y_3^2-1-2y_1y_3.
\]

In each product $g_ig_j$, every term except the product of the two last terms has a factor of mean zero that is
independent of the rest.

Hence $\E[g_1g_2]=4\,\E[y_1^2y_2^2]=4$, while $\E[g_1g_3]=\E[g_2g_3]=4\,\E[y_1^2y_2y_3]=0$.

The cross terms are not equal. The formula of part (d) would give a cross term $8$ or $0$ according to the pair chosen.
The true value of the cross sum in~\eqref{eq:b-2-1} is $(1/3)(4+4)=8/3$.

\paragraph{What the proof uses.}
Parts (a), (b), (c) use no stability and no symmetry of the learner, only the independence of the points. Part (d) uses
the invariance of the rule under permutations of its training points. Every learner studied in this paper, apart from the
counter-examples, is such a rule. Ridge regression is one of them. The proof of Theorem~\ref{thm:ridge} uses~\eqref{eq:b-2-1} pair by pair, so it does
not use part (d). The predictors $h,h'$ are free. For ridge regression, the choice ``same objective with the term of the
other point deleted'' makes the cross-influence an exact rank-one expression
(Lemma~\ref{lem:b-crossinf}).

\begin{remark}[Randomised rules]
If the rule uses an internal randomness that is independent of the data, parts (a), (b), (c) hold as stated: condition
on that randomness ($h$ and $h'$ may use it too). For part (d) the argument is only indicated. The proof needs that the
joint law of the data and of the $K$ fitted predictors does not change when the indices are permuted by a permutation
that maps folds onto folds. This holds, for example, when the $K$ fits use independent copies of the internal
randomness and the rule is permutation invariant for each value of it, or in law (a random shuffling of the training
points). It fails if the folds are treated differently.
\end{remark}

\subsection{The Interaction Decomposition}\label{app:spectrum}

\paragraph{Hypotheses.}
Throughout this subsection we assume the following.
\begin{enumerate}[label=(\alph*),leftmargin=*]
\item The learner is a deterministic rule that does not depend on the order of its training points. It is the same rule
for every fold.
\item The $K$ folds have the same size $\fsize$. So $m=(K-1)\fsize$ and $sm=(K-2)\fsize=m-\fsize$.
\item $0<\E g^2<\infty$.
\end{enumerate}
The loss is arbitrary. So is the law of the points, which are independent and identically distributed. ``Learner'' means
here any measurable rule that satisfies~(a); it need not be an estimator. A rule that shuffles its training points with a
seed that is independent from fold to fold is covered after averaging the function $g$ below over the seed. This applies
to the cross terms only. The term $\E g^2$ keeps the seed, and this can only lower $\abs{\infl-1}$.

\paragraph{The Hoeffding set-up.}
Let $g(z_0;z_1,\dots,z_m)$ be the centred loss at $z_0$ of the rule trained on $T=\{z_1,\dots,z_m\}$. It is symmetric in
the $m$ training points. It satisfies $\E[g\mid z_1,\dots,z_m]=0$ and $\E g^2<\infty$.

We take the Hoeffding decomposition of $g$ over the $m+1$ independent points \citep{hoeffding1948class}. Its components
that do not contain $z_0$ vanish, because $\E[g\mid\text{training points}]=0$. So it reads
$g=\sum_{S\subseteq\{1,\dots,m\}}g_{0,S}$, where $g_{0,S}$ is the component that depends on $z_0$ and on the points of
$S$. By symmetry $g_{0,S}=g^{(d)}(z_0;z_S)$ with $d=\abs{S}$, and this is the function
of~\eqref{eq:structure-component}. It is symmetric in its $d$ training points.

Different components are orthogonal, and there are $\binom md$ sets $S$ with $d$ points. So the variance shares
\[
v_d=\binom{m}{d}\frac{\E[(g^{(d)})^2]}{\E g^2}\qquad\text{satisfy}\qquad\sum_{d=0}^{m}v_d=1.
\]
Thus $v_d$ is the share of the variance of the held-out loss that is carried by interactions with exactly $d$ training
points.

For $d\ge1$ we define the \emph{swap covariance}
\[
\omega_{d-1}=\E\bigl[g^{(d)}(z;z',z_1,\dots,z_{d-1})\,g^{(d)}(z';z,z_1,\dots,z_{d-1})\bigr].
\]
It compares the same function with the test point and one of its training points exchanged. The two factors have the same
law. So the Cauchy--Schwarz inequality gives $\abs{\omega_{d-1}}\le\E[(g^{(d)})^2]$. The swap correlation of
Section~\ref{sec:structure} is $\theta_d=\omega_{d-1}/\E[(g^{(d)})^2]\in[-1,1]$, with $\theta_d=0$ when the denominator is
zero.

\paragraph{The damping factors.}
Recall from~\eqref{eq:spectrum} that $w_d=\prod_{r=0}^{d-2}\frac{sm-r}{m-1-r}$ for $1\le d\le m$, and that $w_1=1$. The
next lemma collects what we need about them. Powers with exponent zero are equal to one, also when the base is zero.

\begin{lemma}[Damping factors]\label{lem:a-damping}
Let $m=(K-1)\fsize$ and $sm=(K-2)\fsize$.
\begin{enumerate}[label=(\alph*),leftmargin=*]
\item We have $0\le w_d\le1$ for $1\le d\le m$. If $m\ge2$, then $w_d\le s'^{\,d-1}$ with $s'=sm/(m-1)\le1$.
\item For leave-one-out, $w_d=1$ for every $d$. For two folds, $w_d=0$ for every $d\ge2$.
\item Let $K$ be fixed and $m\to\infty$. Then $w_d\to s^{d-1}$ for every fixed $d$, and
\[
\max_{1\le d\le m}d\,\abs{w_d-s^{d-1}}\longrightarrow0 .
\]
\end{enumerate}
\end{lemma}

\begin{proof}\textbf{of Lemma~\ref{lem:a-damping}.}
\textbf{Step 1 (signs).} In the product, $r\le d-2\le m-2$. So every denominator $m-1-r$ is at least one. The factors with
$r<sm$ are positive. If $d-2\ge sm$, then the factor with $r=sm$ occurs, and it is zero. So $w_d\ge0$ in all cases, and
$w_d=0$ for $d\ge sm+2$.

\textbf{Step 2 (upper bound).} If $m=1$, the only factor is $w_1=1$, and~(a) holds. So let $m\ge2$, and let $r\le sm$. Since $sm=m-\fsize\le m-1$,
\[
(m-1)(sm-r)-sm(m-1-r)=-r\,(m-1-sm)\le0 .
\]
Hence $0\le\frac{sm-r}{m-1-r}\le\frac{sm}{m-1}=s'\le1$. If $d\le sm+2$, all the factors of $w_d$ have $r\le sm$, so
$w_d\le s'^{\,d-1}$. If $d>sm+2$, then $w_d=0$ by Step~1. This proves~(a).

\textbf{Step 3 (part (b)).} For leave-one-out $\fsize=1$ and $sm=m-1$, so every factor is one. For two folds $sm=0$, so the
factor with $r=0$ is zero, and it occurs as soon as $d\ge2$.

\textbf{Step 4 (one fixed order).} Let $K$ be fixed. Then $s$ is fixed and $s<1$. For fixed $r$, the factor
$\frac{sm-r}{m-1-r}$ tends to $s$ as $m\to\infty$. For fixed $d$ the product has $d-1$ factors, so $w_d\to s^{d-1}$.

\textbf{Step 5 (large orders).} Put $q=(1+s)/2$. Then $s<q<1$. Since $s'=sm/(m-1)\to s$, we have $s'\le q$ for all large
$m$. For such $m$, part~(a) shows that $w_d$ and $s^{d-1}$ both lie in $[0,q^{d-1}]$. So for every integer $D\ge1$,
\[
\max_{D<d\le m}d\,\abs{w_d-s^{d-1}}\le\sup_{d>D}d\,q^{d-1}.
\]
The right side does not depend on $m$. It tends to zero as $D\to\infty$, because $q<1$.

\textbf{Step 6 (conclusion).} Let $\epsilon>0$. By Step~5 there is a $D$ such that the orders $d>D$ contribute at most
$\epsilon$ to the maximum, for all large $m$. The orders $d\le D$ are finitely many. By Step~4 their maximum tends to
zero. So the whole maximum is at most $2\epsilon$ for all large $m$. This proves~(c).
\end{proof}

\begin{proof}\textbf{of Theorem~\ref{thm:spectrum}.}
Let $i\in F_k$ and $j\in F_l$ with $k\ne l$. The two training sets $T_k$ and $T_l$ share a set $C_0$ of $\abs{C_0}=sm$
points. Steps~1 to~4 show that
\begin{equation}\label{eq:a-2-7}
\Cov(g_i,g_j)=\sum_{c=0}^{sm}\binom{sm}{c}\,\omega_c .
\end{equation}

\textbf{Step 1.} We have $g_i=g(z_i;T_k)=\sum_{S\subseteq T_k}g_{i,S}$. In the same way
$g_j=\sum_{S'\subseteq T_l}g_{j,S'}$. Here $g_{i,S}$ is the component with test point $z_i$ and training set $S$.

\textbf{Step 2.} Two Hoeffding components with different sets of variables are orthogonal. To see this, condition on all
variables but one that is in exactly one of the two sets. So only pairs with $\{i\}\cup S=\{j\}\cup S'$ contribute.

\textbf{Step 3.} That equality forces $j\in S$ and $i\in S'$. It also forces $S\setminus\{j\}=S'\setminus\{i\}=:S_0$.
Since $S_0$ is a subset of both $T_k$ and $T_l$, it is a subset of $C_0$.

\textbf{Step 4.} Take $S_0$ with $c$ elements. By symmetry its contribution is $\omega_c$. There are $\binom{sm}{c}$ such
sets. This is~\eqref{eq:a-2-7}.

\textbf{Step 5 (the exact formula).} Put $d=c+1$. We write the binomial coefficients as products and cancel:
\[
m\,\binom{sm}{c}\Big/\binom{m}{c+1}=(c+1)\prod_{r=0}^{c-1}\frac{sm-r}{m-1-r}=d\,w_d .
\]
We multiply~\eqref{eq:a-2-7} by $m/\E g^2$. We insert $v_{c+1}$ and $\theta_{c+1}$. By
Proposition~\ref{prop:identity}(d) and~\eqref{eq:setting-infl}, $\infl-1=m\Cov(g_i,g_j)/\E g^2$. Hence
\begin{equation}\label{eq:a-2-8}
\infl-1=\frac{m\Cov(g_i,g_j)}{\E g^2}=\sum_{d=1}^{sm+1}d\,w_d\,v_d\,\theta_d=\sum_{d=1}^{m}d\,w_d\,v_d\,\theta_d .
\end{equation}
The last equality holds because $w_d=0$ for $d\ge sm+2$ (Step~1 of the proof of Lemma~\ref{lem:a-damping}). This
is~\eqref{eq:spectrum}.

\textbf{Step 6 (the factors).} The bounds $0\le w_d\le1$, the value $w_d=1$ for leave-one-out, and the limit
$w_d\to s^{d-1}$ for fixed $K$ and $d$ are parts~(a), (b) and~(c) of Lemma~\ref{lem:a-damping}.

\textbf{Step 7 (the difference of the two sums).} Let $K$ be fixed. By~\eqref{eq:a-2-8},
\[
(\infl-1)-\sum_{d=1}^{m}d\,s^{d-1}v_d\theta_d=\sum_{d=1}^{m}d\,(w_d-s^{d-1})\,v_d\theta_d .
\]
We have $\abs{v_d\theta_d}\le v_d$ and $\sum_{d=1}^mv_d\le1$. So
\begin{equation}\label{eq:a-damping-diff}
\Bigl|(\infl-1)-\sum_{d=1}^{m}d\,s^{d-1}v_d\theta_d\Bigr|\le\max_{1\le d\le m}d\,\abs{w_d-s^{d-1}} .
\end{equation}
The right side tends to zero as $m\to\infty$, by Lemma~\ref{lem:a-damping}(c). It depends on $K$ and $m$ only. So the
convergence is uniform in the rule, the loss and the law of the points, which may all change with $m$.
\end{proof}

\begin{remark}[What the limit statement does not say]
All sums above are finite, so there is no question of convergence of a series. The numbers $v_d$ and $\theta_d$ depend on
$m$, and we do not claim that they converge. That $K$ is fixed matters in Step~7. For leave-one-out, $s=1-1/m$ and $w_d=1$.
A rule with $v_m=\theta_m=1$ exists (Part~3 in Section~\ref{app:universal}). For it the exact sum is $m$, and the sum with
$s^{d-1}$ is $m(1-1/m)^{m-1}$, which is close to $m/e$.
\end{remark}

\begin{remark}[Which orders matter]
For fixed $K$, only interaction orders up to a multiple of $1/(1-s)=K-1$ matter. Indeed, by
Lemma~\ref{lem:a-damping}(a), the part of the sum in~\eqref{eq:a-2-8} beyond the order $d_0$ is at most
$\sup_{d>d_0}d\,s'^{\,d-1}$, whatever the rule and the loss. Leave-one-out has no damping: there
$\infl-1=\sum_{d=1}^md\,v_d\theta_d$.
\end{remark}

\begin{remark}[Heuristic readings]
The following two readings are heuristic; they are not proved and nothing in the paper relies on them. For ridge
regression, matching~\eqref{eq:a-2-8} with the limit law suggests $v_d\theta_d=(1-\delta)^2(d+1)\delta^d$, which is a
spectrum of negative binomial form with swap correlations equal to one in the limit. For a critical learner, one expects
$v_d\theta_d$ to have a tail of order $d^{-5/3}$, so that the leave-one-out sum up to $d=n$ grows like $n^{1/3}$.
\end{remark}

\subsection{The Sharp Universal Bound}\label{app:universal}

The hypotheses (a) to (c) of Section~\ref{app:spectrum} remain in force in Parts~1 to~4 below. Recall
from~\eqref{eq:sharp-bound} that
\[
b(K,\fsize)=\max_{1\le d\le m}d\,w_d,\qquad w_d=\prod_{r=0}^{d-2}\frac{sm-r}{m-1-r},\qquad m=(K-1)\fsize,\quad
sm=(K-2)\fsize .
\]

\begin{proof}\textbf{of Corollary~\ref{cor:universal}.}
The proof has five parts. Part~1 gives the bound $\abs{\infl-1}\le b(K,\fsize)$. Part~2 gives the size of
$b(K,\fsize)$. Part~3 gives a rule that attains the bound. Part~4 treats the growth exponents mentioned after the
corollary. Part~5 drops the hypotheses on the rule and on the folds.

\medskip
\noindent\textbf{Part 1: the bound.}

\textbf{Step 1.} In~\eqref{eq:a-2-8} we have $\abs{\theta_d}\le1$, $v_d\ge0$ and $\sum_{d=1}^m v_d\le1$.

\textbf{Step 2.} The factors $w_d$ are non-negative, by Lemma~\ref{lem:a-damping}(a).

\textbf{Step 3.} So $\abs{\infl-1}$ is at most the largest coefficient $d\,w_d$, which is $b(K,\fsize)$. This is the bound
of~\eqref{eq:sharp-bound}.

\medskip
\noindent\textbf{Part 2: the size of the bound.}

\emph{Step 1 (leave-one-out and two folds).} For leave-one-out $w_d=1$ for every $d$, so $b(K,1)=m=K-1=n-1$. For two folds
$w_1=1$ and $w_d=0$ for $d\ge2$, so $b(2,\fsize)=1$. Both facts are Lemma~\ref{lem:a-damping}(b).

\emph{Step 2 (a second form of the product).} For $1\le d\le m$,
\begin{equation}\label{eq:a-2-8b}
w_d=\prod_{r=0}^{d-2}\frac{m-\fsize-r}{m-1-r}=\prod_{q=1}^{\fsize-1}\frac{m-d+1-q}{m-q}.
\end{equation}
Suppose first that $d\le m-\fsize+1$. We write the product with factorials and cancel:
\[
\prod_{r=0}^{d-2}\frac{m-\fsize-r}{m-1-r}
=\frac{(m-\fsize)!}{(m-\fsize-d+1)!}\cdot\frac{(m-d)!}{(m-1)!}
=\prod_{q=1}^{\fsize-1}\frac{m-d+1-q}{m-q}.
\]
Suppose next that $d>m-\fsize+1$. Then the factorial $(m-\fsize-d+1)!$ is not defined, but both products
in~\eqref{eq:a-2-8b} are zero. The left one contains the factor with $r=m-\fsize$. The right one contains the factor
with $q=m-d+1\le\fsize-1$. So~\eqref{eq:a-2-8b} holds in all cases. Its right side has only $\fsize-1$ factors.

\emph{Step 3 (fixed $\fsize$, $K\to\infty$).} Put $d=\xi m$. Each factor on the right of~\eqref{eq:a-2-8b} is
$1-\xi+O(1/m)$, uniformly in $\xi\in[0,1]$. So the coefficient $d\,w_d$ is $m\,\xi(1-\xi)^{\fsize-1}+O(1)$, uniformly in
$\xi$.

\emph{Step 4.} The function $\xi(1-\xi)^{\fsize-1}$ is maximal at $\xi=1/\fsize$, where it equals
$(1/\fsize)(1-1/\fsize)^{\fsize-1}$. The corresponding order $d=m/\fsize=K-1$ is an integer. Hence
\begin{equation}\label{eq:a-2-8c}
b(K,\fsize)=(K-1)\Bigl(1-\frac1{\fsize}\Bigr)^{\fsize-1}(1+o(1))\qquad(\fsize\text{ fixed},\ K\to\infty).
\end{equation}
For $\fsize=1$ the factor is $1$.

The factor per fold in~\eqref{eq:a-2-8c} is $1$, $0.5$, $0.444$, $0.422$, $0.410$, $0.387$ at
$\fsize=1,2,3,4,5,10$. It decreases to $1/e=0.368$ as $\fsize\to\infty$.

\emph{Step 5 ($K\ge3$ fixed, $\fsize\to\infty$).} By Lemma~\ref{lem:a-damping}(c), $d\,w_d$ differs from $d\,s^{d-1}$ by a
quantity that tends to zero uniformly in $1\le d\le m$. So $b(K,\fsize)\to\max_{d\ge1}d\,s^{d-1}$.

\emph{Step 6 (the maximum).} The ratio of two consecutive terms is $(d+1)s/d$. It is at least one if and only if
$d\le s/(1-s)=K-2$. So the maximum is attained at $d=K-1$. Since $s=1-1/(K-1)$, it equals
$(K-1)\bigl(1-1/(K-1)\bigr)^{K-2}$. It is about $(K-1)/e$ when $K$ is also large.

\emph{Exact values.} Table~\ref{tab:a-sharp-bound} gives some values of $b(K,\fsize)$. Recall that $\infl\le1+b$.

\emph{A simpler and weaker form.} Let $m\ge2$. By Lemma~\ref{lem:a-damping}(a),
$b(K,\fsize)\le\max_{1\le d\le m}d\,s'^{\,d-1}$. This is an equality for $K=2$ and for leave-one-out, and in the limit
$\fsize\to\infty$ at fixed $K$. At $\fsize=2$ and large $K$ the simpler form is about $0.74(K-1)$, against the sharp
value $0.5(K-1)$.

\medskip
\noindent\textbf{Part 3: the parity rule attains the bound.}
The rule below is a measurable rule that does not depend on the order of its training points. It is artificial.

\textbf{Step 1 (the rule).} Let the points be independent fair signs $z_t=\pm1$. Fix $d$ with $1\le d\le m$. Let
$\mathsf{e}_d(T)$ be the elementary symmetric polynomial of degree $d$ of the labels in the training set $T$, that is, the
sum over all sets of $d$ training points of the product of their labels. The predictor trained on $T$ is the number
$\widehat f_T=\mathsf{e}_d(T)/\sqrt{\binom{m}{d}}$. The loss is $(z-\vartheta\widehat f_T)^2$ with a constant
$\vartheta\ne0$.

\textbf{Step 2.} Then $g(z_0;T)=-2\vartheta z_0\widehat f_T$. This is a pure interaction of order $d$. It is invariant
under the exchange of the test point with any of its $d$ training points. So $v_d=1$ and $\theta_d=1$.

\textbf{Step 3.} Hence~\eqref{eq:a-2-8} gives exactly $\infl-1=d\,w_d$. This tends to $d\,s^{d-1}$ as $m\to\infty$ with
$K$ and $d$ fixed.

\textbf{Step 4.} Take for $d$ an order that maximises $d\,w_d$. Then $\infl=1+b(K,\fsize)$, exactly and at every finite
$m$. The maximising order is near $m/\fsize=K-1$.

\textbf{Step 5.} For leave-one-out and $d=m$, the predictor is the parity of all training labels. All centred held-out
losses are then equal, and $\infl=n=K$ exactly.

\textbf{Step 6.} For $3\le K<n$ the sharp bound $1+b(K,\fsize)$ is smaller than $K$. At $K=5$ it is $3.29$, $3.04$,
$2.88$ for $\fsize=2,3,5$, and $2.69$ as $\fsize\to\infty$. At $K=10$ it is $5.76$, $5.24$, $4.91$ and $4.51$.

To see the inequality, use the bound $\infl\le K$ of Part~5 below for the parity rule. Equality there needs that the sums
$S_k$ of the $g_i$ over the folds are all equal. For the parity rule, $S_k$ is a multiple of the sum of all products of
$d+1$ labels of which exactly one is in $F_k$. If $S_1=\dots=S_K$, then each of these products has exactly one label in
every fold, so $d+1=K$. But for $\fsize\ge2$ and $K\ge3$ the sum $S_1$ also contains products with $d=K-1$ labels outside
$F_1$, two of them in $F_2$. So the sums are not all equal, and $\infl<K$.

\medskip
\noindent\textbf{Part 4: growth exponents.}
The exponent of a rule is defined here as $\lim\log(\infl-1)/\log K$, where $n\to\infty$ first at fixed $K$, and then
$K\to\infty$. We say that a rule has a fixed spectrum if its shares $v_d$ converge, as $m\to\infty$, to numbers with sum
one that do not depend on $K$.

\textbf{Step 1.} A fixed degree $d$ gives the exponent $0$.

\textbf{Step 2 (mixing degrees).} Take the predictor $\sum_{d=1}^m\sqrt{\pi_d}\,\mathsf{e}_d(T)/\sqrt{\binom{m}{d}}$, with
weights $\pi_d$ proportional to $d^{-(1+\beta)}$, $0<\beta<1$ and $\sum_{d\ge1}\pi_d=1$. It gives
\[
\infl-1\;\longrightarrow\;\sum_{d\ge1}d\,s^{d-1}\pi_d .
\]
The sum is of order $(K-1)^{1-\beta}$; precisely it is equivalent to $\Gamma(1-\beta)/\zeta(1+\beta)$ times that
power. So every exponent in $[0,1)$ is attained by some (artificial) rule with a fixed spectrum.

\textbf{Step 3 (no linear growth with a fixed spectrum).} Linear growth is not possible for one rule with a fixed
spectrum in this order of limits. Indeed, $d\,s^{d-1}\le K-1$ for every $d$, and $d\,s^{d-1}/(K-1)\to0$ for each $d$.
So $\sum_d d\,s^{d-1}\pi_d=o(K)$ by dominated convergence.

\textbf{Step 4 (exponent one).} The exponent one is still attained with a fixed spectrum. Weights $\pi_d$ proportional to
$1/(d\log^2(d+1))$ give a growth of order $K/\log^2K$. Exactly linear growth is attained when the rule may depend on $K$
(degree $d=K-1$), or at leave-one-out by the parity of all labels.

\textbf{Step 5.} The exponent is therefore not a universal constant. It is governed by the tail of the interaction
spectrum of the held-out loss. If $v_d\theta_d\sim\text{const}\cdot d^{-(1+\beta)}$ with a positive constant and
$0<\beta<1$, uniformly in $m$, then $\infl-1$ grows like $K^{1-\beta}$. Suppose instead that $v_d\theta_d$ converges for
every $d$, that $\sum_d d\,\abs{v_d\theta_d}$ converges uniformly in $m$, and that the limits have a positive sum
$\sum_d d\,v_d\theta_d$. Then $\infl-1$ stays bounded in $K$, and the exponent is $0$.

\medskip
\noindent\textbf{Part 5: without permutation invariance or equal folds.}
For an arbitrary rule and arbitrary folds we claim that $\infl\le K$. Here $\infl$ is
$n\Var(\CV-\Errw)$ divided by $\Ebar g^2=(1/n)\sum_i\E g_i^2$.

\textbf{Step 1.} The held-out losses of two points of one fold are uncorrelated, by
Proposition~\ref{prop:identity}(a).

\textbf{Step 2.} Let $S_k$ be the sum of $g_i$ over fold $k$. By the Cauchy--Schwarz inequality,
\[
\Var\Bigl(\sum_kS_k\Bigr)\le K\sum_k\Var S_k=K\sum_i\E g_i^2 .
\]

\textbf{Step 3.} Divide by $n$. We get $n\Var(\CV-\Errw)\le K\,(1/n)\sum_i\E g_i^2$, that is, $\infl\le K$.

\textbf{Step 4 (the bound $K$ is attained).} It is attained for every $K$ and every $\fsize$ by a rule that depends on
the order of its points. Let the points be independent fair signs $z_t$, and let the folds be consecutive blocks of
$\fsize$ points. The rule cuts its training points into $K-1$ consecutive blocks of $\fsize$ points, which are the other
folds. Let $Z_l$ be the sum of the labels of $F_l$. The model of fold $k$ predicts $\prod_{l\ne k}Z_l$, the product over
the $K-1$ training blocks. The loss is $(z-\vartheta\widehat f_T)^2$ with $\vartheta\ne0$.

\textbf{Step 5.} Then $g_i=-2\vartheta z_i\prod_{l\ne k}Z_l$ for $i\in F_k$. So
\[
S_k=-2\vartheta Z_k\prod_{l\ne k}Z_l=-2\vartheta\prod_{l=1}^{K}Z_l ,
\]
which is the same for every $k$.

\textbf{Step 6.} Hence $n\Var(\CV-\Errw)=K^2\,\E S_1^2/n$ with $\E S_1^2=4\vartheta^2\fsize^K$. On the other hand,
$\E g^2=4\vartheta^2\fsize^{K-1}$. Therefore $\infl=K^2\fsize/n=K$.

\textbf{Step 7 (unequal folds).} With unequal folds the bound of Part~1 can fail even for a rule that does not depend on
the order of its points. Take $n=30$ fair signs and folds of sizes $1,1,1,1,26$. A training set then has $29$ or $4$
points. The rule predicts the product of all its training labels if it has $29$ of them, and zero otherwise. The loss is
again $(z-\vartheta\widehat f_T)^2$. For each of the four folds of one point,
$g_i=-2\vartheta\prod_{t=1}^{30}z_t$. For the points of the large fold $g_i=0$. So $\sum_ig_i$ has variance
$16\cdot4\vartheta^2$, while $\sum_i\E g_i^2=4\cdot4\vartheta^2$, and $\infl=16/4=4$. Five equal folds of six points would
give at most $1+b(5,6)=2.843$.
\end{proof}

\begin{table}[t]
\centering
\begin{tabular}{@{}rrrrrrrrr@{}}
\toprule
$K$ & $\fsize=1$ & $2$ & $3$ & $5$ & $10$ & $50$ & $\fsize\to\infty$ & $(K-1)/e$ \\
\midrule
2 & 1 & 1 & 1 & 1 & 1 & 1 & 1 & 0.368 \\
3 & 2 & 1.333 & 1.200 & 1.111 & 1.053 & 1.010 & 1 & 0.736 \\
5 & 4 & 2.286 & 2.036 & 1.878 & 1.777 & 1.705 & 1.688 & 1.472 \\
10 & 9 & 4.765 & 4.237 & 3.905 & 3.694 & 3.543 & 3.508 & 3.311 \\
20 & 19 & 9.757 & 8.673 & 7.994 & 7.561 & 7.252 & 7.179 & 6.990 \\
50 & 49 & 24.75 & 22.00 & 20.28 & 19.18 & 18.40 & 18.21 & 18.03 \\
\bottomrule
\end{tabular}
\caption{Values of the sharp bound $b(K,\fsize)$, so that $\infl\le1+b(K,\fsize)$, for folds of size $\fsize$.}
\label{tab:a-sharp-bound}
\end{table}

\subsection{The Two-Fold Law}\label{app:twofold}

\paragraph{Setting and hypotheses.}
Let $T$ be a training set of $m$ points $(x_t,y_t)$ with $y_t=x_t^\T\betastar+\eps_t$. Here $x_t\sim\Normal(0,I_p)$,
the noise $\eps_t$ is independent of $x_t$ with mean $0$, $p\ge3$, and $\sigma^2=\E\eps_t^2$. Write $X_T$ for the
$m\times p$ matrix of the training features, $\eps_T$ for the vector of the noises, and
$e_T=\betahat_T-\betastar$. The evaluation loss is the squared error, so that
$g(z;T)=(y-x^\T\betahat_T)^2-\E\bigl[(y-x^\T\betahat_T)^2\mid T\bigr]$.

\begin{enumerate}[leftmargin=*]
\item[(E0)] $\betahat_T$ does not depend on the order of the training points.
\item[(E1)] (Rotations.) $\betahat_T(\{(Ox_t,y_t)\})=O\,\betahat_T(\{(x_t,y_t)\})$ for every orthogonal matrix $O$.
\item[(E2)] (Regression equivariance.) $\betahat_T(\{(x_t,y_t+x_t^\T v)\})=\betahat_T+v$ for every $v\in\R^p$. This
forces $X_T$ to have full column rank, so $p\le m$.
\item[(M)] (Moments, uniform in $m$.) This is condition~\eqref{eq:structure-moments}: $\E\norm{e_T}^8\le M_8$,
$\E(x_1^\T e_T)^4\le M_4$ for $z_1\in T$, and $p\ge\underline{\aspect}\,m$ for a fixed $\underline{\aspect}>0$. In addition
$\E\eps^4<\infty$, which is automatic for the Gaussian noise of Theorem~\ref{thm:twofold}.
\end{enumerate}

Write $\tau_m^2=\E\norm{e_T}^2$ and $A_m=\E[\eps_1x_1^\T e_T]$ for $z_1\in T$. We take $K=2$. The two training sets
are then disjoint, and $i$ and $j$ are in different folds.

\begin{proposition}[Two folds, general form]\label{prop:a-twofold}
Assume \textup{(E0)}, \textup{(E1)}, $\E\norm{e_T}^4<\infty$, $\E\eps^4<\infty$, and either \textup{(E2)} or
$\betastar=0$. Let $K=2$. Then
\begin{equation}\label{eq:a-2-9}
m\Cov(g_i,g_j)=\frac{4m}{p}A_m^2+\mathrm{rem}_m,\qquad
\abs{\mathrm{rem}_m}\le\frac{4\Var(\norm{e_T}^2)}{p-1}+6m\,\E\mathsf{z}_1^2,
\end{equation}
where $\mathsf{z}_1=\E[(\widehat{x}_1^\T e_T)^2\mid z_1]-\tau_m^2/p$ and $\widehat{x}=x/\norm{x}$. Under
\textup{(M)}, $\abs{\mathrm{rem}_m}\le C/m$ with $C$ depending on $\underline{\aspect}$, $M_4$, $M_8$ only, and more explicitly
\begin{equation}\label{eq:a-2-9a}
\abs{\mathrm{rem}_m}\le\frac{4M_8^{1/2}}{p-1}
+6m\Bigl[\frac{8M_4+2M_8^{1/2}}{p^2}+2M_8^{1/2}\exp(-0.048p)\Bigr].
\end{equation}
\end{proposition}

The two parts of Theorem~\ref{thm:twofold} follow from this proposition. Both parts keep its hypotheses, in particular
\textup{(E0)}, \textup{(E1)}, $\E\norm{e_T}^4<\infty$ and $\E\eps^4<\infty$, and both assume
$\eps\sim\Normal(0,\sigma^2)$. In addition:
\begin{enumerate}[label=(\roman*),leftmargin=*]
\item \emph{(Regression-equivariant learners.)} Under \textup{(E2)} we have $A_m=\sigma^2p/m$ exactly, and
\begin{equation}\label{eq:a-2-9b}
m\Cov(g_i,g_j)=\frac{4\sigma^4p}{m}+\mathrm{rem}_m .
\end{equation}
No continuity of the learner is assumed.
\item \emph{(Zero signal, no regression equivariance.)} Suppose that $\betastar=0$, that the fitted value
$\widehat y_1=x_1^\T\betahat_T$ is absolutely continuous in $\eps_1$, and that
$\E\abs{\partial\widehat y_1/\partial\eps_1}<\infty$. Put
$\df=\E\sum_{t\in T}\partial\widehat y_t/\partial y_t$. Then $A_m=\sigma^2\,\df/m$, and
\begin{equation}\label{eq:a-2-9c}
m\Cov(g_i,g_j)=\frac{4\sigma^4\,\df^2}{pm}+\mathrm{rem}_m .
\end{equation}
\end{enumerate}
In all cases $n\Var(\CV-\Errfold)=\E g^2+m\Cov(g_i,g_j)$.

\paragraph{Absolute continuity cannot be dropped in part~(ii).}
Here is a counter-example. Let $H$ be the hat matrix of the training set, with $X_T$ of full column rank. The pre-test rule
returns the least-squares fit if $\norm{Hy}^2>p\,\sigma^2$, and zero otherwise. It satisfies \textup{(E0)} and
\textup{(E1)}. Let $\betastar=0$ and $P_q=\Prob(\chi^2_q>p)$.

Then $\norm{H\eps_T}^2/\sigma^2$ has the law $\chi^2_p$. So
$m\,A_m=\E\bigl[\eps_T^\T H\eps_T\,\ind\{\norm{H\eps_T}^2>p\,\sigma^2\}\bigr]$, which gives
\[
A_m=\frac{\sigma^2}{m}\,\E\bigl[\chi^2_p\,\ind\{\chi^2_p>p\}\bigr]=\frac{\sigma^2\,p\,P_{p+2}}{m}.
\]
The derivative of the fitted values exists almost everywhere, and it would give $\df=p\,P_p$. The difference is
\[
P_{p+2}-P_p=\frac{(p/2)^{p/2}\,e^{-p/2}}{\Gamma(p/2+1)},
\]
which is equivalent to $(\pi p)^{-1/2}$ as $p\to\infty$.

Let $p/m$ stay between two constants in $(0,1)$. Then the rule satisfies \textup{(M)} for large $m$. Indeed, since
$\betastar=0$, $\norm{e_T}$ is at most the norm of the least-squares error, whose eighth moment is bounded. And $x_1^\T e_T$ is
either $(H\eps_T)_1$ or zero, so $\E(x_1^\T e_T)^4\le3\sigma^4$. Hence the remainder in~\eqref{eq:a-2-9} is $O(1/m)$.

On the other hand, $(4m/p)A_m^2$ exceeds $4\sigma^4\,\df^2/(pm)$ by $4\sigma^4(p/m)(P_{p+2}^2-P_p^2)$. This is of exact order
$m^{-1/2}$. So~\eqref{eq:a-2-9c} fails, although~\eqref{eq:a-2-9} holds.

\begin{proof}\textbf{of Proposition~\ref{prop:a-twofold} and of Theorem~\ref{thm:twofold}.}
Steps~1 to~5 and Step~8 prove the proposition. Steps~6 and~7 compute $A_m$ in the two parts of the theorem. Step~9 proves
the limit~\eqref{eq:structure-twofold-limit}.

\textbf{Step 1 (reduction).} For $K=2$ the two training sets are disjoint. So by \textup{(E0)}
and~\eqref{eq:a-2-7} there is the single term $c=0$:
\[
\Cov(g_i,g_j)=\omega_0=\E\bigl[g^{(1)}(z_i;z_j)\,g^{(1)}(z_j;z_i)\bigr],
\]
where $g^{(1)}$ is the component of order one~\eqref{eq:structure-component}, that is, for $z_1\in T$,
\[
g^{(1)}(z_0;z_1)=\E[g(z_0;T)\mid z_0,z_1]-\E[g(z_0;T)\mid z_0].
\]

\textbf{Step 2 (conditional moments).} The error $e_T$ is a function of the $(x_t,\eps_t)$ only. Indeed, under
\textup{(E2)} with $v=\betastar$, $\betahat_T(X_T,X_T\betastar+\eps_T)=\betastar+\betahat_T(X_T,\eps_T)$. For
$\betastar=0$ this is trivial. Write
\[
\mathsf{m}_1=\E[e_T\mid z_1],\qquad\mathsf{M}_1=\E[e_Te_T^\T\mid z_1],\qquad\bar{\mathsf{M}}=\E[e_Te_T^\T].
\]
We have
\[
g(z_0;T)=(\eps_0^2-\sigma^2)-2\eps_0x_0^\T e_T+\bigl\langle x_0x_0^\T-I,\,e_Te_T^\T\bigr\rangle .
\]
Therefore
\[
g^{(1)}(z_0;z_1)=-2\eps_0x_0^\T(\mathsf{m}_1-\E e_T)+\bigl\langle x_0x_0^\T-I,\,\mathsf{M}_1-\bar{\mathsf{M}}\bigr\rangle .
\]

\emph{Step 2a (rotation equivariance of the error).} By \textup{(E1)} and Step~2,
$e_T(OX,\eps)=O\,e_T(X,\eps)$, where $OX$ stands for the points $Ox_t$.

\textbf{Step 3 (isotropy).} Apply Step~2a with $O=-I$. By the symmetry of the design, $\E e_T=0$. Next use the rotations
that fix $x_1$. They give
\[
\mathsf{m}_1=\nu_1x_1\quad\text{with}\quad\nu_1=\E[x_1^\T e_T\mid z_1]/\norm{x_1}^2,\qquad
\mathsf{M}_1=\mathsf{c}_1I+\mathsf{d}_1\widehat{x}_1\widehat{x}_1^\T .
\]
In the same way $\bar{\mathsf{M}}=(\tau_m^2/p)I$. The scalars $\nu_1$, $\mathsf{c}_1$, $\mathsf{d}_1$ depend on $z_1$
through $(\norm{x_1},\eps_1)$ only.

\textbf{Step 4.} Put $u=\widehat{x}_0^\T\widehat{x}_1$, $N_t=\norm{x_t}$ and $\mathsf{a}_1=\mathsf{c}_1-\tau_m^2/p$. Then
\[
g^{(1)}(z_0;z_1)=-2\eps_0\nu_1N_0N_1u+\mathsf{a}_1(N_0^2-p)+\mathsf{d}_1(N_0^2u^2-1).
\]
The function $g^{(1)}(z_1;z_0)$ is the same with the indices $0$ and $1$ exchanged.

\textbf{Step 5.} The variable $u$ is independent of $(N_0,N_1,\eps_0,\eps_1)$. Moreover $\E u=\E u^3=0$ and
$\E u^2=1/p$. So in the product $g^{(1)}(z_0;z_1)g^{(1)}(z_1;z_0)$ the terms that are odd in $u$ vanish. We get
\[
\omega_0=\frac4p\,\E[\eps_0\nu_0N_0^2]\;\E[\eps_1\nu_1N_1^2]+\omega_0^{\mathrm{ev}},
\]
where $\omega_0^{\mathrm{ev}}$ is the expectation of the product of the two parts that are even in $u$. Since
$\nu_1N_1^2=\E[x_1^\T e_T\mid z_1]$, both expectations are equal to $A_m$. So the first term is $(4/p)A_m^2$. Up to this
point the law of the noise was not used, apart from its mean and moments.

\textbf{Step 6 (the value of $A_m$ in part (i)).} Fix $X=X_T$ and write $\betahat(\eps)$ for $\betahat_T(X,\eps)$, so
that $e_T=\betahat(\eps)$ with $\eps=\eps_T$. Let $v\in\R^p$.

\emph{Step 6a.} By \textup{(E2)}, $\betahat(\eps+Xv)=\betahat(\eps)+v$. Take expectations given $X$:
\[
\E[\betahat(\eps+Xv)\mid X]=\E[\betahat(\eps)\mid X]+v .
\]

\emph{Step 6b.} Given $X$, the vector $\eps+Xv$ is $\Normal(Xv,\sigma^2I_m)$. Its density with respect to that of $\eps$
is
\[
\mathrm{LR}_v(\eps)=\exp\Bigl(\frac{v^\T X^\T\eps}{\sigma^2}-\frac{\norm{Xv}^2}{2\sigma^2}\Bigr).
\]
So $\E[\betahat(\eps)\,\mathrm{LR}_v(\eps)\mid X]=\E[\betahat(\eps)\mid X]+v$.

\emph{Step 6c.} Put $v=r\mathsf{u}$ with $\norm{\mathsf{u}}=1$ and divide by $r$:
\[
\E\Bigl[\betahat(\eps)\,\frac{\mathrm{LR}_{r\mathsf{u}}(\eps)-1}{r}\Bigm|X\Bigr]=\mathsf{u}.
\]
As $r\to0$, $(\mathrm{LR}_{r\mathsf{u}}-1)/r\to\mathsf{u}^\T X^\T\eps/\sigma^2$ in $L^2$ of the Gaussian law of
$\eps$. Since $\E[\norm{\betahat(\eps)}^2\mid X]<\infty$ for almost every $X$, the limit may be taken inside:
\[
\E[\betahat(\eps)\,\eps^\T X\mid X]\,\mathsf{u}=\sigma^2\mathsf{u}.
\]

\emph{Step 6d.} This holds for every unit vector $\mathsf{u}$, so
\begin{equation}\label{eq:a-2-9d}
\E\bigl[e_T\,\eps_T^\T X_T\mid X_T\bigr]=\sigma^2I_p .
\end{equation}

\emph{Step 6e.} Take the trace: $\E\bigl[\sum_t\eps_tx_t^\T e_T\bigr]=\sigma^2p$. By \textup{(E0)} the $m$ terms have
the same expectation. So $A_m=\sigma^2p/m$. No derivative of the learner appears. Then
$(4m/p)A_m^2=4\sigma^4p/m$, which gives~\eqref{eq:a-2-9b}.

\textbf{Step 7 (the value of $A_m$ in part (ii)).} Here $e_T=\betahat_T$. By Stein's lemma \citep{stein1981estimation}
in $\eps_1$, given everything else, and then by \textup{(E0)},
\[
A_m=\E[\eps_1\widehat y_1]=\sigma^2\,\E\Bigl[\frac{\partial\widehat y_1}{\partial\eps_1}\Bigr]
=\frac{\sigma^2\,\df}{m}.
\]
So $(4m/p)A_m^2=4\sigma^4\,\df^2/(pm)$, which gives~\eqref{eq:a-2-9c}.

\textbf{Step 8 (the remainder).} \emph{Step 8a.} By the Cauchy--Schwarz inequality and symmetry,
\[
\abs{\omega_0^{\mathrm{ev}}}\le\E\bigl\langle x_0x_0^\T-I,\,\mathsf{M}_1-\bar{\mathsf{M}}\bigr\rangle^2
=2\,\E\frob{\mathsf{M}_1-\bar{\mathsf{M}}}^2 .
\]
The equality is the variance of a Gaussian quadratic form.

\emph{Step 8b.} We have
$\mathsf{M}_1-\bar{\mathsf{M}}=\mathsf{a}_1I+\mathsf{d}_1\widehat{x}_1\widehat{x}_1^\T$. Hence
\[
\frob{\mathsf{M}_1-\bar{\mathsf{M}}}^2=(p-1)\mathsf{a}_1^2+(\mathsf{a}_1+\mathsf{d}_1)^2 .
\]

\emph{Step 8c.} Now $\mathsf{a}_1+\mathsf{d}_1=\mathsf{z}_1$. Also $(p-1)\mathsf{a}_1=\mathsf{w}_1-\mathsf{z}_1$ with
$\mathsf{w}_1=\E[\norm{e_T}^2\mid z_1]-\tau_m^2$. So, since $p\ge3$,
\[
\frob{\mathsf{M}_1-\bar{\mathsf{M}}}^2\le\frac{2\mathsf{w}_1^2}{p-1}+3\mathsf{z}_1^2 .
\]

\emph{Step 8d.} The first-order Hoeffding projections of $\norm{e_T}^2$ on the $m$ training points are orthogonal. By
\textup{(E0)} they have the same variance. So $m\,\E\mathsf{w}_1^2\le\Var(\norm{e_T}^2)$.

\emph{Step 8e.} Multiply by $m$:
\[
m\abs{\omega_0^{\mathrm{ev}}}\le\frac{4\Var(\norm{e_T}^2)}{p-1}+6m\,\E\mathsf{z}_1^2 .
\]
This is~\eqref{eq:a-2-9}.

\emph{Step 8f (under (M)).} First, $\Var(\norm{e_T}^2)\le\E\norm{e_T}^4\le M_8^{1/2}$, and $\tau_m^4\le M_8^{1/2}$.
Next, by Jensen's inequality,
\[
\E\mathsf{z}_1^2\le2\,\E(\widehat{x}_1^\T e_T)^4+\frac{2\tau_m^4}{p^2}.
\]
We split the first expectation according to the size of $\norm{x_1}^2$.

\emph{Step 8g.} If $\norm{x_1}^2\ge p/2$, then
$(\widehat{x}_1^\T e_T)^4=(x_1^\T e_T)^4/\norm{x_1}^4\le4(x_1^\T e_T)^4/p^2$. This part contributes at most
$2\times4M_4/p^2$.

\emph{Step 8h.} If $\norm{x_1}^2<p/2$, then $(\widehat{x}_1^\T e_T)^4\le\norm{e_T}^4$. By the Cauchy--Schwarz
inequality this part contributes at most $2\bigl(M_8\,\Prob(\norm{x_1}^2<p/2)\bigr)^{1/2}$. By Chernoff's bound,
\[
\Prob(\chi^2_p<p/2)\le(e^{1/2}/2)^{p/2}\le\exp(-0.096p).
\]
So the part is at most $2M_8^{1/2}\exp(-0.048p)$.

\emph{Step 8i.} Add the three pieces and multiply by $6m$. Together with the first term, this
is~\eqref{eq:a-2-9a}. With $p\ge\underline{\aspect}\,m$, every term is at most $C/m$.

\textbf{Step 9 (the limit of the inflation).} The formula $n\Var(\CV-\Errfold)=\E g^2+m\Cov(g_i,g_j)$ is
Proposition~\ref{prop:identity}(d). So $\infl-1=m\Cov(g_i,g_j)/\E g^2$.

\emph{Step 9a (the naive term).} Given $T$, the residual $y-x^\T\betahat_T=\eps-x^\T e_T$ of a new point is Gaussian with
mean zero and variance $\sigma^2+\norm{e_T}^2$. The square of such a variable has variance
$2(\sigma^2+\norm{e_T}^2)^2$. So $\E g^2=2\,\E(\sigma^2+\norm{e_T}^2)^2$.

\emph{Step 9b.} Suppose that $\sigma^2+\norm{e_T}^2\to R$ in $L^2$. Then $\E g^2\to2R^2$, and $R\ge\sigma^2>0$. In
part~(i), if also $p/m\to\aspect$, then~\eqref{eq:a-2-9b} gives $m\Cov(g_i,g_j)\to4\sigma^4\aspect$. The quotient tends to
$2\aspect\sigma^4/R^2$. This is~\eqref{eq:structure-twofold-limit}.
\end{proof}

\paragraph{Least absolute deviations.}
Let $p\le m$. For the Gaussian design the least-absolute-deviations fit is unique almost surely
(Remark~\ref{rem:e-lad}(1)). So it satisfies \textup{(E0)}, \textup{(E1)} and \textup{(E2)}. The moment condition
\textup{(M)} follows from Lemma~\ref{lem:e-lad-moments}, as the first remark below explains. So the cross term tends to
$4\sigma^4\aspect$ when $p/m\to\aspect\in(0,1)$, by part~(i).

For the inflation factor we also need that the risk converges in $L^2$. Let $\tau_0$ be the constant
of~\eqref{eq:critical-lad-objects}. By Proposition~\ref{prop:e-lad-fit}, $\norm{e_T}^2\to\tau_0^2$ in probability and in every
$L^k$. In particular $\E(\norm{e_T}^2-\tau_0^2)^2\to0$. The proof of that proposition takes the convex Gaussian min-max
theorem (Theorem~\ref{thm:e-cgmt}) as given. It does not use the two-fold law, so the argument is not circular. The
convergence in probability is also a published result on one fitted model \citep{thrampoulidis2018precise}.

Hence $\sigma^2+\norm{e_T}^2\to R_0=\sigma^2+\tau_0^2$ in $L^2$, and~\eqref{eq:structure-twofold-limit} gives, for $K=2$,
\begin{equation*}
\infl-1\;\longrightarrow\;\frac{2\aspect\sigma^4}{(\sigma^2+\tau_0^2)^2}=2\aspect\,c_{12}^2,
\qquad c_{12}=\frac{\sigma^2}{R_0}.
\end{equation*}
This is formula~\eqref{eq:lad-formula} at $s=0$, where $q_0^0=0$. No two-model limit, no linear response and no smoothness
enter: only isotropy, the Gaussian law of the noise, equivariance, and the risk of one model.

\begin{remark}[Moments for least absolute deviations]
What is needed is \textup{(M)}. Its first part is a uniform bound on the moments of $\norm{e_T}$ when
$p/m$ stays below a constant smaller than one and $m$ is large. This is Lemma~\ref{lem:e-lad-moments}. The second part, on
$x_1^\T e_T$, follows from the same lemma applied to a training set of $m-1$ points, as we now show.

Let $e_{(1)}$ be the error of the fit on $T$ without $z_1$, and let $\tilde r_1=\eps_1-x_1^\T e_{(1)}$. Adding the
point $z_1$ moves its own fitted value towards its label and not beyond it. Hence
$x_1^\T e_T=x_1^\T e_{(1)}+\Psi$ with $\Psi$ between $0$ and $\tilde r_1$. (To see this, minimise the objective without
$z_1$ under the constraint $x_1^\T b=t$. The result is a convex function of $t$, minimal at the old fitted value. The
new term $\abs{y_1-t}$ is convex and minimal at $y_1$. So the minimiser of the sum lies between the two.)
So $\abs{x_1^\T e_T}\le2\abs{x_1^\T e_{(1)}}+\abs{\eps_1}$. Since $x_1$ is independent of $e_{(1)}$,
\[
\E(x_1^\T e_T)^4\le384\,\E\norm{e_{(1)}}^4+24\sigma^4 .
\]
\end{remark}

\begin{remark}[Ridge regression]
Ridge regression does not satisfy \textup{(E2)}. It is covered by part~(ii), at zero signal only. With an isotropic
design $\df^2/(pm)\to\delta$, so~\eqref{eq:a-2-9c} is the ridge law at $s=0$ and $\betastar=0$. For
$\betastar\ne0$, formula~\eqref{eq:a-2-9c} is false: the cross term of the ridge law (Corollary~\ref{cor:squared}) is
then $4R^2\delta(1-\delta)^2$, where $R$ is the limit risk of ridge and $R(1-\delta)>\sigma^2$.
\end{remark}

\begin{remark}[What depends on the learner]
In part~(i) the main term is $4\sigma^4p/m$ for every learner. If the fitted values are differentiable,
\eqref{eq:a-2-9d} says that $\df=p$ for all of them. So the degrees of freedom do not distinguish the learners of
part~(i). The only quantity in $\infl-1=4\sigma^4p/(m\,\E g^2)+O(1/m)$ that depends on the learner is $\E g^2$, that is,
its risk. In part~(ii) the two-fold inflation is governed by the degrees of freedom.
\end{remark}

\begin{remark}[Scope]
An unpenalised M-estimator is covered by part~(i) if its minimiser is unique, or if the rule that selects a minimiser
satisfies \textup{(E0)} to \textup{(E2)}, under the moment conditions of the theorem. A minimum-norm choice violates
\textup{(E2)}. The epsilon-insensitive loss can have several minimisers.

The rule need not be an M-estimator. Trimmed least squares fits by least squares, removes a fixed number of points with the
largest absolute residuals, and fits again. The residuals of the first fit do not change when $y_t$ is replaced by
$y_t+x_t^\T v$ or $x_t$ by $Ox_t$. So the same points are removed, and the rule satisfies \textup{(E0)} to \textup{(E2)} if
at least $p$ points are kept.

Condition \textup{(E0)} cannot be dropped. Least squares on the first half of the training points satisfies
\textup{(E1)} and \textup{(E2)}, but its cross term depends on the pair $(i,j)$: it is about $16\sigma^4p/m$ for two
used points, and $0$ otherwise.
\end{remark}

\begin{remark}[Other noise laws]\label{rem:a-noise}
The general form~\eqref{eq:a-2-9} does not need Gaussian noise. The formula $A_m=\sigma^2p/m$ of
part~(i) does need it in general.
The evidence is numerical. We simulated the cross term $m\Cov(g_i,g_j)$ for $K=2$, $n=400$ and $p=50$, with $\betastar=0$
and Laplace noise of variance one. The Gaussian formula $4\sigma^4p/m$ gives $1.000$ here. Standard errors are in parentheses.

For least absolute deviations the simulated cross term is $0.550$ $(0.009)$. The main term $(4m/p)A_m^2$
of~\eqref{eq:a-2-9} is $0.539$, when $A_m$ is computed numerically from the limit of one fitted model. For Huber's
estimator with threshold $0.5$ and no penalty the simulated cross term is $0.606$ $(0.011)$. The main term is $0.598$, with
$A_m$ measured in the same simulation.

So the Gaussian law of the noise cannot be dropped from part~(i) for all rules of the class. Some rules do not need it. For
least squares, $\E[\eps_1x_1^\T e_T\mid X_T]=\sigma^2H_{11}$ with $H$ the hat matrix, so $A_m=\sigma^2p/m$ for every
noise law with mean zero and variance $\sigma^2$. For part~(ii) we have no simulation of a nonlinear rule with
non-Gaussian noise.
\end{remark}

\providecommand{\bMbar}{\overline{M}}

\section{Proof of the ridge law}\label{app:ridge}

This appendix proves Theorem~\ref{thm:ridge}, its corollaries, and Propositions~\ref{prop:refined}
and~\ref{prop:stability}.

\subsection{Notation and conventions}\label{app:b-notation}

\paragraph{Data, folds, estimators, targets.}
The data are $z_i=(x_i,y_i)$, $i=1,\dots,n$, with $x_i\in\R^p$ and $y_i$ real. The folds $F_1,\dots,F_K$ form a
deterministic partition of $\{1,\dots,n\}$, with $2\le K\le n$ and fold sizes
$\abs{F_k}\in\{\lfloor\fsize\rfloor,\lceil\fsize\rceil\}$, where $\fsize=n/K$. The set
$T_k=\{1,\dots,n\}\setminus F_k$ is the training set of fold $k$, and $m_k=n-\abs{F_k}$.

For $\lambda>0$ the fold model is
\[
\betahat_k=(X_k^\T X_k/m_k+\lambda I)^{-1}X_k^\T y_k/m_k,
\]
where $X_k$ (of size $m_k\times p$) and $y_k$ collect the points of $T_k$. The model fitted on all the data is
$\betahat=(X^\T X/n+\lambda I)^{-1}X^\T y/n$.

The evaluation loss is $L(z;\beta)=(y-x^\T\beta)^2$. For a fixed vector $\beta$, $R(\beta)=\E L(z;\beta)$ for a fresh
point $z$, and $g(z;\beta)=L(z;\beta)-R(\beta)$ is the centred loss. Under (R1) and (R3),
$R(\beta)=\sigma^2+(\beta-\betastar)^\T\Sigma(\beta-\betastar)$. For $i\in F_k$ we write $L_i=L(z_i;\betahat_k)$,
$R_k=R(\betahat_k)$ and $g_i=L_i-R_k$. Then
\[
\CV=\frac1n\sum_iL_i,\quad \Errw=\sum_k\frac{\abs{F_k}}{n}R_k,\quad \Errfold=\frac1K\sum_kR_k,\quad
\ErrXY=R(\betahat).
\]
By definition $\CV-\Errw=(1/n)\sum_ig_i$. If $K$ divides $n$ then $\Errw=\Errfold$. We write
$\Ebar g^2$ for the average of $\E g_i^2$ over $i$.

\paragraph{Reference size and overlap.}
Throughout,
\[
m=n(1-1/K),\qquad s=\frac{K-2}{K-1}.
\]
Here $m$ is a real number and $m\ge n/2$. If $K$ divides $n$, every fold model is trained on $m$ points and two fold
models share $sm$ points. In general $\abs{m_k-m}<1$, and $\abs{T_k\cap T_l}=n-\abs{F_k}-\abs{F_l}$ differs from
$sm=n-2n/K$ by less than $2$.

\paragraph{Assumptions.}
We use Assumption~\ref{ass:ridge}, with its four parts: (R1) design, (R2) dimension, (R3) labels and (R4) penalty. The
constants in it are $\nu_8$, $r_{\max}$, $\gamma$, $C_\beta$, $\sigma^2$, $\E\eps^4$ and $\lambda$. We write
$\nu_{4,a}=\E\zeta_{1a}^4$ and $\nu_4=\max_a\nu_{4,a}$, so that $1\le\nu_4\le\nu_8^{1/2}$, and
$c_4(\eps)=\E\eps^4-3\sigma^4$.
No lower bound on $p/n$ and no lower bound on the spectrum of $\Sigma$ are needed for the statements to be true. But the
cross term of Theorem~\ref{thm:ridge} is informative only when $\delta$ (defined below) is bounded away from $0$. This
requires $p/n$ bounded below and a non-vanishing fraction of eigenvalues that are not small; see also
Proposition~\ref{prop:refined}.

\paragraph{Folds and small samples.}
The folds are as above, and in the proofs $n\ge16$, so that $m\ge8$. For $n<16$ the statements of
Theorem~\ref{thm:ridge}, of Proposition~\ref{prop:refined}(a) and of Corollary~\ref{cor:loo}(a) and~(b) hold after
enlarging the constant. The reason is the same for all of them: every quantity in them is then bounded by a constant, while
the factors $n^{-1/2}$, $1/n$ and $(1+\tr\Sigma)\,n^{-3/2}$ of the error bounds are at least $1/64$.

Indeed, with the original normalisation ($m_k\ge1$, penalty $\lambda$, $p\le16\gamma$), the proof of
Lemma~\ref{lem:b-apriori} gives $\E\norm{\betahat_k-\betastar}^4\le C$, and in the same way
$\E\norm{\betahat-\betastar}^4\le C$. So the risks $R_k$ and $\ErrXY=R(\betahat)$ are bounded in $L^2$. Then $\E g_i^2\le C$
by Proposition~\ref{prop:b-second}, so $n\,\E(\CV-\Errw)^2\le\sum_i\E g_i^2\le16C$ and $m\abs{\Cov(g_i,g_j)}\le16C$. With the
bounds on the risks, $n\,\E(\CV-\Errfold)^2$ and $n\,\E(\CV-\ErrXY)^2$ are bounded as well. Finally,
Lemma~\ref{lem:b-fixed} holds for every $m\ge n/2$ (it only uses $p\le2\gamma m$), so the limits are bounded too, and so is
$\crefined(s)$, by comment~(i) of Remark~\ref{rem:b-comments}.

The other parts need no such extension. Parts~(b) and~(c) of Proposition~\ref{prop:refined} are deterministic, and their
proof does not use $n\ge16$. Corollary~\ref{cor:ratio} and part~(c) of Corollary~\ref{cor:loo} are stated for large $n$ only,
and Proposition~\ref{prop:stability} assumes $n\ge16$.

\paragraph{Constants.}
The letter $C$ denotes a positive number that depends only on
$(r_{\max},\gamma,\lambda,C_\beta,\sigma^2,\nu_8,\E\eps^4)$. It may change from line to line. It never depends on $n$,
$p$, $K$, the partition, the index sets, the overlap, $\Sigma$ (beyond $r_{\max}$) or $\betastar$ (beyond $C_\beta$).
Every $C$ in this appendix is bounded by a polynomial in $\lambda^{-1/2}$ with coefficients depending on the other
constants. (The penalty enters through $\opnorm{M}\le2/\lambda$ and $1+\hlev\le1+2r_{\max}\gamma/\lambda$, and through
$\lambda^{-1/2}$ in (Q3) of Lemma~\ref{lem:b-rank1}, in Lemma~\ref{lem:b-apriori} and in Lemma~\ref{lem:b-fixed-m}.)
The degree is not tracked.

\paragraph{Other square roots.}
If $x=A\zeta$ with $AA^\T=\Sigma$ and $A$ not symmetric, every proof below is unchanged with $\Sigma^{1/2}$ replaced by
$A$ or $A^\T$ at the obvious places. In the definition of $\bar u$ below, $\Sigma^{1/2}$ becomes $A^\T$.

\paragraph{Deterministic quantities.}
Let $\dfone(\mu)=\tr\Sigma(\Sigma+\mu)^{-1}$ and $\dftwo(\mu)=\tr\Sigma^2(\Sigma+\mu)^{-2}$. Define $\mu>0$ as the
solution of $\mu\,(1-\dfone(\mu)/m)=\lambda$ (existence and uniqueness are in Lemma~\ref{lem:b-fixed}), and set
\begin{align*}
\hlev&=\mu/\lambda-1\ge0, & \bMbar&=(\lambda I+\Sigma/(1+\hlev))^{-1}=(1+\hlev)(\Sigma+\mu)^{-1},\\
\delta&=\dftwo(\mu)/m, & B&=\mu^2\betastar^\T\Sigma(\Sigma+\mu)^{-2}\betastar
   =\lambda^2\betastar^\T\bMbar\Sigma\bMbar\betastar,\\
\vsig^2&=\sigma^2+B, & R&=\vsig^2/(1-\delta),\\
\bar u&=\mu\,\Sigma^{1/2}(\Sigma+\mu)^{-1}\betastar, & \calK&=\sum_{a=1}^p(\nu_{4,a}-3)\,\bar u_a^4 .
\end{align*}
Here $\bar u$ is a vector of $\R^p$ with $\norm{\bar u}^2=B$. All these quantities are computed with the reference size
$m$. The letter $R$ with no argument is this number, and $R(\cdot)$ is the risk.

\paragraph{Quantities of the refined cross term.}
Let $J=\Sigma(\Sigma+\mu)^{-1}$. It is symmetric, $0\preceq J\preceq I$, $\tr J=\dfone$ and
$\tr J^2=\dftwo=m\delta$. Let
\begin{align*}
E_{\bar u}&=\bar u\bar u^\T+\diag\bigl((\nu_{4,a}-3)\,\bar u_a^2\bigr),\\
q_o&=1-o\delta,\qquad o\in[0,1],\\
\crefined(o)&=\frac{4\vsig^4\delta}{q_o^3}+\frac{8\vsig^2}{m\,q_o^2}\tr(E_{\bar u}J^2)
   +\frac4m\tr(JE_{\bar u}JE_{\bar u}),\\
t_\Sigma&=\tr\Sigma .
\end{align*}
The matrix $E_{\bar u}$ is symmetric $p\times p$ with $\trnorm{E_{\bar u}}\le(\nu_4+4)B$, and
$t_\Sigma\le r_{\max}p\le2\gamma r_{\max}m$. The first term of $\crefined(o)$ is the cross term of
Theorem~\ref{thm:ridge}. The other two are at most $C\vsig^4/m$ in absolute value (comment~(i) of
Remark~\ref{rem:b-comments}).

The meaning of $E_{\bar u}$ is the following. The limiting residual of a held-out point is
$\bar r=\eps-x^\T\bar{\mathsf{a}}$, with $\bar{\mathsf{a}}=-\mu(\Sigma+\mu)^{-1}\betastar$ the limiting bias of a fold model, so that
$\Sigma^{1/2}\bar{\mathsf{a}}=-\bar u$. By (M5) of Lemma~\ref{lem:b-moments}, $\Cov(\zeta\bar r)=\vsig^2I+E_{\bar u}$. For $o=0$,
\[
\crefined(0)=\frac4m\tr\bigl((J\Cov(\zeta\bar r))^2\bigr)
 =\frac4m\tr\bigl(((\Sigma+\mu)^{-1}\Cov(x\bar r))^2\bigr).
\]
This is the trace of the square of ``inverse penalised covariance times covariance of the score $x\bar r$'', which is
the shape of a product of two first-order influences.

\paragraph{Norms and $O$-notation.}
For vectors $\norm{\cdot}$ is the Euclidean norm. For matrices $\opnorm{\cdot}$ is the operator norm, $\frob{\cdot}$ the
Frobenius norm, and $\trnorm{\cdot}$ the trace norm (sum of singular values). We use the following facts:
$\abs{\tr(AB)}\le\trnorm{A}\opnorm{B}$; $\trnorm{AB}\le\trnorm{A}\opnorm{B}$; $\frob{A}\le\trnorm{A}$;
$\frob{A}\le\sqrt p\,\opnorm{A}$ for $p\times p$ matrices; $\abs{\tr(AB)}\le\frob{A}\frob{B}$;
$\trnorm{uv^\T}=\norm{u}\norm{v}$ for vectors $u,v$; $\trnorm{\E A}\le\E\trnorm{A}$ for a random matrix $A$ (a norm
is convex); $\trnorm{A}=\tr A$ for a positive semi-definite $A$; and if $A-B$ and $B$ are positive semi-definite then
$\frob{A}\ge\frob{B}$ (the ordered eigenvalues of $A$ dominate those of $B$).

For a random variable $Y$ and $q\ge1$, $\Lnorm{Y}{q}=(\E\abs{Y}^q)^{1/q}$. The statement ``$U=V+O(a)$'' means
$\abs{U-V}\le Ca$. For random variables, ``$U=V+O_2(a)$'' means $\Lnorm{U-V}{2}\le Ca$.

\paragraph{Admissible sets and pairs.}
The proofs must handle fold models, fold models with one point removed, and the model fitted on all the data, whose
sizes and (after rescaling) penalties differ slightly. They are all covered by one definition.
\begin{itemize}
\item An \emph{admissible set} is a pair $(S,\lambda')$, where $S$ is a deterministic subset of $\{1,\dots,n\}$ with
$\abs{\,\abs{S}-m}\le2$, and $\lambda'>0$ satisfies $\abs{\lambda'-\lambda}\le2\lambda/m$. With it we associate, always
with the normalisation $1/m$,
\begin{align*}
G_S&=\frac1m\sum_{t\in S}x_tx_t^\T, & M_S&=(G_S+\lambda'I)^{-1},\\
\betahat_S&=M_S\,\frac1m\sum_{t\in S}x_ty_t, & e_S&=\betahat_S-\betastar .
\end{align*}
\item An \emph{admissible pair with overlap} $o\in[0,1]$ consists of two admissible sets $(S_1,\lambda_1)$,
$(S_2,\lambda_2)$ with $\abs{\,\abs{S_1\cap S_2}-om}\le2$. We write $S_0=S_1\cap S_2$, $M_j=M_{S_j}$,
$\betahat_j=\betahat_{S_j}$ and $e_j=e_{S_j}$.
\end{itemize}
Throughout the statements and proofs below, $m$ is a real number with $m\ge8$ and $p\le2\gamma m$ (both follow from
(R2), $n\ge16$ and $m\ge n/2$). Since $m\ge8$, we have $\lambda'\ge3\lambda/4$, hence $\opnorm{M_S}\le2/\lambda$; and
$\abs{S}\le2m$.

The fold model is of this form:
$\betahat_k=(X_k^\T X_k/m+(\lambda m_k/m)I)^{-1}X_k^\T y_k/m$. So $\betahat_k=\betahat_S$ for the admissible set
$(S,\lambda')=(T_k,\lambda m_k/m)$ (indeed $\abs{m_k-m}<1$, so $\abs{\lambda'-\lambda}<\lambda/m$).

\paragraph{Removing a row.}
For an admissible set $(S,\lambda')$ and $t\in S$, $M_S^{(t)}$ denotes the resolvent of $S\setminus\{t\}$ with the same
$m$ and the same $\lambda'$:
\[
M_S^{(t)}=(G_S-x_tx_t^\T/m+\lambda'I)^{-1}.
\]
It is independent of $x_t$, and $\opnorm{M_S^{(t)}}\le2/\lambda$. If $t$ is not in $S$ we put $M_S^{(t)}=M_S$.

\subsection{Plan of the proof}\label{app:b-plan}

\textbf{Step 1.} Proposition~\ref{prop:identity} reduces $n\Var(\CV-\Errw)$ to the naive term and a sum, over pairs
of points in different folds, of the expectation of a product of two cross-influences
(Section~\ref{app:identity}).

\textbf{Step 2.} Lemma~\ref{lem:b-crossinf} writes each cross-influence of ridge exactly, by rank-one algebra.

\textbf{Step 3.} Given all the data except the two points, the two points are independent. The product of the two
leading terms then factorises as $\tr(P\,\overline{\Omega}_i\,Q\,\overline{\Omega}_j)/m^2$. Here $P,Q$ are the
resolvents of the two fold models with the two points removed, and $\overline{\Omega}_i,\overline{\Omega}_j$ are
conditional means that are computed exactly, up to a leverage correction (Lemma~\ref{lem:b-condmean}). Every remainder
is bounded (Proposition~\ref{prop:b-product}).

\textbf{Step 4.} The main term is
\[
\bigl[\sigma^2+\mathsf{a}^\T\Sigma\mathsf{b}\bigr]^2\,\frac{\tr(P\Sigma Q\Sigma)}{m\,(1+\hlev)^2},
\]
where $\mathsf{a}$ and $\mathsf{b}$ are the errors of the two fits. It is a product of quantities of two ridge fits that share a
fraction $s$ of their rows. Their limits are Propositions~\ref{prop:b-one}, \ref{prop:b-two}
and~\ref{prop:b-resid}, proved by leaving one row out. The shared rows produce the factor $1/(1-s\delta)$.

\textbf{Step 5.} Then come the naive term (Propositions~\ref{prop:b-second} and~\ref{prop:b-kurt}), the assembly with
unequal folds (the proof of Theorem~\ref{thm:ridge}), and the corollaries.

\textbf{Step 6.} The refined cross term (Proposition~\ref{prop:refined}) repeats Step~3 without discarding the explicit
part $\Psi$ of the conditional means, and with every bound written with $\tr\Sigma$ in place of $p$. The limits of the
new traces are again Proposition~\ref{prop:b-two}. The stability result (Proposition~\ref{prop:stability}) is the same
computation for the square of one cross-influence.

\IfFileExists{sections/app_b1_ridge_tools.tex}{
\subsection{The exact algebra of the cross-influence of ridge}\label{app:b-crossinf}

\begin{lemma}[Cross-influence of ridge]\label{lem:b-crossinf}
Let $(S,\lambda')$ be a set of rows with its penalty (normalisation $1/m$, notation of
Section~\ref{app:b-notation}), let $j$ be an index outside $S$, and let $\mathsf{a}=e_S=\betahat_S-\betastar$.

\textup{(a)} The ridge estimator on $S\cup\{j\}$ (same $m$, same $\lambda'$) is $\betahat_S+\Delta_j$, with
\[
\Delta_j=\frac{M_Sx_jr_j}{m\,(1+h_j)},\qquad h_j=\frac{x_j^\T M_Sx_j}{m},\qquad
r_j=y_j-x_j^\T\betahat_S=\eps_j-x_j^\T \mathsf{a}.
\]

\textup{(b)} For any point $z=(x,y)$ with $y=x^\T\betastar+\eps$ and any vector $\Delta$,
\begin{equation}\label{eq:b-2-2}
\begin{split}
g(z;\betahat_S+\Delta)-g(z;\betahat_S)&=-2w^\T\Delta+\Delta^\T(xx^\T-\Sigma)\Delta,\\
w&=x\eps-(xx^\T-\Sigma)\,\mathsf{a}.
\end{split}
\end{equation}

Consider the cross-influence of the training point $z_j$ on the centred loss of a held-out point $z_i$. Take as comparison
predictor in its definition~\eqref{eq:setting-crossinf} the fold model with $z_j$ deleted, with the same normalisation and
penalty. Then the cross-influence is exactly
\[
\Dinf{j}g(z_i)=-2w_i^\T\Delta_j+\Delta_j^\T(x_ix_i^\T-\Sigma)\Delta_j.
\]
\end{lemma}

\begin{proof}
\textbf{Part (a).} Write $\mathsf{G}=G_S+\lambda'I$, so that $M_S=\mathsf{G}^{-1}$. Let
$M^+=(\mathsf{G}+x_jx_j^\T/m)^{-1}$ be the resolvent of $S\cup\{j\}$.

\emph{Step a1.} By the Sherman--Morrison formula,
\[
M^+=M_S-\frac{M_Sx_jx_j^\T M_S}{m\,(1+h_j)},\qquad h_j=x_j^\T M_Sx_j/m.
\]

\emph{Step a2.} Multiply by $x_j$:
\[
M^+x_j=M_Sx_j-M_Sx_j\,\frac{h_j}{1+h_j}=\frac{M_Sx_j}{1+h_j}.
\]

\emph{Step a3.} Let $v=(1/m)\sum_{t\in S}x_ty_t$. Then $\betahat_S=M_Sv$, and the estimator on $S\cup\{j\}$ is
$M^+(v+x_jy_j/m)$. We have
\begin{align*}
M^+v&=\betahat_S-\frac{M_Sx_j\,(x_j^\T\betahat_S)}{m\,(1+h_j)},\\
M^+x_jy_j/m&=\frac{M_Sx_jy_j}{m\,(1+h_j)}.
\end{align*}

\emph{Step a4.} Add the two lines. The estimator is
\[
\betahat_S+\frac{M_Sx_j\,(y_j-x_j^\T\betahat_S)}{m\,(1+h_j)}=\betahat_S+\Delta_j.
\]
Finally $y_j-x_j^\T\betahat_S=x_j^\T\betastar+\eps_j-x_j^\T\betahat_S=\eps_j-x_j^\T \mathsf{a}$.

\textbf{Part (b).}

\emph{Step b1.} The residual of $z$ under $\betahat_S$ is $r=y-x^\T\betahat_S=\eps-x^\T \mathsf{a}$. Under
$\betahat_S+\Delta$ it is $r-x^\T\Delta$.

\emph{Step b2.} The difference of the losses is
\[
(r-x^\T\Delta)^2-r^2=-2r\,x^\T\Delta+(x^\T\Delta)^2.
\]

\emph{Step b3.} The difference of the risks is
\[
R(\betahat_S+\Delta)-R(\betahat_S)=(\mathsf{a}+\Delta)^\T\Sigma(\mathsf{a}+\Delta)-\mathsf{a}^\T\Sigma \mathsf{a}
 =2\Delta^\T\Sigma \mathsf{a}+\Delta^\T\Sigma\Delta.
\]

\emph{Step b4.} Subtract:
\[
g(z;\betahat_S+\Delta)-g(z;\betahat_S)=-2\Delta^\T(r\,x+\Sigma \mathsf{a})+\Delta^\T(xx^\T-\Sigma)\Delta.
\]

\emph{Step b5.} Finally
\[
r\,x+\Sigma \mathsf{a}=x\eps-x\,(x^\T \mathsf{a})+\Sigma \mathsf{a}=x\eps-(xx^\T-\Sigma)\,\mathsf{a}=w.
\]
This is~\eqref{eq:b-2-2}.
\end{proof}

\subsection{The deterministic fixed point}\label{app:b-fixed}

\begin{lemma}[The fixed point]\label{lem:b-fixed}
For $\mu\ge0$ let
\[
\mathfrak{h}(\mu)=\mu-\frac{\mu}{m}\dfone(\mu)=\mu-\frac1m\sum_i\frac{\omega_i\,\mu}{\omega_i+\mu},
\]
where $\omega_1,\dots,\omega_p$ are the eigenvalues of $\Sigma$.

\textup{(a)} The equation $\mathfrak{h}(\mu)=\lambda$ has exactly one solution $\mu>0$, and $\mu\ge\lambda$.

\textup{(b)} With $\hlev=\mu/\lambda-1$ and $\bMbar=(\lambda I+\Sigma/(1+\hlev))^{-1}$ we have
$\bMbar=(1+\hlev)(\Sigma+\mu)^{-1}$, $\hlev=(1/m)\tr(\Sigma\bMbar)$,
$0\le\hlev\le r_{\max}p/(m\lambda)\le2r_{\max}\gamma/\lambda$, $\opnorm{\bMbar}\le1/\lambda$, and
$(1/m)\tr(\Sigma\bMbar\Sigma\bMbar)=(1+\hlev)^2\delta$.

\textup{(c)} $0\le\delta$ and $1-\delta\ge1/(1+\hlev)\ge c_\lambda:=\lambda/(\lambda+2r_{\max}\gamma)$. Hence
$1/(1-o\delta)\le1+\hlev\le C$ for all $o\in[0,1]$.

\textup{(d)} (Stability) Let $\mathsf{F}(k)=(1/m)\tr\bigl[\Sigma\,(\lambda I+\Sigma/(1+k))^{-1}\bigr]$ for $k\ge0$.
If $k_*\ge0$ and $\abs{k_*-\mathsf{F}(k_*)}\le\epsilon_F$, then $\abs{k_*-\hlev}\le(1+\hlev)\,\epsilon_F$.

\textup{(e)} $B\le r_{\max}C_\beta^2$, $\vsig^2\le\sigma^2+r_{\max}C_\beta^2$, $R\le(1+\hlev)\,\vsig^2$, and
$\abs{\calK}\le(\nu_4+3)B^2$.
\end{lemma}

\begin{proof}
\textbf{Part (a).}

\emph{Step a1.} We have $\mathfrak{h}(0)=0$ and $\mathfrak{h}$ is continuous. Each function
$\mu\mapsto\omega_i\mu/(\omega_i+\mu)$ is concave on $[0,\infty)$ (its second derivative is
$-2\omega_i^2/(\omega_i+\mu)^3$), so $\mathfrak{h}$ is convex.

\emph{Step a2.} $\mathfrak{h}(\mu)\ge\mu-\tr(\Sigma)/m$, so $\mathfrak{h}(\mu)\to\infty$. By the intermediate value
theorem there is $\mu>0$ with $\mathfrak{h}(\mu)=\lambda$.

\emph{Step a3 (uniqueness).} Let $\mathfrak{h}(\mu_1)=\lambda$ and $\mu_2>\mu_1$. By convexity and
$\mathfrak{h}(0)=0$, $\mathfrak{h}(\mu_1)\le(\mu_1/\mu_2)\,\mathfrak{h}(\mu_2)$, so
$\mathfrak{h}(\mu_2)\ge(\mu_2/\mu_1)\lambda>\lambda$. So no point to the right of a solution is a solution: the solution
is unique.

\emph{Step a4.} Since $\mathfrak{h}(\mu)\le\mu$, we get $\mu\ge\lambda$.

\textbf{Part (b).}

\emph{Step b1.} $\mathfrak{h}(\mu)=\lambda$ reads $\mu\,(1-\dfone(\mu)/m)=\lambda$, that is
$1-\dfone(\mu)/m=1/(1+\hlev)$ with $\mu=\lambda(1+\hlev)$.

\emph{Step b2.} $\lambda I+\Sigma/(1+\hlev)=(\Sigma+\mu I)/(1+\hlev)$, so $\bMbar=(1+\hlev)(\Sigma+\mu)^{-1}$.

\emph{Step b3.} $(1/m)\tr(\Sigma\bMbar)=(1+\hlev)\,\dfone(\mu)/m=(1+\hlev)\bigl(1-1/(1+\hlev)\bigr)=\hlev$.

\emph{Step b4.} $\bMbar\preceq I/\lambda$ in the Loewner order, so
$\hlev\le\tr(\Sigma)/(m\lambda)\le r_{\max}p/(m\lambda)$, and $p/m\le2\gamma$.

\emph{Step b5.} $(1/m)\tr(\Sigma\bMbar\Sigma\bMbar)=(1+\hlev)^2\,\dftwo(\mu)/m=(1+\hlev)^2\delta$.

\textbf{Part (c).} We have
\[
\mathfrak{h}'(\mu)=1-\frac1m\sum_i\frac{\omega_i^2}{(\omega_i+\mu)^2}=1-\delta.
\]
By convexity, $0=\mathfrak{h}(0)\ge\mathfrak{h}(\mu)-\mu\,\mathfrak{h}'(\mu)$, so
$\mathfrak{h}'(\mu)\ge\mathfrak{h}(\mu)/\mu=\lambda/\mu=1/(1+\hlev)$.

\textbf{Part (d).}

\emph{Step d1.} Put $\mu_*=\lambda(1+k_*)\ge\lambda$. As in part (b),
$\mathsf{F}(k_*)=(1+k_*)\,\dfone(\mu_*)/m$. So
\[
k_*-\mathsf{F}(k_*)=(1+k_*)\bigl(1-\dfone(\mu_*)/m\bigr)-1=\mathfrak{h}(\mu_*)/\lambda-1.
\]
The hypothesis is therefore $\abs{\mathfrak{h}(\mu_*)-\lambda}\le\lambda\,\epsilon_F$.

\emph{Step d2.} If $\mu_*\ge\mu$, then by convexity
\[
\mathfrak{h}(\mu_*)\ge\mathfrak{h}(\mu)+\mathfrak{h}'(\mu)(\mu_*-\mu)\ge\lambda+(\lambda/\mu)(\mu_*-\mu),
\]
so $\mu_*-\mu\le\mu\,\epsilon_F$.

\emph{Step d3.} If $\mu_*<\mu$, then by convexity and $\mathfrak{h}(0)=0$,
$\mathfrak{h}(\mu_*)\le(\mu_*/\mu)\,\mathfrak{h}(\mu)=\lambda\mu_*/\mu$. So
$\lambda-\mathfrak{h}(\mu_*)\ge\lambda(\mu-\mu_*)/\mu$, and hence $\mu-\mu_*\le\mu\,\epsilon_F$.

\emph{Step d4.} In both cases
$\abs{k_*-\hlev}=\abs{\mu_*-\mu}/\lambda\le(\mu/\lambda)\,\epsilon_F=(1+\hlev)\,\epsilon_F$.

\textbf{Part (e).} $\mu^2\omega/(\omega+\mu)^2\le\omega$ for $\omega,\mu\ge0$, so
$B\le\betastar^\T\Sigma\betastar\le r_{\max}C_\beta^2$. Next, $R=\vsig^2/(1-\delta)\le(1+\hlev)\,\vsig^2$ by
part (c). Finally $\abs{\nu_{4,a}-3}\le\nu_4+3$ and
$\sum_a\bar u_a^4\le(\sum_a\bar u_a^2)^2=B^2$.
\end{proof}

The map $\mathsf{F}$ is increasing in $k$, with $\mathsf{F}'(k)=\dftwo(\lambda(1+k))/m$, which can exceed $1$ away from
the fixed point. So it is not true that $k-\mathsf{F}(k)$ is increasing with derivative at least $1$, and the fixed point
is not a contraction. The convexity of $\mathfrak{h}$ replaces that argument, and the stability constant is $1+\hlev$.

\begin{lemma}[Dependence on $m$]\label{lem:b-fixed-m}
Regard $\mu,\delta,B,\vsig^2$ as functions of the real variable $m\ge7$, the other data being fixed, with
$p\le2.3\,\gamma m$ (this covers every point of a segment $[m-1,m+1]$ when $m\ge8$ and $p\le2\gamma m$;
Lemma~\ref{lem:b-fixed} holds there with $2\gamma$ replaced by $2.3\,\gamma$). They are differentiable and
\[
\Bigl\lvert\frac{d\mu}{dm}\Bigr\rvert\le\frac{\mu\hlev}{m},\qquad
\Bigl\lvert\frac{d\delta}{dm}\Bigr\rvert\le\frac{\delta\,(1+2\hlev)}{m},\qquad
\Bigl\lvert\frac{dB}{dm}\Bigr\rvert\le\frac{2C_\beta^2\,\mu\hlev}{m}.
\]
Consequently, if $\abs{m'-m}\le1$ then $\delta$, $\vsig^2$, $R$ and $4\vsig^4\delta/(1-o\delta)^3$ (any $o\in[0,1]$)
change by at most $C/m$, and $\calK$ by at most $C/m$.
\end{lemma}

\begin{proof}
\textbf{Step 1.} Write $\mathfrak{h}(\mu,m)=\mu-(\mu/m)\,\dfone(\mu)$. We have
$\partial\mathfrak{h}/\partial\mu=1-\delta\ge1/(1+\hlev)>0$, so $\mu(m)$ is differentiable (implicit function theorem).

\textbf{Step 2.} Next,
\[
\frac{\partial\mathfrak{h}}{\partial m}=\frac{\mu}{m^2}\,\dfone(\mu)=\frac{\mu}{m}\,\frac{\hlev}{1+\hlev},
\]
because $\dfone(\mu)/m=\hlev/(1+\hlev)$. Also $d\mu/dm=-(\partial\mathfrak{h}/\partial m)/(\partial\mathfrak{h}/\partial\mu)$,
so
\[
\Bigl\lvert\frac{d\mu}{dm}\Bigr\rvert\le\frac{\mu}{m}\,\frac{\hlev}{1+\hlev}\,(1+\hlev)=\frac{\mu\hlev}{m}.
\]

\textbf{Step 3.} We have $\delta=\dftwo(\mu)/m$ and
\[
\Bigl\lvert\frac{d\,\dftwo}{d\mu}\Bigr\rvert=2\sum_i\frac{\omega_i^2}{(\omega_i+\mu)^3}\le\frac{2\,\dftwo}{\mu}.
\]
So $\abs{d\delta/dm}\le\delta/m+(2\delta/\mu)(\mu\hlev/m)$.

\textbf{Step 4.} We have $dB/d\mu=2\mu\,\betastar^\T\Sigma^2(\Sigma+\mu)^{-3}\betastar$, and
$\mu\,\omega^2/(\omega+\mu)^3\le1$, so $0\le dB/d\mu\le2C_\beta^2$.

\textbf{Step 5.} On the segment between $m$ and $m'$ the quantities $\hlev$, $\mu=\lambda(1+\hlev)$ and $\delta$ are
bounded by $C$, and $1-o\delta$ is bounded below by a positive constant. (This is Lemma~\ref{lem:b-fixed} at each point
of the segment, with $2\gamma$ replaced by $2.3\,\gamma$ because the segment may go down to $m-1\ge7m/8$.) So $\delta$
and $\vsig^2$ change by at most $C/m$. The functions $(\delta,\vsig^2)\mapsto\vsig^2/(1-\delta)$ and
$(\delta,\vsig^2)\mapsto4\vsig^4\delta/(1-o\delta)^3$ are Lipschitz on that range.

\textbf{Step 6 (the term $\calK$).} We have $d\bar u/d\mu=\Sigma^{3/2}(\Sigma+\mu)^{-2}\betastar$. Since
\[
\frac{\omega^{3/2}}{(\omega+\mu)^2}=\frac{\omega^{1/2}}{\omega+\mu}\cdot\frac{\omega}{\omega+\mu}
 \le\frac{1}{2\mu^{1/2}}
\]
and $\mu\ge\lambda$, we get $\norm{d\bar u/d\mu}\le C_\beta/(2\lambda^{1/2})$. So $\bar u$ changes by at most $C/m$ in
norm.

\textbf{Step 7.} Finally, for any vectors $u,v$ we have $\abs{u_a^4-v_a^4}\le\abs{u_a-v_a}\,(\abs{u_a}+\abs{v_a})^3$.
Hence by the Cauchy--Schwarz inequality
\[
\Bigl\lvert\sum_a(\nu_{4,a}-3)(u_a^4-v_a^4)\Bigr\rvert\le(\nu_4+3)\,\norm{u-v}\,(\norm{u}+\norm{v})^3.
\]
\end{proof}

\subsection{Toolbox}\label{app:b-toolbox}

\begin{lemma}[Moments of linear and quadratic forms]\label{lem:b-moments}
Let $\zeta$ be a random vector of $\R^p$ with independent coordinates, mean $0$, variance $1$, $\E\zeta_a^8\le\nu_8$,
and let $x=\Sigma^{1/2}\zeta$. Let $u,\mathsf{a},\mathsf{b}$ be vectors and $A$ a $p\times p$ matrix, all deterministic. Put
$\nu_4^\star=\max(3,\nu_4)$, $\bar\nu_4=\nu_4+1$ and $c_Q=r_{\max}\bigl(1+\bar\nu_4^{1/2}\bigr)$. Then
\begin{itemize}
\item[\textup{(M1)}] $\E(u^\T x)^2=u^\T\Sigma u$; $\E(u^\T x)^4\le\nu_4^\star\,(u^\T\Sigma u)^2$;
$\E(u^\T x)^8\le715\,\nu_8\,(u^\T\Sigma u)^4$.
\item[\textup{(M2)}] $\E\norm{x}^2=\tr\Sigma\le r_{\max}p$; $\E\norm{x}^4\le\nu_4r_{\max}^2p^2$;
$\E\norm{x}^8\le\nu_8r_{\max}^4p^4$. Also $\E\norm{x}^4\le\nu_4^\star\,(\tr\Sigma)^2$ and
$\E\norm{x}^8\le715\,\nu_8\,(\tr\Sigma)^4$.
\item[\textup{(M3)}] $\E x^\T Ax=\tr(\Sigma A)$ and
$\Var(x^\T Ax)\le\bar\nu_4\,\frob{\Sigma^{1/2}A\Sigma^{1/2}}^2\le\bar\nu_4\,r_{\max}^2\frob{A}^2$.
\item[\textup{(M4)}] $\Lnorm{x^\T Ax}{2}\le c_Q\,\trnorm{A}$.
\item[\textup{(M5)}] $\E\bigl[\zeta\zeta^\T(\mathsf{a}^\T\zeta)(\mathsf{b}^\T\zeta)\bigr]
=(\mathsf{a}^\T\mathsf{b})\,I+\mathsf{a}\mathsf{b}^\T+\mathsf{b}\mathsf{a}^\T+\diag\bigl((\nu_{4,a}-3)\,\mathsf{a}_a\mathsf{b}_a\bigr)$.
\end{itemize}
If $u,\mathsf{a},\mathsf{b},A$ are random and independent of $\zeta$, the same statements hold conditionally on them.
\end{lemma}

\begin{proof}
\textbf{Step 1 (M1, second and fourth moments).} Put $w=\Sigma^{1/2}u$, so that $u^\T x=w^\T\zeta$ and
$\norm{w}^2=u^\T\Sigma u$. We have $\E(w^\T\zeta)^2=\sum_aw_a^2$, and
\[
\E(w^\T\zeta)^4=\sum_a\nu_{4,a}w_a^4+3\sum_{a\ne c}w_a^2w_c^2
 =3\norm{w}^4+\sum_a(\nu_{4,a}-3)\,w_a^4\le\nu_4^\star\norm{w}^4.
\]

\textbf{Step 2 (M1, eighth moment).} Expand $(w^\T\zeta)^8$ as the sum over $(a_1,\dots,a_8)$ of
$\prod_kw_{a_k}\zeta_{a_k}$. By independence and $\E\zeta_a=0$, the expectation of a term is zero unless every value
among $a_1,\dots,a_8$ occurs at least twice. Group the other terms by the partition of $\{1,\dots,8\}$ into classes of
equal indices; all its blocks have at least two elements. For a fixed partition the sum of the absolute values of the
expectations is at most
\[
\prod_{\text{blocks }b}\ \sum_a\abs{w_a}^{\abs{b}}\,\E\abs{\zeta_a}^{\abs{b}}.
\]
For $\abs{b}\ge2$ we have $\sum_a\abs{w_a}^{\abs{b}}\le\norm{w}^{\abs{b}}$, and
$\E\abs{\zeta_a}^{\abs{b}}\le\nu_8^{\abs{b}/8}$ (Lyapunov). So the product is at most $\nu_8\norm{w}^8$. The number of
partitions of a set of $8$ elements into blocks of size at least $2$ is
$1+28+56+35+210+280+105=715$.

\textbf{Step 3 (M2, bounds with $p$).} We have $\norm{x}^2=\zeta^\T\Sigma\zeta\le r_{\max}\norm{\zeta}^2$, and
$\E\zeta^\T\Sigma\zeta=\tr\Sigma$. By Jensen's inequality, $(\sum_ac_a)^2\le p\sum_ac_a^2$ and
$(\sum_ac_a)^4\le p^3\sum_ac_a^4$. With $c_a=\zeta_a^2$ this gives $\E\norm{\zeta}^4\le\nu_4p^2$ and
$\E\norm{\zeta}^8\le\nu_8p^4$.

\textbf{Step 4 (M2, bounds with $\tr\Sigma$).} We have $\norm{x}^2=\sum_a(\mathbf{1}_a^\T x)^2$, where
$\mathbf{1}_a^\T x$ is the $a$-th coordinate of $x$ ($\mathbf{1}_a$ is the $a$-th basis vector) and
$\mathbf{1}_a^\T\Sigma\mathbf{1}_a=\Sigma_{aa}$. By Minkowski's inequality in $L^2$ and (M1),
\[
\Lnorm{\norm{x}^2}{2}\le\sum_a\Lnorm{(\mathbf{1}_a^\T x)^2}{2}=\sum_a\bigl(\E(\mathbf{1}_a^\T x)^4\bigr)^{1/2}
 \le(\nu_4^\star)^{1/2}\sum_a\Sigma_{aa}.
\]
In the same way, in $L^4$,
\[
\Lnorm{\norm{x}^2}{4}\le\sum_a\bigl(\E(\mathbf{1}_a^\T x)^8\bigr)^{1/4}\le(715\,\nu_8)^{1/4}\tr\Sigma.
\]

\textbf{Step 5 (M3).} Let $A'=\Sigma^{1/2}A\Sigma^{1/2}$ and let $(\mathsf{m}_{ac})$ be the entries of its symmetric
part $(A'+A'^\T)/2$. Then
\[
x^\T Ax=\zeta^\T A'\zeta=\sum_a\mathsf{m}_{aa}\zeta_a^2+2\sum_{a<c}\mathsf{m}_{ac}\zeta_a\zeta_c.
\]
Its mean is $\sum_a\mathsf{m}_{aa}=\tr A'=\tr(\Sigma A)$. The variables $\zeta_a^2-1$ (all $a$) and $\zeta_a\zeta_c$
($a<c$) are centred and pairwise uncorrelated, with variances $\nu_{4,a}-1$ and $1$. So
\begin{align*}
\Var(x^\T Ax)&=\sum_a(\nu_{4,a}-1)\,\mathsf{m}_{aa}^2+4\sum_{a<c}\mathsf{m}_{ac}^2\\
 &=\sum_a(\nu_{4,a}-3)\,\mathsf{m}_{aa}^2+2\sum_{a,c}\mathsf{m}_{ac}^2
 \le\max(2,\nu_4-1)\sum_{a,c}\mathsf{m}_{ac}^2.
\end{align*}
The symmetric part has Frobenius norm at most
$\frob{A'}=\frob{\Sigma^{1/2}A\Sigma^{1/2}}\le r_{\max}\frob{A}$.

\textbf{Step 6 (M4).} We have
\[
\Lnorm{x^\T Ax}{2}\le\abs{\tr(\Sigma A)}+\Var(x^\T Ax)^{1/2}
 \le r_{\max}\trnorm{A}+\bar\nu_4^{1/2}r_{\max}\frob{A},
\]
and $\frob{A}\le\trnorm{A}$.

\textbf{Step 7 (M5).} For the entry $(a,c)$ with $a\ne c$,
\[
\E\Bigl[\zeta_a\zeta_c\sum_{d,e}\mathsf{a}_d\mathsf{b}_e\zeta_d\zeta_e\Bigr]
 =\mathsf{a}_a\mathsf{b}_c+\mathsf{a}_c\mathsf{b}_a.
\]
For the entry $(a,a)$,
\[
\sum_{d\ne a}\mathsf{a}_d\mathsf{b}_d+\nu_{4,a}\mathsf{a}_a\mathsf{b}_a
 =\mathsf{a}^\T\mathsf{b}+(\nu_{4,a}-1)\,\mathsf{a}_a\mathsf{b}_a,
\]
which is $(\mathsf{a}^\T\mathsf{b})+2\mathsf{a}_a\mathsf{b}_a+(\nu_{4,a}-3)\,\mathsf{a}_a\mathsf{b}_a$.
\end{proof}

\begin{lemma}[Efron--Stein inequality, second and fourth moments]\label{lem:b-es}
Let $Z$ be a function of independent random elements $\xi_1,\dots,\xi_N$ with $\E Z^4<\infty$ ($\E Z^2<\infty$ is
enough for (i)), and for each $t$ let $Z_t$ be a random variable that is a function of $(\xi_u,\,u\ne t)$, with the
same integrability. Then

\textup{(i)} $\Var Z\le\sum_t\E(Z-Z_t)^2$;

\textup{(ii)} $\E(Z-\E Z)^4\le1120\,\bigl(\sum_t\Lnorm{Z-Z_t}{4}^2\bigr)^2$.
\end{lemma}

\begin{proof}
\textbf{Step 1.} Let $\mathcal{F}_t$ be generated by $\xi_1,\dots,\xi_t$, and let
$\mathsf{d}_t=\E[Z\mid\mathcal{F}_t]-\E[Z\mid\mathcal{F}_{t-1}]$. Then $Z-\E Z=\mathsf{d}_1+\dots+\mathsf{d}_N$ and the
$\mathsf{d}_t$ are martingale differences.

\textbf{Step 2.} Since $Z_t$ does not depend on $\xi_t$,
$\E[Z_t\mid\mathcal{F}_t]=\E[Z_t\mid\mathcal{F}_{t-1}]$. So
$\mathsf{d}_t=\E[Y_t\mid\mathcal{F}_t]-\E[Y_t\mid\mathcal{F}_{t-1}]$ with $Y_t=Z-Z_t$.

\textbf{Step 3 (i).} The $\mathsf{d}_t$ are orthogonal, so $\Var Z=\sum_t\E\mathsf{d}_t^2$. And
\[
\E\mathsf{d}_t^2=\E\bigl(\E[Y_t\mid\mathcal{F}_t]\bigr)^2-\E\bigl(\E[Y_t\mid\mathcal{F}_{t-1}]\bigr)^2\le\E Y_t^2.
\]

\textbf{Step 4 (ii).} By Jensen's inequality, $\Lnorm{\mathsf{d}_t}{4}\le2\Lnorm{Y_t}{4}$. Put
$\mathsf{S}_t=\mathsf{d}_1+\dots+\mathsf{d}_t$ and $\mathsf{A}_t=\E\mathsf{S}_t^4$. Expand:
\begin{align*}
\E\mathsf{S}_t^4&=\E\mathsf{S}_{t-1}^4+4\,\E[\mathsf{S}_{t-1}^3\mathsf{d}_t]+6\,\E[\mathsf{S}_{t-1}^2\mathsf{d}_t^2]\\
 &\quad+4\,\E[\mathsf{S}_{t-1}\mathsf{d}_t^3]+\E\mathsf{d}_t^4.
\end{align*}

\textbf{Step 5.} The second term is zero (martingale difference). For the fourth,
$4\abs{\mathsf{S}\mathsf{d}^3}\le2\mathsf{S}^2\mathsf{d}^2+2\mathsf{d}^4$. So, by the Cauchy--Schwarz inequality,
\[
\mathsf{A}_t-\mathsf{A}_{t-1}\le8\,\E[\mathsf{S}_{t-1}^2\mathsf{d}_t^2]+3\,\E\mathsf{d}_t^4
 \le8\,\mathsf{A}_{t-1}^{1/2}\Lnorm{\mathsf{d}_t}{4}^2+3\,\Lnorm{\mathsf{d}_t}{4}^4.
\]

\textbf{Step 6.} $\mathsf{A}_t$ is non-decreasing in $t$ ($\mathsf{S}_t^4$ is a submartingale). Sum over $t$, with
$\mathsf{V}=\sum_t\Lnorm{\mathsf{d}_t}{4}^2$ and $\sum_t\Lnorm{\mathsf{d}_t}{4}^4\le\mathsf{V}^2$:
\[
\mathsf{A}_N\le8\,\mathsf{A}_N^{1/2}\mathsf{V}+3\,\mathsf{V}^2.
\]

\textbf{Step 7.} Solving the quadratic inequality,
$\mathsf{A}_N^{1/2}\le\mathsf{V}\,(8+\sqrt{76})/2\le8.36\,\mathsf{V}$, so
\[
\mathsf{A}_N\le70\,\mathsf{V}^2\le70\cdot16\,\Bigl(\sum_t\Lnorm{Y_t}{4}^2\Bigr)^2.
\]
\end{proof}

\begin{lemma}[Rank-one formulas and norm bounds]\label{lem:b-rank1}
Let $S$ be a set of rows with penalty $\lambda'\ge3\lambda/4$, let $t\in S$, and let
$h_t=x_t^\T M_S^{(t)}x_t/m\ge0$. Then
\begin{itemize}
\item[\textup{(Q1)}] $M_S=M_S^{(t)}-M_S^{(t)}x_tx_t^\T M_S^{(t)}/(m\,(1+h_t))$, and
$M_Sx_t=M_S^{(t)}x_t/(1+h_t)$;
\item[\textup{(Q2)}] $M_S^2\preceq\opnorm{M_S}\,M_S$ in the Loewner order, so
$\norm{M_Sv}^2\le(2/\lambda)\,v^\T M_Sv$ for every vector $v$; the same holds for $M_S^{(t)}$;
\item[\textup{(Q3)}] $\opnorm{m^{-1/2}X_SM_S}^2=\opnorm{M_SG_SM_S}\le1/(4\lambda')$, where $X_S$ is the
$\abs{S}\times p$ matrix of the rows of $S$;
\item[\textup{(Q4)}] for $a,b\ge0$ we have $\sqrt{ab}/((1+a)(1+b))\le1/4$, and for $a',b'\ge0$,
\[
\Bigl\lvert\frac{1}{(1+a)(1+b)}-\frac{1}{(1+a')(1+b')}\Bigr\rvert\le\abs{a-a'}+\abs{b-b'}.
\]
\end{itemize}
\end{lemma}

\begin{proof}
\textbf{(Q1).} This is the Sherman--Morrison formula for $\mathsf{G}+x_tx_t^\T/m$ with
$\mathsf{G}=G_S-x_tx_t^\T/m+\lambda'I$, as in part (a) of the proof of Lemma~\ref{lem:b-crossinf}.

\textbf{(Q2).} $M_S$ is positive definite with eigenvalues in $(0,\opnorm{M_S}]$.

\textbf{(Q3).} $M_SG_SM_S$ has eigenvalues $\mathsf{g}/(\mathsf{g}+\lambda')^2\le1/(4\lambda')$, where
$\mathsf{g}\ge0$ runs over the eigenvalues of $G_S$.

\textbf{(Q4).} We have $\sqrt a/(1+a)\le1/2$. For the second claim, change one variable at a time:
$\abs{1/(1+a)-1/(1+a')}\le\abs{a-a'}$, and all the factors are at most $1$.
\end{proof}

\begin{lemma}[A priori bounds]\label{lem:b-apriori}
Assume (R3). Let $S$ be a set of rows with $\abs{S}\le2m$ and penalty $\lambda'\ge3\lambda/4$. Then
\[
e_S=-\lambda'M_S\betastar+\frac{M_SX_S^\T\eps_S}{m},\qquad
\norm{e_S}\le C_\beta+\frac{\norm{\eps_S}}{2\,(\lambda'm)^{1/2}},\qquad \E\norm{e_S}^4\le C.
\]
Here $\eps_S$ is the vector of the noises of the rows of $S$. The bound on $\norm{e_S}$ holds for every realisation of
the design.
\end{lemma}

\begin{proof}
\textbf{Step 1.} We have $y_S=X_S\betastar+\eps_S$, so
$\betahat_S=M_SG_S\betastar+M_SX_S^\T\eps_S/m$, and $M_SG_S=I-\lambda'M_S$.

\textbf{Step 2.} We have $\opnorm{\lambda'M_S}\le1$ and $\opnorm{M_SX_S^\T/m^{1/2}}\le1/(2\lambda'^{1/2})$ by (Q3) of
Lemma~\ref{lem:b-rank1}.

\textbf{Step 3.} We have
\[
\E\norm{\eps_S}^4=\E\Bigl(\sum_{t\in S}\eps_t^2\Bigr)^2\le\abs{S}^2\,\E\eps^4\le4m^2\,\E\eps^4.
\]
So $\E\norm{e_S}^4\le8C_\beta^4+8\cdot4m^2\,\E\eps^4/(16\lambda'^2m^2)\le C$.
\end{proof}

\begin{lemma}[Removing one row from a two-resolvent trace]\label{lem:b-remove}
Assume (R1), (R2) and (R4). Let $(S_1,\lambda_1)$, $(S_2,\lambda_2)$ be an admissible pair, $\Theta$ and $\Upsilon$
deterministic matrices, and $t$ any row index. Then
\[
\Lnorm{\tr(\Theta M_1\Upsilon M_2)-\tr(\Theta M_1^{(t)}\Upsilon M_2^{(t)})}{2}
 \le C\,\trnorm{\Theta}\,\opnorm{\Upsilon}/m.
\]
(Recall that $M_j^{(t)}=M_j$ if $t$ is not in $S_j$. The case $S_1=S_2$ is included.)
\end{lemma}

\begin{proof}
\textbf{Step 1.} The difference is $\mathrm{I}+\mathrm{II}$, with
\[
\mathrm{I}=\tr\bigl(\Theta(M_1-M_1^{(t)})\Upsilon M_2\bigr),\qquad
\mathrm{II}=\tr\bigl(\Theta M_1^{(t)}\Upsilon(M_2-M_2^{(t)})\bigr).
\]
Write $h_{1t}=x_t^\T M_1^{(t)}x_t/m$ and $h_{2t}=x_t^\T M_2^{(t)}x_t/m$.

\textbf{Step 2 (term $\mathrm{II}$).} If $t$ is not in $S_2$, then $\mathrm{II}=0$. Otherwise, by (Q1),
\[
\mathrm{II}=-\frac{x_t^\T A_2x_t}{m\,(1+h_{2t})},\qquad A_2=M_2^{(t)}\Theta M_1^{(t)}\Upsilon M_2^{(t)}.
\]
The matrix $A_2$ is independent of $x_t$ and $\trnorm{A_2}\le(2/\lambda)^3\trnorm{\Theta}\opnorm{\Upsilon}$. By (M4),
$\Lnorm{\mathrm{II}}{2}\le c_Q(2/\lambda)^3\trnorm{\Theta}\opnorm{\Upsilon}/m$.

\textbf{Step 3 (term $\mathrm{I}$, $t\in S_1$ and $t\notin S_2$).} By (Q1),
\[
\mathrm{I}=-\frac{x_t^\T A_1x_t}{m\,(1+h_{1t})},\qquad A_1=M_1^{(t)}\Upsilon M_2\Theta M_1^{(t)},
\]
and $A_1$ is independent of $x_t$. As in Step~2,
$\Lnorm{\mathrm{I}}{2}\le c_Q(2/\lambda)^3\trnorm{\Theta}\opnorm{\Upsilon}/m$.

\textbf{Step 4 (term $\mathrm{I}$, $t\in S_1$ and $t\in S_2$).} Now $M_2$ depends on $x_t$. Insert (Q1) for $M_2$ into
$\mathrm{I}=-x_t^\T M_1^{(t)}\Upsilon M_2\Theta M_1^{(t)}x_t/(m\,(1+h_{1t}))$:
\[
\mathrm{I}=-\frac{x_t^\T A_1'x_t}{m\,(1+h_{1t})}
 +\Biggl[\frac{x_t^\T M_1^{(t)}\Upsilon M_2^{(t)}x_t}{m\,(1+h_{1t})(1+h_{2t})}\Biggr]
 \frac{x_t^\T A_3x_t}{m},
\]
with $A_1'=M_1^{(t)}\Upsilon M_2^{(t)}\Theta M_1^{(t)}$ and $A_3=M_2^{(t)}\Theta M_1^{(t)}$. Both are independent of
$x_t$, with trace norms at most $(2/\lambda)^3\trnorm{\Theta}\opnorm{\Upsilon}$ and $(2/\lambda)^2\trnorm{\Theta}$.

\textbf{Step 5 (the bracket is bounded).} By (Q2),
\[
\abs{x_t^\T M_1^{(t)}\Upsilon M_2^{(t)}x_t}
 \le\opnorm{\Upsilon}\,\norm{M_1^{(t)}x_t}\,\norm{M_2^{(t)}x_t}
 \le\opnorm{\Upsilon}\,(2/\lambda)\,m\sqrt{h_{1t}h_{2t}},
\]
and $\sqrt{h_{1t}h_{2t}}/((1+h_{1t})(1+h_{2t}))\le1/4$ by (Q4). So the absolute value of the bracket is at most
$\opnorm{\Upsilon}/(2\lambda)$.

\textbf{Step 6.} Hence
\[
\abs{\mathrm{I}}\le\frac1m\Bigl(\abs{x_t^\T A_1'x_t}+\frac{\opnorm{\Upsilon}}{2\lambda}\abs{x_t^\T A_3x_t}\Bigr),
\]
and by (M4), $\Lnorm{\mathrm{I}}{2}\le C\trnorm{\Theta}\opnorm{\Upsilon}/m$.

\textbf{Step 7.} If $t$ is not in $S_1$, then $\mathrm{I}=0$. Add the bounds.
\end{proof}

\subsection{One resolvent}\label{app:b-one}

\begin{proposition}[One resolvent]\label{prop:b-one}
Assume (R1), (R2), (R4), $m\ge8$ and $p\le2\gamma m$ (the standing conventions of Section~\ref{app:b-notation}; they
are repeated in every statement below that uses them). Let $(S,\lambda')$ be an admissible set and $\Theta$ a
deterministic $p\times p$ matrix. Then

\textup{(a)} $\Lnorm{\tr(\Theta M_S)-\E\tr(\Theta M_S)}{2}\le C\,\trnorm{\Theta}\,m^{-1/2}$;

\textup{(b)} $\abs{\E\tr(\Theta M_S)-\tr(\Theta\bMbar)}\le C\,\trnorm{\Theta}\,m^{-1/2}$;

\textup{(c)} with $\widehat h_S=(1/m)\tr(\Sigma M_S)$ we have $\Lnorm{\widehat h_S-\hlev}{2}\le Cm^{-1/2}$, and for
every $t\in S$ the leverage $h_t=x_t^\T M_S^{(t)}x_t/m$ satisfies $\Lnorm{h_t-\hlev}{2}\le Cm^{-1/2}$.

\noindent Only the fourth moments of the design are used.
\end{proposition}

\begin{proof}
We write $M=M_S$ and, for $t\in S$, $M^{(t)}=M_S^{(t)}$, $h_t=x_t^\T M^{(t)}x_t/m$ and
$\tilde h_t=(1/m)\tr(\Sigma M^{(t)})$. We also write $\widehat h=(1/m)\tr(\Sigma M)$.

\medskip
\noindent\textbf{Part (a).}

\emph{Step a1.} Apply Lemma~\ref{lem:b-es}(i) to $Z=\tr(\Theta M)$, a function of the independent rows $x_t$,
$t\in S$, with $Z_t=\tr(\Theta M^{(t)})$.

\emph{Step a2.} By (Q1), $Z-Z_t=-x_t^\T A_tx_t/(m\,(1+h_t))$, with $A_t=M^{(t)}\Theta M^{(t)}$. The matrix $A_t$ is
independent of $x_t$ and $\trnorm{A_t}\le(2/\lambda)^2\trnorm{\Theta}$.

\emph{Step a3.} By (M4), conditionally on the other rows,
$\E(Z-Z_t)^2\le c_Q^2\,(2/\lambda)^4\trnorm{\Theta}^2/m^2$.

\emph{Step a4.} There are $\abs{S}\le2m$ rows, so $\Var Z\le2c_Q^2\,(2/\lambda)^4\trnorm{\Theta}^2/m$. This is~(a).

\medskip
\noindent\textbf{Preliminary (the leverages).} Let $h_*=\E\widehat h$, a deterministic number with $h_*\ge0$. For
$t\in S$ write
\[
h_t-h_*=(h_t-\tilde h_t)+(\tilde h_t-\widehat h)+(\widehat h-h_*).
\]

\emph{First piece.} Given the other rows, $h_t$ has mean $\tilde h_t$ and, by (M3), variance at most
\[
\bar\nu_4\,r_{\max}^2\,\frob{M^{(t)}}^2/m^2\le\bar\nu_4\,r_{\max}^2\,(2/\lambda)^2\,p/m^2.
\]

\emph{Second piece.} By (Q1), $\tilde h_t-\widehat h=x_t^\T M^{(t)}\Sigma M^{(t)}x_t/(m^2(1+h_t))$. It lies between $0$
and $r_{\max}(2/\lambda)^2\norm{x_t}^2/m^2$. By (M2) its $L^2$ norm is at most $Cp/m^2$.

\emph{Third piece.} By part (a) with $\Theta=\Sigma/m$, whose trace norm is $\tr(\Sigma)/m\le2r_{\max}\gamma$, its
$L^2$ norm is at most $Cm^{-1/2}$.

Since $p\le2\gamma m$, we conclude that
\begin{equation}\label{eq:b-3-1}
\Lnorm{h_t-h_*}{2}\le Cm^{-1/2}\qquad\text{for every }t\in S.
\end{equation}

\medskip
\noindent\textbf{Part (b).}

\emph{Step 1 (resolvent identity).} The identity $M(G_S+\lambda'I)=I$ gives $\lambda'M=I-MG_S$. Multiply by $\Theta$
and take the trace. We have
\[
\tr(\Theta MG_S)=\frac1m\sum_{t\in S}\tr(\Theta Mx_tx_t^\T)=\frac1m\sum_{t\in S}x_t^\T\Theta Mx_t,
\]
and $Mx_t=M^{(t)}x_t/(1+h_t)$ by (Q1). So
\[
\lambda'\tr(\Theta M)=\tr\Theta-\frac1m\sum_{t\in S}\frac{Q_t}{1+h_t},\qquad Q_t:=x_t^\T\Theta M^{(t)}x_t.
\]

\emph{Step 2 (one row).} Fix $t\in S$. $Q_t$ is a quadratic form in $x_t$ whose matrix $\Theta M^{(t)}$ is independent
of $x_t$, with trace norm at most $(2/\lambda)\trnorm{\Theta}$. So
\[
\E[Q_t\mid\text{other rows}]=\tr(\Sigma\Theta M^{(t)})=:q_t,
\]
and $\Lnorm{Q_t}{2}\le c_Q(2/\lambda)\trnorm{\Theta}$ by (M4). Write
\[
\frac{1}{1+h_t}=\frac{1}{1+h_*}+\frac{h_*-h_t}{(1+h_t)(1+h_*)}.
\]
The first part gives $\E[Q_t/(1+h_*)]=\E q_t/(1+h_*)$, because $h_*$ is deterministic. For the second part, the
denominators are at least $1$, so by~\eqref{eq:b-3-1}
\[
\Bigl\lvert\E\frac{Q_t\,(h_*-h_t)}{(1+h_t)(1+h_*)}\Bigr\rvert\le\Lnorm{Q_t}{2}\,\Lnorm{h_t-h_*}{2}
 \le C\,\trnorm{\Theta}\,m^{-1/2}.
\]
Hence $\E[Q_t/(1+h_t)]=\E q_t/(1+h_*)+O(\trnorm{\Theta}\,m^{-1/2})$.

\emph{Step 3 (put the row back).} By (Q1),
\[
q_t-\tr(\Sigma\Theta M)=\tr\bigl(\Sigma\Theta(M^{(t)}-M)\bigr)
 =\frac{x_t^\T M^{(t)}\Sigma\Theta M^{(t)}x_t}{m\,(1+h_t)}.
\]
The matrix $M^{(t)}\Sigma\Theta M^{(t)}$ is independent of $x_t$, with trace norm at most
$r_{\max}(2/\lambda)^2\trnorm{\Theta}$. By (M4), $\abs{\E q_t-\E\tr(\Sigma\Theta M)}\le C\trnorm{\Theta}/m$.

\emph{Step 4 (sum over the rows).} Take expectations in Step~1 and use Steps~2 and~3 for each of the $\abs{S}$ rows:
\[
\lambda'\,\E\tr(\Theta M)=\tr\Theta-\frac{\abs{S}}{m}\,\frac{\E\tr(\Sigma\Theta M)}{1+h_*}
 +O(\trnorm{\Theta}\,m^{-1/2}).
\]
Now $\abs{\,\abs{S}/m-1}\le2/m$, $\abs{\lambda'-\lambda}\le2\lambda/m$,
$\abs{\E\tr(\Sigma\Theta M)}\le r_{\max}(2/\lambda)\trnorm{\Theta}$ and
$\abs{\E\tr(\Theta M)}\le(2/\lambda)\trnorm{\Theta}$. So
\[
\lambda\,\E\tr(\Theta M)+\frac{\E\tr(\Sigma\Theta M)}{1+h_*}=\tr\Theta+O(\trnorm{\Theta}\,m^{-1/2}).
\]
Let $\bMbar_*=(\lambda I+\Sigma/(1+h_*))^{-1}$. Since $\tr(\Sigma\Theta M)=\tr(\Theta M\Sigma)$, the left side is
$\E\tr(\Theta M\bMbar_*^{-1})$. So for every deterministic $\Theta$
\begin{equation}\label{eq:b-3-2}
\E\tr(\Theta M\bMbar_*^{-1})=\tr\Theta+\mathcal{E}(\Theta),\qquad
\abs{\mathcal{E}(\Theta)}\le C\,\trnorm{\Theta}\,m^{-1/2}.
\end{equation}

\emph{Step 5 (invert).} Apply~\eqref{eq:b-3-2} to the matrix $\bMbar_*\Theta$, whose trace norm is at most
$\trnorm{\Theta}/\lambda$. By cyclicity $\tr(\bMbar_*\Theta M\bMbar_*^{-1})=\tr(\Theta M)$. So
\begin{equation}\label{eq:b-3-3}
\E\tr(\Theta M)=\tr(\Theta\bMbar_*)+O(\trnorm{\Theta}\,m^{-1/2}).
\end{equation}

\emph{Step 6 (the fixed point).} Take $\Theta=\Sigma/m$ in~\eqref{eq:b-3-3}:
$h_*=(1/m)\tr(\Sigma\bMbar_*)+\epsilon_F=\mathsf{F}(h_*)+\epsilon_F$, with $\abs{\epsilon_F}\le Cm^{-1/2}$ and
$\mathsf{F}$ as in Lemma~\ref{lem:b-fixed}(d). By Lemma~\ref{lem:b-fixed}(d),
$\abs{h_*-\hlev}\le(1+\hlev)\abs{\epsilon_F}\le Cm^{-1/2}$.

\emph{Step 7 (replace $\bMbar_*$ by $\bMbar$).} We have
\[
\bMbar_*-\bMbar=\bMbar_*\bigl(\bMbar^{-1}-\bMbar_*^{-1}\bigr)\bMbar
 =\Bigl(\frac{1}{1+\hlev}-\frac{1}{1+h_*}\Bigr)\bMbar_*\Sigma\bMbar.
\]
Its operator norm is at most $\abs{\hlev-h_*}\,r_{\max}/\lambda^2$. So
$\abs{\tr(\Theta(\bMbar_*-\bMbar))}\le C\trnorm{\Theta}m^{-1/2}$. With~\eqref{eq:b-3-3} this is~(b).

\medskip
\noindent\textbf{Part (c).} First,
\[
\Lnorm{\widehat h-\hlev}{2}\le\Lnorm{\widehat h-h_*}{2}+\abs{h_*-\hlev}\le Cm^{-1/2},
\]
by part (a) with $\Theta=\Sigma/m$ and Step~6. Second,
\[
\Lnorm{h_t-\hlev}{2}\le\Lnorm{h_t-h_*}{2}+\abs{h_*-\hlev}\le Cm^{-1/2},
\]
by~\eqref{eq:b-3-1} and Step~6.
\end{proof}

Combining parts (a) and (b) of Proposition~\ref{prop:b-one}: for every admissible set and every deterministic
$\Theta$,
\begin{equation}\label{eq:b-3-4}
\Lnorm{\tr(\Theta M_S)-\tr(\Theta\bMbar)}{2}\le C\,\trnorm{\Theta}\,m^{-1/2}.
\end{equation}

\subsection{Two resolvents with overlap}\label{app:b-two}

\begin{proposition}[Two resolvents with overlap]\label{prop:b-two}
Assume (R1), (R2), (R4), $m\ge8$ and $p\le2\gamma m$. Let $(S_1,\lambda_1)$, $(S_2,\lambda_2)$ be an admissible pair
with overlap $o\in[0,1]$, and let $\Theta,\Upsilon$ be deterministic $p\times p$ matrices. Put
$t_\Upsilon=(1/m)\tr(\Sigma\bMbar\Upsilon\bMbar)$. Then

\textup{(a)}
\begin{align*}
&\Lnorm{\tr(\Theta M_1\Upsilon M_2)-\tr(\Theta\bMbar\Upsilon\bMbar)
 -\frac{o\,t_\Upsilon}{(1+\hlev)^2(1-o\delta)}\tr(\Theta\bMbar\Sigma\bMbar)}{2}\\
&\qquad\le C\,\trnorm{\Theta}\,\opnorm{\Upsilon}\,m^{-1/2}.
\end{align*}

\textup{(b)} In particular, for $\Upsilon=\Sigma$ (in this case $t_\Upsilon=(1+\hlev)^2\delta$),
\begin{equation}\label{eq:b-2-3}
\Lnorm{\tr(\Theta M_1\Sigma M_2)-\frac{\tr(\Theta\bMbar\Sigma\bMbar)}{1-o\delta}}{2}
 \le C\,\trnorm{\Theta}\,m^{-1/2},
\end{equation}
and therefore
\begin{gather}
\frac{(1/m)\tr(\Sigma M_1\Sigma M_2)}{(1+\hlev)^2}=\frac{\delta}{1-o\delta}+O_2(m^{-1/2}),
 \label{eq:b-2-4}\\
\lambda^2\,\betastar^\T M_1\Sigma M_2\betastar=\frac{B}{1-o\delta}+O_2(m^{-1/2}),
 \label{eq:b-2-5}\\
N:=\frac{1}{m^2}\sum_{t\in S_0}x_t^\T M_1\Sigma M_2x_t=\frac{o\delta}{1-o\delta}+O_2(m^{-1/2}).
 \label{eq:b-2-6}
\end{gather}

\noindent The constants do not depend on $o$. Only the fourth moments of the design are used.
\end{proposition}

\begin{proof}
\textbf{Notation.} The sets $U_1=S_1\setminus S_0$ and $U_2=S_2\setminus S_0$ contain the rows that belong to one set
only. For $t\in S_j$ let $h_{jt}=x_t^\T M_j^{(t)}x_t/m$. By Proposition~\ref{prop:b-one}(c), applied to each admissible
set,
\begin{equation}\label{eq:b-3-5}
\Lnorm{h_{jt}-\hlev}{2}\le Cm^{-1/2}\qquad\text{for }j=1,2\text{ and }t\in S_j.
\end{equation}
For a deterministic matrix $\Upsilon$ put $\Phi(\Upsilon)=\E\tr(\Theta M_1\Upsilon M_2)$. $\Phi$ is linear in
$\Upsilon$ and $\abs{\Phi(\Upsilon)}\le(2/\lambda)^2\trnorm{\Theta}\opnorm{\Upsilon}$. None of the constants below
depends on $o$.

\medskip
\noindent\textbf{Step 1 (resolvent identity for $M_1$).} We have $\lambda_1M_1=I-M_1G_1$. Multiply on the left by
$\Theta$ and on the right by $\Upsilon M_2$, and take the trace:
\begin{equation}\label{eq:b-3-6}
\lambda_1\tr(\Theta M_1\Upsilon M_2)=\tr(\Theta\Upsilon M_2)
 -\frac1m\sum_{t\in S_1}x_t^\T\Upsilon M_2\Theta M_1x_t.
\end{equation}
Indeed,
\[
\tr(\Theta M_1G_1\Upsilon M_2)=\frac1m\sum_t\tr(\Theta M_1x_tx_t^\T\Upsilon M_2)
 =\frac1m\sum_tx_t^\T\Upsilon M_2\Theta M_1x_t.
\]

\medskip
\noindent\textbf{Step 2 (a row $t\in U_1$: it belongs to $S_1$ only).} Here $M_2$ is independent of $x_t$. By (Q1),
$x_t^\T\Upsilon M_2\Theta M_1x_t=Q_t/(1+h_{1t})$ with $Q_t=x_t^\T\Upsilon M_2\Theta M_1^{(t)}x_t$. The matrix
$\Upsilon M_2\Theta M_1^{(t)}$ is independent of $x_t$, with trace norm at most
$(2/\lambda)^2\opnorm{\Upsilon}\trnorm{\Theta}$. So $\Lnorm{Q_t}{2}\le C\opnorm{\Upsilon}\trnorm{\Theta}$ by (M4), and
\[
\E[Q_t\mid\text{other rows}]=\tr(\Sigma\Upsilon M_2\Theta M_1^{(t)})=\tr(\Theta M_1^{(t)}\Sigma\Upsilon M_2).
\]
First,
\begin{align*}
\E\frac{Q_t}{1+\hlev}&=\frac{\E\tr(\Theta M_1^{(t)}\Sigma\Upsilon M_2)}{1+\hlev}\\
&=\frac{\Phi(\Sigma\Upsilon)+O(\trnorm{\Theta}\opnorm{\Upsilon}/m)}{1+\hlev},
\end{align*}
by Lemma~\ref{lem:b-remove} with middle matrix $\Sigma\Upsilon$ (here $M_2^{(t)}=M_2$).
Second, by~\eqref{eq:b-3-5},
\[
\Bigl\lvert\E\Bigl[Q_t\Bigl(\frac{1}{1+h_{1t}}-\frac{1}{1+\hlev}\Bigr)\Bigr]\Bigr\rvert
 \le\Lnorm{Q_t}{2}\,\Lnorm{h_{1t}-\hlev}{2}\le C\,\opnorm{\Upsilon}\trnorm{\Theta}\,m^{-1/2}.
\]
Hence, for $t\in U_1$,
\begin{equation}\label{eq:b-3-7}
\E\bigl[x_t^\T\Upsilon M_2\Theta M_1x_t\bigr]=\frac{\Phi(\Sigma\Upsilon)}{1+\hlev}
 +O(\opnorm{\Upsilon}\trnorm{\Theta}\,m^{-1/2}).
\end{equation}

\medskip
\noindent\textbf{Step 3 (a row $t\in S_0$: it belongs to both sets).} Now both resolvents contain $x_t$. By (Q1) for
$M_2$,
\[
x_t^\T\Upsilon M_2=x_t^\T\Upsilon M_2^{(t)}-(x_t^\T\Upsilon M_2^{(t)}x_t)\,x_t^\T M_2^{(t)}/(m\,(1+h_{2t})).
\]
By (Q1) for $M_1$, $\Theta M_1x_t=\Theta M_1^{(t)}x_t/(1+h_{1t})$. Multiply the two lines:
\begin{equation}\label{eq:b-3-8}
x_t^\T\Upsilon M_2\Theta M_1x_t=\frac{Q_t}{1+h_{1t}}-Q'_tQ''_t\varphi_t,
\end{equation}
where
\begin{align*}
Q_t&=x_t^\T\Upsilon M_2^{(t)}\Theta M_1^{(t)}x_t, & Q'_t&=x_t^\T\Upsilon M_2^{(t)}x_t/m,\\
Q''_t&=x_t^\T M_2^{(t)}\Theta M_1^{(t)}x_t, & \varphi_t&=\frac{1}{(1+h_{1t})(1+h_{2t})}.
\end{align*}
The matrices of the three quadratic forms are independent of $x_t$.

\emph{Step 3a (first term of~\eqref{eq:b-3-8}).} Exactly as in Step~2, now with Lemma~\ref{lem:b-remove} for a row
that belongs to both sets,
\[
\E\frac{Q_t}{1+h_{1t}}=\frac{\Phi(\Sigma\Upsilon)}{1+\hlev}+O(\opnorm{\Upsilon}\trnorm{\Theta}\,m^{-1/2}).
\]

\emph{Step 3b (second term of~\eqref{eq:b-3-8}: a product of three random scalars that share $x_t$).} Let
\[
q'_t=\tr(\Sigma\Upsilon M_2^{(t)})/m\qquad\text{and}\qquad q''_t=\tr(\Sigma M_2^{(t)}\Theta M_1^{(t)})
\]
be the conditional means of $Q'_t,Q''_t$ given the other rows, and let $\bar\varphi=1/(1+\hlev)^2$. Dropping the index
$t$, the following identity holds:
\begin{equation}\label{eq:b-3-9}
\begin{split}
Q'Q''\varphi-q'q''\bar\varphi&=(Q'-q')\,Q''\varphi+q'\,(Q''-q'')\,\bar\varphi\\
&\quad+q'\,(Q''-q'')(\varphi-\bar\varphi)+q'q''\,(\varphi-\bar\varphi).
\end{split}
\end{equation}
(Check: the last three terms add up to $q'Q''\varphi-q'q''\bar\varphi$.) The factors are bounded as follows.

First, by (M3),
\[
\Lnorm{Q'-q'}{2}\le\bar\nu_4^{1/2}r_{\max}\frob{\Upsilon M_2^{(t)}}/m\le C\opnorm{\Upsilon}p^{1/2}/m
 \le C\opnorm{\Upsilon}m^{-1/2}.
\]

Second, $\Lnorm{Q''}{2}\le C\trnorm{\Theta}$ and $\Lnorm{Q''-q''}{2}\le C\trnorm{\Theta}$, by (M4) and (M3) (the
matrix has trace norm at most $(2/\lambda)^2\trnorm{\Theta}$).

Third, $\abs{q'}\le r_{\max}p\,(2/\lambda)\opnorm{\Upsilon}/m\le C\opnorm{\Upsilon}$, and
$\abs{q''}\le r_{\max}(2/\lambda)^2\trnorm{\Theta}$.

Fourth, $0<\varphi\le1$, and $\abs{\varphi-\bar\varphi}\le\abs{h_{1t}-\hlev}+\abs{h_{2t}-\hlev}$ by (Q4), so
$\Lnorm{\varphi-\bar\varphi}{2}\le Cm^{-1/2}$ by~\eqref{eq:b-3-5}.

Now take expectations of the four terms of~\eqref{eq:b-3-9}.

The first term: because $\abs{\varphi}\le1$,
\[
\abs{\E[(Q'-q')\,Q''\varphi]}\le\Lnorm{Q'-q'}{2}\Lnorm{Q''}{2}\le C\opnorm{\Upsilon}\trnorm{\Theta}\,m^{-1/2}.
\]

The second term: $\E[q'(Q''-q'')\bar\varphi]=0$, because $q'$ and $\bar\varphi$ do not depend on $x_t$ and
$\E[Q''-q''\mid\text{other rows}]=0$.

The third term:
\[
\abs{\E[q'(Q''-q'')(\varphi-\bar\varphi)]}
 \le C\opnorm{\Upsilon}\Lnorm{Q''-q''}{2}\Lnorm{\varphi-\bar\varphi}{2}
 \le C\opnorm{\Upsilon}\trnorm{\Theta}\,m^{-1/2}.
\]

The fourth term:
\[
\abs{\E[q'q''(\varphi-\bar\varphi)]}\le C\opnorm{\Upsilon}\trnorm{\Theta}\Lnorm{\varphi-\bar\varphi}{2}
 \le C\opnorm{\Upsilon}\trnorm{\Theta}\,m^{-1/2}.
\]

So
\[
\E[Q'_tQ''_t\varphi_t]=\frac{\E[q'_tq''_t]}{(1+\hlev)^2}+O(\opnorm{\Upsilon}\trnorm{\Theta}\,m^{-1/2}).
\]

\emph{Step 3c (the conditional means).} Let $\mathsf{s}_\Upsilon=(1/m)\tr(\Sigma\Upsilon\bMbar)$, a deterministic
number with $\abs{\mathsf{s}_\Upsilon}\le C\opnorm{\Upsilon}$. Write
\[
q'_t-\mathsf{s}_\Upsilon=\frac1m\tr\bigl(\Sigma\Upsilon(M_2^{(t)}-M_2)\bigr)
 +\frac1m\bigl[\tr(\Sigma\Upsilon M_2)-\tr(\Sigma\Upsilon\bMbar)\bigr].
\]
By (Q1) the first part equals $x_t^\T M_2^{(t)}\Sigma\Upsilon M_2^{(t)}x_t/(m^2(1+h_{2t}))$. It is bounded by
$r_{\max}(2/\lambda)^2\opnorm{\Upsilon}\norm{x_t}^2/m^2$. By (M2) its $L^2$ norm is at most
$C\opnorm{\Upsilon}p/m^2\le C\opnorm{\Upsilon}/m$.

The second part has $L^2$ norm at most $C\opnorm{\Upsilon}m^{-1/2}$, by~\eqref{eq:b-3-4} applied to the matrix
$\Sigma\Upsilon/m$ (of trace norm at most $2r_{\max}\gamma\opnorm{\Upsilon}$).

So $\Lnorm{q'_t-\mathsf{s}_\Upsilon}{2}\le C\opnorm{\Upsilon}m^{-1/2}$, and
\[
\abs{\E[q'_tq''_t]-\mathsf{s}_\Upsilon\,\E q''_t}\le\Lnorm{q'_t-\mathsf{s}_\Upsilon}{2}\,\sup\abs{q''_t}
 \le C\opnorm{\Upsilon}\trnorm{\Theta}\,m^{-1/2}.
\]
Finally $\E q''_t=\E\tr(\Theta M_1^{(t)}\Sigma M_2^{(t)})=\Phi(\Sigma)+O(\trnorm{\Theta}/m)$, by
Lemma~\ref{lem:b-remove} with middle matrix $\Sigma$.

\emph{Conclusion of Step 3.} For $t\in S_0$,
\begin{equation}\label{eq:b-3-10}
\E\bigl[x_t^\T\Upsilon M_2\Theta M_1x_t\bigr]=\frac{\Phi(\Sigma\Upsilon)}{1+\hlev}
 -\frac{\mathsf{s}_\Upsilon\,\Phi(\Sigma)}{(1+\hlev)^2}+O(\opnorm{\Upsilon}\trnorm{\Theta}\,m^{-1/2}).
\end{equation}

\medskip
\noindent\textbf{Step 4 (sum over the rows of $S_1$).} Take expectations in~\eqref{eq:b-3-6}. Use~\eqref{eq:b-3-7}
for the $\abs{U_1}$ rows of $U_1$ and~\eqref{eq:b-3-10} for the $\abs{S_0}$ rows of $S_0$. There are at most $2m$ rows
and the prefactor is $1/m$:
\begin{align*}
\lambda_1\Phi(\Upsilon)&=\E\tr(\Theta\Upsilon M_2)-\frac{\abs{S_1}}{m}\,\frac{\Phi(\Sigma\Upsilon)}{1+\hlev}
 +\frac{\abs{S_0}}{m}\,\frac{\mathsf{s}_\Upsilon\Phi(\Sigma)}{(1+\hlev)^2}\\
&\quad+O(\opnorm{\Upsilon}\trnorm{\Theta}\,m^{-1/2}).
\end{align*}
Now $\abs{\,\abs{S_1}/m-1}\le2/m$, $\abs{\,\abs{S_0}/m-o}\le2/m$ and $\abs{\lambda_1-\lambda}\le2\lambda/m$, while
$\abs{\Phi(\Sigma\Upsilon)}$, $\abs{\mathsf{s}_\Upsilon\Phi(\Sigma)}$ and $\abs{\Phi(\Upsilon)}$ are at most
$C\opnorm{\Upsilon}\trnorm{\Theta}$. Also
$\E\tr(\Theta\Upsilon M_2)=\tr(\Theta\Upsilon\bMbar)+O(\trnorm{\Theta}\opnorm{\Upsilon}m^{-1/2})$ by
Proposition~\ref{prop:b-one}(b), the matrix $\Theta\Upsilon$ having trace norm at most
$\trnorm{\Theta}\opnorm{\Upsilon}$. Therefore
\begin{align*}
\lambda\,\Phi(\Upsilon)+\frac{\Phi(\Sigma\Upsilon)}{1+\hlev}
&=\tr(\Theta\Upsilon\bMbar)+\frac{o}{(1+\hlev)^2}\,\mathsf{s}_\Upsilon\Phi(\Sigma)\\
&\quad+O(\opnorm{\Upsilon}\trnorm{\Theta}\,m^{-1/2}).
\end{align*}
By linearity the left side is $\Phi\bigl((\lambda I+\Sigma/(1+\hlev))\Upsilon\bigr)=\Phi(\bMbar^{-1}\Upsilon)$. So, for
every deterministic $\Upsilon$,
\begin{equation}\label{eq:b-3-11}
\Phi(\bMbar^{-1}\Upsilon)=\tr(\Theta\Upsilon\bMbar)+\frac{o}{(1+\hlev)^2}\,\mathsf{s}_\Upsilon\Phi(\Sigma)
 +O(\opnorm{\Upsilon}\trnorm{\Theta}\,m^{-1/2}).
\end{equation}

\medskip
\noindent\textbf{Step 5 (solve the linear equation).} Apply~\eqref{eq:b-3-11} with $\bMbar\Upsilon$ in place of
$\Upsilon$ (its norm is at most $\opnorm{\Upsilon}/\lambda$). Then
$\mathsf{s}_{\bMbar\Upsilon}=(1/m)\tr(\Sigma\bMbar\Upsilon\bMbar)=t_\Upsilon$, and
\begin{equation}\label{eq:b-3-12}
\Phi(\Upsilon)=\tr(\Theta\bMbar\Upsilon\bMbar)+\frac{o}{(1+\hlev)^2}\,t_\Upsilon\Phi(\Sigma)
 +O(\opnorm{\Upsilon}\trnorm{\Theta}\,m^{-1/2}).
\end{equation}
Take $\Upsilon=\Sigma$. By Lemma~\ref{lem:b-fixed}(b), in this case $t_\Upsilon=(1+\hlev)^2\delta$,
so~\eqref{eq:b-3-12} is a closed equation for the unknown $\Phi(\Sigma)$:
\[
(1-o\delta)\,\Phi(\Sigma)=\tr(\Theta\bMbar\Sigma\bMbar)+O(\trnorm{\Theta}\,m^{-1/2}).
\]
By Lemma~\ref{lem:b-fixed}(c), $1-o\delta\ge c_\lambda>0$. Hence
\begin{equation}\label{eq:b-3-13}
\Phi(\Sigma)=\frac{\tr(\Theta\bMbar\Sigma\bMbar)}{1-o\delta}+O(\trnorm{\Theta}\,m^{-1/2}).
\end{equation}
This is where $1/(1-o\delta)$ comes from: each shared row feeds the unknown $\Phi(\Sigma)$ back into its own equation,
with total weight $o\delta$. Insert~\eqref{eq:b-3-13} in~\eqref{eq:b-3-12}, with
$\abs{t_\Upsilon}\le C\opnorm{\Upsilon}$:
\begin{align*}
\Phi(\Upsilon)&=\tr(\Theta\bMbar\Upsilon\bMbar)
 +\frac{o\,t_\Upsilon}{(1+\hlev)^2(1-o\delta)}\tr(\Theta\bMbar\Sigma\bMbar)\\
&\quad+O(\opnorm{\Upsilon}\trnorm{\Theta}\,m^{-1/2}).
\end{align*}

\medskip
\noindent\textbf{Step 6 (concentration).} Apply Lemma~\ref{lem:b-es}(i) to $Z=\tr(\Theta M_1\Upsilon M_2)$, a function
of the independent rows $x_t$, $t\in S_1\cup S_2$, with $Z_t=\tr(\Theta M_1^{(t)}\Upsilon M_2^{(t)})$. By
Lemma~\ref{lem:b-remove}, $\E(Z-Z_t)^2\le C\trnorm{\Theta}^2\opnorm{\Upsilon}^2/m^2$. There are at most $4m$ rows. So
$\Var Z\le C\trnorm{\Theta}^2\opnorm{\Upsilon}^2/m$. Together with Step~5 (the bias) this proves~(a).

\medskip
\noindent\textbf{Proof of (b).}

\emph{Display~\eqref{eq:b-2-3}.} It is part (a) with $\Upsilon=\Sigma$: here $t_\Upsilon/(1+\hlev)^2=\delta$, and
$1+o\delta/(1-o\delta)=1/(1-o\delta)$.

\emph{Display~\eqref{eq:b-2-4}.} Take $\Theta=\Sigma/m$ in~\eqref{eq:b-2-3} (its trace norm is at most
$2r_{\max}\gamma$). We have $(1/m)\tr(\Sigma\bMbar\Sigma\bMbar)=(1+\hlev)^2\delta$. Divide by $(1+\hlev)^2\ge1$.

\emph{Display~\eqref{eq:b-2-5}.} Take $\Theta=\betastar\betastar^\T$ in~\eqref{eq:b-2-3} (its trace norm is
$\norm{\betastar}^2\le C_\beta^2$). Then $\tr(\Theta M_1\Sigma M_2)=\betastar^\T M_1\Sigma M_2\betastar$. Multiply by
$\lambda^2$ and use $\lambda^2\betastar^\T\bMbar\Sigma\bMbar\betastar=B$.

\emph{Display~\eqref{eq:b-2-6}.} For $t\in S_0$, (Q1) applied to both resolvents gives
\[
x_t^\T M_1\Sigma M_2x_t=m\,Q_t\varphi_t,\qquad Q_t=x_t^\T M_1^{(t)}\Sigma M_2^{(t)}x_t/m,
\]
with $\varphi_t$ as in Step~3. So $N=(1/m)\sum_{t\in S_0}Q_t\varphi_t$. Let
$q_t=\tr(\Sigma M_1^{(t)}\Sigma M_2^{(t)})/m$, $\bar q=(1+\hlev)^2\delta/(1-o\delta)\le C$ and
$\bar\varphi=1/(1+\hlev)^2$. Then
\[
Q_t\varphi_t-\bar q\,\bar\varphi=(Q_t-q_t)\,\varphi_t+(q_t-\bar q)\,\varphi_t+\bar q\,(\varphi_t-\bar\varphi).
\]
By (M3),
\[
\Lnorm{Q_t-q_t}{2}\le\bar\nu_4^{1/2}r_{\max}\frob{M_1^{(t)}\Sigma M_2^{(t)}}/m\le Cp^{1/2}/m.
\]
By Lemma~\ref{lem:b-remove} (with $\Theta=\Sigma/m$, $\Upsilon=\Sigma$) and by~\eqref{eq:b-2-4},
\begin{align*}
\Lnorm{q_t-\bar q}{2}&\le\Lnorm{q_t-\tfrac1m\tr(\Sigma M_1\Sigma M_2)}{2}
 +\Lnorm{\tfrac1m\tr(\Sigma M_1\Sigma M_2)-\bar q}{2}\\
&\le C/m+Cm^{-1/2}.
\end{align*}
Also $\Lnorm{\varphi_t-\bar\varphi}{2}\le Cm^{-1/2}$ and $0<\varphi_t\le1$. So
$\Lnorm{Q_t\varphi_t-\bar q\,\bar\varphi}{2}\le Cm^{-1/2}$ for every $t\in S_0$. By the triangle inequality in $L^2$,
\[
\Lnorm{N-\frac{\abs{S_0}}{m}\,\bar q\,\bar\varphi}{2}\le\frac{\abs{S_0}}{m}\,Cm^{-1/2}\le Cm^{-1/2}.
\]
Finally $\bar q\,\bar\varphi=\delta/(1-o\delta)$ and $\abs{\,\abs{S_0}/m-o}\le2/m$.
\end{proof}

The delicate point of this proof is Step~3b, a product of three scalars that depend on the same row. The
identity~\eqref{eq:b-3-9} reduces it to four terms. Each is bounded with second moments only, because the factor
$\varphi$ is bounded by $1$. No truncation and no higher moment is needed.

\subsection{Residuals of two overlapping fits}\label{app:b-resid}

\begin{proposition}[Residuals of two overlapping fits at a fresh point]\label{prop:b-resid}
Assume (R1) to (R4), $m\ge8$ and $p\le2\gamma m$. Let $(S_1,\lambda_1)$, $(S_2,\lambda_2)$ be an admissible pair with
overlap $o$. Let $z=(x,y)$ be a fresh point and $r_j=y-x^\T\betahat_j$ the residuals of the two fits. Then
$\E[r_1r_2\mid\text{data}]=\sigma^2+e_1^\T\Sigma e_2$, and
\begin{equation}\label{eq:b-2-7}
\Lnorm{\sigma^2+e_1^\T\Sigma e_2-\frac{\vsig^2}{1-o\delta}}{2}\le Cm^{-1/2}.
\end{equation}
For $o=1$ and $S_1=S_2=S$ this is the risk of one fit: $R(\betahat_S)=\vsig^2/(1-\delta)+O_2(m^{-1/2})$. So, if
$\vsig^2$ is bounded below by a positive constant, the residuals of two fits that share a fraction $o$ of their
training points have, given the data, a correlation that converges in probability to $(1-\delta)/(1-o\delta)$, with an
error of order $m^{-1/2}$ (a ratio of two quantities that converge in $L^2$, the denominator having a limit bounded
below).
\end{proposition}

\paragraph{Prior work.}
The limit $\vsig^2/(1-o\delta)$ is not new: \citet[Theorem~6]{patil2023bagging} give the limiting risk of averaged
ridge fits on random subsamples, and its cross term is this limit for two independent subsamples. Their convergence is
in probability for the risk given the subsamples (almost sure after averaging over them), includes the ridgeless case
$\lambda=0$, assumes moments of order $4+\epsilon$, a spectrum bounded above and below and converging spectral
distributions, and gives no rate. What Proposition~\ref{prop:b-resid}, and likewise Proposition~\ref{prop:b-two}, adds
is deterministic index sets with any prescribed overlap (including $o=0$), an $L^2$ error of order $m^{-1/2}$ with
constants that do not depend on the overlap, a tolerance on sizes and penalties, a general middle matrix, and no lower
bound on the spectrum or limiting spectral law, with four moments (but not the case $\lambda=0$).

The dictionary to their notation is as follows, for subsamples of $m$ out of $m/o$ points, two of which share a fraction
close to $o$ of their points: $v=1/\mu$, $\phi_s=p/m$, $\phi=o\,\phi_s$, $\tilde v=o\delta/(1-o\delta)$ and
$\rho^2\tilde c=B$ (their $\rho^2$ is the signal energy, not our inflation factor), so that their cross term
$\sigma^2(1+\tilde v)+\rho^2\tilde c\,(1+\tilde v)$ equals $\vsig^2/(1-o\delta)$.

\begin{proof}
\textbf{Step 0.} For a fresh point, $r_j=y-x^\T\betahat_j=\eps-x^\T e_j$. Given the data,
$\E[r_1r_2]=\sigma^2+e_1^\T\Sigma e_2$, because $\eps$ is centred and independent of $x$, and $\E xx^\T=\Sigma$.

\textbf{Step 1 (decomposition).} By Lemma~\ref{lem:b-apriori},
$e_j=-\lambda_jM_j\betastar+M_jX_j^\T\eps_{(j)}/m$, where $X_j$ is the matrix of the rows of $S_j$ and $\eps_{(j)}$
the vector of their noises. So
\[
e_1^\T\Sigma e_2=\mathsf{T}_1-\mathsf{T}_2-\mathsf{T}_3+\mathsf{T}_4,
\]
with
\begin{align*}
\mathsf{T}_1&=\lambda_1\lambda_2\,\betastar^\T M_1\Sigma M_2\betastar,\\
\mathsf{T}_2&=\lambda_1\,\betastar^\T M_1\Sigma M_2X_2^\T\eps_{(2)}/m,\qquad
\mathsf{T}_3=\lambda_2\,\eps_{(1)}^\T X_1M_1\Sigma M_2\betastar/m,\\
\mathsf{T}_4&=\eps_{(1)}^\T\mathsf{K}\,\eps_{(2)},\qquad \mathsf{K}=X_1M_1\Sigma M_2X_2^\T/m^2,
\end{align*}
where $\mathsf{K}$ has entries $\mathsf{K}_{tu}=x_t^\T M_1\Sigma M_2x_u/m^2$ ($t\in S_1$, $u\in S_2$).

\textbf{Step 2 ($\mathsf{T}_1$, the signal part).} By~\eqref{eq:b-2-5},
$\lambda^2\betastar^\T M_1\Sigma M_2\betastar=B/(1-o\delta)+O_2(m^{-1/2})$. Also
$\abs{\lambda_1\lambda_2-\lambda^2}\le5\lambda^2/m$ and
$\abs{\betastar^\T M_1\Sigma M_2\betastar}\le r_{\max}(2/\lambda)^2C_\beta^2$. So
$\mathsf{T}_1=B/(1-o\delta)+O_2(m^{-1/2})$.

\textbf{Step 3 ($\mathsf{T}_2$ and $\mathsf{T}_3$, linear in the noise).} Given the design,
$\mathsf{T}_2=\mathsf{c}^\T\eps_{(2)}$ with $\mathsf{c}=\lambda_1X_2M_2\Sigma M_1\betastar/m$. So
$\E[\mathsf{T}_2\mid\text{design}]=0$ and $\E[\mathsf{T}_2^2\mid\text{design}]=\sigma^2\norm{\mathsf{c}}^2$. Moreover,
by $\opnorm{\lambda_1M_1}\le1$ and (Q3),
\[
\norm{\mathsf{c}}^2\le\opnorm{\lambda_1M_1}^2\,r_{\max}^2C_\beta^2\,\opnorm{X_2M_2}^2/m^2
 \le r_{\max}^2C_\beta^2/(4\lambda_2m).
\]
So $\Lnorm{\mathsf{T}_2}{2}\le Cm^{-1/2}$. The same bound holds for $\mathsf{T}_3$.

\textbf{Step 4 ($\mathsf{T}_4$, quadratic in the noise).} Given the design,
$\mathsf{T}_4=\sum_{t\in S_1,\,u\in S_2}\mathsf{K}_{tu}\eps_t\eps_u$.

\emph{Mean.} Only the pairs with $t=u$ contribute, and $t=u$ requires $t\in S_0$. So
$\E[\mathsf{T}_4\mid\text{design}]=\sigma^2\sum_{t\in S_0}\mathsf{K}_{tt}=\sigma^2N$, with $N$ as
in~\eqref{eq:b-2-6}.

\emph{Variance.} We have
\[
\mathsf{T}_4-\sigma^2N=\sum_{t\in S_0}\mathsf{K}_{tt}(\eps_t^2-\sigma^2)+\sum_{t\ne u}\mathsf{K}_{tu}\eps_t\eps_u.
\]
The two sums are uncorrelated given the design. The first has conditional variance
$(\E\eps^4-\sigma^4)\sum_t\mathsf{K}_{tt}^2$. The second has conditional second moment
\[
\sigma^4\sum_{t\ne u}(\mathsf{K}_{tu}^2+\mathsf{K}_{tu}\mathsf{K}_{ut})\le2\sigma^4\sum_{t\ne u}\mathsf{K}_{tu}^2
\]
(with $\mathsf{K}_{ut}=0$ when it is not defined). So
$\Var(\mathsf{T}_4\mid\text{design})\le(\E\eps^4+\sigma^4)\frob{\mathsf{K}}^2$.

\emph{Norm.} By (Q3),
\[
\frob{\mathsf{K}}^2=\tr(\mathsf{K}\mathsf{K}^\T)=\frac{1}{m^2}\tr(M_1G_1M_1\Sigma M_2G_2M_2\Sigma)
 \le\frac{p}{m^2}\,\frac{r_{\max}^2}{16\lambda_1\lambda_2}\le\frac Cm.
\]
Hence $\mathsf{T}_4=\sigma^2N+O_2(m^{-1/2})$, and by~\eqref{eq:b-2-6},
$\mathsf{T}_4=\sigma^2o\delta/(1-o\delta)+O_2(m^{-1/2})$.

\textbf{Step 5 (add).} We obtain
\begin{align*}
\sigma^2+e_1^\T\Sigma e_2&=\sigma^2\Bigl[1+\frac{o\delta}{1-o\delta}\Bigr]+\frac{B}{1-o\delta}+O_2(m^{-1/2})\\
&=\frac{\sigma^2+B}{1-o\delta}+O_2(m^{-1/2})=\frac{\vsig^2}{1-o\delta}+O_2(m^{-1/2}).
\end{align*}
This is~\eqref{eq:b-2-7}.
\end{proof}

The noise part of the overlap is $\sigma^2o\delta/(1-o\delta)$ (memorised noise carried by the shared rows) and the
signal part is $B/(1-o\delta)$. Both have the same denominator, which is why only $\vsig^2=\sigma^2+B$ appears.
}{}
\IfFileExists{sections/app_b2_ridge_proof.tex}{\providecommand{\bMbar}{\overline{M}}
\providecommand{\bL}{\mathsf{L}}
\providecommand{\bH}{\mathsf{H}}
\providecommand{\bC}{\mathsf{C}}
\providecommand{\bG}{\mathsf{G}}
\providecommand{\bW}{\mathcal{W}}
\providecommand{\bc}{\mathsf{c}}
\providecommand{\bva}{\mathsf{a}}
\providecommand{\bvb}{\mathsf{b}}

\subsection{Products of two cross-influences}
\label{app:b-products}

The notation and conventions are those of Section~\ref{app:b-notation}. We refer to the items of
Lemma~\ref{lem:b-moments} as (M1) to (M5), and to the items of Lemma~\ref{lem:b-rank1} as (Q1) to (Q4). The constants of
Lemma~\ref{lem:b-moments} are $\nu_4^{\star}=\max(3,\nu_4)$, $\bar\nu_4=\nu_4+1$ and
$c_Q=r_{\max}(1+\bar\nu_4^{1/2})$, and $c_\lambda=\lambda/(\lambda+2r_{\max}\gamma)$ is the constant of
Lemma~\ref{lem:b-fixed}(c). The index $a=1,\dots,p$ numbers the coordinates.

\begin{lemma}[A conditional mean, exact]
\label{lem:b-condmean}
Let $x=\Sigma^{1/2}\zeta$ and $\eps$ be as in \textnormal{(R1)} and \textnormal{(R3)}, and let $\bva,\bvb$ be
deterministic vectors. Put $w=x\eps-(xx^{\T}-\Sigma)\bva$ and $r'=\eps-x^{\T}\bvb$. Then
\[
  \E\bigl[w\,x^{\T}r'\bigr]=(\sigma^2+\bva^{\T}\Sigma\bvb)\,\Sigma+\Sigma\bvb\bva^{\T}\Sigma
  +\Sigma^{1/2}D_{\bva\bvb}\Sigma^{1/2},
\]
where
\[
  D_{\bva\bvb}=\diag\bigl((\nu_{4,a}-3)\,(\Sigma^{1/2}\bva)_a\,(\Sigma^{1/2}\bvb)_a\bigr).
\]
Moreover $\frob{\Sigma\bvb\bva^{\T}\Sigma}\le r_{\max}^2\norm{\bva}\norm{\bvb}$ and
$\frob{\Sigma^{1/2}D_{\bva\bvb}\Sigma^{1/2}}\le(\nu_4+3)\,r_{\max}^2\norm{\bva}\norm{\bvb}$.
\end{lemma}

\begin{proof}
\textbf{Step 1.} We have $w\,x^{\T}r'=\bigl[x\eps-(xx^{\T}-\Sigma)\bva\bigr]\bigl[\eps-x^{\T}\bvb\bigr]x^{\T}$. Expanding
gives
\[
  \eps^2xx^{\T}-\eps\,(x^{\T}\bvb)\,xx^{\T}-\eps\,(xx^{\T}-\Sigma)\bva\,x^{\T}
  +(xx^{\T}-\Sigma)\bva\,(x^{\T}\bvb)\,x^{\T}.
\]

\textbf{Step 2.} Take the expectation over $\eps$ first; $\eps$ is independent of $x$. The first term gives
$\sigma^2xx^{\T}$. The second and the third vanish. The fourth is unchanged.

\textbf{Step 3.} Now $\E[\sigma^2xx^{\T}]=\sigma^2\Sigma$. Also
\[
  \E\bigl[(xx^{\T}-\Sigma)\bva\,(x^{\T}\bvb)\,x^{\T}\bigr]
  =\E\bigl[(x^{\T}\bva)(x^{\T}\bvb)\,xx^{\T}\bigr]-\Sigma\bva\bvb^{\T}\Sigma .
\]

\textbf{Step 4.} With $\bva'=\Sigma^{1/2}\bva$ and $\bvb'=\Sigma^{1/2}\bvb$ we have
\[
  (x^{\T}\bva)(x^{\T}\bvb)\,xx^{\T}=\Sigma^{1/2}\bigl[\zeta\zeta^{\T}(\bva'^{\T}\zeta)(\bvb'^{\T}\zeta)\bigr]\Sigma^{1/2}.
\]
By \textnormal{(M5)} its expectation is
\[
  (\bva^{\T}\Sigma\bvb)\,\Sigma+\Sigma\bva\bvb^{\T}\Sigma+\Sigma\bvb\bva^{\T}\Sigma
  +\Sigma^{1/2}D_{\bva\bvb}\Sigma^{1/2}.
\]

\textbf{Step 5.} Subtract $\Sigma\bva\bvb^{\T}\Sigma$ and add $\sigma^2\Sigma$. This is the formula.

\textbf{Step 6 (the norms).} First, $\frob{\Sigma\bvb\bva^{\T}\Sigma}=\norm{\Sigma\bvb}\,\norm{\Sigma\bva}$. Second,
\begin{align*}
  \frob{\Sigma^{1/2}D_{\bva\bvb}\Sigma^{1/2}}
  &\le r_{\max}\frob{D_{\bva\bvb}}
   \le r_{\max}(\nu_4+3)\Bigl(\sum_a(\bva'_a)^2(\bvb'_a)^2\Bigr)^{1/2}\\
  &\le r_{\max}(\nu_4+3)\,\norm{\bva'}\,\norm{\bvb'} .
\end{align*}
\end{proof}

\begin{proposition}[Product of two cross-influences]
\label{prop:b-product}
Assume \textnormal{(R1)} to \textnormal{(R4)}, $m\ge8$ and $p\le2\gamma m$. Let $(S_1,\lambda_1)$, $(S_2,\lambda_2)$ be an
admissible pair with overlap $o$, and let $i\neq j$ be two indices outside $S_1\cup S_2$. Let
\[
  D_1=g(z_i;\betahat_1^{+})-g(z_i;\betahat_1),\qquad D_2=g(z_j;\betahat_2^{+})-g(z_j;\betahat_2),
\]
where $\betahat_1=\betahat_{S_1}$ and $\betahat_2=\betahat_{S_2}$, where $\betahat_1^{+}$ is ridge on $S_1\cup\{j\}$ (same $m$,
penalty $\lambda_1$), and where $\betahat_2^{+}$ is ridge on $S_2\cup\{i\}$ (same $m$, penalty $\lambda_2$).
Then $\Lnorm{D_1}{2}\le Cm^{-1/2}$, $\Lnorm{D_2}{2}\le Cm^{-1/2}$, and
\begin{equation}
  \Bigl|\,m\,\E[D_1D_2]-\frac{4\vsig^4\delta}{(1-o\delta)^3}\Bigr|\le Cm^{-1/2}.
  \label{eq:b-2-8}
\end{equation}
\end{proposition}

\begin{proof}
\textbf{Notation.} Let $P=M_1$ and $Q=M_2$ be the resolvents of $S_1$ and $S_2$, and let $\bva=e_1=\betahat_1-\betastar$ and
$\bvb=e_2=\betahat_2-\betastar$. Let $\bW$ denote the data of all the rows except $i$ and $j$. Then $P,Q,\bva,\bvb$ are
functions of $\bW$. Given $\bW$, the points $z_i$ and $z_j$ are independent, and each is independent of $\bW$.

By Lemma~\ref{lem:b-crossinf}, applied to $S_1$ with the extra row $j$ and to $S_2$ with the extra row $i$,
\begin{align*}
  \betahat_1^{+}&=\betahat_1+\Delta_j, & \Delta_j&=\frac{Px_jr_j}{m(1+h_j)}, & h_j&=\frac{x_j^{\T}Px_j}{m}, & r_j&=\eps_j-x_j^{\T}\bva,\\
  \betahat_2^{+}&=\betahat_2+\Delta'_i, & \Delta'_i&=\frac{Qx_ir'_i}{m(1+h'_i)}, & h'_i&=\frac{x_i^{\T}Qx_i}{m}, & r'_i&=\eps_i-x_i^{\T}\bvb.
\end{align*}
Moreover $D_1=-2\bL_i+\bH_i$ with
\[
  \bL_i=w_i^{\T}\Delta_j,\quad \bH_i=\Delta_j^{\T}(x_ix_i^{\T}-\Sigma)\Delta_j,\quad w_i=x_i\eps_i-(x_ix_i^{\T}-\Sigma)\bva,
\]
and $D_2=-2\bL'_j+\bH'_j$ with
\[
  \bL'_j=w_j'^{\T}\Delta'_i,\quad \bH'_j=\Delta_i'^{\T}(x_jx_j^{\T}-\Sigma)\Delta'_i,\quad w'_j=x_j\eps_j-(x_jx_j^{\T}-\Sigma)\bvb.
\]
By Lemma~\ref{lem:b-apriori}, $\E\norm{\bva}^4\le C$ and $\E\norm{\bvb}^4\le C$. Put $Y=(1+\norm{\bva})(1+\norm{\bvb})$.
Then $\E Y^2\le C$ by the Cauchy--Schwarz inequality.

\textbf{Step 1 (sizes of the four pieces).} We claim that $\Lnorm{\bL_i}{2}\le Cm^{-1/2}$ and $\Lnorm{\bH_i}{2}\le C/m$,
and the same for $\bL'_j$ and $\bH'_j$.

\emph{Step 1a (second moment of $w_i$ given $\bW$).} The cross terms vanish because $\E\eps=0$, so
\[
  \E[w_iw_i^{\T}\mid\bW]=\sigma^2\Sigma+\E\bigl[(xx^{\T}-\Sigma)\bva\bva^{\T}(xx^{\T}-\Sigma)\bigr].
\]
The last expectation equals $\E[(x^{\T}\bva)^2xx^{\T}]-\Sigma\bva\bva^{\T}\Sigma$. In the Loewner order it is at most
$\E[(x^{\T}\bva)^2xx^{\T}]$. For a vector $v$, by the Cauchy--Schwarz inequality and \textnormal{(M1)},
\[
  v^{\T}\E\bigl[(x^{\T}\bva)^2xx^{\T}\bigr]v=\E\,(x^{\T}\bva)^2(x^{\T}v)^2
  \le\nu_4^{\star}\,(\bva^{\T}\Sigma\bva)(v^{\T}\Sigma v).
\]
So for every vector $v$ that is a function of $(\bW,z_j)$,
\[
  \E\bigl[(w_i^{\T}v)^2\mid\bW,z_j\bigr]\le(\sigma^2+\nu_4^{\star}\,\bva^{\T}\Sigma\bva)\,v^{\T}\Sigma v .
\]

\emph{Step 1b (size of $\Delta_j$).} We have
\[
  \Delta_j^{\T}\Sigma\Delta_j=\frac{r_j^2\,x_j^{\T}P\Sigma Px_j}{m^2(1+h_j)^2}\le\frac{r_j^2\,x_j^{\T}P\Sigma Px_j}{m^2}.
\]
Now $r_j^2=\eps_j^2-2\eps_jx_j^{\T}\bva+(x_j^{\T}\bva)^2$, and the middle term has mean zero given $(\bW,x_j)$. So
\[
  \E\bigl[r_j^2\,x_j^{\T}P\Sigma Px_j\mid\bW\bigr]
  =\sigma^2\tr(\Sigma P\Sigma P)+\E\bigl[(x_j^{\T}\bva)^2\,x_j^{\T}P\Sigma Px_j\mid\bW\bigr].
\]
Here $\tr(\Sigma P\Sigma P)\le p\,r_{\max}^2(2/\lambda)^2$. By the Cauchy--Schwarz inequality, \textnormal{(M1)} and
\textnormal{(M2)},
\[
  \E\bigl[(x^{\T}\bva)^2x^{\T}P\Sigma Px\bigr]
  \le(\nu_4^{\star})^{1/2}(\bva^{\T}\Sigma\bva)\,r_{\max}(2/\lambda)^2\,\nu_4^{1/2}\,r_{\max}\,p .
\]
Therefore $\E[\Delta_j^{\T}\Sigma\Delta_j\mid\bW]\le C(1+\norm{\bva}^2)\,p/m^2$.

\emph{Step 1c ($\bL_i$).} Use Step 1a with $v=\Delta_j$, then Step 1b:
\[
  \E[\bL_i^2\mid\bW]\le C(1+\norm{\bva}^2)\,\E\bigl[\Delta_j^{\T}\Sigma\Delta_j\mid\bW\bigr]\le C(1+\norm{\bva}^2)^2\,p/m^2 .
\]
Taking expectations, $\E\bL_i^2\le C/m$.

\emph{Step 1d ($\bH_i$).} Given $(\bW,z_j)$ we have $\bH_i=x_i^{\T}Ax_i-\tr(\Sigma A)$ with $A=\Delta_j\Delta_j^{\T}$. By
\textnormal{(M3)},
\[
  \E[\bH_i^2\mid\bW,z_j]\le\bar\nu_4\,r_{\max}^2\,\norm{\Delta_j}^4 .
\]
Next, $\norm{\Delta_j}^4\le(2/\lambda)^4r_j^4\norm{x_j}^4/m^4$, and $r_j^4\le8\eps_j^4+8(x_j^{\T}\bva)^4$. So by
\textnormal{(M1)}, \textnormal{(M2)} and the Cauchy--Schwarz inequality,
\begin{align*}
  \E\bigl[r_j^4\norm{x_j}^4\mid\bW\bigr]
  &\le8\,\E\eps^4\,\nu_4\,r_{\max}^2\,p^2
    +8\,(715\,\nu_8)^{1/2}(\bva^{\T}\Sigma\bva)^2\,\nu_8^{1/2}\,r_{\max}^2\,p^2\\
  &\le C(1+\norm{\bva}^4)\,p^2 .
\end{align*}
Hence $\E\bH_i^2\le C\,\E(1+\norm{\bva}^4)\,p^2/m^4\le C/m^2$.

\textbf{Consequences.} The bounds for $\bL'_j$ and $\bH'_j$ are the same, with $i$ and $j$ exchanged and $(\bva,P)$
replaced by $(\bvb,Q)$. Therefore $\Lnorm{D_1}{2}\le2\Lnorm{\bL_i}{2}+\Lnorm{\bH_i}{2}\le Cm^{-1/2}$, and the same holds
for $D_2$. Since $D_1D_2=4\bL_i\bL'_j-2\bL_i\bH'_j-2\bH_i\bL'_j+\bH_i\bH'_j$, we also get
\begin{equation}
\begin{split}
  \bigl|\E[D_1D_2]-4\,\E[\bL_i\bL'_j]\bigr|
  &\le2\Lnorm{\bL_i}{2}\Lnorm{\bH'_j}{2}+2\Lnorm{\bH_i}{2}\Lnorm{\bL'_j}{2}+\Lnorm{\bH_i}{2}\Lnorm{\bH'_j}{2}\\
  &\le Cm^{-3/2}.
\end{split}
\label{eq:b-3-14}
\end{equation}

\textbf{Step 2 (factorisation given $\bW$).} Put $\phi_j=r_j/(1+h_j)$, a function of $(z_j,\bW)$, and
$\phi_i=r'_i/(1+h'_i)$, a function of $(z_i,\bW)$. Then $\bL_i=w_i^{\T}Px_j\phi_j/m$ and $\bL'_j=w_j'^{\T}Qx_i\phi_i/m$.
Since $P$ is symmetric, $w_i^{\T}Px_j=x_j^{\T}Pw_i$, and
\begin{align*}
  \bL_i\bL'_j&=\frac{1}{m^2}\,(x_j^{\T}Pw_i)(x_i^{\T}Qw'_j)\,\phi_i\phi_j=\frac{1}{m^2}\tr(P\,\Omega_i\,Q\,\Omega_j),\\
  \Omega_i&:=w_ix_i^{\T}\phi_i,\qquad\Omega_j:=w'_jx_j^{\T}\phi_j .
\end{align*}
Here $\Omega_i$ is a function of $(z_i,\bW)$, $\Omega_j$ is a function of $(z_j,\bW)$, and $P,Q$ are functions of $\bW$.
Given $\bW$, the entries of $\Omega_i$ and $\Omega_j$ are integrable: they are polynomials of degree at most 4 in $x$ and 2
in $\eps$, divided by a number at least 1. Since $z_i$ and $z_j$ are independent given $\bW$, the expectation of each
product of an entry of $\Omega_i$ and an entry of $\Omega_j$ factorises. Hence
\begin{equation}
  \E[\bL_i\bL'_j\mid\bW]=\frac{1}{m^2}\tr(P\,\bar\Omega_i\,Q\,\bar\Omega_j),
  \qquad\bar\Omega_i:=\E[\Omega_i\mid\bW],\quad\bar\Omega_j:=\E[\Omega_j\mid\bW].
  \label{eq:b-3-15}
\end{equation}

\textbf{Step 3 (the conditional means).} Let $\widehat h_{S_2}=\tr(\Sigma Q)/m=\E[h'_i\mid\bW]$ and
\[
  \iota_i=\frac{1}{1+h'_i}-\frac{1}{1+\widehat h_{S_2}},\qquad\text{so that}\quad|\iota_i|\le|h'_i-\widehat h_{S_2}| .
\]
Then
\[
  \bar\Omega_i=\frac{\E[w_ix_i^{\T}r'_i\mid\bW]}{1+\widehat h_{S_2}}+\Xi_i,\qquad
  \Xi_i:=\E[w_ix_i^{\T}r'_i\,\iota_i\mid\bW].
\]
By Lemma~\ref{lem:b-condmean} ($\bva$ and $\bvb$ are functions of $\bW$, and $z_i$ is independent of $\bW$),
\begin{align*}
  \bar\Omega_i&=\bc_i\Sigma+\Psi_i,\qquad\bc_i=\frac{\sigma^2+\bva^{\T}\Sigma\bvb}{1+\widehat h_{S_2}},\\
  \Psi_i&=\frac{\Sigma\bvb\bva^{\T}\Sigma+\Sigma^{1/2}D_{\bva\bvb}\Sigma^{1/2}}{1+\widehat h_{S_2}}+\Xi_i .
\end{align*}
In the same way, with $\widehat h_{S_1}=\tr(\Sigma P)/m$ and the roles of $\bva$ and $\bvb$ exchanged in
Lemma~\ref{lem:b-condmean},
\begin{align*}
  \bar\Omega_j&=\bc_j\Sigma+\Psi_j,\qquad\bc_j=\frac{\sigma^2+\bva^{\T}\Sigma\bvb}{1+\widehat h_{S_1}},\\
  \Psi_j&=\frac{\Sigma\bva\bvb^{\T}\Sigma+\Sigma^{1/2}D_{\bva\bvb}\Sigma^{1/2}}{1+\widehat h_{S_1}}+\Xi_j .
\end{align*}

\emph{Step 3a (bound on $\Xi_i$).} For unit vectors $u,v$ we have $u^{\T}\Xi_iv=\E[(u^{\T}w_i)(x_i^{\T}v)\,r'_i\,\iota_i\mid\bW]$.
By the Cauchy--Schwarz inequality,
\[
  |u^{\T}\Xi_iv|\le\Bigl(\E\bigl[(u^{\T}w_i)^2(x_i^{\T}v)^2r_i'^2\mid\bW\bigr]\Bigr)^{1/2}
  \Bigl(\E\bigl[(h'_i-\widehat h_{S_2})^2\mid\bW\bigr]\Bigr)^{1/2}.
\]
\emph{Second factor.} By \textnormal{(M3)},
\[
  \E\bigl[(h'_i-\widehat h_{S_2})^2\mid\bW\bigr]\le\bar\nu_4\,r_{\max}^2\frob{Q}^2/m^2
  \le\bar\nu_4\,r_{\max}^2(2/\lambda)^2\,p/m^2 .
\]
\emph{First factor.} Write $\xi=u^{\T}x_i$, $\xi'=x_i^{\T}v$, $A_{\bva}=x_i^{\T}\bva$, $A_{\bvb}=x_i^{\T}\bvb$ and
$c_{\bva}=u^{\T}\Sigma\bva$. Then $u^{\T}w_i=\xi\eps_i-(\xi A_{\bva}-c_{\bva})$ and $r'_i=\eps_i-A_{\bvb}$, so
\[
  (u^{\T}w_i)\,r'_i=\xi\eps_i^2-\xi A_{\bvb}\eps_i-(\xi A_{\bva}-c_{\bva})\eps_i+(\xi A_{\bva}-c_{\bva})A_{\bvb} .
\]
Hence
\[
  (u^{\T}w_i)^2\xi'^2r_i'^2\le4\,\xi'^2\bigl[\xi^2\eps_i^4+\xi^2A_{\bvb}^2\eps_i^2+(\xi A_{\bva}-c_{\bva})^2\eps_i^2
  +(\xi A_{\bva}-c_{\bva})^2A_{\bvb}^2\bigr].
\]
Take expectations given $\bW$. Here $\eps_i$ is independent of $x_i$, $u^{\T}\Sigma u\le r_{\max}$,
$v^{\T}\Sigma v\le r_{\max}$ and $c_{\bva}^2\le r_{\max}\,\bva^{\T}\Sigma\bva$. By H\"older's inequality and
\textnormal{(M1)}:
\begin{itemize}[leftmargin=*]
\item $\E[\xi'^2\xi^2]\,\E\eps^4\le\nu_4^{\star}\,r_{\max}^2\,\E\eps^4$;
\item $\sigma^2\E[\xi'^2\xi^2A_{\bvb}^2]\le\sigma^2(\E\xi'^8)^{1/4}(\E\xi^8)^{1/4}(\E A_{\bvb}^4)^{1/2}
  \le C\,\bvb^{\T}\Sigma\bvb$;
\item $\sigma^2\E[\xi'^2(\xi A_{\bva}-c_{\bva})^2]\le2\sigma^2\E[\xi'^2\xi^2A_{\bva}^2]+2\sigma^2c_{\bva}^2\,\E\xi'^2
  \le C\,\bva^{\T}\Sigma\bva$;
\item $\begin{aligned}[t]
  \E[\xi'^2(\xi A_{\bva}-c_{\bva})^2A_{\bvb}^2]
  &\le2\,(\E\xi'^8\,\E\xi^8\,\E A_{\bva}^8\,\E A_{\bvb}^8)^{1/4}+2c_{\bva}^2(\E\xi'^4\,\E A_{\bvb}^4)^{1/2}\\
  &\le C\,(\bva^{\T}\Sigma\bva)(\bvb^{\T}\Sigma\bvb).
  \end{aligned}$
\end{itemize}
So
\[
  \E\bigl[(u^{\T}w_i)^2(x_i^{\T}v)^2r_i'^2\mid\bW\bigr]\le C(1+\norm{\bva}^2)(1+\norm{\bvb}^2)\le CY^2 .
\]
This is the second place in this proof where the eighth moments of the design are used (the first is Step 1d).

Therefore $\opnorm{\Xi_i}\le CY\,p^{1/2}/m$, and $\frob{\Xi_i}\le p^{1/2}\opnorm{\Xi_i}\le CY\,p/m\le CY$. The same holds
for $\Xi_j$.

\emph{Step 3b (bounds on $\Psi$ and $\bc$).} By Lemma~\ref{lem:b-condmean}, by Step 3a, and since $1+\widehat h_{S_1}$ and
$1+\widehat h_{S_2}$ are at least 1, we have $\frob{\Psi_i}\le CY$ and $\frob{\Psi_j}\le CY$. Also $|\bc_i|$ and $|\bc_j|$
are at most $\sigma^2+r_{\max}\norm{\bva}\norm{\bvb}\le CY$.

\textbf{Step 4 (the main term).} Insert $\bar\Omega_i=\bc_i\Sigma+\Psi_i$ and $\bar\Omega_j=\bc_j\Sigma+\Psi_j$ in
\eqref{eq:b-3-15}:
\begin{align*}
  \tr(P\bar\Omega_iQ\bar\Omega_j)={}&\bc_i\bc_j\tr(P\Sigma Q\Sigma)+\bc_i\tr(P\Sigma Q\Psi_j)\\
  &+\bc_j\tr(P\Psi_iQ\Sigma)+\tr(P\Psi_iQ\Psi_j).
\end{align*}
First, $|\tr(P\Sigma Q\Psi_j)|\le\frob{P\Sigma Q}\frob{\Psi_j}\le p^{1/2}r_{\max}(2/\lambda)^2\,CY$. The same bound holds for
$\tr(P\Psi_iQ\Sigma)=\tr(Q\Sigma P\Psi_i)$. Second,
$|\tr(P\Psi_iQ\Psi_j)|\le\frob{P\Psi_iQ}\frob{\Psi_j}\le(2/\lambda)^2CY^2$. So
\[
  \bigl|\tr(P\bar\Omega_iQ\bar\Omega_j)-\bc_i\bc_j\tr(P\Sigma Q\Sigma)\bigr|\le C\,p^{1/2}\,Y^2 .
\]
The corrections are of order $p^{1/2}$, while the main term is of order $p$. Take expectations in \eqref{eq:b-3-15}, with
$\E Y^2\le C$ and $p\le2\gamma m$:
\begin{equation}
  \Bigl|\E[\bL_i\bL'_j]-\frac{1}{m^2}\,\E\bigl[\bc_i\bc_j\tr(P\Sigma Q\Sigma)\bigr]\Bigr|\le Cm^{-3/2}.
  \label{eq:b-3-16}
\end{equation}

\textbf{Step 5 (limits of the three factors).} Put
\[
  \hat X=\sigma^2+\bva^{\T}\Sigma\bvb,\qquad
  \hat T=\frac{\tr(P\Sigma Q\Sigma)}{m\,(1+\widehat h_{S_1})(1+\widehat h_{S_2})} .
\]
Then $\bc_i\bc_j\tr(P\Sigma Q\Sigma)/m=\hat X^2\hat T$. Let $\bar X=\vsig^2/(1-o\delta)$ and
$\bar T=\delta/(1-o\delta)$. Both are at most $C$.

\emph{Step 5a.} By Proposition~\ref{prop:b-resid} for the pair $(S_1,S_2)$, $\Lnorm{\hat X-\bar X}{2}\le Cm^{-1/2}$. Also
$\Lnorm{\hat X}{2}\le\sigma^2+r_{\max}\bigl(\E\norm{\bva}^2\norm{\bvb}^2\bigr)^{1/2}\le C$.

\emph{Step 5b.} For every realisation,
$|\hat T|\le|\tr(P\Sigma Q\Sigma)|/m\le p\,r_{\max}^2(2/\lambda)^2/m\le C$. Put
\[
  \widehat\varphi=\frac{1}{(1+\widehat h_{S_1})(1+\widehat h_{S_2})},\qquad\bar\varphi=\frac{1}{(1+\hlev)^2} .
\]
Then
\[
  \hat T-\bar T=\Bigl[\frac{\tr(P\Sigma Q\Sigma)}{m}-(1+\hlev)^2\bar T\Bigr]\widehat\varphi
  +(1+\hlev)^2\bar T\,(\widehat\varphi-\bar\varphi).
\]
By \eqref{eq:b-2-4},
$\Lnorm{\tr(\Sigma P\Sigma Q)/m-(1+\hlev)^2\bar T}{2}\le Cm^{-1/2}$ (and $\tr(P\Sigma Q\Sigma)=\tr(\Sigma P\Sigma Q)$). By
Proposition~\ref{prop:b-one}(c) and \textnormal{(Q4)},
\[
  \Lnorm{\widehat\varphi-\bar\varphi}{2}\le\Lnorm{\widehat h_{S_1}-\hlev}{2}+\Lnorm{\widehat h_{S_2}-\hlev}{2}\le Cm^{-1/2},
\]
and $0<\widehat\varphi\le1$. So $\Lnorm{\hat T-\bar T}{2}\le Cm^{-1/2}$.

\emph{Step 5c.} We have $\hat X^2\hat T-\bar X^2\bar T=(\hat X-\bar X)(\hat X+\bar X)\hat T+\bar X^2(\hat T-\bar T)$. So
\[
  \E\bigl|\hat X^2\hat T-\bar X^2\bar T\bigr|
  \le C\,\Lnorm{\hat X-\bar X}{2}\Lnorm{\hat X+\bar X}{2}+\bar X^2\Lnorm{\hat T-\bar T}{2}\le Cm^{-1/2}.
\]

\textbf{Step 6 (assembly).} By \eqref{eq:b-3-14}, \eqref{eq:b-3-16} and Step 5c,
\begin{align*}
  m\,\E[D_1D_2]&=4m\,\E[\bL_i\bL'_j]+O(m^{-1/2})=4\,\E[\hat X^2\hat T]+O(m^{-1/2})\\
  &=4\bar X^2\bar T+O(m^{-1/2}),
\end{align*}
and $4\bar X^2\bar T=4\vsig^4\delta/(1-o\delta)^3$. This is \eqref{eq:b-2-8}.
\end{proof}

The three factors can be read as follows. The factor $[\vsig^2/(1-o\delta)]^2$ is the square of the covariance of the
residuals of the two fits at a fresh point; each cross-influence carries one residual of each fit. The factor
$\delta/(1-o\delta)$ is the normalised two-resolvent trace, that is, the alignment of the two influence directions.

\subsubsection*{The refined product}

\begin{proposition}[Refined product of two cross-influences]
\label{prop:b-product-refined}
Assume \textnormal{(R1)} to \textnormal{(R4)}, $m\ge8$ and $p\le2\gamma m$, and take the notation of
Proposition~\ref{prop:b-product}. Let
\[
  E_{\bar u}=\bar u\bar u^{\T}+\diag\bigl((\nu_{4,a}-3)\,\bar u_a^2\bigr),
\]
a symmetric $p\times p$ matrix with $\trnorm{E_{\bar u}}\le(\nu_4+4)B$. For $o\in[0,1]$ and $q_o=1-o\delta$ let
\begin{equation}
  \crefined(o)=\frac{4\vsig^4\delta}{q_o^3}+\frac{8\vsig^2}{m\,q_o^2}\tr\bigl(E_{\bar u}J^2\bigr)
  +\frac{4}{m}\tr\bigl(JE_{\bar u}JE_{\bar u}\bigr),
  \label{eq:b-cref}
\end{equation}
and let $t_\Sigma=\tr\Sigma$ (so $t_\Sigma\le r_{\max}p\le2\gamma r_{\max}m$). Then
\begin{equation}
  \bigl|\,m\,\E[D_1D_2]-\crefined(o)\bigr|\le C\,(1+t_\Sigma)\,m^{-3/2}.
  \label{eq:b-2-13}
\end{equation}
\end{proposition}

\begin{remark}[Comments on Proposition~\ref{prop:b-product-refined}]
\label{rem:b-comments}
We write $\bC:=\vsig^2I+E_{\bar u}$, which is $\Cov(\zeta\bar r)$ for the limiting residual $\bar r$ of
Section~\ref{app:b-notation}.
\begin{enumerate}[label=(\roman*),leftmargin=*]
\item We have
\[
  \crefined(o)-\frac{4\vsig^4\delta}{(1-o\delta)^3}
  =\frac{8\vsig^2}{m\,q_o^2}\tr(E_{\bar u}J^2)+\frac4m\tr(JE_{\bar u}JE_{\bar u}),
\]
and this is at most $C\vsig^4/m$ in absolute value. Since also $1+t_\Sigma\le Cm$, \eqref{eq:b-2-13} implies
\eqref{eq:b-2-8}. In the proportional regime the two statements have the same accuracy.
\item The gain is in the regime where $t_\Sigma$ stays bounded ($p$ fixed, or a covariance of bounded trace). There the
three terms of $\crefined(o)$ are at most of order $1/m$, and in general of the same order. The error bound of
\eqref{eq:b-2-13} is then of order $m^{-3/2}$. When $\dftwo$ is bounded, the error bound of \eqref{eq:b-2-8}, of order
$m^{-1/2}$, is larger than the quantity $m\,\E[D_1D_2]$ itself. The second and third terms of $\crefined(o)$ depend on the
fourth moments of the design, through $E_{\bar u}$.
\item Lower bounds turn \eqref{eq:b-2-13} into a relative error. If $\nu_{4,a}\ge3$ for every $a$ (no coordinate
lighter-tailed than a Gaussian), then $E_{\bar u}$ is positive semi-definite and
$\crefined(o)\ge4\vsig^4\delta/q_o^3\ge4\vsig^4\dftwo/m$. For $o=0$ and any fourth moments,
$\crefined(0)=(4/m)\tr((J\bC)^2)$ with $\bC\succeq\sigma^2I$, so $\crefined(0)\ge4\sigma^4\dftwo/m$. For every $o\in[0,1]$
and any fourth moments,
\[
  \crefined(o)\ge\frac{4\,\dftwo}{m\,q_o^2}\Bigl[\sigma^4-\frac{2(\nu_4+4)^2B^2}{m}\Bigr],
\]
so $\crefined(o)\ge2\sigma^4\dftwo/m$ as soon as $\sigma>0$ and $m\ge4(\nu_4+4)^2B^2/\sigma^4$. In each case the relative
error of $\crefined(o)$ is at most $C(1+t_\Sigma)/(m^{1/2}\dftwo)$, divided by $\vsig^4$ or by $\sigma^4$.
\item For a bias carried by one coordinate, $\bar u=u_1\mathbf{1}_1$ with $u_1^2=B$, where $\mathbf{1}_1$ is the first basis
vector. Then $E_{\bar u}=(\nu_{4,1}-2)\,B\,\mathbf{1}_1\mathbf{1}_1^{\T}$, and the two extra terms are
\[
  \frac{8\vsig^2}{m\,q_o^2}(\nu_{4,1}-2)\,B\,(J^2)_{11}+\frac4m(\nu_{4,1}-2)^2B^2(J_{11})^2 .
\]
They grow like $(\nu_4-2)\,\vsig^2B+(\nu_4-2)^2B^2$. For bounded $t_\Sigma$ this is, to leading order in $1/m$, the size of the excess of the cross term over
$4\vsig^4\delta/(1-o\delta)^3$ for heavy-tailed designs with a localised bias. At small $m$ the excess can be much larger.
\end{enumerate}
\end{remark}

\begin{proof}\textbf{of Proposition~\ref{prop:b-product-refined}.}
The proof is the proof of Proposition~\ref{prop:b-product} with two changes. First, the dependence of every bound on
$t_\Sigma=\tr\Sigma$ is kept; the proof of Proposition~\ref{prop:b-product} replaced it by
$t_\Sigma\le r_{\max}p\le2\gamma r_{\max}m$. Second, the matrices $\Psi$ are kept instead of being bounded. The notation is
that of the proof of Proposition~\ref{prop:b-product}.

\textbf{Step R0 (three sharper elementary bounds).}

\emph{(i) Leverage.} Let $x$ be a row that is independent of a symmetric matrix $Q$ with $\opnorm{Q}\le2/\lambda$. By
\textnormal{(M3)},
\[
  \Var(x^{\T}Qx/m\mid Q)\le\bar\nu_4\,\frob{\Sigma^{1/2}Q\Sigma^{1/2}}^2/m^2 .
\]
Moreover $\frob{\Sigma^{1/2}Q\Sigma^{1/2}}^2=\tr(\Sigma Q\Sigma Q)\le\opnorm{Q\Sigma Q}\tr\Sigma\le r_{\max}(2/\lambda)^2t_\Sigma$.
So the conditional standard deviation of a leverage is at most $C\,t_\Sigma^{1/2}/m$.

\emph{(ii) Norm of a row.} By \textnormal{(M2)}, $\E\norm{x}^4\le\nu_4^{\star}t_\Sigma^2$ and
$\E\norm{x}^8\le715\,\nu_8\,t_\Sigma^4$.

\emph{(iii) Distance of a fit to its limiting bias.} For an admissible set $S$ let $d=\Sigma^{1/2}e_S+\bar u$. Its
coordinates are the $d_a$ of the proof of Proposition~\ref{prop:b-kurt}, where $\E d_a^4\le C\,\Sigma_{aa}^2/m^2$ by
\eqref{eq:b-sharp}. By Minkowski's inequality,
\[
  \Lnorm{\norm{d}^2}{2}\le\sum_a\Lnorm{d_a^2}{2}=\sum_a(\E d_a^4)^{1/2}\le C\,t_\Sigma/m .
\]
So $\E\norm{d}^4\le C\,(t_\Sigma/m)^2$.

\textbf{Step R1 (the second-order terms).} Redo Step 1 of the proof of Proposition~\ref{prop:b-product} with (ii).

In Step 1b we have $\tr(\Sigma P\Sigma P)\le r_{\max}(2/\lambda)^2t_\Sigma$ and
\[
  \E\bigl[(x^{\T}\bva)^2x^{\T}P\Sigma Px\bigr]
  \le(\nu_4^{\star})^{1/2}(\bva^{\T}\Sigma\bva)\,r_{\max}(2/\lambda)^2(\E\norm{x}^4)^{1/2}\le C\norm{\bva}^2t_\Sigma .
\]
So $\E[\Delta_j^{\T}\Sigma\Delta_j\mid\bW]\le C(1+\norm{\bva}^2)\,t_\Sigma/m^2$.

In Step 1c this gives $\E\bL_i^2\le C\,t_\Sigma/m^2$.

In Step 1d,
\begin{align*}
  \E\bigl[r_j^4\norm{x_j}^4\mid\bW\bigr]
  &\le8\,\E\eps^4\,\E\norm{x}^4+8\,\bigl(\E(x^{\T}\bva)^8\bigr)^{1/2}\bigl(\E\norm{x}^8\bigr)^{1/2}\\
  &\le C(1+\norm{\bva}^4)\,t_\Sigma^2,
\end{align*}
so $\E\bH_i^2\le C\,t_\Sigma^2/m^4$.

The same holds for $\bL'_j$ and $\bH'_j$. As in \eqref{eq:b-3-14},
\begin{equation}
  m\,\bigl|\E[D_1D_2]-4\,\E[\bL_i\bL'_j]\bigr|
  \le Cm\Bigl[\frac{t_\Sigma^{1/2}}{m}\,\frac{t_\Sigma}{m^2}+\frac{t_\Sigma^2}{m^4}\Bigr]\le C(1+t_\Sigma)\,m^{-3/2}.
  \label{eq:b-R-1}
\end{equation}
For the last step, $t_\Sigma^{3/2}/m^2=t_\Sigma\,(t_\Sigma/m)^{1/2}m^{-3/2}$, and $t_\Sigma/m\le2\gamma r_{\max}$.

\textbf{Step R2 (the leverage correction $\Xi$).} By Step 3a and (i), $\opnorm{\Xi_i}\le CY\,t_\Sigma^{1/2}/m$.

\emph{Trace norm.} The matrix $\Xi_i$ is the conditional mean of the rank-one matrices $w_ix_i^{\T}r'_i\iota_i$. By the
convexity of the trace norm and the Cauchy--Schwarz inequality,
\begin{align*}
  \trnorm{\Xi_i}&\le\E\bigl[\norm{w_i}\,\norm{x_i}\,|r'_i|\,|\iota_i|\mid\bW\bigr]\\
  &\le\Bigl(\E\bigl[\norm{w_i}^2\norm{x_i}^2r_i'^2\mid\bW\bigr]\Bigr)^{1/2}\bigl(\E[\iota_i^2\mid\bW]\bigr)^{1/2}.
\end{align*}
Write $r_i=\eps_i-x_i^{\T}\bva$. Then $w_i=x_ir_i+\Sigma\bva$, so
$\norm{w_i}^2\le2\norm{x_i}^2r_i^2+2r_{\max}^2\norm{\bva}^2$. With $A_{\bva}=x_i^{\T}\bva$ and $A_{\bvb}=x_i^{\T}\bvb$ we
have $r_ir'_i=\eps_i^2-\eps_i(A_{\bva}+A_{\bvb})+A_{\bva}A_{\bvb}$, so
\[
  (r_ir'_i)^2\le3\bigl[\eps_i^4+\eps_i^2(A_{\bva}+A_{\bvb})^2+A_{\bva}^2A_{\bvb}^2\bigr].
\]
By H\"older's inequality, \textnormal{(M1)} and (ii),
\begin{align*}
  \E\bigl[\norm{x_i}^4r_i^2r_i'^2\mid\bW\bigr]
  &\le3\Bigl[\E\eps^4\,\E\norm{x}^4+\sigma^2(\E\norm{x}^8)^{1/2}\bigl(\E(A_{\bva}+A_{\bvb})^4\bigr)^{1/2}\\
  &\qquad\quad+(\E\norm{x}^8)^{1/2}(\E A_{\bva}^8)^{1/4}(\E A_{\bvb}^8)^{1/4}\Bigr]\le C\,t_\Sigma^2\,Y^2 .
\end{align*}
Also
\[
  \E\bigl[\norm{x_i}^2r_i'^2\mid\bW\bigr]\le\sigma^2t_\Sigma+(\E\norm{x}^4)^{1/2}(\E A_{\bvb}^4)^{1/2}
  \le C\,t_\Sigma(1+\norm{\bvb}^2).
\]
So $\E[\norm{w_i}^2\norm{x_i}^2r_i'^2\mid\bW]\le C(1+t_\Sigma)^2Y^2$, and with (i),
\[
  \trnorm{\Xi_i}\le C(1+t_\Sigma)\,Y\,t_\Sigma^{1/2}/m .
\]
The same holds for $\Xi_j$.

\emph{The explicit parts.} Let $\Psi^0_i=\Psi_i-\Xi_i$ and $\Psi^0_j=\Psi_j-\Xi_j$. We argue as in
Lemma~\ref{lem:b-condmean}, but with trace norms:
$\trnorm{\Sigma\bvb\bva^{\T}\Sigma}=\norm{\Sigma\bvb}\,\norm{\Sigma\bva}$ and
\[
  \trnorm{\Sigma^{1/2}D_{\bva\bvb}\Sigma^{1/2}}\le r_{\max}\sum_a|\nu_{4,a}-3|\,|\bva'_a\bvb'_a|
  \le r_{\max}(\nu_4+3)\,\norm{\bva'}\,\norm{\bvb'} .
\]
So $\trnorm{\Psi^0_i}$ and $\trnorm{\Psi^0_j}$ are at most $C\norm{\bva}\norm{\bvb}\le CY$.

\emph{The terms with $\Xi$.} The terms of $\tr(P\bar\Omega_iQ\bar\Omega_j)$ that contain $\Xi_i$ or $\Xi_j$ are bounded with
$|\tr(AB)|\le\trnorm{A}\opnorm{B}$:
\begin{itemize}[leftmargin=*]
\item $|\bc_i\tr(P\Sigma Q\Xi_j)|\le CY\,\trnorm{P\Sigma Q}\opnorm{\Xi_j}\le CY\,(2/\lambda)^2t_\Sigma\,CY\,t_\Sigma^{1/2}/m$,
and the same for $\bc_j\tr(P\Xi_iQ\Sigma)$;
\item $\begin{aligned}[t]
  |\tr(P\Xi_iQ\Psi^0_j)|+|\tr(P\Psi^0_iQ\Xi_j)|
  &\le(2/\lambda)^2\bigl[\opnorm{\Xi_i}\trnorm{\Psi^0_j}+\trnorm{\Psi^0_i}\opnorm{\Xi_j}\bigr]\\
  &\le CY^2\,t_\Sigma^{1/2}/m;
  \end{aligned}$
\item $|\tr(P\Xi_iQ\Xi_j)|\le(2/\lambda)^2\opnorm{\Xi_i}\trnorm{\Xi_j}\le CY^2(1+t_\Sigma)\,t_\Sigma/m^2$.
\end{itemize}
Let $\bar\Omega^0_i=\bc_i\Sigma+\Psi^0_i$ and $\bar\Omega^0_j=\bc_j\Sigma+\Psi^0_j$. Take expectations ($\E Y^2\le C$)
and multiply by $4/m$:
\begin{equation}
\begin{split}
  \frac4m\,\E\bigl|\tr(P\bar\Omega_iQ\bar\Omega_j)-\tr(P\bar\Omega^0_iQ\bar\Omega^0_j)\bigr|
  &\le C\bigl[t_\Sigma^{3/2}+t_\Sigma^{1/2}+(1+t_\Sigma)\,t_\Sigma/m\bigr]/m^2\\
  &\le C(1+t_\Sigma)\,m^{-3/2}.
\end{split}
\label{eq:b-R-2}
\end{equation}

\textbf{Step R3 (the main term).} Redo Step 5 keeping $t_\Sigma$. For every realisation
$|\hat T|\le(2/\lambda)^2r_{\max}t_\Sigma/m$. By \eqref{eq:b-2-3} with $\Theta=\Sigma/m$, whose trace norm is $t_\Sigma/m$,
\[
  \Lnorm{\tr(\Sigma P\Sigma Q)/m-(1+\hlev)^2\bar T}{2}\le C\,(t_\Sigma/m)\,m^{-1/2}.
\]
By \eqref{eq:b-3-4} with $\Theta=\Sigma/m$,
\[
  \Lnorm{\widehat h_{S_1}-\hlev}{2}+\Lnorm{\widehat h_{S_2}-\hlev}{2}\le C\,(t_\Sigma/m)\,m^{-1/2}.
\]
And $(1+\hlev)^2\bar T=(1+\hlev)^2\delta/q_o\le C\,t_\Sigma/m$, because $\dftwo\le\tr\Sigma/\mu\le t_\Sigma/\lambda$ (use
$e^2/(e+\mu)^2\le e/\mu$). So, by the decomposition of Step 5b, $\Lnorm{\hat T-\bar T}{2}\le C\,t_\Sigma m^{-3/2}$, and as
in Step 5c
\begin{equation}
\begin{split}
  \bigl|4\,\E[\hat X^2\hat T]-4\bar X^2\bar T\bigr|
  &\le C\,\Lnorm{\hat X-\bar X}{2}\Lnorm{\hat X+\bar X}{2}\sup|\hat T|+4\bar X^2\Lnorm{\hat T-\bar T}{2}\\
  &\le C\,t_\Sigma\,m^{-3/2}.
\end{split}
\label{eq:b-R-3}
\end{equation}
Recall that $(4/m)\,\E[\bc_i\bc_j\tr(P\Sigma Q\Sigma)]=4\,\E[\hat X^2\hat T]$ and that
$4\bar X^2\bar T=4\vsig^4\delta/q_o^3$.

\textbf{Step R4 (inside $\Psi^0$, replace $\bva$ and $\bvb$ by the limiting bias).} Let $d_{\bva}=\Sigma^{1/2}\bva+\bar u$
and $d_{\bvb}=\Sigma^{1/2}\bvb+\bar u$. By (iii) of Step R0, $\E\norm{d_{\bva}}^4$ and $\E\norm{d_{\bvb}}^4$ are at most
$C\,(t_\Sigma/m)^2$. Write $\bva'=\Sigma^{1/2}\bva=-\bar u+d_{\bva}$ and $\bvb'=\Sigma^{1/2}\bvb=-\bar u+d_{\bvb}$.

\emph{Rank-one part.} We have $\Sigma\bva\bvb^{\T}\Sigma=\Sigma^{1/2}\bva'\bvb'^{\T}\Sigma^{1/2}$, and
\[
  \bva'\bvb'^{\T}-\bar u\bar u^{\T}=-\bar u\,d_{\bvb}^{\T}-d_{\bva}\bar u^{\T}+d_{\bva}d_{\bvb}^{\T},
\]
whose trace norm is at most $B^{1/2}(\norm{d_{\bva}}+\norm{d_{\bvb}})+\norm{d_{\bva}}\norm{d_{\bvb}}$. The same holds for
$\bvb'\bva'^{\T}-\bar u\bar u^{\T}$.

\emph{Kurtosis part.} Let $\bar D=\diag((\nu_{4,a}-3)\bar u_a^2)$. The matrix $D_{\bva\bvb}-\bar D$ is diagonal with entries
\[
  (\nu_{4,a}-3)\bigl(-\bar u_a\,d_{\bvb,a}-d_{\bva,a}\,\bar u_a+d_{\bva,a}\,d_{\bvb,a}\bigr).
\]
By the Cauchy--Schwarz inequality, the sum of their absolute values is at most
$(\nu_4+3)\bigl[B^{1/2}(\norm{d_{\bva}}+\norm{d_{\bvb}})+\norm{d_{\bva}}\norm{d_{\bvb}}\bigr]$.

\emph{Replacement.} Let $\bar\Psi=\Sigma^{1/2}E_{\bar u}\Sigma^{1/2}=\Sigma^{1/2}(\bar u\bar u^{\T}+\bar D)\Sigma^{1/2}$.
It is deterministic and symmetric, and $\trnorm{\bar\Psi}\le r_{\max}(\nu_4+4)B\le C$. Let
\[
  \Psi^{00}_j=\Sigma\bva\bvb^{\T}\Sigma+\Sigma^{1/2}D_{\bva\bvb}\Sigma^{1/2},\qquad
  \Psi^{00}_i=\Sigma\bvb\bva^{\T}\Sigma+\Sigma^{1/2}D_{\bva\bvb}\Sigma^{1/2},
\]
so that $\Psi^0_j=\Psi^{00}_j/(1+\widehat h_{S_1})$ and $\Psi^0_i=\Psi^{00}_i/(1+\widehat h_{S_2})$. By the two bounds above,
$\trnorm{\Psi^{00}_i-\bar\Psi}\le CZ$ and $\trnorm{\Psi^{00}_j-\bar\Psi}\le CZ$, where
\[
  Z:=\norm{d_{\bva}}+\norm{d_{\bvb}}+\norm{d_{\bva}}\norm{d_{\bvb}},\qquad\E Z^2\le C\,t_\Sigma/m .
\]
Recall that $\widehat\varphi=1/((1+\widehat h_{S_1})(1+\widehat h_{S_2}))$, $\bc_i=\hat X/(1+\widehat h_{S_2})$ and
$\bc_j=\hat X/(1+\widehat h_{S_1})$. Hence
\begin{align*}
  \bc_i\tr(P\Sigma Q\Psi^0_j)&=\hat X\,\widehat\varphi\,\tr(P\Sigma Q\Psi^{00}_j),\\
  \bc_j\tr(P\Psi^0_iQ\Sigma)&=\hat X\,\widehat\varphi\,\tr(P\Psi^{00}_iQ\Sigma),\\
  \tr(P\Psi^0_iQ\Psi^0_j)&=\widehat\varphi\,\tr(P\Psi^{00}_iQ\Psi^{00}_j).
\end{align*}
Now replace $\Psi^{00}$ by $\bar\Psi$ in the three terms. We have $|\hat X|\le CY$, $0<\widehat\varphi\le1$,
$\opnorm{P\Sigma Q}\le C$, $\opnorm{\Psi^{00}_j}\le CY$ and $\opnorm{\bar\Psi}\le C$. So
$|\hat X\widehat\varphi\tr(P\Sigma Q(\Psi^{00}_j-\bar\Psi))|\le CYZ$, the same holds for the second term, and
\begin{align*}
  &\bigl|\widehat\varphi\bigl[\tr(P\Psi^{00}_iQ\Psi^{00}_j)-\tr(P\bar\Psi Q\bar\Psi)\bigr]\bigr|\\
  &\qquad\le(2/\lambda)^2\bigl[\trnorm{\Psi^{00}_i-\bar\Psi}\opnorm{\Psi^{00}_j}+\opnorm{\bar\Psi}\trnorm{\Psi^{00}_j-\bar\Psi}\bigr]
  \le CYZ .
\end{align*}
By the Cauchy--Schwarz inequality, $\E[YZ]\le\Lnorm{Y}{2}\Lnorm{Z}{2}\le C\,(t_\Sigma/m)^{1/2}$. Put
\[
  \bG_1=\tr(P\Sigma Q\bar\Psi),\qquad\bG_2=\tr(P\bar\Psi Q\Sigma),\qquad\bG_3=\tr(P\bar\Psi Q\bar\Psi).
\]
Then
\begin{equation}
\begin{split}
  \frac4m\,\E\bigl|\,&\bc_i\tr(P\Sigma Q\Psi^0_j)+\bc_j\tr(P\Psi^0_iQ\Sigma)+\tr(P\Psi^0_iQ\Psi^0_j)\\
  &-\hat X\widehat\varphi\,(\bG_1+\bG_2)-\widehat\varphi\,\bG_3\bigr|\le C\,t_\Sigma^{1/2}m^{-3/2}.
\end{split}
\label{eq:b-R-4}
\end{equation}

\textbf{Step R5 (deterministic equivalents of $\bG_1,\bG_2,\bG_3$).} The matrix $\bar\Psi$ is deterministic, with trace
norm at most $C$.

First, $\bG_1=\tr(\bar\Psi M_1\Sigma M_2)$. By \eqref{eq:b-2-3} with $\Theta=\bar\Psi$,
$\Lnorm{\bG_1-\bar g}{2}\le Cm^{-1/2}$, where $\bar g:=\tr(\bar\Psi\bMbar\Sigma\bMbar)/q_o$.

Second, $\bG_2=\tr(\bar\Psi M_2\Sigma M_1)$. The pair taken in the other order is admissible with the same overlap. So, by
\eqref{eq:b-2-3} again, $\Lnorm{\bG_2-\bar g}{2}\le Cm^{-1/2}$.

Third, $\bG_3=\tr(\bar\Psi M_1\bar\Psi M_2)$. By Proposition~\ref{prop:b-two}(a) with $\Theta=\Upsilon=\bar\Psi$,
\[
  \Lnorm{\bG_3-\tr(\bar\Psi\bMbar\bar\Psi\bMbar)
  -\Bigl[\frac{o\,t_{\bar\Psi}}{(1+\hlev)^2q_o}\Bigr]\tr(\bar\Psi\bMbar\Sigma\bMbar)}{2}\le Cm^{-1/2},
\]
where $t_{\bar\Psi}=(1/m)\tr(\Sigma\bMbar\bar\Psi\bMbar)$. Since $|t_{\bar\Psi}|\le C/m$, the term with the bracket is at
most $C/m$. Hence $\Lnorm{\bG_3-\bar g_3}{2}\le Cm^{-1/2}$ with $\bar g_3:=\tr(\bar\Psi\bMbar\bar\Psi\bMbar)$.

For every realisation $|\bG_1|,|\bG_2|,|\bG_3|\le C$. Also $\Lnorm{\hat X-\bar X}{2}\le Cm^{-1/2}$ (Step 5a) and
$\Lnorm{\widehat\varphi-\bar\varphi}{2}\le Cm^{-1/2}$ (Step 5b). Now
\[
  \hat X\widehat\varphi\,\bG_1-\bar X\bar\varphi\,\bar g
  =(\hat X-\bar X)\,\widehat\varphi\,\bG_1+\bar X(\widehat\varphi-\bar\varphi)\,\bG_1+\bar X\bar\varphi\,(\bG_1-\bar g),
\]
so $\E|\hat X\widehat\varphi\bG_1-\bar X\bar\varphi\bar g|\le Cm^{-1/2}$. The same holds for $\bG_2$. Finally
$\widehat\varphi\bG_3-\bar\varphi\bar g_3=(\widehat\varphi-\bar\varphi)\bG_3+\bar\varphi(\bG_3-\bar g_3)$, so
$\E|\widehat\varphi\bG_3-\bar\varphi\bar g_3|\le Cm^{-1/2}$. Hence
\begin{equation}
  \frac4m\,\Bigl|\E\bigl[\hat X\widehat\varphi\,(\bG_1+\bG_2)+\widehat\varphi\,\bG_3\bigr]
  -\bigl(2\bar X\bar\varphi\,\bar g+\bar\varphi\,\bar g_3\bigr)\Bigr|\le Cm^{-3/2}.
  \label{eq:b-R-5}
\end{equation}

\textbf{Step R6 (assembly and identification).} The expansion of Step 4, applied to $\bar\Omega^0_i$ and $\bar\Omega^0_j$,
has the main term $\bc_i\bc_j\tr(P\Sigma Q\Sigma)$ and the three terms of \eqref{eq:b-R-4}. By \eqref{eq:b-3-15},
\eqref{eq:b-R-1}, \eqref{eq:b-R-2}, \eqref{eq:b-R-3}, \eqref{eq:b-R-4} and \eqref{eq:b-R-5},
\[
  m\,\E[D_1D_2]=4\bar X^2\bar T+\frac4m\bigl(2\bar X\bar\varphi\,\bar g+\bar\varphi\,\bar g_3\bigr)
  +O\bigl((1+t_\Sigma)\,m^{-3/2}\bigr).
\]
\emph{Identification.} We have $\bMbar=(1+\hlev)(\Sigma+\mu)^{-1}$ and $\bar\varphi=1/(1+\hlev)^2$. Also
$\bar\Psi=\Sigma^{1/2}E_{\bar u}\Sigma^{1/2}$ and $J=\Sigma^{1/2}(\Sigma+\mu)^{-1}\Sigma^{1/2}$, and the matrices $\Sigma$,
$(\Sigma+\mu)^{-1}$ and $J$ commute. So
\begin{align*}
  \bar\varphi\,\tr(\bar\Psi\bMbar\Sigma\bMbar)
  &=\tr\bigl(E_{\bar u}\,\Sigma^{1/2}(\Sigma+\mu)^{-1}\Sigma(\Sigma+\mu)^{-1}\Sigma^{1/2}\bigr)=\tr(E_{\bar u}J^2),\\
  \bar\varphi\,\tr(\bar\Psi\bMbar\bar\Psi\bMbar)&=\tr(E_{\bar u}JE_{\bar u}J).
\end{align*}
With $\bar X=\vsig^2/q_o$ and $\bar g=\tr(\bar\Psi\bMbar\Sigma\bMbar)/q_o$,
\[
  \frac4m\bigl(2\bar X\bar\varphi\,\bar g+\bar\varphi\,\bar g_3\bigr)
  =\frac{8\vsig^2}{m\,q_o^2}\tr(E_{\bar u}J^2)+\frac4m\tr(JE_{\bar u}JE_{\bar u}).
\]
And $4\bar X^2\bar T=4\vsig^4\delta/q_o^3$. The sum is $\crefined(o)$. This is \eqref{eq:b-2-13}.
\end{proof}

\begin{proof}\textbf{of the comments in Remark~\ref{rem:b-comments}.}

\textbf{Comment (i).} We have $\opnorm{J}\le1$ and $\trnorm{E_{\bar u}}\le(\nu_4+4)B\le(\nu_4+4)\vsig^2$. So
$|\tr(E_{\bar u}J^2)|\le(\nu_4+4)\vsig^2$ and
$|\tr(JE_{\bar u}JE_{\bar u})|\le\trnorm{E_{\bar u}}\opnorm{E_{\bar u}}\le(\nu_4+4)^2\vsig^4$. Also $q_o\ge c_\lambda$.

\textbf{Comment (ii)} follows from these bounds and from \eqref{eq:b-2-13} and \eqref{eq:b-2-8}.

\textbf{Comment (iii), first bound.} If $\nu_{4,a}\ge3$ for all $a$, both $\bar u\bar u^{\T}$ and $\bar D$ are positive
semi-definite, so $E_{\bar u}$ is. Then $\tr(E_{\bar u}J^2)=\tr(JE_{\bar u}J)\ge0$ and
$\tr(JE_{\bar u}JE_{\bar u})=\frob{E_{\bar u}^{1/2}JE_{\bar u}^{1/2}}^2\ge0$. With $q_o\le1$ this gives
$\crefined(o)\ge4\vsig^4\delta/q_o^3\ge4\vsig^4\delta=4\vsig^4\dftwo/m$.

\textbf{Comment (iii), second bound.} For $o=0$ we have $q_o=1$ and
\[
  \crefined(0)=\frac4m\bigl[\vsig^4\tr(J^2)+2\vsig^2\tr(E_{\bar u}J^2)+\tr(JE_{\bar u}JE_{\bar u})\bigr]
  =\frac4m\tr(J\bC J\bC).
\]
By \textnormal{(M5)}, with $\bar r=\eps+\bar u^{\T}\zeta$ (the limiting residual), $\E[\zeta\bar r]=\bar u$ and
$\E[\bar r^2\zeta\zeta^{\T}]=(\sigma^2+B)I+2\bar u\bar u^{\T}+\bar D$, so $\Cov(\zeta\bar r)=\bC$. Since $\eps$ is centred and
independent of $\zeta$, $\Cov(\zeta\bar r)=\sigma^2I+\Cov(\zeta\,(\bar u^{\T}\zeta))\succeq\sigma^2I$. So
$J^{1/2}\bC J^{1/2}\succeq\sigma^2J\succeq0$ in the Loewner order, and
\[
  \tr(J\bC J\bC)=\frob{J^{1/2}\bC J^{1/2}}^2\ge\sigma^4\frob{J}^2=\sigma^4\dftwo
\]
(the eigenvalues of the larger matrix dominate those of the smaller one).

\textbf{Comment (iii), third bound.} Since $q_o\le1$, we have $q_o^{-3}\ge q_o^{-2}$, and $m\delta=\dftwo$. Hence
\begin{align*}
  \frac m4\,\crefined(o)
  &\ge q_o^{-2}\bigl[\vsig^4\dftwo+2\vsig^2\tr(E_{\bar u}J^2)+\tr(JE_{\bar u}JE_{\bar u})\bigr]
    -(q_o^{-2}-1)\tr(JE_{\bar u}JE_{\bar u})\\
  &=q_o^{-2}\bigl[\tr(J\bC J\bC)-(1-q_o^2)\tr(JE_{\bar u}JE_{\bar u})\bigr].
\end{align*}
Now $\tr(J\bC J\bC)\ge\sigma^4\dftwo$ by the previous step, $1-q_o^2\le2\delta=2\dftwo/m$, and
$0\le\tr(JE_{\bar u}JE_{\bar u})\le(\nu_4+4)^2B^2$. This gives the third bound.

\textbf{Comment (iv)} is a direct computation: $\bar u\bar u^{\T}=B\,\mathbf{1}_1\mathbf{1}_1^{\T}$ and
$\bar D=(\nu_{4,1}-3)\,B\,\mathbf{1}_1\mathbf{1}_1^{\T}$.
\end{proof}

\subsubsection*{Stability of the centred loss}

\begin{proposition}[Stability of the centred loss]
\label{prop:b-stability}
Assume \textnormal{(R1)} to \textnormal{(R4)}, $m\ge8$ and $p\le2\gamma m$. Let $(S_1,\lambda_1)$ be an admissible set, let
$i\neq j$ be two indices outside $S_1$, and let $z_{j'}$ be an independent copy of $z_j$, independent of all the data. Let
$D_1$ be as in Proposition~\ref{prop:b-product}: the change of the centred loss of $z_i$ when $z_j$ is added to the training
set $S_1$. Let $D'_1$ be the same quantity with $z_{j'}$ in place of $z_j$. Then
\begin{equation}
\begin{split}
  &\Bigl|\,m\,\E[D_1^2]-\frac{4\vsig^4\delta}{(1-\delta)^3}\Bigr|\le Cm^{-1/2},\\
  &\Bigl|\,m\,\E[(D_1-D'_1)^2]-\frac{8\vsig^4\delta}{(1-\delta)^3}\Bigr|\le Cm^{-1/2}.
\end{split}
\label{eq:b-2-14}
\end{equation}
\end{proposition}

Here $D_1-D'_1=g(z_i;\text{ridge on }S_1\cup\{j\})-g(z_i;\text{ridge on }S_1\cup\{j'\})$ is the change of the centred loss
of $z_i$ when one training point is replaced by an independent copy. So the second statement is the limit of the ``loss
stability'' in its replace-one form. Together with \eqref{eq:b-2-8} this has the following consequence. When $\delta$ and
$\vsig^2$ are bounded away from 0, the covariance of two centred held-out losses in different folds and the delete-one
second moment satisfy
\[
  \frac{\E[D_1D_2]}{\E[D_1^2]}=\Bigl(\frac{1-\delta}{1-s\delta}\Bigr)^{3}+O(m^{-1/2}).
\]
So the Cauchy--Schwarz bound of the covariance by the delete-one second moment $\E[D_1^2]$ is asymptotically an equality for
leave-one-out ($s\to1$), and loses the factor $((1-\delta)/(1-s\delta))^3$ for smaller $K$. Like \eqref{eq:b-2-8}, the bound
\eqref{eq:b-2-14} has an additive error and is informative only when $\delta$ is not small. When $\dftwo$ is bounded,
$4\vsig^4\delta/(1-\delta)^3$ is in general not the leading term of $m\,\E[D_1^2]$ (see Remark~\ref{rem:b-stab-refined}).

\begin{proof}
Only the set $S_1$ is involved. The notation is that of the proof of Proposition~\ref{prop:b-product}: $P=M_1$, $\bva=e_1$,
$\Delta_j$, $\bL_i$, $\bH_i$, $w_i$, $h_j$, $r_j$; and $\bW$ is the data of all the rows except $i$, $j$ and $j'$.

\textbf{Step S1.} We have $\E D_1^2=4\,\E\bL_i^2-4\,\E[\bL_i\bH_i]+\E\bH_i^2$. By Step 1 of the proof of
Proposition~\ref{prop:b-product},
\[
  \bigl|\E D_1^2-4\,\E\bL_i^2\bigr|\le4\Lnorm{\bL_i}{2}\Lnorm{\bH_i}{2}+\Lnorm{\bH_i}{2}^2\le Cm^{-3/2}.
\]

\textbf{Step S2 (exact conditional second moment of $w_i$).} We have $w_i=x_ir_i+\Sigma\bva$ with
$r_i=\eps_i-x_i^{\T}\bva$, and $\E[w_i\mid\bW]=0$. So $w_iw_i^{\T}=w_ix_i^{\T}r_i+w_i\bva^{\T}\Sigma$, and
$\E[w_iw_i^{\T}\mid\bW]=\E[w_ix_i^{\T}r_i\mid\bW]$. By Lemma~\ref{lem:b-condmean} with $\bvb=\bva$,
\begin{align*}
  \E[w_iw_i^{\T}\mid\bW]&=C_{\bva}:=(\sigma^2+\bva^{\T}\Sigma\bva)\,\Sigma+C'_{\bva},\\
  C'_{\bva}&:=\Sigma\bva\bva^{\T}\Sigma+\Sigma^{1/2}D_{\bva\bva}\Sigma^{1/2},\qquad\trnorm{C'_{\bva}}\le C\norm{\bva}^2 .
\end{align*}
Now $\Delta_j$ is a function of $(\bW,z_j)$, and $z_i$ is independent of $(\bW,z_j)$. Hence
\[
  \E[\bL_i^2\mid\bW,z_j]=\Delta_j^{\T}C_{\bva}\Delta_j
  =(\sigma^2+\bva^{\T}\Sigma\bva)\,\Delta_j^{\T}\Sigma\Delta_j+\Delta_j^{\T}C'_{\bva}\Delta_j .
\]

\textbf{Step S3 (the part with $C'_{\bva}$).} We have
\[
  \Delta_j^{\T}C'_{\bva}\Delta_j=\frac{r_j^2\,x_j^{\T}PC'_{\bva}Px_j}{m^2(1+h_j)^2}.
\]
By the Cauchy--Schwarz inequality, \textnormal{(M1)} and \textnormal{(M4)},
\begin{align*}
  \bigl|\E[\Delta_j^{\T}C'_{\bva}\Delta_j\mid\bW]\bigr|
  &\le\frac{1}{m^2}\bigl(\E[r_j^4\mid\bW]\bigr)^{1/2}\bigl(\E[(x_j^{\T}PC'_{\bva}Px_j)^2\mid\bW]\bigr)^{1/2}\\
  &\le\frac{1}{m^2}\,C(1+\norm{\bva}^2)\,c_Q(2/\lambda)^2\trnorm{C'_{\bva}}
   \le\frac{C(1+\norm{\bva}^2)\,\norm{\bva}^2}{m^2}.
\end{align*}
Its expectation is at most $C/m^2$ (Lemma~\ref{lem:b-apriori}).

\textbf{Step S4 (the main part).} We have $\Delta_j^{\T}\Sigma\Delta_j=r_j^2\,\varphi_j\,Q_j/m$, with
\[
  Q_j:=\frac{x_j^{\T}P\Sigma Px_j}{m},\qquad\varphi_j:=\frac{1}{(1+h_j)^2},\qquad0<\varphi_j\le1 .
\]
Let $\hat q:=\tr(\Sigma P\Sigma P)/m=\E[Q_j\mid\bW]$ and $\widehat\varphi_1:=1/(1+\widehat h_{S_1})^2$, with
$\widehat h_{S_1}=\tr(\Sigma P)/m$. Note that $\hat q\le C$ for every realisation. Now
$r_j^2=\eps_j^2-2\eps_jA+A^2$ with $A=x_j^{\T}\bva$, and the middle term has mean zero given $(\bW,x_j)$. So
\[
  \E[r_j^2\varphi_jQ_j\mid\bW]=\sigma^2\,\E[\varphi_jQ_j\mid\bW]+\E[A^2\varphi_jQ_j\mid\bW].
\]
Given $\bW$, the standard deviation of $Q_j$ is at most $\bar\nu_4^{1/2}r_{\max}\frob{P\Sigma P}/m\le C\,p^{1/2}/m$ by
\textnormal{(M3)}. Next, $|\varphi_j-\widehat\varphi_1|\le2\,|h_j-\widehat h_{S_1}|$, because
$|(1+u)^{-2}-(1+v)^{-2}|\le2|u-v|$ for $u,v\ge0$. And the standard deviation of $h_j$ is at most $C\,p^{1/2}/m$. So
\begin{align*}
  \bigl(\E[(\varphi_jQ_j-\widehat\varphi_1\hat q)^2\mid\bW]\bigr)^{1/2}
  &\le\bigl(\E[(Q_j-\hat q)^2\mid\bW]\bigr)^{1/2}+\hat q\,\bigl(\E[(\varphi_j-\widehat\varphi_1)^2\mid\bW]\bigr)^{1/2}\\
  &\le Cm^{-1/2}.
\end{align*}
Hence $|\E[\varphi_jQ_j\mid\bW]-\widehat\varphi_1\hat q|\le Cm^{-1/2}$. And, since $\E[A^2\mid\bW]=\bva^{\T}\Sigma\bva$,
\begin{align*}
  \bigl|\E[A^2\varphi_jQ_j\mid\bW]-(\bva^{\T}\Sigma\bva)\,\widehat\varphi_1\hat q\bigr|
  &=\bigl|\E[A^2(\varphi_jQ_j-\widehat\varphi_1\hat q)\mid\bW]\bigr|\\
  &\le\bigl(\E[A^4\mid\bW]\bigr)^{1/2}Cm^{-1/2}\le C\norm{\bva}^2m^{-1/2}.
\end{align*}
Therefore
\[
  \E[\Delta_j^{\T}\Sigma\Delta_j\mid\bW]=\frac{(\sigma^2+\bva^{\T}\Sigma\bva)\,\widehat\varphi_1\hat q}{m}
  +\frac{\varrho_{\bW}}{m},\qquad|\varrho_{\bW}|\le C(1+\norm{\bva}^2)\,m^{-1/2}.
\]

\textbf{Step S5 (limit).} By Steps S2, S3 and S4,
\[
  m\,\E[\bL_i^2\mid\bW]=\hat X_1^2\,\hat T_1+\varrho'_{\bW},
\]
with $\hat X_1:=\sigma^2+\bva^{\T}\Sigma\bva$, $\hat T_1:=\widehat\varphi_1\hat q$, and $\E|\varrho'_{\bW}|\le Cm^{-1/2}$
(Lemma~\ref{lem:b-apriori}). For every realisation $0\le\hat T_1\le C$. By Proposition~\ref{prop:b-resid} for the pair
$(S_1,S_1)$, whose overlap is 1,
\[
  \Lnorm{\hat X_1-\vsig^2/(1-\delta)}{2}\le Cm^{-1/2}.
\]
By \eqref{eq:b-2-4} for the same pair and Proposition~\ref{prop:b-one}(c), as in Step 5b of the proof of
Proposition~\ref{prop:b-product}, $\Lnorm{\hat T_1-\delta/(1-\delta)}{2}\le Cm^{-1/2}$. As in Step 5c there,
\[
  \E[\hat X_1^2\hat T_1]=\frac{\vsig^4\delta}{(1-\delta)^3}+O(m^{-1/2}).
\]
With Step S1, $m\,\E D_1^2=4\vsig^4\delta/(1-\delta)^3+O(m^{-1/2})$. This is the first part of \eqref{eq:b-2-14}.

\textbf{Step S6 (replacement of one point).} Given $(\bW,z_i)$, the variables $D_1$ and $D'_1$ are independent with the same
law: one is a function of $z_j$, the other is the same function of $z_{j'}$. So
$\E[D_1D'_1]=\E\bigl[(\E[D_1\mid\bW,z_i])^2\bigr]$, and
\[
  \E(D_1-D'_1)^2=2\,\E D_1^2-2\,\E\bigl[(\E[D_1\mid\bW,z_i])^2\bigr].
\]
Now $\E[D_1\mid\bW,z_i]=-2w_i^{\T}\bar v+\E[\bH_i\mid\bW,z_i]$, with
$\bar v:=\E[\Delta_j\mid\bW]=P\,\E[x_jr_j/(1+h_j)\mid\bW]/m$. For a unit vector $u$,
\[
  \Bigl|u^{\T}\E\Bigl[\frac{x_jr_j}{1+h_j}\Bigm|\bW\Bigr]\Bigr|\le\E\bigl[|u^{\T}x_j|\,|r_j|\mid\bW\bigr]
  \le r_{\max}^{1/2}(\sigma^2+\bva^{\T}\Sigma\bva)^{1/2}.
\]
So $\norm{\bar v}\le C(1+\norm{\bva})/m$. The vector $\bar v$ is a function of $\bW$, so by Step 1a of the proof of
Proposition~\ref{prop:b-product},
\[
  \E[(w_i^{\T}\bar v)^2\mid\bW]\le(\sigma^2+\nu_4^{\star}\,\bva^{\T}\Sigma\bva)\,\bar v^{\T}\Sigma\bar v
  \le C(1+\norm{\bva}^2)^2/m^2 .
\]
And $\Lnorm{\E[\bH_i\mid\bW,z_i]}{2}\le\Lnorm{\bH_i}{2}\le C/m$. So $\E\bigl[(\E[D_1\mid\bW,z_i])^2\bigr]\le C/m^2$, and
\[
  m\,\E(D_1-D'_1)^2=2m\,\E D_1^2+O(1/m)=\frac{8\vsig^4\delta}{(1-\delta)^3}+O(m^{-1/2}).
\]
This is the second part of \eqref{eq:b-2-14}. The statement on the ratio follows from \eqref{eq:b-2-8} and
\eqref{eq:b-2-14} when $\delta$ and $\vsig^2$ are bounded below.
\end{proof}

\begin{remark}[A refined formula for the stability; derived, not proved]
\label{rem:b-stab-refined}
The term dropped in Step S3 and the fluctuations dropped in Step S4 are of order $1/m$, like the limit itself when $\dftwo$ is
bounded. A first-order computation in fixed dimension keeps them; the formula of this remark is derived, not proved, and it
is meant for $p$ fixed, or $\tr\Sigma$ bounded. There $C_{\bva}$ tends to $\Sigma^{1/2}\bC\,\Sigma^{1/2}$ with
$\bC=\vsig^2I+E_{\bar u}=\Cov(\zeta\bar r)$, and $m^2\E[\Delta_j\Delta_j^{\T}]$ tends to
$(\Sigma+\mu)^{-1}\E[xx^{\T}\bar r^2](\Sigma+\mu)^{-1}$. Here
\[
  \E[xx^{\T}\bar r^2]=\Sigma^{1/2}(\bC+\bar u\bar u^{\T})\Sigma^{1/2}
\]
is a second moment and not a covariance: the score $x\bar r$ of ridge has the non-zero mean $\Sigma^{1/2}\bar u$, because of
the penalty. This gives
\[
  m\,\E[D_1^2]=\crefined(1)+\frac4m\,\bar u^{\T}J\bC J\bar u+(\text{smaller terms}).
\]
The extra term is non-negative, because $\bC$ is a covariance matrix. This agrees with the Cauchy--Schwarz inequality between
the covariance of two centred losses and the stability. In the same regime the relation ``replace-one equals twice
delete-one'' fails in general: $\E[D_1D'_1]=\E\bigl[(\E[D_1\mid\bW,z_i])^2\bigr]$ is then in general of the order of
$\E D_1^2$, and it removes exactly the extra term, so that $m\,\E(D_1-D'_1)^2=2\,\crefined(1)+{}$smaller terms (also derived,
not proved). If $\bar u=0$ (for example $\betastar=0$), the extra term is zero and the relation holds to this order. In the proportional
regime further terms of order $1/m$ appear (forms with three resolvents). They are not derived, and there the formula is only
a partial correction.
\end{remark}

\subsection{The naive term}
\label{app:b-naive}

\begin{proposition}[Second moment of a centred held-out loss, exact]
\label{prop:b-second}
Assume \textnormal{(R1)} and \textnormal{(R3)}. Let $e$ be a random vector independent of a point $z=(x,y)$,
$y=x^{\T}\betastar+\eps$, and let $g=(y-x^{\T}(\betastar+e))^2-\sigma^2-e^{\T}\Sigma e$. Put $Q_e=e^{\T}\Sigma e$,
$R_e=\sigma^2+Q_e$, $u=\Sigma^{1/2}e$, and $c_4(\eps)=\E\eps^4-3\sigma^4$. Then
\begin{equation}
  \E[g^2\mid e]=2R_e^2+c_4(\eps)+\calK(e),\qquad\calK(e)=\sum_a(\nu_{4,a}-3)\,u_a^4 .
  \label{eq:b-2-9}
\end{equation}
Moreover $-2Q_e^2\le\calK(e)\le(\nu_4-3)^{+}Q_e^2$ and $\E[g^2\mid e]\ge4\sigma^2Q_e\ge0$.
\end{proposition}

\begin{proof}
Condition on $e$ throughout; $e$, $\eps$ and $\zeta$ are independent.

\textbf{Step 1.} The residual is $r=y-x^{\T}(\betastar+e)=\eps-x^{\T}e=\eps-u^{\T}\zeta$, with $u=\Sigma^{1/2}e$ and
$\norm{u}^2=Q_e$. So $g=r^2-\sigma^2-Q_e=g_1+g_2+g_3$, with
\[
  g_1=\eps^2-\sigma^2,\qquad g_2=-2\eps\,(u^{\T}\zeta),\qquad g_3=(u^{\T}\zeta)^2-Q_e .
\]

\textbf{Step 2 (squares).} We have $\E g_1^2=\E\eps^4-\sigma^4$ and $\E[g_2^2\mid e]=4\sigma^2Q_e$. By the fourth-moment
formula in the proof of \textnormal{(M1)},
\[
  \E[g_3^2\mid e]=\E[(u^{\T}\zeta)^4\mid e]-Q_e^2=2Q_e^2+\sum_a(\nu_{4,a}-3)\,u_a^4 .
\]

\textbf{Step 3 (cross terms).} First, $\E[g_1g_2\mid e]=-2\,\E[(\eps^2-\sigma^2)\eps]\,\E[u^{\T}\zeta\mid e]=0$, because
$\E\zeta=0$. Second, $\E[g_1g_3\mid e]=\E[\eps^2-\sigma^2]\,\E[g_3\mid e]=0$. Third,
$\E[g_2g_3\mid e]=-2\,\E[\eps]\,\E[(u^{\T}\zeta)g_3\mid e]=0$.

\textbf{Step 4 (sum).}
\begin{align*}
  \E[g^2\mid e]&=\E\eps^4-\sigma^4+4\sigma^2Q_e+2Q_e^2+\calK(e)\\
  &=c_4(\eps)+2\sigma^4+4\sigma^2Q_e+2Q_e^2+\calK(e)=c_4(\eps)+2R_e^2+\calK(e).
\end{align*}
This is \eqref{eq:b-2-9}.

\textbf{Step 5 (bounds).} We have $\nu_{4,a}\ge(\E\zeta_a^2)^2=1$, so $-2\le\nu_{4,a}-3\le(\nu_4-3)^{+}$. Also
$0\le\sum_au_a^4\le(\sum_au_a^2)^2=Q_e^2$. So $-2Q_e^2\le\calK(e)\le(\nu_4-3)^{+}Q_e^2$. Moreover $\E\eps^4\ge\sigma^4$, so
$c_4(\eps)\ge-2\sigma^4$. Hence $\E[g^2\mid e]\ge2(\sigma^2+Q_e)^2-2\sigma^4-2Q_e^2=4\sigma^2Q_e$.
\end{proof}

As a consequence, $\E[r^4\mid e]=\E[g^2\mid e]+R_e^2=3R_e^2+c_4(\eps)+\calK(e)$. So the excess kurtosis of a held-out
residual, given the fold model, is $(c_4(\eps)+\calK(e))/R_e^2$.

\begin{lemma}[Two fits at the same fresh point, exact]
\label{lem:b-second-two}
Assume \textnormal{(R1)} and \textnormal{(R3)}. Let $(e_1,e_2)$ be a pair of random vectors independent of a point
$z=(x,y)$, $y=x^{\T}\betastar+\eps$. For $b=1,2$ let
$g_b=(y-x^{\T}(\betastar+e_b))^2-\sigma^2-e_b^{\T}\Sigma e_b$ and $u_b=\Sigma^{1/2}e_b$. Then
\[
  \E[g_1g_2\mid e_1,e_2]=2\bigl(\sigma^2+e_1^{\T}\Sigma e_2\bigr)^2+c_4(\eps)
  +\sum_a(\nu_{4,a}-3)\,u_{1,a}^2u_{2,a}^2 .
\]
\end{lemma}

\begin{proof}
Condition on $(e_1,e_2)$ throughout. The computation is that of the proof of Proposition~\ref{prop:b-second}.

\textbf{Step 1.} For $b=1,2$ we have $g_b=g_1^{\circ}+g_{2,b}+g_{3,b}$, with
\[
  g_1^{\circ}=\eps^2-\sigma^2,\qquad g_{2,b}=-2\eps\,(u_b^{\T}\zeta),\qquad g_{3,b}=(u_b^{\T}\zeta)^2-\norm{u_b}^2 .
\]

\textbf{Step 2 (matching terms).} Put $c=u_1^{\T}u_2=e_1^{\T}\Sigma e_2$. First, $\E(g_1^{\circ})^2=\E\eps^4-\sigma^4$.
Second, $\E[g_{2,1}g_{2,2}]=4\sigma^2c$. Third, by \textnormal{(M5)},
\[
  \E\bigl[(u_1^{\T}\zeta)^2(u_2^{\T}\zeta)^2\bigr]=\norm{u_1}^2\norm{u_2}^2+2c^2+\sum_a(\nu_{4,a}-3)\,u_{1,a}^2u_{2,a}^2 ,
\]
so $\E[g_{3,1}g_{3,2}]=2c^2+\sum_a(\nu_{4,a}-3)\,u_{1,a}^2u_{2,a}^2$.

\textbf{Step 3 (mixed terms).} They all vanish, as in Step 3 of the proof of Proposition~\ref{prop:b-second}. A product of
$g_1^{\circ}$ and $g_{2,b}$ has the factor $\E[u_b^{\T}\zeta]=0$. A product of $g_1^{\circ}$ and $g_{3,b}$ has the factor
$\E[\eps^2-\sigma^2]=0$. A product of $g_{2,b}$ and $g_{3,b'}$ has the factor $\E\eps=0$.

\textbf{Step 4 (sum).} The sum is
$\E\eps^4-\sigma^4+4\sigma^2c+2c^2+\sum_a(\nu_{4,a}-3)u_{1,a}^2u_{2,a}^2$. Since
$\E\eps^4-\sigma^4=c_4(\eps)+2\sigma^4$, this is the formula.
\end{proof}

\begin{proposition}[The design-kurtosis term]
\label{prop:b-kurt}
Assume \textnormal{(R1)} to \textnormal{(R4)}, $m\ge8$ and $p\le2\gamma m$. Let $(S,\lambda')$ be an admissible set and
$e=e_S$. Then
\begin{equation}
  \bigl|\E\,\calK(e_S)-\calK\bigr|\le Cm^{-1/2},\qquad\calK=\sum_a(\nu_{4,a}-3)\,\bar u_a^4,\qquad
  \bar u=\mu\,\Sigma^{1/2}(\Sigma+\mu)^{-1}\betastar .
  \label{eq:b-2-10}
\end{equation}
Here $\bar u$ is the limiting bias of the fold model, written in the basis in which the entries of the design are
independent, and $\norm{\bar u}^2=B$. When the term matters is described as follows.
\begin{enumerate}[label=(\roman*),leftmargin=*]
\item $\calK=0$ if $\nu_{4,a}=3$ for all $a$ (for example a Gaussian design), or if $\betastar=0$.
\item $|\calK|\le\max_a|\nu_{4,a}-3|\,\norm{\bar u}_\infty^2\,B$. So $\calK$ is negligible whenever $\bar u$ is delocalised
($\norm{\bar u}_\infty\to0$), whatever the fourth moments.
\item $-2B^2\le\calK\le(\nu_4-3)^{+}B^2$. If the numbers $\nu_{4,a}-3$ all have the same sign and
$|\nu_{4,a}-3|\ge c_\nu>0$, then $c_\nu\norm{\bar u}_\infty^4\le|\calK|\le(\nu_4+3)\norm{\bar u}_\infty^2B$. In that case
$\calK$ is negligible if and only if $\norm{\bar u}_\infty\to0$, that is, if and only if no single coordinate carries a
non-vanishing part of the bias. Example: $\Sigma=I$ and $\betastar=b\,\mathbf{1}_1$ give $\bar u=(\mu b/(1+\mu))\,\mathbf{1}_1$
and $\calK=(\nu_{4,1}-3)B^2$. For a Rademacher design $\calK=-2B^2$, so the limit of the naive term drops from
$2R^2+c_4(\eps)$ to $2R^2+c_4(\eps)-2B^2$.
\item In the limit law of Theorem~\ref{thm:ridge}, the fourth moments of the design enter only through $\calK$: the limit
$4\vsig^4\delta/(1-s\delta)^3$ of the cross term does not depend on them. This is a statement about the limit. At order $1/m$
the cross term does depend on the fourth moments, through $E_{\bar u}$ (Proposition~\ref{prop:b-product-refined}), and that
order is the leading one when $\dftwo$ is bounded.
\end{enumerate}
\end{proposition}

\begin{proof}
\textbf{Notation.} Let $M=M_S$ and $e=e_S$. Let $\mathbf{1}_a$ be the $a$-th basis vector and $v_a=\Sigma^{1/2}\mathbf{1}_a$, so
that $\norm{v_a}^2=\Sigma_{aa}\le r_{\max}$ and $u_a=(\Sigma^{1/2}e)_a=v_a^{\T}e$. By Lemma~\ref{lem:b-apriori},
\[
  u_a=-\lambda'\,v_a^{\T}M\betastar+v_a^{\T}MX_S^{\T}\eps_S/m .
\]
And $\bar u_a=\mu\,v_a^{\T}(\Sigma+\mu)^{-1}\betastar=\lambda\,v_a^{\T}\bMbar\betastar$, because
$\lambda\bMbar=\mu(\Sigma+\mu)^{-1}$. So $u_a=-\bar u_a+d_a$, where $d_a=d^{(1)}_a+d^{(2)}_a+d^{(3)}_a$ and
\[
  d^{(1)}_a=-\lambda\,v_a^{\T}(M-\bMbar)\betastar,\quad d^{(2)}_a=(\lambda-\lambda')\,v_a^{\T}M\betastar,\quad
  d^{(3)}_a=v_a^{\T}MX_S^{\T}\eps_S/m .
\]
(The sign of $\bar u_a$ is irrelevant because only fourth powers enter.)

\textbf{Step 1 (mean of $d_a$).} First, $\E d^{(3)}_a=0$, because the noise is centred and independent of the design. Second,
$|d^{(2)}_a|\le(2\lambda/m)(2/\lambda)\norm{v_a}C_\beta\le C/m$. Third, $|\E d^{(1)}_a|\le Cm^{-1/2}$, by
Proposition~\ref{prop:b-one}(b) with $\Theta=\betastar v_a^{\T}$ (then $\tr(\Theta M)=v_a^{\T}M\betastar$ and
$\trnorm{\Theta}=\norm{v_a}\norm{\betastar}$). So $|\E d_a|\le Cm^{-1/2}$, uniformly in $a$.

\textbf{Step 2 (fourth moment of $d_a$).} We claim that $\E d_a^4\le C/m^2$, uniformly in $a$.

\emph{Step 2a.} Given the design, $d^{(3)}_a=c^{\T}\eps_S$ with $c=X_SMv_a/m$, and
$\norm{c}^2=v_a^{\T}MG_SMv_a/m\le\norm{v_a}^2/(4\lambda'm)$ by \textnormal{(Q3)}. For a linear form in i.i.d.\ centred
variables,
\[
  \E(c^{\T}\eps)^4=3\sigma^4\Bigl(\sum_tc_t^2\Bigr)^2+c_4(\eps)\sum_tc_t^4\le\max(3\sigma^4,\E\eps^4)\,\norm{c}^4 .
\]
So $\E(d^{(3)}_a)^4\le C/m^2$.

\emph{Step 2b.} $(d^{(2)}_a)^4\le C/m^4$.

\emph{Step 2c.} Write $Z=v^{\T}Mw$ with $v=v_a$ and $w=\betastar$. Then
$v^{\T}(M-\bMbar)w=(Z-\E Z)+(\E Z-v^{\T}\bMbar w)$.
For the bias, $|\E Z-v^{\T}\bMbar w|\le C\norm{v}\norm{w}m^{-1/2}$ by Proposition~\ref{prop:b-one}(b); its fourth power is at
most $C/m^2$.
For the fluctuation, apply Lemma~\ref{lem:b-es}(ii) to $Z$, a function of the independent rows $x_t$, $t\in S$, with
$Z_t=v^{\T}M^{(t)}w$. By \textnormal{(Q1)},
\[
  Z-Z_t=-\frac{(v^{\T}M^{(t)}x_t)(x_t^{\T}M^{(t)}w)}{m(1+h_t)} .
\]
By the Cauchy--Schwarz inequality and \textnormal{(M1)},
\[
  \Lnorm{Z-Z_t}{4}\le\frac{\Lnorm{v^{\T}M^{(t)}x_t}{8}\,\Lnorm{x_t^{\T}M^{(t)}w}{8}}{m}
  \le\frac{(715\,\nu_8)^{1/4}\,r_{\max}(2/\lambda)^2\,\norm{v}\,\norm{w}}{m}.
\]
There are at most $2m$ rows, so $\sum_t\Lnorm{Z-Z_t}{4}^2\le C\norm{v}^2\norm{w}^2/m$, and
$\E(Z-\E Z)^4\le C\norm{v}^4\norm{w}^4/m^2$.
So $\E(d^{(1)}_a)^4\le C/m^2$. Here the eighth moments of the design are used again (after Steps 1d and 3a in the proof of
Proposition~\ref{prop:b-product}).

\emph{Conclusion of Step 2.} Adding Steps 2a, 2b and 2c with $(x+y+z)^4\le27(x^4+y^4+z^4)$ gives $\E d_a^4\le C/m^2$.

\textbf{Sharper form} (used in the proof of Proposition~\ref{prop:b-product-refined}). Each of the three bounds is
proportional to $\norm{v_a}^4$. In Step 2a, $\norm{c}^4\le\norm{v_a}^4/(16\lambda'^2m^2)$. In Step 2b,
$|d^{(2)}_a|\le(4/m)\norm{v_a}C_\beta$. In Step 2c, both the bias and the fluctuation are bounded by
$C\norm{v}^4\norm{w}^4/m^2$ after taking the fourth power. So
\begin{equation}
  \E d_a^4\le\frac{C\,\norm{v_a}^4}{m^2}=\frac{C\,\Sigma_{aa}^2}{m^2}\qquad\text{for every }a.
  \label{eq:b-sharp}
\end{equation}

\textbf{Step 3 (expansion).} We have
\[
  u_a^4=(d_a-\bar u_a)^4=\bar u_a^4-4\bar u_a^3d_a+6\bar u_a^2d_a^2-4\bar u_ad_a^3+d_a^4 .
\]
Multiply by $\nu_{4,a}-3$ (of absolute value at most $\nu_4+3$), sum over $a$, and take expectations:
\begin{align*}
  \bigl|\E\,\calK(e)-\calK\bigr|\le(\nu_4+3)\Bigl[&4\sum_a|\bar u_a|^3\,|\E d_a|+6\sum_a\bar u_a^2\,\E d_a^2\\
  &+4\sum_a|\bar u_a|\,\E|d_a|^3+\sum_a\E d_a^4\Bigr].
\end{align*}
\emph{First sum:} $\sum_a|\bar u_a|^3\le\norm{\bar u}^3=B^{3/2}$; with Step 1 it is at most $CB^{3/2}m^{-1/2}$.
\emph{Second sum:} $\E d_a^2\le(\E d_a^4)^{1/2}\le C/m$ and $\sum_a\bar u_a^2=B$; it is at most $CB/m$.
\emph{Third sum:} $\E|d_a|^3\le(\E d_a^4)^{3/4}\le Cm^{-3/2}$ and $\sum_a|\bar u_a|\le p^{1/2}B^{1/2}$; it is at most
$CB^{1/2}p^{1/2}m^{-3/2}\le C/m$.
\emph{Fourth sum:} at most $Cp/m^2\le C/m$.

Since $B\le C$ (Lemma~\ref{lem:b-fixed}(e)), $|\E\,\calK(e)-\calK|\le Cm^{-1/2}$. This proves \eqref{eq:b-2-10}.

\textbf{The four items on when the term matters.}

(i) is clear from the definition ($\betastar=0$ gives $\bar u=0$).

(ii) We have $\sum_a\bar u_a^4\le\norm{\bar u}_\infty^2\sum_a\bar u_a^2=\norm{\bar u}_\infty^2B$.

(iii) The number $\nu_{4,a}-3$ lies in $[-2,(\nu_4-3)^{+}]$ and $0\le\sum_a\bar u_a^4\le B^2$. If the signs agree and
$|\nu_{4,a}-3|\ge c_\nu$, then $|\calK|=\sum_a|\nu_{4,a}-3|\,\bar u_a^4\ge c_\nu\norm{\bar u}_\infty^4$; the upper bound is
(ii). For $\Sigma=I$ we have $\bar u=(\mu/(1+\mu))\,\betastar$; with $\betastar=b\,\mathbf{1}_1$ this is
$(\mu b/(1+\mu))\,\mathbf{1}_1$, $B=(\mu b/(1+\mu))^2$ and $\calK=(\nu_{4,1}-3)B^2$.

(iv) The limits in Theorem~\ref{thm:ridge} are expressed with $\delta$, $s$, $\vsig^2$, $c_4(\eps)$ and $\calK$, and only
$\calK$ contains fourth moments of the design. The statement on the order $1/m$ is
Proposition~\ref{prop:b-product-refined}.
\end{proof}

The last sum, $\sum_a\E d_a^4$, is the contribution of the delocalised part of the error (mostly the noise part). It is of
order $p/m^2$, like the second and third sums.

\subsection{Proof of the variance law}
\label{app:b-theorem}

\begin{lemma}[One-point stability of the risk]
\label{lem:b-risk-stab}
Assume \textnormal{(R1)} to \textnormal{(R4)}, $m\ge8$ and $p\le2\gamma m$. Let $S$ be a set of rows with $|S|\le m+2$ (no
lower bound on $|S|$), let $t$ be an index outside $S$, and let $\lambda'$, $\lambda''$ be two penalties with
$|\lambda'-\lambda|\le2\lambda/m$ and $|\lambda''-\lambda|\le2\lambda/m$. Write $\betahat(S,\lambda')$ for the ridge estimator on
$S$ with normalisation $1/m$ and penalty $\lambda'$. Then
\begin{enumerate}[label=(\roman*),leftmargin=*]
\item $\Lnorm{R(\betahat(S\cup\{t\},\lambda'))-R(\betahat(S,\lambda'))}{2}\le C/m$;
\item $\Lnorm{R(\betahat(S,\lambda''))-R(\betahat(S,\lambda'))}{2}\le C/m$.
\end{enumerate}
\end{lemma}

\begin{proof}
\textbf{Part (i).} Let $P=M_S$ and $\bva=e_S$ (functions of the rows of $S$). By Lemma~\ref{lem:b-crossinf}(a),
$\betahat(S\cup\{t\},\lambda')=\betahat(S,\lambda')+\Delta$ with $\Delta=Px_tr_t/(m(1+h_t))$ and $r_t=\eps_t-x_t^{\T}\bva$.
The risk is $R(\beta)=\sigma^2+(\beta-\betastar)^{\T}\Sigma(\beta-\betastar)$, so the difference of the risks is
$2\Delta^{\T}\Sigma\bva+\Delta^{\T}\Sigma\Delta$.

\emph{Second term.} We have
\[
  (\Delta^{\T}\Sigma\Delta)^2\le r_{\max}^2\norm{\Delta}^4\le r_{\max}^2(2/\lambda)^4\,r_t^4\,\norm{x_t}^4/m^4,
\]
and $\E[r_t^4\norm{x_t}^4\mid\text{rows of }S]\le C(1+\norm{\bva}^4)\,p^2$, exactly as in Step 1d of the proof of
Proposition~\ref{prop:b-product}. So $\Lnorm{\Delta^{\T}\Sigma\Delta}{2}\le Cp/m^2\le C/m$, using $\E\norm{\bva}^4\le C$
(Lemma~\ref{lem:b-apriori}).

\emph{First term.} We have $|\Delta^{\T}\Sigma\bva|\le|r_t|\,|x_t^{\T}v|/m$ with $v=P\Sigma\bva$, a function of the rows of
$S$, and $v^{\T}\Sigma v\le r_{\max}^3(2/\lambda)^2\norm{\bva}^2$. Moreover $r_t^2\le2\eps_t^2+2(x_t^{\T}\bva)^2$, so by
\textnormal{(M1)}
\begin{align*}
  \E\bigl[r_t^2(x_t^{\T}v)^2\mid\text{rows of }S\bigr]
  &\le2\sigma^2v^{\T}\Sigma v+2\nu_4^{\star}(\bva^{\T}\Sigma\bva)(v^{\T}\Sigma v)\\
  &\le C(1+\norm{\bva}^2)\,\norm{\bva}^2 .
\end{align*}
So $\Lnorm{\Delta^{\T}\Sigma\bva}{2}\le C/m$ (Lemma~\ref{lem:b-apriori}).

\textbf{Part (ii).} Let $M'$, $M''$ be the two resolvents and $\betahat'$, $\betahat''$ the two estimators; they have the same
vector $(1/m)\sum_{t\in S}x_ty_t$. We have $M''-M'=M''(M'^{-1}-M''^{-1})M'=(\lambda'-\lambda'')M''M'$. So
$d:=\betahat''-\betahat'=(\lambda'-\lambda'')M''\betahat'$, and
\[
  \norm{d}\le(4\lambda/m)(2/\lambda)\,\norm{\betahat'}=(8/m)\,\norm{\betahat'} .
\]
Next, $R(\betahat'')-R(\betahat')=2d^{\T}\Sigma e'+d^{\T}\Sigma d$ with $e'=\betahat'-\betastar$, and
$\norm{\betahat'}\le\norm{e'}+C_\beta$. So $|R(\betahat'')-R(\betahat')|\le(C/m)(1+\norm{e'})^2$. By
Lemma~\ref{lem:b-apriori} its $L^2$ norm is at most $C/m$.
\end{proof}

\begin{proof}\textbf{of Theorem~\ref{thm:ridge}.}
Throughout, $\Ebar g^2=(1/n)\sum_i\E g_i^2$, and $n_k=\abs{F_k}$. The folds have sizes that differ by at most one. The proof
first treats the weighted target $\Errw$, which is $\Errfold$ for equal folds.

\textbf{Step 1 (identity).} Apply part (c) of Proposition~\ref{prop:identity}, that is \eqref{eq:b-2-1}, to the ridge fold
models and the squared loss. For $i\in F_k$ and $j\in F_l$ with $k\neq l$ choose
\[
  h=\betahat_{S_1}\text{ with }(S_1,\lambda_1)=(T_k\setminus\{j\},\lambda m_k/m),\qquad
  h'=\betahat_{S_2}\text{ with }(S_2,\lambda_2)=(T_l\setminus\{i\},\lambda m_l/m).
\]
Then $h$ uses the rows of $T_k\setminus\{j\}$ only, and $h'$ the rows of $T_l\setminus\{i\}$ only, as
Proposition~\ref{prop:identity} requires. All the losses are square integrable (fourth moments and
Lemma~\ref{lem:b-apriori}). By the conventions of this appendix, the fold model $\betahat_k$ is the ridge estimator on
$S_1\cup\{j\}$ with the same $m$ and the same penalty $\lambda_1$; likewise $\betahat_l$ is the one on $S_2\cup\{i\}$ with
$\lambda_2$. So $\Dinf{j}g(z_i)=D_1$ and $\Dinf{i}g(z_j)=D_2$ in the notation of Proposition~\ref{prop:b-product}, and the
identity reads
\[
  n\,\E(\CV-\Errw)^2=\Ebar g^2+\frac1n\sum_{k\neq l}\sum_{i\in F_k}\sum_{j\in F_l}c_{ij},\qquad c_{ij}:=\E[D_1D_2].
\]

\textbf{Step 2 (the pair is admissible).} We have $|S_1|=m_k-1$ and $|m_k-m|<1$, so $\bigl||S_1|-m\bigr|<2$. Also
$|\lambda_1-\lambda|=\lambda|m_k-m|/m<\lambda/m$. The same holds for $(S_2,\lambda_2)$. Next, $S_1\cap S_2=T_k\cap T_l$
(because $i$ is not in $T_k$ and $j$ is not in $T_l$). Its size is $n-n_k-n_l$, while $sm=n-2n/K$, and
$|n_k+n_l-2n/K|<2$. So the pair is admissible with overlap $o=s$. The indices $i$ and $j$ are outside $S_1\cup S_2$, and
$i\neq j$.

\textbf{Step 3 (each cross term).} By Proposition~\ref{prop:b-product} with $o=s$, for every such pair $(i,j)$ and with the
same constant,
\[
  |m\,c_{ij}-c_\infty|\le Cm^{-1/2},\qquad c_\infty:=\frac{4\vsig^4\delta}{(1-s\delta)^3}.
\]
Since $\vsig^2=(1-\delta)R$, we have $c_\infty=4R^2\delta(1-\delta)^2/(1-s\delta)^3$.

\textbf{Step 4 (sum of the cross terms).} The number of ordered pairs $(i,j)$ in different folds is $n^2-\sum_kn_k^2$. Write
$n=K\lfloor n/K\rfloor+r$ with $0\le r<K$: then $r$ folds have $\lfloor n/K\rfloor+1$ points and $K-r$ folds have
$\lfloor n/K\rfloor$ points. So $\sum_kn_k^2=n^2/K+r(K-r)/K$. Hence
\[
  \frac{n^2-\sum_kn_k^2}{n}=m-\vartheta,\qquad\vartheta=\frac{r(K-r)}{nK}\in[0,1/4].
\]
So
\[
  \frac1n\sum_{\text{pairs}}c_{ij}=(m-\vartheta)\Bigl[\frac{c_\infty}{m}+O(m^{-3/2})\Bigr]=c_\infty+O(m^{-1/2}),
\]
because $c_\infty\le C$. Since $m\ge n/2$, this gives
\[
  \bigl|n\,\E(\CV-\Errw)^2-\bigl(\Ebar g^2+c_\infty\bigr)\bigr|\le Cn^{-1/2}.
\]

\textbf{Step 5 (the naive term).} For $i\in F_k$, $g_i=g(z_i;\betahat_k)$, and $e=\betahat_k-\betastar=e_S$ for the admissible
set $(S,\lambda')=(T_k,\lambda m_k/m)$; moreover $e$ is independent of $z_i$. By Proposition~\ref{prop:b-second},
\[
  \E g_i^2=2\,\E R_e^2+c_4(\eps)+\E\,\calK(e).
\]
By Proposition~\ref{prop:b-resid} with $S_1=S_2=T_k$ and $o=1$, $\Lnorm{R_e-R}{2}\le Cm^{-1/2}$. So
$|\E R_e^2-R^2|\le\Lnorm{R_e-R}{2}\Lnorm{R_e+R}{2}\le Cm^{-1/2}$. By Proposition~\ref{prop:b-kurt},
$|\E\,\calK(e)-\calK|\le Cm^{-1/2}$. So
\[
  \E g_i^2=2R^2+c_4(\eps)+\calK+O(m^{-1/2})\qquad\text{for every }i.
\]
Average over $i$, and recall that $R=\vsig^2/(1-\delta)$. This proves part (i).

For equal folds, $\Errw=\Errfold$ and $\E(\CV-\Errfold)=0$, so the left side of the bound of Step 4 is
$n\Var(\CV-\Errfold)$. Together with Step 5, this proves \eqref{eq:ridge-law}.

\textbf{Step 6 (the unweighted target).} If $K$ divides $n$ there is nothing to prove. Otherwise put $c_k=n_k/n-1/K$. Since
$\sum_kc_k=0$,
\[
  \Errw-\Errfold=\sum_kc_kR_k=\sum_kc_k(R_k-R_1),
\]
where $R_k=R(\betahat_k)$. Here $c_k=-r/(nK)$ for the $K-r$ small folds and $c_k=(K-r)/(nK)$ for the $r$ large folds, so
$\sum_k|c_k|=2r(K-r)/(nK)\le K/(2n)$.

\emph{Claim:} $\Lnorm{R_k-R_l}{2}\le C(n/K+1)/m$ for all $k,l$.

\emph{Proof of the claim.} In the notation of Lemma~\ref{lem:b-risk-stab}, $R_k=R(\betahat(T_k,\lambda_k))$ with
$\lambda_k=\lambda m_k/m$. Go from $(T_k,\lambda_k)$ to $(T_l,\lambda_l)$ by elementary moves. First remove the $n_l$ rows of
$F_l$ from $T_k$ one at a time (penalty $\lambda_k$), which leads to $T_k\cap T_l$. Then add the $n_k$ rows of $F_k$ one at a
time (penalty $\lambda_k$), which leads to $T_l$. Finally change the penalty from $\lambda_k$ to $\lambda_l$. All the sets on
the way have at most $m+1$ rows. By Lemma~\ref{lem:b-risk-stab} each move changes the risk by at most $C/m$ in $L^2$. There are
$n_k+n_l+1\le2n/K+3$ moves. This proves the claim.

Therefore
\[
  \Lnorm{\Errw-\Errfold}{2}\le\sum_k|c_k|\,\max_k\Lnorm{R_k-R_1}{2}\le\frac{K}{2n}\cdot\frac{C(2n/K+3)}{m}\le\frac Cn,
\]
because $K\le n$ and $m\ge n/2$. Finally let $U=\CV-\Errw$ and $V=\Errw-\Errfold$. Then
$|\E(U+V)^2-\E U^2|\le2\Lnorm{U}{2}\Lnorm{V}{2}+\Lnorm{V}{2}^2$, and $\Lnorm{U}{2}\le Cn^{-1/2}$ by Steps 4 and 5. So
\[
  n\,\bigl|\E(\CV-\Errfold)^2-\E(\CV-\Errw)^2\bigr|\le n\,\bigl[2Cn^{-1/2}\,Cn^{-1}+C^2n^{-2}\bigr]\le Cn^{-1/2}.
\]
So the bound of Step 4 holds with $\Errfold$ in place of $\Errw$. Moreover $\E(\CV-\Errw)=0$, so
$|\E(\CV-\Errfold)|=|\E V|\le C/n$, and the variance and the mean square of $\CV-\Errfold$ differ by $O(1/n)$ after
multiplication by $n$. With Step 5, the law \eqref{eq:ridge-law} holds for $\Errw$ and for $\Errfold$. This proves part
(iii), except for the statement on one pair, which is Step 7.

\textbf{Step 7 (one pair).} By part (a) of Proposition~\ref{prop:identity}, $\E g_i=0$, so $\Cov(g_i,g_j)=\E[g_ig_j]$. For two
points of the same fold it is zero (part (a) again). For two points of different folds it equals $c_{ij}$ (part (b) of
Proposition~\ref{prop:identity} with the choice of Step 1), and Step 3 gives
$|m\,c_{ij}-c_\infty|\le Cm^{-1/2}\le Cn^{-1/2}$. This proves part (ii), for equal and for unequal folds.

\textbf{Step 8 (the refined cross term).} This step proves part (a) of Proposition~\ref{prop:refined}. By
Proposition~\ref{prop:b-product-refined} with $o=s$, for every pair $(i,j)$ in different folds and with the same constant,
\[
  |m\,c_{ij}-\crefined(s)|\le C(1+t_\Sigma)\,m^{-3/2}.
\]
This is the statement on one pair (with Step 7 and $m\ge n/2$). Also $|\crefined(s)|\le C(1+t_\Sigma)/m$: its first term is
$4\vsig^4\dftwo/(m\,(1-s\delta)^3)$, with $\dftwo\le t_\Sigma/\lambda$, and the two others are at most $C/m$ (comment (i) of
Remark~\ref{rem:b-comments}). As in Step 4,
\[
  \frac1n\sum_{\text{pairs}}c_{ij}=(m-\vartheta)\Bigl[\frac{\crefined(s)}{m}+O\bigl((1+t_\Sigma)\,m^{-5/2}\bigr)\Bigr]
  =\crefined(s)+O\bigl((1+t_\Sigma)\,m^{-3/2}\bigr);
\]
the term $\vartheta\,\crefined(s)/m$ is at most $C(1+t_\Sigma)/m^2$, because $\vartheta\le1/4$. The identity of Step 1 is exact,
and the naive term $\Ebar g^2$ is not approximated. So
\[
  \bigl|n\,\E(\CV-\Errw)^2-\Ebar g^2-\crefined(s)\bigr|\le C(1+t_\Sigma)\,n^{-3/2}.
\]
Since $\E(\CV-\Errw)=0$, the mean square is the variance. This proves part (a) of Proposition~\ref{prop:refined}.
\end{proof}

\begin{remark}[Random partitions]
\label{rem:b-random-partition}
The theorem is stated for a fixed partition. It also covers a partition that is drawn at random, independently of the data,
with fold sizes that differ by at most one. Given the partition, the data keep their law, so every bound above holds
conditionally. The constant $C$ and the limits do not depend on the partition. Moreover, the conditional mean of $\CV-\Errw$
is zero, and that of $\CV-\Errfold$ is at most $C/n$ in absolute value (Step 6). So the variance over the data and the
partition is the average of the conditional variances, up to a term that is at most $C/n$ after multiplication by $n$. The
variance law \eqref{eq:ridge-law} follows by averaging over the partition.
\end{remark}

\subsection{Proofs of the corollaries}
\label{app:b-corollaries}

\begin{proof}\textbf{of Corollary~\ref{cor:ratio}.}
Put $v_0:=2R^2+c_4(\eps)+\calK$, the limit of the naive term.

\textbf{Step 1 (lower bound for $v_0$).} We have $c_4(\eps)=\Var(\eps^2)-2\sigma^4$ and $\calK\ge-2B^2$ (item (iii) of
Proposition~\ref{prop:b-kurt}). Also $R\ge\vsig^2$, and $R^2-\vsig^4=\vsig^4\bigl[(1-\delta)^{-2}-1\bigr]\ge2\delta\vsig^4$. So
\[
  v_0\ge2\vsig^4+4\delta\vsig^4+\Var(\eps^2)-2\sigma^4-2B^2 .
\]
With $2\vsig^4=2\sigma^4+4\sigma^2B+2B^2$ the right side is $\Var(\eps^2)+4\sigma^2B+4\delta\vsig^4$.

\textbf{Step 2 (the ratio).} By Theorem~\ref{thm:ridge}, $\Ebar g^2=v_0+O(n^{-1/2})$ and
$n\,\E(\CV-\Errfold)^2=\Ebar g^2+c_\infty+O(n^{-1/2})$, with $c_\infty=4\vsig^4\delta/(1-s\delta)^3\le C$. Let $n$ be so large
that the error term of part (i) of Theorem~\ref{thm:ridge} is at most $c/2$, where $c>0$ is the assumed lower bound of $v_0$.
Then $\Ebar g^2\ge c/2$, and
\[
  \frac{n\,\E(\CV-\Errfold)^2}{\Ebar g^2}=1+\frac{c_\infty}{\Ebar g^2}+O(n^{-1/2})=1+\frac{c_\infty}{v_0}+O(n^{-1/2}),
\]
because $|1/\Ebar g^2-1/v_0|\le|v_0-\Ebar g^2|/(c^2/2)$. (For the finitely many smaller $n$ the statement is not claimed.)

\textbf{Step 3.} Since $\vsig^4=R^2(1-\delta)^2$,
\[
  \frac{c_\infty}{v_0}=\frac{4\delta(1-\delta)^2R^2}{(1-s\delta)^3\,(2R^2+c_4(\eps)+\calK)}
  =\frac{4\delta(1-\delta)^2}{(2+k_r)(1-s\delta)^3},\qquad k_r=\frac{c_4(\eps)+\calK}{R^2}.
\]

\textbf{Step 4 (Gaussian case).} For a Gaussian design $\nu_{4,a}=3$ for all $a$, so $\calK=0$. For Gaussian noise
$c_4(\eps)=0$. Then $k_r=0$ and the factor $4/(2+k_r)$ is $2$.

\textbf{Step 5 ($k_r$ as a kurtosis).} Let $r_i$ be the held-out residual of a point $i$ of fold $k$, and
$e=\betahat_k-\betastar$. By the consequence stated after the proof of Proposition~\ref{prop:b-second},
$\E r_i^4=\E g_i^2+\E R_e^2$, and $\E r_i^2=\E R_e$. By part (i) of Theorem~\ref{thm:ridge} and
Proposition~\ref{prop:b-resid} (overlap 1),
\[
  \E g_i^2=v_0+O(m^{-1/2}),\qquad\E R_e^2=R^2+O(m^{-1/2}),\qquad\E R_e=R+O(m^{-1/2}).
\]
Here $R$ is bounded below by a positive number that depends only on $c$ and on the constants. Indeed, if $\sigma>0$ then
$R\ge\sigma^2$. If $\sigma=0$ then $c_4(\eps)=0$ and $c\le v_0\le2R^2+(\nu_4-3)^{+}B^2\le(\nu_4+2)R^2$. So
\begin{align*}
  \frac{\E r_i^4}{(\E r_i^2)^2}-3&=\frac{v_0+R^2}{R^2}-3+O(m^{-1/2})\\
  &=\frac{c_4(\eps)+\calK}{R^2}+O(m^{-1/2})=k_r+O(m^{-1/2}).
\end{align*}
\end{proof}

\begin{proof}\textbf{of Corollary~\ref{cor:loo}.}
Here $K=n$, $F_i=\{i\}$, $T_i=\{1,\dots,n\}\setminus\{i\}$, $m_k=m=n-1$, $s=(n-2)/(n-1)$, and all the folds have one point. In
the notation of Lemma~\ref{lem:b-risk-stab} (with $m=n-1$), the leave-one-out model is
$\betahat_{(i)}=\betahat(T_i,\lambda)$, and the model fitted on all the data is
\begin{align*}
  \betahat&=(X^{\T}X/n+\lambda I)^{-1}X^{\T}y/n=\bigl(X^{\T}X/m+(\lambda n/m)I\bigr)^{-1}X^{\T}y/m\\
  &=\betahat\bigl(\{1,\dots,n\},\lambda(1+1/m)\bigr).
\end{align*}

\textbf{Part (a).} We have
\begin{align*}
  R(\betahat)-R(\betahat_{(i)})
  &=\bigl[R(\betahat(\{1,\dots,n\},\lambda(1+1/m)))-R(\betahat(\{1,\dots,n\},\lambda))\bigr]\\
  &\quad+\bigl[R(\betahat(T_i\cup\{i\},\lambda))-R(\betahat(T_i,\lambda))\bigr].
\end{align*}
The first bracket is at most $C/m$ in $L^2$ by Lemma~\ref{lem:b-risk-stab}(ii) (the set has $m+1$ rows and both penalties are
within $2\lambda/m$ of $\lambda$). The second is at most $C/m$ in $L^2$ by Lemma~\ref{lem:b-risk-stab}(i). So
$\Lnorm{\ErrXY-R(\betahat_{(i)})}{2}\le C/n$ for every $i$, and
\[
  \Lnorm{\ErrXY-\Errfold}{2}\le\frac1n\sum_i\Lnorm{\ErrXY-R(\betahat_{(i)})}{2}\le\frac Cn .
\]

\textbf{Part (b).} As in Step 6 of the proof of Theorem~\ref{thm:ridge}, with $V=\Errfold-\ErrXY$,
\[
  n\,\bigl|\E(\CV-\ErrXY)^2-\E(\CV-\Errfold)^2\bigr|\le Cn^{-1/2}.
\]
By Theorem~\ref{thm:ridge} (equal folds),
\[
  n\,\E(\CV-\Errfold)^2=\Ebar g^2+\frac{4\vsig^4\delta}{(1-s\delta)^3}+O(n^{-1/2}),\qquad s=1-\frac{1}{n-1}.
\]
Replace $s$ by 1. The derivative of $s\mapsto\delta/(1-s\delta)^3$ is $3\delta^2/(1-s\delta)^4\le3/c_\lambda^4$, so the change
is at most $C/n$. The second form of part (b) follows from part (i) of Theorem~\ref{thm:ridge}. By
Lemma~\ref{lem:b-fixed-m}, the quantities $\delta$, $\vsig^2$, $R$, $\calK$ computed with $m=n-1$ and with $m=n$ differ by at
most $C/n$.

\textbf{Part (c).} Divide the formula of part (b) by $\Ebar g^2$, exactly as in the proof of Corollary~\ref{cor:ratio} (which
uses only $\Ebar g^2=v_0+O(n^{-1/2})$ and $v_0\ge c$, and holds for $n$ larger than $n_0$). With
$v_0=2R^2+c_4(\eps)+\calK$, the ratio is
\begin{align*}
  1+\frac{4\vsig^4\delta}{(1-\delta)^3v_0}+O(n^{-1/2})
  &=1+\frac{4\delta(1-\delta)^2}{(2+k_r)(1-\delta)^3}+O(n^{-1/2})\\
  &=1+\frac{4\delta}{(2+k_r)(1-\delta)}+O(n^{-1/2}).
\end{align*}
For $k_r=0$ it is $1+2\delta/(1-\delta)=(1+\delta)/(1-\delta)$.
\end{proof}

\begin{proof}\textbf{of Proposition~\ref{prop:refined}.}
Part (a) is Step 8 of the proof of Theorem~\ref{thm:ridge}, which rests on Proposition~\ref{prop:b-product-refined}; parts (b)
and (c) are comments (i) and (iii) of Remark~\ref{rem:b-comments}.
\end{proof}

\begin{proof}\textbf{of Proposition~\ref{prop:stability}.}
It is Proposition~\ref{prop:b-stability} with $(S_1,\lambda_1)=(T_k\setminus\{j\},\lambda m_k/m)$, together with part (ii) of
Theorem~\ref{thm:ridge} for the ratio \eqref{eq:ridge-stab-ratio}.
\end{proof}

\subsection{Remarks}
\label{app:b-remarks}

\begin{remark}[Uniformity in $K$, up to $K=n$]
\label{rem:b-uniform}
The number of folds enters the proof through $m=n(1-1/K)\ge n/2$, through the overlap $s$, which lies in $[0,1)$, and through
the number of pairs and the weights of Steps 4 and 6 of the proof of Theorem~\ref{thm:ridge}, which are bounded uniformly
($\vartheta$ lies in $[0,1/4]$ and $\sum_k|c_k|\le K/(2n)$). In Propositions~\ref{prop:b-one} to~\ref{prop:b-product} the
overlap $o$ enters through $|S_0|/m$, where $S_0=S_1\cap S_2$, through factors $o\le1$ in numerators ($o\,t_\Upsilon$ in
\eqref{eq:b-3-12}, $o\delta$ in \eqref{eq:b-2-6}) and through the denominator $1-o\delta\ge1-\delta\ge c_\lambda$. All of
these are bounded uniformly in $o\in[0,1]$. For $K=n$ two leave-one-out models share $n-2=sm$ rows; the sets
$S_1=S_2=\{1,\dots,n\}\setminus\{i,j\}$ coincide, $P=Q$, and the proof of Proposition~\ref{prop:b-product} applies without
any change. There is no separate argument for leave-one-out. The uniformity is for a fixed $\lambda$.
\end{remark}

\begin{remark}[The error term when $\delta$ is close to 1]
\label{rem:b-threshold}
With $\lambda$ fixed, $\delta$ cannot approach 1: $\delta\le1-c_\lambda$ with $c_\lambda=\lambda/(\lambda+2r_{\max}\gamma)$
(Lemma~\ref{lem:b-fixed}(c)). So ``$\delta\to1$'' requires $\lambda\to0$. It then happens at an effective interpolation threshold
of the fold models: when the number of eigenvalues of $\Sigma$ that are not small compared with $\mu$ is close to $m$. For
$\Sigma=I$ this means $p/m\to1$, and there $1-\delta$ is of order $\lambda^{1/2}$. For a spectrum that is not bounded below it
can happen at any $p/m$. For example, take $p/m=2$, with $m$ eigenvalues equal to 1 and $m$ equal to $t$, and $\lambda=t^2$.
This gives $\delta=0.834$, $0.980$, $0.998$ for $t=10^{-2}$, $10^{-4}$, $10^{-6}$, while $\Sigma=I$ with the same $p/m$ gives
$\delta$ close to $0.5$.

The constant $C$ of Theorem~\ref{thm:ridge} is bounded by a polynomial in $\lambda^{-1/2}$, of a degree $A$ that we did not
track. So along a sequence $\lambda_n\to0$ the theorem is guaranteed to be informative if $\lambda_n^{-A/2}n^{-1/2}\to0$; this is
a sufficient condition, because $C$ is only an upper bound. The ridgeless estimator and the exact threshold are not covered.

For the limit formula itself the following holds by calculus. For fixed $K$ ($s<1$) the cross term stays bounded as
$\delta\to1$, since $4\vsig^4\delta/(1-s\delta)^3\to4\vsig^4/(1-s)^3$, while the naive term $2\vsig^4/(1-\delta)^2$ diverges; so
the ratio tends to 1. For leave-one-out the ratio $(1+\delta)/(1-\delta)$ diverges. The two limits $\delta\to1$ and $K\to n$ do
not commute, and near the threshold the cross term for large $K$ is of order $(1-\delta)^{-3}$, larger than the naive term.
\end{remark}

\begin{remark}[Moments]
\label{rem:b-moments}
Propositions~\ref{prop:b-one}, \ref{prop:b-two} and~\ref{prop:b-resid} use the fourth moments of the design only (and, for
Proposition~\ref{prop:b-resid}, the fourth moment of the noise). The eighth moments of the design are used in Step 1d and
Step 3a of the proof of Proposition~\ref{prop:b-product} (hence also in Steps R1 and R2 of the proof of
Proposition~\ref{prop:b-product-refined}, and in Proposition~\ref{prop:b-stability}); in Step 2c of the proof of
Proposition~\ref{prop:b-kurt} (hence also in part (iii) of Step R0); and in Lemma~\ref{lem:b-risk-stab}. The noise needs four
moments, which is also what $\E g^2<\infty$ needs. We conjecture that $4+\epsilon$ moments of the design suffice.
\end{remark}

\begin{remark}[The rate]
\label{rem:b-rate}
In the proof, the rate $n^{-1/2}$ has three sources: the fluctuation of one leverage $h_t$ around $\hlev$
(Propositions~\ref{prop:b-one} and~\ref{prop:b-two}), the bound of the leverage correction $\Xi$ in Frobenius norm (Steps 3a
and 4 of the proof of Proposition~\ref{prop:b-product}), and the bilinear forms in $\betastar$, which do fluctuate at the scale
$m^{-1/2}$. We do not claim that this rate is optimal for the error in Theorem~\ref{thm:ridge}.
\end{remark}

\begin{remark}[When the cross term is informative]
\label{rem:b-informative}
The error of the refined cross term is small relative to the cross term when $(1+\tr\Sigma)/(n^{1/2}\dftwo)\to0$ and
$\crefined(s)$ has one of the lower bounds of comment (iii) of Remark~\ref{rem:b-comments}, with $\vsig^2$ (respectively
$\sigma^2$, for the bounds in terms of $\sigma^4$) bounded away from zero. It is false that this holds whenever $\dftwo$ is
bounded. The condition on the trace can fail, and so can the lower bound, as two examples show.

\emph{First example: the lower bound fails.} Take $p=1$, $\Sigma=1$, a Rademacher design, $\sigma=0$, $\betastar=1$ and $s>0$. Then
$x^2=1$, so every centred loss vanishes and the cross term is zero, while
$\crefined(s)=(4\vsig^4\dftwo/m)\bigl((1-s\delta)^{-3}-2(1-s\delta)^{-2}+1\bigr)$ is not zero for large $n$.

\emph{Second example: the trace is too large.} Take $p=m$ (an integer) and $\Sigma=m^{-1/2}I$. Then
$\dfone(\mu)/m=m^{-1/2}/(m^{-1/2}+\mu)\to0$, so $\mu\to\lambda$, and $\dftwo(\mu)=(m^{-1/2}+\mu)^{-2}\to\lambda^{-2}$ is bounded.
But $\tr\Sigma=m^{1/2}$, so
\[
  \frac{1+\tr\Sigma}{n^{1/2}\,\dftwo(\mu)}=\frac{1+m^{1/2}}{n^{1/2}\,\dftwo(\mu)}
\]
does not vanish, because $m\ge n/2$. Here the error bound of Proposition~\ref{prop:refined}(a) and the first term of
$\crefined(s)$ are both of order $1/n$ (when $\vsig^2$ is bounded below), so the bound gives no small relative error.

In detail:
\begin{enumerate}[label=(\alph*),leftmargin=*]
\item The bound \eqref{eq:b-2-8}, the law \eqref{eq:ridge-law} and part (ii) of Theorem~\ref{thm:ridge} have an additive error
$Cn^{-1/2}$, and the cross term $4\vsig^4\delta/(1-s\delta)^3$ is at most $C\delta$. They give the cross term with a relative
error $Cn^{-1/2}/(\vsig^4\delta)$: small when $\delta$ is bounded away from 0, useless when $\delta$ is of order $n^{-1/2}$ or
less.
\item By comment (i) of Remark~\ref{rem:b-comments},
$|\crefined(s)-4\vsig^4\delta/(1-s\delta)^3|\le C\vsig^4/m$, while $4\vsig^4\delta/(1-s\delta)^3\ge4\vsig^4\dftwo/m$. So the
simple formula differs from $\crefined(s)$ by a relative amount at most $C/\dftwo$. If $\vsig^2$ is bounded below, it is the
leading term of the cross term as soon as $\dftwo=m\delta$ tends to infinity and $(1+t_\Sigma)/(n^{1/2}\dftwo)\to0$ (so that
part (a) of Proposition~\ref{prop:refined} is itself accurate). The quantity that must grow is $\dftwo(\mu)$, the effective
number of parameters; a large $p$ is not enough.
\item Let $\tr\Sigma$ be bounded and $\dftwo$ be bounded and bounded below (for example $p$ fixed and $\Sigma$ fixed and
non-zero). Then the three terms of $\crefined(s)$ are at most of order $1/n$, and in general of the same order. The simple
formula has, in general, a relative error that does not vanish, of either sign (it is exact when $\bar u=0$, since then
$E_{\bar u}=0$). In this regime the cross term is at most of order $1/n$. So, for the weighted target (or for equal folds) and
when $\Ebar g^2$ is bounded below,
\[
  \frac{n\,\E(\CV-\Errw)^2}{\Ebar g^2}=1+\frac{\crefined(s)}{\Ebar g^2}+O(n^{-3/2}).
\]
The naive variance is right at first order, as in fixed dimension, and the correction of order $1/n$ is
$\crefined(s)/\Ebar g^2$. Since $\delta\to0$ and $1-s\delta\to1$, $\crefined(s)$ is then
$(4/m)\tr\bigl((J\Cov(\zeta\bar r))^2\bigr)$ up to $O(1/m^2)$: the product of two first-order influences of ridge, which
contains the fourth moments of the design.
\item As for which fourth moments enter, recall that
$E_{\bar u}=\bar u\bar u^{\T}+\diag\bigl((\nu_{4,a}-3)\bar u_a^2\bigr)$. It vanishes when the limiting bias $\bar u$ is zero (for
example $\betastar=0$). For a Gaussian design it is $\bar u\bar u^{\T}$, not zero: even then $\crefined$ has a term of order
$1/m$ beyond the simple formula. The part special to non-Gaussian entries is the diagonal one. For a bias on one coordinate the
extra terms are of the size described in comment (iv) of Remark~\ref{rem:b-comments}.
\end{enumerate}
\end{remark}

\begin{remark}[Covariance and stability: the bound of Kumar et al.]
\label{rem:b-kumar}
Write $\mathrm{ls}:=\E(D_1-D'_1)^2$ for the replace-one stability of the centred loss. By
Proposition~\ref{prop:b-stability}, for fixed $\lambda$,
\[
  \mathrm{ls}=\frac{8\vsig^4\delta}{(1-\delta)^3\,m}+O(m^{-3/2}),
\]
which is of exact order $1/n$ when $\delta$ and $\vsig^2$ are bounded below. Theorem~1 of \citet{kumar2013near} is stated for
the variance of the cross-validation estimate. A step in its proof bounds the covariance of the held-out losses of two folds by
this stability, through the Cauchy--Schwarz inequality. By part (ii) of Theorem~\ref{thm:ridge}, when $\delta$ and $\vsig^2$ are
bounded below,
\[
  \frac{\Cov(g_i,g_j)}{\mathrm{ls}}=\frac12\Bigl(\frac{1-\delta}{1-s\delta}\Bigr)^{3}+O(n^{-1/2}).
\]
So at leave-one-out the ratio of the covariance to this bound tends to one half. Their inequality holds for every value of the
stability and stays true here. A sharper inequality, \eqref{eq:ridge-half-bound}, holds for equal folds and a permutation-invariant
rule, and it is the one that is attained in the limit at leave-one-out, with the factor $((1-\delta)/(1-s\delta))^3$ for
smaller $K$.
\end{remark}

\begin{proof}\textbf{of the inequality \eqref{eq:ridge-half-bound}.}
Let $i$, $j$ lie in different folds, let $\bW$ be the data without $z_i$ and $z_j$, and put
$a_i=\E[g_i\mid\bW,z_i]$, $d_i=g_i-a_i$, and similarly $a_j$, $d_j$.

\textbf{Step 1.} Given $(\bW,z_j)$, the point $z_i$ is independent of the fold model that predicts it, so
$\E[g_i\mid\bW,z_j]=0$. Hence $\E[g_i\mid\bW]=0$ and therefore $\E[a_i\mid\bW]=0$. The same holds for $a_j$.

\textbf{Step 2.} Since $a_i$ is a function of $(\bW,z_i)$ and $z_i$ is independent of $(\bW,z_j)$,
$\E[a_i\mid\bW,z_j]=\E[a_i\mid\bW]=0$, so $\E[a_ia_j]=0$.

\textbf{Step 3.} Also $\E[d_j\mid\bW,z_i]=\E[g_j\mid\bW,z_i]-\E[a_j\mid\bW,z_i]=0$, so $\E[a_id_j]=0$. By symmetry
$\E[d_ia_j]=0$.

\textbf{Step 4.} Therefore $\E[g_ig_j]=\E[d_id_j]\le\bigl(\E d_i^2\,\E d_j^2\bigr)^{1/2}=\E d_i^2$. The equality uses the equal
folds and the invariance of the rule, as in part (d) of Proposition~\ref{prop:identity}.

\textbf{Step 5.} Finally $\E d_i^2=\E\Var(g_i\mid\bW,z_i)$. Given $(\bW,z_i)$, the only randomness left in $g_i$ is $z_j$, and
an independent copy of $z_j$ gives an independent copy of $g_i$. So $\E d_i^2=\mathrm{ls}/2$.
\end{proof}

\begin{remark}[The condition of Theorem 3 of Bayle et al.\ fails]
\label{rem:b-bayle}
\citet{bayle2020crossvalidation} study the target $\Errfold$ with the naive variance, and give three theorems. Theorem 1
assumes an asymptotic linearity condition and uniform integrability. Theorem 2 gives a sufficient condition for the first of
these: the loss stability is $o(\sigma_n^2/n)$. Theorem 3 gives another sufficient condition, which for a bounded number of
folds reads $\sigma_n^{-2}\Var_z\bigl(h_n(z)-\bar h_n(z)\bigr)\to0$ in probability for some function $\bar h_n$, where
$h_n(z)$ is the loss at $z$ and $\Var_z$ is over a new point $z$. Their $\sigma_n^2$ is the variance of $\bar h_n(z)$ at a
new point. In Theorem 2 the function $\bar h_n$ is the conditional expectation of the loss given the point. Then $\sigma_n^2$ is
not $\E g^2$ in the proportional regime, but $\sigma_n^2\le\E g^2\le C$ (their Proposition 2). In Theorem 3 the function
$\bar h_n$ is arbitrary, and $\sigma_n^2$ may be unbounded; the proof below treats this case separately.
Since $n\,\mathrm{ls}$ is bounded below, the condition of Theorem 2 fails when $\delta$ and $\vsig^2$ are bounded below. The
condition of Theorem 3 fails as well, for every number of folds: the display \textup{(\ref{eq:ridge-bayle3})} of Section~\ref{sec:ridge} holds, and it
implies the failure. The proof follows.
\end{remark}

\begin{proof}
Take two fits on disjoint training sets of $m$ points each (enlarge the sample if needed), with errors $e_1$, $e_2$ and losses
$h_n^{(1)}$, $h_n^{(2)}$ at a new point $z$. For $b=1,2$ let $g_b=h_n^{(b)}(z)-\E[h_n^{(b)}(z)\mid e_b]$,
$u_b=\Sigma^{1/2}e_b$ and $R_b=\sigma^2+e_b^{\T}\Sigma e_b$.

\textbf{Step 1.} Lemma~\ref{lem:b-second-two} gives $\E[g_1g_2\mid e_1,e_2]$, and Proposition~\ref{prop:b-second} gives
$\E[g_b^2\mid e_b]$. In $\Var_z(h_n^{(1)}-h_n^{(2)})=\E[g_1^2+g_2^2-2g_1g_2\mid e_1,e_2]$ the terms $c_4(\eps)$ cancel, and
\begin{align*}
  \Var_z\bigl(h_n^{(1)}(z)-h_n^{(2)}(z)\bigr)={}&2R_1^2+2R_2^2-4\bigl(\sigma^2+e_1^{\T}\Sigma e_2\bigr)^2\\
  &+\sum_a(\nu_{4,a}-3)\,\bigl(u_{1,a}^2-u_{2,a}^2\bigr)^2 .
\end{align*}

\textbf{Step 2.} Write $u_{b,a}=-\bar u_a+d_{b,a}$, as in the proof of Proposition~\ref{prop:b-kurt}. There
$\E d_{b,a}^2\le C/m$ and $\E d_{b,a}^4\le C/m^2$. So
\[
  \sum_a\E\bigl(u_{1,a}^2-u_{2,a}^2\bigr)^2\le C\sum_a\Bigl[\bar u_a^2\,\E(d_{1,a}^2+d_{2,a}^2)
  +\E(d_{1,a}^4+d_{2,a}^4)\Bigr]\le C/m .
\]
The kurtosis term therefore tends to 0 in $L^1$.

\textbf{Step 3.} By Proposition~\ref{prop:b-resid} at overlap 1, $R_b\to R=\vsig^2/(1-\delta)$ in $L^2$; at overlap 0,
$\sigma^2+e_1^{\T}\Sigma e_2\to\vsig^2$ in $L^2$. (The limits mean that the $L^2$ distance tends to 0.) Hence, in $L^1$,
\[
  \Var_z\bigl(h_n^{(1)}(z)-h_n^{(2)}(z)\bigr)-4R^2\,\delta(2-\delta)\to0,
\]
since $4R^2-4\vsig^4=4R^2\,[1-(1-\delta)^2]$. This is the display \textup{(\ref{eq:ridge-bayle3})}. Its limit is bounded below
when $\delta$ and $\vsig^2$ are.

\textbf{Step 4 (a lower bound for $V_1$).} Let $\bar h_n$ be any fixed function (it may depend on
$n$, but not on the data) with $\sigma_n^2=\Var_z(\bar h_n(z))$ finite and positive, and put $V_b=\Var_z(h_n^{(b)}(z)-\bar h_n(z))$. Then $\Var_z(h_n^{(1)}-h_n^{(2)})\le2V_1+2V_2$. By Step 3 there is a
constant $c>0$ such that $2V_1+2V_2\ge4c$ with probability tending to 1. On this event $V_1\ge c$ or $V_2\ge c$. Since $V_1$ and
$V_2$ have the same law,
\[
  \liminf_n\Prob(V_1\ge c)\ge\tfrac12 .
\]

Suppose now that $\sigma_n^{-2}V_1\to0$ in probability. Every sequence has a subsequence along which $\sigma_n$ is bounded or
tends to infinity. We show that both cases are impossible.

\textbf{Step 5 ($\sigma_n$ bounded).} If $\sigma_n^2\le A$ along the subsequence, then
$\Prob(\sigma_n^{-2}V_1\ge c/A)\ge\Prob(V_1\ge c)$, and the lower limit of this probability is at least $1/2$. This contradicts
the assumption.

\textbf{Step 6 ($\sigma_n\to\infty$).} The square root of $\Var_z$ satisfies the triangle inequality. Apply it to
$\bar h_n=h_n^{(1)}-(h_n^{(1)}-\bar h_n)$:
\[
  \sigma_n\le\bigl(\Var_z(h_n^{(1)}(z))\bigr)^{1/2}+V_1^{1/2},\qquad\text{so}\qquad
  \frac{V_1^{1/2}}{\sigma_n}\ge1-\frac{\bigl(\Var_z(h_n^{(1)}(z))\bigr)^{1/2}}{\sigma_n}.
\]
Here $\Var_z(h_n^{(1)}(z))=\E[g_1^2\mid e_1]$ has a bounded mean, by Proposition~\ref{prop:b-second} and
Lemma~\ref{lem:b-apriori}. So it is bounded in probability, and the last fraction tends to 0 in probability. The same
inequality with the roles of $\bar h_n$ and $h_n^{(1)}-\bar h_n$ exchanged gives the matching upper bound. Hence
$\sigma_n^{-2}V_1\to1$ in probability, which again contradicts the assumption. So the condition of Theorem 3 for a bounded number of
folds fails for every choice of $\bar h_n$.

\textbf{Step 7 (any number of folds).} Put $X_n=\sigma_n^{-1}V_1^{1/2}$. For a general number of folds, Theorem 3 asks for one of
two conditions. The first is $\max(K^{q/2},K^{1-q/2})\,\E X_n^q\to0$ for some $q\in(0,2]$. The second is
$\E\min(K,\sqrt K\,X_n)\to0$. The maximum is at least one, and $\min(K,\sqrt K\,x)\ge\min(1,x)$ for $x\ge0$. So each condition
implies that $X_n\to0$ in probability. Steps 4 to 6 exclude this. They hold for any sequence of numbers of folds, because the
constants in Steps 2 and 3 do not depend on $K$. So, when $\delta$ and $\vsig^2$ are bounded below, Theorem 3 does not apply for
any $K$.
\end{proof}

\begin{remark}[The theorem of Austern and Zhou; sufficient conditions]
\label{rem:b-austern}
\citet{austern2025asymptotics} assume, among other conditions, that the replace-one difference of the loss itself is
$o(n^{-1/2})$ in $L^2$ (Theorem~1, condition $H_2$).\footnote{The numbering of the theorem and of the condition is that of the
arXiv version (arXiv:2001.11111v2), in which we read the hypotheses.} The second moment of the centred difference is at most that of the uncentred one, because the
difference of the risks is a conditional mean. So the failure of the condition for the centred loss implies its failure for
the loss itself.

The conditions of Bayle et al.\ and of Austern and Zhou are sufficient conditions, and there is no contradiction: in the
proportional regime with $\delta$ bounded below they do not apply, and their failure alone says nothing about the conclusions
of those theorems. What shows that the naive variance misses a term here is Theorem~\ref{thm:ridge}. When $\delta\to0$ the
stability is of smaller order than $1/n$, and the excess of Theorem~\ref{thm:ridge} vanishes as well.
\end{remark}
}{}

\providecommand{\bMbar}{\overline{M}}
\providecommand{\cG}{Assumption~\ref{ass:clt}(G)}
\providecommand{\cL}{Assumption~\ref{ass:clt}(L)}
\section{Proofs for Section~\ref{sec:inference}}\label{app:clt}

This appendix proves the central limit theorem for $K$-fold cross-validation of ridge regression and the coverage
statements. The argument is as follows. The variance of the statistic is bounded below by a constant, by using only the
independence of the points. The statistic is then written as an explicit smooth function of a Gaussian vector, with one
resolvent for all folds. Along any line, each of its building blocks has derivatives of explicit orders in operator norm.
Hence the gradient is of order $1$ and the Hessian of order $n^{-1/2}$ in operator norm, for every realisation. A
second-order Poincar\'e inequality then gives normality. For smooth images of Gaussians one more quantity, a per-point
gradient, has to be bounded. Coverage follows from the consistency of the naive variance and of the estimated index.

\subsection{Notation, setting and assumptions}\label{app:clt-setting}

\paragraph{Symbols local to this appendix.}
The statistic is $\Un:=\sqrt n\,(\CV-\Errfold)$ and $\vn^2:=\Var(\Un)$. The bounds of the gradient and of the Hessian of
$\Un$ are $G_1$ and $G_2$. Sans-serif letters denote three objects whose names would otherwise collide:
$\mathsf P:=MX^\T$, $\mathsf D:=(I-H_{\mathrm{bd}})^{-1}$ and $\mathsf r:=(I-H)y$ (all defined in
Lemma~\ref{lem:c-shortcut}). We write $\vsig^2:=\sigma^2+B$, where $B$ is the bias energy of ridge. The fold size is
$\fsize=n/K$. Sans-serif letters with a numerical index, such as $\mathsf d_1$ or $\mathsf g_1$, denote the explicit
bounds of Lemma~\ref{lem:c-table}. The coordinate index of the design is $a$; the letter $s$ is the shared fraction.

\paragraph{Data and folds.}
The data are $z_i=(x_i,y_i)$, $i=1,\dots,n$, with $x_i\in\R^p$, $y_i\in\R$ and
\[
x_i=\Sigma^{1/2}\zeta_i,\qquad y_i=x_i^\T\betastar+\eps_i,\qquad \eps_i=\sigma\xi_i .
\]
Let $Z$ be the $n\times p$ matrix with rows $\zeta_i^\T$, let $X=Z\Sigma^{1/2}$ be the design matrix, $\xi=(\xi_1,\dots,\xi_n)$,
$\eps=\sigma\xi$ and $y=X\betastar+\eps$. All the randomness is collected in $\omega=(Z,\xi)$, a point of $\R^N$ with
$N=np+n$. The folds $F_1,\dots,F_K$ are a deterministic partition of $\{1,\dots,n\}$ into $K$ sets of the same size
$\fsize=n/K$, where $2\le K\le n$ and $K$ divides $n$ ($K=n$ is leave-one-out). The training set $T_k$ is the complement
of $F_k$. Its size is $m=n-\fsize=n(1-1/K)$. Note that $n/2\le m<n$ and $\fsize\le m$. Unequal folds are discussed in
Remark~\ref{rem:c-unequal}.

\paragraph{Estimator and statistic.}
Let $X_k$ ($m\times p$) and $y_k$ collect the points of $T_k$. For $\lambda>0$,
\[
\betahat_k=(X_k^\T X_k/m+\lambda I)^{-1}X_k^\T y_k/m,\qquad e_k=\betahat_k-\betastar .
\]
For $i\in F_k$ the held-out residual is $r_i=y_i-x_i^\T\betahat_k=\eps_i-x_i^\T e_k$ and the loss is $L_i=r_i^2$. The risk
of the fold model is $R_k=R(\betahat_k)=\sigma^2+e_k^\T\Sigma e_k$, and the centred loss is $g_i=L_i-R_k$. Then
\begin{align*}
\CV&=\frac1n\sum_i L_i, & \Errfold&=\frac1K\sum_k R_k, &
\Un&=\sqrt n\,(\CV-\Errfold)=n^{-1/2}\sum_i g_i .
\end{align*}
Each $g_i$ has mean zero given the training set of its fold. Hence $\E\Un=0$ and
$\vn^2=n\Var(\CV-\Errfold)=\E\Un^2$.

\paragraph{Assumptions (a reminder).}
The following conditions are those of Section~\ref{sec:inference}. We label the size conditions (S).
\begin{itemize}[leftmargin=*]
\item[(S)] $\Sigma$ is deterministic, symmetric and positive semi-definite with $\opnorm{\Sigma}\le r_{\max}$. Also
$\norm{\betastar}\le C_\beta$, $\lambda>0$, $p\le\gamma n$ and $\sigma>0$. There is no lower bound on $p/n$ and none on the
spectrum of $\Sigma$.
\item[(G)] \cG{}: the $N$ coordinates of $\omega=(Z,\xi)$ are independent standard Gaussian variables.
\item[(L)] \cL{}: the $N$ coordinates of $\omega$ are independent. The design coordinate $\zeta_{ia}$ (row $i$, column $a$)
has the form $u_a(G)$, and the noise coordinate $\xi_i$ has the form $u_0(G)$, with $G$ standard Gaussian. The functions
$u_0,u_1,\dots,u_p$ are twice continuously differentiable with $\abs{u'}\le c_1$ and $\abs{u''}\le c_2$ on $\R$. They may
depend on the column $a$ but \emph{not} on the row $i$, and $c_1,c_2$ are common to all of them. Each coordinate has mean
$0$ and variance $1$. So the vectors $\zeta_1,\dots,\zeta_n$ are i.i.d., and so are $\xi_1,\dots,\xi_n$. We put
$\varpi:=\Var(\xi_1^2)=\E\xi^4-1>0$.
\end{itemize}
\cG{} is the case $u(x)=x$, $c_1=1$, $c_2=0$, $\varpi=2$ of \cL. The uniform law on $[-\sqrt3,\sqrt3]$ is of the form
in (L), with $u=\sqrt3(2\Phi-1)$ and $\Phi$ the standard Gaussian distribution function. Under (S), each of the two cases
implies (R1) to (R4) of Assumption~\ref{ass:ridge}: the rows are i.i.d.; the entries of a row are independent with mean
$0$ and variance $1$; their eighth moments are bounded by a constant that depends only on $c_1$ (they are sub-Gaussian,
see Section~\ref{app:clt-tools}); the noise is i.i.d., independent of the design, and has four moments. The setting of
Section~\ref{sec:ridge} also asks for folds whose sizes differ by at most one (true here). Some proofs of
Section~\ref{app:ridge} assume $n\ge16$. For $n<16$ the statements below hold after enlarging $C$ (see Step~0 in the proof of Theorem~\ref{thm:coverage}).

\paragraph{Constants.}
$C$ denotes a positive number depending only on $(\lambda,r_{\max},C_\beta,\sigma,\gamma)$ under \cG, and also on
$(c_1,c_2,\varpi)$ under \cL. It never depends on $n$, $p$, $K$, the partition, $\Sigma$ (beyond $r_{\max}$) or
$\betastar$ (beyond $C_\beta$). As a function of $\lambda$, $C$ is bounded by a polynomial in $\lambda^{1/2}$ and
$\lambda^{-1/2}$. Positive powers of $\lambda$ occur, for example through the bound $\mathsf r_0$ of
Lemma~\ref{lem:c-table}. $C$ also depends on $1/\sigma$, and under (L) on $1/\varpi$, through the lower bound
\eqref{eq:c-2-1} of the variance. The growth for large $\lambda$ comes from the bounds and not from the statistic: for
example $\norm{\lambda XM\betastar}\le\sqrt m\,a_XC_\beta$ also holds, because $\opnorm{\lambda M}\le1$. We do not use
this.

\paragraph{Deterministic quantities of ridge.}
They are used only in the coverage theorem, in the proof of Lemma~\ref{lem:index} and in \eqref{eq:c-2-1c}. Let
$\mu>0$ solve $\mu\,(1-\dfone(\mu)/m)=\lambda$, where $\mathrm{df}_q(\mu)=\tr\Sigma^q(\Sigma+\mu)^{-q}$. Put
$\hlev=\mu/\lambda-1$, $\bMbar=(1+\hlev)(\Sigma+\mu)^{-1}$, $\delta=\dftwo(\mu)/m$,
$B=\mu^2\betastar^\T\Sigma(\Sigma+\mu)^{-2}\betastar$, $\vsig^2=\sigma^2+B$, $R=\vsig^2/(1-\delta)$ and
$s=(K-2)/(K-1)$. Lemma~\ref{lem:b-fixed}(c) gives
$1-\delta\ge\lambda/\mu\ge c_\lambda$, with $c_\lambda=\lambda/(\lambda+2r_{\max}\gamma)$. The
ridge law in the Gaussian case is
\[
\rho^2(\delta,K):=1+\frac{2\delta(1-\delta)^2}{(1-s\delta)^3}.
\]

\subsection{External tools}\label{app:clt-tools}

The main tool is the second-order Poincar\'e inequality of \citet{chatterjee2009fluctuations} (Definition~2.1 and
Theorem~2.2).\footnote{The definition and theorem numbers quoted from this paper are those of its arXiv version (0705.1224v2). The
numbering of the journal version may differ.} Let $\mathcal L(c_1,c_2)$ be the class of laws of $u(G)$, where $G$ is standard Gaussian and $u$ is twice
continuously differentiable with $\abs{u'}\le c_1$ and $\abs{u''}\le c_2$. The standard Gaussian law is in
$\mathcal L(1,0)$, and the uniform law on the unit interval is in $\mathcal L((2\pi)^{-1/2},(2\pi e)^{-1/2})$. The total
variation distance $\dtv$ is the supremum of $\abs{\Prob(X\in A)-\Prob(Y\in A)}$ over Borel sets $A$ (no factor $2$).

\begin{theorem}[\citealp{chatterjee2009fluctuations}]\label{thm:c-chatterjee}
Let $\omega=(\omega_1,\dots,\omega_N)$ be independent, each with a law in $\mathcal L(c_1,c_2)$. Let $h\in C^2(\R^N)$ and
let $Y=h(\omega)$ have a finite fourth moment and variance $\sigma_Y^2$. Put
\begin{align*}
\varkappa_0&=\Bigl(\E\sum_j\Bigl|\frac{\partial h}{\partial\omega_j}(\omega)\Bigr|^4\Bigr)^{1/2}, &
\varkappa_1&=\bigl(\E\norm{\nabla h(\omega)}^4\bigr)^{1/4}, &
\varkappa_2&=\bigl(\E\opnorm{\nabla^2h(\omega)}^4\bigr)^{1/4}.
\end{align*}
Let $N_Y$ be a normal variable with the mean and variance of $Y$. Then
\begin{equation}\label{eq:c-1-1}
\dtv(Y,N_Y)\le\frac{2\sqrt5\,\bigl(c_1c_2\varkappa_0+c_1^3\varkappa_1\varkappa_2\bigr)}{\sigma_Y^2}.
\end{equation}
For independent standard Gaussian coordinates ($c_1=1$, $c_2=0$) this reads
$\dtv(Y,N_Y)\le2\sqrt5\,\varkappa_1\varkappa_2/\sigma_Y^2$.
\end{theorem}

The derivatives in \eqref{eq:c-1-1} are taken with respect to the coordinates $\omega_j$ themselves, at the point
$\omega$. The total variation distance does not change under a common bijective rescaling. So \eqref{eq:c-1-1} bounds
$\dtv(\Un/\vn,\Normal(0,1))$ when $\E\Un=0$.

We also use two standard facts on sub-Gaussian matrices and vectors \citep{vershynin2018high}.
\begin{itemize}[leftmargin=*]
\item \emph{Norm of a matrix} (Theorem~4.4.5). An $n\times p$ matrix $A$ with independent mean-zero entries of
sub-Gaussian norm at most $K_0$ satisfies $\opnorm{A}\le C'K_0(\sqrt n+\sqrt p+t)$ with probability at least
$1-2\exp(-t^2)$, for every $t\ge0$ ($C'$ absolute). Consequently $\E\opnorm{A}^q\le C(q,K_0)(\sqrt n+\sqrt p)^q$ for every
$q$.
\item \emph{Linear forms} (Propositions~2.5.2 and~2.6.1). If $\zeta$ has independent mean-zero coordinates of sub-Gaussian
norm at most $K_0$ and $\mathsf a$ is a fixed vector, then
$\E\abs{\mathsf a^\T\zeta}^q\le(C'\sqrt q\,K_0\norm{\mathsf a})^q$ for every $q\ge1$.
\end{itemize}
Under (L) a coordinate $u(G)$ is a $c_1$-Lipschitz function of a Gaussian with mean zero. So it is sub-Gaussian with norm
at most $C'c_1$, by Gaussian concentration of Lipschitz functions. Under (G), $K_0$ is an absolute constant.

\subsection{Bounds for the variance}\label{app:clt-variance}

\begin{proposition}[Variance bounds]\label{prop:c-variance}
Assume (S). Assume that $\zeta_1,\dots,\zeta_n$ are independent, that each $\zeta_i$ has independent coordinates with mean
$0$, variance $1$ and finite fourth moments, and that $\eps_i=\sigma\xi_i$ with $\xi_1,\dots,\xi_n$ i.i.d., independent of
the design, $\E\xi=0$, $\E\xi^2=1$, $\E\xi^4<\infty$ (and $\varpi=\Var(\xi_1^2)$). Then for every $n$ and every
$K\in\{2,\dots,n\}$ dividing $n$,
\begin{equation}\label{eq:c-2-1}
\vn^2=n\Var(\CV-\Errfold)\ge\Var(\eps_1^2)=\sigma^4\varpi
\end{equation}
($=2\sigma^4$ for Gaussian noise). Under \cG{} or (L) also $\vn^2\le c_1^2\,\E G_1^2\le C$, with $G_1$ of
Proposition~\ref{prop:c-hessian}.

Suppose in addition that the vectors $\zeta_i$ are identically distributed. Let $e$ be the error vector $e_k$ of one fold
model (its law does not depend on $k$, because the folds have equal sizes and the points are i.i.d.), let $\bar e=\E e$
and $q_n:=\bar e^\T\Sigma\bar e$. Then
\begin{align}
&\vn^2\ge\sigma^4\varpi+4\sigma^2q_n; \label{eq:c-2-1a}\\
&\text{under (G):}\quad\vn^2\ge2(\sigma^2+q_n)^2; \label{eq:c-2-1b}\\
&\text{under (G) or (L):}\quad\abs{q_n-B}\le Cn^{-1/2},
\quad\text{so under (G)}\quad\vn^2\ge2\vsig^4-Cn^{-1/2}. \label{eq:c-2-1c}
\end{align}
The constant $C$ of \eqref{eq:c-2-1c} does not depend on $1/\sigma$. The bound \eqref{eq:c-2-1b} does not degenerate when
$\sigma\to0$, if the bias $q_n$ stays bounded below.
\end{proposition}

\begin{proof}
Write $S_n=\sum_lg_l$, so that $\Un=n^{-1/2}S_n$ and $\vn^2=\Var(S_n)/n$.

\textbf{Step 0} ($S_n$ is square integrable). For $l\in F_k$, $e_k$ is independent of $(x_l,\eps_l)$. By assumption
$\E\norm{x_l}^4<\infty$ and $\E\eps_l^4<\infty$. Also $\E\norm{e_k}^4<\infty$, because
$\norm{e_k}\le C_\beta+\norm{\eps}/(2\sqrt{\lambda m})$ (line~\ref{it:c-B10} of Lemma~\ref{lem:c-table}) and
$\E\eps^4<\infty$. So $\E r_l^4<\infty$, $\E g_l^2<\infty$ for every $l$, and $\E S_n^2<\infty$.

\textbf{Step 1} (first-order Hoeffding projection). Let $w_1,\dots,w_n$ be independent random elements and $Y$ a
square-integrable function of them. Put $Y_i=\E[Y\mid w_i]-\E Y$. Then $\Var Y\ge\sum_i\Var(Y_i)$.

To prove this, note that the $Y_i$ are centred and independent, so $\E[Y_iY_j]=0$ for $i\ne j$. Also
\[
\E[YY_i]=\E\bigl[\E[Y\mid w_i]\,Y_i\bigr]=\E[(Y_i+\E Y)Y_i]=\E Y_i^2 .
\]
So $\E[(Y-\E Y-\sum_jY_j)Y_i]=\E Y_i^2-\E Y_i^2=0$ for every $i$. Hence $Y-\E Y$ is $\sum_jY_j$ plus a remainder that is
orthogonal to every $Y_i$, and $\Var Y=\sum_j\E Y_j^2+\E(\text{remainder}^2)\ge\sum_j\Var(Y_j)$.

\textbf{Step 2} (the projection of $S_n$ on the point $z_i$). Fix $i$, in fold $k$. We claim that
$\E[S_n\mid z_i]=\E[g_i\mid z_i]$.

Take $l\ne i$ in the same fold $k$. Then $g_l$ is a function of $z_l$ and of the points of $T_k$, and $z_i$ is none of
them. So $g_l$ is independent of $z_i$ and $\E[g_l\mid z_i]=\E g_l=0$.

Take $l$ in another fold $k'$. Then $i$ is in $T_{k'}$. Let $\mathcal D'$ be the data of $T_{k'}$. The point $z_l$ is
independent of $\mathcal D'$, and $g_l$ is the centred loss of $z_l$ under a model computed from $\mathcal D'$. So
$\E[g_l\mid\mathcal D']=0$. Since $z_i$ is part of $\mathcal D'$,
$\E[g_l\mid z_i]=\E\bigl[\E[g_l\mid\mathcal D']\mid z_i\bigr]=0$.

Only the term $l=i$ remains.

\textbf{Step 3} (the variance of the projection). Put $e=e_k$. It is independent of $z_i$, and $\E\norm e^2<\infty$. Let
$\bar e=\E e$ and $\Omega=\E[ee^\T]$. Then
\[
g_i=(\eps_i-x_i^\T e)^2-\sigma^2-e^\T\Sigma e
=(\eps_i^2-\sigma^2)-2\eps_ix_i^\T e+\bigl(x_i^\T ee^\T x_i-\tr(\Sigma ee^\T)\bigr).
\]
Take the conditional expectation given $z_i$, which integrates $e$ out:
\[
\E[g_i\mid z_i]=\phi_1+\phi_2+\phi_3,
\]
where
\begin{align*}
\phi_1&=\eps_i^2-\sigma^2, & \phi_2&=-2\eps_ix_i^\T\bar e, & \phi_3&=x_i^\T\Omega x_i-\tr(\Sigma\Omega).
\end{align*}
Each $\phi_j$ has mean zero, because $\E x_ix_i^\T=\Sigma$. The three terms are uncorrelated:
\begin{itemize}[leftmargin=*]
\item $\E[\phi_1\phi_2]=-2\,\E[\eps^3-\sigma^2\eps]\,\E[x^\T\bar e]=0$, because $\E x=0$ and $\eps$ is independent of $x$;
\item $\E[\phi_1\phi_3]=\E[\phi_1]\,\E[\phi_3]=0$, because $\eps$ is independent of $x$;
\item $\E[\phi_2\phi_3]=-2\,\E[\eps]\,\E\bigl[x^\T\bar e\,(x^\T\Omega x-\tr(\Sigma\Omega))\bigr]=0$.
\end{itemize}
So $\Var(\E[g_i\mid z_i])=\Var(\phi_1)+\Var(\phi_2)+\Var(\phi_3)\ge\Var(\eps_i^2)$.

\textbf{Step 4.} By Steps~1 to~3, $\Var(S_n)\ge\sum_i\Var(\E[g_i\mid z_i])\ge n\Var(\eps_1^2)$. Divide by $n$ to get
\eqref{eq:c-2-1}.

\textbf{Step 5} (upper bound under (G) or (L)). The Gaussian Poincar\'e inequality
\citep{boucheron2013concentration} says that $\Var F(G)\le\E\norm{\nabla F(G)}^2$ for a smooth function $F$ of a standard
Gaussian vector $G$. Under (L), $\omega=u(G)$ coordinatewise. By the chain rule, the gradient of $\Un(u(G))$ with respect
to $G$ has norm at most $c_1\norm{\nabla\Un(\omega)}$. With \eqref{eq:c-2-4} this gives $\vn^2\le c_1^2\E G_1^2$, and
$\E G_1^2\le C$ by Step~1 in the proof of Theorem~\ref{thm:clt}. This proves the first part.

\medskip
We now prove the second part. The points are i.i.d.\ and the folds have equal sizes. So the law of $e=e_k$, and with it
$\bar e$, $\Omega$ and $q_n=\bar e^\T\Sigma\bar e=\norm{\Sigma^{1/2}\bar e}^2$, are the same for all folds.

\textbf{Step 6} (the term $\phi_2$). The variables $x_i$ and $\eps_i$ are independent, $\E\eps_i^2=\sigma^2$ and
$\E x_ix_i^\T=\Sigma$. So
\[
\Var(\phi_2)=4\,\E[\eps_i^2]\,\E[(x_i^\T\bar e)^2]=4\sigma^2\bar e^\T\Sigma\bar e=4\sigma^2q_n .
\]
Step~3 gives $\Var(\E[g_i\mid z_i])\ge\Var(\phi_1)+\Var(\phi_2)=\sigma^4\varpi+4\sigma^2q_n$ for every $i$. As in Step~4,
this is \eqref{eq:c-2-1a}.

\textbf{Step 7} (the term $\phi_3$ for a Gaussian design). Put $Q:=\Sigma^{1/2}\Omega\Sigma^{1/2}$ and
$\mathsf a:=\Sigma^{1/2}\bar e$. Then $\phi_3=\zeta_i^\T Q\zeta_i-\tr Q$, and $\zeta_i$ is a standard Gaussian vector. In
an orthonormal basis of eigenvectors of the symmetric matrix $Q$, the form $\zeta_i^\T Q\zeta_i$ is a sum of independent
variables, each an eigenvalue times a squared standard Gaussian. Each squared standard Gaussian has variance $2$. So
$\Var(\phi_3)=2\tr(Q^2)$.

The matrix $\Omega-\bar e\bar e^\T$ is the covariance matrix of $e$, so it is positive semi-definite. Hence
$Q-\mathsf a\mathsf a^\T$ is positive semi-definite. Therefore
\[
\tr(Q^2)\ge\tr(Q\,\mathsf a\mathsf a^\T)\ge\tr(\mathsf a\mathsf a^\T\mathsf a\mathsf a^\T)=\norm{\mathsf a}^4=q_n^2 .
\]
Both inequalities use $\tr(N_1N_2)\ge0$ for positive semi-definite $N_1,N_2$: the first with $N_1=Q$,
$N_2=Q-\mathsf a\mathsf a^\T$, the second with $N_1=Q-\mathsf a\mathsf a^\T$, $N_2=\mathsf a\mathsf a^\T$.

So $\Var(\phi_3)\ge2q_n^2$. For Gaussian noise $\Var(\phi_1)=2\sigma^4$. The sum of the three variances is at least
$2\sigma^4+4\sigma^2q_n+2q_n^2=2(\sigma^2+q_n)^2$. As in Step~4, this is \eqref{eq:c-2-1b}.

\textbf{Step 8} (the size of $q_n$). Let $n\ge16$. For $n<16$, \eqref{eq:c-2-1c} holds after enlarging $C$, since $q_n$ and
$B$ are at most $r_{\max}C_\beta^2$ by the bounds below. Let $M_k=(X_k^\T X_k/m+\lambda I)^{-1}$. By
line~\ref{it:c-B10} of Lemma~\ref{lem:c-table}, $e_k=-\lambda M_k\betastar+M_kX_k^\T\eps_k/m$. The noise is independent of
the design and has mean zero, so $\bar e=-\lambda(\E M_k)\betastar$.

Put $\bar{\mathsf a}:=-\lambda\bMbar\betastar$. We have $\lambda\bMbar=\lambda(1+\hlev)(\Sigma+\mu)^{-1}=\mu(\Sigma+\mu)^{-1}$,
so
\[
\bar{\mathsf a}^\T\Sigma\bar{\mathsf a}=\mu^2\betastar^\T\Sigma(\Sigma+\mu)^{-2}\betastar=\vsig^2-\sigma^2=B .
\]

Put $d:=(\E M_k-\bMbar)\betastar$. If $d\ne0$, let $v=d/\norm d$ and $\Theta=\betastar v^\T$. This is a deterministic
matrix with trace norm $\norm{\betastar}\norm v\le C_\beta$, and
\[
\norm d=v^\T(\E M_k-\bMbar)\betastar=\E\tr(\Theta M_k)-\tr(\Theta\bMbar).
\]
By Proposition~\ref{prop:b-one}(b), $\norm d\le Cm^{-1/2}$. Also $\opnorm{\lambda M_k}\le1$ and
$\opnorm{\lambda\bMbar}\le1$, so $\norm{\bar e}\le C_\beta$ and $\norm{\bar{\mathsf a}}\le C_\beta$. Hence
\[
\abs{q_n-B}=\abs{(\bar e-\bar{\mathsf a})^\T\Sigma(\bar e+\bar{\mathsf a})}\le\lambda\norm d\,r_{\max}\,2C_\beta\le
Cm^{-1/2}\le Cn^{-1/2}.
\]
With \eqref{eq:c-2-1b} and $\sigma^2+B=\vsig^2$,
\[
\vn^2\ge2\bigl(\vsig^2+(q_n-B)\bigr)^2\ge2\vsig^4-4\vsig^2\abs{q_n-B}\ge2\vsig^4-Cn^{-1/2}.
\]
This is \eqref{eq:c-2-1c}.
\end{proof}

\begin{remark}
The lower bound \eqref{eq:c-2-1} keeps only the part of the variance that is carried by the noise of the point itself.
It is in general far from sharp, but it has no approximation in it. The lower bound $2\sigma^4$ is used for
Theorem~\ref{thm:clt}, and \eqref{eq:c-2-1b} gives its second part (Remark~\ref{rem:c-second-form}).
\end{remark}

\subsection{The block shortcut}\label{app:clt-shortcut}

All folds can be handled with one auxiliary resolvent. Put, with the normalisation $m$ for all objects,
\begin{align*}
A&=X^\T X/m+\lambda I, & M&=A^{-1}, & \mathsf P&=MX^\T, & H&=X\mathsf P/m,\\
\betahat&=\mathsf Py/m, & \widehat e&=\betahat-\betastar, & \mathsf r&=(I-H)y. &&
\end{align*}
Here $\betahat$ is an auxiliary object: ridge on all $n$ points with the penalty $m\lambda$. It is not the refit of the main
text.

\begin{lemma}[Block shortcut]\label{lem:c-shortcut}
Let $P_k$ be the $n\times n$ diagonal projector on the coordinates of $F_k$, let $H_{\mathrm{bd}}=\sum_kP_kHP_k$ be the
block-diagonal part of $H$, $\mathsf D=(I-H_{\mathrm{bd}})^{-1}$ and $r_{\mathrm{bl}}=\mathsf D\mathsf r$. Then
$I-H_{\mathrm{bd}}$ is positive definite, and for every $k$
\begin{equation}\label{eq:c-2-2}
P_kr_{\mathrm{bl}}=\text{the vector of the held-out residuals }r_i,\ i\in F_k,\qquad
\betahat_k=\betahat-\mathsf PP_kr_{\mathrm{bl}}/m .
\end{equation}
So $r_{\mathrm{bl}}=r=(r_1,\dots,r_n)$, and with $g_k:=\mathsf PP_kr$,
\begin{equation}\label{eq:c-2-3}
\Un=n^{-1/2}\Bigl(\norm r^2-n\sigma^2-\fsize\sum_ke_k^\T\Sigma e_k\Bigr),\qquad e_k=\widehat e-g_k/m .
\end{equation}
\end{lemma}

(The vector $g_k$ carries a fold index; it is not the centred loss $g_i$ of a point.)

\begin{proof}
\textbf{Step 1} ($I-H_{\mathrm{bd}}$ is positive definite). By the identity
$X(X^\T X/m+\lambda)^{-1}=(XX^\T/m+\lambda)^{-1}X$, we have $H=(XX^\T/m)(XX^\T/m+\lambda I)^{-1}$. Its eigenvalues are
$w/(w+\lambda)$, where $w\ge0$ are the eigenvalues of $XX^\T/m$, and $w\le\opnorm X^2/m=a_X^2$ with
$a_X:=\opnorm X/\sqrt m$. So $0\le H\le\vartheta I$ in the Loewner order, with $\vartheta=a_X^2/(a_X^2+\lambda)<1$. Then
$P_kHP_k\le\vartheta P_k$ for each $k$, so $H_{\mathrm{bd}}\le\vartheta I$ and $I-H_{\mathrm{bd}}\ge(1-\vartheta)I$. In
particular
\begin{equation}\label{eq:c-3-1}
\opnorm{\mathsf D}\le\frac1{1-\vartheta}=1+\frac{a_X^2}{\lambda}.
\end{equation}

\textbf{Step 2} (the fold estimator). Fix $k$ and write $F=F_k$. Let $X_F$ ($\fsize\times p$) and $y_F$ be the rows of $F$,
let $H_{FF}=X_FMX_F^\T/m$ be the block of $H$, let $\mathsf r_F$ be the coordinates of $\mathsf r$ in $F$, and let
$r_F:=(I-H_{FF})^{-1}\mathsf r_F$ be the coordinates of $r_{\mathrm{bl}}$ in $F$. The matrix of fold $k$ is
$A_k:=X_k^\T X_k/m+\lambda I=A-X_F^\T X_F/m$, and $X_k^\T y_k=X^\T y-X_F^\T y_F$. Put
$\beta':=\betahat-MX_F^\T r_F/m$. Using $AM=I$ and $X_FMX_F^\T/m=H_{FF}$,
\begin{align*}
A_k\beta'
&=A\betahat-X_F^\T r_F/m-X_F^\T X_F\betahat/m+X_F^\T H_{FF}r_F/m\\
&=X^\T y/m-\frac1mX_F^\T\bigl[X_F\betahat+(I-H_{FF})r_F\bigr] &&(\text{since }A\betahat=X^\T y/m)\\
&=X^\T y/m-\frac1mX_F^\T\bigl[X_F\betahat+\mathsf r_F\bigr]\\
&=X^\T y/m-X_F^\T y_F/m &&(\text{since }\mathsf r_F=y_F-X_F\betahat)\\
&=X_k^\T y_k/m .
\end{align*}
The matrix $A_k$ is invertible and $A_k\betahat_k=X_k^\T y_k/m$ by definition. So $\beta'=\betahat_k$. This is the second
claim of \eqref{eq:c-2-2}, because $MX_F^\T r_F=\mathsf PP_kr_{\mathrm{bl}}$.

\textbf{Step 3} (the held-out residuals). We have
\[
y_F-X_F\betahat_k=y_F-X_F\betahat+X_FMX_F^\T r_F/m=\mathsf r_F+H_{FF}r_F=(I-H_{FF})r_F+H_{FF}r_F=r_F .
\]
This is the first claim of \eqref{eq:c-2-2}.

\textbf{Step 4} (the statistic). First, $\sum_iL_i=\norm r^2$. Second, summing the risk of the fold of $i$ over $i$ gives
$\fsize\sum_k(\sigma^2+e_k^\T\Sigma e_k)=n\sigma^2+\fsize\sum_ke_k^\T\Sigma e_k$. So
$\sum_ig_i=\norm r^2-n\sigma^2-\fsize\sum_ke_k^\T\Sigma e_k$, which is \eqref{eq:c-2-3}.
\end{proof}

\subsection{Derivatives along a line}\label{app:clt-table}

Fix $\omega$ and a direction $u=(U,\mathsf w)$, with $U$ an $n\times p$ matrix, $\mathsf w\in\R^n$ and
$\frob U^2+\norm{\mathsf w}^2=1$. Along the line $\omega+tu$ the design is $X+tV$ with $V=U\Sigma^{1/2}$, the noise is
$\eps+t\sigma\mathsf w$, and the labels are $y+t\dot y$ with $\dot y=V\betastar+\sigma\mathsf w$. A dot denotes $d/dt$ at
$t=0$, and two dots the second derivative. $X$ and $y$ are affine in $t$, so their second derivatives vanish. Since
$\opnorm V\le\frob V\le r_{\max}^{1/2}\frob U$,
\begin{align*}
\opnorm V&\le r_{\max}^{1/2}, & \norm{\dot y}&\le\mathsf y_1:=r_{\max}^{1/2}C_\beta+\sigma, &
\opnorm X&=a_X\sqrt m, & \norm y&\le\sqrt m\,\mathsf y_0,
\end{align*}
where $a_X:=\opnorm X/\sqrt m$, $a_\eps:=\norm\eps/\sqrt m$ and $\mathsf y_0:=a_XC_\beta+a_\eps$.

The following abbreviations are functions of the two numbers $a_X,a_\eps$, increasing in both. Put
$\mathsf x:=a_X/\lambda^{1/2}$ and
\begin{align*}
\mathsf p_1&=\frac{r_{\max}^{1/2}}{\lambda}(1+\mathsf x), &
\mathsf p_2&=\frac{r_{\max}}{\lambda^{3/2}}(1+2\mathsf x)^2,\\
\mathsf h_1&=\Bigl(\frac{r_{\max}}{\lambda}\Bigr)^{1/2}\bigl(\tfrac12+\mathsf x+\mathsf x^2\bigr), &
\mathsf h_2&=\frac{r_{\max}}{\lambda}\bigl(2+2\mathsf x+\mathsf x(1+2\mathsf x)^2\bigr),\\
\mathsf d_0&=1+\mathsf x^2,\qquad \mathsf d_1=\mathsf d_0^2\mathsf h_1, &
\mathsf d_2&=2\mathsf d_0^3\mathsf h_1^2+\mathsf d_0^2\mathsf h_2,\\
\mathsf r_0&=\lambda^{1/2}C_\beta/2+a_\eps,\qquad \mathsf r_1=\mathsf h_1\mathsf y_0+\mathsf y_1, &
\mathsf r_2&=\mathsf h_2\mathsf y_0+2\mathsf h_1\mathsf y_1,\\
r_0&=\mathsf d_0\mathsf r_0,\qquad r_1=\mathsf d_1\mathsf r_0+\mathsf d_0\mathsf r_1, &
r_2&=\mathsf d_2\mathsf r_0+2\mathsf d_1\mathsf r_1+\mathsf d_0\mathsf r_2,\\
\mathsf e_0&=C_\beta+\frac{a_\eps}{2\lambda^{1/2}},\qquad
\mathsf e_1=\mathsf p_1\mathsf y_0+\frac{\mathsf y_1}{2\lambda^{1/2}}, &
\mathsf e_2&=\mathsf p_2\mathsf y_0+2\mathsf p_1\mathsf y_1,
\end{align*}
\begin{align*}
\mathsf g_1^2&=2\mathsf p_1^2r_0^2+\frac{r_1^2}{2\lambda}, &
\mathsf g_2^2&=3\mathsf p_2^2r_0^2+12\mathsf p_1^2r_1^2+\frac{3r_2^2}{4\lambda}.
\end{align*}

\begin{lemma}[Table of derivative bounds]\label{lem:c-table}
For every $\omega$ and every unit direction $u$, the following bounds hold for the norm of each object, of its first
derivative and of its second derivative (operator norm for matrices, Euclidean norm for vectors). In
line~\ref{it:c-B9} the bounds are for the sum over $k$ of the squared norms, and in line~\ref{it:c-B10} for the maximum
over $k$.
\begin{enumerate}[label=\textup{(B\arabic*)},leftmargin=*]
\item\label{it:c-B1} $M=A^{-1}$: value $1/\lambda$.
\item\label{it:c-B2} $A$: first derivative $2r_{\max}^{1/2}a_X/\sqrt m$; second derivative $2r_{\max}/m$.
\item\label{it:c-B3} $\mathsf P=MX^\T$: value $\sqrt m/(2\lambda^{1/2})$; first $\mathsf p_1$; second
$\mathsf p_2/\sqrt m$.
\item\label{it:c-B4} $H=X\mathsf P/m$: value $1$; first $\mathsf h_1/\sqrt m$; second $\mathsf h_2/m$.
\item\label{it:c-B5} $\mathsf D=(I-H_{\mathrm{bd}})^{-1}$: value $\mathsf d_0$; first $\mathsf d_1/\sqrt m$; second
$\mathsf d_2/m$.
\item\label{it:c-B6} $\mathsf r=(I-H)y$: value $\sqrt m\,\mathsf r_0$; first $\mathsf r_1$; second $\mathsf r_2/\sqrt m$.
\item\label{it:c-B7} $r=\mathsf D\mathsf r$: value $\sqrt m\,r_0$; first $r_1$; second $r_2/\sqrt m$.
\item\label{it:c-B8} $\widehat e=\mathsf Py/m-\betastar$: value $\mathsf e_0$; first $\mathsf e_1/\sqrt m$; second
$\mathsf e_2/m$.
\item\label{it:c-B9} $g_k=\mathsf PP_kr$, sum over $k$ of squared norms: first derivative $m\,\mathsf g_1^2$; second
derivative $\mathsf g_2^2$.
\item\label{it:c-B10} $e_k=\widehat e-g_k/m$, maximum over $k$: value $\mathsf e_0$.
\end{enumerate}
\end{lemma}

The reading of the table is that each derivative gains a factor $m^{-1/2}$. The folds appear in two places. In
line~\ref{it:c-B5}, taking the block-diagonal part does not increase the operator norm. So line~\ref{it:c-B7} bounds the
derivative of the whole vector $r$, for all folds jointly, and no factor $K$ or $\sqrt K$ appears. In line~\ref{it:c-B9}
the sum over $k$ is a sum of squares.

\begin{proof}
We go through the lines one by one.

\textbf{Line~\ref{it:c-B1}.} Since $A\ge\lambda I$, we have $\opnorm M\le1/\lambda$.

\textbf{Line~\ref{it:c-B2}.} We have $A(t)=(X+tV)^\T(X+tV)/m+\lambda I$. So $\dot A=(V^\T X+X^\T V)/m$ and
$\ddot A=2V^\T V/m$. Hence $\opnorm{\dot A}\le2\opnorm V\opnorm X/m\le2r_{\max}^{1/2}a_X/\sqrt m$ and
$\opnorm{\ddot A}\le2\opnorm V^2/m\le2r_{\max}/m$. From $MA=I$ we get $\dot M=-M\dot AM$.

\textbf{Line~\ref{it:c-B3}, value.} We have
$\mathsf P\mathsf P^\T=MX^\T XM=mM(A-\lambda I)M=m(M-\lambda M^2)$. Its eigenvalues are $m(w-\lambda)/w^2$, with
$w\ge\lambda$ an eigenvalue of $A$, and $(w-\lambda)/w^2\le1/(4\lambda)$. So $\opnorm{\mathsf P}^2\le m/(4\lambda)$.

\textbf{Line~\ref{it:c-B3}, first derivative.} We have
$\dot{\mathsf P}=\dot MX^\T+MV^\T=-M\dot A\mathsf P+MV^\T$. Moreover
\begin{equation}\label{eq:c-3-2}
\opnorm{M\dot A\mathsf P}\le\frac1\lambda\cdot\frac{2r_{\max}^{1/2}a_X}{\sqrt m}\cdot\frac{\sqrt m}{2\lambda^{1/2}}
=\frac{r_{\max}^{1/2}}{\lambda}\,\mathsf x ,
\end{equation}
and $\opnorm{MV^\T}\le r_{\max}^{1/2}/\lambda$. The sum is $\mathsf p_1$.

\textbf{Line~\ref{it:c-B3}, second derivative.} Differentiate $\dot{\mathsf P}=-M\dot A\mathsf P+MV^\T$ once more ($V$ is
constant):
\[
\ddot{\mathsf P}=-\dot M\dot A\mathsf P-M\ddot A\mathsf P-M\dot A\dot{\mathsf P}+\dot MV^\T .
\]
Insert $\dot M=-M\dot AM$ and $\dot{\mathsf P}=-M\dot A\mathsf P+MV^\T$:
\[
\ddot{\mathsf P}=2M\dot AM\dot A\mathsf P-M\ddot A\mathsf P-2M\dot AMV^\T .
\]
By \eqref{eq:c-3-2} and $a_X=\mathsf x\lambda^{1/2}$,
\[
\opnorm{M\dot A(M\dot A\mathsf P)}\le\frac1\lambda\cdot\frac{2r_{\max}^{1/2}a_X}{\sqrt m}\cdot
\frac{r_{\max}^{1/2}}{\lambda}\mathsf x=\frac{2r_{\max}\mathsf x^2}{\lambda^{3/2}\sqrt m}.
\]
Also
\begin{align*}
\opnorm{M\ddot A\mathsf P}&\le\frac1\lambda\cdot\frac{2r_{\max}}{m}\cdot\frac{\sqrt m}{2\lambda^{1/2}}
=\frac{r_{\max}}{\lambda^{3/2}\sqrt m},\\
\opnorm{M\dot AMV^\T}&\le\frac1\lambda\cdot\frac{2r_{\max}^{1/2}a_X}{\sqrt m}\cdot\frac1\lambda\cdot r_{\max}^{1/2}
=\frac{2r_{\max}\mathsf x}{\lambda^{3/2}\sqrt m}.
\end{align*}
Summing with the factors $2,1,2$ gives
$(r_{\max}/\lambda^{3/2})(4\mathsf x^2+1+4\mathsf x)/\sqrt m=\mathsf p_2/\sqrt m$.

\textbf{Line~\ref{it:c-B4}.} The value was bounded in Step~1 of the proof of Lemma~\ref{lem:c-shortcut}
($0\le H\le\vartheta I$ with $\vartheta<1$). For the first derivative, $\dot H=(V\mathsf P+X\dot{\mathsf P})/m$, so
\[
\opnorm{\dot H}\le\Bigl(r_{\max}^{1/2}\frac{\sqrt m}{2\lambda^{1/2}}+a_X\sqrt m\,\mathsf p_1\Bigr)\Big/m .
\]
Here $a_X\mathsf p_1=\mathsf x\lambda^{1/2}(r_{\max}^{1/2}/\lambda)(1+\mathsf x)
=(r_{\max}/\lambda)^{1/2}(\mathsf x+\mathsf x^2)$. So $\opnorm{\dot H}\le\mathsf h_1/\sqrt m$. For the second derivative,
$\ddot H=(2V\dot{\mathsf P}+X\ddot{\mathsf P})/m$, so
\[
\opnorm{\ddot H}\le\bigl(2r_{\max}^{1/2}\mathsf p_1+a_X\sqrt m\,\mathsf p_2/\sqrt m\bigr)/m .
\]
Now $2r_{\max}^{1/2}\mathsf p_1=(r_{\max}/\lambda)(2+2\mathsf x)$ and
$a_X\mathsf p_2=(r_{\max}/\lambda)\,\mathsf x(1+2\mathsf x)^2$. So $\opnorm{\ddot H}\le\mathsf h_2/m$.

\textbf{Line~\ref{it:c-B5}.} The value is \eqref{eq:c-3-1}. For any $n\times n$ matrix $Q$, the block-diagonal part
$Q_{\mathrm{bd}}=\sum_kP_kQP_k$ satisfies $\opnorm{Q_{\mathrm{bd}}}\le\opnorm Q$, because for a vector $x$,
\[
\norm{Q_{\mathrm{bd}}x}^2=\sum_k\norm{P_kQP_kx}^2\le\opnorm Q^2\sum_k\norm{P_kx}^2=\opnorm Q^2\norm x^2 .
\]
The projectors $P_k$ do not depend on $t$, so the derivatives of $H_{\mathrm{bd}}$ are $(\dot H)_{\mathrm{bd}}$ and
$(\ddot H)_{\mathrm{bd}}$. From $\mathsf D(I-H_{\mathrm{bd}})=I$ we get
$\dot{\mathsf D}=\mathsf D(\dot H)_{\mathrm{bd}}\mathsf D$, so
$\opnorm{\dot{\mathsf D}}\le\mathsf d_0^2\mathsf h_1/\sqrt m$. Differentiating again,
\begin{align*}
\ddot{\mathsf D}
&=\dot{\mathsf D}(\dot H)_{\mathrm{bd}}\mathsf D+\mathsf D(\ddot H)_{\mathrm{bd}}\mathsf D
+\mathsf D(\dot H)_{\mathrm{bd}}\dot{\mathsf D}\\
&=2\mathsf D(\dot H)_{\mathrm{bd}}\mathsf D(\dot H)_{\mathrm{bd}}\mathsf D+\mathsf D(\ddot H)_{\mathrm{bd}}\mathsf D,
\end{align*}
so $\opnorm{\ddot{\mathsf D}}\le(2\mathsf d_0^3\mathsf h_1^2+\mathsf d_0^2\mathsf h_2)/m$.

\textbf{Line~\ref{it:c-B6}.} We have $(I-H)X=X-XMX^\T X/m=X(I-M(A-\lambda I))=\lambda XM$. So
$\mathsf r=(I-H)(X\betastar+\eps)=\lambda XM\betastar+(I-H)\eps$. Now
$\norm{\lambda XM\betastar}\le\lambda\,(\sqrt m/(2\lambda^{1/2}))\,C_\beta$, and
$\norm{(I-H)\eps}\le\norm\eps=\sqrt m\,a_\eps$ (since $0\le I-H\le I$). So $\norm{\mathsf r}\le\sqrt m\,\mathsf r_0$.
Next, $\dot{\mathsf r}=-\dot Hy+(I-H)\dot y$, so
$\norm{\dot{\mathsf r}}\le(\mathsf h_1/\sqrt m)\sqrt m\,\mathsf y_0+\mathsf y_1=\mathsf r_1$. Finally,
$\ddot{\mathsf r}=-\ddot Hy-2\dot H\dot y$ (as $\ddot y=0$), so
$\norm{\ddot{\mathsf r}}\le(\mathsf h_2/m)\sqrt m\,\mathsf y_0+2(\mathsf h_1/\sqrt m)\mathsf y_1=\mathsf r_2/\sqrt m$.

\textbf{Line~\ref{it:c-B7}.} First, $\norm r\le\opnorm{\mathsf D}\norm{\mathsf r}$. Then
$\dot r=\dot{\mathsf D}\mathsf r+\mathsf D\dot{\mathsf r}$, so
\[
\norm{\dot r}\le(\mathsf d_1/\sqrt m)\sqrt m\,\mathsf r_0+\mathsf d_0\mathsf r_1=r_1 .
\]
And $\ddot r=\ddot{\mathsf D}\mathsf r+2\dot{\mathsf D}\dot{\mathsf r}+\mathsf D\ddot{\mathsf r}$, so
\[
\norm{\ddot r}\le(\mathsf d_2/m)\sqrt m\,\mathsf r_0+2(\mathsf d_1/\sqrt m)\mathsf r_1+\mathsf d_0\mathsf r_2/\sqrt m
=r_2/\sqrt m .
\]

\textbf{Line~\ref{it:c-B8}.} We have $\mathsf PX/m=MX^\T X/m=I-\lambda M$. So
$\widehat e=\mathsf P(X\betastar+\eps)/m-\betastar=-\lambda M\betastar+\mathsf P\eps/m$, and
\[
\norm{\widehat e}\le C_\beta+\frac{1}{2(\lambda m)^{1/2}}\sqrt m\,a_\eps=\mathsf e_0 .
\]
The first derivative is $(\dot{\mathsf P}y+\mathsf P\dot y)/m$, with norm at most
\[
\Bigl(\mathsf p_1\sqrt m\,\mathsf y_0+\sqrt m\,\mathsf y_1/(2\lambda^{1/2})\Bigr)\Big/m=\mathsf e_1/\sqrt m .
\]
The second derivative is $(\ddot{\mathsf P}y+2\dot{\mathsf P}\dot y)/m$, with norm at most
\[
\bigl((\mathsf p_2/\sqrt m)\sqrt m\,\mathsf y_0+2\mathsf p_1\mathsf y_1\bigr)/m=\mathsf e_2/m .
\]

\textbf{Line~\ref{it:c-B9}.} We have $\dot g_k=\dot{\mathsf P}P_kr+\mathsf PP_k\dot r$. By
$(a+b)^2\le2a^2+2b^2$,
\[
\norm{\dot g_k}^2\le2\mathsf p_1^2\norm{P_kr}^2+\frac{m}{2\lambda}\norm{P_k\dot r}^2 .
\]
Sum over $k$, using $\sum_k\norm{P_kx}^2=\norm x^2$:
\[
\sum_k\norm{\dot g_k}^2\le2\mathsf p_1^2mr_0^2+\frac{m}{2\lambda}r_1^2=m\,\mathsf g_1^2 .
\]
Next, $\ddot g_k=\ddot{\mathsf P}P_kr+2\dot{\mathsf P}P_k\dot r+\mathsf PP_k\ddot r$. By
$(a+b+c)^2\le3(a^2+b^2+c^2)$,
\[
\norm{\ddot g_k}^2\le\frac{3\mathsf p_2^2}{m}\norm{P_kr}^2+12\mathsf p_1^2\norm{P_k\dot r}^2
+\frac{3m}{4\lambda}\norm{P_k\ddot r}^2 .
\]
Summing over $k$ gives at most
$3\mathsf p_2^2r_0^2+12\mathsf p_1^2r_1^2+\frac{3}{4\lambda}r_2^2=\mathsf g_2^2$.

\textbf{Line~\ref{it:c-B10}.} The identity $e_k=\widehat e-g_k/m$ is \eqref{eq:c-2-2}. The bound on $\norm{e_k}$ is the
argument of line~\ref{it:c-B8} applied to the fold itself. With $M_k=(X_k^\T X_k/m+\lambda)^{-1}$ we have
$e_k=-\lambda M_k\betastar+M_kX_k^\T\eps_k/m$, $\opnorm{\lambda M_k}\le1$,
$\opnorm{M_kX_k^\T}\le\sqrt m/(2\lambda^{1/2})$ (as in line~\ref{it:c-B3}) and $\norm{\eps_k}\le\norm\eps$.
\end{proof}

\begin{remark}[Sharper bounds for $\mathsf P$ and $H$]\label{rem:c-sharper}
The bounds of the first and second derivatives of $\mathsf P$ and $H$ can be replaced by bounds that do not contain
$a_X$. For every $\omega$ and every unit direction,
\begin{equation}\label{eq:c-3-2a}
\begin{aligned}
\opnorm{\dot H}&\le\Bigl(\frac{r_{\max}}{\lambda}\Bigr)^{1/2}m^{-1/2}, &
\opnorm{\dot{\mathsf P}}&\le\frac54\,\frac{r_{\max}^{1/2}}{\lambda},\\
\opnorm{\ddot{\mathsf P}}&\le\frac{13}4\,r_{\max}\lambda^{-3/2}m^{-1/2}, &
\opnorm{\ddot H}&\le\frac72\,\frac{r_{\max}}{\lambda}\,\frac1m .
\end{aligned}
\end{equation}

To prove this, recall that $\opnorm V\le r_{\max}^{1/2}$, $\opnorm M\le1/\lambda$,
$\opnorm{\mathsf P}\le\sqrt m/(2\lambda^{1/2})$, $0\le I-H\le I$ and $X\mathsf P/m=H=\mathsf P^\T X^\T/m$.

\emph{Bound for $\dot{\mathsf P}$.} We have $\dot{\mathsf P}=-M\dot A\mathsf P+MV^\T$ with
$\dot A=(V^\T X+X^\T V)/m$. Here $MV^\T X\mathsf P/m=MV^\T H$ and $MX^\T V\mathsf P/m=\mathsf PV\mathsf P/m$. So
$\dot{\mathsf P}=MV^\T(I-H)-\mathsf PV\mathsf P/m$, and
\[
\opnorm{\dot{\mathsf P}}\le\frac{r_{\max}^{1/2}}{\lambda}+r_{\max}^{1/2}\,\frac{m/(4\lambda)}{m}
=\frac54\,\frac{r_{\max}^{1/2}}{\lambda}.
\]

\emph{Bound for $\dot H$.} We have $\dot H=(V\mathsf P+X\dot{\mathsf P})/m$. Here $XMV^\T=\mathsf P^\T V^\T$ and
$X\mathsf PV\mathsf P/m=HV\mathsf P$. So $\dot H=\bigl[(I-H)V\mathsf P+\mathsf P^\T V^\T(I-H)\bigr]/m$, and
\[
\opnorm{\dot H}\le2r_{\max}^{1/2}\,\frac{\sqrt m}{2\lambda^{1/2}}\Big/m=\Bigl(\frac{r_{\max}}{\lambda}\Bigr)^{1/2}m^{-1/2}.
\]

\emph{Bound for $\ddot{\mathsf P}$.} We have $\dot M=-M\dot AM=-(MV^\T\mathsf P^\T+\mathsf PVM)/m$, so
\[
\opnorm{\dot M}\le2\cdot\frac1\lambda\,r_{\max}^{1/2}\,\frac{\sqrt m}{2\lambda^{1/2}}\Big/m
=r_{\max}^{1/2}\lambda^{-3/2}m^{-1/2}.
\]
Differentiate $\dot{\mathsf P}$ ($V$ is constant):
\[
\ddot{\mathsf P}=\dot MV^\T(I-H)-MV^\T\dot H-(\dot{\mathsf P}V\mathsf P+\mathsf PV\dot{\mathsf P})/m .
\]
The three parts have norms at most $r_{\max}\lambda^{-3/2}m^{-1/2}$, then $r_{\max}\lambda^{-3/2}m^{-1/2}$, and then
\[
2\cdot\frac54\,\frac{r_{\max}^{1/2}}{\lambda}\,r_{\max}^{1/2}\,\frac{\sqrt m}{2\lambda^{1/2}}\Big/m
=\frac54\,r_{\max}\lambda^{-3/2}m^{-1/2}.
\]
The sum is $(13/4)\,r_{\max}\lambda^{-3/2}m^{-1/2}$.

\emph{Bound for $\ddot H$.} Differentiate $\dot H$: $\ddot H=(Y+Y^\T)/m$ with
$Y=-\dot HV\mathsf P+(I-H)V\dot{\mathsf P}$. So
\begin{align*}
\opnorm{\ddot H}
&\le\frac2m\Bigl[\Bigl(\frac{r_{\max}}{\lambda}\Bigr)^{1/2}m^{-1/2}\,r_{\max}^{1/2}\frac{\sqrt m}{2\lambda^{1/2}}
+r_{\max}^{1/2}\,\frac54\,\frac{r_{\max}^{1/2}}{\lambda}\Bigr]\\
&=\frac2m\,\frac{r_{\max}}{\lambda}\Bigl(\frac12+\frac54\Bigr)=\frac72\,\frac{r_{\max}}{\lambda}\,\frac1m .
\end{align*}

\emph{Consequence.} The proofs of lines~\ref{it:c-B5} to~\ref{it:c-B9} use only that
$\mathsf p_1,\mathsf p_2,\mathsf h_1,\mathsf h_2$ bound the derivatives in lines~\ref{it:c-B3} and~\ref{it:c-B4}. So
Lemma~\ref{lem:c-table}, Proposition~\ref{prop:c-hessian} and Theorem~\ref{thm:clt} remain true if each of
$\mathsf p_1,\mathsf p_2,\mathsf h_1,\mathsf h_2$ is replaced by the smaller of its value above and the constant of
\eqref{eq:c-3-2a}. With the constants of \eqref{eq:c-3-2a}, $G_1$ has degree at most $6$ and $G_2$ at most $8$ in $a_X$
(instead of $8$ and $12$).
\end{remark}

\subsection{Gradient and Hessian of the statistic}\label{app:clt-hessian}

\begin{proposition}[Gradient and Hessian, deterministic]\label{prop:c-hessian}
Regard $\Un$ as a function of $\omega=(Z,\xi)\in\R^N$ through \eqref{eq:c-2-3}. It is real-analytic. For every $\omega$
and every $K$,
\begin{equation}\label{eq:c-2-4}
\norm{\nabla\Un(\omega)}\le G_1,\qquad\opnorm{\nabla^2\Un(\omega)}\le n^{-1/2}G_2,
\end{equation}
where $G_1$ and $G_2$ are explicit expressions, bounded by polynomials, in the two numbers $a_X=\opnorm X/\sqrt m$ and
$a_\eps=\norm\eps/\sqrt m$, with non-negative coefficients depending only on $(\lambda,r_{\max},C_\beta,\sigma)$. They do
not depend on $K$. They are non-decreasing in $a_X$, $a_\eps$ and $\sigma$.
\end{proposition}

\begin{proof}
Write $\Un=n^{-1/2}(\Xi_1-n\sigma^2-\Xi_2)$ with $\Xi_1=\norm r^2$ and $\Xi_2=\fsize\sum_ke_k^\T\Sigma e_k$. All the
objects of Lemma~\ref{lem:c-shortcut} are compositions of polynomials and of inverses of positive definite matrices
($A\ge\lambda I$ and $I-H_{\mathrm{bd}}\ge(1-\vartheta)I$). So $\Un$ is real-analytic on $\R^N$.

\textbf{Step 1} ($\Xi_1$). We have $\dot\Xi_1=2r^\T\dot r$ and $\ddot\Xi_1=2\norm{\dot r}^2+2r^\T\ddot r$. By
line~\ref{it:c-B7},
\begin{align*}
\abs{\dot\Xi_1}&\le2\sqrt m\,r_0r_1, & \abs{\ddot\Xi_1}&\le2r_1^2+2r_0r_2 .
\end{align*}

\textbf{Step 2} (the fold errors). We have $\dot e_k=\dot{\widehat e}-\dot g_k/m$ and
$\ddot e_k=\ddot{\widehat e}-\ddot g_k/m$. We need three sums. Recall that $K\fsize=n\le2m$, $\fsize\le m$, $K\ge2$, and
$\sum_kc_k\le\sqrt K(\sum_kc_k^2)^{1/2}$.

(i) We have
\[
\fsize\sum_k\norm{\dot e_k}\le n\norm{\dot{\widehat e}}+\frac{\fsize}{m}\sqrt K\Bigl(\sum_k\norm{\dot g_k}^2\Bigr)^{1/2}
\le\frac{n\,\mathsf e_1}{\sqrt m}+\frac{\fsize\sqrt K}{\sqrt m}\,\mathsf g_1 .
\]
Here $n/\sqrt m\le2\sqrt m$ and $\fsize\sqrt K=n/\sqrt K\le2m/\sqrt2$. So
$\fsize\sum_k\norm{\dot e_k}\le\sqrt m\,(2\mathsf e_1+\sqrt2\,\mathsf g_1)$.

(ii) We have
\[
\fsize\sum_k\norm{\dot e_k}^2\le2n\norm{\dot{\widehat e}}^2+2\frac{\fsize}{m^2}\sum_k\norm{\dot g_k}^2
\le\frac{2n\,\mathsf e_1^2}{m}+2\frac{\fsize}{m}\mathsf g_1^2\le4\mathsf e_1^2+2\mathsf g_1^2 .
\]

(iii) We have
\[
\fsize\sum_k\norm{\ddot e_k}\le n\norm{\ddot{\widehat e}}+\frac{\fsize}{m}\sqrt K\Bigl(\sum_k\norm{\ddot g_k}^2\Bigr)^{1/2}
\le\frac{n\,\mathsf e_2}{m}+\frac{n}{m\sqrt K}\,\mathsf g_2\le2\mathsf e_2+\sqrt2\,\mathsf g_2 .
\]

\textbf{Step 3} ($\Xi_2$). We have $\dot\Xi_2=2\fsize\sum_ke_k^\T\Sigma\dot e_k$ and
$\ddot\Xi_2=2\fsize\sum_k(\dot e_k^\T\Sigma\dot e_k+e_k^\T\Sigma\ddot e_k)$. With $\norm{e_k}\le\mathsf e_0$
(line~\ref{it:c-B10}) and Step~2,
\begin{align*}
\abs{\dot\Xi_2}&\le2r_{\max}\mathsf e_0\sqrt m\,(2\mathsf e_1+\sqrt2\,\mathsf g_1),\\
\abs{\ddot\Xi_2}&\le2r_{\max}(4\mathsf e_1^2+2\mathsf g_1^2)+2r_{\max}\mathsf e_0(2\mathsf e_2+\sqrt2\,\mathsf g_2).
\end{align*}

\textbf{Step 4} ($\Un$). Since $m\le n$,
\begin{align*}
\abs{\dot U_n}&\le n^{-1/2}(\abs{\dot\Xi_1}+\abs{\dot\Xi_2})\le G_1,\\
\abs{\ddot U_n}&\le n^{-1/2}(\abs{\ddot\Xi_1}+\abs{\ddot\Xi_2})\le n^{-1/2}G_2,
\end{align*}
where
\begin{align*}
G_1&:=2r_0r_1+2r_{\max}\mathsf e_0(2\mathsf e_1+\sqrt2\,\mathsf g_1),\\
G_2&:=2r_1^2+2r_0r_2+8r_{\max}\mathsf e_1^2+4r_{\max}\mathsf g_1^2+4r_{\max}\mathsf e_0\mathsf e_2
+2\sqrt2\,r_{\max}\mathsf e_0\mathsf g_2 .
\end{align*}

\textbf{Step 5} (from lines to norms). We have $\dot U_n=\nabla\Un(\omega)\cdot u$ and
$\ddot U_n=u^\T\nabla^2\Un(\omega)u$. The bounds of Step~4 hold for every unit vector $u$, and $G_1,G_2$ do not depend on
$u$. So $\norm{\nabla\Un(\omega)}=\sup_u\dot U_n\le G_1$. The Hessian is symmetric, so
$\opnorm{\nabla^2\Un(\omega)}=\sup_u\abs{u^\T\nabla^2\Un(\omega)u}\le n^{-1/2}G_2$.
\end{proof}

\begin{remark}\label{rem:c-degrees}
(1) Nothing in Lemma~\ref{lem:c-table} or Proposition~\ref{prop:c-hessian} uses the law of the data. (2) $K$ enters only
through $K\fsize=n$ and $K\ge2$. (3) We have
\[
\mathsf g_1\le\sqrt2\,\mathsf p_1r_0+\frac{r_1}{(2\lambda)^{1/2}},\qquad
\mathsf g_2\le\sqrt3\,\mathsf p_2r_0+\sqrt{12}\,\mathsf p_1r_1+\frac{\sqrt3\,r_2}{2\lambda^{1/2}} .
\]
So $G_1$ and $G_2$ are bounded by polynomials in $(a_X,a_\eps)$ with non-negative coefficients. They are not polynomials
themselves, because $\mathsf g_1$ and $\mathsf g_2$ are square roots. Every abbreviation is non-decreasing in $a_X$,
$a_\eps$ and $\sigma$. The degrees in $a_X$ are: $\mathsf d_0$: $2$; $\mathsf d_1$: $6$; $\mathsf d_2$: $10$; $r_0$: $2$;
$r_1$: $6$; $r_2$: $10$; $\mathsf e_1$: $2$; $\mathsf e_2$: $3$; $\mathsf g_1$: $6$; $\mathsf g_2$: $10$. So $G_1$ has
degree at most $8$ and $G_2$ at most $12$ in $a_X$, and both have degree $2$ in $a_\eps$. (4) The constant of
\eqref{eq:c-2-5} below is far too large to be of practical use. At simulated data sets with $n=40$ the product
$\sqrt5\,G_1G_2/\sigma^4$ takes values between about $10^{18}$ and $10^{33}$.
\end{remark}

\subsection{Gaussian data}\label{app:clt-gauss}

\begin{proof}\textbf{of Theorem~\ref{thm:clt}.}
We prove the explicit form
\begin{equation}\label{eq:c-2-5}
\dtv\Bigl(\frac{\Un}{\vn},\Normal(0,1)\Bigr)\le\frac{\sqrt5}{\sigma^4}\bigl(\E G_1^4\bigr)^{1/4}
\bigl(\E G_2^4\bigr)^{1/4}n^{-1/2}\le Cn^{-1/2}.
\end{equation}
The lower bound \eqref{eq:inf-lower} is \eqref{eq:c-2-1b}, and the second form of the constant is proved in
Remark~\ref{rem:c-second-form}.

\textbf{Step 1} (moments of $a_X$ and $a_\eps$ under (G) or (L)). We have
$a_X=\opnorm{Z\Sigma^{1/2}}/\sqrt m\le r_{\max}^{1/2}\opnorm Z/\sqrt m$. By the norm bound of
Section~\ref{app:clt-tools}, $\E\opnorm Z^q\le C(q)(\sqrt n+\sqrt p)^q$. Also
$\sqrt n+\sqrt p\le(2m)^{1/2}(1+\gamma^{1/2})$, because $n\le2m$ and $p\le\gamma n$. So $\E a_X^q\le C(q)$ for every $q$.
Next, $a_\eps^2=\sigma^2\norm\xi^2/m$, and by Jensen's inequality $\E\norm\xi^{2q}\le n^q\,\E\abs{\xi_1}^{2q}$, so
$\E a_\eps^{2q}\le C(q)$. By item~(3) of Remark~\ref{rem:c-degrees} and H\"older's inequality, $\E G_1^4\le C$ and
$\E G_2^4\le C$.

\textbf{Step 2} (hypotheses of \eqref{eq:c-1-1}). Under (G) the coordinates of $\omega$ are independent standard Gaussian
variables. $\Un$ is in $C^2(\R^N)$ by Proposition~\ref{prop:c-hessian}. It has a finite fourth moment, since
\[
\abs{\Un}\le n^{-1/2}\bigl(\norm r^2+n\sigma^2+n\,r_{\max}\mathsf e_0^2\bigr)
\le\sqrt n\,\bigl(r_0^2+\sigma^2+r_{\max}\mathsf e_0^2\bigr)
\]
(because $\norm r^2\le mr_0^2\le nr_0^2$), and the right side has a finite fourth moment by Step~1.

\textbf{Step 3} (the three numbers). By \eqref{eq:c-2-4}, $\varkappa_1=(\E\norm{\nabla\Un}^4)^{1/4}\le(\E G_1^4)^{1/4}$
and $\varkappa_2=(\E\opnorm{\nabla^2\Un}^4)^{1/4}\le n^{-1/2}(\E G_2^4)^{1/4}$. By
Proposition~\ref{prop:c-variance}, $\sigma_Y^2=\vn^2\ge2\sigma^4$ (for Gaussian noise $\Var(\eps^2)=2\sigma^4$).

\textbf{Step 4.} By \eqref{eq:c-1-1} with $c_1=1$, $c_2=0$ and $\E\Un=0$,
\[
\dtv\bigl(\Un,\Normal(0,\vn^2)\bigr)\le\frac{2\sqrt5\,\varkappa_1\varkappa_2}{\vn^2}
\le\frac{\sqrt5}{\sigma^4}\bigl(\E G_1^4\bigr)^{1/4}\bigl(\E G_2^4\bigr)^{1/4}n^{-1/2}.
\]
The total variation distance is unchanged when both variables are divided by $\vn$. This is \eqref{eq:c-2-5}. The
Kolmogorov distance is at most the total variation distance, because half-lines are Borel sets.
\end{proof}

\begin{remark}[Second form of Theorem~\ref{thm:clt}]\label{rem:c-second-form}
With $q_n$ of Proposition~\ref{prop:c-variance},
\begin{equation}\label{eq:c-2-5a}
\dtv\Bigl(\frac{\Un}{\vn},\Normal(0,1)\Bigr)\le\frac{\sqrt5}{(\sigma^2+q_n)^2}\bigl(\E G_1^4\bigr)^{1/4}
\bigl(\E G_2^4\bigr)^{1/4}n^{-1/2}.
\end{equation}
So over a class of problems with $\sigma\le\sigma_{\max}$ and $\sigma^2+q_n\ge c>0$, the constant depends on $\sigma$ only
through $\sigma_{\max}$ and $c$: it does not blow up when $\sigma\to0$.

For the proof, use $\vn^2\ge2(\sigma^2+q_n)^2$, that is \eqref{eq:c-2-1b}, in place of $\vn^2\ge2\sigma^4$ in Step~4 above.
This gives \eqref{eq:c-2-5a}. For the uniformity for $\sigma\le\sigma_{\max}$, note that
$a_\eps=\sigma\norm\xi/\sqrt m\le\sigma_{\max}\norm\xi/\sqrt m$, and that $G_1,G_2$ are non-decreasing in $\sigma$ and
$a_\eps$ (Remark~\ref{rem:c-degrees}). So $\E G_1^4$ and $\E G_2^4$ are at most the values computed with $\sigma_{\max}$,
and these are bounded as in Step~1.
\end{remark}

\begin{remark}[Why no stability condition is needed]\label{rem:c-nonlinear}
Theorem~2 of \citet{bayle2020crossvalidation} asks that one data point change the centred loss by $o(n^{-1/2})$ in mean
square (when their $\sigma_n$ is bounded), and \citet{austern2025asymptotics} ask the same of the loss. Here the root mean square of this
change is of exact order $n^{-1/2}$ when $\delta$ stays bounded away from $0$ (Proposition~\ref{prop:stability}). In that case
$\Un$ is \emph{not} asymptotically linear in mean square: no sum of functions of single points approximates it in $L^2$.
This is proved below for Gaussian data. When $\delta\to0$, for example for fixed $p$, the statistic is asymptotically linear in
mean square.

The second-order Poincar\'e inequality does not need linearity. It needs the second-order interactions to be small in
\emph{operator} norm: the Hessian has $N^2=(np+n)^2$ entries and a Frobenius norm of order one or larger, but an operator norm
of order $n^{-1/2}$. This is the quantitative form of ``many weak interactions with incoherent signs''.

\medskip
\emph{Statement.} Assume (S) and (G). Let $\mathcal Y_n$ be the set of the square-integrable variables of the form
$Y=\sum_i\mathsf f_i(z_i)$, with arbitrary measurable functions $\mathsf f_i$, which may depend on $n$. Then
\begin{equation}\label{eq:c-nonlin}
\inf_{Y\in\mathcal Y_n}\E(\Un-Y)^2
=2\vsig^4\Bigl[\frac1{(1-\delta)^2}-1\Bigr]+\frac{4\vsig^4\delta}{(1-s\delta)^3}+O(n^{-1/2}),
\end{equation}
where the error is at most $Cn^{-1/2}$, uniformly in $K$. Consequently
\begin{equation}\label{eq:c-nonlin-b}
8\sigma^4\delta-Cn^{-1/2}\le\inf_{Y\in\mathcal Y_n}\E(\Un-Y)^2\le C\,(\delta+n^{-1/2}).
\end{equation}
So the distance to the additive statistics tends to $0$ if and only if $\delta\to0$. If $\delta\ge\delta_0>0$ along a sequence
of problems, it stays above $4\sigma^4\delta_0$ for all large $n$.

\medskip
\emph{Step 1} (the best additive approximation). Put $\mathsf L_n:=\sum_i\E[\Un\mid z_i]$. The summands are independent and have
mean zero, so $\E[\mathsf L_n\mid z_i]=\E[\Un\mid z_i]$ for every $i$. Hence $\Un-\mathsf L_n$ is orthogonal to every
square-integrable function of one point $z_i$, and therefore to $\mathcal Y_n$. (If a sum of independent variables is square
integrable, so is each summand.) Since $\mathsf L_n\in\mathcal Y_n$, the infimum is attained at $\mathsf L_n$, and
\[
\inf_{Y\in\mathcal Y_n}\E(\Un-Y)^2=\E(\Un-\mathsf L_n)^2=\vn^2-\Var(\mathsf L_n).
\]

\emph{Step 2} (the variance of $\mathsf L_n$). By Step~2 in the proof of Proposition~\ref{prop:c-variance},
$\E[\Un\mid z_i]=n^{-1/2}\,\E[g_i\mid z_i]$. By Steps~3, 6 and~7 of the same proof, for every $i$,
\[
\Var(\mathsf L_n)=\Var(\E[g_i\mid z_i])=2\sigma^4+4\sigma^2q_n+2\tr(Q^2),\qquad Q=\Sigma^{1/2}\E[ee^\T]\Sigma^{1/2}.
\]

\emph{Step 3} (the covariance matrix of the error is small). Put
$\mathsf C:=\Sigma^{1/2}\bigl(\E[ee^\T]-\bar e\bar e^\T\bigr)\Sigma^{1/2}$, the covariance matrix of $\Sigma^{1/2}e$. Let
$v\in\R^p$ be a unit vector. Lines~\ref{it:c-B8} and~\ref{it:c-B9} of Lemma~\ref{lem:c-table}, with $e_k=\widehat e-g_k/m$, give
$\norm{\dot e_k}\le(\mathsf e_1+\mathsf g_1)/\sqrt m$ along every unit direction. So the gradient of
$\omega\mapsto v^\T\Sigma^{1/2}e_k$ has norm at most $r_{\max}^{1/2}(\mathsf e_1+\mathsf g_1)/\sqrt m$. By the Gaussian
Poincar\'e inequality and the moments of Step~1 in the proof of Theorem~\ref{thm:clt},
\[
v^\T\mathsf Cv=\Var(v^\T\Sigma^{1/2}e_k)\le\frac{r_{\max}}m\,\E(\mathsf e_1+\mathsf g_1)^2\le\frac Cn .
\]
This holds for every unit vector $v$, so $\opnorm{\mathsf C}\le C/n$.

\emph{Step 4} (the size of $\tr(Q^2)$). With $\mathsf a=\Sigma^{1/2}\bar e$ we have $Q=\mathsf a\mathsf a^\T+\mathsf C$ and
$\norm{\mathsf a}^2=q_n$. So
\[
\tr(Q^2)=q_n^2+2\,\mathsf a^\T\mathsf C\mathsf a+\tr(\mathsf C^2).
\]
Here $0\le\mathsf a^\T\mathsf C\mathsf a\le Cq_n/n\le C/n$, because $q_n\le r_{\max}C_\beta^2$ (Step~8 in the proof of
Proposition~\ref{prop:c-variance}). Also $0\le\tr(\mathsf C^2)\le p\,\opnorm{\mathsf C}^2\le\gamma n\,C^2/n^2$. Hence
$\abs{\tr(Q^2)-q_n^2}\le C/n$.

\emph{Step 5} (the limit of the variance of $\mathsf L_n$). Steps~2 and~4 give
$\Var(\mathsf L_n)=2(\sigma^2+q_n)^2+O(1/n)$. By \eqref{eq:c-2-1c}, $\abs{q_n-B}\le Cn^{-1/2}$, and $\sigma^2+B=\vsig^2$. So
\[
\Var(\mathsf L_n)=2\vsig^4+O(n^{-1/2}).
\]

\emph{Step 6} (comparison with $\vn^2$). Let $n\ge16$. For Gaussian data $c_4(\eps)=\calK=0$, and $R=\vsig^2/(1-\delta)$. So
Theorem~\ref{thm:ridge} reads
\[
\vn^2=\frac{2\vsig^4}{(1-\delta)^2}+\frac{4\vsig^4\delta}{(1-s\delta)^3}+O(n^{-1/2}).
\]
Subtract Step~5 and use Step~1. This is \eqref{eq:c-nonlin}. For $n<16$ it holds after enlarging $C$, because both sides are
bounded.

\emph{Step 7} (the two bounds). Since $0\le\delta<1$ and $0\le s\le1$, we have $(1-\delta)^{-2}-1\ge2\delta$ and
$(1-s\delta)^{-3}\ge1$. So the two main terms of \eqref{eq:c-nonlin} add up to at least $8\vsig^4\delta\ge8\sigma^4\delta$. In the
other direction, $1-s\delta\ge1-\delta\ge c_\lambda$ and $(1-\delta)^{-2}-1=\delta(2-\delta)/(1-\delta)^2\le2\delta/c_\lambda^2$. So
the two terms add up to at most $\vsig^4\delta\,(4/c_\lambda^2+4/c_\lambda^3)\le C\delta$. This is \eqref{eq:c-nonlin-b}.

\medskip
\emph{Consequence for Theorem~1 of \citet{bayle2020crossvalidation}.} Assume (S), (G) and $\delta\ge\delta_0>0$. Let $\bar h_n$ be a
fixed function with $\sigma_n^2=\Var\bar h_n(z_1)\in(0,\infty)$, and put $Y_n=n^{-1/2}\sum_i(\bar h_n(z_i)-\E\bar h_n(z_i))$. Their
theorem assumes that $(\Un-Y_n)/\sigma_n\to0$ in probability, and that the variables
$(\bar h_n(z_1)-\E\bar h_n(z_1))^2/\sigma_n^2$ are uniformly integrable. The two assumptions cannot hold together.

Suppose that they do. By Lindeberg's theorem $Y_n/\sigma_n\to\Normal(0,1)$ in law, so $\Un/\sigma_n\to\Normal(0,1)$ in law. By
Theorem~\ref{thm:clt} also $\Un/\vn\to\Normal(0,1)$ in law. Hence $\vn/\sigma_n\to1$. The variables $Y_n/\sigma_n$ and $\Un/\vn$ have
variance one, and they converge in law to a variable of variance one. So their squares are uniformly integrable. Therefore
$(\Un-Y_n)/\sigma_n\to0$ in $L^2$. Since $\sigma_n/\vn\to1$ and $\vn$ is bounded, $\E(\Un-Y_n)^2\to0$. This contradicts
\eqref{eq:c-nonlin-b}.
\end{remark}

\subsection{Smooth images of Gaussians}\label{app:clt-smooth}

For entries of the form $u(\text{Gaussian})$, the inequality \eqref{eq:c-1-1} has the extra term $c_1c_2\varkappa_0$. The
bounds \eqref{eq:c-2-4} hold for every $\omega$, so $\varkappa_1$ and $\varkappa_2$ are bounded as before. What is new is
$\varkappa_0$, built from the fourth powers of the derivatives in single coordinates. It is controlled by the gradient
with respect to one data point, which must be of order $n^{-1/2}$. The operator-norm bounds of Lemma~\ref{lem:c-table}
are too crude for this (they give order one, see the remark after \eqref{eq:c-3-4}). The independence of the point from
the rest must be used.

For a data point $i$ let $\nabla_i\Un$ be the gradient of $\Un$ with respect to the $p+1$ coordinates $(\zeta_i,\xi_i)$.

\begin{lemma}[Per-point gradient]\label{lem:c-pointgrad}
Assume (S) and (L) (or (G)).
\begin{enumerate}[label=\textup{(\alph*)},leftmargin=*]
\item For every $K$ dividing $n$, $\bigl(\E\norm{\nabla_i\Un}^4\bigr)^{1/4}\le C(1+K^{1/2})\,n^{-1/2}$.
\item For $K=n$ (leave-one-out), $\bigl(\E\norm{\nabla_i\Un}^4\bigr)^{1/4}\le C\,n^{-1/2}$.
\end{enumerate}
\end{lemma}

We first give an exact formula for the derivative, then the tools, then the two proofs.

\subsubsection{The derivative with respect to one data point}\label{app:clt-onepoint}

Fix a point $i$, in fold $k_0$, and a direction $(u_i,\mathsf w_i)\in\R^p\times\R$ with
$\norm{u_i}^2+\mathsf w_i^2=1$. Move $\zeta_i$ to $\zeta_i+tu_i$ and $\xi_i$ to $\xi_i+t\mathsf w_i$, all the other
coordinates of $\omega$ being fixed. Then $x_i$ moves to $x_i+tv$ with $v=\Sigma^{1/2}u_i$,
$\norm v\le r_{\max}^{1/2}$, and $y_i$ moves to $y_i+t(v^\T\betastar+\sigma\mathsf w_i)$. For a fold $k\ne k_0$ (so that
$i$ is a training point of fold $k$) put
\begin{align*}
M_k&=(X_k^\T X_k/m+\lambda I)^{-1}, & \mathsf r_{k,i}&=y_i-x_i^\T\betahat_k, & c_k&=\sigma\mathsf w_i-v^\T e_k,\\
\mathsf q_k&=\sum_{l\in F_k}(x_lr_l+\Sigma e_k), & \mathsf t_{k,i}&=\mathsf q_k^\T M_kx_i .
\end{align*}
Here $\mathsf r_{k,i}$ is the training residual of $i$. Also let $c_{k_0}=\sigma\mathsf w_i-v^\T e_{k_0}$. By
line~\ref{it:c-B10}, $\abs{c_k}\le\bar c:=\sigma+r_{\max}^{1/2}\mathsf e_0$ for every $k$.

\emph{Claim.}
\begin{equation}\label{eq:c-3-3}
\sqrt n\,\dot U_n=2r_ic_{k_0}-\frac2m\sum_{k\ne k_0}\bigl(\mathsf r_{k,i}\,\mathsf q_k^\T M_kv+c_k\mathsf t_{k,i}\bigr).
\end{equation}

\begin{proof}
Write $\Un=n^{-1/2}\sum_kW_k$ with $W_k=\sum_{l\in F_k}r_l^2-\fsize\sigma^2-\fsize e_k^\T\Sigma e_k$.

\textbf{Fold $k_0$.} The estimator $\betahat_{k_0}$ is computed from the points of $T_{k_0}$, and $i$ is not one of them.
So $e_{k_0}$ does not move. The residuals $r_l$, $l\in F_{k_0}$, $l\ne i$, do not move. Since
$r_i=\eps_i-x_i^\T e_{k_0}$, we have $\dot r_i=\sigma\mathsf w_i-v^\T e_{k_0}=c_{k_0}$. Hence $\dot W_{k_0}=2r_ic_{k_0}$.

\textbf{Fold $k\ne k_0$.} The points of $F_k$ do not move, so $\dot r_l=-x_l^\T\dot e_k$ for $l\in F_k$, and
\[
\dot W_k=-2\sum_{l\in F_k}r_lx_l^\T\dot e_k-2\fsize e_k^\T\Sigma\dot e_k=-2\mathsf q_k^\T\dot e_k .
\]
To compute $\dot e_k$, differentiate $A_k\betahat_k=X_k^\T y_k/m$, where $A_k=X_k^\T X_k/m+\lambda I$. Only the row $i$
moves: $\dot A_k=(vx_i^\T+x_iv^\T)/m$, and the derivative of $X_k^\T y_k$ is $vy_i+x_i(v^\T\betastar+\sigma\mathsf w_i)$.
So
\begin{align*}
A_k\dot{\betahat_k}
&=\frac1m\bigl[vy_i+x_i(v^\T\betastar+\sigma\mathsf w_i)-vx_i^\T\betahat_k-x_iv^\T\betahat_k\bigr]\\
&=\frac1m\bigl[v\,\mathsf r_{k,i}+x_ic_k\bigr].
\end{align*}
Hence $\dot e_k=\dot{\betahat_k}=m^{-1}M_k[v\,\mathsf r_{k,i}+x_ic_k]$, and
\[
\dot W_k=-\frac2m\bigl(\mathsf r_{k,i}\,\mathsf q_k^\T M_kv+c_k\,\mathsf q_k^\T M_kx_i\bigr).
\]
Sum over $k$.
\end{proof}

Take the supremum of \eqref{eq:c-3-3} over unit directions $(u_i,\mathsf w_i)$, with $\norm v\le r_{\max}^{1/2}$ and
$\opnorm{M_k}\le1/\lambda$:
\begin{equation}\label{eq:c-3-4}
\sqrt n\,\norm{\nabla_i\Un}\le2\abs{r_i}\bar c
+\frac{2r_{\max}^{1/2}}{m}\Bigl\|\sum_{k\ne k_0}\mathsf r_{k,i}M_k\mathsf q_k\Bigr\|
+\frac2m\sup\Bigl|\sum_{k\ne k_0}c_k\mathsf t_{k,i}\Bigr| .
\end{equation}

\begin{remark}[Why the operator-norm bounds fail here; motivation only]
Take $K$ fixed. Then $\norm{\mathsf q_k}$ is of order $m$ and $\norm{M_kx_i}$ of order $\sqrt m$, so the crude bound of
$\mathsf t_{k,i}$ is $m^{3/2}$, and the last term of \eqref{eq:c-3-4} would be of order $\sqrt m$. The true order of
$\mathsf t_{k,i}$ is $m$: $\mathsf q_k$ and $x_i$ are nearly independent, so $\mathsf q_k^\T M_kx_i$ is a linear form in
$\zeta_i$ with a coefficient vector of norm $O(m)$. For $K=n$ the orders are different. There
$\mathsf q_l=x_lr_l+\Sigma e_l$ has norm of order $\sqrt m$, the crude bound of $\mathsf t_{l,i}$ is $m$ and its true order
is $\sqrt m$ (identity~\ref{it:c-I5} below, with $H_{li}$ of order $m^{-1/2}$). The crude bound of the last term of
\eqref{eq:c-3-4}, a sum of $n$ terms divided by $m$, is then of order $m$.
\end{remark}

\subsubsection{Tools for the decoupling}\label{app:clt-decouple}

\paragraph{Rank-one facts.}
These are the Sherman--Morrison formula \citep{sherman1950adjustment}, as in part~(a) of Lemma~\ref{lem:b-crossinf} and
item~(Q1) of Lemma~\ref{lem:b-rank1}. Let $S$ be a set of rows not containing $i$, $M'$ its resolvent (normalisation $m$,
penalty $\lambda$), $e'$ its error vector, $h'=x_i^\T M'x_i/m$ and $r'=\eps_i-x_i^\T e'$. Let $M^+,e^+$ be the resolvent
and the error vector of $S\cup\{i\}$. Then
\begin{equation}\label{eq:c-3-5}
\begin{aligned}
M^+x_i&=\frac{M'x_i}{1+h'}, & M^+&=M'-\frac{M'x_ix_i^\T M'}{m(1+h')},\\
e^+&=e'+\frac{M'x_ir'}{m(1+h')}, & y_i-x_i^\T(\betastar+e^+)&=\frac{r'}{1+h'} .
\end{aligned}
\end{equation}
For the last identity, $y_i-x_i^\T\betastar-x_i^\T e^+=r'-h'r'/(1+h')$.

\paragraph{Moment facts under (L) or (G).}
$\Lnorm{Y}{q}$ denotes $(\E\abs Y^q)^{1/q}$, and $C$ may depend on $q$.
\begin{enumerate}[label=\textup{(MF\arabic*)},leftmargin=*]
\item\label{it:c-MF1} $\E a_X^q\le C$ and $\E a_\eps^q\le C$ (Step~1 in the proof of Theorem~\ref{thm:clt}). So every
abbreviation of Section~\ref{app:clt-table} ($\mathsf d_0$, $r_0$, $\mathsf e_0$, \dots) has bounded moments. The same
quantities computed from the data with the point $i$ removed (same $m$) are smaller, because $\opnorm X$ and
$\norm\eps$ can only decrease when a row is deleted, and the abbreviations are increasing in $(a_X,a_\eps)$.
\item\label{it:c-MF2} If the random vector $\mathsf a$ is a function of the points other than $i$, then
$\Lnorm{\mathsf a^\T\zeta_i}{q}\le C\Lnorm{\norm{\mathsf a}}{q}$. (Apply the fact on linear forms of
Section~\ref{app:clt-tools} conditionally on the other points; $\zeta_i$ is independent of them.)
\item\label{it:c-MF3} Let $e'$ be the error vector of a ridge fit (normalisation $m$, penalty $\lambda$) on a set of rows
not containing $i$. Then $\norm{e'}\le\mathsf e_0$ (line~\ref{it:c-B10}), and
$r'=\eps_i-x_i^\T e'=\eps_i-(\Sigma^{1/2}e')^\T\zeta_i$ satisfies $\Lnorm{r'}{q}\le C$ by~\ref{it:c-MF2}. In particular
every held-out residual $r_l$ has $\Lnorm{r_l}{q}\le C$.
\end{enumerate}
We also use $\norm{x_l}\le\opnorm X=a_X\sqrt m$ for every row $l$ (a row norm is at most the operator norm).

\subsubsection{Every number of folds}\label{app:clt-allK}

\begin{proof}\textbf{of Lemma~\ref{lem:c-pointgrad}(a).}
Fix $k\ne k_0$ and write $F=F_k$. Let $M_k'$, $e_k'$ be the resolvent and the error vector of the fit on $T_k$ minus $\{i\}$
(same $m$ and $\lambda$), $h_{i|k}=x_i^\T M_k'x_i/m$ and $r_{i|k}=\eps_i-x_i^\T e_k'$. They satisfy \eqref{eq:c-3-5} with
$M^+=M_k$ and $e^+=e_k$. The objects $M_k'$, $e_k'$ and the points of $F_k$ are functions of the points other than $i$.
Recall that $K\fsize=n\le2m$ and $\fsize\le m$; hence $\fsize/m\le2/K$.

\textbf{Step 1} (first term of \eqref{eq:c-3-4}). We have
$\Lnorm{r_i\bar c}{4}\le\Lnorm{r_i}{8}\Lnorm{\bar c}{8}\le C$ by~\ref{it:c-MF3} and~\ref{it:c-MF1}.

\textbf{Step 2} (second term). By \eqref{eq:c-3-5}, $\mathsf r_{k,i}=r_{i|k}/(1+h_{i|k})$, so
$\abs{\mathsf r_{k,i}}\le\abs{r_{i|k}}$. Also $\mathsf q_k=X_F^\T(r_l)_{l\in F}+\fsize\Sigma e_k$, so
$\norm{\mathsf q_k}\le a_X\sqrt m\,\norm{P_kr}+\fsize\,r_{\max}\mathsf e_0$. By the Cauchy--Schwarz inequality over $k$,
together with $\sum_k\norm{P_kr}^2=\norm r^2$ and $\norm r\le\sqrt m\,r_0$ (line~\ref{it:c-B7}),
\begin{multline*}
\frac1m\sum_{k\ne k_0}\abs{r_{i|k}}\,\norm{\mathsf q_k}\le
a_Xr_0\Bigl(\sum_{k\ne k_0}r_{i|k}^2\Bigr)^{1/2}
+\frac{\fsize}{m}\,r_{\max}\mathsf e_0\sum_{k\ne k_0}\abs{r_{i|k}} .
\end{multline*}
By Minkowski's inequality and~\ref{it:c-MF3},
\[
\Lnorm{\Bigl(\sum_kr_{i|k}^2\Bigr)^{1/2}}{8}=\Lnorm{\sum_kr_{i|k}^2}{4}^{1/2}
\le\Bigl(\sum_k\Lnorm{r_{i|k}}{8}^2\Bigr)^{1/2}\le CK^{1/2}.
\]
Also $\Lnorm{\sum_k\abs{r_{i|k}}}{8}\le CK$, and $(\fsize/m)K\le2$. With H\"older's inequality and~\ref{it:c-MF1}, the right
side of the bound has $L^4$ norm at most $C(K^{1/2}+1)$. Since $\opnorm{M_k}\le1/\lambda$, the second term of
\eqref{eq:c-3-4} has $L^4$ norm at most $C(1+K^{1/2})$.

\textbf{Step 3} (third term). We have
$\abs{\sum_kc_k\mathsf t_{k,i}}\le\bar c\sum_{k\ne k_0}\abs{\mathsf t_{k,i}}$. We decouple $\mathsf t_{k,i}$ from the point
$i$. By \eqref{eq:c-3-5}, $e_k=e_k'+\Delta_k$ with $\Delta_k=M_k'x_ir_{i|k}/(m(1+h_{i|k}))$. For $l\in F$,
$r_l=\eps_l-x_l^\T e_k$. So
\[
\mathsf q_k=\sum_{l\in F}\bigl[x_l(\eps_l-x_l^\T e_k)+\Sigma e_k\bigr]
=\mathsf q_k'-(X_F^\T X_F-\fsize\Sigma)\Delta_k,
\]
where
\[
\mathsf q_k':=\sum_{l\in F}\bigl[x_l(\eps_l-x_l^\T e_k')+\Sigma e_k'\bigr]
\]
is a function of the points other than $i$. With $M_kx_i=M_k'x_i/(1+h_{i|k})$ this gives
\[
\mathsf t_{k,i}=(1+h_{i|k})^{-1}\bigl[\mathsf q_k'^{\T}M_k'x_i-\Delta_k^\T(X_F^\T X_F-\fsize\Sigma)M_k'x_i\bigr].
\]

\emph{Step 3a} (first term in the bracket). It equals $\mathsf a^\T\zeta_i$ with
$\mathsf a=\Sigma^{1/2}M_k'\mathsf q_k'$, a function of the points other than $i$. Put $r_l':=\eps_l-x_l^\T e_k'$ for
$l\in F$. The fit that defines $e_k'$ does not contain $l$, so $\Lnorm{r_l'}{q}\le C$ by~\ref{it:c-MF3}. Let $u'$ be the
vector $(r_l')_{l\in F}$. For $q\ge2$,
\[
\Lnorm{\norm{u'}}{q}=\Lnorm{\sum_{l\in F}r_l'^2}{q/2}^{1/2}\le\Bigl(\sum_{l\in F}\Lnorm{r_l'}{q}^2\Bigr)^{1/2}
\le C\fsize^{1/2}.
\]
Now $\mathsf q_k'=X_F^\T u'+\fsize\Sigma e_k'$, so
$\norm{\mathsf q_k'}\le a_X\sqrt m\,\norm{u'}+\fsize\,r_{\max}\mathsf e_0$. By H\"older's inequality and~\ref{it:c-MF1},
\[
\Lnorm{\norm{\mathsf q_k'}}{8}\le C\bigl((m\fsize)^{1/2}+\fsize\bigr)\le C(m\fsize)^{1/2},
\]
because $\fsize\le m$. Also $\norm{\mathsf a}\le(r_{\max}^{1/2}/\lambda)\norm{\mathsf q_k'}$. So by~\ref{it:c-MF2},
$\Lnorm{\mathsf q_k'^{\T}M_k'x_i}{8}\le C(m\fsize)^{1/2}$.

\emph{Step 3b} (second term in the bracket). Put $z:=M_k'x_i$ and insert
$\Delta_k=z\,r_{i|k}/(m(1+h_{i|k}))$:
\begin{align*}
\bigl|\Delta_k^\T(X_F^\T X_F-\fsize\Sigma)z\bigr|
&=\frac{\abs{r_{i|k}}}{m(1+h_{i|k})}\,\Bigl|\norm{X_Fz}^2-\fsize z^\T\Sigma z\Bigr|\\
&\le\frac{\abs{r_{i|k}}}{m}\Bigl[\sum_{l\in F}(x_l^\T z)^2+\fsize\,r_{\max}\norm z^2\Bigr].
\end{align*}
Here $z$ is a function of the points of $T_k$, and $l$ is not in $T_k$. So~\ref{it:c-MF2}, applied to the point $l$, gives
$\Lnorm{x_l^\T z}{32}=\Lnorm{(\Sigma^{1/2}z)^\T\zeta_l}{32}\le C\Lnorm{\norm z}{32}$. Now
$\norm z\le\norm{x_i}/\lambda\le a_X\sqrt m/\lambda$, so $\Lnorm{\norm z}{32}\le Cm^{1/2}$ by~\ref{it:c-MF1}. Hence
$\Lnorm{(x_l^\T z)^2}{16}=\Lnorm{x_l^\T z}{32}^2\le Cm$. So the square bracket has $L^{16}$ norm at most $C\fsize m$
(Minkowski). With $\Lnorm{r_{i|k}}{16}\le C$ (by~\ref{it:c-MF3}) and H\"older's inequality, the second term in the bracket
has $L^8$ norm at most $C\fsize$.

\emph{Step 3c} (sum over the folds). The factor $(1+h_{i|k})^{-1}$ is at most $1$. So
$\Lnorm{\mathsf t_{k,i}}{8}\le C((m\fsize)^{1/2}+\fsize)$, and
\[
\frac2m\sum_{k\ne k_0}\Lnorm{\mathsf t_{k,i}}{8}\le CK\Bigl(\Bigl(\frac{\fsize}{m}\Bigr)^{1/2}+\frac{\fsize}{m}\Bigr)
\le CK\Bigl(\Bigl(\frac2K\Bigr)^{1/2}+\frac2K\Bigr)\le C(1+K^{1/2}).
\]
Hence the third term of \eqref{eq:c-3-4} has $L^4$ norm at most $\Lnorm{\bar c}{8}\,C(1+K^{1/2})\le C(1+K^{1/2})$.

\textbf{Step 4.} Adding the three terms gives
$\Lnorm{\sqrt n\,\norm{\nabla_i\Un}}{4}\le C(1+K^{1/2})$. This is part~(a).
\end{proof}

\subsubsection{Leave-one-out}\label{app:clt-loo}

\begin{proof}\textbf{of Lemma~\ref{lem:c-pointgrad}(b).}
Here $K=n$, $\fsize=1$, $m=n-1$ and $F_l=\{l\}$. The matrix $H_{\mathrm{bd}}$ is the diagonal of $H$, and $\mathsf D$ is
diagonal with $\mathsf D_{ll}=1/(1-H_{ll})$, where $1\le\mathsf D_{ll}\le\mathsf d_0$ by \eqref{eq:c-3-1}. Also
$r_l=\mathsf D_{ll}\mathsf r_l$. Let $M_l:=(A-x_lx_l^\T/m)^{-1}$ be the resolvent of the fit without $l$, let $e_l$ be its
error vector, and $\mathsf q_l=x_lr_l+\Sigma e_l=:w_l$. For a vector $c\in\R^n$, $\mathsf Pc=\sum_lc_lMx_l$. Also
$H_{il}=x_i^\T Mx_l/m$. Since $0\le H\le I$, $\sum_lH_{il}^2=(H^2)_{ii}\le H_{ii}\le1$.

\emph{Exact identities.}
\begin{enumerate}[label=\textup{(I\arabic*)},leftmargin=*]
\item\label{it:c-I1} $M_l=M+\mathsf D_{ll}Mx_lx_l^\T M/m$ (Sherman--Morrison for $A-x_lx_l^\T/m$, with
$x_l^\T Mx_l/m=H_{ll}$). Hence $M_lx_l=\mathsf D_{ll}Mx_l$, and $M_lx_i=Mx_i+\mathsf D_{ll}H_{li}Mx_l$ for $i\ne l$.
\item\label{it:c-I2} $e_l=\widehat e-Mx_lr_l/m$ (this is \eqref{eq:c-2-2}).
\item\label{it:c-I3} For $i\ne l$, the training residual of $i$ in the fit without $l$ is
$\mathsf r_{l,i}=y_i-x_i^\T(\betastar+e_l)=\mathsf r_i+H_{il}r_l$ (by~\ref{it:c-I2}).
\item\label{it:c-I4} $M_lw_l=\mathsf D_{ll}r_lMx_l+M_l\Sigma e_l$ (by~\ref{it:c-I1}).
\item\label{it:c-I5} $\mathsf t_{l,i}=w_l^\T M_lx_i
=mr_l\mathsf D_{ll}H_{li}+e_l^\T\Sigma Mx_i+\mathsf D_{ll}H_{li}\,e_l^\T\Sigma Mx_l$ (by~\ref{it:c-I1}:
$x_l^\T M_lx_i=\mathsf D_{ll}x_l^\T Mx_i=m\mathsf D_{ll}H_{li}$).
\end{enumerate}
Formula \eqref{eq:c-3-4} reads
\[
\sqrt n\,\norm{\nabla_i\Un}\le2\abs{r_i}\bar c+\frac{2r_{\max}^{1/2}}{m}\norm{\mathsf A_i}
+\frac2m\sup\abs{\mathsf B_i},
\]
with
\[
\mathsf A_i:=\sum_{l\ne i}\mathsf r_{l,i}M_lw_l,\qquad\mathsf B_i:=\sum_{l\ne i}c_l\mathsf t_{l,i},\qquad
c_l=\sigma\mathsf w_i-v^\T e_l .
\]

\textbf{Step A} (the vector $\mathsf A_i$; operator-norm bounds suffice). By~\ref{it:c-I3} and~\ref{it:c-I4},
\[
\mathsf A_i=\mathsf r_i\,\mathsf Pc^{(1)}+\mathsf r_i\sum_{l\ne i}M_l\Sigma e_l+\mathsf Pc^{(2)}
+\sum_{l\ne i}H_{il}r_lM_l\Sigma e_l,
\]
where $c^{(1)}_l=\mathsf D_{ll}r_l$ and $c^{(2)}_l=H_{il}\mathsf D_{ll}r_l^2$ for $l\ne i$, and both are zero for $l=i$. We
bound the four pieces:
\begin{align*}
\norm{\mathsf Pc^{(1)}}&\le\frac{\sqrt m}{2\lambda^{1/2}}\,\mathsf d_0\norm r\le\frac{m\,\mathsf d_0r_0}{2\lambda^{1/2}},\\
\Bigl\|\sum_{l\ne i}M_l\Sigma e_l\Bigr\|&\le\frac{n\,r_{\max}\mathsf e_0}{\lambda}\le\frac{2m\,r_{\max}\mathsf e_0}{\lambda},\\
\norm{c^{(2)}}^2&\le\mathsf d_0^2\sum_lH_{il}^2r_l^4
\le\mathsf d_0^2\Bigl(\sum_lH_{il}^4\Bigr)^{1/2}\Bigl(\sum_lr_l^8\Bigr)^{1/2}
\le\mathsf d_0^2\Bigl(\sum_lr_l^8\Bigr)^{1/2},\\
\Bigl\|\sum_{l\ne i}H_{il}r_lM_l\Sigma e_l\Bigr\|
&\le\frac{r_{\max}\mathsf e_0}{\lambda}\Bigl(\sum_lH_{il}^2\Bigr)^{1/2}\norm r
\le\frac{\sqrt m\,r_{\max}\mathsf e_0r_0}{\lambda}.
\end{align*}
In the third line we used $\sum_lH_{il}^4\le(\sum_lH_{il}^2)^2\le1$. Also $\abs{\mathsf r_i}=(1-H_{ii})\abs{r_i}\le\abs{r_i}$.
Therefore
\begin{multline*}
\frac{2r_{\max}^{1/2}}{m}\norm{\mathsf A_i}\le C'\Bigl[\abs{r_i}(\mathsf d_0r_0+\mathsf e_0)
+m^{-1/2}\mathsf d_0\Bigl(\sum_lr_l^8\Bigr)^{1/4}+m^{-1/2}\mathsf e_0r_0\Bigr],
\end{multline*}
with $C'$ depending on $(\lambda,r_{\max})$. Now $\E(\sum_lr_l^8)^2\le n^2\max_l\E r_l^{16}\le Cn^2$
by~\ref{it:c-MF3}, so $\Lnorm{(\sum_lr_l^8)^{1/4}}{8}\le Cn^{1/4}$. With H\"older's inequality and~\ref{it:c-MF1},
\[
\Lnorm{\frac{2r_{\max}^{1/2}}{m}\norm{\mathsf A_i}}{4}\le C\bigl(1+m^{-1/2}n^{1/4}+m^{-1/2}\bigr)\le C .
\]

\textbf{Step B} (the scalar $\mathsf B_i$; reduction to two decoupled quantities). By~\ref{it:c-I2},
$c_l=c+(r_l/m)v^\T Mx_l$ with $c:=\sigma\mathsf w_i-v^\T\widehat e$ and $\abs c\le\bar c$. So
\begin{align*}
\mathsf B_i&=c\,\mathsf B_i^{(1)}+\mathsf B_i^{(2)}, & \mathsf B_i^{(1)}&=\sum_{l\ne i}\mathsf t_{l,i}, &
\mathsf B_i^{(2)}&=\frac1mv^\T\mathsf Pc^{(3)},
\end{align*}
where $c^{(3)}_l=r_l\mathsf t_{l,i}$ for $l\ne i$.

\emph{The term $\mathsf B_i^{(2)}$.} By~\ref{it:c-I5} and $\norm{Mx_l}\le\norm{x_l}/\lambda\le a_X\sqrt m/\lambda$,
\[
\abs{\mathsf t_{l,i}}\le m\,\mathsf d_0\abs{r_l}\abs{H_{li}}+\frac{\mathsf e_0r_{\max}a_X\sqrt m}{\lambda}(1+\mathsf d_0).
\]
So
\begin{align*}
\norm{c^{(3)}}^2&\le2m^2\mathsf d_0^2\sum_lr_l^4H_{li}^2
+2m\Bigl(\frac{\mathsf e_0r_{\max}a_X(1+\mathsf d_0)}{\lambda}\Bigr)^2\norm r^2\\
&\le2m^2\Bigl[\mathsf d_0^2\Bigl(\sum_lr_l^8\Bigr)^{1/2}
+\Bigl(\frac{\mathsf e_0r_{\max}a_X(1+\mathsf d_0)r_0}{\lambda}\Bigr)^2\Bigr].
\end{align*}
Then $\abs{\mathsf B_i^{(2)}}\le m^{-1}r_{\max}^{1/2}(\sqrt m/(2\lambda^{1/2}))\norm{c^{(3)}}$, so
\[
\frac2m\abs{\mathsf B_i^{(2)}}\le C'm^{-1/2}\Bigl[\mathsf d_0\Bigl(\sum_lr_l^8\Bigr)^{1/4}
+\mathsf e_0a_X(1+\mathsf d_0)r_0\Bigr],
\]
which has $L^4$ norm at most $Cm^{-1/2}n^{1/4}\le C$.

\emph{The term $\mathsf B_i^{(1)}$.} We use~\ref{it:c-I5}. In the middle term we use~\ref{it:c-I2}, which gives
$\sum_{l\ne i}e_l=m\widehat e-\mathsf Pc^{(4)}/m$ with $c^{(4)}_l=r_l$ for $l\ne i$ and $c^{(4)}_i=0$. Then
\begin{multline*}
\mathsf B_i^{(1)}=mS_i+m\,\widehat e^{\T}\Sigma Mx_i-\frac1m(\mathsf Pc^{(4)})^\T\Sigma Mx_i
+\sum_{l\ne i}\mathsf D_{ll}H_{li}\,e_l^\T\Sigma Mx_l,
\end{multline*}
where
\[
S_i:=\sum_{l\ne i}H_{il}\mathsf D_{ll}r_l .
\]
The third term is at most
\[
\frac1m\cdot\frac{\sqrt m}{2\lambda^{1/2}}\sqrt m\,r_0\cdot\frac{r_{\max}a_X\sqrt m}{\lambda}
=\frac{\sqrt m\,r_0r_{\max}a_X}{2\lambda^{3/2}} .
\]
The fourth term is at most
\[
\mathsf d_0\Bigl(\sum_lH_{li}^2\Bigr)^{1/2}\Bigl(\sum_l(e_l^\T\Sigma Mx_l)^2\Bigr)^{1/2}
\le\mathsf d_0\,\frac{\mathsf e_0r_{\max}}{\lambda}\frob X,
\]
and $\frob X\le\sqrt n\,\opnorm X\le\sqrt2\,m\,a_X$. So
\begin{equation}\label{eq:c-3-6}
\frac2m\,\bar c\,\abs{\mathsf B_i^{(1)}}\le2\bar c\bigl(\abs{S_i}+\abs{\widehat e^{\T}\Sigma Mx_i}\bigr)
+C'\bar c\bigl(m^{-1/2}r_0a_X+\mathsf d_0\mathsf e_0a_X\bigr).
\end{equation}
The last bracket has bounded moments. It remains to bound $S_i$ and $\widehat e^{\T}\Sigma Mx_i$ in $L^8$. Their crude
bounds are $\sqrt m$ (each is ``the $i$-th coordinate of $H$ applied to a vector of norm $\sqrt m$''). Their true order
is one.

\textbf{Step C} (the term $\widehat e^{\T}\Sigma Mx_i$). By~\ref{it:c-I2} with $l=i$, $\widehat e=e_i+Mx_ir_i/m$. By
\ref{it:c-I1}, $Mx_i=(1-H_{ii})M_ix_i$. So
\[
\widehat e^{\T}\Sigma Mx_i=(1-H_{ii})\,e_i^\T\Sigma M_ix_i+\frac{r_i}{m}x_i^\T M\Sigma Mx_i .
\]
The second term is at most $\abs{r_i}r_{\max}\norm{x_i}^2/(\lambda^2m)\le\abs{r_i}r_{\max}a_X^2/\lambda^2$. In the first
term, $e_i$ and $M_i$ are functions of the points other than $i$. So $e_i^\T\Sigma M_ix_i=\mathsf a^\T\zeta_i$ with
$\mathsf a=\Sigma^{1/2}M_i\Sigma e_i$, $\norm{\mathsf a}\le r_{\max}^{3/2}\mathsf e_0/\lambda$, and~\ref{it:c-MF2}
applies. Hence $\Lnorm{\widehat e^{\T}\Sigma Mx_i}{8}\le C$.

\textbf{Step D} (the term $S_i$). We first remove $x_i$ from $H_{il}$. By~\ref{it:c-I1},
$H_{il}=x_i^\T Mx_l/m=(1-H_{ii})\,x_i^\T M_ix_l/m$. So
\[
S_i=(1-H_{ii})\,x_i^\T M_i\mathsf z_i,\qquad\mathsf z_i:=\frac1m\sum_{l\ne i}x_l\mathsf D_{ll}r_l .
\]
$M_i$ does not depend on the point $i$, but $\mathsf D_{ll}r_l$ does (weakly). We use second-level objects. For $l\ne i$,
let $M_l''$ and $e_l''$ be the resolvent and the error vector of the fit on the points other than $l$ and $i$
(normalisation $m$, penalty $\lambda$), and put
\begin{align*}
h_l''&=x_l^\T M_l''x_l/m, & h_{i|l}&=x_i^\T M_l''x_i/m, & \vartheta_l&=x_l^\T M_l''x_i/m,\\
r_l''&=\eps_l-x_l^\T e_l'', & r_{i|l}&=\eps_i-x_i^\T e_l'' . &&
\end{align*}
Adding the row $i$ to the system without $\{l,i\}$ gives the system without $l$. By \eqref{eq:c-3-5},
\[
M_l=M_l''-\frac{M_l''x_ix_i^\T M_l''}{m(1+h_{i|l})},\qquad e_l=e_l''+\frac{M_l''x_ir_{i|l}}{m(1+h_{i|l})}.
\]
Multiply by $x_l$:
\[
\mathsf D_{ll}-1=x_l^\T M_lx_l/m=h_l''-\frac{\vartheta_l^2}{1+h_{i|l}},\qquad
r_l=r_l''-\frac{\vartheta_lr_{i|l}}{1+h_{i|l}} .
\]
(The first equality holds because, by~\ref{it:c-I1}, $x_l^\T M_lx_l/m=\mathsf D_{ll}H_{ll}=\mathsf D_{ll}-1$.) Therefore
\begin{align*}
\mathsf D_{ll}r_l&=(1+h_l'')r_l+(\mathsf D_{ll}-1-h_l'')r_l\\
&=(1+h_l'')r_l''-(1+h_l'')\frac{\vartheta_lr_{i|l}}{1+h_{i|l}}-\frac{\vartheta_l^2r_l}{1+h_{i|l}} .
\end{align*}
Adding the row $l$ to the system without $\{l,i\}$ gives the system without $i$. By \eqref{eq:c-3-5},
$M_ix_l=M_l''x_l/(1+h_l'')$, so $x_i^\T M_ix_l/m=\vartheta_l/(1+h_l'')$. Multiply the last display by
$x_i^\T M_ix_l/m$ and sum over $l\ne i$:
\begin{equation}\label{eq:c-3-7}
\begin{split}
x_i^\T M_i\mathsf z_i&=x_i^\T M_i\mathsf z_i''
-\sum_{l\ne i}\Bigl[\frac{\vartheta_l^2r_{i|l}}{1+h_{i|l}}+\frac{\vartheta_l^3r_l}{(1+h_l'')(1+h_{i|l})}\Bigr],\\
\mathsf z_i''&:=\frac1m\sum_{l\ne i}x_l(1+h_l'')r_l'' .
\end{split}
\end{equation}
All the leverages $h$ are non-negative and $0\le1-H_{ii}\le1$, so
\begin{equation}\label{eq:c-3-8}
\abs{S_i}\le\abs{x_i^\T M_i\mathsf z_i''}+\sum_{l\ne i}\bigl(\vartheta_l^2\abs{r_{i|l}}+\abs{\vartheta_l}^3\abs{r_l}\bigr).
\end{equation}

\emph{Step D1.} The vector $\mathsf z_i''$ is a function of the points other than $i$. The numbers $(1+h_l'')r_l''$,
$l\ne i$, are the coordinates of the vector ``$\mathsf Dr$'' of the leave-one-out system formed by the $n-1$ points other
than $i$, with the same normalisation $m$. The proofs of \eqref{eq:c-3-1} and of lines~\ref{it:c-B6} and~\ref{it:c-B7}
apply verbatim to that system (they use the normalisation $m$ and nothing about the number of rows). So its
``$\mathsf Dr$'' has norm at most $\sqrt m\,\mathsf d_0''r_0''$, where $\mathsf d_0'',r_0''$ are computed from that system.
Hence $\norm{\mathsf z_i''}\le m^{-1}a_X''\sqrt m\,\sqrt m\,\mathsf d_0''r_0''=a_X''\mathsf d_0''r_0''$, a function of the
other points with bounded moments by~\ref{it:c-MF1}. By~\ref{it:c-MF2} with $\mathsf a=\Sigma^{1/2}M_i\mathsf z_i''$,
$\Lnorm{x_i^\T M_i\mathsf z_i''}{8}\le C$.

\emph{Step D2.} We have $\vartheta_l=\mathsf a^\T\zeta_i$ with $\mathsf a=\Sigma^{1/2}M_l''x_l/m$, a function of the points
other than $i$, and
$\norm{\mathsf a}\le r_{\max}^{1/2}\norm{x_l}/(\lambda m)\le r_{\max}^{1/2}a_X''/(\lambda\sqrt m)$. By~\ref{it:c-MF2},
$\Lnorm{\vartheta_l}{q}\le Cm^{-1/2}$ for every $q$.

\emph{Step D3.} We have $\Lnorm{r_{i|l}}{q}\le C$ and $\Lnorm{r_l}{q}\le C$ by~\ref{it:c-MF3}. By H\"older's and
Minkowski's inequalities,
\[
\Lnorm{\sum_{l\ne i}\vartheta_l^2\abs{r_{i|l}}}{8}\le\sum_l\Lnorm{\vartheta_l}{32}^2\Lnorm{r_{i|l}}{16}
\le\frac{nC}{m}\le C,
\]
and $\Lnorm{\sum_{l\ne i}\abs{\vartheta_l}^3\abs{r_l}}{8}\le nCm^{-3/2}\le C$. Hence $\Lnorm{S_i}{8}\le C$.

\textbf{Step E} (conclusion). By \eqref{eq:c-3-6}, Steps~C and~D and H\"older's inequality,
$\Lnorm{(2/m)\,\bar c\,\mathsf B_i^{(1)}}{4}\le C$. Combine this with Step~A, the bound of $\mathsf B_i^{(2)}$, and
$\Lnorm{r_i\bar c}{4}\le C$. The result is $\Lnorm{\sqrt n\,\norm{\nabla_i\Un}}{4}\le C$. This is part~(b).
\end{proof}

\subsubsection{The limit theorem}\label{app:clt-smooth-proof}

\begin{proof}\textbf{of Theorem~\ref{thm:clt-smooth}.}
We prove that
\begin{equation}\label{eq:c-2-6}
\dtv\Bigl(\frac{\Un}{\vn},\Normal(0,1)\Bigr)\le C(1+K)\,n^{-1/2}\ \text{ for every $K$ dividing $n$,\quad and}\ \le
Cn^{-1/2}\ \text{ for $K=n$.}
\end{equation}
The first bound is informative when $K=o(n^{1/2})$. For $K<n$ of order $n^{1/2}$ or larger, for example $K=n/2$, nothing
is claimed under (L).

\textbf{Step 1} ($\varkappa_0$). Group the coordinates of $\omega$ by data point: the block of $i$ consists of $\zeta_i$
($p$ coordinates) and $\xi_i$. Inside a block,
$\sum_j\abs{\partial_j\Un}^4\le(\sum_j\abs{\partial_j\Un}^2)^2=\norm{\nabla_i\Un}^4$. So
$\varkappa_0^2=\E\sum_j\abs{\partial_j\Un}^4\le\sum_i\E\norm{\nabla_i\Un}^4$. By
Lemma~\ref{lem:c-pointgrad}(a), $\varkappa_0^2\le nC(1+K^{1/2})^4/n^2$, so
\[
\varkappa_0\le C(1+K^{1/2})^2n^{-1/2}\le C(1+K)\,n^{-1/2}.
\]
By Lemma~\ref{lem:c-pointgrad}(b), for $K=n$, $\varkappa_0\le Cn^{-1/2}$.

\textbf{Step 2} ($\varkappa_1,\varkappa_2$). The bounds \eqref{eq:c-2-4} hold for every $\omega$, and
$\E G_1^4,\E G_2^4\le C$ under (L) (Step~1 in the proof of Theorem~\ref{thm:clt}). So $\varkappa_1\le C$ and
$\varkappa_2\le Cn^{-1/2}$.

\textbf{Step 3} (variance). By Proposition~\ref{prop:c-variance}, $\vn^2\ge\Var(\eps^2)=\sigma^4\varpi>0$.

\textbf{Step 4.} $\Un$ is $C^2$ with a finite fourth moment (Step~2 in the proof of Theorem~\ref{thm:clt}). By
\eqref{eq:c-1-1},
\[
\dtv\bigl(\Un,\Normal(0,\vn^2)\bigr)\le\frac{2\sqrt5\,(c_1c_2\varkappa_0+c_1^3\varkappa_1\varkappa_2)}{\sigma^4\varpi}
\le C(1+K)\,n^{-1/2},
\]
and it is at most $Cn^{-1/2}$ for $K=n$.
\end{proof}

\begin{remark}[The factor $1+K$]
We believe that the factor $1+K$ comes from the proof. Step~3 in the proof of Lemma~\ref{lem:c-pointgrad}(a) bounds the sum of the
$\mathsf t_{k,i}$ over the folds by the sum of their absolute values, and in simulations that sum does grow like $K^{1/2}m$.
The signs are lost there; for $K=n$ the proof of part~(b) uses them. In simulations with uniform entries the
quantity of interest, the $L^4$ norm of $\sqrt n\,\norm{\nabla_i\Un}$, stays bounded in $K$. We have no proof of this for $K<n$.
\end{remark}

\begin{remark}[The class (L)]
The class contains the standardised laws with a density $q$ that is continuously differentiable and bounded below by a
positive constant on a compact interval, and zero outside (for example the uniform law). Indeed, let $F$ be the
distribution function, $u=F^{-1}\circ\Phi$ and $\phi_0$ the standard Gaussian density. Then $u'=\phi_0/q(u)$ and
$u''=-x\phi_0/q(u)-\phi_0^2q'(u)/q(u)^3$, and both are bounded. The smoothness of $q$ cannot be dropped: a density with a
jump inside the interval is not of this form. The class does not contain discrete laws (Rademacher) or laws with tails
heavier than Gaussian, because $\abs{u'}\le c_1$ forces sub-Gaussian tails. The limit is normal with the variance $\vn^2$
of Theorem~\ref{thm:ridge}, which depends on the fourth moments.
\end{remark}

\subsection{The naive variance}\label{app:clt-naive}

\begin{proof}\textbf{of Lemma~\ref{lem:naive}.}
Let $s_n^2=n^{-1}\sum_i(L_i-\CV)^2$ be the naive variance of the $n$ held-out losses,
$\mathsf F_4=n^{-1}\sum_ir_i^4$ and $\Ebar g^2=\E g_1^2$ (the quantity $\E g^2$ of the statement). Then
$\CV=n^{-1}\sum_ir_i^2$, $s_n^2=\mathsf F_4-\CV^2$ and $R_1=R(\betahat_1)$. We show that, for every $K$ dividing $n$,
\begin{equation}\label{eq:c-2-7}
\begin{aligned}
\E\abs{s_n^2-\Ebar g^2}&\le Cn^{-1/2}, & \E\abs{\CV-\E R_1}&\le Cn^{-1/2},\\
\Var(R_k)&\le C/n, & \Ebar g^2&\ge\sigma^4\varpi,
\end{aligned}
\end{equation}
together with the statements on the sample excess kurtosis $\widehat k=\mathsf F_4/\CV^2-3$ of the held-out residuals.

Put $\bar R:=\E R_1$. The rows are i.i.d.\ and the folds have equal sizes, so $\E R_k$ does not depend on $k$ and
$\E g_i^2$ does not depend on $i$. (Both facts are false in general if the law of a row depends on the row.) In this proof
$r_1$ always denotes the bound of line~\ref{it:c-B7}, not the residual of the first point. We use the Poincar\'e
inequality $\Var F(\omega)\le c_1^2\E\norm{\nabla F(\omega)}^2$ for smooth $F$ (Step~5 in the proof of
Proposition~\ref{prop:c-variance}) and Lemma~\ref{lem:c-table}.

\textbf{Step 1} (three variances).

(i) Along a unit direction, the derivative of $\CV$ is $(2/n)r^\T\dot r$. So
$\norm{\nabla\CV}\le(2/n)\sqrt m\,r_0r_1\le2r_0r_1/\sqrt n$, and $\Var(\CV)\le4c_1^2\E[r_0^2r_1^2]/n\le C/n$.

(ii) We have $\dot{\mathsf F}_4=(4/n)\sum_ir_i^3\dot r_i$, so by Cauchy--Schwarz and line~\ref{it:c-B7},
$\norm{\nabla\mathsf F_4}\le(4/n)(\sum_ir_i^6)^{1/2}r_1$. Then, by~\ref{it:c-MF3} and~\ref{it:c-MF1},
\begin{align*}
\Var(\mathsf F_4)&\le\frac{16c_1^2}{n^2}\E\Bigl[\Bigl(\sum_ir_i^6\Bigr)r_1^2\Bigr]
\le\frac{16c_1^2}{n^2}\Bigl(\E\Bigl(\sum_ir_i^6\Bigr)^2\Bigr)^{1/2}\bigl(\E r_1^4\bigr)^{1/2}\\
&\le\frac{16c_1^2}{n^2}\,n\,\Bigl(\max_i\E r_i^{12}\Bigr)^{1/2}C\le C/n .
\end{align*}

(iii) We have $R_k=\sigma^2+e_k^\T\Sigma e_k$, so $\dot R_k=2e_k^\T\Sigma\dot e_k$, and
$\norm{\dot e_k}\le\norm{\dot{\widehat e}}+\norm{\dot g_k}/m\le(\mathsf e_1+\mathsf g_1)/\sqrt m$ by
lines~\ref{it:c-B8} and~\ref{it:c-B9}. So
$\norm{\nabla R_k}\le2r_{\max}\mathsf e_0(\mathsf e_1+\mathsf g_1)/\sqrt m$, and $\Var(R_k)\le C/n$.

\textbf{Step 2} (two means). Given the training set of its fold, $r_i^2$ has conditional mean $R_k$. So
$\E\,\CV=\bar R$. Next, $r_i^4=(g_i+R_k)^2=g_i^2+2g_iR_k+R_k^2$, and $\E[g_iR_k]=\E[R_k\,\E(g_i\mid T_k)]=0$. So
$\E\mathsf F_4=\Ebar g^2+\E R_1^2$.

\textbf{Step 3} (the mean of $s_n^2$). We have
\[
\E s_n^2=\E\mathsf F_4-(\E\,\CV)^2-\Var(\CV)=\Ebar g^2+\Var(R_1)-\Var(\CV).
\]
So $\abs{\E s_n^2-\Ebar g^2}\le C/n$.

\textbf{Step 4} (concentration). First,
$\E\abs{\mathsf F_4-\E\mathsf F_4}\le\Var(\mathsf F_4)^{1/2}\le Cn^{-1/2}$. Second,
\[
\E\abs{\CV^2-\bar R^2}=\E\bigl[\abs{\CV-\bar R}(\CV+\bar R)\bigr]
\le\Var(\CV)^{1/2}\bigl(\E(\CV+\bar R)^2\bigr)^{1/2}\le Cn^{-1/2}.
\]
By Step~2, $s_n^2-\Ebar g^2=(\mathsf F_4-\E\mathsf F_4)-(\CV^2-\bar R^2)+\Var(R_1)$. So
\[
\E\abs{s_n^2-\Ebar g^2}\le Cn^{-1/2}+Cn^{-1/2}+C/n\le Cn^{-1/2}.
\]
Also $\E\abs{\CV-\bar R}\le\Var(\CV)^{1/2}\le Cn^{-1/2}$.

\textbf{Step 5} (lower bound). Given $e_k$,
\[
g_i=(\eps_i^2-\sigma^2)-2\eps_ix_i^\T e_k+\bigl((x_i^\T e_k)^2-e_k^\T\Sigma e_k\bigr),
\]
and the three terms are uncorrelated given $e_k$ (the computation of Step~3 in the proof of
Proposition~\ref{prop:c-variance}, with $e_k$ fixed). So $\E[g_i^2\mid e_k]\ge\Var(\eps^2)=\sigma^4\varpi$, and
$\Ebar g^2\ge\sigma^4\varpi$.

\textbf{Step 6} (Gaussian case and kurtosis). Under (G), given $T_k$ the residual $r_i=\eps_i-x_i^\T e_k$ is
$\Normal(0,R_k)$. So $\E[g_i^2\mid T_k]=\Var(r_i^2\mid T_k)=2R_k^2$, and
$\Ebar g^2=2\E R_1^2=2\bar R^2+2\Var(R_1)$. In general, since $3+\widehat k=\mathsf F_4/\CV^2$,
\[
2+\widehat k=\frac{\mathsf F_4-\CV^2}{\CV^2}=\frac{s_n^2}{\CV^2}
\]
(an identity). Under (G), by Steps~1 and~4, $s_n^2\to2\bar R^2$ and $\CV\to\bar R$ in $L^1$, with
$\bar R\ge\sigma^2$. So $2+\widehat k\to2$ in probability.
\end{proof}

\begin{remark}[Identical distribution of the rows is needed]
If row $1$ has another law than the other rows, then $\E g_1^2$ can differ from $\E g_i^2$, $i>1$, because $\E g_i^2$
contains the fourth moments of row $i$ (Proposition~\ref{prop:b-second}), while $s_n^2$ follows the average of the
$\E g_i^2$. For a counterexample take $p=1$, $\Sigma=\betastar=\lambda=\sigma=1$, Gaussian noise, $K=2$, $\zeta_1$
standard Gaussian, and $\zeta_2,\dots,\zeta_n$ uniform on $[-\sqrt3,\sqrt3]$. Then $e_k\to-1/2$ and
$\E g_1^2-\E g_2^2\to(2-4/5)/16=0.075$, so $\E\abs{s_n^2-\E g_1^2}$ does not tend to $0$.
\end{remark}

\subsection{The label-free index}\label{app:clt-index}

\begin{proof}\textbf{of Lemma~\ref{lem:index}.}
We use the size conditions $\opnorm{\Sigma}\le r_{\max}$, $p\le\gamma n$ and $\lambda>0$, and the design assumption (R1): i.i.d.\ rows,
independent entries with mean $0$ and variance $1$. Of the higher moments only the fourth are used, as in
Proposition~\ref{prop:b-one}, through the bound $\E\zeta_{1a}^4\le\nu_4$ for every $a$. In this proof $C$ depends only on
$(\lambda,r_{\max},\gamma,\nu_4)$; it is the constant $C'$ of the statement. The labels do not enter. The assumptions hold under (G), with
$\nu_4=3$, and under (L), whose rows are i.i.d.\ and where $\nu_4$ is bounded in terms of $c_1$. Fix one fold $k$. The matrix $X_k^\T X_k/m$ has eigenvalues $w_1,\dots,w_p\ge0$, and we write
$M_k(\lambda)=(X_k^\T X_k/m+\lambda I)^{-1}$. Let $H_k=X_kM_kX_k^\T/m$ be the hat matrix of the fold model, and let
$\widehat a=\tr(H_k)/m$, $\widehat b_2=\tr(H_k^2)/m$ and
$\deltahat=(\widehat b_2-\widehat a^2)/(1-2\widehat a+\widehat b_2)$.

\textbf{Step 1} (algebra). The hat matrix $H_k$ ($m\times m$) and the matrix $(X_k^\T X_k/m)M_k$ ($p\times p$) have the same
non-zero eigenvalues, and $(X_k^\T X_k/m)M_k=I-\lambda M_k$. So $\tr H_k=p-\lambda\tr M_k$ and
$\tr H_k^2=p-2\lambda\tr M_k+\lambda^2\tr M_k^2$. Put
\[
\phi(\lambda):=\frac{\lambda}{m}\tr M_k(\lambda)=\frac1m\sum_{j=1}^p\frac{\lambda}{w_j+\lambda}.
\]
Then
\begin{align*}
c_m&:=1-\widehat a=1-\frac pm+\phi(\lambda), &
q_m&:=1-2\widehat a+\widehat b_2=1-\frac pm+\frac{\lambda^2}{m}\tr M_k^2 .
\end{align*}
Also $\phi'(\lambda)=m^{-1}\sum_jw_j/(w_j+\lambda)^2$, so
$\phi-\lambda\phi'=m^{-1}\sum_j\lambda^2/(w_j+\lambda)^2=(\lambda^2/m)\tr M_k^2$. Hence
\begin{align*}
q_m&=c_m-\lambda\phi'(\lambda), & \widehat b_2-\widehat a^2&=q_m-c_m^2, & \deltahat&=1-c_m^2/q_m .
\end{align*}
Here $c_m=m^{-1}\tr(I-H_k)>0$, and $q_m=m^{-1}\tr(I-H_k)^2\ge c_m^2$ by Cauchy--Schwarz. So $0\le\deltahat<1$.

\textbf{Step 2} (the deterministic counterparts). For a penalty $\nu>0$ let $\mu(\nu)$ be the fixed point of
Section~\ref{app:clt-setting} with $\lambda$ replaced by $\nu$ (same $m$), and put
\[
\bar\phi(\nu):=\frac\nu m\tr\bMbar(\nu)=\frac\mu m\tr(\Sigma+\mu)^{-1}=\frac pm-\frac{\dfone(\mu)}{m},\qquad
\mu=\mu(\nu).
\]
By the fixed-point equation, $\bar c(\nu):=1-p/m+\bar\phi(\nu)=1-\dfone(\mu)/m=\nu/\mu(\nu)$.

For the derivative, $d\mu/d\nu=1/(1-\delta)$: differentiate $\mathfrak h(\mu)=\nu$, where $\mathfrak h(\mu)=\mu(1-\dfone(\mu)/m)$ and
$\mathfrak h'=1-\delta$ (computed in the proof of Lemma~\ref{lem:b-fixed}(c)). Also $d\,\dfone/d\mu=-(\dfone-\dftwo)/\mu$. So
$\bar\phi'(\nu)=(\dfone-\dftwo)/(m\mu(1-\delta))$. At $\nu=\lambda$,
\[
\bar c-\lambda\bar\phi'=\frac\lambda\mu\Bigl[1-\frac{\dfone/m-\delta}{1-\delta}\Bigr]
=\frac\lambda\mu\cdot\frac{1-\dfone/m}{1-\delta}=\frac{(\lambda/\mu)^2}{1-\delta}=:\bar q .
\]
Hence $1-\bar c^2/\bar q=\delta$: the population version of the formula for $\deltahat$ gives $\delta$ exactly.

\textbf{Step 3} (second derivative of $\bar\phi$, uniformly). Write $\bar\phi'=\mathsf N/\mathsf Q$, where
\[
\mathsf N(\mu)=\frac{\dfone-\dftwo}{m}=\frac1m\sum_j\frac{\varrho_j\mu}{(\varrho_j+\mu)^2},\qquad
\mathsf Q(\mu)=\mu\,(1-\delta(\mu)),
\]
and the $\varrho_j$ are the eigenvalues of $\Sigma$. We use elementary bounds, for $\mu\ge\nu$
(Lemma~\ref{lem:b-fixed}(a)):
\begin{itemize}[leftmargin=*]
\item $0\le\mathsf N\le p/(4m)$;
\item $\abs{d\mathsf N/d\mu}\le m^{-1}\sum_j\varrho_j/(\varrho_j+\mu)^2\le p/(4m\nu)$;
\item $\mathsf Q\ge\nu$, because $1-\delta\ge\nu/\mu$;
\item $d\mathsf Q/d\mu=1-\delta+2\,\mathrm{df}_2^{(3)}/m$, where
$\mathrm{df}_2^{(3)}=\mu\tr\Sigma^2(\Sigma+\mu)^{-3}\le\dftwo$, so $0\le d\mathsf Q/d\mu\le2$.
\end{itemize}
So $\abs{d(\mathsf N/\mathsf Q)/d\mu}\le p/(4m\nu^2)+p/(2m\nu^2)$. With
$d\mu/d\nu=1/(1-\delta)\le\mu/\nu\le1+2r_{\max}\gamma/\nu$ this gives
\[
\abs{\bar\phi''(\nu)}\le C_2:=\frac{3\gamma}{2\nu^2}\Bigl(1+\frac{2r_{\max}\gamma}{\nu}\Bigr)
\]
for every $\nu$. For $\nu\ge\lambda/2$ this is at most a constant $C$.

\textbf{Step 4} (the random function is close to the deterministic one). Let $m\ge8$; for $m<8$ the lemma holds after
enlarging $C$, because $\abs{\deltahat-\delta}\le1$. Apply Proposition~\ref{prop:b-one}(a),~(b) with $\Theta=I/m$
(trace norm $p/m\le2\gamma$) and with the base penalty $\nu\in[\lambda/2,3\lambda/2]$. The constants there are bounded by
polynomials in $\nu^{-1/2}$, hence uniformly on this interval. So
\begin{equation}\label{eq:c-3-9}
\E\abs{\phi(\nu)-\bar\phi(\nu)}=\nu\,\E\Bigl|\frac1m\tr\bigl(M_k(\nu)-\bMbar(\nu)\bigr)\Bigr|\le Cm^{-1/2}.
\end{equation}

\textbf{Step 5} (the derivative, by concavity). The function $\phi$ is concave on $(0,\infty)$, since each
$\nu\mapsto\nu/(w+\nu)$ is. So for $0<t\le\lambda/2$,
\[
\frac{\phi(\lambda+t)-\phi(\lambda)}{t}\le\phi'(\lambda)\le\frac{\phi(\lambda)-\phi(\lambda-t)}{t}.
\]
Let $\Delta_\star:=\max\abs{\phi(\nu)-\bar\phi(\nu)}$ over $\nu\in\{\lambda-t,\lambda,\lambda+t\}$. By Taylor's
formula and Step~3,
\begin{align*}
\frac{\bar\phi(\lambda)-\bar\phi(\lambda-t)}{t}&\le\bar\phi'(\lambda)+\frac{Ct}{2}, &
\frac{\bar\phi(\lambda+t)-\bar\phi(\lambda)}{t}&\ge\bar\phi'(\lambda)-\frac{Ct}{2}.
\end{align*}
So
\[
\abs{\phi'(\lambda)-\bar\phi'(\lambda)}\le Ct/2+2\Delta_\star/t .
\]
By \eqref{eq:c-3-9}, $\E\Delta_\star\le3Cm^{-1/2}$. Take $t=\min(\lambda/2,m^{-1/4})$. Then
$\E\abs{\phi'(\lambda)-\bar\phi'(\lambda)}\le Cm^{-1/4}$.

\textbf{Step 6} (conclusion). By \eqref{eq:c-3-9}, $\E\abs{c_m-\bar c}\le Cm^{-1/2}$, and
\[
\E\abs{q_m-\bar q}\le\E\abs{c_m-\bar c}+\lambda\,\E\abs{\phi'-\bar\phi'}\le Cm^{-1/4}.
\]
Moreover
\[
\deltahat-\delta=\frac{\bar c^2}{\bar q}-\frac{c_m^2}{q_m}=\frac{\bar c^2-c_m^2}{\bar q}
+\frac{c_m^2}{q_m}\cdot\frac{q_m-\bar q}{\bar q}.
\]
Since $0<c_m,\bar c\le1$ and $c_m^2\le q_m$,
\[
\abs{\deltahat-\delta}\le\bigl(2\abs{c_m-\bar c}+\abs{q_m-\bar q}\bigr)/\bar q,
\]
and $\bar q\ge\bar c^2=(\lambda/\mu)^2\ge c_\lambda^2$ (Lemma~\ref{lem:b-fixed}). So
$\E\abs{\deltahat-\delta}\le Cm^{-1/4}\le Cn^{-1/4}$. The average of $\deltahat$ over the folds satisfies the same bound,
by the triangle inequality.
\end{proof}

\begin{remark}[What the index measures]
Let $w_1,\dots,w_m$ now denote the eigenvalues of $I-H_k$. By Step~1,
\[
\deltahat=1-\frac{\bigl(\frac1m\sum_tw_t\bigr)^2}{\frac1m\sum_tw_t^2} .
\]
This is the variance of these eigenvalues divided by their mean square, a measure of their relative spread. It is $0$
when all of them are equal.
\end{remark}

\begin{remark}
(1) The exponent $1/4$ is an artefact of Step~5, where a derivative is obtained from values. In simulations with $p$ proportional to
$n$ and $n$ from $50$ to $1600$, the product $n\,\E\abs{\deltahat-\delta}$ stayed between $0.16$ and $0.74$ and did not grow. A two-resolvent equivalent at
equal training sets (Proposition~\ref{prop:b-two} with identical sets and the second matrix equal to the identity) would
give the rate $m^{-1/2}$ directly; it is not needed here. Another route to a better exponent, which we have not carried
out, uses that $\phi$ and $\bar\phi$ have bounded derivatives of every order: a difference quotient of order $j$ in
Step~5 would give the exponent $1/2-1/(2j)$. (2) A published alternative to Proposition~\ref{prop:b-one} for Step~4 is the
deterministic equivalent of \citet{rubio2011spectral} or the Marchenko--Pastur--Silverstein equation
\citep{marchenko1967distribution,silverstein1995empirical}; neither is used here. (3) For leave-one-out, $\deltahat$ may be
computed from one leave-one-out fit or from the fit on all $n$ points: $\delta$ changes by $O(1/n)$
(Lemma~\ref{lem:b-fixed-m}).
\end{remark}

\subsection{Coverage}\label{app:clt-coverage}

\begin{proof}\textbf{of Theorem~\ref{thm:coverage}.}
We first assume (S) and (G); the case (L) comes at the end. Let $z>0$, let $s_n/\sqrt n$ be the naive standard error, and
let $\rho_n:=\vn/(\Ebar g^2)^{1/2}$ be the exact finite-$n$ ratio. Put $\mathsf T_n=\Un/\vn$ and
$\mathsf s_n=s_n/(\Ebar g^2)^{1/2}$. Then $s_n/\vn=\mathsf s_n/\rho_n$. Let
$\mathfrak d_n:=\dtv(\mathsf T_n,\Normal(0,1))$; under (G), $\mathfrak d_n\le Cn^{-1/2}$ (Theorem~\ref{thm:clt}). For
every $x\ge0$ the set $[-x,x]$ is Borel, so $\abs{\Prob(\abs{\mathsf T_n}\le x)-(2\Phi(x)-1)}\le\mathfrak d_n$. We use two
elementary facts.
\begin{itemize}[leftmargin=*]
\item[(V1)] For $x\ge0$ and $0\le t\le1/2$,
$\abs{\Phi(x(1\pm t))-\Phi(x)}\le t\,x\,\phi_0(x/2)\le t/2$, where $\phi_0$ is the standard normal density (indeed
$\sup_xx\phi_0(x/2)=2\exp(-1/2)/\sqrt{2\pi}<1/2$).
\item[(V2)] For $u\ge0$, $\abs{u-1}\le\abs{u^2-1}$.
\end{itemize}

\textbf{Step 0} (small $n$, and bounds used below). For a held-out residual $r$ we have $\E g_1^2\le\E r^4\le C$, because
$\E[g_1^2\mid T_k]$ is the conditional variance of $r^2$, and by~\ref{it:c-MF3}. Also
$\rho_n^2=\vn^2/\E g_1^2$, $\sigma^4\varpi\le\vn^2\le C$ (Proposition~\ref{prop:c-variance}) and
$\sigma^4\varpi\le\E g_1^2\le C$ (the proof of Lemma~\ref{lem:naive}). So $c\le\rho_n^2\le C$ with constants $c,C>0$. The
limits $\rho^2(\delta,K)$, $\vsig^2$ and $R$ are bounded as well (Lemma~\ref{lem:b-fixed}). Theorem~\ref{thm:ridge}
holds for all $n$, but Corollary~\ref{cor:ratio} is stated for $n$ larger than a constant $n_0$. For smaller $n$ every statement of
the theorem holds after enlarging $C$, because the quantities that are compared are bounded. In the same way, the choices
$t=n^{-1/4}$ and $t=n^{-1/8}$ below require $n$ larger than a constant ($n\ge16$ in part~(i); $n\ge6^8$, about $1.7$
million, in Step~3 of part~(ii)). For smaller $n$ the bounds hold after enlarging $C$, that is, they are trivial. So the
bounds are statements of rate.

\medskip
\textbf{Part (i): the naive interval.} We show that, uniformly in $z>0$ and in $K$,
\begin{equation}\label{eq:c-2-8}
\Bigl|\Prob\Bigl(\abs{\CV-\Errfold}\le z\,s_n/\sqrt n\Bigr)-\Bigl(2\Phi\Bigl(\frac{z}{\rho_n}\Bigr)-1\Bigr)\Bigr|
\le Cn^{-1/4}.
\end{equation}

\textbf{Step 1.} The coverage event is
\[
\{\abs{\CV-\Errfold}\le zs_n/\sqrt n\}=\{\abs{\Un}\le zs_n\}=\{\abs{\mathsf T_n}\le z\,\mathsf s_n/\rho_n\}.
\]

\textbf{Step 2.} Fix $t\in(0,1/2]$. On the event $\{\abs{\mathsf s_n-1}\le t\}$, the set
$\{\abs{\mathsf T_n}\le z(1-t)/\rho_n\}$ is contained in the coverage event, which is contained in
$\{\abs{\mathsf T_n}\le z(1+t)/\rho_n\}$.

\textbf{Step 3.} So, by (V1),
\begin{align*}
\Prob(\text{coverage})&\le2\Phi\Bigl(\frac{z(1+t)}{\rho_n}\Bigr)-1+\mathfrak d_n+\Prob(\abs{\mathsf s_n-1}>t)\\
&\le2\Phi\Bigl(\frac{z}{\rho_n}\Bigr)-1+t+\mathfrak d_n+\Prob(\abs{\mathsf s_n-1}>t).
\end{align*}
The lower bound is symmetric.

\textbf{Step 4.} By (V2), Markov's inequality and Lemma~\ref{lem:naive},
\[
\Prob(\abs{\mathsf s_n-1}>t)\le\Prob\bigl(\abs{s_n^2-\Ebar g^2}>t\,\Ebar g^2\bigr)\le\frac{Cn^{-1/2}}{t\,\sigma^4\varpi}.
\]

\textbf{Step 5.} Take $t=n^{-1/4}$ (for $n\ge16$). Then \eqref{eq:c-2-8} follows. Nothing depends on $z$.

\textbf{Step 6} (the ratio). Under (G), Corollary~\ref{cor:ratio} reads $\abs{\rho_n^2-\rho^2(\delta,K)}\le Cn^{-1/2}$.
Its hypothesis on the limit of the naive term holds, since this limit is $2R^2\ge2\sigma^4$ here. This is the second claim of part~(i).
Moreover $\rho(\delta,K)\ge1$ and $\rho_n^2\ge2\sigma^4/\Ebar g^2\ge c>0$ (Step~0). So
$\abs{1/\rho_n-1/\rho(\delta,K)}\le Cn^{-1/2}$ and $\abs{\Phi(z/\rho_n)-\Phi(z/\rho(\delta,K))}\le Czn^{-1/2}$. Hence the
naive interval has coverage $2\Phi(z/\rho(\delta,K))-1+O(n^{-1/4})$, uniformly in $z$ in a bounded set and in $K$. The
error is additive: when $\delta\to0$ the statement only says that $\rho_n\to1$.

\medskip
\textbf{Part (ii): the corrected interval.} Let $\widehat\rho=\rho(\deltahat,K)$, with $\deltahat$ of
Lemma~\ref{lem:index}. Steps~1 to~3 treat the interval with $s_n^2\rho^2(\deltahat,K)$: we show that
$\widehat\rho/\rho_n\to1$ in probability and that $\CV\pm z\,\widehat\rho\,s_n/\sqrt n$ covers $\Errfold$ with probability
$2\Phi(z)-1+O(n^{-1/8})$. Step~4 treats the interval with $\widehat V$.

\textbf{Step 1} ($\rho$ is Lipschitz in $\delta$). Let $\varphi(d):=d(1-d)^2/(1-sd)^3$. Then
\[
\varphi'(d)=\frac{(1-d)^2-2d(1-d)}{(1-sd)^3}+\frac{3sd(1-d)^2}{(1-sd)^4}.
\]
Since $1-sd\ge1-d$, we get $\abs{\varphi'(d)}\le(1+d)/(1-d)^2+3/(1-d)^2\le5/(1-d)^2$. So
$\abs{d\rho^2/d\delta}\le10/(1-d)^2\le40/c_\lambda^2$ for $d\le1-c_\lambda/2$, uniformly in $K$.

\textbf{Step 2.} We have $\delta\le1-c_\lambda$ (Lemma~\ref{lem:b-fixed}(c)). On the event
$\mathcal E_1=\{\abs{\deltahat-\delta}\le c_\lambda/2\}$,
$\abs{\widehat\rho^{\,2}-\rho^2(\delta,K)}\le(40/c_\lambda^2)\abs{\deltahat-\delta}$. With Step~6 of part~(i),
\[
\abs{\widehat\rho^{\,2}-\rho_n^2}\le(40/c_\lambda^2)\abs{\deltahat-\delta}+Cn^{-1/2}\quad\text{on }\mathcal E_1,
\]
and $\rho_n^2\ge c$. By (V2), Markov's inequality and Lemma~\ref{lem:index}, for $t\ge Cn^{-1/2}$,
\begin{align*}
\Prob(\abs{\widehat\rho/\rho_n-1}>t)
&\le\Prob(\mathcal E_1\text{ fails})+\Prob\Bigl(\frac{40}{c_\lambda^2}\abs{\deltahat-\delta}+Cn^{-1/2}>ct\Bigr)\\
&\le Cn^{-1/4}/t .
\end{align*}

\textbf{Step 3.} The coverage event of this interval is
$\{\abs{\mathsf T_n}\le z(\widehat\rho/\rho_n)\,\mathsf s_n\}$. If $\abs{\widehat\rho/\rho_n-1}\le t$ and
$\abs{\mathsf s_n-1}\le t$ with $t\le1/6$, then $\abs{(\widehat\rho/\rho_n)\mathsf s_n-1}\le3t$. As in part~(i),
\[
\abs{\Prob(\text{coverage})-(2\Phi(z)-1)}\le\mathfrak d_n+3t+Cn^{-1/4}/t+Cn^{-1/2}/t .
\]
Take $t=n^{-1/8}$. The bound is $O(n^{-1/8})$.

\textbf{Step 4} (the interval with $\widehat V$ of \eqref{eq:V-hat}, under (G) or (L), with a rate). Let
$\widehat\vsig^2:=(1-\deltahat)\,\CV$ and
\[
\widehat\rho_{\mathrm{kur}}^{\,2}=1+\frac{4\deltahat(1-\deltahat)^2}{(2+\widehat k)(1-s\deltahat)^3}.
\]
In the notation of Step~1,
\begin{align*}
\widehat V&=s_n^2+\frac{4\widehat\vsig^4\deltahat}{(1-s\deltahat)^3}=s_n^2+4\,\CV^2\varphi(\deltahat),\\
\text{and we put}\quad V_n&:=\Ebar g^2+\frac{4\vsig^4\delta}{(1-s\delta)^3}=\Ebar g^2+4R^2\varphi(\delta)
\end{align*}
(recall that $\vsig^2=(1-\delta)R$). By Lemma~\ref{lem:naive}, $2+\widehat k=s_n^2/\CV^2$. So
\begin{equation}\label{eq:c-2-9}
\widehat\rho_{\mathrm{kur}}^{\,2}\,s_n^2=s_n^2+\frac{4\deltahat(1-\deltahat)^2\CV^2}{(1-s\deltahat)^3}=\widehat V
=s_n^2+\frac{4\widehat\vsig^4\deltahat}{(1-s\deltahat)^3}.
\end{equation}

\emph{Step 4a.} By Theorem~\ref{thm:ridge}, $\abs{\vn^2-V_n}\le Cn^{-1/2}$ (the folds have equal sizes, so the fold-size
weighted target $\Errw$ is $\Errfold$). And $\vn^2\ge\sigma^4\varpi$ by \eqref{eq:c-2-1}.

\emph{Step 4b.} By Lemma~\ref{lem:naive}, $\E\abs{\CV-\bar R}\le Cn^{-1/2}$, where $\bar R=\E R_1$. By
Proposition~\ref{prop:b-resid}, applied with both training sets equal to $T_k$ and overlap $o=1$,
$\abs{\bar R-R}\le Cm^{-1/2}$. So $\E\abs{\CV-R}\le Cn^{-1/2}$.

\emph{Step 4c.} Let $\mathcal E_2:=\mathcal E_1\cap\{\CV\le R+1\}$, with $\mathcal E_1$ as in Step~2. By Markov's inequality,
Lemma~\ref{lem:index} and Step~4b, $\Prob(\mathcal E_2\text{ fails})\le Cn^{-1/4}$. On $\mathcal E_2$, $1-\deltahat\ge c_\lambda/2$, so
$0\le\varphi(\deltahat)\le1/(1-\deltahat)\le2/c_\lambda$ (use $1-sd\ge1-d$), and
$\abs{\varphi(\deltahat)-\varphi(\delta)}\le(20/c_\lambda^2)\abs{\deltahat-\delta}$ by Step~1. Hence, on $\mathcal E_2$,
\[
\abs{\CV^2\varphi(\deltahat)-R^2\varphi(\delta)}\le\abs{\CV-R}\,(2R+1)\,\frac2{c_\lambda}
+R^2\,\frac{20}{c_\lambda^2}\abs{\deltahat-\delta}.
\]
Here $R\le C$ by Lemma~\ref{lem:b-fixed}(e). With Step~4a, on $\mathcal E_2$,
\[
\abs{\widehat V-\vn^2}\le\abs{s_n^2-\Ebar g^2}+C\abs{\CV-R}+C\abs{\deltahat-\delta}+Cn^{-1/2}.
\]

\emph{Step 4d.} The three random terms have expectations at most $Cn^{-1/2}$, $Cn^{-1/2}$ and $Cn^{-1/4}$
(Lemma~\ref{lem:naive}, Step~4b, Lemma~\ref{lem:index}). By Markov's inequality, for $Cn^{-1/2}\le t\le1/2$,
\[
\Prob\bigl(\abs{\widehat V/\vn^2-1}>t\bigr)\le Cn^{-1/4}/t .
\]

\emph{Step 4e.} The coverage event of the interval $\CV\pm z(\widehat V/n)^{1/2}$ is
$\{\abs{\mathsf T_n}\le z(\widehat V/\vn^2)^{1/2}\}$. By (V2),
$\abs{(\widehat V/\vn^2)^{1/2}-1}\le\abs{\widehat V/\vn^2-1}$. As in Steps~2 and~3 of part~(i),
\[
\abs{\Prob(\text{coverage})-(2\Phi(z)-1)}\le\mathfrak d_n+t+Cn^{-1/4}/t .
\]
With $t=n^{-1/8}$ this is at most $\mathfrak d_n+Cn^{-1/8}$, uniformly in $z>0$ and $K$. Under (G),
$\mathfrak d_n\le Cn^{-1/2}$ (Theorem~\ref{thm:clt}), and the total is $O(n^{-1/8})$.

\medskip
\textbf{Part (iii): leave-one-out and $\ErrXY$.} Take $K=n$ and assume (S) and (G). We show that
$\sqrt n(\CV-\ErrXY)/\vn\to\Normal(0,1)$ in distribution with Kolmogorov distance $O(n^{-1/3})$, and that parts~(i)
and~(ii) hold with $\ErrXY$ in place of $\Errfold$.

Put $U_n':=\sqrt n(\CV-\ErrXY)=\Un+\Delta_n$ with $\Delta_n=\sqrt n(\Errfold-\ErrXY)$. By
Corollary~\ref{cor:loo}, $\Lnorm{\Delta_n}{2}\le Cn^{-1/2}$. For $x$ real and $t>0$,
\begin{align*}
\Prob(U_n'/\vn\le x)&\le\Prob(\mathsf T_n\le x+t)+\Prob(\abs{\Delta_n}>t\vn)\\
&\le\Phi(x)+\frac{t}{\sqrt{2\pi}}+\mathfrak d_n+\frac{C}{nt^2\vn^2},
\end{align*}
and symmetrically from below. Take $t=n^{-1/3}$ and use $\vn^2\ge2\sigma^4$. The Kolmogorov distance between $U_n'/\vn$
and $\Normal(0,1)$ is $O(n^{-1/3})$.

For the intervals, $\{\abs{U_n'}\le zs_n\}$ is contained in $\{\abs{\Un}\le zs_n+t\}$ up to an event of probability
$C/(nt^2)$, and it contains $\{\abs{\Un}\le zs_n-t\}$ up to such an event. The shift $t$ changes the normal
probabilities by at most $2t/(\vn\sqrt{2\pi})$. So (i) and (ii) hold for $\ErrXY$ with an extra error
$O(n^{-1/3})$, which is smaller than the errors already present.

\medskip
\textbf{The case (L).} Assume (S) and (L). As in the statement, let $d_n:=n^{-1/2}$ for $K=n$ and
$d_n:=(1+K)n^{-1/2}$ for $K<n$ (the bounds of Theorem~\ref{thm:clt-smooth}); the bounds below are informative for $K=n$
and for $K=o(n^{1/2})$. The rows are i.i.d.\ under (L), so Lemma~\ref{lem:naive}, Lemma~\ref{lem:index} and the ridge law
apply. By Theorem~\ref{thm:clt-smooth}, $\mathfrak d_n\le Cd_n$.

In part~(i), Steps~1 to~5 are unchanged, and the total error is $C(n^{-1/4}+d_n)$, uniformly in $z>0$.

The ratio is given by Corollary~\ref{cor:ratio} for general fourth moments. Its hypothesis holds, because the limit of the
naive term is at least $\Var(\eps^2)=\sigma^4\varpi>0$:
\[
\rho_n^2=1+\frac{4\delta(1-\delta)^2}{(2+k_r)(1-s\delta)^3}+O(n^{-1/2}),
\]
where $k_r$ is the limit of the excess kurtosis of a held-out residual. The coverage of the naive interval is then
$2\Phi(z/\rho_n)-1+O(n^{-1/4}+d_n)$.

Part~(ii) holds for the interval with $\widehat V$, that is with $\widehat\rho_{\mathrm{kur}}$, or equivalently
\eqref{eq:c-2-9}. This is Step~4, which was written under (G) or (L); it gives the error $C(n^{-1/8}+d_n)$.

It does \emph{not} hold in general for the interval with the Gaussian formula $\rho(\deltahat,K)$. Indeed,
Lemmas~\ref{lem:naive} and~\ref{lem:index} and Step~1 show that $\rho(\deltahat,K)^2s_n^2/\vn^2$ is close, in probability,
to $\rho^2(\delta,K)/\rho_n^2$. Up to $O(n^{-1/2})$ this ratio is
\[
\frac{1+2\varphi(\delta)}{1+4\varphi(\delta)/(2+k_r)},
\]
with $\varphi$ of Step~1 of part~(ii). When $\abs{k_r}$ and $\delta$ are both bounded away from $0$, it stays away from $1$, so that
interval does not have asymptotic coverage $2\Phi(z)-1$. Both conditions are needed: if $k_r\to0$ or $\delta\to0$, the ratio tends to $1$.
\end{proof}

\begin{remark}[Finite samples]\label{rem:c-finite}
The bounds above are rates. Table~\ref{tab:inf-coverage} shows the simulated coverage of the naive and of the corrected
interval at moderate sample sizes. In the seven Gaussian settings of the table, the corrected interval covers between
$0.944$ and $0.948$ at $n=400$, with standard errors of at most $0.005$.

The estimation of $\delta$ is not the cause of the shortfall in the one setting where we compared. There $\Sigma=I$, $p=n/2$, $K=5$ and
$\lambda=0.1$, the data are Gaussian, and the interval is the one with the Gaussian formula $\rho(\cdot,K)$. With $\deltahat$ it covers
$0.920$ and $0.937$ at $n=100$ and $200$. With the true $\delta$, in a separate program, it covers $0.922$ and $0.938$. The standard
errors are at most $0.006$.
 For non-Gaussian entries the choice of the interval
matters. With uniform design and noise, $n=400$ and nominal level $0.95$, the interval with $\widehat V$ covers $0.946$ both for $K=5$ and
for $K=n$. The interval with the Gaussian formula $\rho(\deltahat,K)$ covers $0.931$ and $0.926$ (standard error $0.0015$).
The law predicts limits of about $0.936$ and $0.929$ for it.
\end{remark}
\begin{table}[t]
\centering
\footnotesize
\setlength{\tabcolsep}{5pt}
\begin{tabular}{@{}llcccccc@{}}
\toprule
 & & \multicolumn{3}{c}{Naive interval: measured (predicted)} & \multicolumn{3}{c}{Corrected interval~\eqref{eq:V-hat}} \\
\cmidrule(lr){3-5}\cmidrule(l){6-8}
$p/n$ & $K$ & $n=50$ & $n=100$ & $n=200$ & $n=50$ & $n=100$ & $n=200$ \\
\midrule
$0.5$ & $2$ & $0.872$ $(0.920)$ & $0.895$ $(0.919)$ & $0.906$ $(0.919)$ & $0.908$ & $0.928$ & $0.938$ \\
$0.5$ & $5$ & $0.818$ $(0.861)$ & $0.836$ $(0.859)$ & $0.850$ $(0.863)$ & $0.909$ & $0.929$ & $0.940$ \\
$0.5$ & $n$ & $0.806$ $(0.845)$ & $0.822$ $(0.843)$ & $0.831$ $(0.844)$ & $0.912$ & $0.930$ & $0.938$ \\
$1.5$ & $5$ & $0.787$ $(0.839)$ & $0.809$ $(0.836)$ & $0.824$ $(0.840)$ & $0.907$ & $0.926$ & $0.937$ \\
$1.5$ & $n$ & $0.704$ $(0.759)$ & $0.721$ $(0.752)$ & $0.731$ $(0.743)$ & $0.907$ & $0.925$ & $0.939$ \\
$p=2$ & $5$ & $0.903$ $(0.940)$ & $0.927$ $(0.946)$ & $0.936$ $(0.947)$ & $0.915$ & $0.932$ & $0.938$ \\
$p=2$ & $n$ & $0.905$ $(0.941)$ & $0.928$ $(0.946)$ & $0.935$ $(0.946)$ & $0.914$ & $0.933$ & $0.937$ \\
\bottomrule
\end{tabular}
\caption{Simulated coverage of $\Errfold$ at nominal level $0.95$. Gaussian data, eigenvalues of $\Sigma$ decreasing geometrically from $3$ to
$0.15$ (for $p=2$ they are $4$ and $0.5$), $\lambda=0.1$, $\sigma=\norm{\betastar}=1$, about $19{,}000$ to $60{,}000$ replications. The prediction is $2\Phi(1.96/\rho_n)-1$ with the simulated $\rho_n$. Standard errors of the coverages are at
most $0.003$.}
\label{tab:inf-coverage}
\end{table}

\begin{remark}[Cost and bias of the cross-influence estimator]\label{rem:c-cross}
The estimator $\widehat V_{\mathrm{cross}}$ of \eqref{eq:cross-est} is not covered by the proofs above. For ridge it costs $K$ fits,
$O(n^2p)$ operations and the storage of $n^2$ numbers. We measured its bias in simulations with $p=n/2$, $K=5$ and $\lambda=0.1$. The average
of $\widehat V_{\mathrm{cross}}$, divided by an estimate of the naive variance, was $1.996$, $1.944$ and $1.915$ at $n=100$, $200$ and
$400$, where the law gives $1.896$. The relative standard deviation of this ratio was $0.140$, $0.095$ and $0.063$. For the closed form
with $\widehat k=0$ it was below $0.005$.

A heuristic count agrees with a bias that vanishes. The change of the risk caused by one point is of order $1/m$, while $\Dinf{j}g(z_i)$ is of
order $m^{-1/2}$. So, by the Cauchy--Schwarz inequality, the products that contain a change of the risk are at most of order $m^{-3/2}$,
against $1/m$ for the main term. This is not a proof of consistency.
\end{remark}

\begin{remark}[Other evaluation losses]\label{rem:c-losses}
For \eqref{eq:inf-general} with a loss other than the square, the Gaussian law of the noise is needed. In
Theorem~\ref{thm:smooth}, specialised to least-squares training, the cross term contains $\E[L'(W_1)W_2]$ for two residuals $W_1,W_2$ of the
same fresh point under two fold models. If $(W_1,W_2)$ is Gaussian, this is a multiple of $\E[L'(W_1)W_1]$, which the held-out
residuals estimate.

The multiple is as follows, for $\Sigma=I$, a Gaussian design and centred Gaussian noise. For $\ltr(u)=u^2/2$ we have $\Psic(u)=\theta u$ with
$\theta=c/(1+c)$. So $\Gamma=\theta^2$, $\delta=\theta^2/\aspect$ and $\aL(q_s)=\theta\,\E[L'(W_1)W_2]$ (proof of
Corollary~\ref{cor:squared}(c)). The residuals $W_1$ and $W_2$ are centred Gaussian with the law of $W$. Their correlation is
$c_{12}=(1-\delta)/(1-s\delta)$, by Steps~2 and~3 of the same proof. So $\E[L'(W_1)W_2]=c_{12}\,\E[L'(W)W]$, and
\[
\frac{\aL(q_s)^2}{\aspect-s\Gamma}=\frac{\theta^2c_{12}^2\,(\E[L'(W)W])^2}{\aspect(1-s\delta)}
=\bigl(\E[L'(W)W]\bigr)^2\,\frac{\delta(1-\delta)^2}{(1-s\delta)^3}.
\]
This is the population version of the second term of \eqref{eq:inf-general}. Without Gaussian noise the cross term is in general not a function of $\E[L'(r)r]$ and $\delta$.
\end{remark}

\subsection{Unequal folds and other targets}\label{app:clt-other}

\begin{remark}[Unequal folds; outline, not proved in detail]\label{rem:c-unequal}
Let the fold sizes $\fsize_k$ differ by at most one, so that there are two training sizes $m^-$ and $m^+$.
Lemma~\ref{lem:c-shortcut} holds for each fold with the auxiliary resolvent of its own size. The statistic
$\sqrt n(\CV-\Errw)$, with $\Errw=\sum_k(\fsize_k/n)R_k$, is then the sum of two functions of the form \eqref{eq:c-2-3}.
The inequalities $n\le2m$ and $\fsize\le m$ can fail for the smaller training size ($n=3$, $K=2$). They are replaced by
$n\le3m^-$ and $\fsize_k\le2m^-$, which hold for every $n\ge3$. So \eqref{eq:c-2-4} holds with $G_1,G_2$ multiplied by an
absolute constant. Proposition~\ref{prop:c-variance} does not use the fold sizes. Hence Theorem~\ref{thm:clt} holds for
$\sqrt n(\CV-\Errw)$ with its constant multiplied by an absolute constant. For the unweighted target,
$\sqrt n(\Errw-\Errfold)=\sqrt n\sum_k(\fsize_k/n-1/K)R_k$ has coefficients of order $1/n$, a gradient of order
$K/n\le1$, a Hessian of order $n^{-1/2}$ and an $L^2$ norm of order $n^{-1/2}$ (Theorem~\ref{thm:ridge}). So the same
theorem should hold for $\sqrt n(\CV-\Errfold)$ centred at its mean.
\end{remark}

\begin{remark}[Other targets; not proved in detail]
The method needs only a smooth function with a gradient of order $1$, a Hessian of order $n^{-1/2}$ in operator norm, and
a variance bounded below. The statistic $\sqrt n(\CV-\E\,\CV)$ satisfies the two derivative bounds by Step~1 in the
proof of Proposition~\ref{prop:c-hessian}. The quantity $\sqrt n$ times the risk of the model fitted on all the data is a
function of the same type as $\sqrt n$ times the fold risks, so $\sqrt n(\CV-\ErrXY)$ also has these orders; this has not
been written out. What is missing is a lower bound on the variances of these statistics. The projection argument of
Proposition~\ref{prop:c-variance} does not give it directly, because for these targets the other points contribute to the
first-order projection.
\end{remark}

\subsection{What is open for general entries}\label{app:clt-open}

For entries that are not smooth images of a Gaussian (Rademacher designs, heavy-tailed noise) neither part of
\eqref{eq:c-1-1} applies, and asymptotic normality is \emph{open}. A comparison with \emph{Gaussian} entries cannot work,
because $\vn^2$ depends on the fourth moments (Theorem~\ref{thm:ridge}). For $p=1$, $\betastar=0$, $\sigma=1$ one has
$\Un=n^{-1/2}\sum_i(\eps_i^2-1)+o(1)$, with limit $\Normal(0,2)$ for Gaussian noise and $0$ for Rademacher noise. The second case also
shows that $\vn^2$ must be bounded below. We see two routes. Neither is carried out, and nothing in this section is
used elsewhere.

\paragraph{Lindeberg replacement with four matched moments} \citep{chatterjee2006generalization}. Let
$\omega^1$ have i.i.d.\ rows, independent standardised entries, i.i.d.\ noise and enough moments, and let $\omega^0$
satisfy (L), with fixed $c_1,c_2$ and the same first four moments in every coordinate. Replace the coordinates one at a
time, with $\omega^{(j)}[t]$ having the value $t$ at coordinate $j$. For a test function $\mathfrak f:\R\to\R$ with five bounded derivatives,
\begin{equation}\label{eq:c-M-a}
\abs{\E\mathfrak f(\Un(\omega^1))-\E\mathfrak f(\Un(\omega^0))}\le\frac1{120}\sum_{j=1}^N\sum_{\iota=0,1}
\E\Bigl[\abs{\omega_j^\iota}^5\sup_{\abs t\le\abs{\omega_j^\iota}}\abs{\partial_j^5(\mathfrak f\circ\Un)(\omega^{(j)}[t])}\Bigr].
\end{equation}
The missing estimate is that the right side tends to $0$. It is \emph{conjectured} to hold for $K$ fixed or $K=n$. This
would give normality of $\Un/\vn$, because the two variances agree up to $Cn^{-1/2}$ by Theorem~\ref{thm:ridge}. It is \emph{derived}, not
proved, that the noise coordinates contribute only $n^{-1/2}$. It is also derived that the contribution of generic design coordinates tends to
$0$, given entrywise derivative bounds of the type of an isotropic local law that we do not have. The columns that carry a visible part of the
bias need a further bound, which is not written.

On this route the lower bound of the variance need not be assumed. The noise of $\omega^0$ has the same fourth moment as that of
$\omega^1$, so both have the same $\varpi$, and Proposition~\ref{prop:c-variance} gives $\vn^2\ge\sigma^4\varpi$. Moreover
$\varpi\ge c(c_1)>0$ for every standardised law of the form $u(G)$ with $\abs{u'}\le c_1$. Suppose not. Then there are such functions
$u_\nu$ with $\Var(u_\nu(G)^2)\to0$. They are $c_1$-Lipschitz, and $\E u_\nu(G)=0$ gives $\abs{u_\nu(0)}\le c_1\E\abs G$. So
$\abs{u_\nu(x)}\le c_1(\abs x+\E\abs G)$, which allows dominated convergence for the moments up to order four. A subsequence converges
locally uniformly to a continuous function $u$ with $\E u(G)=0$, $\E u(G)^2=1$ and $\Var(u(G)^2)=0$. Hence $u^2=1$ everywhere, and by continuity $u$ is constant. This
contradicts $\E u(G)=0$.

Which laws can be matched? It is derived, from the classical truncated moment problem \citep{curto1991recursiveness}, that a standardised law with third
and fourth moments $(\mathfrak m_3,\mathfrak m_4)$ can be matched within (L) when $\mathfrak m_4>1+\mathfrak m_3^2$. The constants
$c_1,c_2$ then depend on $(\mathfrak m_3,\mathfrak m_4)$, and they grow without bound when $\mathfrak m_4$ approaches
$1+\mathfrak m_3^2$. The route needs constants that do not depend on $n$. So the pairs $(\mathfrak m_3,\mathfrak m_4)$ of all the columns
and of the noise must stay, for all $n$ and $p$, in one compact subset of $\{\mathfrak m_4>1+\mathfrak m_3^2\}$. This is
automatic when the entries are i.i.d.\ with one fixed law. Two-point laws have $\mathfrak m_4=1+\mathfrak m_3^2$ and cannot be matched. One could
match them approximately, with the same third moment and a slightly larger fourth moment. Then the fourth-order terms of the
expansion would have to be bounded as well, and $\vn^2\ge c>0$ would have to be assumed. We have not examined this further.

\paragraph{Stein's method for functions of independent points} \citep{chatterjee2008new}. Let $\Delta_i\Un$ be the change of
$\Un$ when $z_i$ is replaced by an independent copy. Then the Wasserstein distance of $\Un/\vn$ to $\Normal(0,1)$ is at
most $\Var(\E[\mathsf T\mid\Un])^{1/2}/\vn^2+\sum_i\E\abs{\Delta_i\Un}^3/(2\vn^3)$, where $\mathsf T=\sum_i\mathsf T_i$ and
$\mathsf T_i$ is a weighted average, over sets $J$ not containing $i$, of $\Delta_i\Un\,\Delta_i\Un^{J}/2$ (the
superscript $J$ means that the points of $J$ are replaced by copies). It is \emph{derived}, not written, that the second
term is $O(n^{-1/2})$. The missing estimate, which is \emph{open}, is
\begin{equation}\label{eq:c-M-b}
\Var(\mathsf T)\to0 .
\end{equation}
The Efron--Stein inequality \citep{steele1986efron} bounds $\Var(\mathsf T)$ through second differences
$\Delta_i\Delta_j\Un$, each of order $1/n$. A counting argument (\emph{derived}) gives $\Var(\mathsf T)=O(1/n)$ if they add
incoherently and only $O(1)$ if they add coherently. The terms in which $z_i$ itself is resampled add $O(1/n)$ in total and do not change the
count. So \eqref{eq:c-M-b} is the discrete analogue of the operator-norm bound of Proposition~\ref{prop:c-hessian}.

This route needs neither smooth entries nor a matching law, and it also covers two-point laws. Here $\vn^2\ge c>0$ has to be assumed. For large $n$ it is
enough that one of $\Var(\eps^2)$, $\sigma^2B$, $\delta\vsig^4$ is bounded below.

\paragraph{Moments of the noise.} Both routes need at least six moments of the noise. The difference $\Delta_i\Un$ contains
$n^{-1/2}(\eps_i^2-\eps_i'^2)$, where $\eps_i'$ is the noise of the copy, so its third absolute moment needs $\E\eps^6<\infty$. In \eqref{eq:c-M-a} the noise coordinates need six
moments as well. Student noise with five degrees of freedom is therefore outside both. For noise with four to six moments a truncation step would also
be missing.

\section{Proofs for Section~\ref{sec:smooth}}\label{app:smooth}

\paragraph{Data, folds and estimator.}
The points are $z_t=(x_t,\eps_t)$, $t=1,\dots,n$, independent and identically distributed, with
$y_t=x_t^\T\betastar+\eps_t$, the noise $\eps_t$ independent of $x_t$, and $\betastar\in\R^p$ deterministic. The number of
folds $K$ divides $n$ (equal folds), $F_1,\dots,F_K$ is a deterministic partition into sets of size $\fsize=n/K$, $T_k$ is
the complement of $F_k$, $m=n-n/K$ is the training size and $s=(K-2)/(K-1)$ is the fraction of $T_k$ shared with $T_l$,
$l\ne k$. Here $2\le K\le n$, and $K=n$ is leave-one-out. For a finite index set $T$ and the fixed constants $m$ and
$\lambda\ge0$ let
\[
\mathsf F_T(b)=\sum_{t\in T}\ltr(y_t-x_t^\T b)+\frac{m\lambda}{2}\norm{b}^2,\qquad
\betahat_T=\operatorname*{arg\,min}_b\mathsf F_T(b),\qquad e_T=\betahat_T-\betastar .
\]
The fold models are $\betahat_k=\betahat_{T_k}$. The same constant $m$ is used for every set $T$, also when $\abs T=m-1$
or $m-2$: leave-one-out refits keep the penalty of the fold. The residual of a point $t$ under the model of $T$ is
$r_t(T)=y_t-x_t^\T\betahat_T=\eps_t-x_t^\T e_T$. The Hessian and its inverse are
\[
S_T=\sum_{t\in T}\psi'(r_t(T))\,x_tx_t^\T+m\lambda I,\qquad A_T=S_T^{-1},\qquad \bar c_T=\tr A_T .
\]

\paragraph{Loss, risk and cross-influence.}
The evaluation loss $L$ may differ from the training loss $\ltr$. The risk of a coefficient vector $b$ is
$R(b)=\E_z L(y-x^\T b)$ for a fresh point $z$. For $i\notin T$ the centred held-out loss is
$g(z_i;T)=L(r_i(T))-R(\betahat_T)$. Then
\[
\CV=\frac1n\sum_iL(r_i(T_{k(i)})),\qquad\Errfold=\frac1K\sum_kR(\betahat_k),\qquad
\CV-\Errfold=\frac1n\sum_ig(z_i;T_{k(i)}),
\]
where $k(i)$ is the fold of $i$. For $i\in F_k$ and $j\in T_k$ the cross-influence is
$\Dinf{j}g(z_i)=g(z_i;T_k)-g(z_i;T_k\setminus\{j\})$. The inflation factor at sample size $n$ is
$\infl=n\Var(\CV-\Errfold)/\E g^2$, where $\E g^2=\E\,g(z_i;T_{k(i)})^2$ is the same for every $i$. Its limit is
$\infl_{\infty}(\aspect,s)$, defined in \eqref{eq:smooth-ratio}. Where the number of folds varies we write $\infl(K)$.
An M-estimator is invariant under permutations of its training points, because $\mathsf F_T$ is a sum over $T$. So the
identity of Proposition~\ref{prop:identity} applies to every rule of this appendix.

\paragraph{Assumptions.}
We work under Assumption~\ref{ass:smooth}, in short: (A1) $x_t\sim\Normal(0,I_p)$; (A2) $\E\abs\eps^k<\infty$ for all $k$
and $\Prob(\eps\ne0)>0$; (A3) $\ltr$ convex, $C^2$, $\ltr\ge\ltr(0)=0$, $\psi=\ltr'$ vanishes only at $0$,
$0\le\psi'\le M_1$, and $\psi'$ is $M_2$-Lipschitz; (A4) either (P) $\lambda>0$ and $p/m\to\aspect\in(0,\infty)$, or (U)
$\lambda=0$, $\psi'\ge c_{\min}>0$, $\aspect\in(0,1)$, or (B) $\lambda=0$, $\abs\psi\le M_0$, $\psi'>0$,
$\aspect\in(0,1)$; (A5) $\norm\betastar^2\to\sigen^2$; (A6) $L'$ is $M_L$-Lipschitz and $\Var L(\eps+aZ)>0$ for $a>0$.
Here and below $Z$ is a standard normal variable independent of $\eps$. ``All moments'' in (A2) is for simplicity: every
bound below uses finitely many moments of $\eps$, but we have not tracked the number.

\paragraph{Orders of magnitude.}
``Constants'' depend only on $\lambda$, $M_1$, $M_2$, $M_L$, $\abs{L'(0)}$, the moments of $\eps$, $\sup\norm\betastar$
and the bounds on $p/m$, and under (U) or (B) also on $c_{\min}$ or on $M_0$, $\psi'$ and the law of $\eps$. For random
variables $X=X_n$ and positive numbers $a_n$, we write $X=O_k(a_n)$ if for every $k\ge1$ there is a constant $C_k$ with
$(\E\abs X^k)^{1/k}\le C_ka_n$ for all $n$. We write $X=o_k(1)$ if $\E\abs X^k\to0$ for every $k$. When $X$ is indexed by
points $t$ (or pairs), the bound is uniform in the index. By H\"older's inequality, $O_k(a)\,O_k(b)=O_k(ab)$.

\paragraph{Index sets.}
In this appendix an \emph{index set} is a set $T$ of points with $m-8\le\abs T\le m+1$: a fold training set with a bounded
number of points removed, or all the $n=m+1$ points in the leave-one-out statement of Corollary~\ref{cor:smooth-loo}. All
bounds are uniform over such sets, and the lemmas hold for each of them. The proofs remove points one at a time ($j$ or
$i$ from a fold set, then $t$, then $u$, and once more inside Proposition~\ref{prop:d-one} when it is applied to a set
$U_a\setminus\{t\}$). The smallest sets they meet have $m-7$ elements (Proposition~\ref{prop:d-one} with $\abs T=m-5$,
then two points removed in Lemma~\ref{lem:d-lln}). Under (P) no lower bound on $\abs T$ is used in
Lemmas~\ref{lem:d-apriori}, \ref{lem:d-loo} and~\ref{lem:d-hessian}. The penalty constant is $m$ for all of them.

\paragraph{The limit objects.}
For $c\ge0$ and $u\in\R$ let $\prox_c(u)$ be the unique $r$ with $r+c\,\psi(r)=u$, and let
$\Psic(u)=u-\prox_c(u)=c\,\psi(\prox_c(u))$ be the effective score. A prime on $\Psic$ or $\prox_c$ is always a
derivative in $u$. For $a\ge0$ and $c\ge0$ let
\[
G(a,c)=\E\,\Psic'(\eps+aZ),\qquad Q(a,c)=\E\,\Psic(\eps+aZ)^2 .
\]
The unknowns $\tau>0$ and $c>0$ solve \eqref{eq:P1} and~\eqref{eq:P2}, which read in this notation
\[
G(\tau,c)+\lambda c=\aspect,\qquad Q(\tau,c)+(\lambda c)^2\sigen^2/\aspect=\aspect\tau^2 .
\]
Given $(\tau,c)$ and $q\in[-\tau^2,\tau^2]$, let $(G_1,G_2)$ be centred Gaussian with variances $\tau^2$ and covariance
$q$, independent of $\eps$, let $W_1=\eps+G_1$, $W_2=\eps+G_2$, $W=\eps+\tau Z$, and let
\begin{align*}
P(q)&=\E[\Psic(W_1)\Psic(W_2)], & \Gamma(q)&=\E[\Psic'(W_1)\Psic'(W_2)], & \aL(q)&=\E[L'(W_1)\Psic(W_2)],\\
\Gamma_1&=\Gamma(\tau^2)=\E\,\Psic'(W)^2, & V_L&=\Var L(W).
\end{align*}
The overlap $q_s$ solves~\eqref{eq:P3}, that is, $\aspect q=sP(q)+(\lambda c)^2\sigen^2/\aspect$.

\paragraph{Local symbols.}
Some letters have a meaning in this appendix only. Where two fits are compared, the index $a\in\{1,2\}$ tells them
apart. The state of a pair of fits (their error vectors and traces) is $\omega$, and $\omega^t$ is the state without the
point $t$ (Section~\ref{app:d-lln}). The number $\bar\nu_c=cM_1/(1+cM_1)$ is an upper bound for the slope of $\Psic$, and
$\mathsf z$ is the limit of $\betastar^\T e_T$. We write $\widetilde\Delta_j$ for the first-order guess of the displacement
$\Delta_j$ of the fit when the point $j$ joins, and $\mathsf V=m\tr(A_1A_2)$ for the scaled two-model trace. In the second
part, $\mathcal D$ denotes all the data without the two points $z_i$ and $z_j$. A superscript $\circ$, as in $A^{\circ}_T$,
$\bar c^{\circ}_T$ and $\mathsf V^{\circ}$, marks quantities built from a truncated inverse Hessian; they are used only when
$\lambda=0$, with an event $\mathcal E(T)$, a lower bound $h_0$ of the scaled Hessian and a radius $\varrho_0$. Fraktur
letters ($\mathfrak S$, $\mathfrak a$, $\mathfrak e$, $\mathfrak g$, $\mathfrak h$) denote auxiliary functions and scalars
that are defined where they are used. The variables $\vartheta=\Sigma^{1/2}b$ and $u=\Sigma^{1/2}(b-\betastar)$ and the
eigenvalues $\omega_a$ of $\Sigma$ occur in Section~\ref{app:d-gencov} only, where $a$ is a coordinate index.

\paragraph{Plan of the proof.}
Proposition~\ref{prop:identity} reduces the variance to $\E g^2$ and the cross term
$m\E[\Dinf{j}g(z_i)\,\Dinf{i}g(z_j)]$. Section~\ref{app:d-tools} collects classical tools and proves the lemmas on one
and two fits: the proximal map (Lemma~\ref{lem:d-prox}), a priori bounds (Lemma~\ref{lem:d-apriori}), the leave-one-out
response of the estimate (Lemma~\ref{lem:d-loo}), the Hessian of the full fit (Lemma~\ref{lem:d-hessian}) and a law of
large numbers for leave-one-out quantities (Lemma~\ref{lem:d-lln}). Proposition~\ref{prop:d-limit} shows that the limit
objects are well defined. Proposition~\ref{prop:d-one} gives the limits for one fold model,
Proposition~\ref{prop:d-two} the overlap of two fold models, and Proposition~\ref{prop:d-trace} the trace of the product
of their inverse Hessians, where the amplification factor appears. The rest of the appendix expands the cross-influence
(Lemma~\ref{lem:d-crossinf}), factorises the cross term over the two points (Lemma~\ref{lem:d-factor}), proves
Theorem~\ref{thm:smooth}, treats the case without penalty (Theorem~\ref{thm:smooth-unpen}, with
Lemmas~\ref{lem:d-eig}, \ref{lem:d-events} and~\ref{lem:d-rare}), and derives the corollaries and the statement on a
general covariance. Lemmas and propositions of the first part are proved there under (P); what changes under (U) and (B)
is written out in the proof of Theorem~\ref{thm:smooth-unpen}.

\IfFileExists{sections/app_d1_smooth_tools.tex}{\subsection{Classical tools}\label{app:d-tools}

The following facts are classical. In all of them $x\sim\Normal(0,I_p)$, $\mathcal H$ is a $\sigma$-field independent of
$x$, $Z$ is standard normal and $\mathsf m_k=\E\abs Z^k$.

\paragraph{(T1) Linear forms.}
If the vector $a$ is $\mathcal H$-measurable, then given $\mathcal H$, $x^\T a\sim\Normal(0,\norm a^2)$. So
$\E[\abs{x^\T a}^k\mid\mathcal H]=\mathsf m_k\norm a^k$.

\paragraph{(T2) Quadratic forms.}
If the $p\times p$ matrix $M$ is $\mathcal H$-measurable, then
$\E[\abs{x^\T Mx-\tr M}^k\mid\mathcal H]\le C_k\frob M^k$. For $k=2$ the left side is $2\frob{(M+M^\T)/2}^2$. The
variable $x^\T Mx-\tr M$ lies in the second Wiener chaos, where all $L^k$ norms are comparable
\citep{janson1997gaussian}; see also the Hanson--Wright inequality \citep{vershynin2018high}.

\paragraph{(T3) Sizes.}
Let $x_1,\dots,x_N$ be independent $\Normal(0,I_p)$ and $X$ the $N\times p$ matrix with rows $x_t^\T$. Then
$\E\max_t\norm{x_t}^k\le C_k(p+\log N)^{k/2}$ and $\E\opnorm X^k\le C_k(N+p)^{k/2}$. If $N>p$, the smallest singular
value satisfies $\Prob(s_{\min}(X)\le\sqrt N-\sqrt p-u)\le\exp(-u^2/2)$ for $u\ge0$. For every $N$ and $p$ the largest
one satisfies $\Prob(\opnorm X\ge\sqrt N+\sqrt p+u)\le\exp(-u^2/2)$ \citep[Theorem~II.13]{davidson2001local}.

\paragraph{(T4) Maxima.}
If, given $\mathcal H$, $(\mathsf x_1,\dots,\mathsf x_N)$ is a centred Gaussian vector with variances at most $v$ (with
$v$ $\mathcal H$-measurable), then $\E[\max_u\abs{\mathsf x_u}^k\mid\mathcal H]\le C_kv^{k/2}(1+\log N)^{k/2}$
\citep{boucheron2013concentration}. In the uses below $N\le2m$ and $p/m$ is bounded below, so $\log N\le Cp$. Hence
$p+\log N$ in (T3) is replaced by $p$ without further comment.

\paragraph{(T5) Integration by parts.}
Let $\E\abs\eps<\infty$. If $(G_0,G_1)$ is a centred Gaussian vector independent of $\eps$, $f$ is Lipschitz, and either
$\Var G_1>0$ or $f$ is $C^1$, then $\E[G_0f(\eps+G_1)]=\Cov(G_0,G_1)\,\E f'(\eps+G_1)$ \citep{stein1981estimation}.

\paragraph{(T6) Correlated pairs.}
Let $f_1,f_2$ be Lipschitz, $v>0$, and for $q\in[-v,v]$ let $(G_1,G_2)$ be centred Gaussian with variances $v$ and
covariance $q$, independent of $\eps$, where $\E\eps^2<\infty$. Put $\mathsf H(q)=\E[f_1(\eps+G_1)f_2(\eps+G_2)]$. Then
$\mathsf H$ is continuous on $[-v,v]$, differentiable on $(-v,v)$, and
$\mathsf H'(q)=\E[f_1'(\eps+G_1)f_2'(\eps+G_2)]$. If $f_1=f_2$, then $\mathsf H(q)=\sum_{k\ge0}h_k(q/v)^k$ with
$h_k\ge0$ and $\sum_kh_k=\mathsf H(v)$. Hence $\mathsf H\ge0$ and $\mathsf H$ is non-decreasing on $[0,v]$, and
$\abs{\mathsf H(q)}\le\mathsf H(\abs q)\le\mathsf H(v)$.

\begin{proof}
\textbf{Step 1.} Fix $\eps=a$. Put $u_i(z)=f_i(a+\sqrt v\,z)$, with Hermite coefficients $\mathsf a_k^{(i)}$ in the
orthonormal Hermite basis.

\textbf{Step 2.} Let $(Z_1,Z_2)$ be standard Gaussian with correlation $r=q/v$. Mehler's formula
\citep{mehler1866ueber} gives $\E[u_1(Z_1)u_2(Z_2)]=\sum_k\mathsf a_k^{(1)}\mathsf a_k^{(2)}r^k$.

\textbf{Step 3.} Since $u_i$ is Lipschitz, $\sum_kk\,(\mathsf a_k^{(i)})^2=\E u_i'(Z)^2<\infty$, and $u_i'$ has
coefficients $\sqrt{k+1}\,\mathsf a_{k+1}^{(i)}$.

\textbf{Step 4.} We differentiate term by term; the series of derivatives converges absolutely for $\abs r<1$ by the
Cauchy--Schwarz inequality. This gives
\[
\frac{d}{dr}\E[u_1u_2]=\sum_kk\,\mathsf a_k^{(1)}\mathsf a_k^{(2)}r^{k-1}=\E[u_1'(Z_1)u_2'(Z_2)].
\]

\textbf{Step 5.} Now $u_i'=\sqrt v\,f_i'(a+\sqrt v\,\cdot)$ and $d/dq=(1/v)\,d/dr$. Integrate over $\eps$ (the bounds are
uniform in $a$ up to a factor $1+a^2$).

\textbf{Step 6.} For $f_1=f_2$ the coefficients are $h_k=\E_\eps[\mathsf a_k(\eps)^2]\ge0$.
\end{proof}

\subsection{The proximal map}\label{app:d-prox}

\begin{lemma}[The proximal map]\label{lem:d-prox}
Assume (A3). For $c\ge0$ the map $r\mapsto r+c\,\psi(r)$ is an increasing $C^1$ bijection of $\R$ with derivative in
$[1,1+cM_1]$; $\prox_c$ is its inverse and $\Psic=\mathrm{id}-\prox_c=c\,\psi(\prox_c)$. Moreover:
\begin{enumerate}[label=\textup{(\alph*)}]
\item $\prox_c'=1/(1+c\,\psi'(\prox_c))\in[1/(1+cM_1),1]$, and
$\Psic'=c\,\psi'(\prox_c)/(1+c\,\psi'(\prox_c))\in[0,\bar\nu_c]$, where $\bar\nu_c=cM_1/(1+cM_1)$.
\item $\prox_c(0)=0$; the numbers $u$, $\prox_c(u)$ and $\Psic(u)$ have the same sign; $\abs{\prox_c(u)}\le\abs u$;
$\abs{\Psic(u)}\le\bar\nu_c\abs u$; $\abs{\psi(\prox_c(u))}\le M_1\abs u$; and $\Psic(u)\ne0$ if $u\ne0$ and $c>0$. (For
$c=0$, $\Psic=0$ and the statement on its sign is empty.)
\item $\frac{d}{dc}\prox_c(u)=-\psi(\prox_c(u))/(1+c\,\psi'(\prox_c(u)))$. Hence, for two values $c_1,c_2\ge0$ of the
parameter,
\begin{align*}
\abs{\prox_{c_1}(u)-\prox_{c_2}(u)}&\le M_1\abs u\,\abs{c_1-c_2},\\
\abs{\psi(\prox_{c_1}(u))-\psi(\prox_{c_2}(u))}&\le M_1^2\abs u\,\abs{c_1-c_2}.
\end{align*}
\item $\Psic'$ is Lipschitz in $u$ and in $c$: $\abs{\Psic'(u)-\Psic'(u')}\le cM_2\abs{u-u'}$, and for two values
$c_1,c_2$ of the parameter,
\[
\abs{\Psi_{c_1}'(u)-\Psi_{c_2}'(u)}\le\bigl(M_1+\max(c_1,c_2)M_1M_2\abs u\bigr)\abs{c_1-c_2}.
\]
\item $\frac{d}{dc}\bigl(\Psic(u)^2\bigr)=2c\,\psi(\prox_c(u))^2/(1+c\,\psi'(\prox_c(u)))$, which is positive for
$u\ne0$ and $c>0$.
\end{enumerate}
\end{lemma}

\begin{proof}
\textbf{Step 1.} $\psi$ is non-decreasing ($\ltr$ convex) with $\psi(0)=0$ ($0$ minimises $\ltr$). So $r+c\,\psi(r)$ is
increasing with derivative $1+c\,\psi'(r)\in[1,1+cM_1]$. This gives the bijection, and (a) by the inverse function
theorem.

\textbf{Step 2.} Part (b). $0+c\,\psi(0)=0$ gives $\prox_c(0)=0$. The map $\prox_c$ is increasing, so $\prox_c(u)$ has the
sign of $u$; $\psi(\prox_c(u))$ has the same sign, so $\Psic(u)=c\,\psi(\prox_c(u))$ too when $c>0$. From
$u=\prox_c(u)+\Psic(u)$ with equal signs, $\abs{\prox_c(u)}\le\abs u$. From (a), $\Psic$ is $\bar\nu_c$-Lipschitz with
$\Psic(0)=0$. Also $\abs{\psi(r)}\le M_1\abs r$. Last claim: $\psi(r)\ne0$ for $r\ne0$ by (A3).

\textbf{Step 3.} Part (c). Differentiate $r+c\,\psi(r)=u$ in $c$ at fixed $u$:
\[
r'\,(1+c\,\psi'(r))+\psi(r)=0 .
\]
Then $\abs{\tfrac{d}{dc}\prox_c(u)}\le\abs{\psi(\prox_c(u))}\le M_1\abs u$, and $\psi$ is $M_1$-Lipschitz.

\textbf{Step 4.} Part (d). We have $\Psic'(u)=h(\psi'(\prox_c(u)),c)$ with $h(w,c)=cw/(1+cw)$. Here
$\abs{\partial h/\partial w}=c/(1+cw)^2\le c$ and $\abs{\partial h/\partial c}=w/(1+cw)^2\le M_1$. The function $\psi'$ is
$M_2$-Lipschitz and $\prox_c$ is $1$-Lipschitz in $u$: this gives the first bound. For the second,
$\abs{\psi'(\prox_{c_1}(u))-\psi'(\prox_{c_2}(u))}\le M_2M_1\abs u\,\abs{c_1-c_2}$ by (c).

\textbf{Step 5.} Part (e). We have
$\frac{d}{dc}\Psic(u)=-\frac{d}{dc}\prox_c(u)=\psi(\prox_c(u))/(1+c\,\psi'(\prox_c(u)))$, and
$\Psic(u)=c\,\psi(\prox_c(u))$.
\end{proof}

\subsection{A priori bounds}\label{app:d-apriori}

\begin{lemma}[A priori bounds]\label{lem:d-apriori}
Under (A1) to (A3), (A5) and (P), for every index set $T$ (so $\abs T\le m+1$):
\[
\norm{\betahat_T}^2\le\frac{M_1}{m\lambda}\sum_{t\in T}y_t^2 .
\]
Hence $\betahat_T=O_k(1)$, $e_T=O_k(1)$, $0<\bar c_T\le p/(m\lambda)$, and $\opnorm{A_T}\le1/(m\lambda)$.
\end{lemma}

\begin{proof}
\textbf{Step 1.} $\mathsf F_T$ is strictly convex and coercive ($\lambda>0$), so $\betahat_T$ exists and is unique.

\textbf{Step 2.} $\mathsf F_T(\betahat_T)\le\mathsf F_T(0)=\sum_t\ltr(y_t)$, and $\ltr(u)\le M_1u^2/2$ (because
$\ltr(0)=0$, $\psi(0)=0$ and $\psi'\le M_1$).

\textbf{Step 3.} $\mathsf F_T(\betahat_T)\ge(m\lambda/2)\norm{\betahat_T}^2$ because $\ltr\ge0$. Combine Steps 2 and~3.

\textbf{Step 4.} $y_t=x_t^\T\betastar+\eps_t$ has all moments, bounded uniformly ($\norm\betastar$ is bounded). Hence
$(1/m)\sum y_t^2=O_k(1)$.

\textbf{Step 5.} $S_T\succeq m\lambda I$ because $\psi'\ge0$.
\end{proof}

\subsection{Leave-one-out response of the estimate}\label{app:d-loo}

\paragraph{Notation for the lemma.}
Let $T$ be an index set, $j\in T$, $T^-=T\setminus\{j\}$; write $\betahat=\betahat_T$, $\betahat^-=\betahat_{T^-}$,
$e^-=e_{T^-}$, $S^-=S_{T^-}$, $A^-=(S^-)^{-1}$; let $\tilde r_t=y_t-x_t^\T\betahat^-$ for $t\in T$. For $t=j$ this is the
leave-one-out residual $\tilde r_j=\eps_j-x_j^\T e^-$; for $t\ne j$ it is the residual of $t$ under the fit without $j$.
Let further
\[
c_j=x_j^\T A^-x_j,\qquad\psi^*_j=\psi(\prox_{c_j}(\tilde r_j)),\qquad\widetilde\Delta_j=\psi^*_jA^-x_j,\qquad
\Delta_j=\betahat-\betahat^- .
\]
Note that $\betahat^-$, $S^-$ and $A^-$ are functions of the data of $T^-$ and are independent of $z_j$.

\begin{lemma}[Leave-one-out response]\label{lem:d-loo}
Under (A1) to (A3), (A5) and (P), for every index set $T$ and every $j\in T$:
\begin{enumerate}[label=\textup{(\alph*)}]
\item (exact) $\norm{\Delta_j-\widetilde\Delta_j}\le\dfrac{M_2}{2m\lambda}\opnorm{X_{T^-}}
\Bigl(\sum_{t\in T^-}(x_t^\T\widetilde\Delta_j)^4\Bigr)^{1/2}$.
\item $\Delta_j-\widetilde\Delta_j=O_k(1/m)$; $\widetilde\Delta_j=O_k(m^{-1/2})$; $\Delta_j=O_k(m^{-1/2})$.
\item $r_j(T)=\prox_{c_j}(\tilde r_j)-x_j^\T(\Delta_j-\widetilde\Delta_j)$, and
$r_j(T)-\prox_{c_j}(\tilde r_j)=O_k(m^{-1/2})$.
\item $\max_{t\in T^-}\abs{x_t^\T\Delta_j}=O_k(\sqrt{\log m/m})$, and $\sum_{t\in T^-}(x_t^\T\Delta_j)^2=O_k(1)$.
\item $c_j-\bar c_{T^-}=O_k(m^{-1/2})$, and $c_j=O_k(1)$.
\end{enumerate}
\end{lemma}

\begin{proof}
\textbf{Step 1.} Strong convexity. For any $b_1,b_2$,
$\nabla\mathsf F_T(b_1)-\nabla\mathsf F_T(b_2)=\bar{\mathsf H}\,(b_1-b_2)$, where
\[
\bar{\mathsf H}=\int_0^1\Bigl[\sum_{t\in T}\psi'(y_t-x_t^\T b^{(u)})\,x_tx_t^\T+m\lambda I\Bigr]du,\qquad
b^{(u)}=b_2+u(b_1-b_2).
\]
Since $\psi'\ge0$, $\bar{\mathsf H}\succeq m\lambda I$. With $b_2=\betahat_T$ (where the gradient vanishes) this gives
\begin{equation}\label{eq:d-3-1}
\norm{b_1-\betahat_T}\le\norm{\nabla\mathsf F_T(b_1)}/(m\lambda)\qquad\text{for every }b_1 .
\end{equation}

\textbf{Step 2.} The guess. Put $\tilde\beta=\betahat^-+\widetilde\Delta_j$. The gradient of $\mathsf F_T$ is
$\nabla\mathsf F_T(b)=-\sum_{t\in T}x_t\,\psi(y_t-x_t^\T b)+m\lambda b$. So
\[
\nabla\mathsf F_T(\tilde\beta)=-\sum_{t\in T^-}x_t\,\psi(\tilde r_t-x_t^\T\widetilde\Delta_j)
-x_j\,\psi(\tilde r_j-x_j^\T\widetilde\Delta_j)+m\lambda(\betahat^-+\widetilde\Delta_j).
\]

\textbf{Step 3.} The term of $j$. We have $x_j^\T\widetilde\Delta_j=\psi^*_jc_j$. So
$\tilde r_j-x_j^\T\widetilde\Delta_j=\tilde r_j-c_j\,\psi(\prox_{c_j}(\tilde r_j))=\prox_{c_j}(\tilde r_j)$, by the
definition of the prox. The term is therefore $-x_j\psi^*_j$.

\textbf{Step 4.} The terms of $t\in T^-$ (here smoothness is used). With $h_t=x_t^\T\widetilde\Delta_j$,
\[
\psi(\tilde r_t-h_t)=\psi(\tilde r_t)-\psi'(\tilde r_t)\,h_t+\xi_t,\qquad\abs{\xi_t}\le M_2h_t^2/2,
\]
because $\psi'$ is $M_2$-Lipschitz.

\textbf{Step 5.} Insert:
\begin{align*}
\nabla\mathsf F_T(\tilde\beta)={}&\Bigl[-\sum_{t\in T^-}x_t\psi(\tilde r_t)+m\lambda\betahat^-\Bigr]
+\Bigl[\sum_{t\in T^-}\psi'(\tilde r_t)\,x_tx_t^\T+m\lambda I\Bigr]\widetilde\Delta_j\\
&-x_j\psi^*_j-\sum_{t\in T^-}x_t\xi_t .
\end{align*}

\textbf{Step 6.} The first bracket is $\nabla\mathsf F_{T^-}(\betahat^-)=0$. The second bracket is $S^-$, and
$S^-\widetilde\Delta_j=\psi^*_jx_j$ by the definition of $\widetilde\Delta_j$. So
$\nabla\mathsf F_T(\tilde\beta)=-X_{T^-}^\T\xi$, where $\xi=(\xi_t)$.

\textbf{Step 7.} We have
\[
\norm{X_{T^-}^\T\xi}\le\opnorm{X_{T^-}}\norm\xi\le\opnorm{X_{T^-}}\,\frac{M_2}{2}\Bigl(\sum_th_t^4\Bigr)^{1/2}.
\]
Use \eqref{eq:d-3-1} with $b_1=\tilde\beta$, and $\tilde\beta-\betahat_T=\widetilde\Delta_j-\Delta_j$. This is (a).

\textbf{Step 8.} Moments of the right side of (a). We have $h_t=\psi^*_j\,(x_t^\T A^-x_j)$. Given the data of $T^-$, the
vector $(x_t^\T A^-x_j)_t$ is centred Gaussian (it is linear in $x_j$), and its coordinates have variance
$\norm{A^-x_t}^2\le\norm{x_t}^2/(m\lambda)^2$. Let $N=\abs{T^-}$. By (T1) and the convexity of $u\mapsto u^k$,
\begin{align*}
\E\Bigl[\Bigl(\sum_t(x_t^\T A^-x_j)^4\Bigr)^{k}\,\Big|\,T^-\Bigr]
&\le N^{k-1}\sum_t\mathsf m_{4k}\norm{A^-x_t}^{4k}\\
&\le C_kN^k\max_t\norm{x_t}^{4k}/(m\lambda)^{4k}.
\end{align*}
By (T3) its expectation is at most $C_km^kp^{2k}/m^{4k}\le C_km^{-k}$. So
$\bigl(\sum_t(x_t^\T A^-x_j)^4\bigr)^{1/2}=O_k(m^{-1/2})$.

\textbf{Step 9.} $\psi^*_j=O_k(1)$: indeed $\abs{\psi^*_j}\le M_1\abs{\tilde r_j}$ by Lemma~\ref{lem:d-prox}(b),
$\tilde r_j=\eps_j-x_j^\T e^-$, and $x_j$ is independent of $e^-=O_k(1)$ (use (T1) and Lemma~\ref{lem:d-apriori}).

\textbf{Step 10.} $\opnorm{X_{T^-}}=O_k(\sqrt m)$ by (T3). By H\"older's inequality, the right side of (a) is
$(1/m)\,O_k(\sqrt m)\,O_k(1)\,O_k(m^{-1/2})=O_k(1/m)$. Also
$\norm{\widetilde\Delta_j}\le\abs{\psi^*_j}\norm{x_j}/(m\lambda)=O_k(\sqrt p/m)$. This proves (b).

\textbf{Step 11.} Part (c). We have
\[
r_j(T)=y_j-x_j^\T\betahat=\tilde r_j-x_j^\T\Delta_j
=\bigl[\tilde r_j-x_j^\T\widetilde\Delta_j\bigr]-x_j^\T(\Delta_j-\widetilde\Delta_j),
\]
and the bracket is $\prox_{c_j}(\tilde r_j)$ by Step~3. Moreover
$\abs{x_j^\T(\Delta_j-\widetilde\Delta_j)}\le\norm{x_j}\norm{\Delta_j-\widetilde\Delta_j}=O_k(\sqrt p/m)$.

\textbf{Step 12.} Part (d). We have
$x_t^\T\Delta_j=\psi^*_j\,(x_t^\T A^-x_j)+x_t^\T(\Delta_j-\widetilde\Delta_j)$. By (T4) and Step~8,
$\max_t\abs{x_t^\T A^-x_j}=O_k(\sqrt{\log m}\,\sqrt p/m)$. And
$\abs{x_t^\T(\Delta_j-\widetilde\Delta_j)}\le\max_t\norm{x_t}\,\norm{\Delta_j-\widetilde\Delta_j}=O_k(\sqrt p/m)$. Also
$\sum_t(x_t^\T\Delta_j)^2\le\opnorm{X_{T^-}}^2\norm{\Delta_j}^2=O_k(m)\,O_k(1/m)$.

\textbf{Step 13.} Part (e). Apply (T2) with $M=A^-$: $\frob{A^-}\le\sqrt p/(m\lambda)$. And
$c_j\le\norm{x_j}^2/(m\lambda)$.
\end{proof}

\begin{remark}
Lemma~\ref{lem:d-loo} is the Gaussian-design version of Theorem~2.2 of \citet{elkaroui2018impact}. The idea of the proof
(evaluate the gradient of the full objective at the leave-one-out guess, then use strong convexity) is his. Here $\psi$
need not be bounded.
\end{remark}

\subsection{The Hessian of the full fit and of the leave-one-out fit}\label{app:d-hessian}

\paragraph{Notation.}
Let $T$ be an index set, $t\in T$, $T^t=T\setminus\{t\}$; let $S^t=S_{T^t}$, $A^t=(S^t)^{-1}$, $c_t=x_t^\T A^tx_t$,
$w_t=\psi'(r_t(T))$, $\Delta_t=\betahat_T-\betahat_{T^t}$, and
\[
E_t=\sum_{u\in T^t}\bigl[\psi'(r_u(T))-\psi'(r_u(T^t))\bigr]x_ux_u^\T,\qquad\check S_t=S^t+w_tx_tx_t^\T .
\]
By definition $S_T=\check S_t+E_t$.

\begin{lemma}[The Hessian of the full fit]\label{lem:d-hessian}
Under (A1) to (A3), (A5) and (P), for every index set $T$ and every $t\in T$:
\begin{enumerate}[label=\textup{(\alph*)}]
\item $\opnorm{E_t}\le M_2\max_{u\in T^t}\abs{x_u^\T\Delta_t}\,\opnorm{X_{T^t}}^2=O_k(\sqrt{m\log m})$.
\item $\check S_t^{-1}x_t=A^tx_t/(1+w_tc_t)$, and $x_t^\T\check S_t^{-1}x_t=c_t/(1+w_tc_t)$.
\item $A_T-\check S_t^{-1}=-A_TE_t\check S_t^{-1}$, so $\opnorm{A_T-\check S_t^{-1}}\le\opnorm{E_t}/(m\lambda)^2$.
\item For every (random) matrix $M$,
\[
\abs{\tr((A_T-A^t)M)}\le\Bigl(M_1\norm{x_t}^2+M_2\sum_{u\in T^t}\abs{x_u^\T\Delta_t}\,\norm{x_u}^2\Bigr)
\opnorm M/(m\lambda)^2,
\]
and the bracket is $O_k(m^{3/2})$. In particular $\bar c_T-\bar c_{T^t}=O_k(m^{-1/2})$, and
$\tr((A_T-A^t)M)=O_k(m^{-3/2})$ whenever $\opnorm M\le1/(m\lambda)$.
\end{enumerate}
\end{lemma}

\begin{proof}
\textbf{Step 1.} Part (a). We have $r_u(T)-r_u(T^t)=-x_u^\T\Delta_t$, and $\psi'$ is $M_2$-Lipschitz, so each weight
moves by at most $M_2\abs{x_u^\T\Delta_t}$. In the Loewner order, $-d\,X^\T X\preceq E_t\preceq d\,X^\T X$, with $d$ the
largest weight change and $X=X_{T^t}$. Use Lemma~\ref{lem:d-loo}(d) and (T3).

\textbf{Step 2.} Part (b). The Sherman--Morrison formula for $S^t+w_tx_tx_t^\T$ gives
\[
\check S_t^{-1}=A^t-w_tA^tx_tx_t^\T A^t/(1+w_tc_t).
\]
Apply it to $x_t$: the result is $A^tx_t\,\bigl(1-w_tc_t/(1+w_tc_t)\bigr)$.

\textbf{Step 3.} Part (c). This is the resolvent identity for $S_T=\check S_t+E_t$; both $\opnorm{A_T}$ and
$\opnorm{\check S_t^{-1}}$ are at most $1/(m\lambda)$.

\textbf{Step 4.} Part (d). We have $A_T-A^t=-A_T(S_T-S^t)A^t=-A_T(w_tx_tx_t^\T+E_t)A^t$. So
\[
\tr((A_T-A^t)M)=-w_t\,x_t^\T A^tMA_Tx_t-\sum_u\mathrm dw_u\,x_u^\T A^tMA_Tx_u,
\]
where $\mathrm dw_u=\psi'(r_u(T))-\psi'(r_u(T^t))$ and $\abs{\mathrm dw_u}\le M_2\abs{x_u^\T\Delta_t}$. Each quadratic
form is at most $\norm x^2\opnorm M/(m\lambda)^2$.

\textbf{Step 5.} With $N=\abs{T^t}$,
\[
\sum_u\abs{x_u^\T\Delta_t}\,\norm{x_u}^2\le\max_u\norm{x_u}^2\,\sqrt N\,\Bigl(\sum_u(x_u^\T\Delta_t)^2\Bigr)^{1/2}
=O_k(p)\,\sqrt m\,O_k(1),
\]
by (T3) and Lemma~\ref{lem:d-loo}(d).

\textbf{Step 6.} With $M=I$ we get $O_k(m^{3/2})/m^2$. With $\opnorm M\le1/(m\lambda)$ we get $O_k(m^{3/2})/m^3$.
\end{proof}

\subsection{A law of large numbers for functions of leave-one-out quantities}\label{app:d-lln}

\paragraph{States.}
Let $U_1,U_2$ be index sets (they may coincide). A \emph{state} is
$\omega=(e_1,e_2,c_1,c_2)\in\R^p\times\R^p\times[0,c_{\max}]^2$, where $c_{\max}=\sup_np/(m\lambda)$. The state of the
pair is $\omega=(e_{U_1},e_{U_2},\bar c_{U_1},\bar c_{U_2})$; the state without $t$ is
\[
\omega^t=(e_{U_1\setminus t},e_{U_2\setminus t},\bar c_{U_1\setminus t},\bar c_{U_2\setminus t}),
\]
where $U_a\setminus t=U_a$ if $t$ is not in $U_a$. The state $\omega^t$ is a function of the data without $z_t$.

\paragraph{Admissible functions.}
A function $\phi_\circ(\mathsf x_0,\eps,\mathsf x_1,\mathsf x_2;c_1,c_2)$ is \emph{admissible} if, for a constant
$C_\phi$ and all arguments with $c=(c_1,c_2)$ and $c'$ in $[0,c_{\max}]^2$, writing
$\mathsf n=1+\abs{\mathsf x_0}+\abs\eps+\abs{\mathsf x_1}+\abs{\mathsf x_2}$ (plus
$\abs{\mathsf x_1'}+\abs{\mathsf x_2'}$ in the second line),
\begin{align*}
\abs{\phi_\circ(\mathsf x_0,\eps,\mathsf x_1,\mathsf x_2;c)}&\le C_\phi\,\mathsf n^2,\\
\abs{\phi_\circ(\mathsf x_0,\eps,\mathsf x_1,\mathsf x_2;c)-\phi_\circ(\mathsf x_0,\eps,\mathsf x_1',\mathsf x_2';c')}
&\le C_\phi\,\mathsf n^2\bigl(\abs{\mathsf x_1-\mathsf x_1'}+\abs{\mathsf x_2-\mathsf x_2'}+\abs{c-c'}\bigr).
\end{align*}
For a point $z=(x,\eps)$ and a state let
$\phi(z;\omega)=\phi_\circ(x^\T\betastar,\eps,x^\T e_1,x^\T e_2;c_1,c_2)$, and let $\Phi(\omega)=\E_z\,\phi(z;\omega)$
(the expectation is over a fresh $z$, with $\omega$ fixed).

\begin{lemma}[Law of large numbers]\label{lem:d-lln}
Under (A1) to (A3), (A5) and (P), for admissible $\phi_\circ$ and any set $\mathcal S$ contained in $U_1\cup U_2$,
\begin{equation}\label{eq:d-3-2}
\E\Bigl[\Bigl(\frac1m\sum_{t\in\mathcal S}\bigl\{\phi(z_t;\omega^t)-\Phi(\omega^t)\bigr\}\Bigr)^2\Bigr]\le Cm^{-1/2},
\end{equation}
\begin{equation}\label{eq:d-3-3}
\max_{t\in\mathcal S}\E\abs{\Phi(\omega^t)-\Phi(\omega)}^2\le C/m .
\end{equation}
\end{lemma}

\begin{proof}
\textbf{Step 1.} Put $\xi_t=\phi(z_t;\omega^t)-\Phi(\omega^t)$. Because $z_t$ is independent of $\omega^t$,
$\E[\xi_t\mid\text{all data but }z_t]=0$.

\textbf{Step 2.} $\E\xi_t^2\le C$: use the growth bound of $\phi_\circ$, (T1) and Lemma~\ref{lem:d-apriori}.

\textbf{Step 3.} For $t\ne u$ in $\mathcal S$ let $\omega^{t,u}$ be the state with both $t$ and $u$ removed from both
sets, and let
\[
\xi'_t=\phi(z_t;\omega^{t,u})-\Phi(\omega^{t,u}),\qquad\xi'_u=\phi(z_u;\omega^{t,u})-\Phi(\omega^{t,u}).
\]

\textbf{Step 4.} $\E[\xi'_t\xi'_u]=0$. Indeed, given the data without $z_t$ and $z_u$, the state $\omega^{t,u}$ is fixed,
$\xi'_t$ is a function of $z_t$ and $\xi'_u$ of $z_u$, these are independent, and each has conditional mean zero.

\textbf{Step 5.} We show $\Lnorm{\xi_t-\xi'_t}{2}\le Cm^{-1/2}$. The states $\omega^t$ and $\omega^{t,u}$ differ by the
removal of $u$ from $U_a\setminus t$. Their error vectors differ by a leave-one-out displacement $\Delta$ of
Lemma~\ref{lem:d-loo} (or by $0$), which is independent of $x_t$ and is $O_k(m^{-1/2})$. So
$x_t^\T(e_a^t-e_a^{t,u})=O_k(m^{-1/2})$ by (T1). Their scalars differ by
$\bar c_{U_a\setminus t}-\bar c_{U_a\setminus\{t,u\}}=O_k(m^{-1/2})$ (Lemma~\ref{lem:d-hessian}(d)). The Lipschitz bound
of $\phi_\circ$ and H\"older's inequality give $\phi(z_t;\omega^t)-\phi(z_t;\omega^{t,u})=O_k(m^{-1/2})$. The same bound
holds for $\Phi(\omega^t)-\Phi(\omega^{t,u})$, which is a conditional expectation of such a difference, with a fresh $z$
in place of $z_t$ (Jensen).

\textbf{Step 6.} Therefore
\begin{align*}
\abs{\E\,\xi_t\xi_u}&\le\abs{\E\,\xi'_t\xi'_u}+\Lnorm{\xi_t-\xi'_t}{2}\Lnorm{\xi_u}{2}
+\Lnorm{\xi'_t}{2}\Lnorm{\xi_u-\xi'_u}{2}\\
&\le Cm^{-1/2}.
\end{align*}

\textbf{Step 7.} $\abs{\mathcal S}\le\abs{U_1}+\abs{U_2}\le2(m+1)$. So
\[
\E\Bigl[\Bigl(\frac1m\sum_t\xi_t\Bigr)^2\Bigr]
\le\frac1{m^2}\Bigl[\sum_t\E\,\xi_t^2+\sum_{t\ne u}\abs{\E\,\xi_t\xi_u}\Bigr]\le C/m+Cm^{-1/2}.
\]
This is \eqref{eq:d-3-2}.

\textbf{Step 8.} For \eqref{eq:d-3-3}: $\omega^t$ and $\omega$ differ by the removal of $t$. Repeat the computation of
Step~5 with a fresh $z$.
\end{proof}

\begin{remark}
The rate $m^{-1/2}$ in \eqref{eq:d-3-2} (that is, $m^{-1/4}$ for the average) is crude. It is all the argument needs,
because the limits are identified by uniqueness and not by a rate. A rate for Theorem~\ref{thm:smooth} would need a
sharper version of Step~6.
\end{remark}

\subsection{The limit objects are well defined}\label{app:d-limit}

\begin{proposition}[The limit objects]\label{prop:d-limit}
Assume (A2), (A3), (A4), and let $\sigen\ge0$ be the number of (A5).
\begin{enumerate}[label=\textup{(\alph*)}]
\item The system \eqref{eq:P1}--\eqref{eq:P2} has at most one solution $(\tau,c)$ in $(0,\infty)^2$.
\item Let $(\tau,c)$ be a solution. For every $s\in[0,1]$, \eqref{eq:P3} has exactly one solution $q_s$ in
$[-\tau^2,\tau^2]$; it lies in $[0,\tau^2]$; the map $s\mapsto q_s$ is continuous and non-decreasing; $q_1=\tau^2$; and
$q_0=(\lambda c)^2\sigen^2/\aspect^2$.
\item $P$ and $\Gamma$ are non-negative and non-decreasing on $[0,\tau^2]$, $P'=\Gamma$ on $(-\tau^2,\tau^2)$, and
\[
0\le\Gamma(q)\le\Gamma_1\le\bar\nu_c(\aspect-\lambda c)\le\bar\nu_c\,\aspect\qquad\text{for }q\in[0,\tau^2].
\]
Hence $\aspect-s\Gamma(q_s)\ge\aspect(1-\bar\nu_c)=\aspect/(1+cM_1)>0$ for every $s\in[0,1]$.
\end{enumerate}
\end{proposition}

The existence of a solution of \eqref{eq:P1}--\eqref{eq:P2} is part of Proposition~\ref{prop:d-one}. The parts are proved
in the order (c), (b), (a).

\emph{Without penalty.} Under (U) and (B) two arguments are completed in Section~\ref{app:d-unpen}. Paragraph (N9) there
completes the uniqueness of $(\tau,c)$: it replaces the end of Step~6 in the proof of part (a), the only place below that
needs $\lambda>0$. Paragraph (N10) there proves the existence of a solution.

\begin{proof}\textbf{of part (c).}
\textbf{Step 1.} Apply (T6) with $f_1=f_2=\Psic$ (Lipschitz by Lemma~\ref{lem:d-prox}(a)) and $v=\tau^2$. It gives
$P(q)=\sum_k\pi_k(q/\tau^2)^k$ with $\pi_k\ge0$, $\sum_k\pi_k=P(\tau^2)=Q(\tau,c)$, and
$P'=\E[\Psic'(W_1)\Psic'(W_2)]=\Gamma$ on $(-\tau^2,\tau^2)$.

\textbf{Step 2.} Apply (T6) with $f_1=f_2=\Psic'$ (Lipschitz by Lemma~\ref{lem:d-prox}(d)). It gives
$\Gamma(q)=\sum_k\mathsf g_k(q/\tau^2)^k$ with $\mathsf g_k\ge0$ and $\sum_k\mathsf g_k=\Gamma_1$.

\textbf{Step 3.} So $P$ and $\Gamma$ are non-negative and non-decreasing on $[0,\tau^2]$,
$\abs{P(q)}\le P(\abs q)\le Q$ and $\abs{\Gamma(q)}\le\Gamma(\abs q)\le\Gamma_1$.

\textbf{Step 4.} By Lemma~\ref{lem:d-prox}(a) and \eqref{eq:P1},
\[
\Gamma_1=\E\,\Psic'(W)^2\le\bar\nu_c\,\E\,\Psic'(W)=\bar\nu_c\,G(\tau,c)=\bar\nu_c(\aspect-\lambda c).
\]

\textbf{Step 5.} So $\aspect-s\Gamma(q)\ge\aspect-\bar\nu_c\aspect=\aspect/(1+cM_1)$ for $q\in[0,\tau^2]$ and
$s\in[0,1]$.
\end{proof}

\begin{proof}\textbf{of part (b).}
\textbf{Step 1.} Put $\mathsf b_0=(\lambda c)^2\sigen^2/\aspect\ge0$ and
$\mathsf F_s(q)=(sP(q)+\mathsf b_0)/\aspect$. Equation \eqref{eq:P3} is $q=\mathsf F_s(q)$.

\textbf{Step 2.} $\mathsf F_s$ maps $[-\tau^2,\tau^2]$ into itself:
\[
\abs{\mathsf F_s(q)}\le(P(\abs q)+\mathsf b_0)/\aspect\le(Q+\mathsf b_0)/\aspect=\tau^2
\]
by \eqref{eq:P2}. It maps $[0,\tau^2]$ into itself because $P\ge0$ there.

\textbf{Step 3.} The derivative satisfies $\abs{d\mathsf F_s/dq}=s\abs{\Gamma(q)}/\aspect\le\bar\nu_c<1$ by part (c). So
$\mathsf F_s$ is a contraction of $[-\tau^2,\tau^2]$: it has one fixed point $q_s$. Since $[0,\tau^2]$ is preserved, $q_s$
lies in $[0,\tau^2]$.

\textbf{Step 4.} Let $s_1<s_2$ in $[0,1]$. Continuity:
\[
\abs{q_{s_1}-q_{s_2}}\le\abs{s_1-s_2}\,Q/(\aspect(1-\bar\nu_c)).
\]
Monotonicity: $\mathsf F_{s_2}(q_{s_1})\ge\mathsf F_{s_1}(q_{s_1})=q_{s_1}$, and the map $\mathsf F_{s_2}$ is
non-decreasing on $[0,\tau^2]$, so its iterates from $q_{s_1}$ increase to $q_{s_2}$.

\textbf{Step 5.} For $s=1$: $\mathsf F_1(\tau^2)=(Q+\mathsf b_0)/\aspect=\tau^2$, so $q_1=\tau^2$. For $s=0$:
$q_0=\mathsf b_0/\aspect$.
\end{proof}

\begin{proof}\textbf{of part (a).}
The idea is this: \eqref{eq:P1} and \eqref{eq:P2} are the equations of a critical point of a function that is convex in two
variables and concave in the third, and such a function has an essentially unique saddle point. Scalar min-max functions of
this kind are well known from the literature on the convex Gaussian min-max theorem \citep{thrampoulidis2018precise}; only
the use made of it here, a direct proof of uniqueness, is claimed.

\textbf{Step 1.} The function. For $c>0$ let $\mathsf e_c(w)=\min_u\{\ltr(u)+(w-u)^2/(2c)\}$ be the Moreau envelope. The
minimiser is $u=\prox_c(w)$ (its equation is $u+c\,\psi(u)=w$), so by the envelope theorem
\begin{equation}\label{eq:d-3-4}
\frac{d}{dw}\mathsf e_c(w)=\Psic(w)/c,\qquad\frac{d}{dc}\mathsf e_c(w)=-\Psic(w)^2/(2c^2).
\end{equation}
For $a>0$, $t>0$, $\upsilon>0$ define
\begin{align*}
\mathfrak S(a,t,\upsilon)={}&\upsilon t/2+\E\,\mathsf e_{t/\upsilon}(\eps+aZ)
-a\sqrt{\aspect\upsilon^2+\lambda^2\sigen^2}+(\lambda/2)(a^2+\sigen^2).
\end{align*}
We have $0\le\mathsf e_c(w)\le\ltr(w)\le M_1w^2/2$, and by Lemma~\ref{lem:d-prox}(b) the derivatives in \eqref{eq:d-3-4}
are bounded by $M_1\abs w$ and $M_1^2w^2/2$. These bounds do not depend on $c$, and $\E(\eps+aZ)^2<\infty$ because
$\E\eps^2<\infty$. So $\mathfrak S$ is finite and, by dominated convergence, may be differentiated under the expectation.

\textbf{Step 2.} Its partial derivatives. Write $c=t/\upsilon$ and $W=\eps+aZ$. By \eqref{eq:d-3-4}, (T5) and
$dc/dt=1/\upsilon$, $dc/d\upsilon=-c/\upsilon$,
\begin{align*}
\partial_a\mathfrak S&=a\,G(a,c)/c-\sqrt{\aspect\upsilon^2+\lambda^2\sigen^2}+\lambda a,\\
\partial_t\mathfrak S&=\upsilon/2-Q(a,c)/(2c^2\upsilon),\\
\partial_\upsilon\mathfrak S&=t/2+Q(a,c)/(2c\upsilon)-a\aspect\upsilon/\sqrt{\aspect\upsilon^2+\lambda^2\sigen^2}.
\end{align*}
For the first line note that $\E[Z\,\Psic(\eps+aZ)]/c=a\,\E\,\Psic'(W)/c$.

\textbf{Step 3.} A solution gives a critical point. Let $(\tau,c)\in(0,\infty)^2$ solve
\eqref{eq:P1}--\eqref{eq:P2}. Then $Q=Q(\tau,c)>0$ (because $W\ne0$ almost surely, and by Lemma~\ref{lem:d-prox}(b)). Put
$a=\tau$, $t=\sqrt Q$, $\upsilon=t/c$. We check the three derivatives.

\emph{Step 3a.} We have
\[
\partial_t\mathfrak S=(\upsilon/2)\bigl(1-Q/(c^2\upsilon^2)\bigr)=(\upsilon/2)(1-Q/t^2)=0 .
\]

\emph{Step 3b.} Equation \eqref{eq:P2} times $\aspect$ is $\aspect Q+(\lambda c)^2\sigen^2=\aspect^2\tau^2$. Multiply by
$\upsilon^2$ and use $c\upsilon=t$, $Q=t^2$. This gives
$t^2(\aspect\upsilon^2+\lambda^2\sigen^2)=\aspect^2a^2\upsilon^2$, that is,
\begin{equation}\label{eq:d-3-5}
\sqrt{\aspect\upsilon^2+\lambda^2\sigen^2}=\aspect a\upsilon/t .
\end{equation}
Hence $\partial_\upsilon\mathfrak S=t/2+t/2-t=0$.

\emph{Step 3c.} By \eqref{eq:d-3-5} and $\upsilon/t=1/c$,
$\partial_a\mathfrak S=(a/c)(G-\aspect+\lambda c)=0$ by \eqref{eq:P1}.

\textbf{Step 4.} Convexity and concavity.

\emph{Step 4a.} For fixed $\upsilon$, the map $(a,t)\mapsto\mathfrak S$ is convex:
$(w,t,u)\mapsto\ltr(u)+\upsilon(w-u)^2/(2t)$ is jointly convex on $\R\times(0,\infty)\times\R$ (a convex function plus
the perspective of a square); minimising over $u$ keeps joint convexity in $(w,t)$; $w=\eps+aZ$ is affine in $a$;
expectations keep convexity; and the other terms are linear in $(a,t)$ or equal to $(\lambda/2)a^2$.

\emph{Step 4b.} For fixed $(a,t)$, the map $\upsilon\mapsto\mathfrak S$ is concave:
$\mathsf e_{t/\upsilon}(w)=\min_u\{\ltr(u)+\upsilon(w-u)^2/(2t)\}$ is a minimum of affine functions of $\upsilon$; and
$\upsilon\mapsto\sqrt{\aspect\upsilon^2+\lambda^2\sigen^2}$ is convex and enters with the factor $-a\le0$.

\textbf{Step 5.} A critical point is a saddle point. Write $v=(a,t)$. If the gradient of $\mathfrak S$ vanishes at
$(v_0,\upsilon_0)$, then by convexity $v_0$ minimises $\mathfrak S(\cdot,\upsilon_0)$, and by concavity $\upsilon_0$
maximises $\mathfrak S(v_0,\cdot)$.

\textbf{Step 6.} Two saddle points have the same first coordinate $a$. Let $(v_1,\upsilon_1)$, $(v_2,\upsilon_2)$ be saddle
points. Then
\[
\mathfrak S(v_1,\upsilon_1)\le\mathfrak S(v_2,\upsilon_1)\le\mathfrak S(v_2,\upsilon_2)\le\mathfrak S(v_1,\upsilon_2)
\le\mathfrak S(v_1,\upsilon_1),
\]
so all are equal, and $v_2$ also minimises $\mathfrak S(\cdot,\upsilon_1)$. On the segment from $v_1$ to $v_2$ the convex
function $\mathfrak S(\cdot,\upsilon_1)$ is then constant. Under (P), $\mathfrak S(\cdot,\upsilon_1)$ is a convex function
plus $(\lambda/2)a^2$. If $a_1\ne a_2$, the second term is strictly convex along the segment, which is a contradiction. So
$a_1=a_2$. (Under (U) and (B) the end of this step is replaced by the argument of paragraph (N9) in Section~\ref{app:d-unpen}.)

\textbf{Step 7.} Same $c$. For fixed $\tau$, the map $c\mapsto\aspect Q(\tau,c)+(\lambda c)^2\sigen^2$ is strictly
increasing (Lemma~\ref{lem:d-prox}(e), and $W\ne0$ almost surely). By \eqref{eq:P2} it equals $\aspect^2\tau^2$ at a
solution. So two solutions with the same $\tau$ have the same $c$.
\end{proof}

\subsection{One fold model}\label{app:d-one}

\begin{proposition}[One fold model]\label{prop:d-one}
Assume (A1) to (A5). Let $T=T_n$ be index sets with $m-5\le\abs T\le m$. Then the system
\eqref{eq:P1}--\eqref{eq:P2} has exactly one solution $(\tau,c)$ in $(0,\infty)^2$, and
\[
\norm{e_T}^2\to\tau^2,\qquad\betastar^\T e_T\to\mathsf z=-(\lambda c/\aspect)\,\sigen^2,\qquad\bar c_T=\tr S_T^{-1}\to c,
\]
in probability and in $L^k$ for every $k$ (under (B) the convergence of the trace is claimed in probability only).
\end{proposition}

The proof below is under (P). The modifications under (U) and (B) are part of the proof of
Theorem~\ref{thm:smooth-unpen}.

\paragraph{Notation for the proof.}
Let $N=\abs T$; for $t\in T$ let $T^t=T\setminus\{t\}$, $e^t=e_{T^t}$, $\bar c^t=\bar c_{T^t}$,
$\tilde r_t=\eps_t-x_t^\T e^t$, $c_t=x_t^\T A_{T^t}x_t$, $r_t=r_t(T)$, $w_t=\psi'(r_t)$ and
$r^*_t=\prox_{\bar c^t}(\tilde r_t)$. Let $\widehat\tau=\norm{e_T}$, $\widehat{\mathsf z}=\betastar^\T e_T$,
$\widehat c=\bar c_T$, $\sigen_n^2=\norm\betastar^2$ and $\aspect_n=p/m$. Finally let
\[
\tilde G(a,c)=\E\,(\psi\circ\prox_c)'(\eps+aZ),\qquad
\tilde Q(a,c)=\E\bigl[\Psic(\eps+aZ)\,\psi(\prox_c(\eps+aZ))\bigr].
\]
For $c>0$ we have $\tilde G=G/c$ and $\tilde Q=Q/c$, because $\Psic=c\,\psi\circ\prox_c$.

\begin{proof}
\textbf{Step 1.} Three exact identities. First,
\begin{equation*}\tag{I1}\label{eq:d-I1}
p=\tr(A_TS_T)=\sum_{t\in T}w_t\,x_t^\T A_Tx_t+m\lambda\,\bar c_T .
\end{equation*}
The first-order condition is $m\lambda\betahat_T=\sum_{t\in T}x_t\,\psi(r_t)$. Its inner product with $\betastar$ is
\begin{equation*}\tag{I2}\label{eq:d-I2}
m\lambda\,\betastar^\T\betahat_T=\sum_t(x_t^\T\betastar)\,\psi(r_t).
\end{equation*}
Its inner product with $\betahat_T$, using $x_t^\T\betahat_T=y_t-r_t$, is
\begin{equation*}\tag{I3}\label{eq:d-I3}
m\lambda\norm{\betahat_T}^2=\sum_t(y_t-r_t)\,\psi(r_t).
\end{equation*}

\textbf{Step 2.} Each summand is a function of $z_t$ and of the state without $t$, up to a small error. Uniformly in
$t\in T$:
\begin{enumerate}[label=\textup{(\roman*)}]
\item $w_t\,x_t^\T A_Tx_t=\Psi_{\bar c^t}'(\tilde r_t)+O_k(\sqrt{\log m/m})$;
\item $(x_t^\T\betastar)\,\psi(r_t)=(x_t^\T\betastar)\,\psi(r^*_t)+O_k(m^{-1/2})$;
\item $(y_t-r_t)\,\psi(r_t)=\bigl(x_t^\T\betastar+x_t^\T e^t+\Psi_{\bar c^t}(\tilde r_t)\bigr)\psi(r^*_t)+O_k(m^{-1/2})$.
\end{enumerate}

\emph{Step 2a.} We have
\[
r_t-r^*_t=\bigl[r_t-\prox_{c_t}(\tilde r_t)\bigr]+\bigl[\prox_{c_t}(\tilde r_t)-\prox_{\bar c^t}(\tilde r_t)\bigr]
=O_k(m^{-1/2}),
\]
by Lemma~\ref{lem:d-loo}(c), then Lemma~\ref{lem:d-prox}(c) and Lemma~\ref{lem:d-loo}(e) (with $\abs{\tilde r_t}=O_k(1)$).

\emph{Step 2b.} For (ii): $\psi$ is $M_1$-Lipschitz and $x_t^\T\betastar=O_k(1)$.

\emph{Step 2c.} For (iii): $\eps_t=\tilde r_t+x_t^\T e^t$, so
$y_t-r^*_t=x_t^\T\betastar+x_t^\T e^t+(\tilde r_t-r^*_t)$, and $\tilde r_t-r^*_t=\Psi_{\bar c^t}(\tilde r_t)$. Then
\[
\abs{(y_t-r_t)\psi(r_t)-(y_t-r^*_t)\psi(r^*_t)}\le\abs{r_t-r^*_t}\,\abs{\psi(r_t)}+\abs{y_t-r^*_t}\,M_1\abs{r_t-r^*_t}.
\]

\emph{Step 2d.} For (i): by Lemma~\ref{lem:d-hessian}(b) and~(c),
\[
x_t^\T A_Tx_t=c_t/(1+w_tc_t)+\mathrm{err},\qquad
\abs{\mathrm{err}}\le\norm{x_t}^2\opnorm{E_t}/(m\lambda)^2=O_k(\sqrt{\log m/m}).
\]
With $\mathsf h_0(w,c)=wc/(1+wc)$ this gives $w_t\,x_t^\T A_Tx_t=\mathsf h_0(w_t,c_t)+O_k(\sqrt{\log m/m})$, and
$\Psi_{\bar c^t}'(\tilde r_t)=\mathsf h_0(\psi'(r^*_t),\bar c^t)$. Moreover
$\abs{\mathsf h_0(w,c_1)-\mathsf h_0(w',c_2)}\le\max(c_1,c_2)\abs{w-w'}+M_1\abs{c_1-c_2}$;
$\abs{w_t-\psi'(r^*_t)}\le M_2\abs{r_t-r^*_t}$; and $c_t=O_k(1)$.

\textbf{Step 3.} Law of large numbers. Apply Lemma~\ref{lem:d-lln} with $U_1=U_2=T$ and $\mathcal S=T$ to the three
functions
\begin{align*}
\phi_\circ^{(1)}&=\Psi_{c_1}'(\eps-\mathsf x_1),\qquad
\phi_\circ^{(2)}=\mathsf x_0\,\psi(\prox_{c_1}(\eps-\mathsf x_1)),\\
\phi_\circ^{(3)}&=\bigl(\mathsf x_0+\mathsf x_1+\Psi_{c_1}(\eps-\mathsf x_1)\bigr)\,\psi(\prox_{c_1}(\eps-\mathsf x_1)).
\end{align*}
They are admissible: Lemma~\ref{lem:d-prox} gives the growth and Lipschitz bounds.

\emph{Step 3a.} Their means over a fresh $z$, for a state with error vector $e_1$ and scalar $c_1$, and with
$a=\norm{e_1}$, follow from (T5): the pair $(x^\T\betastar,x^\T e_1)$ is centred Gaussian with covariance
$\betastar^\T e_1$, and $\eps-x^\T e_1$ has the law of $\eps+aZ$. So
\begin{align*}
\Phi^{(1)}&=G(a,c_1),\qquad\Phi^{(2)}=-(\betastar^\T e_1)\,\tilde G(a,c_1),\\
\Phi^{(3)}&=-(\betastar^\T e_1+a^2)\,\tilde G(a,c_1)+\tilde Q(a,c_1).
\end{align*}

\emph{Step 3b.} Divide \eqref{eq:d-I1}, \eqref{eq:d-I2} and \eqref{eq:d-I3} by $m$, and use Step~2, \eqref{eq:d-3-2},
\eqref{eq:d-3-3}, $\norm{\betahat_T}^2=\sigen_n^2+2\widehat{\mathsf z}+\widehat\tau^2$ and
$\betastar^\T\betahat_T=\sigen_n^2+\widehat{\mathsf z}$. This gives
\begin{equation*}\tag{J1}\label{eq:d-J1}
\aspect_n=(N/m)\,G(\widehat\tau,\widehat c)+\lambda\widehat c+o_2(1),
\end{equation*}
\begin{equation*}\tag{J0}\label{eq:d-J0}
\lambda(\sigen_n^2+\widehat{\mathsf z})=-(N/m)\,\widehat{\mathsf z}\,\tilde G(\widehat\tau,\widehat c)+o_2(1),
\end{equation*}
\begin{equation*}\tag{J2}\label{eq:d-J2}
\lambda(\sigen_n^2+2\widehat{\mathsf z}+\widehat\tau^2)
=(N/m)\bigl[\tilde Q(\widehat\tau,\widehat c)-(\widehat{\mathsf z}+\widehat\tau^2)\,\tilde G(\widehat\tau,\widehat c)\bigr]
+o_2(1),
\end{equation*}
where $o_2(1)$ denotes a term that tends to $0$ in $L^2$.

\textbf{Step 4.} Limit points.

\emph{Step 4a.} $(\widehat\tau,\widehat{\mathsf z},\widehat c)$ is bounded in every $L^k$
(Lemma~\ref{lem:d-apriori}), and $\widehat c\le c_{\max}$.

\emph{Step 4b.} $\widehat c$ is bounded below. By the Cauchy--Schwarz inequality
$p^2\le\tr(S_T)\,\tr(S_T^{-1})$, and $\tr S_T\le M_1\sum_{t\in T}\norm{x_t}^2+pm\lambda$, where
$\sum_{t\in T}\norm{x_t}^2/(Np)\to1$ in probability. So $\Prob(\widehat c\ge c_{\mathrm{low}})\to1$ for every
$c_{\mathrm{low}}<\aspect/(M_1+\lambda)$.

\emph{Step 4c.} Take a subsequence along which $(\widehat\tau,\widehat{\mathsf z},\widehat c)$ converges in distribution,
to $(a,\mathsf z_\infty,c_\infty)$ say. The functions $G$, $\tilde G$, $\tilde Q$ are continuous on
$[0,\infty)\times[0,c_{\max}]$ with at most quadratic growth in $a$ (dominated convergence and Lemma~\ref{lem:d-prox}),
$N/m\to1$, $\aspect_n\to\aspect$ and $\sigen_n^2\to\sigen^2$. By the continuous mapping theorem and uniform integrability,
the limit satisfies almost surely
\begin{align*}
G(a,c_\infty)+\lambda c_\infty&=\aspect,\\
\lambda(\sigen^2+\mathsf z_\infty)&=-\mathsf z_\infty\,\tilde G(a,c_\infty),\\
\lambda(\sigen^2+2\mathsf z_\infty+a^2)&=\tilde Q(a,c_\infty)-(\mathsf z_\infty+a^2)\,\tilde G(a,c_\infty),
\end{align*}
and $c_\infty\ge\aspect/(2(M_1+\lambda))>0$.

\emph{Step 4d.} Algebra. Multiply the last two equations by $c_\infty$ and use $c\tilde G=G$, $c\tilde Q=Q$ and
$G=\aspect-\lambda c_\infty$. The second equation gives
$\mathsf z_\infty(\lambda c_\infty+G)=-\lambda c_\infty\sigen^2$, that is,
$\mathsf z_\infty=-(\lambda c_\infty/\aspect)\,\sigen^2$. The third gives
\begin{align*}
Q&=\lambda c_\infty(\sigen^2+2\mathsf z_\infty+a^2)+(\mathsf z_\infty+a^2)\,G\\
&=\aspect a^2+\lambda c_\infty\sigen^2+(\lambda c_\infty+\aspect)\,\mathsf z_\infty\\
&=\aspect a^2-(\lambda c_\infty)^2\sigen^2/\aspect .
\end{align*}
So $(a,c_\infty)$ satisfies \eqref{eq:P1} and \eqref{eq:P2}.

\emph{Step 4e.} $a>0$: if $a=0$, then $Q(0,c_\infty)=\E\,\Psi_{c_\infty}(\eps)^2>0$ (because $\Prob(\eps\ne0)>0$, and by
Lemma~\ref{lem:d-prox}(b)), while \eqref{eq:P2} gives $Q(0,c_\infty)=-(\lambda c_\infty)^2\sigen^2/\aspect\le0$.

\emph{Step 4f.} So almost surely $(a,c_\infty)$ is a solution of \eqref{eq:P1}--\eqref{eq:P2} in $(0,\infty)^2$. By
Proposition~\ref{prop:d-limit}(a) there is at most one. Hence a solution $(\tau,c)$ exists, and
$(a,\mathsf z_\infty,c_\infty)=(\tau,-(\lambda c/\aspect)\sigen^2,c)$ almost surely.

\textbf{Step 5.} Every subsequence has a further subsequence converging in distribution to the same constant vector. So the
whole sequence converges in probability, and in $L^k$ because all moments are bounded.
\end{proof}

\begin{remark}[Comparison with \citealp{elkaroui2018impact}]
His estimator minimises $(1/n)\sum\ltr+(\tau_{\mathrm{K}}/2)\norm\beta^2$, where $\tau_{\mathrm K}$ denotes his penalty
level. This is $\mathsf F_T$ with $m=n$ and $\lambda=\tau_{\mathrm K}$; his scalar
$n^{-1}\mathrm{trace}((S+\tau_{\mathrm K}\mathrm{Id})^{-1})$, with $S=(1/n)\sum\psi'(R_i)X_iX_i^\T$ in his notation, is
our $\bar c_T$. With his $\lambda_i=1$, his system~(4) reads
$\E\,\prox_c'(W)=1-\aspect+\lambda c$ and
$\aspect\,\E(W-\prox_c(W))^2+\lambda^2\sigen^2c^2=\aspect^2\tau^2$. Since $\prox_c'=1-\Psic'$, these are \eqref{eq:P1}
and $\aspect$ times \eqref{eq:P2}. His Proposition~2.4 is \eqref{eq:d-J2} in another form. The route here (three trace and
inner-product identities, then uniqueness through the saddle function) avoids his leave-one-predictor-out step and the
symmetry and unimodality of the noise that his statement assumes, at the price of a Gaussian design.
\end{remark}

\subsection{Two fold models}\label{app:d-two}

\begin{proposition}[Two fold models]\label{prop:d-two}
Assume (A1) to (A5). Let $U_1,U_2$ be index sets with $m-2\le\abs{U_a}\le m$ and $\abs{U_1\cap U_2}/m\to s\in[0,1]$. Then
$e_{U_1}^\T e_{U_2}\to q_s$ in probability and in $L^k$ for every $k$.
\end{proposition}

The proof below is under (P); see the proof of Theorem~\ref{thm:smooth-unpen} for (U) and (B).

\paragraph{Notation for the proof.}
Let $\betahat_{U_a}$, $a=1,2$, be the two fits, $e_a=e_{U_a}$, $r_t^{(a)}=r_t(U_a)$ for $t\in U_a$,
$e_a^t=e_{U_a\setminus t}$, $\tilde r_t^{(a)}=\eps_t-x_t^\T e_a^t$, $N_{12}=\abs{U_1\cap U_2}$, $\widehat q=e_1^\T e_2$,
and let $(\tau,c,\mathsf z)$ be as in Proposition~\ref{prop:d-one}.

\begin{proof}
\textbf{Step 1.} An identity. The first-order condition of model $1$ is
$m\lambda\betahat_{U_1}=\sum_{t\in U_1}x_t\,\psi(r_t^{(1)})$. Its inner product with $\betahat_{U_2}$ is
\begin{equation*}\tag{I4}\label{eq:d-I4}
m\lambda\,\betahat_{U_1}^\T\betahat_{U_2}=\sum_{t\in U_1}(x_t^\T\betahat_{U_2})\,\psi(r_t^{(1)}).
\end{equation*}

\textbf{Step 2.} The summands.

\emph{Step 2a.} By Proposition~\ref{prop:d-one} applied to the sets $U_a\setminus t$ (they are index sets, and the law of
$\bar c$ depends on the set only through its size), $\bar c_{U_a\setminus t}-c=o_k(1)$, uniformly in $t$.

\emph{Step 2b.} As in Step~2 of the proof of Proposition~\ref{prop:d-one}, now with the deterministic $c$:
$r_t^{(a)}=\prox_c(\tilde r_t^{(a)})+o_k(1)$, so $\psi(r_t^{(1)})=\psi(\prox_c(\tilde r_t^{(1)}))+o_k(1)$.

\emph{Step 2c.} If $t$ is in $U_1$ and in $U_2$:
\[
x_t^\T\betahat_{U_2}=y_t-r_t^{(2)}=x_t^\T\betastar+x_t^\T e_2^t+\Psic(\tilde r_t^{(2)})+o_k(1).
\]

\emph{Step 2d.} If $t$ is in $U_1$ and not in $U_2$: $x_t^\T\betahat_{U_2}=x_t^\T\betastar+x_t^\T e_2$ exactly, and $e_2$
does not depend on $z_t$.

\textbf{Step 3.} Law of large numbers. The admissible functions are now ($c$ is a constant)
\begin{align*}
\phi_{\mathrm{sh}}&=\bigl(\mathsf x_0+\mathsf x_2+\Psic(\eps-\mathsf x_2)\bigr)\,\psi(\prox_c(\eps-\mathsf x_1)),\\
\phi_{\mathrm{ns}}&=(\mathsf x_0+\mathsf x_2)\,\psi(\prox_c(\eps-\mathsf x_1)).
\end{align*}

\emph{Step 3a.} For a state with error vectors $e_1,e_2$ let $\mathsf C$ be the covariance matrix of
$(x^\T e_1,x^\T e_2)$, with entries $\norm{e_1}^2$, $\norm{e_2}^2$ and $e_1^\T e_2$, and let
$\tilde P(\mathsf C)=\E\bigl[\Psic(\eps+G_2)\,\psi(\prox_c(\eps+G_1))\bigr]$ with $(G_1,G_2)\sim\Normal(0,\mathsf C)$. By
(T5),
\begin{align*}
\Phi_{\mathrm{sh}}&=-(\betastar^\T e_1+e_1^\T e_2)\,\tilde G(\norm{e_1},c)+\tilde P(\mathsf C),\\
\Phi_{\mathrm{ns}}&=-(\betastar^\T e_1+e_1^\T e_2)\,\tilde G(\norm{e_1},c).
\end{align*}

\emph{Step 3b.} Apply Lemma~\ref{lem:d-lln} with $\mathcal S=U_1\cap U_2$ to $\phi_{\mathrm{sh}}$ and with
$\mathcal S=U_1\setminus U_2$ to $\phi_{\mathrm{ns}}$. With $\widehat{\mathsf C}$ the matrix of the pair $(e_1,e_2)$ this
gives
\begin{equation}\label{eq:d-3-6}
\lambda\,\betahat_{U_1}^\T\betahat_{U_2}=\frac{N_{12}}{m}\tilde P(\widehat{\mathsf C})
-\frac{\abs{U_1}}{m}\bigl(\betastar^\T e_1+\widehat q\bigr)\tilde G(\norm{e_1},c)+o_1(1).
\end{equation}

\textbf{Step 4.} The limit.

\emph{Step 4a.}
$\betahat_{U_1}^\T\betahat_{U_2}=\norm\betastar^2+\betastar^\T e_1+\betastar^\T e_2+\widehat q$. By
Proposition~\ref{prop:d-one}, $\norm{e_a}\to\tau$ and $\betastar^\T e_a\to\mathsf z$.

\emph{Step 4b.} $\abs{\widehat q}\le\norm{e_1}\norm{e_2}$, so $\widehat q$ is tight and every limit in distribution
$q_\infty$ satisfies $\abs{q_\infty}\le\tau^2$.

\emph{Step 4c.} $\tilde P$ is continuous in $\mathsf C$. Pass to the limit in \eqref{eq:d-3-6} along a subsequence and
multiply by $c$. Use $c\tilde G=G=\aspect-\lambda c$, $c\tilde P(\mathsf C_q)=P(q)$ for $\mathsf C_q$ the matrix with
diagonal $\tau^2$ and off-diagonal $q$, and $N_{12}/m\to s$. This gives
\[
\lambda c\,(\sigen^2+2\mathsf z+q_\infty)=sP(q_\infty)-(\mathsf z+q_\infty)(\aspect-\lambda c).
\]

\emph{Step 4d.} Rearranged, and using $\mathsf z=-(\lambda c/\aspect)\sigen^2$,
\[
\aspect q_\infty=sP(q_\infty)-\lambda c\,\sigen^2-(\lambda c+\aspect)\,\mathsf z
=sP(q_\infty)+(\lambda c)^2\sigen^2/\aspect .
\]
This is \eqref{eq:P3}.

\emph{Step 4e.} By Proposition~\ref{prop:d-limit}(b), $q_\infty=q_s$. As in Step~5 of the proof of
Proposition~\ref{prop:d-one}, $\widehat q\to q_s$ in probability and in $L^k$.
\end{proof}

\begin{remark}[Cross-checks]
(i) For $\lambda=0$, \eqref{eq:P3} is $\aspect q=sP(q)$, which is (2.4) of \citet{bellec2026resampling}:\footnote{The statements and equations of \citet{bellec2026resampling} and of \citet{koriyama2026precise} are
numbered here as in the arXiv versions 2404.02070v3 and 2409.15252v3. The numbers in the journal versions may differ.} in their notation,
their $q^2\delta$ is $s/\aspect$, their $\sigma$ is $\tau$, their $\gamma$ is $c$, and their $\eta$ is our $q/\tau^2$.

(ii) Take the ridge regulariser in System~1b of \citet{koriyama2026precise}. Their design has variance $1/p$, so their
penalty $\lambda_{\mathrm K}b^2/2$ per coordinate corresponds to $\lambda=\aspect\lambda_{\mathrm K}$. Their (4d) gives
$\nu=G/(c\aspect)$, and (4c) gives $c=1/(\nu+\lambda_{\mathrm K})$, that is \eqref{eq:P1}; their (4a) and (4b) give
\eqref{eq:P2}; and their fixed-point equation for the overlap becomes \eqref{eq:P3}, with $q$ equal to $\tau^2$ times their
normalised overlap. So \eqref{eq:P3} agrees with both published systems. Proposition~\ref{prop:d-two} is therefore a known
limit, proved here again. The proof is different: it uses the identity \eqref{eq:d-I4} with leave-one-out, not their
Gaussian interpolation. The deterministic overlap and the deterministic signal are not real differences.

(iii) For least squares, \eqref{eq:P3} gives $\sigma^2+q_s=(\sigma^2+B)/(1-s\delta)$, where $\sigma^2=\E\eps^2$,
$B=\mu^2\sigen^2/(1+\mu)^2$, $\delta=\aspect/(1+\mu)^2$ and $\mu(1-\aspect/(1+\mu))=\lambda$ (see
Corollary~\ref{cor:squared}).
\end{remark}

\subsection{The trace of two inverse Hessians}\label{app:d-trace}

\begin{proposition}[Two-model weighted trace]\label{prop:d-trace}
In the setting of Proposition~\ref{prop:d-two}, with $A_a=S_{U_a}^{-1}$,
\[
m\,\tr(A_1A_2)\to\frac{c^2}{\aspect-s\Gamma(q_s)},\qquad
\calA_n=\frac{p\,\tr(A_1A_2)}{\tr A_1\,\tr A_2}\to\frac{1}{1-s\Gamma(q_s)/\aspect},
\]
in probability and in $L^k$ for every $k$ (under (B): in probability only).
\end{proposition}

The proof below is under (P); see the proof of Theorem~\ref{thm:smooth-unpen} for (U) and (B).

\paragraph{Notation for the proof.}
We keep the notation of the proof of Proposition~\ref{prop:d-two}. Further $A_a=A_{U_a}$, $A_a^t=A_{U_a\setminus t}$,
$\bar c_a=\tr A_a$; for $t\in U_a$: $w_t^a=\psi'(r_t^{(a)})$, $c_t^a=x_t^\T A_a^tx_t$, and $E_t^a$ and
$\check S_a=S_{U_a\setminus t}+w_t^ax_tx_t^\T$ are as in Lemma~\ref{lem:d-hessian}. Let $\mathsf v=\tr(A_1A_2)$, and note
that $0\le\mathsf v\le p/(m\lambda)^2$.

\begin{proof}
\textbf{Step 1.} An identity. Since $A_1S_{U_1}=I$,
\begin{equation*}\tag{I5}\label{eq:d-I5}
\bar c_2=\tr(A_1S_{U_1}A_2)=\sum_{t\in U_1}w_t^1\,x_t^\T A_2A_1x_t+m\lambda\,\mathsf v .
\end{equation*}

\textbf{Step 2.} A shared point $t$, in $U_1$ and in $U_2$.

\emph{Step 2a.} We have
\[
A_2A_1-\check S_2^{-1}\check S_1^{-1}=(A_2-\check S_2^{-1})A_1+\check S_2^{-1}(A_1-\check S_1^{-1}).
\]
By Lemma~\ref{lem:d-hessian}(a) and~(c) its operator norm is at most
$(\opnorm{E_t^1}+\opnorm{E_t^2})/(m\lambda)^3=O_k(\sqrt{\log m}\,m^{-5/2})$. So
\[
x_t^\T A_2A_1x_t=x_t^\T\check S_2^{-1}\check S_1^{-1}x_t+O_k(\sqrt{\log m}\,m^{-3/2}).
\]

\emph{Step 2b.} By Lemma~\ref{lem:d-hessian}(b) applied to both models,
\[
x_t^\T\check S_2^{-1}\check S_1^{-1}x_t=\frac{x_t^\T A_2^tA_1^tx_t}{(1+w_t^1c_t^1)(1+w_t^2c_t^2)} .
\]

\emph{Step 2c.} The matrix $A_2^tA_1^t$ is independent of $x_t$, with Frobenius norm at most $\sqrt p/(m\lambda)^2$. By
(T2), $x_t^\T A_2^tA_1^tx_t=\tr(A_2^tA_1^t)+O_k(m^{-3/2})$.

\emph{Step 2d.} We have
\[
\tr(A_2^tA_1^t)-\tr(A_2A_1)=\tr((A_2^t-A_2)A_1^t)+\tr(A_2(A_1^t-A_1))=O_k(m^{-3/2}),
\]
by Lemma~\ref{lem:d-hessian}(d) used twice, with $M=A_1^t$ and $M=A_2$, both of operator norm at most $1/(m\lambda)$.

\emph{Step 2e.} So, since the denominators are at least $1$,
\[
x_t^\T A_2A_1x_t=\frac{\mathsf v}{(1+w_t^1c_t^1)(1+w_t^2c_t^2)}+O_k(\sqrt{\log m}\,m^{-3/2}).
\]

\emph{Step 2f.} Replace the random scalars. The function $\mathsf h_1(w,c')=w/(1+wc')$ has
$\abs{\partial\mathsf h_1/\partial w}\le1$ and $\abs{\partial\mathsf h_1/\partial c'}\le M_1^2$; the function
$\mathsf h_2(w,c')=1/(1+wc')$ has $\abs{\partial\mathsf h_2/\partial w}\le c'$ and
$\abs{\partial\mathsf h_2/\partial c'}\le M_1$. As in Step~2 of the proof of Proposition~\ref{prop:d-two},
$w_t^a=\psi'(\prox_c(\tilde r_t^{(a)}))+o_k(1)$ and $c_t^a=c+o_k(1)$. And
\[
\mathsf h_1(\psi'(\prox_c(u)),c)=\Psic'(u)/c,\qquad\mathsf h_2(\psi'(\prox_c(u)),c)=1-\Psic'(u).
\]

\emph{Step 2g.} Since $\mathsf v=O(1/m)$,
\[
w_t^1\,x_t^\T A_2A_1x_t=\mathsf v\,\frac1c\,\Psic'(\tilde r_t^{(1)})\bigl(1-\Psic'(\tilde r_t^{(2)})\bigr)+o_k(1/m),
\]
uniformly in $t$.

\textbf{Step 3.} A point $t$ in $U_1$ and not in $U_2$. Now $A_2$ does not depend on $z_t$. The same steps with model $1$
only give
\[
x_t^\T A_2A_1x_t=x_t^\T A_2A_1^tx_t/(1+w_t^1c_t^1)+O_k(\sqrt{\log m}\,m^{-3/2}),
\]
and $x_t^\T A_2A_1^tx_t=\tr(A_2A_1^t)+O_k(m^{-3/2})=\mathsf v+O_k(m^{-3/2})$. So
$w_t^1\,x_t^\T A_2A_1x_t=\mathsf v\,(1/c)\,\Psic'(\tilde r_t^{(1)})+o_k(1/m)$.

\textbf{Step 4.} Sum. Insert in \eqref{eq:d-I5}, multiply by $c$, and write $\mathsf V=m\mathsf v$:
\begin{equation}\label{eq:d-3-7}
\begin{split}
c\,\bar c_2=\mathsf V\Bigl[\frac1m\sum_{t\in U_1}\Psic'(\tilde r_t^{(1)})
&-\frac1m\sum_{t\in U_1\cap U_2}\Psic'(\tilde r_t^{(1)})\,\Psic'(\tilde r_t^{(2)})+\lambda c\Bigr]+o_k(1).
\end{split}
\end{equation}
The sum of at most $m$ errors $o_k(1/m)$ is $o_k(1)$.

\textbf{Step 5.} Law of large numbers. Use Lemma~\ref{lem:d-lln} with the admissible (bounded, Lipschitz by
Lemma~\ref{lem:d-prox}(d)) functions $\Psic'(\eps-\mathsf x_1)$ and $\Psic'(\eps-\mathsf x_1)\,\Psic'(\eps-\mathsf x_2)$.

\emph{Step 5a.} By Proposition~\ref{prop:d-one} and \eqref{eq:P1},
\[
\frac1m\sum_{U_1}\Psic'(\tilde r_t^{(1)})=\frac{\abs{U_1}}{m}\,G(\norm{e_1},c)+o_2(1)\to G(\tau,c)=\aspect-\lambda c .
\]

\emph{Step 5b.} We have
\[
\frac1m\sum_{U_1\cap U_2}\Psic'(\tilde r_t^{(1)})\,\Psic'(\tilde r_t^{(2)})=\frac{N_{12}}{m}\,\widehat\Gamma+o_2(1),
\]
where $\widehat\Gamma$ is the expectation of $\Psic'(\eps+G_1)\Psic'(\eps+G_2)$ for
$(G_1,G_2)\sim\Normal(0,\widehat{\mathsf C})$. It is a continuous function of $\widehat{\mathsf C}$, and
$\widehat{\mathsf C}$ tends to the matrix with diagonal $\tau^2$ and off-diagonal $q_s$
(Propositions~\ref{prop:d-one} and~\ref{prop:d-two}). So the sum tends to $s\Gamma(q_s)$ in probability.

\textbf{Step 6.} Conclusion. Equation \eqref{eq:d-3-7} reads
\[
c\,\bar c_2=\mathsf V\,\bigl(\aspect-s\Gamma(q_s)+o_P(1)\bigr)+o_P(1),
\]
with $\bar c_2\to c$ (Proposition~\ref{prop:d-one}), $0\le\mathsf V\le\aspect_n/\lambda^2$ and $\aspect-s\Gamma(q_s)>0$
(Proposition~\ref{prop:d-limit}(c)). Hence $\mathsf V\to c^2/(\aspect-s\Gamma(q_s))$ in probability, and in $L^k$ because
$\mathsf V$ is bounded.

\textbf{Step 7.} Finally $\calA_n=(p/m)\,\mathsf V/(\bar c_1\bar c_2)\to\aspect/(\aspect-s\Gamma(q_s))$ in probability.
For $L^k$ one needs bounded moments of $\calA_n$. We have $\tr(A_1A_2)\le\opnorm{A_1}\tr A_2$, so
$\calA_n\le p\opnorm{A_1}/\tr A_1\le p/(m\lambda\tr A_1)$. By the Cauchy--Schwarz inequality
$p^2\le\tr(S_{U_1})\tr(A_1)$, so
\[
1/\tr A_1\le\tr(S_{U_1})/p^2\le\Bigl(M_1\sum_{t\in U_1}\norm{x_t}^2+pm\lambda\Bigr)\Big/p^2=O_k(1).
\]
So $\calA_n=O_k(1)$, and the convergence is in $L^k$ for every $k$. (The proof of Theorem~\ref{thm:smooth} does not use
$\calA_n$.)
\end{proof}

\begin{remark}
For least squares $\Psic'=\nu$ is a constant, $\Gamma=\nu^2$, and
$c^2/(\aspect-s\nu^2)=(c^2/\aspect)/(1-s\delta)$ with $\delta=\nu^2/\aspect$. This is the two-resolvent limit with overlap
of the ridge case with $\Sigma=I$: with the normalisation $M_a=mA_a$ one has $m^{-1}\tr(M_1M_2)=m\tr(A_1A_2)$, and
$c^2/\aspect=\delta\,(1+\hlev)^2$ with $\hlev=\mu/\lambda-1$.
\end{remark}
}{}
\IfFileExists{sections/app_d2_smooth_proof.tex}{\providecommand{\dAo}{A^{\circ}}
\providecommand{\dco}{\bar c^{\circ}}
\providecommand{\dEv}{\mathcal{E}}
\providecommand{\dV}{\mathsf{V}^{\circ}}
\providecommand{\dQ}{\mathsf{Q}}

\subsection{The cross-influence, the factorisation and the proof of Theorem~\ref{thm:smooth}}\label{app:d-crossinf}

This subsection is written under case (P), that is, with a ridge penalty $\lambda>0$.

\paragraph{The risk as a function of the estimate.}
We have $R(b)=\E L(\eps-x^\T(b-\betastar))$. The derivative $L'$ is $M_L$-Lipschitz and $\E\norm{x}^2<\infty$. Hence $R$
is differentiable, with
\[
\nabla R(b)=-\E\bigl[L'\bigl(\eps-x^\T(b-\betastar)\bigr)\,x\bigr],
\qquad
\norm{\nabla R(b)-\nabla R(b')}\le M_L\norm{b-b'} .
\]
For the second bound, take a unit vector $u$. Then
\begin{align*}
&\Bigl\lvert\E\bigl[\bigl(L'(\eps-x^\T(b-\betastar))-L'(\eps-x^\T(b'-\betastar))\bigr)x^\T u\bigr]\Bigr\rvert\\
&\qquad\le M_L\,\E\bigl[\abs{x^\T(b-b')}\,\abs{x^\T u}\bigr]\le M_L\norm{b-b'} .
\end{align*}
Also $\nabla R(\betastar)=-\E[L'(\eps)]\,\E[x]=0$. Therefore $\norm{\nabla R(b)}\le M_L\norm{b-\betastar}$.

\begin{lemma}[Cross-influence expansion]\label{lem:d-crossinf}
Assume (A1) to (A3), (A5), (A6) and case (P). Let $\abs{T}=m$, $i\notin T$, $j\in T$ and $T^-=T\setminus\{j\}$. Let
$\betahat^-=\betahat_{T^-}$, $e^-=e_{T^-}$, $A^-=A_{T^-}$ and $\bar c^-=\tr A^-$, as in Lemma~\ref{lem:d-loo}. Let
$\tilde r_j=\eps_j-x_j^\T e^-$, $\tilde r_i=\eps_i-x_i^\T e^-$, and
\[
v_i=L'(\tilde r_i)\,x_i+\nabla R(\betahat^-),
\qquad
M_{i\leftarrow j}=-\psi\bigl(\prox_{\bar c^-}(\tilde r_j)\bigr)\,v_i^\T A^-x_j .
\]
Then $\E[v_i\mid\text{all data but }z_i]=0$, $M_{i\leftarrow j}=O_k(m^{-1/2})$, and
$\Dinf{j} g(z_i)=M_{i\leftarrow j}+O_k(1/m)$.
\end{lemma}

\begin{proof}
\textbf{Step 1.} By the formula for $\nabla R$ we have
$\E[L'(\tilde r_i)x_i\mid\text{data but }z_i]=-\nabla R(\betahat^-)$. So $v_i$ has conditional mean zero.

\textbf{Step 2 (evaluation loss).} Write $\Delta_j=\betahat_T-\betahat^-$. Then $r_i(T)=\tilde r_i-h$ with
$h=x_i^\T\Delta_j$. Moreover
\[
L(\tilde r_i-h)=L(\tilde r_i)-L'(\tilde r_i)\,h+\xi_1,\qquad \abs{\xi_1}\le M_Lh^2/2 .
\]

\textbf{Step 3 (risk).} In the same way,
\[
R(\betahat^-+\Delta_j)=R(\betahat^-)+\nabla R(\betahat^-)^\T\Delta_j+\xi_2,\qquad
\abs{\xi_2}\le M_L\norm{\Delta_j}^2/2 .
\]

\textbf{Step 4.} Subtract:
\[
\Dinf{j} g(z_i)=\bigl[L(r_i(T))-R(\betahat_T)\bigr]-\bigl[L(\tilde r_i)-R(\betahat^-)\bigr]
=-v_i^\T\Delta_j+\xi_1-\xi_2 .
\]

\textbf{Step 5.} The terms $\xi_1$ and $\xi_2$ are $O_k(1/m)$. Indeed, $x_i$ is independent of $\Delta_j$, which is a
function of the data of $T$. So $h=O_k(\norm{\Delta_j})$ by (T1). And $\Delta_j=O_k(m^{-1/2})$ by
Lemma~\ref{lem:d-loo}(b).

\textbf{Step 6.} Let $\widetilde\Delta_j$ be the leave-one-out guess of Lemma~\ref{lem:d-loo}. Then
$v_i^\T(\Delta_j-\widetilde\Delta_j)=O_k(1/m)$. Indeed, it equals
\[
L'(\tilde r_i)\,x_i^\T(\Delta_j-\widetilde\Delta_j)+\nabla R(\betahat^-)^\T(\Delta_j-\widetilde\Delta_j).
\]
Here $x_i$ is independent of $\Delta_j-\widetilde\Delta_j=O_k(1/m)$, we have $L'(\tilde r_i)=O_k(1)$, and
$\norm{\nabla R(\betahat^-)}\le M_L\norm{e^-}=O_k(1)$.

\textbf{Step 7.} We have $v_i^\T\widetilde\Delta_j=\psi^*_j\,v_i^\T A^-x_j$, where
$\psi^*_j=\psi(\prox_{c_j}(\tilde r_j))$ and $c_j=x_j^\T A^-x_j$. Given $z_i$ and the data of $T^-$, the variable
$v_i^\T A^-x_j$ is $\Normal(0,\norm{A^-v_i}^2)$ by (T1). Moreover
$\norm{A^-v_i}\le\norm{v_i}/(m\lambda)=O_k(\sqrt p/m)$. So $v_i^\T A^-x_j=O_k(m^{-1/2})$.

\textbf{Step 8.} By Lemma~\ref{lem:d-prox}(c) and Lemma~\ref{lem:d-loo}(e),
\[
\abs{\psi^*_j-\psi(\prox_{\bar c^-}(\tilde r_j))}\le M_1^2\,\abs{\tilde r_j}\,\abs{c_j-\bar c^-}=O_k(m^{-1/2}).
\]

\textbf{Step 9.} Collect the terms:
\[
\Dinf{j} g(z_i)=-\psi\bigl(\prox_{\bar c^-}(\tilde r_j)\bigr)\,v_i^\T A^-x_j+O_k(1/m).
\]
\end{proof}

\paragraph{Setting for the factorisation.}
Let $i\in F_k$ and $j\in F_l$ with $k\ne l$. Put $U_1=T_k\setminus\{j\}$ and $U_2=T_l\setminus\{i\}$. Both sets are
contained in the complement of $\{i,j\}$. We have $\abs{U_a}=m-1$, and $U_1\cap U_2=T_k\cap T_l$ has
$n-2n/K=s_nm$ elements. Let $\mathcal D$ denote the data $(z_t)$, $t\notin\{i,j\}$. The quantities
$\betahat_{U_a}$, $e_a=e_{U_a}$, $A_a=A_{U_a}$ and $\bar c_a=\tr A_a$ are $\mathcal D$-measurable.
Lemma~\ref{lem:d-crossinf} applied to $(T_k,i,j)$ and to $(T_l,j,i)$ gives
\[
\Dinf{j} g(z_i)=M_{i\leftarrow j}+O_k(1/m),\qquad \Dinf{i} g(z_j)=M_{j\leftarrow i}+O_k(1/m),
\]
with
\begin{align*}
M_{i\leftarrow j}&=-\psi\bigl(\prox_{\bar c_1}(\eps_j-x_j^\T e_1)\bigr)\,v_i^{(1)\T}A_1x_j,
& v_i^{(1)}&=L'(\eps_i-x_i^\T e_1)\,x_i+\nabla R(\betahat_{U_1}),\\
M_{j\leftarrow i}&=-\psi\bigl(\prox_{\bar c_2}(\eps_i-x_i^\T e_2)\bigr)\,v_j^{(2)\T}A_2x_i,
& v_j^{(2)}&=L'(\eps_j-x_j^\T e_2)\,x_j+\nabla R(\betahat_{U_2}).
\end{align*}
Define the $\mathcal D$-measurable scalars, where $\E_z$ is the expectation over a fresh point $z=(x,\eps)$ given
$\mathcal D$:
\begin{equation}\label{eq:d-3-8}
\begin{split}
a_i&=\E_z\bigl[\psi\bigl(\prox_{\bar c_2}(\eps-x^\T e_2)\bigr)\,L'(\eps-x^\T e_1)\bigr],\\
a_j&=\E_z\bigl[\psi\bigl(\prox_{\bar c_1}(\eps-x^\T e_1)\bigr)\,L'(\eps-x^\T e_2)\bigr].
\end{split}
\end{equation}

\begin{lemma}[Factorisation over the two points]\label{lem:d-factor}
In this setting,
\[
\E\bigl[M_{i\leftarrow j}M_{j\leftarrow i}\bigm|\mathcal D\bigr]=a_ia_j\tr(A_1A_2)+\mathrm{rem},
\qquad \abs{\mathrm{rem}}\le 16\,Y^2/(m\lambda)^2,
\]
where $Y=C(1+\norm{e_1}+\norm{e_2})^2$ is $\mathcal D$-measurable and $O_k(1)$.
\end{lemma}

\begin{proof}
\textbf{Step 1 (the product as a trace).} We have
$M_{i\leftarrow j}M_{j\leftarrow i}=\tr(A_1Y_jA_2Y_i)$, with the $p\times p$ matrices
\begin{align*}
Y_j&=\psi\bigl(\prox_{\bar c_1}(\eps_j-x_j^\T e_1)\bigr)\,x_j\,v_j^{(2)\T}
&&\text{(a function of $z_j$ and $\mathcal D$)},\\
Y_i&=\psi\bigl(\prox_{\bar c_2}(\eps_i-x_i^\T e_2)\bigr)\,x_i\,v_i^{(1)\T}
&&\text{(a function of $z_i$ and $\mathcal D$)}.
\end{align*}
To check this, note that $(v_i^\T A_1x_j)(v_j^\T A_2x_i)=\tr(A_1x_jv_j^\T A_2x_iv_i^\T)$.

\textbf{Step 2.} Given $\mathcal D$, the points $z_i$ and $z_j$ are independent, and $A_1$, $A_2$ are fixed. So
\[
\E\bigl[\tr(A_1Y_jA_2Y_i)\bigm|\mathcal D\bigr]=\tr(A_1\Omega_jA_2\Omega_i),\qquad
\Omega_j=\E[Y_j\mid\mathcal D],\quad \Omega_i=\E[Y_i\mid\mathcal D].
\]

\textbf{Step 3 (the structure of $\Omega_i$).} Let $\dQ$ be the orthogonal projector on
$\operatorname{span}(e_1,e_2)$, of rank at most $2$, and let $\dQ^{\perp}=I-\dQ$. Put
\[
f=\psi\bigl(\prox_{\bar c_2}(\eps-x^\T e_2)\bigr),\qquad l=L'(\eps-x^\T e_1).
\]
These are functions of $(\eps,\dQ x)$. For Gaussian $x$, the vector $\dQ^{\perp}x$ is independent of $(\eps,\dQ x)$ and
has covariance $\dQ^{\perp}$. Hence
\[
\E[f\,l\,xx^\T]=\E[fl]\,\dQ^{\perp}+\E\bigl[fl\,(\dQ x)(\dQ x)^\T\bigr].
\]
The cross terms vanish because $\E[\dQ^{\perp}x]=0$. Also $\E[fx]=\E[f\,\dQ x]$ and
$\nabla R(\betahat_{U_1})=-\E[l\,\dQ x]$ lie in the range of $\dQ$. So
\[
\Omega_i=\E[fl\,xx^\T]+\E[fx]\,\nabla R(\betahat_{U_1})^\T=a_iI+N_i,\qquad N_i=\dQ N_i\dQ,
\quad\operatorname{rank}N_i\le2,
\]
with
\[
N_i=-a_i\dQ+\E\bigl[fl\,(\dQ x)(\dQ x)^\T\bigr]+\E[f\,\dQ x]\,\nabla R(\betahat_{U_1})^\T .
\]

\textbf{Step 4 (size).} We have
\[
\abs{f}\le M_1\bigl(\abs{\eps}+\abs{x^\T e_2}\bigr),\qquad
\abs{l}\le\abs{L'(0)}+M_L\bigl(\abs{\eps}+\abs{x^\T e_1}\bigr),
\]
and $\norm{\dQ x}^2$ is a sum of at most two squared standard normals. So $\abs{a_i}\le Y$ and
$\opnorm{N_i}\le2Y$ with $Y=C(1+\norm{e_1}+\norm{e_2})^2$. The same holds for $j$, with the roles of the two models
exchanged.

\textbf{Step 5.} Expand:
\begin{align*}
\tr\bigl(A_1(a_jI+N_j)A_2(a_iI+N_i)\bigr)
={}&a_ia_j\tr(A_1A_2)+a_j\tr(A_1A_2N_i)\\
&+a_i\tr(A_1N_jA_2)+\tr(A_1N_jA_2N_i).
\end{align*}
For a matrix $N$ of rank at most $2$ we have $\abs{\tr(MN)}\le2\opnorm{M}\opnorm{N}$. Also
$\opnorm{A_a}\le1/(m\lambda)$. Hence the last three terms are bounded by $(4+4+8)\,Y^2/(m\lambda)^2$.
\end{proof}

\begin{proof}\textbf{of Theorem~\ref{thm:smooth}.}
We prove the two limits in \eqref{eq:smooth-cross}, the law \eqref{eq:smooth-law}, the limit of the ratio
\eqref{eq:smooth-ratio} and the uniformity \eqref{eq:smooth-uniform}. For the uniformity in $K$, write
$\aspect_K=(p/n)K/(K-1)$ and $s_K=(K-2)/(K-1)$, and let $X_L(\aspect,s)=\aL(q_s)^2/(\aspect-s\Gamma(q_s))$ and
$V_L(\aspect)$ be the two limits in \eqref{eq:smooth-cross}. If $p/n\to\gamma\in(0,\infty)$, we have to show,
with the supremum over $K\in\{2,\dots,n\}$ such that $K$ divides $n$, that \eqref{eq:smooth-uniform} holds and that
\begin{equation}\label{eq:d-2-6p}
\begin{split}
\sup_K\,\bigl\lvert m\,\E[\Dinf{j} g(z_i)\,\Dinf{i} g(z_j)]-X_L(\aspect_K,s_K)\bigr\rvert&\to0,\\
\sup_K\,\bigl\lvert n\Var(\CV-\Errfold)-V_L(\aspect_K)-X_L(\aspect_K,s_K)\bigr\rvert&\to0.
\end{split}
\end{equation}

\textbf{Step 1.} By Proposition~\ref{prop:identity}, see \eqref{eq:identity},
\[
n\Var(\CV-\Errfold)=\E g^2+m\,\E\bigl[\Dinf{j} g(z_i)\,\Dinf{i} g(z_j)\bigr].
\]
Here $\E g^2<\infty$ by Lemma~\ref{lem:d-apriori} and (A6). So \eqref{eq:smooth-law} follows from the two limits in
\eqref{eq:smooth-cross}. Then \eqref{eq:smooth-ratio} follows from \eqref{eq:smooth-law}, $\E g^2\to V_L$ and $V_L>0$, which holds by
(A6) and $\tau>0$.

\textbf{Step 2 (first-order terms).} By Lemma~\ref{lem:d-crossinf} and the Cauchy--Schwarz inequality,
\[
\E\bigl[\Dinf{j} g(z_i)\,\Dinf{i} g(z_j)\bigr]=\E\bigl[M_{i\leftarrow j}M_{j\leftarrow i}\bigr]
+O(m^{-1/2})\,O(1/m)+O(1/m^2).
\]
So
\[
m\,\E\bigl[\Dinf{j} g(z_i)\,\Dinf{i} g(z_j)\bigr]=m\,\E\bigl[M_{i\leftarrow j}M_{j\leftarrow i}\bigr]+O(m^{-1/2}).
\]

\textbf{Step 3 (factorisation).} Put $\mathsf V=m\tr(A_1A_2)$. By Lemma~\ref{lem:d-factor},
\begin{equation}\label{eq:d-3-9}
m\,\E\bigl[M_{i\leftarrow j}M_{j\leftarrow i}\bigr]=\E\bigl[a_ia_j\,\mathsf V\bigr]+O(1/m).
\end{equation}

\textbf{Step 4 (limits).} \emph{Step 4a.} For a $2\times2$ covariance matrix $\mathsf C$ and $c'\in[0,c_{\max}]$ let
\[
\mathfrak a(\mathsf C,c')=\E\bigl[L'(\eps+G_1)\,\psi\bigl(\prox_{c'}(\eps+G_2)\bigr)\bigr],
\qquad(G_1,G_2)\sim\Normal(0,\mathsf C).
\]
This function is continuous: write $(G_1,G_2)^\T=\mathsf C^{1/2}\mathsf Z$ with a standard Gaussian vector $\mathsf Z$
and use dominated convergence. Also $\abs{\mathfrak a}\le C(1+\tr\mathsf C)$.

\emph{Step 4b.} The pair $(x^\T e_1,x^\T e_2)$ is centred Gaussian with covariance $\widehat{\mathsf C}$, whose entries
are $\norm{e_1}^2$, $\norm{e_2}^2$ and $e_1^\T e_2$. A centred Gaussian vector has the law of its negative. So
$a_i=\mathfrak a(\widehat{\mathsf C},\bar c_2)$ and $a_j=\mathfrak a(\widehat{\mathsf C}',\bar c_1)$, where
$\widehat{\mathsf C}'$ is the matrix $\widehat{\mathsf C}$ with its two diagonal entries exchanged.

\emph{Step 4c.} The sets $U_a$ have $m-1$ points and overlap $s_nm$. By Propositions~\ref{prop:d-one}
and~\ref{prop:d-two}, $\widehat{\mathsf C}$ and $\widehat{\mathsf C}'$ tend in probability to the matrix $\mathsf C_s$
with diagonal $\tau^2$ and off-diagonal $q_s$, and $\bar c_a\to c$. Hence $a_i\to\mathfrak a(\mathsf C_s,c)$ and
$a_j\to\mathfrak a(\mathsf C_s,c)$. Moreover
\[
\mathfrak a(\mathsf C_s,c)=\E\bigl[L'(W_1)\,\psi(\prox_c(W_2))\bigr]=\aL(q_s)/c .
\]

\emph{Step 4d.} By Proposition~\ref{prop:d-trace}, $\mathsf V\to c^2/(\aspect-s\,\Gamma(q_s))$ in probability.

\emph{Step 4e.} So $a_ia_j\mathsf V\to\aL(q_s)^2/(\aspect-s\,\Gamma(q_s))$ in probability. The family is uniformly
integrable, because $\abs{a_ia_j\mathsf V}\le Y^2\aspect_n/\lambda^2$ with $\aspect_n=p/m$ and $Y=O_k(1)$. So the
expectations converge. With Steps 2 and 3 this is the first limit in \eqref{eq:smooth-cross}.

\textbf{Step 5 (the naive term).} For $i\in F_k$ we have
$\E[g_i^2\mid T_k]=\Var_zL(\eps-x^\T e_{T_k})=\mathcal V(\norm{e_{T_k}})$, where $\mathcal V(a)=\Var L(\eps+aZ)$ is
continuous with $\mathcal V(a)\le C(1+a^4)$. By Proposition~\ref{prop:d-one}, $\norm{e_{T_k}}\to\tau$ in every $L^k$.
So $\E g^2\to\mathcal V(\tau)=V_L$. This is the second limit in \eqref{eq:smooth-cross}.

\textbf{Step 6 (uniformity in $K$).} \emph{Step 6a.} The solution $(\tau,c)$ of \eqref{eq:P1}--\eqref{eq:P2} is a
continuous function of $\aspect$ on $(0,\infty)$, the other parameters being fixed. Indeed, for $\aspect$ in a compact
set the solutions stay in a compact subset of $(0,\infty)^2$, for the following reasons.
\begin{itemize}[leftmargin=*]
\item We have $c\le\aspect/\lambda$. From \eqref{eq:P1} and $G\le cM_1$ we get $c\ge\aspect/(M_1+\lambda)$.
\item The number $\tau^2=\lim\E\norm{e_T}^2$ is bounded by Lemma~\ref{lem:d-apriori}, whose bound does not involve
$\aspect$.
\item The number $\tau$ is bounded below, because $Q(\tau,c)\le\aspect\tau^2$, while $Q(0,c)>0$ uniformly for $c$ in a
compact subset of $(0,\infty)$.
\end{itemize}
A limit of solutions is a solution, and the solution is unique.

\emph{Step 6b (joint continuity of $q_s$ in $(\aspect,s)$).} Let $(\aspect_r,s_r)\to(\aspect,s)$, with solutions
$(\tau_r,c_r)\to(\tau,c)$ by Step 6a. Let $q_r\in[0,\tau_r^2]$ be the solution of \eqref{eq:P3} for $(\aspect_r,s_r)$.
The sequence $q_r$ is bounded. Let $\bar q$ be a limit point; it lies in $[0,\tau^2]$. The function $P$ depends
continuously on $(q,\tau,c)$ by dominated convergence, so $\bar q$ solves \eqref{eq:P3} for $(\aspect,s)$. By
Proposition~\ref{prop:d-limit}(b) this equation has one solution in $[0,\tau^2]$. So $\bar q=q_s$, and $q_r\to q_s$.

Then $\Gamma(q_s)$, $\aL(q_s)$ and $V_L$ are continuous in $(\aspect,s)$ by dominated convergence. Also
$\aspect-s\,\Gamma(q_s)>0$ by Proposition~\ref{prop:d-limit}(c), and $V_L>0$. So $X_L(\aspect,s)$, $V_L(\aspect)$ and
$\infl_{\infty}(\aspect,s)$ are continuous on $(0,\infty)\times[0,1]$.

\emph{Step 6c.} Suppose that \eqref{eq:smooth-uniform} fails. Then there are $\eps_0>0$ and a sequence $K_n$ with
\[
\abs{\infl(K_n)-\infl_{\infty}(\aspect_{K_n},s_{K_n})}\ge\eps_0 .
\]
Since $\aspect_K$ lies in $[p/n,2p/n]$, a subsequence has $\aspect_{K_n}\to\aspect^*$ and $s_{K_n}\to s^*$. Along it,
$\infl(K_n)\to\infl_{\infty}(\aspect^*,s^*)$ by \eqref{eq:smooth-ratio}, and
$\infl_{\infty}(\aspect_{K_n},s_{K_n})\to\infl_{\infty}(\aspect^*,s^*)$ by continuity. This is a contradiction. Here $\infl(K)$ is the ratio with $K$ folds. The same argument, with
\eqref{eq:smooth-cross} and \eqref{eq:smooth-law} in the place of \eqref{eq:smooth-ratio}, gives \eqref{eq:d-2-6p}.
\end{proof}

\subsection{The proof without penalty}\label{app:d-unpen}

We now prove Theorem~\ref{thm:smooth-unpen}. Two cases are treated together:
\begin{itemize}[leftmargin=*]
\item[(U)] $\lambda=0$, $\psi'\ge c_{\min}>0$ and $\aspect<1$;
\item[(B)] $\lambda=0$, $\abs{\psi}\le M_0$, $\psi'>0$ everywhere, and $\aspect<1$.
\end{itemize}
In this subsection, as before, an index set is a set $T$ of points with $m-8\le\abs{T}\le m+1$.

\paragraph{The idea.}
The arguments under case (P) use $\lambda>0$ in two ways only: as the lower bound $m\lambda$ of a Hessian, and as a
number in the limit equations. Without penalty the lower bound holds outside a rare event. We proceed in three steps.
First, we define for every index set $T$ an event $\dEv(T)$, which depends on the data of $T$ only, on which the Hessian
is at least $mh_0$. Second, we replace the inverse Hessian $A_T$ by a truncated matrix $\dAo_T$, which is bounded by
$1/(mh_0)$ surely. Third, we check that every step of the proof survives, with $h_0$ in the place of $\lambda$ in the
bounds and with $\lambda=0$ in the equations. The places that change are listed in (N5) to (N14).

\paragraph{(N1) Gaussian matrices.}

\begin{lemma}\label{lem:d-eig}
Let $X$ be an $N\times p$ matrix with independent $\Normal(0,1)$ entries and $p/N\le\kappa_0<1$. Let $x_t^\T$ be its
rows and $X_S$ the submatrix of the rows in $S$.
\begin{itemize}[leftmargin=*]
\item[(a)] $\Prob\bigl(\lambda_{\min}(X^\T X)<(1-\sqrt{\kappa_0})^2N/4\bigr)\le\exp\bigl(-(1-\sqrt{\kappa_0})^2N/8\bigr)$.
\item[(b)] For an integer $k$ with $N-p\ge 2k+1$:
$\E\bigl[\lambda_{\min}(X^\T X)^{-k}\bigr]\le\bigl(p/(N-p+1-2k)\bigr)^k$.
\item[(c)] There are $\varphi\in(0,1/2)$, $\mathsf d>0$, $c_1>0$ and $N_0$, depending on $\kappa_0$ only, such that for
$N\ge N_0$, outside an event of probability at most $\exp(-c_1N)$: for \emph{all} sets $S$ of rows with
$\abs{S}\ge(1-\varphi)N$,
\begin{equation}\label{eq:d-3-11a}
\lambda_{\min}(X_S^\T X_S)\ge\mathsf d\,N ,
\end{equation}
and then also, for every $e\in\R^p$,
\begin{equation}\label{eq:d-3-11b}
\sum_t\abs{x_t^\T e}\ge\varphi\sqrt{\mathsf d}\,N\norm{e}.
\end{equation}
\end{itemize}
\end{lemma}

\begin{proof}
\textbf{(a)} This is (T3) with $u=(\sqrt N-\sqrt p)/2$.

\textbf{(b)} We have $\lambda_{\min}(X^\T X)^{-1}\le\tr(X^\T X)^{-1}=\sum_a[(X^\T X)^{-1}]_{aa}$. Here
$1/[(X^\T X)^{-1}]_{aa}$ is the squared distance of column $a$ of $X$ to the span of the other columns. It is a
chi-square variable with $\nu=N-p+1$ degrees of freedom. By convexity, the $k$th moment of the sum is at most
$p^k\,\E[(\chi^2_\nu)^{-k}]$, and
\[
\E\bigl[(\chi^2_\nu)^{-k}\bigr]=\frac{1}{(\nu-2)(\nu-4)\cdots(\nu-2k)}\le(\nu-2k)^{-k}.
\]

\textbf{(c)} \emph{Step 1.} Put $\kappa_1=(1+\kappa_0)/2<1$ and $u_1=(1-\sqrt{\kappa_1})^2>0$. Let
$\mathfrak e(\varphi)=-\varphi\log\varphi-(1-\varphi)\log(1-\varphi)$. Choose $\varphi\in(0,1/2)$ so small that
$\kappa_0/(1-\varphi)\le\kappa_1$ and $\mathfrak e(\varphi)\le u_1/32$.

\emph{Step 2.} Removing rows decreases $X_S^\T X_S$. So it is enough to treat the sets of exactly
$N'=\lceil(1-\varphi)N\rceil$ rows. Here $N'\ge N/2$ and $p/N'\le\kappa_1$.

\emph{Step 3.} For one set, part (a) with $\kappa_1$ gives
\[
\Prob\bigl(\lambda_{\min}(X_S^\T X_S)<u_1N'/4\bigr)\le\exp(-u_1N'/8)\le\exp(-u_1N/16).
\]

\emph{Step 4.} The number of such sets is at most $\exp(N\,\mathfrak e(\varphi))\le\exp(u_1N/32)$. The union bound gives
a probability of at most $\exp(-u_1N/32)$. Since $u_1N'/4\ge u_1N/8$, \eqref{eq:d-3-11a} holds with $\mathsf d=u_1/8$ and
$c_1=u_1/32$.

\emph{Step 5 (proof of \eqref{eq:d-3-11b}).} Let $e\ne0$ and $S=\{t:\abs{x_t^\T e}<\sqrt{\mathsf d}\,\norm{e}\}$. If
$\abs{S}\ge(1-\varphi)N$, then \eqref{eq:d-3-11a} gives
\[
\mathsf d\,N\norm{e}^2\le\sum_{t\in S}(x_t^\T e)^2<\mathsf d\,N\norm{e}^2,
\]
a contradiction. So more than $\varphi N$ rows have $\abs{x_t^\T e}\ge\sqrt{\mathsf d}\,\norm{e}$. Sum over these rows.
\end{proof}

\paragraph{(N2) The events.}
For an index set $T$ let
$S_T(b):=\sum_{t\in T}\psi'(y_t-x_t^\T b)\,x_tx_t^\T$, and let $X_T$ be the design matrix of $T$.

\begin{lemma}\label{lem:d-events}
Assume (A1) to (A3), (A5), and case (U) or (B) with $p/m\to\aspect<\kappa_0<1$. There are constants $h_0>0$ and
$\varrho_0$, which depend on $\kappa_0$, the law of $\eps$ and the constants of the loss but not on $\aspect$, and for
every index set $T$ an event $\dEv(T)$, such that for $m$ large:
\begin{itemize}[leftmargin=*]
\item[(E1)] $\dEv(T)$ depends only on the data of $T$, and $\Prob(\dEv(T)^c)\le C_am^{-a}$ for every $a>0$, uniformly in
$T$.
\item[(E2)] On $\dEv(T)$: $\opnorm{X_T}\le4\sqrt m$, the minimiser $\betahat_T$ exists and is unique, and
$\norm{e_T}\le\varrho_0$.
\item[(E3)] On $\dEv(T)$: $S_T(b)\succeq mh_0I$ for every $b$ with $\norm{b-\betastar}\le\varrho_0+1$ (under (U): for
every $b$). In particular $S_T=S_T(\betahat_T)\succeq mh_0I$.
\item[(E4)] $\betahat_T$ exists and is unique with probability one, and $\E\norm{e_T}^k\le C_km^{C_k}$ for $m\ge m_k$.
\end{itemize}
\end{lemma}

\begin{proof}
\textbf{Under (U).} \emph{Step 1.} Put $a_0=(1-\sqrt{\kappa_0})^2/5$ and
\[
\dEv(T)=\bigl\{\lambda_{\min}(X_T^\T X_T)\ge a_0m\bigr\}\cap\bigl\{\opnorm{X_T}\le4\sqrt m\bigr\}
\cap\Bigl\{\sum_{t\in T}\eps_t^2\le\abs{T}(\E\eps^2+1)\Bigr\}.
\]

\emph{Step 2 (proof of (E1)).} The first event has a complement of exponentially small probability by
Lemma~\ref{lem:d-eig}(a), because $(1-\sqrt{\kappa_0})^2\abs{T}/4\ge a_0m$ when $\abs{T}\ge m-8$ and $m\ge40$. The second
one too, by the upper tail in (T3) with $u=\sqrt m$, since $\sqrt{m+1}+\sqrt p+\sqrt m\le4\sqrt m$. For the third, the
centred sum of the $\abs{T}$ independent variables $\eps_t^2$ has moments $\E\abs{\,\cdot\,}^{2a}\le C_am^a$, so Markov's
inequality gives $C_am^{-a}$.

\emph{Step 3 (proof of (E3)).} Take $h_0=c_{\min}a_0$. Then $S_T(b)\succeq c_{\min}X_T^\T X_T$.

\emph{Step 4 (proof of (E2)).} The objective $\mathsf F_T$ is strictly convex and coercive when $X_T$ has full column
rank. The gradient is strongly monotone with constant $c_{\min}\lambda_{\min}(X_T^\T X_T)$, and
$\nabla\mathsf F_T(\betastar)=-X_T^\T\psi(\eps_T)$. Hence, whenever $X_T$ has full column rank,
\begin{equation}\label{eq:d-3-11c}
\norm{e_T}\le\frac{\norm{X_T^\T\psi(\eps_T)}}{c_{\min}\lambda_{\min}(X_T^\T X_T)}
\le\frac{M_1\opnorm{X_T}\,\norm{\eps_T}}{c_{\min}\lambda_{\min}(X_T^\T X_T)} .
\end{equation}
On $\dEv(T)$ the right side is at most
\[
\frac{M_1\,4\sqrt m\,\bigl(2m(\E\eps^2+1)\bigr)^{1/2}}{c_{\min}a_0m}
=\frac{4\sqrt2\,M_1(\E\eps^2+1)^{1/2}}{c_{\min}a_0}=:\varrho_0 .
\]

\emph{Step 5 (proof of (E4)).} The matrix $X_T$ has full column rank with probability one, since $\abs{T}\ge p$ for $m$
large. Take moments in \eqref{eq:d-3-11c}, with H\"older's inequality, (T3) and Lemma~\ref{lem:d-eig}(b).

\textbf{Under (B).} Write $N=\abs{T}$ and $\bar\eps_1:=\E\abs{\eps}+1$. Take $\varphi$ and $\mathsf d$ from
Lemma~\ref{lem:d-eig}(c).

\emph{Step 1 (the loss grows linearly).} Let $\underline\psi=\min(\psi(1),-\psi(-1))$, which is positive by (A3). For
$u\ge1$,
\[
\ltr(u)\ge\ltr(1)+\underline\psi\,(u-1)\ge\underline\psi\,\abs{u}-\underline\psi,
\]
because $\psi$ is non-decreasing. The same holds for $u\le-1$. For $\abs{u}\le1$ the right side is at most $0$. So
$\underline\psi\abs{u}-\underline\psi\le\ltr(u)\le M_0\abs{u}$ for every $u$.

\emph{Step 2.} Put
\[
\dEv(T)=\bigl\{\text{\eqref{eq:d-3-11a} holds for }X_T\bigr\}\cap\bigl\{\opnorm{X_T}\le4\sqrt m\bigr\}
\cap\Bigl\{\sum_{t\in T}\abs{\eps_t}\le N\bar\eps_1\Bigr\}.
\]
Then (E1) follows as under (U), with Lemma~\ref{lem:d-eig}(c).

\emph{Step 3 (size of the error).} The function $\ltr$ is strictly convex ($\psi'>0$) and grows linearly, so
$\betahat_T$ exists and is unique when $X_T$ has full column rank. From
$\mathsf F_T(\betahat_T)\le\mathsf F_T(\betastar)$,
\[
\sum_t\ltr(\eps_t-x_t^\T e_T)\le\sum_t\ltr(\eps_t)\le M_0\sum_t\abs{\eps_t}.
\]
The left side is at least
$\underline\psi\sum_t\abs{x_t^\T e_T}-\underline\psi\sum_t\abs{\eps_t}-\underline\psi N$. So
\begin{equation}\label{eq:d-3-11d}
\sum_t\abs{x_t^\T e_T}\le N+(1+M_0/\underline\psi)\sum_t\abs{\eps_t}.
\end{equation}
On $\dEv(T)$, \eqref{eq:d-3-11b} then gives
\[
\norm{e_T}\le\frac{1+(1+M_0/\underline\psi)\,\bar\eps_1}{\varphi\sqrt{\mathsf d}}=:\varrho_0 .
\]
This is (E2).

\emph{Step 4 (the Hessian in the ball).} Let $\norm{b-\betastar}\le\varrho_0+1$ and $e=b-\betastar$. On $\dEv(T)$, at
most $\varphi N/4$ indices have $\abs{\eps_t}>4\bar\eps_1/\varphi$, because the sum of the $\abs{\eps_t}$ is at most
$N\bar\eps_1$. Put $\varrho_1^2=128(\varrho_0+1)^2/\varphi$. Since $\sum_t(x_t^\T e)^2\le16m(\varrho_0+1)^2$ and
$m\le2N$, at most $\varphi N/4$ indices have $\abs{x_t^\T e}>\varrho_1$. The remaining set $S=S(b)$ has at least
$(1-\varphi)N$ elements, and on it
\[
\abs{\eps_t-x_t^\T e}\le\bar\varrho:=4\bar\eps_1/\varphi+\varrho_1 .
\]

\emph{Step 5.} The function $\psi'$ is continuous and positive, so $c_2:=\min_{\abs{u}\le\bar\varrho}\psi'(u)>0$. By
\eqref{eq:d-3-11a},
\[
S_T(b)\succeq c_2X_S^\T X_S\succeq c_2\,\mathsf d\,N\,I\succeq(c_2\mathsf d/2)\,m\,I .
\]
This is (E3) with $h_0=c_2\mathsf d/2$. The set $S$ depends on $b$ and on the data, but \eqref{eq:d-3-11a} holds for all
sets at once, so no further event is needed.

\emph{Step 6 (proof of (E4)).} We have
$\sum_t\abs{x_t^\T e_T}\ge\norm{X_Te_T}\ge\lambda_{\min}(X_T^\T X_T)^{1/2}\norm{e_T}$. Use \eqref{eq:d-3-11d},
H\"older's inequality and Lemma~\ref{lem:d-eig}(b).
\end{proof}

\begin{remark}
\citet[Lemma~5.4]{bellec2026resampling} prove moment bounds of the same nature for a modified M-estimator.\footnote{Lemma
number of the arXiv version 2404.02070v3; the number in the journal version may differ.} Their modification penalises a large
mean square of the fitted values, and the modified estimator equals the original one with probability tending to one.
\end{remark}

\paragraph{(N3) The truncated inverse Hessian.}
Define, for every index set $T$,
\[
\dAo_T=A_T=S_T^{-1}\ \text{on }\dEv(T),\qquad \dAo_T=(mh_0)^{-1}I\ \text{off }\dEv(T),\qquad \dco_T=\tr\dAo_T .
\]
Then $\dAo_T$ is a function of the data of $T$, it is symmetric and positive, and surely
\begin{equation}\label{eq:d-3-11e}
\begin{gathered}
\opnorm{\dAo_T}\le\frac{1}{mh_0},\qquad\frob{\dAo_T}\le\frac{\sqrt p}{mh_0},\\
0<\dco_T\le\frac{p}{mh_0}\le c_{\max}:=\sup_n\frac{p}{mh_0}.
\end{gathered}
\end{equation}
These are the bounds of Lemma~\ref{lem:d-apriori} for $A_T$, with $h_0$ in the place of $\lambda$. The truncation removes
the difficulty that under (B) the matrix $A_T$ itself need not have moments.

\paragraph{(N4) Rare events.}
Call an event \emph{rare} if its probability is at most $C_am^{-a}$ for every $a$.

\begin{lemma}\label{lem:d-rare}
Let $X$ and $Y$ be random variables with $\abs{X}\le\abs{Y}$ outside a rare event, with $\E\abs{X}^k\le C_km^{C_k}$ for
every $k$ and $m\ge m_k$, and with $Y=O_k(a_m)$, where $a_m\ge m^{-C}$. Then $X=O_k(a_m)$ (for $m\ge m_k$, which is all
that limits need).
\end{lemma}

\begin{proof}
We have
\[
\E\abs{X}^k\le\E\abs{Y}^k+\E\bigl[\abs{X}^k\ind_{\mathrm{rare}}\bigr]
\le\E\abs{Y}^k+\bigl(\E\abs{X}^{2k}\bigr)^{1/2}\,\Prob(\mathrm{rare})^{1/2}.
\]
The last term is at most $C\,m^{(C_{2k}-a)/2}$ for every $a$.
\end{proof}

We say that $X$ has \emph{polynomial moments} when the bound $\E\abs{X}^k\le C_km^{C_k}$ holds. All quantities below have
this property: they are polynomials in $\norm{x_t}$, $\abs{\eps_t}$, $\norm{e_T}$, $\opnorm{X_T}$ and the entries of the
bounded matrices $\dAo_T$, and Lipschitz functions of such quantities (use (T3), (E4), \eqref{eq:d-3-11e} and H\"older's
inequality).

\paragraph{(N5) Lemma~\ref{lem:d-apriori}.}
It becomes: $e_T=O_k(1)$, $\betahat_T=O_k(1)$, and \eqref{eq:d-3-11e}. Indeed, $\norm{e_T}\le\varrho_0$ on $\dEv(T)$;
then use Lemma~\ref{lem:d-rare}.

\paragraph{(N6) Lemma~\ref{lem:d-loo}.}
Replace $A^-$ by $\dAo_-:=\dAo_{T^-}$ and $\bar c_{T^-}$ by $\dco_{T^-}$. So $c_j=x_j^\T\dAo_-x_j$ and
$\widetilde\Delta_j=\psi^*_j\dAo_-x_j$. Then parts (b) to (e) hold as stated, and part (a) holds on
$\dEv(T)\cap\dEv(T^-)$ with $h_0$ in the place of $\lambda$. The changes in the proof are the following.

\emph{(N6), change 1 (Step 1, display \eqref{eq:d-3-1}).} On $\dEv(T)\cap\dEv(T^-)$ we take only
$b_1=\tilde\beta=\betahat^-+\widetilde\Delta_j$. Every point $b$ of the segment from $\betahat_T$ to $\tilde\beta$
satisfies $S_T(b)\succeq mh_0I$. Under (U) this is (E3), which holds for every $b$. Under (B) we have
$\norm{e_T}\le\varrho_0$, $\norm{e^-}\le\varrho_0$, and
\[
\norm{\widetilde\Delta_j}\le\frac{M_0\opnorm{X_T}}{mh_0}\le\frac{4M_0}{h_0\sqrt m}\le1\quad\text{for $m$ large,}
\]
so the segment lies in the ball of (E3). Hence the averaged Hessian $\bar{\mathsf H}$ of that step is at least $mh_0I$,
and $\norm{\tilde\beta-\betahat_T}\le\norm{\nabla\mathsf F_T(\tilde\beta)}/(mh_0)$.

\emph{(N6), change 2 (Steps 2 to 6).} They hold with $\lambda=0$: the terms
$m\lambda(\betahat^-+\widetilde\Delta_j)$ and $m\lambda\betahat^-$ are absent,
$S^-\widetilde\Delta_j=\psi^*_jx_j$ because $\dAo_-=(S^-)^{-1}$ on $\dEv(T^-)$, and again
$\nabla\mathsf F_T(\tilde\beta)=-X_{T^-}^\T\xi$. Step 3, that is
$\tilde r_j-x_j^\T\widetilde\Delta_j=\prox_{c_j}(\tilde r_j)$, is an identity on the whole space.

\emph{(N6), change 3 (Step 7).} On $\dEv(T)\cap\dEv(T^-)$,
\[
\norm{\Delta_j-\widetilde\Delta_j}\le\frac{M_2}{2mh_0}\,\opnorm{X_{T^-}}
\Bigl(\sum_t(x_t^\T\widetilde\Delta_j)^4\Bigr)^{1/2}.
\]

\emph{(N6), change 4 (Steps 8 to 10).} The right side is defined on the whole space. Given the data of $T^-$, the matrix
$\dAo_-$ is fixed and $x_j$ is $\Normal(0,I_p)$, so (T1) applies without any restriction to an event. Also
$\norm{\dAo_-x_t}\le\norm{x_t}/(mh_0)$ by \eqref{eq:d-3-11e}. So the right side is $O_k(1/m)$, as before. The left side
has polynomial moments. Lemma~\ref{lem:d-rare} gives $\Delta_j-\widetilde\Delta_j=O_k(1/m)$. Finally
$\norm{\widetilde\Delta_j}\le\abs{\psi^*_j}\,\norm{x_j}/(mh_0)=O_k(m^{-1/2})$.

\emph{(N6), change 5 (Steps 11 to 13).} Steps 11 and 12 use only change 4 and (T3), (T4), with
$\norm{\dAo_-x_t}\le\norm{x_t}/(mh_0)$. In Step 13 apply (T2) with $M=\dAo_-$ and use \eqref{eq:d-3-11e}.

\paragraph{(N7) Lemma~\ref{lem:d-hessian}.}
Replace $A_T$ and $A^t$ by $\dAo_T$ and $\dAo_t:=\dAo_{T\setminus t}$, and $c_t$ by $x_t^\T\dAo_tx_t$.
\begin{itemize}[leftmargin=*]
\item Part (a) is unchanged, since it contains no inverse.
\item Part (b) holds on $\dEv(T^t)$, where $\dAo_t=(S^t)^{-1}$.
\item Part (c) holds on $\dEv(T)\cap\dEv(T^t)$. There $S_T\succeq mh_0I$, and
$\check S_t=S^t+w_tx_tx_t^\T\succeq S^t\succeq mh_0I$. So $\opnorm{\dAo_T-\check S_t^{-1}}\le\opnorm{E_t}/(mh_0)^2$.
\item Part (d) holds on $\dEv(T)\cap\dEv(T^t)$ with $h_0$ in the place of $\lambda$ (Steps 4 and 5 of the proof; each
quadratic form is at most $\norm{x}^2\opnorm{M}/(mh_0)^2$). If $M=I$, or if $\opnorm{M}\le1/(mh_0)$ surely, then
$\abs{\tr((\dAo_T-\dAo_t)M)}\le2p\opnorm{M}/(mh_0)$ surely. So Lemma~\ref{lem:d-rare} gives, on the whole space,
\[
\dco_T-\dco_{T^t}=O_k(m^{-1/2}),\qquad\tr\bigl((\dAo_T-\dAo_t)M\bigr)=O_k(m^{-3/2})
\]
for every random $M$ with $\opnorm{M}\le1/(mh_0)$.
\end{itemize}

\paragraph{(N8) Lemma~\ref{lem:d-lln}.}
The states are $(e_{U_1},e_{U_2},\dco_{U_1},\dco_{U_2})$, and they lie in $\R^p\times\R^p\times[0,c_{\max}]^2$ surely by
\eqref{eq:d-3-11e}. The proof is unchanged: Step 2 uses (N5), Step 5 uses (N6) and (N7), and the state without $t$ is a
function of the data without $z_t$ because $\dAo_{U_a\setminus t}$ is. The bounds \eqref{eq:d-3-2} and \eqref{eq:d-3-3}
hold.

\paragraph{(N9) Proposition~\ref{prop:d-limit}.}
Parts (b) and (c) use only the equations and $\bar\nu_c<1$. With $\lambda=0$ the constant
$\mathsf b_0=(\lambda c)^2\sigen^2/\aspect$ vanishes and $q_0=0$. In the proof of part (a), Steps 1 to 5 and the chain of
inequalities in Step 6 hold with $\lambda=0$.

\emph{Replacement of the end of Step 6 in the proof of Proposition~\ref{prop:d-limit}(a).} The term $(\lambda/2)a^2$ of
the saddle function $\mathfrak S(a,t,\upsilon)$ is absent. Strict convexity now comes from the envelope $\mathsf e_c(w)$,
as follows. By \eqref{eq:d-3-4} and Lemma~\ref{lem:d-prox}(c), the second derivatives of $\mathsf e_c(w)$ are
\[
\partial_{ww}\mathsf e_c=\frac{\Psic'}{c},\qquad\partial_{wc}\mathsf e_c=-\frac{\Psic\Psic'}{c^2},\qquad
\partial_{cc}\mathsf e_c=\frac{\Psic^2\Psic'}{c^3}.
\]
So the Hessian in $(w,c)$ is $\Psic'/c$ times the rank-one matrix of the vector $(1,-\Psic/c)$. Along a direction
$(da,dt)$ one has $dw=Z\,da$ and $dc=dt/\upsilon$. So the second derivative of
$(a,t)\mapsto\E\,\mathsf e_{t/\upsilon}(\eps+aZ)$ in that direction is
\[
\E\Bigl[\frac{\Psic'(W)}{c}\Bigl(Z\,da-\Psic(W)\,\frac{dt}{t}\Bigr)^2\Bigr],
\]
where $W=\eps+aZ$ and $c=t/\upsilon$. Under (U) and under (B) we have $\psi'>0$ everywhere, so $\Psic'>0$ everywhere.
Suppose that the expectation vanishes with $(da,dt)\ne0$. Then $dt\ne0$ and $\Psic(\eps+aZ)=k_0Z$ almost surely for a
constant $k_0$. For almost every value $\mathsf u$ of $\eps$ this forces $\Psic(\mathsf u+az)=k_0z$ for all $z$, and
$z=0$ gives $\Psic(\mathsf u)=0$, that is, $\mathsf u=0$. This contradicts $\Prob(\eps\ne0)>0$. So
$\mathfrak S(\cdot,\upsilon_1)$ is strictly convex along every segment. Hence two saddle points have the same $(a,t)$,
and Step 7 gives the same $c$. The only property of the loss used here is $\psi'>0$.

\paragraph{(N10) Proposition~\ref{prop:d-one}.}
Now $\widehat c=\dco_T$; as before $\widehat\tau=\norm{e_T}$ and $\widehat{\mathsf z}=\betastar^\T e_T$.

\emph{(N10), change 1 (the identities).} For \eqref{eq:d-I1}: on $\dEv(T)$,
$p=\tr(A_TS_T)=\sum_tw_t\,x_t^\T\dAo_Tx_t$. Identity \eqref{eq:d-I2} reads $0=\sum_t(x_t^\T\betastar)\,\psi(r_t)$, and
\eqref{eq:d-I3} reads $0=\sum_t(y_t-r_t)\,\psi(r_t)$. The last two hold with probability one. The two sides of the first
differ only on a rare event and have polynomial moments, so the first identity divided by $m$ holds up to $O_k(m^{-a})$
for every $a$.

\emph{(N10), change 2 (Step 2, Steps 2a to 2c).} They are unchanged, with (N6) and
$\abs{c_t-\dco_{T^t}}=O_k(m^{-1/2})$.

\emph{(N10), change 3 (Step 2d).} On $\dEv(T)\cap\dEv(T^t)$, by (N7),
\[
x_t^\T\dAo_Tx_t=\frac{c_t}{1+w_tc_t}+\mathrm{err},\qquad\abs{\mathrm{err}}\le\frac{\norm{x_t}^2\opnorm{E_t}}{(mh_0)^2}.
\]
The bound is $O_k(\sqrt{\log m/m})$. Lemma~\ref{lem:d-rare} gives item (i) of Step 2 on the whole space.

\emph{(N10), change 4 (Step 3).} Use Lemma~\ref{lem:d-lln} in the form (N8). With $\lambda=0$ the relations
\eqref{eq:d-J1}, \eqref{eq:d-J0} and \eqref{eq:d-J2} are
\begin{gather*}
\aspect_n=\frac Nm\,G(\widehat\tau,\widehat c)+o_2(1),\qquad
0=-\frac Nm\,\widehat{\mathsf z}\,\tilde G(\widehat\tau,\widehat c)+o_2(1),\\
0=\frac Nm\Bigl[\tilde Q(\widehat\tau,\widehat c)-(\widehat{\mathsf z}+\widehat\tau^2)\,
\tilde G(\widehat\tau,\widehat c)\Bigr]+o_2(1).
\end{gather*}

\emph{(N10), change 5 (Steps 4a to 4c).} Step 4a: the moments are bounded by (N5), and $\widehat c\le c_{\max}$ by
\eqref{eq:d-3-11e}. Step 4b: on $\dEv(T)$ we have $p^2\le\tr(S_T)\tr(S_T^{-1})$ and $\tr S_T\le M_1\sum_t\norm{x_t}^2$,
so $\Prob(\widehat c\ge c_{\mathrm{low}})\to1$ for every $c_{\mathrm{low}}<\aspect/M_1$. Step 4c: a limit point
$(a,\mathsf z_\infty,c_\infty)$ satisfies
\begin{gather*}
G(a,c_\infty)=\aspect,\qquad\mathsf z_\infty\,\tilde G(a,c_\infty)=0,\qquad
\tilde Q(a,c_\infty)=(\mathsf z_\infty+a^2)\,\tilde G(a,c_\infty),\\
c_\infty\ge\aspect/(2M_1)>0 .
\end{gather*}

\emph{(N10), change 6 (Step 4d).} We have
$\tilde G(a,c)=\E\bigl[\psi'(\prox_c)/(1+c\,\psi'(\prox_c))\bigr]>0$, because $\psi'>0$ everywhere. (Under (B) there is
no positive lower bound uniform in $a$; positivity at the limit point is enough.) So $\mathsf z_\infty=0$, and after
multiplication by $c_\infty$,
\[
Q(a,c_\infty)=a^2\,G(a,c_\infty)=\aspect a^2 .
\]
These are \eqref{eq:P1} and \eqref{eq:P2} with $\lambda=0$.

\emph{(N10), change 7 (Steps 4e, 4f and 5).} Step 4e: if $a=0$, then
$0=\aspect a^2=Q(0,c_\infty)=\E\,\Psi_{c_\infty}(\eps)^2>0$, a contradiction. Step 4f: uniqueness is (N9). Step 5:
$\norm{e_T}^2$ and $\betastar^\T e_T$ converge in $L^k$ because their moments are bounded, and $\dco_T$ converges in
$L^k$ because it is bounded.

\emph{(N10), change 8 (the matrix $A_T$ itself).} We have $\tr S_T^{-1}=\dco_T$ outside a rare event, so
$\tr S_T^{-1}\to c$ in probability. Under (U) the convergence is also in $L^k$, by Lemma~\ref{lem:d-rare}, because
$\tr S_T^{-1}\le p/(c_{\min}\lambda_{\min}(X_T^\T X_T))$ has polynomial moments (Lemma~\ref{lem:d-eig}(b)). Under (B) we
claim convergence in probability only.

\paragraph{(N11) Proposition~\ref{prop:d-two}.}
The identity \eqref{eq:d-I4} reads $0=\sum_{t\in U_1}(x_t^\T\betahat_{U_2})\,\psi(r_t^{(1)})$. Step 2 uses (N6) and
(N10) (the scalars are $\dco$). Step 3 is Lemma~\ref{lem:d-lln} with the constant $c\le c_{\max}$. The limit relation of
Step 4 is $0=s\,P(q_\infty)-q_\infty\aspect$ (because $\mathsf z=0$ and $c\,\tilde G=G=\aspect$), that is, \eqref{eq:P3}
with $\lambda=0$. Uniqueness follows from Proposition~\ref{prop:d-limit}(b).

\paragraph{(N12) Proposition~\ref{prop:d-trace}.}
Let $\dAo_a=\dAo_{U_a}$, $\dco_a=\tr\dAo_a$ and $\mathsf v^{\circ}=\tr(\dAo_1\dAo_2)$. Surely
$0\le\mathsf v^{\circ}\le p/(mh_0)^2$. Let $\mathcal G_t$ be the intersection of the events $\dEv(U_1)$, $\dEv(U_2)$,
$\dEv(U_1\setminus t)$ and $\dEv(U_2\setminus t)$; its complement is rare. Write
$\dAo_{a,t}=\dAo_{U_a\setminus t}$.

\emph{(N12), change 1 (Step 1, identity \eqref{eq:d-I5}).} On $\dEv(U_1)$ we have $\dAo_1S_{U_1}=I$, so
\[
\dco_2=\sum_{t\in U_1}w_t^1\,x_t^\T\dAo_2\dAo_1x_t .
\]
Off $\dEv(U_1)$ the difference of the two sides has polynomial moments, so the identity holds up to $O_k(m^{-a})$ for
every $a$.

\emph{(N12), change 2 (Steps 2a and 2b).} On $\mathcal G_t$,
\[
\opnorm{\dAo_2\dAo_1-\check S_2^{-1}\check S_1^{-1}}\le\frac{\opnorm{E_t^1}+\opnorm{E_t^2}}{(mh_0)^3}.
\]
The Sherman--Morrison formulas of Step 2b hold on $\mathcal G_t$.

\emph{(N12), change 3 (Step 2c).} The matrix $\dAo_{2,t}\dAo_{1,t}$ is a function of the data without $z_t$ and has
Frobenius norm at most $\sqrt p/(mh_0)^2$ surely. So (T2) applies directly.

\emph{(N12), change 4 (Step 2d).} Apply (N7), last item, twice, with $M=\dAo_{1,t}$ and $M=\dAo_2$.

\emph{(N12), change 5 (Steps 2e to 2g).} The difference
\[
x_t^\T\dAo_2\dAo_1x_t-\frac{\mathsf v^{\circ}}{(1+w_t^1c_t^1)(1+w_t^2c_t^2)}
\]
has polynomial moments, and on $\mathcal G_t$ it is bounded by terms that are $O_k(\sqrt{\log m}\,m^{-3/2})$.
Lemma~\ref{lem:d-rare} gives this order on the whole space. Steps 2f and 2g are unchanged, since
$\mathsf v^{\circ}=O(1/m)$.

\emph{(N12), change 6 (Step 3: $t\in U_1$, $t\notin U_2$).} The same holds on $\dEv(U_1)\cap\dEv(U_1\setminus t)$. Here
$\dAo_2$ does not depend on $z_t$, the matrix $\dAo_2\dAo_{1,t}$ has Frobenius norm at most $\sqrt p/(mh_0)^2$, and
$\tr(\dAo_2\dAo_{1,t})=\mathsf v^{\circ}+O_k(m^{-3/2})$ by (N7) with $M=\dAo_2$.

\emph{(N12), change 7 (Steps 4 to 6).} With $\lambda=0$,
\[
c\,\dco_2=\dV\bigl(\aspect-s\,\Gamma(q_s)+o_P(1)\bigr)+o_P(1),\qquad\dV=m\,\mathsf v^{\circ}.
\]
Surely $0\le\dV\le\aspect_n/h_0^2$. So $\dV\to c^2/(\aspect-s\,\Gamma(q_s))$ in probability and in $L^k$.

\emph{(N12), change 8 (Step 7 and the matrices $A_a$ themselves).} We have $m\tr(A_1A_2)=\dV$ outside a rare event, so it
has the same limit in probability, and so does the two-model trace
$\calA_n=p\tr(A_1A_2)/(\tr A_1\tr A_2)$. Under (U) the convergence is also in $L^k$: $m\tr(A_1A_2)$ and $\calA_n$ have
polynomial moments (Lemma~\ref{lem:d-eig}(b); for $\calA_n$ use $1/\tr A_1\le\tr S_{U_1}/p^2$), and
Lemma~\ref{lem:d-rare} applies with the bounded variable $\dV$ and with
\[
\calA_n\le\frac{p\,\opnorm{A_1}}{\tr A_1}\le\frac{p\,\tr(S_{U_1})}{p^2\,mh_0}\qquad\text{on }\dEv(U_1).
\]
Under (B) the convergence is in probability only.

\paragraph{(N13) Lemmas~\ref{lem:d-crossinf} and~\ref{lem:d-factor}, and the limits.}

\emph{(N13), change 1 (Lemma~\ref{lem:d-crossinf}).} Now $M_{i\leftarrow j}$ is defined with $\dAo_-$ and
$\dco_-:=\dco_{T^-}$. Steps 1 to 6 contain no inverse Hessian and no $\lambda$; they use
$\norm{\nabla R(\betahat^-)}\le M_L\norm{e^-}=O_k(1)$ and (N6). Step 7: given $z_i$ and the data of $T^-$, the variable
$v_i^\T\dAo_-x_j$ is $\Normal(0,\norm{\dAo_-v_i}^2)$ with $\norm{\dAo_-v_i}\le\norm{v_i}/(mh_0)$ surely. Step 8:
Lemma~\ref{lem:d-prox}(c), whose constants do not depend on $c$, and (N6), part (e). The quantity $\Dinf{j} g(z_i)$
itself contains no inverse Hessian. So $\Dinf{j} g(z_i)=M_{i\leftarrow j}+O_k(1/m)$ on the whole space.

\emph{(N13), change 2 (Lemma~\ref{lem:d-factor}).} The matrices $\dAo_1$, $\dAo_2$ and the scalars $\dco_1$, $\dco_2$ are
functions of $\mathcal D$, and the proof uses of $A_1,A_2$ only this and the norm bound. So
\[
\E\bigl[M_{i\leftarrow j}M_{j\leftarrow i}\bigm|\mathcal D\bigr]=a_ia_j\tr(\dAo_1\dAo_2)+\mathrm{rem},
\qquad\abs{\mathrm{rem}}\le16\,Y^2/(mh_0)^2 .
\]

\begin{proof}\textbf{of Theorem~\ref{thm:smooth-unpen}, the limits \eqref{eq:smooth-cross} to \eqref{eq:smooth-ratio}.}
\emph{(N13), change 3.} We follow the proof of Theorem~\ref{thm:smooth}.

\textbf{Step 1.} We have $\E g^2<\infty$ for $m$ large, for the predictors of sizes $m$, $m-1$ and $m-2$, because $e_T$
has moments of any given order for $m$ large by (E4), and $L$ grows at most quadratically.

\textbf{Step 2.} Use Lemma~\ref{lem:d-crossinf} in the form of change 1.

\textbf{Step 3.} With $\dV=m\tr(\dAo_1\dAo_2)$,
\[
m\,\E\bigl[M_{i\leftarrow j}M_{j\leftarrow i}\bigr]=\E\bigl[a_ia_j\,\dV\bigr]+O(1/m).
\]

\textbf{Step 4.} In Steps 4a to 4c we have $\dco_a\to c$, and $c_{\max}$ is that of \eqref{eq:d-3-11e}. In Step 4d,
$\dV\to c^2/(\aspect-s\,\Gamma(q_s))$ by (N12). In Step 4e, $\abs{a_ia_j\dV}\le Y^2\aspect_n/h_0^2$ with $Y=O_k(1)$, so
the expectations converge.

\textbf{Step 5.} Use (N10). This proves \eqref{eq:smooth-cross}, \eqref{eq:smooth-law} and \eqref{eq:smooth-ratio} with $\lambda=0$.
\end{proof}

\begin{proof}\textbf{of Theorem~\ref{thm:smooth-unpen}, uniformity in $K$.}
\emph{(N14).} This replaces Step 6 of the proof of Theorem~\ref{thm:smooth}. We prove \eqref{eq:smooth-uniform} and
\eqref{eq:d-2-6p} with the supremum over the divisors $K$ of $n$ with $\aspect_K\le\aspect_{\max}<1$. Let
$p/n\to\gamma>0$. Then $\aspect_K\ge p/n$, so for $n$ large the values $\aspect_K$ lie in a compact interval
$[k_1,\aspect_{\max}]$ with $k_1=\gamma/2$. Fix $\kappa_0$ in $(\aspect_{\max},1)$ in Lemma~\ref{lem:d-events}. Then $h_0$
and $\varrho_0$ are the same for all $\aspect\in[k_1,\aspect_{\max}]$. Let $(\tau,c)=(\tau(\aspect),c(\aspect))$ be the
solution of \eqref{eq:P1}--\eqref{eq:P2} with $\lambda=0$; it exists by Proposition~\ref{prop:d-one}, applied with
$p=\lfloor\aspect m\rfloor$.

\textbf{Step 1 (upper bound of $c$).} The bounds $\dco_T\le p/(mh_0)$ and $\dco_T\to c$ give
$c\le\aspect/h_0\le\aspect_{\max}/h_0$. (Under (U), \eqref{eq:P1} and $\Psic'\ge c\,c_{\min}/(1+c\,c_{\min})$ give the
explicit bound $c\le\aspect_{\max}/(c_{\min}(1-\aspect_{\max}))$.)

\textbf{Step 2 (lower bound of $c$).} The inequality $\aspect=G(\tau,c)\le cM_1$ gives $c\ge k_1/M_1$.

\textbf{Step 3 (upper bound of $\tau$).} We have $\norm{e_T}\le\varrho_0$ on $\dEv(T)$, $\Prob(\dEv(T))\to1$ and
$\norm{e_T}\to\tau$ in probability. So $\tau\le\varrho_0$. (Under (U) this is, up to constants, the bound
$\tau^2\le M_1^2(1+\sqrt{\aspect_{\max}})^2\,\E\eps^2/(c_{\min}a_0)^2$ that one reads off \eqref{eq:d-3-11c}.)

\textbf{Step 4 (lower bound of $\tau$).} Suppose that $\tau_r\to0$ along solutions. By Steps 1 and 2 a subsequence has
$c_r\to c'>0$, and
\[
Q(0,c')=\lim Q(\tau_r,c_r)=\lim\aspect_r\tau_r^2=0 .
\]
But $Q(0,c')=\E\,\Psi_{c'}(\eps)^2>0$.

\textbf{Step 5.} So the solutions stay in a compact subset of $(0,\infty)^2$. A limit of solutions is a solution, and it
is unique by (N9). Hence $\aspect\mapsto(\tau,c)$ is continuous on $[k_1,\aspect_{\max}]$.

\textbf{Step 6.} Steps 6b and 6c of the proof of Theorem~\ref{thm:smooth} now apply word for word: joint continuity in
$(\aspect,s)$, then the subsequence argument (the limit $\aspect^*$ lies in $[k_1,\aspect_{\max}]$, so \eqref{eq:smooth-ratio}
applies along the subsequence). This gives \eqref{eq:smooth-uniform}, and \eqref{eq:d-2-6p} in the same way.
\end{proof}

\paragraph{(N15) Corollaries.}
Corollaries~\ref{cor:squared}, \ref{cor:bound} and~\ref{cor:monotone}, and part (a) of Corollary~\ref{cor:smooth-loo},
use only the equations and Theorem~\ref{thm:smooth} or~\ref{thm:smooth-unpen}. So they hold in all three cases (P), (U)
and (B). In Corollary~\ref{cor:bound} the bound $c\le\aspect/(c_{\min}(1-\aspect))$ needs (U); under (B) the number $c$ is
finite, but we give no explicit bound.

Part (b) of Corollary~\ref{cor:smooth-loo} uses more. In its proof, $\betahat=\betahat_{1..n}$ with $\abs{T}=m+1$, which
is an index set. Its Steps 1 and 2 use (N6). In Step 3, the variable
$\nabla R(\betahat^-)^\T\dAo_{T\setminus i}x_i$ has conditional standard deviation
$\norm{\dAo_{T\setminus i}\nabla R(\betahat^-)}\le M_L\norm{e^-}/(mh_0)$. Step 5 is void, because the penalty constant
does not appear when $\lambda=0$. Steps 4 and 6 are unchanged.

For the first order in Corollary~\ref{cor:smallkappa} under (B), Step 1 of its proof needs that $c/\aspect$ is bounded as
$\aspect\to0$. For each $\aspect$, the bounds $\dco_T\le p/(mh_0)$ and $\dco_T\to c$ give $c\le\aspect/h_0$, and $h_0$
depends on $\kappa_0$ only. So $h_0$ is the same for all $\aspect\le\aspect_{\max}$. The other steps use only
$\psi'\le M_1$, continuity, and $\E\psi'(\eps)>0$.

\begin{remark}[Accuracy at finite $n$]\label{rem:d-accuracy}
The theorems give no rate. \OAtwosec{app:exp-nonsmooth} compares the cross term, computed with exact refits, with its limit
under (P) and (U). We add two details. In both settings the evaluation loss is the squared loss and $K=5$. The noise is
standard Gaussian, except in the last comparison of (ii). Standard errors are in parentheses.

(i) \emph{The largest deviation.} It occurs close to interpolation: pseudo-Huber training loss with $\eta=1$,
$\lambda=0.001$, $\sigen^2=1$ and $\aspect=1$. The limit of the cross term is $144.2$. The simulated values are $166.8$
($5.9$) at $n=200$, $145.5$ ($4.9$) at $n=400$ and $154.1$ ($8.3$) at $n=800$. The excess is $16$ percent at $n=200$, and it is
within $1.2$ standard errors at the two larger sizes.

(ii) \emph{A bounded score without penalty.} Case (B) was checked separately, with the log-cosh loss, $\lambda=0$ and
$\aspect=0.5$. The limit is $8.50$. The simulated values are $8.81$ ($0.06$) at $n=100$, $8.71$ ($0.07$) at $n=200$ and
$8.57$ ($0.14$) at $n=400$. So the simulated value is $3.7$ percent too large at $n=100$ and $2.5$ percent at $n=200$, both
beyond the simulation error. At $n=400$ no deviation can be detected at the precision of the simulation. With Laplace noise of
variance one, in the same setting, the limit is $7.042$ and the simulated value at $n=200$ is $7.214$ ($0.076$). This is $2.4$
percent too large, or $2.3$ standard errors.
\end{remark}

\subsection{Proofs of the corollaries}\label{app:d-corollaries}

The assumptions are those of Theorem~\ref{thm:smooth} (case (P)) or of Theorem~\ref{thm:smooth-unpen} (cases (U) and
(B)). Recall that $W=\eps+\tau Z$.

\begin{proof}\textbf{of Corollary~\ref{cor:squared}.}
Here $L(u)=u^2$, $\E\eps=0$, $\sigma^2=\E\eps^2$ and $c_4(\eps)=\E\eps^4-3\sigma^4$. Write
$G=\aspect-\lambda c=\E\,\Psic'(W)$.

\textbf{Part (a).} We have
\[
\aL(q)=2\,\E\bigl[(\eps+G_1)\,\Psic(\eps+G_2)\bigr]=2\,\E[\eps\,\Psic(W)]+2\,\E\bigl[G_1\Psic(\eps+G_2)\bigr].
\]
By (T5) the last expectation is $\Cov(G_1,G_2)\,\E[\Psic'(W)]=qG$. Next,
$V_L=\E W^4-(\E W^2)^2$ with $\E W^2=\sigma^2+\tau^2$ and $\E W^4=\E\eps^4+6\sigma^2\tau^2+3\tau^4$. So
\[
V_L=\E\eps^4-\sigma^4+4\sigma^2\tau^2+2\tau^4=2(\sigma^2+\tau^2)^2+c_4(\eps).
\]
Insert these two expressions in the definition of $\infl_{\infty}$.

\textbf{Part (b).} For Gaussian $\eps$, (T5) in the variable $\eps$ gives
$\E[\eps\,\Psic(\eps+\tau Z)]=\sigma^2\,\E[\Psic'(W)]=\sigma^2G$, and $c_4(\eps)=0$. So
$\aL(q_s)=2G(\sigma^2+q_s)$ and
\[
\infl_{\infty}=1+\frac{4G^2(\sigma^2+q_s)^2}{(\aspect-s\,\Gamma(q_s))\,2(\sigma^2+\tau^2)^2}.
\]
With $c_{12}=(\sigma^2+q_s)/(\sigma^2+\tau^2)$, the correlation of the residuals of two fold models at a fresh point,
this is $\infl_{\infty}=1+2G^2c_{12}^2/(\aspect-s\,\Gamma(q_s))$. Without penalty $G=\aspect$.

\textbf{Part (c) (least squares).} Here $\ltr(u)=u^2/2$. Then $\prox_c(u)=u/(1+c)$ and $\Psic(u)=\nu u$ with
$\nu=c/(1+c)$. Hence $G=\nu$, $\Gamma=\nu^2$, $Q=\nu^2(\sigma^2+\tau^2)$, $P(q)=\nu^2(\sigma^2+q)$, and
$\E[\eps\,\Psic(W)]=\nu\sigma^2$ for every centred noise.

\emph{Step 1.} By \eqref{eq:P1}, $\nu+\lambda c=\aspect$. Define $\mu$ by $\nu=\aspect/(1+\mu)$. Then
\[
c=\frac{\aspect}{1+\mu-\aspect},\qquad\lambda c=\frac{\aspect\mu}{1+\mu},\qquad
\lambda=\mu\Bigl(1-\frac{\aspect}{1+\mu}\Bigr).
\]
The last equation is the fixed point of ridge for $\Sigma=I$. If $\lambda=0$, then $\nu=\aspect$ and $\mu=0$, its only
non-negative root since $\aspect<1$. If $\lambda>0$, then $\nu<\aspect$ and $\mu>0$, its only positive root. Put $\delta=\nu^2/\aspect=\aspect/(1+\mu)^2$ and
$B=\mu^2\sigen^2/(1+\mu)^2$.

\emph{Step 2.} Equation \eqref{eq:P2} divided by $\aspect$ reads $\delta(\sigma^2+\tau^2)+B=\tau^2$, that is,
$\sigma^2+\tau^2=(\sigma^2+B)/(1-\delta)$.

\emph{Step 3.} Equation \eqref{eq:P3} divided by $\aspect$ reads $q=s\,\delta(\sigma^2+q)+B$, that is,
$\sigma^2+q_s=(\sigma^2+B)/(1-s\delta)$.

\emph{Step 4.} We have $\aL(q_s)=2\nu(\sigma^2+B)/(1-s\delta)$ and $\aspect-s\,\Gamma=\aspect(1-s\delta)$. So
\[
\frac{\aL(q_s)^2}{\aspect-s\,\Gamma}=\frac{4\delta(\sigma^2+B)^2}{(1-s\delta)^3}.
\]
By \eqref{eq:smooth-cross} this is the limit of $m\,\E[\Dinf{j} g(z_i)\,\Dinf{i} g(z_j)]$.

\emph{Step 5.} We have $V_L=2(\sigma^2+B)^2/(1-\delta)^2+c_4(\eps)$. Dividing gives
\[
\infl_{\infty}=1+\frac{4\delta(1-\delta)^2}{(2+k_r)(1-s\delta)^3},\qquad k_r=\frac{c_4(\eps)(1-\delta)^2}{(\sigma^2+B)^2}.
\]
Here $R=(\sigma^2+B)/(1-\delta)=\sigma^2+\tau^2$ by Step 2, so
$k_r=c_4(\eps)/R^2$. Also $\Gamma=\nu^2=\aspect\delta$, so $\calA(s)=1/(1-s\delta)$. For Gaussian noise $k_r=0$, and $\infl_{\infty}=1+2\delta(1-\delta)^2/(1-s\delta)^3$.
\end{proof}

\begin{remark}
For $\Sigma=I$ and a Gaussian design, part (c) agrees with the ridge law (Theorem~\ref{thm:ridge}); there the design
kurtosis term vanishes. The ridge law is proved for any covariance and non-Gaussian entries, with a rate. The present
proof is a different route, without resolvent calculus, and it gives no rate.
\end{remark}

\begin{remark}
The shape of the noise can matter a lot for a robust loss. Take the pseudo-Huber loss with $\eta=0.5$, and $\lambda=0.1$,
$\sigen^2=\sigma^2=1$, $\aspect=0.25$ and $K=5$, with the squared evaluation loss. The law gives $1.10$ for Laplace noise and $1.89$
for symmetric two-point noise. The formula \eqref{eq:smooth-gauss}, which holds for Gaussian noise only, would give $1.33$ and $1.24$.
\end{remark}

\begin{proof}\textbf{of Corollary~\ref{cor:bound}.}
\textbf{Step 1.} The variables $W_1$ and $W_2$ have the law of $W$. So the Cauchy--Schwarz inequality gives
$\aL(q)^2\le\E[L'(W)^2]\,Q(\tau,c)$.

\textbf{Step 2.} By \eqref{eq:P2}, $Q\le\aspect\tau^2$.

\textbf{Step 3.} By Proposition~\ref{prop:d-limit}(c), $\aspect-s\,\Gamma(q_s)\ge\aspect/(1+cM_1)$.

\textbf{Step 4.} Divide by $V_L$. This gives $\infl_{\infty}(\aspect,s)-1\le(1+cM_1)\,\tau^2\,\E[L'(W)^2]/V_L$.

\textbf{Step 5.} For the squared loss and centred noise, $\E L'(W)^2=4(\sigma^2+\tau^2)$. Also
$c_4(\eps)\ge-2\sigma^4$, because $\E\eps^4\ge\sigma^4$. So
\[
V_L\ge2(\sigma^2+\tau^2)^2-2\sigma^4=2\tau^2(2\sigma^2+\tau^2)\ge2\tau^2(\sigma^2+\tau^2).
\]
Hence the bound of Step 4 is at most $2(1+cM_1)$.

\textbf{Step 6.} The inequality $\infl_{\infty}(\aspect,s)\le\infl_{\infty}(\aspect,1)$ is Corollary~\ref{cor:monotone}(a) for the squared
loss.

\textbf{Step 7 (bounds on $c$).} Under (P), \eqref{eq:P1} and $G\ge0$ give $c\le\aspect/\lambda$. Under (U),
$\Psic'\ge c\,c_{\min}/(1+c\,c_{\min})$ and \eqref{eq:P1} give $c\,c_{\min}/(1+c\,c_{\min})\le\aspect$, that is,
$c\le\aspect/(c_{\min}(1-\aspect))$.

\end{proof}

\begin{remark}
For the squared evaluation loss and centred Gaussian noise the sharp bound is the leave-one-out value
$\infl_{\infty}(\aspect,1)=1+2(\aspect-\lambda c)^2/(\aspect-\Gamma_1)$. Indeed, at $s=1$ we have $q_1=\tau^2$ and
$c_{12}=1$, and the value follows from Corollary~\ref{cor:squared}(b). For least squares without penalty,
$\aspect-\lambda c=\aspect$ and $\Gamma_1=\aspect^2$, so the bound is $(1+\aspect)/(1-\aspect)$.
\end{remark}

\begin{proof}\textbf{of Corollary~\ref{cor:smooth-loo}.}
\textbf{Part (a).} For $K=n$ we have $F_k=\{i\}$, $F_l=\{j\}$, $U_1=U_2$ is the complement of $\{i,j\}$, $m=n-1$ and
$s_n=(n-2)/(n-1)\to1$. Theorem~\ref{thm:smooth} or~\ref{thm:smooth-unpen} applies with $s=1$. By
Proposition~\ref{prop:d-limit}(b), $q_1=\tau^2$, so $(W_1,W_2)=(W,W)$. Hence
$\aL(\tau^2)=\E[L'(W)\,\Psic(W)]$ and $\Gamma(\tau^2)=\E[\Psic'(W)^2]$. The case of the squared evaluation loss and centred
Gaussian noise is Corollary~\ref{cor:squared}(b) with $c_{12}=1$. For least squares with ridge,
$(\aspect-\lambda c)^2=\Gamma_1=\aspect\delta$ (proof of Corollary~\ref{cor:squared}(c)), so this value is
$1+2\delta/(1-\delta)=(1+\delta)/(1-\delta)$.

\textbf{Part (b).} \emph{Step 1.} Let $T=\{1,\dots,n\}$ and $\betahat=\betahat_T$, with penalty constant $m=n-1$. This set
has $m+1$ points and is an index set, so Lemmas~\ref{lem:d-apriori} and~\ref{lem:d-loo} hold for it. The steps below are
written for case (P); see (N15) for $\lambda=0$. For each $i$, the leave-one-out model is
$\betahat^-=\betahat_{T\setminus i}$, and $\Delta_i=\betahat-\betahat^-$.

\emph{Step 2.} We have
\[
R(\betahat)-R(\betahat^-)=\nabla R(\betahat^-)^\T\Delta_i+\xi,\qquad\abs{\xi}\le M_L\norm{\Delta_i}^2/2=O_k(1/m),
\]
by Lemma~\ref{lem:d-loo}(b).

\emph{Step 3.} Next,
\[
\nabla R(\betahat^-)^\T\Delta_i=\psi^*_i\,\nabla R(\betahat^-)^\T A^-x_i
+\nabla R(\betahat^-)^\T(\Delta_i-\widetilde\Delta_i).
\]
The second term is $O_k(1/m)$ by Lemma~\ref{lem:d-loo}(b) and $\norm{\nabla R(\betahat^-)}\le M_L\norm{e^-}$. In the
first term, $x_i$ is independent of $(\betahat^-,A^-)$. So by (T1) the variable $\nabla R(\betahat^-)^\T A^-x_i$ has
conditional standard deviation $\norm{A^-\nabla R(\betahat^-)}\le M_L\norm{e^-}/(m\lambda)=O_k(1/m)$.

\emph{Step 4.} So $R(\betahat)-R(\betahat_{T\setminus i})=O_k(1/m)$ uniformly in $i$. Therefore
\[
\ErrXY-\Errfold=\frac1n\sum_i\bigl[R(\betahat)-R(\betahat_{T\setminus i})\bigr]=O_k(1/n).
\]

\emph{Step 5.} Suppose that the model on all the data uses the penalty constant $n$ instead of $n-1$. By strong convexity
\eqref{eq:d-3-1}, its estimate moves by at most $\lambda\norm{\betahat}/(m\lambda)=O_k(1/m)$, since the gradient of one
objective at the minimiser of the other is $\lambda\betahat$. Call this displacement $\Delta'$. The risk moves by
\[
\abs{R(\betahat+\Delta')-R(\betahat)}\le\norm{\nabla R(\betahat)}\,\norm{\Delta'}+M_L\norm{\Delta'}^2/2=O_k(1/m),
\]
because $\norm{\nabla R(\betahat)}\le M_L\norm{\betahat-\betastar}=O_k(1)$.

\emph{Step 6.} Finally,
\begin{align*}
n\,\E(\CV-\ErrXY)^2={}&n\,\E(\CV-\Errfold)^2+2n\,\E\bigl[(\CV-\Errfold)(\Errfold-\ErrXY)\bigr]\\
&+n\,\E(\Errfold-\ErrXY)^2 .
\end{align*}
The last two terms are $O(n\cdot n^{-1/2}\cdot n^{-1})$ and $O(n\cdot n^{-2})$.
\end{proof}

\begin{proof}\textbf{of Corollary~\ref{cor:smallkappa}.}
We prove a more general statement, which allows a ridge penalty, any noise law and any evaluation loss of
Assumption~\ref{ass:smooth}. The corollary is the special case of Step~10.

\emph{Hypotheses.} Let Assumption~\ref{ass:smooth} hold with case (P), (U) or (B). Fix the law of $\eps$, the losses $\ltr$
and $L$, the penalty $\lambda$ and the signal energy $\sigen^2$. Let $\tau_0\ge0$ be the unique solution of
\[
\tau_0=\frac{\lambda\sigen}{\lambda+\E\psi'(\eps+\tau_0 Z)} ,
\]
so $\tau_0=0$ if $\lambda\sigen=0$ (Steps~4 and~5 show that there is exactly one solution). Put $W_0=\eps+\tau_0 Z$ and assume that
$\Var L(W_0)>0$.

\emph{Claim.} As $\aspect\to0$, uniformly in $s\in[0,1]$,
\begin{equation}\label{eq:d-smallkappa}
\infl_{\infty}(\aspect,s)=1+\aspect\,\Theta+o(\aspect),\qquad
\Theta=\frac{\bigl(\E[L'(W_0)\,\psi(W_0)]\bigr)^2}{(\lambda+\E\psi'(W_0))^2\,\Var L(W_0)} .
\end{equation}
This is a statement on the limit function: first $n\to\infty$ with $\aspect$ fixed, then $\aspect\to0$. In the proof
everything except $\aspect$ is fixed, and $(\tau,c)=(\tau(\aspect),c(\aspect))$.

\textbf{Step 1.} We show that $c\to0$ and that $c/\aspect$ stays bounded. Under (P), $c\le\aspect/\lambda$. Under (U),
$c\le\aspect/(c_{\min}(1-\aspect))$ (Step 7 of the proof of Corollary~\ref{cor:bound}). Under (B), $c\le\aspect/h_0$ (see
(N15)).

\textbf{Step 2.} The number $\tau$ is bounded. Indeed, $Q\le\bar\nu_c^2\,\E W^2\le c^2M_1^2(\E\eps^2+\tau^2)$, and
\eqref{eq:P2} gives
\[
\tau^2\le\frac{c^2M_1^2}{\aspect}\,(\E\eps^2+\tau^2)+\Bigl(\frac{\lambda c}{\aspect}\Bigr)^2\sigen^2,
\]
with $c^2/\aspect\to0$ and $\lambda c/\aspect\le1$.

\textbf{Step 3.} So $Q/\aspect\to0$, and by \eqref{eq:P2} $\tau^2-(\lambda c/\aspect)^2\sigen^2\to0$.

\textbf{Step 4.} Equation \eqref{eq:P1} divided by $c$ reads
\[
\frac{\aspect}{c}=\lambda+\E\Bigl[\frac{\psi'(\prox_c(W))}{1+c\,\psi'(\prox_c(W))}\Bigr].
\]
Along a subsequence with $\tau\to\tau_\infty$, the right side tends to $\lambda+\E\psi'(\eps+\tau_\infty Z)$ (dominated
convergence and $\prox_c(u)\to u$). This limit is positive under (P), (U) or (B). With Step 3,
\[
\tau_\infty=\frac{\lambda\sigen}{\lambda+\E\psi'(\eps+\tau_\infty Z)}.
\]

\textbf{Step 5.} This equation has one solution. Indeed, any solution $t$ gives a vector
$e=-(t/\sigen)\betastar$ (with $e=0$ if $\sigen=0$ or $\lambda=0$; here $\norm{\betastar}=\sigen$) with
\[
e\,\E\psi'(\eps-x^\T e)+\lambda(\betastar+e)=0 .
\]
By (T5) this is the first-order condition of the strictly convex population problem
$\min_e\E\ltr(\eps-x^\T e)+(\lambda/2)\norm{\betastar+e}^2$. (When $\lambda=0$ the equation for $t$ gives $t=0$
directly.) So $\tau\to\tau_0$ and $\aspect/c\to\lambda+\E\psi'(W_0)$.

\textbf{Step 6.} We have $q_s\to\tau_0^2$ uniformly in $s$, because \eqref{eq:P3} gives
$\abs{q_s-(\lambda c/\aspect)^2\sigen^2}\le Q/\aspect\to0$.

\textbf{Step 7.} Hence $(W_1,W_2)\to(W_0,W_0)$ in $L^2$ uniformly in $s$, and
\[
\frac{\aL(q_s)}{c}=\E\bigl[L'(W_1)\,\psi(\prox_c(W_2))\bigr]\to\E\bigl[L'(W_0)\,\psi(W_0)\bigr].
\]

\textbf{Step 8.} We have $\Gamma(q_s)\le\Gamma_1\le\bar\nu_c^2\le c^2M_1^2$, so $s\,\Gamma/\aspect\to0$. Also
$V_L\to\Var L(W_0)>0$.

\textbf{Step 9.} Therefore, uniformly in $s$,
\[
\infl_{\infty}-1=\Bigl(\frac c\aspect\Bigr)^2\aspect\,\frac{(\aL/c)^2}{(1-s\,\Gamma/\aspect)\,V_L}
=\aspect\,\bigl(\Theta+o(1)\bigr).
\]
This is \eqref{eq:d-smallkappa}.

\textbf{Step 10 (the corollary).} Take now $\lambda=0$, the squared evaluation loss and centred Gaussian noise. Then $\tau_0=0$ and
$W_0=\eps$, so $L'(W_0)=2\eps$ and $\Var L(W_0)=2\sigma^4>0$. By (T5),
$\E[\eps\,\psi(\eps)]=\sigma^2\,\E\psi'(\eps)$. Hence $\Theta=2$, whatever the training loss.
\end{proof}

\begin{remark}
With a penalty the constant depends on the training loss. For instance, take $\lambda>0$, $\sigen=0$, the squared evaluation loss and
centred Gaussian noise. Then again $\tau_0=0$ and $W_0=\eps$, and the computation of Step~10 gives
$\Theta=2\{\E\psi'(\eps)/(\lambda+\E\psi'(\eps))\}^2<2$.
\end{remark}

\paragraph{The second-order expansion of Corollary~\ref{cor:smallkappa} (derived).}
This is a derivation, not a proof. Take $\lambda=0$, centred Gaussian noise and the squared evaluation loss. Then exactly
\[
\infl_{\infty}-1=\frac{2\aspect\,c_{12}^2}{1-s\,\Gamma/\aspect}.
\]
To first order,
\[
\tau^2=\aspect\,\frac{\E[\psi(\eps)^2]}{(\E\psi'(\eps))^2},\qquad 1-\frac{q_s}{\tau^2}=1-s+O(\aspect).
\]
Here the H\'ajek share $P(0)/Q(\tau,c)$ tends to $1$. So
\[
c_{12}=1-(1-s)\,\frac{\tau^2}{\sigma^2}+O(\aspect^2),\qquad
\frac{\Gamma}{\aspect}=\aspect\,\frac{\E[\psi'(\eps)^2]}{(\E\psi'(\eps))^2}+O(\aspect^2).
\]
Expanding gives
\[
\infl_{\infty}=1+2\aspect+2\aspect^2\bigl[s\,R_1-2(1-s)\,R_2\bigr]+O(\aspect^3),
\]
where
\[
R_1=\frac{\E[\psi'(\eps)^2]}{(\E\psi'(\eps))^2},\qquad R_2=\frac{\E[\psi(\eps)^2]}{\sigma^2\,(\E\psi'(\eps))^2}.
\]
The error terms have not been bounded. The formula has been checked numerically.

\begin{proof}\textbf{of Corollary~\ref{cor:monotone}.}
\textbf{Part (a).} \emph{Step 1.} By Proposition~\ref{prop:d-limit}(b), $q_s$ is non-decreasing in $s$ and lies in
$[0,\tau^2]$.

\emph{Step 2.} By (T6), $\aL$ is differentiable on $(-\tau^2,\tau^2)$ and continuous on $[0,\tau^2]$, with
\[
\aL'(q)=\E\bigl[L''(W_1)\,\Psic'(W_2)\bigr]\ge0
\]
when $L$ is convex ($L'$ is Lipschitz and non-decreasing, so $L''\ge0$ almost everywhere). With $\aL(0)\ge0$, the number
$\aL(q_s)$ is non-negative and non-decreasing in $s$, and so is $\aL(q_s)^2$.

\emph{Step 3.} The product $s\,\Gamma(q_s)$ is non-decreasing in $s$, because $\Gamma$ is non-negative and non-decreasing
on $[0,\tau^2]$. So $1/(\aspect-s\,\Gamma(q_s))$ is non-decreasing. The number $V_L$ does not depend on $s$. So
$\infl_{\infty}(\aspect,s)$ is non-decreasing.

\emph{Step 4, case (i): squared loss and $\E\eps=0$.} Here $\aL(0)=2\,\E[\eps\,\Psic(\eps+\tau Z)]$. For each fixed value
$z$ of $Z$ the inner expectation is $\Cov(\eps,\Psic(\eps+\tau z))$. It is the covariance of two non-decreasing functions
of $\eps$, which is non-negative (Chebyshev's association inequality).

\emph{Step 4, case (ii): $\ltr$ and $L$ even.} At $q=0$ the variables $G_1$ and $G_2$ are independent. So
$\aL(0)=\E_\eps[l_0(\eps)\,\psi_0(\eps)]$ with
\[
l_0(a)=\E L'(a+\tau Z),\qquad\psi_0(a)=\E\,\Psic(a+\tau Z).
\]
Both functions are odd and non-decreasing. So $l_0(a)$ and $\psi_0(a)$ have the sign of $a$, or vanish, and
$l_0(a)\,\psi_0(a)\ge0$ for every $a$. No symmetry of $\eps$ is needed.

\textbf{Part (b).} For least squares without penalty and centred Gaussian noise,
\[
\infl_{\infty}=1+\frac{2\aspect(1-\aspect)^2}{(1-s\aspect)^3},\qquad\aspect=\gamma\,\frac{K}{K-1},\quad s=\frac{K-2}{K-1},\quad
\gamma=p/n=0.2 .
\]
For $K=5$: $\aspect=0.25$, $s=0.75$ and $\infl_{\infty}=1.5244$. For $K=10$: $\aspect=0.2222$, $s=0.8889$ and
$\infl_{\infty}=1.5203$. For $K=n$: $\infl_{\infty}=(1+0.2)/(1-0.2)=1.5$. The other values in the statement come from the
same formula; for instance $K=2$ gives $\aspect=0.4$, $s=0$ and $1.288$. So the map first increases and then decreases.
\end{proof}

\subsection{General covariance}\label{app:d-gencov}

Here $x_t=\Sigma^{1/2}\zeta_t$, where $\zeta_t\sim\Normal(0,I_p)$ and $\Sigma$ is positive definite.

\begin{proof}\textbf{of Proposition~\ref{prop:gencov}.}
\textbf{Step 1.} For $\lambda=0$ we have $\mathsf F_T(b)=\sum_t\ltr(y_t-\zeta_t^\T\Sigma^{1/2}b)$. Put
$\vartheta=\Sigma^{1/2}b$ and $\vartheta_\star=\Sigma^{1/2}\betastar$. Then
\[
\mathsf F_T(b)=\sum_t\ltr\bigl(\eps_t-\zeta_t^\T(\vartheta-\vartheta_\star)\bigr).
\]
This is the objective of the isotropic model with design $\zeta_t$ and signal $\vartheta_\star$. So
$\Sigma^{1/2}\betahat_T$ is the isotropic estimate. Every residual $y_t-x_t^\T\betahat_T$ is the same in both models, and
so is the risk $R(\betahat_T)$, which depends on the law of the residual of a fresh point. Therefore $\CV$, $\Errfold$ and
all the $g(z_i;T)$ coincide, sample by sample.

\textbf{Step 2.} It remains to remove the signal, because $\norm{\Sigma^{1/2}\betastar}$ need not be bounded or
convergent. Put $u=\vartheta-\vartheta_\star$. Then $\mathsf F_T=\sum_t\ltr(\eps_t-\zeta_t^\T u)$, which contains neither
$\Sigma$ nor $\betastar$. So its minimiser $u_T=\Sigma^{1/2}(\betahat_T-\betastar)$, the residuals
$\eps_t-\zeta_t^\T u_T$, the risks and all the $g(z_i;T)$ are, sample by sample, those of the isotropic model with signal
$0$. So their joint law is the one that the proposition states. That model satisfies (A5) with $\sigen=0$. Hence Theorem~\ref{thm:smooth-unpen} holds without (A5), with the same limits,
for every positive definite $\Sigma=\Sigma_n$ and every $\betastar=\beta_{\star,n}$.
\end{proof}

\paragraph{With a ridge penalty: derivation of \eqref{eq:smooth-gencov}.}
This paragraph supports Remark~\ref{rem:smooth-ridge-general}. It is a derivation, not a proof. The penalty is $(m\lambda/2)\norm{b}^2$. For $q=1,2$ let
$\mathrm{df}_q(\mu)=\tr\Sigma^q(\Sigma+\mu)^{-q}$, that is, $\dfone$ and $\dftwo$; let
$\delta=\dftwo(\mu)/m$; and let $B(\mu)=\mu^2\betastar^\T\Sigma(\Sigma+\mu)^{-2}\betastar$. The claim concerns the limits
$\tau^2=\lim e^\T\Sigma e$, $c=\lim\tr(\Sigma S^{-1})$ and $\mu$, the overlap $q=\lim e_k^\T\Sigma e_l$, and the
cross-influences.

As in the proof above, let $u=\Sigma^{1/2}(b-\betastar)$ and $\vartheta_\star=\Sigma^{1/2}\betastar$. In the variable $u$
the penalty is $(m\lambda/2)(u+\vartheta_\star)^\T\Sigma^{-1}(u+\vartheta_\star)$. So this is an isotropic design with a generalised ridge penalty. Three
places of the proof change.

\emph{Step 1 (the trace identity).} Let $\widetilde S=\sum_tw_t\zeta_t\zeta_t^\T+m\lambda\Sigma^{-1}$, so that
$c=\tr\widetilde S^{-1}=\tr(\Sigma S^{-1})$. The identity
\[
p=\sum_tw_t\,\zeta_t^\T\widetilde S^{-1}\zeta_t+m\lambda\tr\bigl(\widetilde S^{-1}\Sigma^{-1}\bigr)
\]
gives $\aspect=G+\lambda\tr(S^{-1})$: a second trace appears. It is closed by the deterministic equivalent
\[
\widetilde S^{-1}\approx\bar A:=(m\mathfrak g I+m\lambda\Sigma^{-1})^{-1},\qquad\mathfrak g=G/c
\]
(the weights $w_t/(1+w_tc)$ average to $\mathfrak g$). With $\mu=\lambda/\mathfrak g$ this gives
$\tr(\Sigma S^{-1})=\dfone(\mu)/(m\mathfrak g)$ and $\lambda\tr(S^{-1})=(p-\dfone(\mu))/m$. Hence
\[
G(\tau,c)=\dfone(\mu)/m,\qquad\mu\,G(\tau,c)=\lambda c .
\]
This equivalent has not been proved for weights that depend on the data; for least squares it is the classical one.

\emph{Step 2 (the error).} Let $\omega_a$ be the eigenvalues of $\Sigma$, and let $u_a$ and $\vartheta_{\star,a}$ be the
coordinates of $u$ and $\vartheta_\star$ in its eigenbasis. The number $u_a$, taken at the fit, is the error in coordinate
$a$. To leading order, the first-order condition of this coordinate reads
\[
u_a\,(\mathfrak g+\lambda_a)=-\lambda_a\vartheta_{\star,a}+\mathsf N_a/\sqrt m,\qquad\lambda_a=\lambda/\omega_a ,
\]
where $\mathsf N_a$ is centred with variance $\E\psi(r)^2=Q/c^2$. This is the leave-one-predictor-out representation,
the approach of \citet{elkaroui2018impact}. Summing the squares gives
\[
\tau^2=B(\mu)+\frac{Q}{c^2}\,\frac{\dftwo(\mu)}{m\,\mathfrak g^2}=B(\mu)+\frac{Q(\tau,c)\,\delta}{G(\tau,c)^2}.
\]
For two fits the noises $\mathsf N_a$ of the two models have covariance $s\,P/c^2$, so that
\[
q=B(\mu)+s\,P(q)\,\delta/G^2 .
\]

\emph{Step 3 (the two-model trace).} Use the identity \eqref{eq:d-I5} with a test matrix $\Xi$, and Step 2 of the proof of
Proposition~\ref{prop:d-trace} with the extra factor
$\zeta_t^\T\Xi\widetilde S_2^{-1}\zeta_t\approx\tr(\Xi\widetilde S_2^{-1})$. Put $\widetilde A_a=\widetilde S_a^{-1}$ and
$\mathfrak h=\Gamma/c^2$. For deterministic $\Xi$ and $\Upsilon$,
\[
\tr\bigl(\Xi\widetilde A_2\Upsilon\widetilde A_1\bar A^{-1}\bigr)
=\tr\bigl(\Xi\widetilde A_2\Upsilon\bigr)
+m\,s\,\mathfrak h\,\tr\bigl(\Xi\widetilde A_2\bigr)\tr\bigl(\widetilde A_2\Upsilon\widetilde A_1\bigr).
\]
Replace $\Xi$ by $\bar A\,\Xi$ and single resolvents by $\bar A$, then take $\Xi=I$. This gives
\[
\tr\bigl(\widetilde A_2\Upsilon\widetilde A_1\bigr)
=\frac{\tr(\bar A^2\Upsilon)}{1-m\,s\,\mathfrak h\,\tr\bar A^2},
\qquad m\tr\bar A^2=\delta/\mathfrak g^2 .
\]
With $\Upsilon=I$,
\[
m\tr(\Sigma A_1\Sigma A_2)\to\frac{\delta c^2/G^2}{1-s\,\Gamma\delta/G^2}.
\]

\emph{Step 4 (the factorisation).} The argument of Lemma~\ref{lem:d-factor} gives $\Omega_i=a_i\Sigma$ plus a matrix of
rank two, so the trace is $\tr(A_1\Sigma A_2\Sigma)$, and
\[
m\,\E\bigl[\Dinf{j} g(z_i)\,\Dinf{i} g(z_j)\bigr]\to\Bigl(\frac{\aL}{c}\Bigr)^2\frac{\delta c^2/G^2}{1-s\,\Gamma\delta/G^2}
=\frac{\aL(q_s)^2}{\aspect_\Sigma-s\,\Gamma(q_s)},
\]
where
\[
\aspect_\Sigma=\frac{G^2}{\delta}=\frac{\dfone(\mu)^2}{m\,\dftwo(\mu)}.
\]
This is \eqref{eq:smooth-gencov}. So with a general covariance the law keeps its form, with $\aspect$ replaced by the effective ratio $\aspect_\Sigma$ in the
denominator.

\emph{Consistency checks.} For $\Sigma=I$ we have $\dfone=p/(1+\mu)$, $\dftwo=p/(1+\mu)^2$, $G(1+\mu)=\aspect$ and
$G^2/\delta=\aspect$, which is Theorem~\ref{thm:smooth}. As $\lambda\to0$ we have $\mu\to0$, $\dfone=\dftwo=p$ and
$G^2/\delta=\aspect$, in agreement with Proposition~\ref{prop:gencov}.

\begin{remark}
For least squares, $G=\nu$, $\Gamma=\nu^2$ and $\aL=2\nu(\sigma^2+q)$, and the limit is
\[
\frac{4(\sigma^2+q_s)^2\,\delta}{1-s\delta}=\frac{4(\sigma^2+B(\mu))^2\,\delta}{(1-s\delta)^3}.
\]
This is the ridge law (Theorem~\ref{thm:ridge}) for a general $\Sigma$, which is proved there.
\end{remark}

\emph{What is not proved.} The derivation lacks the deterministic equivalents of Steps 1 and 3 for weights that depend on
the data, with test matrices, and the coordinate representation of Step 2.

\emph{Numerical check.} In an independent simulation with exact refits (pseudo-Huber loss with scale $0.5$,
$\lambda=0.1$, $\sigen^2=1$, eigenvalues of $\Sigma$ equal to $0.2$ and $1.8$, Laplace noise, $p/m=0.5$, $K=5$), the
cross term was $1.1670$ (standard error $0.0058$) at $n=200$ and $1.1576$ (standard error $0.0069$) at $n=400$, against
$1.1449$ from the formula. With the plain ratio $\aspect$ in the place of $\aspect_\Sigma$ the formula would give $0.9666$,
which is rejected by $27$ standard errors.
}{}

\section{Proofs for Section~\ref{sec:critical}}\label{app:critical}

This appendix has two parts. Section~\ref{app:e-approach} studies the limit formulas of the smooth-loss theory. It proves the
criterion for critical losses (Theorem~\ref{thm:criterion}). It also states and proves the approach to criticality inside the class of
smooth losses (Theorem~\ref{thm:e-approach}) and its consequences for estimators (Corollary~\ref{cor:e-approach}). Section~\ref{app:e-smoothing} treats the estimators with a
non-smooth loss at a fixed number of folds. It proves the exchange inequality (Lemma~\ref{lem:exchange}), the law with a ridge
penalty (Theorem~\ref{thm:nonsmooth-ridge}), the case of a small ridge penalty (Theorem~\ref{thm:lad-ridge}), and the law
without penalty (Theorem~\ref{thm:lad}) with its growth in the number of folds (Corollary~\ref{cor:lad-growth}). It also contains
the moment bound for least absolute deviations (Lemma~\ref{lem:e-lad-moments}), which the two-fold law uses. The results
without penalty take one external theorem as given, the convex Gaussian min-max theorem, stated as Theorem~\ref{thm:e-cgmt}.

\IfFileExists{sections/app_e1_critical.tex}{\providecommand{\eFg}{\mathfrak{g}}
\providecommand{\eSc}{\mathfrak{B}}

\subsection{The criterion and the approach to criticality}\label{app:e-approach}

This subsection proves Theorem~\ref{thm:criterion}. It also states and proves two results on smooth losses that come close to
the absolute loss: Theorem~\ref{thm:e-approach}, on the approach to criticality, and Corollary~\ref{cor:e-approach}, which
draws the consequences for estimators. Section~\ref{sec:critical} discusses them. Theorem~\ref{thm:criterion} and
Theorem~\ref{thm:e-approach} are statements about the limit formulas of the smooth-loss
theory. No property of an estimator is used to prove them.

\subsubsection{Notation and inputs}\label{app:e-notation}

\textbf{General objects.}
The design is isotropic Gaussian. The aspect ratio per fold model is $\aspect=\lim p/m$, the signal energy is
$\sigen^2=\lim\norm{\betastar}^2$, and $\ltr$ is the training loss. The penalty is $(m\lambda/2)\norm{b}^2$.
For a number $c>0$, $\prox_{c\ltr}$ is the proximal map of $c\ltr$ and $\Psic=\mathrm{id}-\prox_{c\ltr}$ is the
effective score. Let $W=\eps+\tau Z$ be a fresh residual, with $Z$ standard normal and independent of $\eps$, and let
$R=\sigma^2+\tau^2$. The limits $(\tau,c)$ solve \eqref{eq:P1} and \eqref{eq:P2},
\[
\E[\Psic'(W)]+\lambda c=\aspect,\qquad \E[\Psic(W)^2]+\frac{(\lambda c)^2\sigen^2}{\aspect}=\aspect\tau^2 .
\]
For $q\in[-\tau^2,\tau^2]$, let $W_1,W_2$ be two fresh residuals with the same noise $\eps$ and with Gaussian parts of
variance $\tau^2$ and covariance $q$. Put
\[
P(q)=\E[\Psic(W_1)\Psic(W_2)],\qquad \Gamma(q)=\E[\Psic'(W_1)\Psic'(W_2)],\qquad \Gamma_1=\Gamma(\tau^2).
\]
The overlap $q_s$ of two fold models that share a fraction $s$ of their training points is the root of
\eqref{eq:P3}, $\aspect q=sP(q)+(\lambda c)^2\sigen^2/\aspect$. It is unique: this is input (D2) below for smooth losses, and
Lemma~\ref{lem:e-overlap} for a general convex loss. The amplification factor and the criticality gap are
\[
\calA(s)=\frac{\aspect}{\aspect-s\,\Gamma(q_s)},\qquad
\gap=\frac1{\calA(1)}=\frac{\aspect-\Gamma_1}{\aspect}.
\]
Here $s=(K-2)/(K-1)$, so that $1-s=1/(K-1)$.

\textbf{The family.}
For a smoothing parameter $\eta>0$ and a penalty $\lambda>0$ we take the pseudo-Huber training loss
$\ltr_\eta(u)=\sqrt{\eta^2+u^2}-\eta$, so that $\sup_u\abs{\ltr_\eta(u)-\abs{u}}\le\eta$, and the penalty
$(m\lambda/2)\norm{b}^2$. This is the pseudo-Huber loss of Section~\ref{sec:smooth-setting} divided by $\eta$. Here
\[
\psi_\eta(u)=\frac{u}{\sqrt{\eta^2+u^2}},\qquad \psi_\eta'(u)=\frac{\eta^2}{(\eta^2+u^2)^{3/2}} .
\]
Every member satisfies the conditions on the training loss in Assumption~\ref{ass:smooth}. Indeed, $\ltr_\eta$ is
convex and twice continuously differentiable, $\ltr_\eta\ge\ltr_\eta(0)=0$, $\psi_\eta(u)\ne0$ for $u\ne0$,
$0\le\psi_\eta'\le M_1=1/\eta$, and $\psi_\eta'$ is Lipschitz with constant $M_2=\sup\abs{\psi_\eta''}<0.86/\eta^2$.
The penalty case of that assumption holds since $\lambda>0$. The noise is $\Normal(0,\sigma^2)$ with $\sigma^2>0$, the
evaluation loss is the square, $\norm{\betastar}^2\to\sigen^2\ge0$, and $\aspect=\lim p/m\in(0,1)$.

\textbf{Inputs from the smooth-loss theorems.}
We use the following facts and nothing else.
\begin{enumerate}[label=(D\arabic*)]
\item Proposition~\ref{prop:d-one}: for each member, \eqref{eq:P1}--\eqref{eq:P2} have exactly one solution
$(\tau,c)$.
\item Proposition~\ref{prop:d-limit}: $q_s$ is unique, $P'=\Gamma$, $\Gamma$ is non-decreasing, and $q_1=\tau^2$.
\item Theorem~\ref{thm:smooth}: $\rho_n^2(K)-\infl_{\infty}(\aspect_K,s_K)\to0$ uniformly in $K\in\{2,\dots,n\}$.
\item Corollary~\ref{cor:squared}: for Gaussian noise and squared evaluation loss,
\[
\infl_{\infty}(\aspect,s)=1+\frac{2G^2c_{12}^2}{\aspect-s\,\Gamma(q_s)},\qquad G=\aspect-\lambda c,\qquad
c_{12}=\frac{\sigma^2+q_s}{\sigma^2+\tau^2}.
\]
\item Corollaries~\ref{cor:smooth-loo} and~\ref{cor:monotone}: $s=1$ is the leave-one-out limit, and
$\infl_{\infty}(\aspect,s)$ is non-decreasing in $s$.
\end{enumerate}

\textbf{Least absolute deviations.}
The index $0$ marks the objects of least absolute deviations. Write $W\sim\Normal(0,R)$, $f_W$ for its density,
$\clip_c(u)$ for $u$ clipped to $[-c,c]$, and $I_c(u)=\ind\{\abs{u}<c\}$. Let $\Phi$ and $\varphi$ be the standard normal
distribution function and density, and
\[
z_0=\Phi^{-1}\Bigl(\frac{1+\aspect}{2}\Bigr),\qquad \mathsf{g}(z)=\E\min(Z^2,z^2),\qquad
\tau_0^2=\frac{\sigma^2\,\mathsf{g}(z_0)}{\aspect-\mathsf{g}(z_0)},\qquad c_0=z_0\sqrt{\sigma^2+\tau_0^2}.
\]
Then $(\tau_0,c_0)$ is the unique solution of $\Prob(\abs{W}<c)=\aspect$ and $\E\clip_c(W)^2=\aspect\tau^2$. Moreover,
$\aspect-\mathsf{g}(z_0)=2z_0\bigl(\varphi(z_0)-z_0(1-\Phi(z_0))\bigr)>0$. At $(\tau_0,c_0)$ we write
\[
P_0(q)=\E[\clip_{c_0}(W_1)\clip_{c_0}(W_2)],\qquad \Pi_0(q)=\Prob(\abs{W_1}<c_0,\ \abs{W_2}<c_0),
\]
we let $q^0_s$ be the root of $\aspect q=sP_0(q)$, and we set, as in \eqref{eq:lad-formula},
\[
\infl_0(\aspect,s)=1+\frac{2\aspect\,c_{12}^2}{1-s\,\Pi_0(q_s^0)/\aspect}.
\]
The constants of the critical growth are
\[
F_1=2f_W(c_0),\qquad \Cstar=\frac{2\tau_0F_1}{3\sqrt\pi\,\aspect},\qquad
\Lambda=\frac{2\pi}{3\sqrt3}\,\frac{F_1c_0^{1/3}}{\aspect}.
\]
Finally, the scaling function is
\begin{equation}\label{eq:e-scaling}
\eSc(u)=\frac{1}{1+\frac32\sqrt{\xi(u)}},\qquad\text{where $\xi(u)\ge0$ is the root of }\ \xi+\xi^{3/2}=u .
\end{equation}
It satisfies $\eSc(0)=1$ and $\eSc(u)\sim\frac23u^{-1/3}$ for large $u$.

\subsubsection{The sharp criterion}\label{app:e-criterion}

Take an M-estimator with a convex loss $\ltr:\R\to\R$, the penalty $(\lambda/2)\norm{b}^2$ per point with $\lambda\ge0$, and
the effective score $\Psic$. The loss need not be smooth. So $\Psic'$ exists only almost everywhere and is only bounded and
measurable. Proposition~\ref{prop:d-limit} is stated for smooth losses. The next lemma gives the part of it that we need for
every convex loss.

\begin{lemma}[The overlap for a general convex loss]\label{lem:e-overlap}
Let $\ltr:\R\to\R$ be convex, $\lambda\ge0$ and $\aspect>0$, with $\aspect<1$ if $\lambda=0$. Suppose that
\eqref{eq:P1}--\eqref{eq:P2} has a solution $(\tau,c)$ with $\tau>0$ and $c>0$. Then the following hold.
\begin{enumerate}[label=(\alph*)]
\item $\Psic$ is non-decreasing and $1$-Lipschitz, so $0\le\Psic'\le1$ almost everywhere. There are numbers $\pi_k\ge0$ with
$\sum_k\pi_k=\E\Psic(W)^2$ and $\sum_kk\,\pi_k=\tau^2\Gamma_1$ such that, for every $q\in[-\tau^2,\tau^2]$,
\begin{equation}\label{eq:e-series}
P(q)=\sum_{k\ge0}\pi_k\Bigl(\frac{q}{\tau^2}\Bigr)^k,\qquad
\Gamma(q)=\frac1{\tau^2}\sum_{k\ge1}k\,\pi_k\Bigl(\frac{q}{\tau^2}\Bigr)^{k-1}.
\end{equation}
Hence $P$ is continuously differentiable on the closed interval $[-\tau^2,\tau^2]$ with $P'=\Gamma$. The function $\Gamma$ is continuous
there, also at $\tau^2$, and $\abs{\Gamma}\le\Gamma_1$. Both $P$ and $\Gamma$ are non-negative and non-decreasing on $[0,\tau^2]$.
\item $\Gamma_1\le\aspect-\lambda c$. For every $s\in[0,1]$, \eqref{eq:P3} has exactly one solution $q_s$ in
$[-\tau^2,\tau^2]$. It lies in $[0,\tau^2]$, and $q_1=\tau^2$.
\item The map $s\mapsto q_s$ is non-decreasing on $[0,1]$, and $q_s\to\tau^2$ as $s\uparrow1$. Hence $\Gamma(q_s)$ and
$\calA(s)$ are non-decreasing in $s$, and $\Gamma(q_s)\to\Gamma_1=\E\Psic'(W)^2$ as $s\uparrow1$.
\end{enumerate}
\end{lemma}

\begin{proof}
\textbf{Part (a), Step 1 (the proximal map).} For each $u$ the function $r\mapsto\ltr(r)+(u-r)^2/(2c)$ is finite, continuous and
strongly convex. So it has exactly one minimiser $r=\prox_{c\ltr}(u)$, and $u=r+c\,g$ with a subgradient $g$ of $\ltr$ at $r$. Take two
points $u_1,u_2$ with minimisers $r_1,r_2$ and subgradients $g_1,g_2$. Subgradients of a convex function are monotone,
$(r_1-r_2)(g_1-g_2)\ge0$. Hence
\[
(r_1-r_2)(u_1-u_2)=(r_1-r_2)^2+c\,(r_1-r_2)(g_1-g_2)\ge(r_1-r_2)^2 .
\]
So $r_1-r_2$ is zero or has the sign of $u_1-u_2$, and $\abs{r_1-r_2}\le\abs{u_1-u_2}$. The proximal map is therefore non-decreasing and
$1$-Lipschitz, and so is $\Psic=\mathrm{id}-\prox_{c\ltr}$. A Lipschitz function is differentiable almost everywhere and is the integral
of its derivative. Here $0\le\Psic'\le1$.

The residuals $W$, $W_1$ and $W_2$ have a density, because $\tau>0$. So the null set on which $\Psic'$ is not defined plays no role in
$\Gamma$.

\textbf{Part (a), Step 2 (Hermite coefficients).} Fix a value $a$ of the noise and put $u_a(z)=\Psic(a+\tau z)$. This function is
Lipschitz, and $u_a'(z)=\tau\,\Psic'(a+\tau z)$ for almost every $z$. Let $h_0,h_1,\dots$ be the orthonormal Hermite polynomials of
$L^2(\Normal(0,1))$ and let $\mathsf a_k(a)=\E[u_a(Z)h_k(Z)]$. The function $u_a$ is absolutely continuous and grows at most linearly, so
we may integrate by parts against the normal density. Since $z\,h_k(z)-h_k'(z)=\sqrt{k+1}\,h_{k+1}(z)$,
\[
\E[u_a'(Z)h_k(Z)]=\E\bigl[u_a(Z)\bigl(Zh_k(Z)-h_k'(Z)\bigr)\bigr]=\sqrt{k+1}\;\mathsf a_{k+1}(a).
\]
So the bounded function $u_a'$ has the Hermite coefficients $\sqrt{k+1}\,\mathsf a_{k+1}(a)$. No smoothness of $\Psic'$ is used.

\textbf{Part (a), Step 3 (correlated pairs).} Let $Z_1,Z_2$ be standard normal with correlation $r\in[-1,1]$. Then
$\E[h_j(Z_1)h_k(Z_2)]=r^k\,\ind\{j=k\}$ \citep{mehler1866ueber}. Let $f\in L^2(\Normal(0,1))$ have coefficients $f_k$ and partial sums
$f^{(N)}$. By the Cauchy--Schwarz inequality,
\[
\bigl|\E[f(Z_1)f(Z_2)]-\E[f^{(N)}(Z_1)f^{(N)}(Z_2)]\bigr|\le2\,\bigl(\E f(Z)^2\bigr)^{1/2}\bigl(\E(f-f^{(N)})(Z)^2\bigr)^{1/2}\to0 .
\]
So $\E[f(Z_1)f(Z_2)]=\sum_kf_k^2\,r^k$ for every $r\in[-1,1]$, the end points included. We apply this to $f=u_a$ and to $f=u_a'$:
\begin{align*}
\E[u_a(Z_1)u_a(Z_2)]&=\sum_{k\ge0}\mathsf a_k(a)^2\,r^k,\\
\E[u_a'(Z_1)u_a'(Z_2)]&=\sum_{k\ge1}k\,\mathsf a_k(a)^2\,r^{k-1}.
\end{align*}

\textbf{Part (a), Step 4 (average over the noise).} Put $\pi_k=\E[\mathsf a_k(\eps)^2]\ge0$. At $r=1$ all terms are non-negative, so we
may exchange sum and expectation. This gives $\sum_k\pi_k=\E\Psic(W)^2$, which is finite by \eqref{eq:P2}, and
$\sum_kk\,\pi_k=\tau^2\,\E\Psic'(W)^2=\tau^2\Gamma_1\le\tau^2$. For $\abs r\le1$ the series are dominated by these two convergent series.
So the exchange is allowed for every $r$. With $r=q/\tau^2$ we obtain \eqref{eq:e-series}.

\textbf{Part (a), Step 5 (conclusions).} Both series in \eqref{eq:e-series} converge uniformly on $[-\tau^2,\tau^2]$, because
$\sum_k\pi_k$ and $\sum_kk\,\pi_k$ are finite. Their terms are continuous. So $P$ and $\Gamma$ are continuous on the closed interval. The
second series is the termwise derivative of the first, so $P'=\Gamma$. All coefficients are non-negative. This gives
$\abs{\Gamma}\le\Gamma(\tau^2)=\Gamma_1$, and the signs and the monotonicity on $[0,\tau^2]$.

\textbf{Part (b), Step 1 (the bound on $\Gamma_1$).} Since $0\le\Psic'\le1$, \eqref{eq:P1} gives
\[
\Gamma_1=\E\Psic'(W)^2\le\E\Psic'(W)=\aspect-\lambda c\le\aspect .
\]

\textbf{Part (b), Step 2 (existence).} Put
\[
H_s(q)=\aspect q-sP(q)-(\lambda c)^2\sigen^2/\aspect ,
\]
so that \eqref{eq:P3} is $H_s(q)=0$. We have $H_s(0)\le0$ since $P(0)\ge0$. By \eqref{eq:P2}, $H_1(\tau^2)=0$, and hence
$H_s(\tau^2)=(1-s)P(\tau^2)\ge0$. As $H_s$ is continuous, it has a zero in $[0,\tau^2]$. For $s=1$ the point $\tau^2$ is a zero.

\textbf{Part (b), Step 3 (uniqueness for $s<1$, and for $s=1$ if $\Gamma_1<\aspect$).} The derivative satisfies
$H_s'(q)=\aspect-s\,\Gamma(q)\ge\aspect-s\,\Gamma_1$ on $[-\tau^2,\tau^2]$. This is positive in both cases. So $H_s$ is strictly
increasing and has one zero.

\textbf{Part (b), Step 4 (uniqueness for $s=1$ if $\Gamma_1=\aspect$).} By Step~1 this case needs $\lambda=0$ and
$\E\Psic'(W)^2=\E\Psic'(W)$. So $\Psic'\in\{0,1\}$ almost everywhere, and $\aspect<1$ by assumption. Now $H_1'=\aspect-\Gamma\ge0$, so
$H_1$ is non-decreasing. Suppose that it has a zero $q'<\tau^2$. Then $H_1=0$ on $[q',\tau^2]$, and $\Gamma=\aspect$ on this interval. A
power series that is constant on an interval is constant, so $k\,\pi_k=0$ for every $k\ge2$. Then $\mathsf a_k(\eps)=0$ for all
$k\ge2$, almost surely. For such a value $a$ of the noise, all Hermite coefficients of $u_a'$ except the first vanish, so $u_a'$ is
constant almost everywhere. That is, $\Psic'$ is constant almost everywhere, and its value is $0$ or $1$. This contradicts
$\E\Psic'(W)=\aspect\in(0,1)$. So $q_1=\tau^2$ is the only zero.

\textbf{Part (c), Step 1 (monotonicity).} Let $s_1<s_2$ in $[0,1]$. Since $P(q_{s_1})\ge0$,
\[
H_{s_2}(q_{s_1})=H_{s_1}(q_{s_1})-(s_2-s_1)P(q_{s_1})\le0 .
\]
The function $H_{s_2}$ is non-decreasing and $q_{s_2}$ is its only zero. So $q_{s_1}\le q_{s_2}$.

\textbf{Part (c), Step 2 (the limit).} By Step~1 the limit $q_-=\lim_{s\uparrow1}q_s$ exists, and $0\le q_-\le\tau^2$. Let $s\uparrow1$ in
$H_s(q_s)=0$. The function $P$ is continuous, so $H_1(q_-)=0$. By part (b), $q_-=\tau^2$.

\textbf{Part (c), Step 3 (the amplification factor).} The function $\Gamma$ is non-negative, non-decreasing and continuous on
$[0,\tau^2]$. So $\Gamma(q_s)$ is non-decreasing in $s$ and tends to $\Gamma(\tau^2)=\Gamma_1$. The same monotonicity holds for
$s\,\Gamma(q_s)$, and hence for $\calA(s)=\aspect/(\aspect-s\,\Gamma(q_s))$.
\end{proof}

\textbf{The value of the supremum.} Let $K$ run through $2,3,\dots$. Then $s=(K-2)/(K-1)$ increases to $1$. By
Lemma~\ref{lem:e-overlap}(c) the supremum of $\calA$ over $K$ is its limit as $s\uparrow1$, and this limit is
$\aspect/(\aspect-\Gamma_1)$, read as $+\infty$ if $\Gamma_1=\aspect$. By \eqref{eq:P1},
$\aspect-\Gamma_1=\lambda c+\E\Psic'-\E\Psic'^2$. Hence
\begin{equation}\label{eq:e-4-1}
\sup_K\calA=\frac{\aspect}{\aspect-\E\Psic'^2}=\frac{\aspect}{\lambda c+\E[\Psic'(1-\Psic')]} .
\end{equation}
Since $0\le\Psic'\le1$, the right side is infinite if and only if $\lambda=0$ and $\Psic'$ takes only the values $0$ and
$1$, almost everywhere. Without a penalty the right side is infinite exactly when $\phi'(1)=1$, where $\phi'(1)=\E\Psic'^2/\aspect$. The next proposition says what this means for the loss.

\begin{proposition}\label{prop:e-criterion}
Let $\ltr$ be convex, let $\lambda\ge0$ and $\aspect>0$, with $\aspect<1$ if $\lambda=0$, and suppose that a solution $(\tau,c)$ of
\eqref{eq:P1}--\eqref{eq:P2} exists with $\tau>0$ and $c>0$. Then $\sup_K\calA=\infty$ if and only if there is no ridge penalty and $\ltr''=0$ almost everywhere, that is, the
derivative measure $d\ltr'$ is purely singular (it has no absolutely continuous part). For a loss whose derivative is
piecewise $C^1$ with finitely many pieces (finitely many kinks), the second condition means that $\ltr$ is piecewise
linear.
\end{proposition}

\begin{proof}
This is a statement about the limit law, not about an estimator.

\textbf{Step 1.} The map $\prox_{c\ltr}$ is the inverse of the monotone map $r\mapsto r+c\,\ltr'(r)$. So the image of
Lebesgue measure under the proximal map is the measure
\[
\nu=\text{Lebesgue}+c\,d\ltr' .
\]
The proximal map is non-decreasing and Lipschitz. By a change of variables,
\[
\int h(\prox_{c\ltr}(u))\,\prox_{c\ltr}'(u)\,du=\int h(r)\,dr
\]
for every bounded $h$ with compact support. This change of variables identifies the conditional mean of
$\prox_{c\ltr}'(u)$ given $\prox_{c\ltr}(u)$. The proximal map is injective outside countably many intervals of
constancy, and there $\prox_{c\ltr}'=0$. So $\prox_{c\ltr}'(u)$ is, for almost every $u$, the density of Lebesgue measure
with respect to $\nu$, taken at $\prox_{c\ltr}(u)$. Where $\nu$ has an atom, that is, at a kink, the proximal map is
constant on an interval and both are $0$.

\textbf{Step 2.} Let $N_0$ be a Lebesgue-null set that carries the singular part of $d\ltr'$. The density is $0$ on $N_0$
and equals $1/(1+c\,\ltr''(r))$ off $N_0$.

\textbf{Step 3.} Off $N_0$, $\nu$ and Lebesgue measure have the same null sets. So $\prox_{c\ltr}'$ is $0$ or $1$ for
almost every $u$ if and only if $1/(1+c\,\ltr''(r))=1$ for almost every $r$, that is, $\ltr''=0$ almost everywhere.

\textbf{Step 4.} We have $\Psic'=1-\prox_{c\ltr}'$. The residual $\eps+\tau Z$ has a positive density, because $\tau>0$.
So ``almost every $u$'' and ``almost surely'' agree. Together with \eqref{eq:e-4-1} this gives the first claim.

\textbf{Step 5.} Suppose that $\ltr'$ is $C^1$ on finitely many pieces and that $\ltr''=0$ almost everywhere. Then $\ltr'$
is constant on each piece.
\end{proof}

The restriction to finitely many pieces cannot be dropped. The convex loss whose derivative is the (centred) Cantor
function has $\ltr''=0$ almost everywhere. So $\sup_K\calA=\infty$ without a penalty, whenever the system
\eqref{eq:P1}--\eqref{eq:P2} has a solution with $\tau>0$ and $c>0$. But this loss is not piecewise linear.

The penalties covered are none and ridge. A piecewise-linear loss with an $\ell_1$ penalty (for example
$\ell_1$-penalised quantile regression) is still a linear programme, and \eqref{eq:e-4-1} does not cover it. This case
is open. Table~\ref{tab:e-losses} lists common losses.

\begin{table}[ht]
\centering
\small
\begin{tabular}{@{}>{\raggedright\arraybackslash}p{0.33\textwidth}>{\raggedright\arraybackslash}p{0.20\textwidth}>{\raggedright\arraybackslash}p{0.12\textwidth}>{\raggedright\arraybackslash}p{0.23\textwidth}@{}}
\toprule
Loss & $\Psic'$ takes values & $\sup_K\calA$ & Behaviour of $\infl_{\infty}$ in $K$\\
\midrule
squares & $\aspect$ & $1/(1-\aspect)$ & bounded (least-squares law)\\
Huber, threshold $t$ & $0$ and $c/(1+c)$ & $1+c$ & bounded; $1+c$ grows like $1/t$ as $t\to0$\\
smooth robust (pseudo-Huber, log-cosh) & in $(0,1)$ & $1/(1-\phi'(1))$ & bounded\\
absolute deviation, quantile (pinball), $\epsilon$-insensitive; no penalty & $0$ and $1$ & infinite
  & grows like $K^{1/3}$ (finitely many kinks)\\
the same with ridge penalty $\lambda$ & $0$ and $1$, but $\E\Psic'=\aspect-\lambda c$ & $\aspect/(\lambda c)$
  & bounded; of order $1/\lambda$\\
kink plus curvature, e.g.\ $\abs{u}+(a/2)u^2$ & $ca/(1+ca)$ and $1$ & finite & bounded\\
\bottomrule
\end{tabular}
\caption{The criterion for common losses (statements about the limit law).}
\label{tab:e-losses}
\end{table}

\begin{remark}\label{rem:e-kink}
Corners in the effective score are not enough. The effective score of the Huber loss has corners, and so does that of
$\abs{u}+(a/2)u^2$, a loss with a kink. By
Lemma~\ref{lem:e-asymptote}, which allows any slopes in $[0,1]$, these scores produce the same kind of $x^{3/2}$ term in the
branching function as the critical ones. But they have $\phi'(1)<1$. So $\calA$ is bounded, and by
Proposition~\ref{prop:e-subcritical} it tends to its limit with a correction of order $(1-s)^{1/2}$. A heuristic derivation from the
same expansion gives the interaction spectrum of such a learner a power tail $d^{-5/2}$ in the interaction order $d$, with a finite
mean order. This last statement is derived, not proved, and nothing in the paper depends on it.
What is needed is that the loss has no curvature almost everywhere. Then every training point is either
interpolated (it absorbs any small change of its label entirely) or contributes only through the sign of its residual.
\end{remark}

\begin{remark}\label{rem:e-near}
This remark is a derivation from \eqref{eq:e-4-1} and Lemma~\ref{lem:e-asymptote}, not a theorem. With a small ridge
penalty or a small Huber threshold $t$, the ratio follows the critical law up to a crossover and then saturates.
In the first case $\calA$ is about
\[
\min\Bigl(\tfrac23\,\Cstar^{-2/3}(K-1)^{1/3},\ \frac{\aspect}{\lambda c}\Bigr),
\]
and in the second case the second entry is $1+c_t$, where $c_t$ is the value of $c$ for threshold $t$. Here $\Cstar$
stands for the constant of the loss at hand, see Lemma~\ref{lem:e-asymptote}. For leave-one-out the saturation value
applies when $n^{1/3}$ exceeds it. The minimum gives an order of magnitude only. For the pseudo-Huber family with a
ridge penalty that dominates the smoothing, it is up to $68$ percent too high (at $K-1$ about
$3.4\,\Cstar^2/\gap^3$), and $42$ percent too high at $K=\Cstar^2/\gap^3$. Quantile regression with a weak ridge penalty
is in this class: its leave-one-out variance ratio $\rho^2$ is of order $\min(n^{1/3},1/\lambda)$. This last statement
has not been simulated. For the pseudo-Huber smoothing with a ridge penalty the crossover is a theorem about the limit
formulas, Theorem~\ref{thm:e-approach}. For a two-slope loss with a small ridge penalty and a fixed number of folds it is
Theorem~\ref{thm:lad-ridge}.
\end{remark}

\subsubsection{The exponent within M-estimation}\label{app:e-exponent}

\begin{proof}\textbf{of Theorem~\ref{thm:criterion}.}
These are statements about the limit law, not about an estimator. The first claim, the criterion, is
Proposition~\ref{prop:e-criterion}. It remains to bound the growth of $\calA$ in $K$ within M-estimation.

Here ``M-estimation'' means a convex loss, no penalty or a ridge penalty, and an isotropic Gaussian design. The aspect
ratio $p/m\to\aspect$ is fixed, with $\aspect<1$ if $\lambda=0$. It must be fixed: by Remark~\ref{rem:e-linear}, least squares, which is an M-estimator,
grows linearly in $K$ when $p/m$ moves with $K$.

\textbf{Step 1 (with a ridge penalty).} Let $\lambda>0$. By Lemma~\ref{lem:e-overlap}(b),
$\Gamma(\tau^2)\le\aspect-\lambda c<\aspect$. Since $\Gamma(q_s)$ is non-decreasing in $s$ (part (c) of that lemma), $\calA(s)\le\aspect/(\aspect-\Gamma(\tau^2))$. So $\calA$ is bounded in $K$. The bound depends on $(\tau,c)$, and so on the signal energy
$\sigen^2$ as well as on the loss, $\lambda$, $\aspect$ and the noise.

\textbf{Step 2 (without a penalty: notation).} Let $\Psic$ be any effective score, so $0\le\Psic'\le1$. Write
$\varrho=q/\tau^2$ for the overlap ratio and let $\phi(\varrho)=P(\tau^2\varrho)/(\aspect\tau^2)$. Then
\[
\phi'(\varrho)=\frac{\E[\Psic'(W_1)\Psic'(W_2)]}{\aspect},
\]
where the Gaussian parts of $W_1,W_2$ have correlation $\varrho$. The overlap equation is $\varrho_s=s\,\phi(\varrho_s)$,
and $\calA(s)=1/(1-s\,\phi'(\varrho_s))$. By \eqref{eq:P2} with $\lambda=0$, $\phi(1)=1$. By Lemma~\ref{lem:e-overlap}, $\phi$ is
continuously differentiable on $[0,1]$, $\phi'$ is non-decreasing with $0\le\phi'\le1$, $\varrho_s\in[0,1]$, and
$\varrho_s\to1$ as $s\uparrow1$.

\textbf{Step 3 (the non-critical case).} If $\phi'(1)<1$, then $\calA(s)\le1/(1-\phi'(1))$.

\textbf{Step 4 (the critical case).} If $\phi'(1)=1$, then $\Psic'$ is the indicator of a set $A$ with
$\Prob(W\in A)=\aspect$. Moreover, with $x\in[0,1]$,
\[
1-\phi'(1-x)=\frac{\Prob(W_1\in A,\ W_2\notin A)}{\aspect},
\]
where the Gaussian parts of $W_1,W_2$ now have correlation $1-x$.

\textbf{Step 5 (a lower bound by Borell's inequality).} Given the noise, $(W_1,W_2)$ is a Gaussian pair with correlation
$1-x\ge0$. Among all sets of given Gaussian measure, half-lines maximise the probability that both points lie in the set
\citep{borell1985geometric}. So $1-\phi'(1-x)\ge c_B\sqrt{x}$ for $x\in[0,1]$, with a constant $c_B>0$.

\textbf{Step 6 (why $c_B>0$).} Given $\eps$, let $a(\eps)$ be the standard Gaussian measure of $(A-\eps)/\tau$. The set
$A$ has neither measure zero nor full measure, since $0<\aspect<1$. So $0<a(\eps)<1$ for every $\eps$. For $a\in(0,1)$,
let $h=\Phi^{-1}(a)$ and let $\Phi_2(\cdot,\cdot\,;e)$ be the standard bivariate normal distribution function with
correlation $e$. The function
\[
\frac{a-\Phi_2(h,h;1-x)}{\sqrt{x}}
\]
is continuous and positive on $(0,1]$, and it tends to $\varphi(h)/\sqrt{\pi}>0$ as $x\to0$. So its infimum over $x$ is
positive. Now average over $\eps$: $c_B$ is $1/\aspect$ times the mean of this infimum at $a=a(\eps)$.

\textbf{Step 7 (the overlap equation).} Let $x_s=1-\varrho_s$. Since $\phi(1)=1$ and $\phi$ is continuously differentiable, the
equation $\varrho_s=s\,\phi(\varrho_s)$ gives
\begin{equation}\label{eq:e-overlap-int}
(1-s)(1-x_s)=s\int_0^{x_s}\bigl(1-\phi'(1-t)\bigr)\,dt .
\end{equation}
Since $\phi'$ is non-decreasing, the right side is at most $s\,x_s\,(1-\phi'(1-x_s))$. By Step~5 it is at least
$\frac23c_B\,s\,x_s^{3/2}$.

\textbf{Step 8 (conclusion).} We have $1/\calA(s)=1-s\,\phi'(1-x_s)\ge s\,(1-\phi'(1-x_s))$. So the first bound of Step~7 gives
\[
\calA(s)\le\frac{x_s}{(1-s)(1-x_s)}\qquad\text{if }x_s<1 .
\]
The second gives $x_s\le C(1-s)^{2/3}$ for $s\in[1/2,1)$. So there is $s'<1$ with $x_s\le1/2$ for $s\in[s',1)$, and there
$\calA(s)\le2C(1-s)^{-1/3}$. For $s\le s'$, the bound $\phi'\le1$ gives $\calA(s)\le1/(1-s)\le1/(1-s')$. Hence, for all $K\ge2$,
\[
\calA(s)\le C'(1-s)^{-1/3}=C'(K-1)^{1/3}
\]
for every M-estimator score. The constant $C'$ is finite for every score. It depends on the score through $c_B$, and we
do not claim a bound that is uniform over scores.

So $1/3$ is the largest growth exponent that an M-estimator can have under the two-model law. It is attained by every
piecewise-linear loss with finitely many kinks, by Lemma~\ref{lem:e-asymptote} and \eqref{eq:e-3-1}.
\end{proof}

Theorem~\ref{thm:criterion} bounds a formula. It is not a statement about an estimator, and in particular it says
nothing about the estimator at leave-one-out.

Exponents strictly between $0$ and $1/3$ appear to need unusual losses. The following is a formal calculation, not a
theorem. Let $D\in(0,1)$ be the dimension of the support of the singular measure $d\ltr'$. If the measure of
$A\setminus(A+h)$ is of order $h^{1-D}$, then $1-\phi'(1-x)$ is of order $x^{(1-D)/2}$, and $\calA$ grows like
$K^{(1-D)/(3-D)}$. An example is the convex loss whose derivative is the Cantor function minus $1/2$ (no kink, no
curvature almost everywhere, singular $\psi'$). There $D=\log2/\log3$ and the exponent is $0.156$.

\subsubsection{Many folds: the asymptote of the limit formula}\label{app:e-manyfolds}

We now take no penalty and a score $\Psic$ that is piecewise linear. The branching function is
$\phi(\varrho)=P(\tau^2\varrho)/(\aspect\tau^2)$. It satisfies $\phi(1)=1$, and the overlap equation is
$\varrho_s=s\,\phi(\varrho_s)$. An expansion of $\phi$ with an error term cannot simply be differentiated. So we first expand $\phi'$
and then integrate.

\begin{lemma}[Expansion of the branching function]\label{lem:e-asymptote}
Let there be no penalty, let $\aspect\in(0,1)$, let $(\tau,c)$ solve \eqref{eq:P1}--\eqref{eq:P2} with $\tau>0$ and $c>0$, and let
$\Psic$ be piecewise linear with finitely many breakpoints $b_1<\dots<b_r$, $r\ge1$. Let $J_i\ne0$ be the jump of $\Psic'$ at $b_i$. Let
$f_W$ be the density of $W=\eps+\tau Z$, and put
\[
F_1=\sum_iJ_i^2f_W(b_i)>0,\qquad\Cstar=\frac{2\tau F_1}{3\sqrt{\pi}\,\aspect} .
\]
Then, as $x\to0$,
\begin{equation}\label{eq:e-3-0g}
\begin{split}
\phi'(1)-\phi'(1-x)&=\tfrac32\,\Cstar\,x^{1/2}\bigl(1+O(x)\bigr),\qquad\text{hence}\\
\phi(1-x)&=1-\phi'(1)\,x+\Cstar\,x^{3/2}+O(x^{5/2}).
\end{split}
\end{equation}
If the slopes of $\Psic$ are $0$ and $1$, then $J_i=\pm1$, $F_1=\sum_if_W(b_i)$ and $\phi'(1)=1$, so that
\begin{equation}\label{eq:e-3-0}
\begin{split}
1-\phi'(1-x)&=\tfrac32\,\Cstar\,x^{1/2}\bigl(1+O(x)\bigr),\\
\phi(1-x)&=1-x+\Cstar\,x^{3/2}+O(x^{5/2}).
\end{split}
\end{equation}
\end{lemma}

\begin{proof}
\textbf{Step 1.} Given $\eps$, the residuals are $W_a=\eps+\tau Z_a$ with $\mathrm{corr}(Z_1,Z_2)=e$. Outside the breakpoints,
$\Psic'(u)$ is a constant plus $\sum_iJ_i\ind\{u>b_i\}$. By Plackett's identity, the derivative in $e$ of
$\Prob(Z_1>h,\ Z_2>k)$ is the bivariate normal density $\varphi_2(h,k;e)$. So, with $h_i=(b_i-\eps)/\tau$ and $e<1$,
\[
\aspect\,\phi''(e)=\sum_{i,j}J_iJ_j\,\E_\eps\,\varphi_2(h_i,h_j;e).
\]

\textbf{Step 2 (the terms $i=j$).} With $t=1-e$,
\[
\varphi_2(h,h;1-t)=\frac{\exp\bigl(-h^2/(2-t)\bigr)}{2\pi\sqrt{t(2-t)}}
=\frac{\exp(-h^2/2)+O(t)}{2\pi\sqrt{2t}},
\]
uniformly in $h$, because $h^2\exp(-h^2/2)$ is bounded.

\textbf{Step 3 (the terms $i\ne j$).} We have $h^2-2ehk+k^2\ge\frac12(1+e)(h-k)^2$. So the exponent
$-(h_i^2-2eh_ih_j+h_j^2)/(2(1-e^2))$ is at most $-(b_i-b_j)^2/(4\tau^2t)$, and these terms are smaller than every power of $t$.

\textbf{Step 4.} The function $\phi'$ is continuous at $1$ by Lemma~\ref{lem:e-overlap}(a). So we may integrate over $t$ from $0$ to
$x$. With $\E_\eps\exp(-h_i^2/2)=\sqrt{2\pi}\,\tau f_W(b_i)$ this gives
\[
\phi'(1)-\phi'(1-x)=\frac{\tau F_1\sqrt{x}}{\sqrt{\pi}\,\aspect}\bigl(1+O(x)\bigr),
\qquad\text{and}\qquad\frac{\tau F_1}{\sqrt{\pi}\,\aspect}=\tfrac32\,\Cstar .
\]

\textbf{Step 5.} Integrate once more, with $\phi(1)=1$, to obtain $\phi$.

\textbf{Step 6 (slopes $0$ and $1$).} Then $\Psic'^2=\Psic'$, so $\phi'(1)=\E\Psic'^2/\aspect=\E\Psic'/\aspect=1$ by
\eqref{eq:P1}.
\end{proof}

\textbf{The asymptote.} Let the slopes of $\Psic$ be $0$ and $1$. Take Gaussian noise and the squared evaluation loss. The computation of
Corollary~\ref{cor:squared}(b) with $\lambda=0$ gives the limit formula
\[
\infl_{\infty}(\aspect,s)=1+2\aspect\,c_{12}^2\,\calA(s).
\]
This computation uses only Stein's lemma and \eqref{eq:P1}. It does not use smoothness of the loss. For least absolute
deviations the formula is \eqref{eq:lad-formula}. That it is the limit of $\infl$ for an estimator with a piecewise-linear loss is a separate
statement. For two-slope losses and a fixed number of folds it is Theorem~\ref{thm:lad}, and not Corollary~\ref{cor:squared},
which assumes a smooth loss. Insert \eqref{eq:e-3-0} into $\varrho_s=s\,\phi(\varrho_s)$ and into this formula.

Let $x=1-\varrho_s$. By Lemma~\ref{lem:e-overlap}(c), $x\to0$ as $s\to1$. So we get $x\sim\bigl((1-s)/\Cstar\bigr)^{2/3}$. Then
$1-s\,\phi'(\varrho_s)\sim\tfrac32\,\Cstar^{2/3}(1-s)^{1/3}$, and $c_{12}\to1$. Hence, with $1-s=1/(K-1)$,
\begin{equation}\label{eq:e-3-1}
\calA\sim\tfrac23\,\Cstar^{-2/3}(K-1)^{1/3},\qquad
\infl_{\infty}(\aspect,s)-1\sim\frac{4\aspect}{3}\,\Cstar^{-2/3}(K-1)^{1/3},
\end{equation}
as $K\to\infty$. This is a statement about the formula. Where Theorem~\ref{thm:lad} applies, it describes the limit of $\infl$
when $n\to\infty$ first and then $K\to\infty$.

In words: two fold models share all but the fraction $1/\calA\sim\tfrac32\,\Cstar^{2/3}(K-1)^{-1/3}$ of their
interpolated points.

\textbf{The size of the correction.} The relative correction to \eqref{eq:e-3-1} is of order $(K-1)^{-2/3}$. Indeed, put
$h=1-s$. By \eqref{eq:e-3-0},
\begin{align*}
x&=(h/\Cstar)^{2/3}\bigl(1+O(h^{2/3})\bigr),\\
1/\calA&=h+(1-h)\,\tfrac32\,\Cstar\,x^{1/2}\bigl(1+O(x)\bigr)=\tfrac32\,\Cstar^{2/3}h^{1/3}\bigl(1+O(h^{2/3})\bigr),\\
c_{12}&=1-(\tau^2/R)\,x .
\end{align*}

\textbf{Losses with curvature.} For the Huber loss, or for $\abs{u}+(a/2)u^2$, the effective score is piecewise linear and one of its slopes lies
strictly between $0$ and $1$. Then $\E\Psic'^2<\E\Psic'$, so $\phi'(1)<1$. The corners of the score now show only in the way in which $\calA$
approaches its finite limit.

\begin{proposition}\label{prop:e-subcritical}
In the setting of Lemma~\ref{lem:e-asymptote} suppose that $\mathsf m:=\phi'(1)<1$. Then, as $s\uparrow1$,
\[
\calA(s)=\frac1{1-\mathsf m}-\tfrac32\,\Cstar\,(1-\mathsf m)^{-5/2}\,(1-s)^{1/2}+O(1-s).
\]
\end{proposition}

\begin{proof}
\textbf{Step 1 (the size of $x_s$).} Let $x_s=1-\varrho_s$. Equation \eqref{eq:e-overlap-int} holds here as well, because its
derivation uses only $\phi(1)=1$ and the continuity of $\phi'$. By Lemma~\ref{lem:e-overlap}(c), $x_s\to0$. Insert
\eqref{eq:e-3-0g} into \eqref{eq:e-overlap-int}:
\[
(1-s)(1-x_s)=s\,\bigl[(1-\mathsf m)\,x_s+\Cstar\,x_s^{3/2}+O(x_s^{5/2})\bigr].
\]
Hence $x_s=\dfrac{1-s}{1-\mathsf m}\,\bigl(1+O((1-s)^{1/2})\bigr)$.

\textbf{Step 2 (the inverse of $\calA$).} By \eqref{eq:e-3-0g} again,
\begin{align*}
\frac1{\calA(s)}&=1-s\,\phi'(1-x_s)=(1-\mathsf m)+\tfrac32\,\Cstar\,x_s^{1/2}+O(1-s)\\
&=(1-\mathsf m)+\tfrac32\,\Cstar\Bigl(\frac{1-s}{1-\mathsf m}\Bigr)^{1/2}+O(1-s).
\end{align*}

\textbf{Step 3.} Take the inverse. The square of the second term is of order $1-s$. This gives the claim.
\end{proof}

\subsubsection{Criticality reached from inside the smooth class}\label{app:e-smooth}

We first state the two results. The family, the limit objects and the constants are those of Section~\ref{app:e-notation}. In
particular, $\tau$, $c$, $q_s$, $\Gamma$, $\calA$, $\gap$ and $\infl_{\infty}(\aspect,s)$ belong to the member $(\eta,\lambda)$. The quantities
$\tau_0$, $c_0$, $q_s^0$, $\Pi_0$, $\infl_0$, $F_1$, $\Cstar$ and $\Lambda$ belong to least absolute deviations, and $\eSc$ is the scaling function.

\begin{theorem}[Approach to criticality; a statement about the limit law]\label{thm:e-approach}
Consider the limits that Theorem~\ref{thm:smooth} gives for the pseudo-Huber losses $\ltr_\eta(u)=\sqrt{\eta^2+u^2}-\eta$ with the ridge
penalty $(m\lambda/2)\norm{b}^2$, an isotropic Gaussian design, noise $\Normal(0,\sigma^2)$ and the evaluation loss $L(u)=u^2$.
Fix $\aspect\in(0,1)$, $\sigma^2>0$ and $\sigen^2\ge0$. Let $(\eta,\lambda)\to(0,0)$ in any manner, with $\eta>0$ and $\lambda>0$. Then the
following hold.
\begin{enumerate}[label=(\roman*)]
\item $(\tau^2,c)\to(\tau_0^2,c_0)$.
\item For every $s_1<1$, uniformly in $s\in[0,s_1]$,
\[
q_s\to q_s^0,\qquad \Gamma(q_s)\to\Pi_0(q_s^0),\qquad \infl_{\infty}(\aspect,s)\to\infl_0(\aspect,s).
\]
\item The distance to criticality satisfies
\[
\gap=\Bigl(\frac{\lambda c_0}{\aspect}+\Lambda\,\eta^{2/3}\Bigr)\bigl(1+o(1)\bigr)\to0,
\]
and
\[
\sup_{s\in[0,1]}\infl_{\infty}(\aspect,s)=\infl_{\infty}(\aspect,1)=1+\frac{2(\aspect-\lambda c)^2}{\aspect\,\gap}
=\frac{2\aspect}{\gap}\,\bigl(1+o(1)\bigr)\to\infty .
\]
\item \emph{(Two regimes.)} For every $\vartheta>0$ there are $\varpi>0$, $s_\star<1$ and a neighbourhood $U$ of $(0,0)$ such that, for
every member in $U$ and every $s\in[s_\star,1]$,
\begin{align*}
\Bigl|\frac{\calA(s)}{\frac23\,\Cstar^{-2/3}(1-s)^{-1/3}}-1\Bigr|&\le\vartheta
&&\text{if }1-s\ge\gap^3/\varpi\quad\text{(critical growth)},\\
\abs{\gap\,\calA(s)-1}&\le\vartheta
&&\text{if }1-s\le\varpi\,\gap^3\quad\text{(saturation)}.
\end{align*}
In the same two ranges and in the same sense, $\infl_{\infty}(\aspect,s)-1$ is within a factor $1\pm\vartheta$ of
$\frac{4\aspect}{3}\,\Cstar^{-2/3}(1-s)^{-1/3}$ and of $2\aspect/\gap$, respectively.
\item \emph{(Scaling function.)} If moreover $\eta^{2/3}/\lambda\to0$, then
\[
\sup_{s\in[0,1]}\Bigl|\gap\,\calA(s)-\eSc\Bigl(\frac{\Cstar^2(1-s)}{\gap^3}\Bigr)\Bigr|\to0 .
\]
\end{enumerate}
\end{theorem}

Part (ii) says that for each fixed $K$ the proved law of the smooth family converges to the formula of least absolute
deviations. For part (iv), recall that $1-s=1/(K-1)$ and put $K_\star=\Cstar^2/\gap^3$. The excess $\infl_{\infty}-1$ follows the critical law
$\frac{4\aspect}{3}\Cstar^{-2/3}(K-1)^{1/3}$ when $K$ is large but much smaller than $K_\star$. It saturates at about $2\aspect/\gap$ when
$K$ is much larger than $K_\star$. The number $K_\star$ is an order of magnitude and not a threshold. In the case of part (v),
$\gap\,\calA$ is $0.469$ at $1-s=1/K_\star$, while the critical law would give $0.667$. By part (iii), $K_\star$ is of order $\lambda^{-3}$ and the
saturation value of order $1/\lambda$ when the ridge penalty dominates, that is, when $\eta^{2/3}/\lambda\to0$. When the smoothing dominates, they are of
order $\eta^{-2}$ and $\eta^{-2/3}$.

\begin{corollary}[No uniform bound over smooth losses]\label{cor:e-approach}
Let the design be isotropic Gaussian as in \textup{(A1)} and let the signal satisfy \textup{(A5)} of Assumption~\ref{ass:smooth}. Let the
noise be $\Normal(0,\sigma^2)$ with $\sigma^2>0$, and let $L(u)=u^2$. Let $\rho_n^2(K)$ be the $K$-fold ratio $\infl$ at sample size $n$, for $K$
dividing $n$. For $p/n\to\gamma\in(0,1)$ put $\aspect_K=\gamma K/(K-1)$ and $s_K=(K-2)/(K-1)$. The following statements concern estimators with a loss of the pseudo-Huber
family and a ridge penalty.
\begin{enumerate}[label=(\alph*)]
\item Let $p/n\to\gamma\in(0,1)$. For every member of the family, $\rho_n^2(K)-\infl_{\infty}(\aspect_K,s_K)\to0$ uniformly in $K\in\{2,\dots,n\}$, and the
limit $\infl_{\infty}(\aspect_K,s_K)$ is bounded in $K$. At a fixed aspect ratio $\aspect\in(0,1)$,
$\infl_{\infty}(\aspect,s)\le\infl_{\infty}(\aspect,1)<\infty$ for every $s\in[0,1]$.
\item The supremum over the family is infinite. For every $\aspect\in(0,1)$ and every $M$ there is a member for which the limit of the
leave-one-out ratio at $p/n\to\aspect$ exceeds $M$. Hence no bound on the ratio that is uniform in $K$ can be uniform over the training losses that
Assumption~\ref{ass:smooth} allows.
\item Let $p/n\to\gamma\in(0,1)$. For each fixed $K$ with $\aspect_K<1$,
\[
\lim_{(\eta,\lambda)\to(0,0)}\ \lim_{n\to\infty}\rho_n^2(K)=\infl_0(\aspect_K,s_K).
\]
\item Let $\aspect\in(0,1)$. There are members $(\eta_j,\lambda_j)\to(0,0)$, numbers of folds $K_j\to\infty$, sample sizes $n_j\to\infty$
with $K_j$ dividing $n_j$, and dimensions $p_j$ with $p_j/n_j\to\aspect$, such that the $K_j$-fold ratio $\rho_j^2$ of the member
$(\eta_j,\lambda_j)$ at $(n_j,p_j)$ satisfies
\[
\rho_j^2-1\sim\frac{4\aspect}{3}\,\Cstar^{-2/3}K_j^{1/3}\qquad(j\to\infty).
\]
No rate is claimed: neither how slowly $\eta_j$ and $\lambda_j$ must tend to zero, nor how large $n_j$ must be compared with
$K_j$.
\end{enumerate}
\end{corollary}

Corollary~\ref{cor:e-approach} does not give any statement about the estimator of least absolute deviations itself: the
limits $(\eta,\lambda)\to(0,0)$ and $n\to\infty$ are taken in the order ``$n$ first''. For a fixed number of folds that estimator is the
subject of Theorem~\ref{thm:lad}.

The rest of this part contains the proofs. Throughout, $(\tau,c)$ is the solution for a member $(\eta,\lambda)$ of the family. We begin with the
score of the family.

\begin{lemma}\label{lem:e-score}
Let $\theta=\eta/c$. For $u\ge0$ write the proximal point as $r=\eta w$ with $w\ge0$. Then
\begin{gather*}
u=\eta w+\frac{cw}{\sqrt{1+w^2}},\qquad \Psic(u)=\frac{cw}{\sqrt{1+w^2}},\qquad
\Psic'(u)=\frac{1}{1+\theta a(w)},\\
a(w)=(1+w^2)^{3/2},\qquad du=c\,\bigl(\theta+1/a(w)\bigr)\,dw,
\end{gather*}
and the following hold.
\begin{enumerate}[label=(\alph*)]
\item $\sup_u\abs{\Psic(u)-\clip_c(u)}\le(c\eta^2/2)^{1/3}$.
\item $(1-\Psic')\,du=\eta\,dw$ and $\Psic'\,du=c\,dw/a(w)$. Hence
$\Delta_1:=\E\abs{\Psic'(W)-I_c(W)}\le4\sup f_W\,c^{1/3}\eta^{2/3}$.
\item As $\eta\to0$, uniformly for $(\tau,c)$ in a compact subset of $(0,\infty)^2$,
\[
\begin{split}
\E[\Psic'(1-\Psic')(W)]
&=\eta\int_0^\infty\frac{f_W(u(w))+f_W(-u(w))}{1+\theta a(w)}\,dw\\
&=\frac{2\pi}{3\sqrt3}\,2f_W(c)\,c^{1/3}\eta^{2/3}\,\bigl(1+o(1)\bigr).
\end{split}
\]
\item $\E[\Psic''(W)^2]\le C_2\sup f_W\,c^{-1/3}\eta^{-2/3}$ for an absolute constant $C_2$, when $\theta\le1/8$.
\end{enumerate}
\end{lemma}

\begin{proof}
\textbf{The parametrisation.} The proximal point solves $r+c\,\psi_\eta(r)=u$, and we put $r=\eta w$. Then
$\Psic'=c\,\psi_\eta'(r)/\bigl(1+c\,\psi_\eta'(r)\bigr)$ with $c\,\psi_\eta'(r)=1/(\theta a)$.

\textbf{Part (a).} Let $r(u)$ be the proximal point and $r_0(u)=(u-c)_+$ that of least absolute deviations ($u\ge0$).
On $[0,c]$, the difference $r-r_0=r$ is increasing in $u$. On $[c,\infty)$, the difference
$r-r_0=c\,(1-\psi_\eta(r))$ is decreasing in $u$. So the supremum is $r_c=r(c)$. It solves
\[
r_c=c\,\Bigl(1-\frac{r_c}{\sqrt{\eta^2+r_c^2}}\Bigr)\le\frac{c\,\eta^2}{2r_c^2}.
\]

\textbf{Part (b), the identities.} We have
\[
(1-\Psic')\,(\theta+1/a)=\frac{\theta a\,(\theta+1/a)}{1+\theta a}=\theta,\qquad
\Psic'\,(\theta+1/a)=\frac1a .
\]

\textbf{Part (b), the bound.} Let $u(w_c)=c$. From $w/\sqrt{1+w^2}\ge1-1/(2w^2)$ we get $\eta w_c\le c/(2w_c^2)$, so
$w_c\le(2\theta)^{-1/3}$. Then
\[
\E\bigl[(1-\Psic');\ \abs{W}<c\bigr]=2\eta\int_0^{w_c}f_W\,dw\le2\sup f_W\,\eta\,w_c .
\]
Here the factor $2$ accounts for the two signs of $u$, and $f_W$ is evaluated at $u(w)$. Next,
$\int_{w_c}^\infty dw/a=1-w_c/\sqrt{1+w_c^2}=\theta w_c$ exactly (this is the equation $u(w_c)=c$). So
\[
\E\bigl[\Psic';\ \abs{W}>c\bigr]=2c\int_{w_c}^\infty f_W\,\frac{dw}{a}\le2\sup f_W\,\eta\,w_c .
\]
The sum is at most
\[
4\sup f_W\,\eta\,w_c\le4\times2^{-1/3}\sup f_W\,c^{1/3}\eta^{2/3}=3.18\,\sup f_W\,c^{1/3}\eta^{2/3}.
\]

\textbf{Part (c).} For the first equality,
\[
\Psic'(1-\Psic')\,du=\frac{\theta a}{(1+\theta a)^2}\,c\,(\theta+1/a)\,dw=\frac{c\,\theta\,dw}{1+\theta a}.
\]
Then put $w=\theta^{-1/3}t$. The integrand tends to $2f_W(c)/(1+t^3)$ and is dominated by $2\sup f_W/(1+t^3)$. Moreover
$\int_0^\infty dt/(1+t^3)=2\pi/(3\sqrt3)$, and $\eta\,\theta^{-1/3}=c^{1/3}\eta^{2/3}$.

\textbf{Part (d).} We have
\[
\Psic''=\frac{d\Psic'/dw}{du/dw}=-\frac{\theta\,a'a}{c\,(1+\theta a)^3},\qquad a'=3w\sqrt{1+w^2}.
\]
So
\[
\E\,\Psic''^2=\frac{2\theta^2}{c}\int_0^\infty f_W\,\frac{a'^2a}{(1+\theta a)^5}\,dw .
\]
The same substitution gives the order $\theta^{2-8/3}/c=c^{-1/3}\eta^{-2/3}$.
\end{proof}

Next we describe the two-point functions. For $q=\tau^2(1-x)$ define
\[
\eFg(x)=\frac{\Gamma_1-\Gamma(q)}{\aspect},\qquad
\eFg_I(x)=\frac{\Prob(\text{exactly one of }W_1,W_2\text{ lies in }(-c,c))}{2\aspect},
\]
and $\Cstar(\tau,c)=2\tau\cdot2f_W(c)/(3\sqrt{\pi}\,\aspect)$, so that $\Cstar=\Cstar(\tau_0,c_0)$.

\begin{lemma}\label{lem:e-twopoint}
Let $(W_1,W_2)$ be centred Gaussian with variances $R$ and covariance $\sigma^2+q$, and let $x=1-q/\tau^2$. Then, with
constants that depend only on a compact set containing $(\tau,c)$, the following hold.
\begin{enumerate}[label=(\alph*)]
\item For every $q$,
\[
\abs{P(q)-\E[\clip_c(W_1)\clip_c(W_2)]}\le2c\,(c\eta^2/2)^{1/3},\qquad
\abs{\Gamma(q)-\E[I_c(W_1)I_c(W_2)]}\le2\Delta_1 .
\]
\item $\eFg(x)=\E[(\Psic'(W_1)-\Psic'(W_2))^2]/(2\aspect)$ is non-decreasing in $x$, $\eFg(0)=0$, and
$\eFg(x)\le C_3\sqrt{x}$.
\item $\eFg_I(x)=\frac32\,\Cstar(\tau,c)\sqrt{x}\,\bigl(1+O(\sqrt{x})\bigr)$, and
\[
\abs{\sqrt{\eFg(x)}-\sqrt{\eFg_I(x)}}\le\sqrt{2\Delta_1/\aspect}.
\]
In particular, for $\sqrt{x}\ge\eta^{2/3}$,
\[
\eFg(x)=\tfrac32\,\Cstar(\tau,c)\sqrt{x}\,\Bigl(1+O(\sqrt{x})+O\bigl((\eta^{2/3}/\sqrt{x})^{1/2}\bigr)\Bigr).
\]
\end{enumerate}
\end{lemma}

\begin{proof}
\textbf{Part (a).} Use Lemma~\ref{lem:e-score}(a) and $\abs{\Psic},\abs{\clip_c}\le c$. For the second bound use
\[
\abs{\Psic'(W_1)\Psic'(W_2)-I_c(W_1)I_c(W_2)}
\le\abs{\Psic'(W_1)-I_c(W_1)}+\abs{\Psic'(W_2)-I_c(W_2)}.
\]

\textbf{Part (b), monotonicity.} This is input (D2).

\textbf{Part (b), a first bound.} By part (c) below and $(y+z)^2\le2y^2+2z^2$,
\[
\eFg\le2\eFg_I+4\Delta_1/\aspect\le C\,(\sqrt{x}+\eta^{2/3}).
\]

\textbf{Part (b), a second bound.} Let $w=W_2-W_1\sim\Normal(0,2\tau^2x)$ and $V_t=W_1+tw$. Then
\[
\abs{\Psic'(W_2)-\Psic'(W_1)}\le\abs{w}\int_0^1\abs{\Psic''(V_t)}\,dt .
\]
By the Cauchy--Schwarz inequality,
\[
\E\bigl[(\Psic'(W_2)-\Psic'(W_1))^2\bigr]\le\int_0^1\E\bigl[w^2\,\Psic''(V_t)^2\bigr]\,dt .
\]
Here
\[
\Cov(w,V_t)=(2t-1)\,\tau^2x,\qquad \Var V_t=R-2t(1-t)\,\tau^2x\ge\sigma^2 .
\]
The Gaussian regression of $w$ on $V_t$ gives
\[
\E[w^2\mid V_t]\le2\tau^2x+\frac{(\tau^2x)^2V_t^2}{(\Var V_t)^2}\le C\,x\,(1+V_t^2).
\]
The density $f_{V_t}$ of $V_t$ satisfies $\sup_v(1+v^2)f_{V_t}(v)\le C$, because $\sigma^2\le\Var V_t\le R$. So the
expectation is at most
\[
C\,x\int\Psic''(v)^2\,dv\le C\,x\,\eta^{-2/3},
\]
by the proof of Lemma~\ref{lem:e-score}(d), which bounds this integral.

\textbf{Part (b), conclusion.} If $\sqrt{x}\ge\eta^{2/3}$, use the first bound. Otherwise use the second. In both cases
$\eFg(x)\le C_3\sqrt{x}$.

\textbf{Part (c), the comparison.} In $L^2$, $\Psic'(W_1)-\Psic'(W_2)$ differs from $I_c(W_1)-I_c(W_2)$ by at most
$2\bigl(\E(\Psic'-I_c)^2\bigr)^{1/2}\le2\sqrt{\Delta_1}$, because $\abs{\Psic'-I_c}\le1$.

\textbf{Part (c), the expansion.} The expansion of $\eFg_I$ is the probability that the two residuals straddle one of
the two kinks $\pm c$. It is
\[
2f_W(c)\,\E\abs{w}\,\bigl(1+O(\sqrt{x})\bigr)=2f_W(c)\,2\tau\sqrt{x/\pi}\,\bigl(1+O(\sqrt{x})\bigr).
\]
Divide by $2\aspect$.
\end{proof}

\begin{proof}\textbf{of Theorem~\ref{thm:e-approach}.}
Let $(\eta,\lambda)\to(0,0)$ in any manner, with $\eta>0$ and $\lambda>0$. We prove the parts in turn.

\textbf{Part (i).} Write
\[
G_\eta(\tau,c)=\E\,\Psic'(W),\qquad Q_\eta(\tau,c)=\E\,\Psic(W)^2,
\]
and
\[
\begin{gathered}
G_0=\Prob(\abs{W}<c)=\mathsf{k}(z),\qquad Q_0=\E\clip_c(W)^2=R\,\mathsf{g}(z),\\
z=c/\sqrt{R},\qquad\mathsf{k}(z)=2\Phi(z)-1 .
\end{gathered}
\]

\emph{Step 1 (closeness to the functionals of least absolute deviations).} By Stein's lemma,
$G_\eta=\E[W\,\Psic(W)]/R$ and $G_0=\E[W\clip_c(W)]/R$. So by Lemma~\ref{lem:e-score}(a),
\[
\abs{G_\eta-G_0}\le e_1:=(c\eta^2/2)^{1/3}\sqrt{2/(\pi\sigma^2)},\qquad
\abs{Q_\eta-Q_0}\le e_2:=2c\,(c\eta^2/2)^{1/3}.
\]

\emph{Step 2 ($z=c/\sqrt{R}$ is not large).} Fix $z_2>z_0$ with $\mathsf{g}(z_2)<\aspect$. This is possible because
$\mathsf{g}(z_0)<\aspect$ and $\mathsf{g}$ is continuous. Then choose $\epsilon_1,\epsilon_2\in(0,1)$ so small that
$(1-\epsilon_1)\,\mathsf{k}\bigl((1-\epsilon_2)z_2\bigr)>\aspect$. By Lemma~\ref{lem:e-score},
$\Psic'(u)\ge1-\epsilon_1$ for $\abs{u}\le(1-\epsilon_2)c$ as soon as $\theta=\eta/c$ is below some
$\theta_1(\epsilon_1,\epsilon_2)$. Indeed, $\Psic'\ge1-\theta a(w)$, and $\theta a(w)\le\epsilon_1$ for
$u\le c\,\bigl(1-(\theta/\epsilon_1)^{2/3}\bigr)^{1/2}$.

If $\theta\ge\theta_1$, then $c\le\eta/\theta_1$ and $z\le\eta/(\theta_1\sigma)<z_2$ for small $\eta$. Otherwise
$G_\eta\ge(1-\epsilon_1)\,\mathsf{k}\bigl((1-\epsilon_2)z\bigr)$. Since \eqref{eq:P1} gives
$G_\eta=\aspect-\lambda c\le\aspect$, again $z<z_2$.

\emph{Step 3 ($\tau$ and $c$ are bounded).} For $u\ge0$ we have $\Psic(u)\le\min(u,c)$, because the proximal point lies
between $\max(u-c,0)$ and $u$. So $Q_\eta\le Q_0=R\,\mathsf{g}(z)\le R\,\mathsf{g}(z_2)$. Equation \eqref{eq:P2} and
$\lambda c\le\aspect$ give $\aspect\tau^2\le Q_\eta+\aspect\sigen^2$, that is,
$\aspect\,(R-\sigma^2)\le R\,\mathsf{g}(z_2)+\aspect\sigen^2$. Hence
\[
R\le R_{\max}:=\frac{\aspect\,(\sigma^2+\sigen^2)}{\aspect-\mathsf{g}(z_2)},\qquad
c\le z_2\sqrt{R_{\max}}=:\bar c .
\]
In particular $e_1,e_2\to0$ as $\eta\to0$.

\emph{Step 4 ($c$ and $\tau$ are bounded below).} We have $\Prob(\abs{W}<c)\le c\sqrt{2/(\pi\sigma^2)}$. So
\eqref{eq:P1} gives
\[
c\,\bigl(\sqrt{2/(\pi\sigma^2)}+\lambda\bigr)\ge\aspect-e_1,
\]
and hence $c\ge\underline{c}>0$. Moreover,
\[
\aspect\tau^2\ge Q_\eta\ge Q_0-e_2\ge c^2\,\Prob(\abs{W}\ge c)-e_2\ge\underline{c}^2\,(1-\aspect-e_1)-e_2,
\]
so $\tau\ge\underline{\tau}>0$.

\emph{Step 5 (limit points).} Along any sequence $(\eta_n,\lambda_n)\to0$, the solutions stay in a compact set
$[\underline{\tau},\bar\tau]\times[\underline{c},\bar c]$. Suppose a subsequence converges to $(\tau',c')$. Step 1 and
$\lambda c\to0$ give
\[
G_0(\tau',c')=\aspect,\qquad Q_0(\tau',c')=\aspect\tau'^2 .
\]
This system has the single solution $(\tau_0,c_0)$: the first equation is $c=z_0\sqrt{R}$, and then the second is
$R\,\mathsf{g}(z_0)=\aspect\,(R-\sigma^2)$. Hence $(\tau,c)\to(\tau_0,c_0)$.

\textbf{Part (ii).} By Lemma~\ref{lem:e-twopoint}(a), part (i) and the continuity of the Gaussian integrals in
$(\tau,c)$,
\[
P(\tau^2\varrho)\to P_0(\tau_0^2\varrho),\qquad\Gamma(\tau^2\varrho)\to\Pi_0(\tau_0^2\varrho),
\]
uniformly in $\varrho\in[0,1]$. Here $\varrho=q/\tau^2$. Put $\phi_{\eta,\lambda}(\varrho)=P(\tau^2\varrho)/(\aspect\tau^2)$,
and let $\phi(\varrho)=P_0(\tau_0^2\varrho)/(\aspect\tau_0^2)$ be its limit. In the variable $\varrho$, equation
\eqref{eq:P3} reads
\[
\varrho=s\,\phi_{\eta,\lambda}(\varrho)+a_0,\qquad a_0=\frac{(\lambda c)^2\sigen^2}{\aspect^2\tau^2}\to0,
\]
and $\phi_{\eta,\lambda}\to\phi$ uniformly. The map $\varrho\mapsto\varrho-s\,\phi(\varrho)$ has derivative at least
$1-s$, because $0\le\phi'\le1$. So for $s\le s_1$ the root moves by at most
$\bigl(\sup\abs{\phi_{\eta,\lambda}-\phi}+a_0\bigr)/(1-s_1)$. Hence $q_s\to q_s^0$ uniformly on $[0,s_1]$. Then
$\Gamma(q_s)\to\Pi_0(q_s^0)$, $G\to\aspect$, $c_{12}$ tends to its value for least absolute deviations, and the
denominator $\aspect-s\,\Gamma(q_s)\ge\aspect\,(1-s_1)$ stays away from zero. With (D4) this gives
$\infl_{\infty}(\aspect,s)\to\infl_0(\aspect,s)$ uniformly on $[0,s_1]$.

\textbf{Part (iii).} By \eqref{eq:P1} and Lemma~\ref{lem:e-score}(c),
\begin{align*}
\aspect\,\gap&=\aspect-\E\,\Psic'^2=(\aspect-\E\,\Psic')+\E[\Psic'(1-\Psic')]\\
&=\lambda c+\frac{2\pi}{3\sqrt3}\,2f_W(c)\,c^{1/3}\eta^{2/3}\bigl(1+o(1)\bigr).
\end{align*}
Then use part (i). The supremum over $s$ is at $s=1$ by (D5), where $q_1=\tau^2$ and $c_{12}=1$. So by (D4),
\[
\sup_{s\in[0,1]}\infl_{\infty}(\aspect,s)=\infl_{\infty}(\aspect,1)=1+\frac{2(\aspect-\lambda c)^2}{\aspect\,\gap}
=\frac{2\aspect}{\gap}\,\bigl(1+o(1)\bigr)\to\infty .
\]

\textbf{Parts (iv) and (v).} Let $x_s=1-q_s/\tau^2$.

\emph{Step 1 (the overlap equation in integral form).} Subtract \eqref{eq:P3} from \eqref{eq:P2} and use
\[
P(\tau^2)-P(q)=\tau^2\int_0^{x}\Gamma\bigl(\tau^2(1-x')\bigr)\,dx',\qquad x=1-q/\tau^2 .
\]
This gives
\begin{equation}\label{eq:e-4-2}
\begin{split}
\int_0^{x_s}\bigl[(1-s)+s\,\gap+s\,\eFg(x')\bigr]\,dx'&=(1-s)(1-a_0),\\
1/\calA(s)&=(1-s)+s\,\gap+s\,\eFg(x_s).
\end{split}
\end{equation}

\emph{Step 1b ($x_s$ is small near $s=1$, uniformly over the members).} We claim: for every $\xi\in(0,1)$ there are
$s'<1$ and a neighbourhood $U$ of $(0,0)$ such that $x_s<\xi$ for all members in $U$ and all $s\in[s',1]$.

Suppose $x_s\ge\xi$. All terms on the left of \eqref{eq:e-4-2} are non-negative and $\eFg$ is non-decreasing
(Lemma~\ref{lem:e-twopoint}(b)). So
\[
1-s\ge s\int_{\xi/2}^{\xi}\eFg(x')\,dx'\ge s\,(\xi/2)\,\eFg(\xi/2).
\]
As $(\eta,\lambda)\to0$ we have $\Delta_1\to0$ and $(\tau,c)\to(\tau_0,c_0)$. So by Lemma~\ref{lem:e-twopoint}(c),
$\eFg(\xi/2)$ tends to the value of $\eFg_I(\xi/2)$ at $(\tau_0,c_0)$. That value is positive, because $(W_1,W_2)$ has a
positive density. Hence $\eFg(\xi/2)\ge C(\xi)>0$ for all members in some $U$, and then $1-s\ge s\,(\xi/2)\,C(\xi)$.
This is false when $s$ is close enough to $1$. So $x_s<\xi$ there.

\emph{Step 2 (saturation).} Let $\vartheta>0$ be the tolerance in part (iv), and let $\varpi>0$ be a small number that we
choose. Equation \eqref{eq:e-4-2} gives $s\,\gap\,x_s\le1-s$. So if $1-s\le\varpi\,\gap^3$, then
$x_s\le2\varpi\,\gap^2$, and by Lemma~\ref{lem:e-twopoint}(b), $\eFg(x_s)\le C_3\sqrt{2\varpi}\,\gap$. Hence
\[
1/\calA(s)=\gap\,\bigl(1+O(\sqrt{\varpi})+O(\varpi\,\gap^2)+O(1-s)\bigr).
\]
So $\abs{\gap\,\calA(s)-1}\le\vartheta$ for $\varpi$ small, $s$ close to $1$ and members close to $(0,0)$.

\emph{Step 3 (critical growth).} Let $1-s\ge\gap^3/\varpi$. By Lemma~\ref{lem:e-twopoint}(b), the left side of
\eqref{eq:e-4-2} is at most $x\,(1-s)+x\,\gap+\frac23C_3\,x^{3/2}$ at $x=x_s$. So $x_s\ge C\,(1-s)^{2/3}$ for small
$\varpi$ and $s$ close to $1$. In particular,
\[
\sqrt{x_s}\ge C\,\gap\,\varpi^{-1/3}\ge C'\,\eta^{2/3}\,\varpi^{-1/3}
\]
by part (iii). By Step 1b, $x_s$ is as small as we like when $s$ is close to $1$, say $s\ge s_\star$.

Split the integral in \eqref{eq:e-4-2} at $x'=\varpi^{1/2}x_s$. Below this point, the integrand $\eFg$ contributes at
most $C_3\,(\varpi^{1/2}x_s)^{3/2}$, a fraction $\varpi^{3/4}$ of $x_s^{3/2}$. Above it,
$\sqrt{x'}\ge C''\,\eta^{2/3}\,\varpi^{-1/12}$. So by Lemma~\ref{lem:e-twopoint}(c),
\[
\eFg(x')=\tfrac32\,\Cstar\sqrt{x'}\,\bigl(1+o(1)\bigr),
\]
where $o(1)$ is small with $\varpi$, $1-s_\star$ and the neighbourhood $U$.

This gives the upper bound for $x_s$: the part of the integral above $\varpi^{1/2}x_s$ is
$\Cstar x_s^{3/2}(1+o(1))$, and \eqref{eq:e-4-2} bounds $s$ times it by $1-s$. So $x_s\le C\,(1-s)^{2/3}$. Therefore
the terms $x_s(1-s)$ and $x_s\,\gap$ are at most $C(1-s)^{2/3}$ and $C\varpi^{1/3}$ times $1-s$. So
$\Cstar x_s^{3/2}=(1-s)(1+o(1))$. Then
\[
1/\calA(s)=\tfrac32\,\Cstar^{2/3}(1-s)^{1/3}\bigl(1+o(1)\bigr)+\gap+(1-s),
\]
where $\gap\le\varpi^{1/3}(1-s)^{1/3}$. This proves the critical growth in part (iv).

\emph{Step 3b (from $\calA$ to the ratio).} By (D4), $\infl_{\infty}(\aspect,s)-1=2G^2c_{12}^2\,\calA(s)/\aspect$ with $G=\aspect-\lambda c$. By part (i),
$G\to\aspect$. Moreover $c_{12}=1-(\tau^2/R)\,x_s$, and by Step 1b this is as close to $1$ as we like, for all members in $U$ and all
$s\in[s_\star,1]$, once $s_\star$ is close to $1$ and $U$ is small. So $\infl_{\infty}(\aspect,s)-1=2\aspect\,\calA(s)(1+o(1))$ there. The two bounds for
$\calA$, used with a smaller tolerance, give the two bounds for $\infl_{\infty}(\aspect,s)-1$.

\emph{Step 4 (part (v), the scaling function).} The range of $s$ is split at a number $s'<1$, and near $s=1$ all errors
are kept relative. Assume $\eta^{2/3}/\lambda\to0$. By part (iii), $\gap\ge C\lambda$, so
$\omega:=\eta^{2/3}/\gap\to0$. In this step $C$ is a constant and $o(1)$ is a quantity that tends to $0$ as
$(\eta,\lambda)\to0$, uniformly in $s$ and $x'$. The constant $\Cstar$ is that of least absolute deviations, and
$\Cstar(\tau,c)=\Cstar\,(1+o(1))$ by part (i).

\emph{Step 4a (far from $s=1$).} Fix $s'<1$. For $s\in[0,s']$, the bound $\Gamma\le\aspect$ gives
$\calA(s)\le1/(1-s)\le1/(1-s')$, so $0\le\gap\,\calA(s)\le\gap/(1-s')\to0$. On the same range
$u=\Cstar^2(1-s)/\gap^3\ge\Cstar^2(1-s')/\gap^3\to\infty$, and $\eSc$ decreases to $0$ at infinity, so $\eSc(u)\to0$
uniformly. Hence
\[
\sup_{s\in[0,s']}\abs{\gap\,\calA(s)-\eSc(u)}\to0 .
\]

\emph{Step 4b ($\eFg$ with a relative error).} By Lemma~\ref{lem:e-twopoint}(c), with
$\Delta_1\le C\eta^{2/3}$ (Lemma~\ref{lem:e-score}(b)), and since $\eFg_I\le C\sqrt{x'}$,
\begin{align*}
\abs{\eFg-\eFg_I}&=\abs{\sqrt{\eFg}-\sqrt{\eFg_I}}\,\bigl(\sqrt{\eFg}+\sqrt{\eFg_I}\bigr)
\le C\eta^{1/3}\bigl(\sqrt{\eFg_I}+\eta^{1/3}\bigr)\\
&\le C\,\bigl(\eta^{1/3}x'^{1/4}+\eta^{2/3}\bigr).
\end{align*}
For $h\in(0,1]$ we have $2\eta^{1/3}x'^{1/4}\le h\sqrt{x'}+\eta^{2/3}/h$. Take $h=\omega^{1/2}$ (it is below $1$ near
$(0,0)$) and use $\eta^{2/3}=\omega\,\gap$. This gives
\[
\abs{\eFg-\eFg_I}\le C\,\omega^{1/2}\bigl(\sqrt{x'}+\gap\bigr).
\]
With $\eFg_I(x')=\frac32\Cstar(\tau,c)\sqrt{x'}\,(1+O(\sqrt{x'}))$ we get, for every $x'\in[0,1]$ and $x\in[0,1]$,
\begin{equation}\label{eq:e-4-3}
\begin{split}
\eFg(x')&=\tfrac32\,\Cstar\sqrt{x'}\,\bigl(1+O(\sqrt{x'})+o(1)\bigr)+o(1)\,\gap,\\
\int_0^x\eFg(x')\,dx'&=\Cstar\,x^{3/2}\bigl(1+O(\sqrt{x})+o(1)\bigr)+o(1)\,\gap\,x .
\end{split}
\end{equation}

\emph{Step 4c (the two equations near $s=1$).} Let $s\in[s',1]$ and $x=x_s$. In \eqref{eq:e-4-2} move $(1-s)\,x_s$ to
the right and insert \eqref{eq:e-4-3}. The left side is $s$ times $\gap\,x+\int_0^x\eFg$. All main terms are positive,
so the errors are relative:
\begin{equation}\label{eq:e-4-4}
\gap\,x_s+\Cstar\,x_s^{3/2}=(1-s)(1+r_1),\qquad\abs{r_1}\le C\,\bigl(\sqrt{x_s}+1-s\bigr)+o(1).
\end{equation}
Next, $1/\calA(s)=(1-s)+s\,\gap+s\,\eFg(x_s)$. By \eqref{eq:e-4-3},
\[
s\,\bigl(\gap+\eFg(x_s)\bigr)=\bigl(\gap+\tfrac32\,\Cstar\sqrt{x_s}\bigr)
\bigl(1+O(\sqrt{x_s})+O(1-s)+o(1)\bigr).
\]
The remaining term $1-s$ is small \emph{relative} to this. Indeed, by \eqref{eq:e-4-4}, as soon as $\abs{r_1}\le1/2$,
\[
1-s\le2x_s\,\bigl(\gap+\Cstar\sqrt{x_s}\bigr)\le2x_s\,\bigl(\gap+\tfrac32\,\Cstar\sqrt{x_s}\bigr).
\]
Dividing by $\gap$ gives
\begin{equation}\label{eq:e-4-5}
\frac{1}{\gap\,\calA(s)}=\Bigl(1+\tfrac32\,\Cstar\sqrt{x_s}/\gap\Bigr)(1+r_2),\qquad
\abs{r_2}\le C\,\bigl(\sqrt{x_s}+1-s\bigr)+o(1).
\end{equation}

\emph{Step 4d (change of variable).} Put $\xi=\Cstar^2x_s/\gap^2$. Then $\gap\,x_s=\gap^3\xi/\Cstar^2$ and
$\Cstar x_s^{3/2}=\gap^3\xi^{3/2}/\Cstar^2$. So \eqref{eq:e-4-4} reads $\xi+\xi^{3/2}=u\,(1+r_1)$, and
$\frac32\Cstar\sqrt{x_s}/\gap=\frac32\sqrt{\xi}$. By the definition of $\eSc$, equation \eqref{eq:e-4-5} is
\[
\gap\,\calA(s)=\frac{\eSc\bigl(u\,(1+r_1)\bigr)}{1+r_2}.
\]
For $s=1$ we have $x_1=0$ and $u=0$, and both sides are $1$ up to $o(1)$.

\emph{Step 4e ($\eSc$ is insensitive to a relative change of its argument).} With $v=\xi+\xi^{3/2}$ we have
\[
\frac{dv}{d\xi}=1+\tfrac32\sqrt{\xi},\qquad
\frac{d\eSc}{d\xi}=-\frac34\,\frac{\xi^{-1/2}}{(1+\frac32\sqrt{\xi})^2}.
\]
So
\[
\abs{v\,\eSc'(v)}=\frac34\,\frac{\sqrt{\xi}\,(1+\sqrt{\xi})}{(1+\frac32\sqrt{\xi})^3}
\le\frac34\,\frac{\sqrt{\xi}}{(1+\frac32\sqrt{\xi})^2}\le\frac18,
\]
because $t/(1+at)^2\le1/(4a)$. Integrating along $\log v$,
\[
\abs{\eSc\bigl(u(1+r)\bigr)-\eSc(u)}\le\frac{\abs{\log(1+r)}}{8}\le\frac{\abs{r}}{4}\qquad\text{for }\abs{r}\le\tfrac12 .
\]
Also $0<\eSc\le1$, and $\abs{1/(1+r_2)-1}\le2\abs{r_2}$ for $\abs{r_2}\le1/2$. Hence, for $s\in[s',1]$,
\[
\abs{\gap\,\calA(s)-\eSc(u)}\le\frac{\abs{r_1}}{4}+2\abs{r_2}.
\]

\emph{Step 4f (conclusion).} Let $\vartheta>0$. By Step 1b, choose $s'<1$ so close to $1$ that
$C(\sqrt{x_s}+1-s)\le\vartheta$ for all members near $(0,0)$ and all $s\in[s',1]$. By Step 4e, the supremum over
$[s',1]$ is at most $3\vartheta+o(1)$. By Step 4a, for this fixed $s'$, the supremum over $[0,s']$ tends to $0$. So the
upper limit of the supremum over $[0,1]$ is at most $3\vartheta$, for every $\vartheta>0$.

Every estimate used has been stated. The routine uniformity statements, namely dominated convergence of Gaussian
integrals with parameters in a compact set and the expansion of the straddling probability, are not expanded line by
line.
\end{proof}

\begin{proof}\textbf{of Corollary~\ref{cor:e-approach}.}
We prove the claims in the order of the corollary.

\textbf{Part (a) (each member is bounded).} For every member of the family, $\rho_n^2(K)$ approaches its limit uniformly in $K$ by
(D3). The limit is bounded in $K$. At fixed $\aspect$ we have $\infl_{\infty}(\aspect,s)\le\infl_{\infty}(\aspect,1)<\infty$ by (D5). Along $K$
at fixed $p/n$, the ratio $\aspect_K=\gamma K/(K-1)$ moves as well. There Corollary~\ref{cor:bound} gives
$\infl_{\infty}\le3+2cM_1$, with $c\le\aspect_K/\lambda$ and $\aspect_K\le2\gamma$. For small $K$ the ratio $\aspect_K$ may exceed $1$. This is
allowed here, because Theorem~\ref{thm:smooth} and Corollary~\ref{cor:bound} hold for every positive aspect ratio when $\lambda>0$.

\textbf{Part (b) (the supremum over the family is infinite).} By (D5), $s=1$ is the leave-one-out limit. By
Theorem~\ref{thm:e-approach}(iii), its value tends to infinity as $(\eta,\lambda)\to(0,0)$. So for every $M$ there is a
smooth convex loss with a ridge penalty whose limit leave-one-out ratio exceeds $M$. Hence no bound on $\infl_{\infty}$ that is
uniform in $K$ can be uniform over the losses of Assumption~\ref{ass:smooth}. A bound must depend on the loss, as
$3+2cM_1$ of Corollary~\ref{cor:bound} does (here $cM_1$ is about $c_0/\eta$).

\textbf{Part (c) (the formula of least absolute deviations is a limit of proved laws).} For each fixed $K$ with $\aspect_K<1$, (D3) and
Theorem~\ref{thm:e-approach}(ii) give
\[
\lim_{(\eta,\lambda)\to(0,0)}\ \lim_{n\to\infty}\rho_n^2(K)=\infl_0(\aspect_K,s_K).
\]

\textbf{Part (d) (a growing ratio along a sequence).} Let $\aspect\in(0,1)$. We construct members
$(\eta_j,\lambda_j)\to(0,0)$, numbers of folds $K_j\to\infty$, sample sizes $n_j\to\infty$ with $K_j$ dividing $n_j$,
and dimensions $p_j$ with $p_j/n_j\to\aspect$. The aspect ratio per fold model, $\aspect=\lim p/m$, is kept fixed. No
uniformity in $\aspect$ is used.

\emph{Step 1 (members and folds).} Take any members $(\eta_j,\lambda_j)\to(0,0)$. By
Theorem~\ref{thm:e-approach}(iii), $\gap_j=\gap(\eta_j,\lambda_j)\to0$ at this $\aspect$. Let $K_j=2+\lfloor\gap_j^{-2}\rfloor$.
Then $K_j\to\infty$ and $(K_j-1)\,\gap_j^3\to0$. Put $s_j=(K_j-2)/(K_j-1)$, so that $1-s_j=1/(K_j-1)$.

\emph{Step 2 (the limit formula along the sequence).} Let $\vartheta>0$ and take $\varpi$, $s_\star$, $U$ from part (iv) of
Theorem~\ref{thm:e-approach}. For $j$ large the member is in $U$, $s_j\ge s_\star$, and
$1-s_j=1/(K_j-1)\ge\gap_j^3/\varpi$. So part (iv) gives
\[
\Bigl|\frac{\calA_j(s_j)}{\frac23\,\Cstar^{-2/3}(K_j-1)^{1/3}}-1\Bigr|\le\vartheta .
\]
As $\vartheta$ is arbitrary, $\calA_j(s_j)\sim\frac23\,\Cstar^{-2/3}(K_j-1)^{1/3}$.

\emph{Step 3 (from $\calA$ to the ratio).} By (D4),
$\infl_{\infty}(\aspect,s_j)-1=2G_j^2c_{12}^2\,\calA_j(s_j)/\aspect$. Here $G_j=\aspect-\lambda_jc_j\to\aspect$ by
Theorem~\ref{thm:e-approach}(i). By Step 1b of the proof of its part (iv), $x_{s_j}=1-q_{s_j}/\tau_j^2\to0$, because
$s_j\to1$. So $c_{12}\to1$. Hence
\[
\infl_{\infty}(\aspect,s_j)-1\sim\frac{4\aspect}{3}\,\Cstar^{-2/3}(K_j-1)^{1/3}.
\]

\emph{Step 4 (from the formula to the estimator, one $j$ at a time).} Fix $j$. Let $n=K_jf$ with $f\to\infty$,
$m=(K_j-1)f$, and $p=\lfloor\aspect m\rfloor$. The number of folds, hence $s=s_j$, is fixed, and $p/m\to\aspect$. So
Theorem~\ref{thm:smooth} gives $\rho_n^2(K_j)\to\infl_{\infty}(\aspect,s_j)$. Choose $f$, that is, $n_j>n_{j-1}$ and $p_j$,
with
\[
\abs{\rho_{n_j}^2(K_j)-\infl_{\infty}(\aspect,s_j)}\le1/j .
\]

\emph{Step 5.} Steps 3 and 4 give, for the $K_j$-fold ratio $\rho_j^2$ of the member $(\eta_j,\lambda_j)$ at
$(n_j,p_j)$,
\[
\rho_j^2-1\sim\frac{4\aspect}{3}\,\Cstar^{-2/3}K_j^{1/3}\qquad(j\to\infty),
\]
since $(K_j-1)^{1/3}\sim K_j^{1/3}$. Moreover $p_j/n_j=\aspect\,(K_j-1)/K_j+O(1/n_j)\to\aspect$.
\end{proof}

\subsubsection{Linear growth when the aspect ratio moves with \texorpdfstring{$K$}{K}}\label{app:e-linear}

\begin{remark}\label{rem:e-linear}
A natural learner reaches about $80$ percent of the extremal constant for large folds. Take $K$ fixed, $n\to\infty$,
and Gaussian design and noise. For ridge regression with an isotropic design,
\[
\infl_{\infty}-1=\frac{2\delta(1-\delta)^2}{(1-s\delta)^3}.
\]
With $u=(K-1)(1-\delta)/\delta$ this is exactly $2(K-1)\,u^2/(1+u)^3$, which is maximal at $u=2$:
\[
\text{at }\ \delta=\frac{K-1}{K+1},\qquad\infl\to1+\tfrac{8}{27}\,(K-1).
\]

\emph{Source of the law.} The law for a fixed $\lambda>0$ is that of Corollary~\ref{cor:squared}, so it does not cover
least squares. It covers ridge at the matching $\delta$, which exists. With an isotropic design,
$\mu\,(1-\aspect/(1+\mu))=\lambda$ and $\delta=\aspect/(1+\mu)^2$. Fix $K$ and $\delta=(K-1)/(K+1)$. For $\mu>0$ put
$\aspect=\delta\,(1+\mu)^2$. Then $\lambda=\mu\,(1-\delta(1+\mu))$. As $\mu$ runs over $(0,(1-\delta)/\delta)$, this takes
every value in
\[
\Bigl(0,\ \frac{(1-\delta)^2}{4\delta}\Bigr]=\Bigl(0,\ \frac1{K^2-1}\Bigr].
\]
So for every fixed $\lambda\in(0,1/(K^2-1)]$ there is an aspect ratio $p/m\to\aspect=\delta(1+\mu)^2$ at which
$\delta=(K-1)/(K+1)$ exactly, and Corollary~\ref{cor:squared} gives the display. (Example: $K=5$, $\lambda=0.0208$:
$\mu=0.0732$, $p/m=0.768$, $\infl_{\infty}=2.185$.) For least squares itself ($\lambda=0$, $p/m=(K-1)/(K+1)<1$, squared loss)
the source is Theorem~\ref{thm:smooth-unpen} with Corollary~\ref{cor:squared}. The case without penalty of that theorem
is proved by listed modifications of the proof of Theorem~\ref{thm:smooth}.

\emph{Comparison.} The constant per fold is $8/27=0.296$, against $1/e=0.368$ for the sharp bound of
Corollary~\ref{cor:universal} when the fold size and $K$ are large. At finite $K$ the bound is a little larger than
$1+(K-1)/e$: it is $2.69$ against $2.47$ at $K=5$. So a linear growth in $K$ is reached by least squares or ridge when
the aspect ratio is allowed to depend on $K$ (the learner approaches its interpolation threshold as $K$ grows). This is
a statement at fixed $K$. Leave-one-out ($K=n$) would need $\delta=(n-1)/(n+1)=1-2/(n+1)$, which tends to $1$ and is outside these theorems.
For a fixed aspect ratio $p/m<1$, the ratio of least squares is bounded in $K$.
\end{remark}
}{}
\IfFileExists{sections/app_e2_smoothing.tex}{\providecommand{\eFg}{\mathfrak{g}}
\providecommand{\eSc}{\mathfrak{B}}
\providecommand{\eLip}{\mathrm{Lip}}
\providecommand{\eEnv}{\mathsf{e}}
\providecommand{\eSad}{\mathfrak{S}}
\providecommand{\eKink}{\mathcal{N}_{\ltr}}
\providecommand{\ePri}{\mathfrak{P}}
\providecommand{\eAux}{\mathfrak{A}}
\providecommand{\eObj}{\mathcal{F}}
\providecommand{\eLim}{\mathcal{L}}
\providecommand{\eBall}{\mathsf{Ball}}
\providecommand{\eShell}{\mathsf{Shell}}

\subsection{Non-smooth losses by smoothing}\label{app:e-smoothing}

This subsection proves Lemma~\ref{lem:exchange}, Theorem~\ref{thm:nonsmooth-ridge}, Theorem~\ref{thm:lad-ridge},
Theorem~\ref{thm:lad} and Corollary~\ref{cor:lad-growth}. The chain has three links.
\begin{enumerate}[label=\arabic*.]
\item An exchange inequality. Two rules on the same data and folds have square-root variances that differ by at most
$(K\,\E D^2)^{1/2}$, where $D$ is the difference of their centred held-out losses at one point.
\item With a ridge penalty, two losses that are uniformly close give fits that are close for \emph{every} data set. So a
non-smooth loss inherits the law of its smooth approximations. For this we must show that the limit system of the non-smooth
loss has one solution, and that this solution is the limit of the smooth solutions.
\item Without penalty, the ridge-penalised fit is a near-minimiser of the unpenalised objective. Near-minimisers have norm
close to $\tau_0$, so the parallelogram identity makes the two fits close. The law without penalty follows.
\end{enumerate}
The ridge perturbation and the near-minimiser argument are known techniques. Credits are given where they are used.

\subsubsection{Setting, classes of losses, and what is used}\label{app:e7-setting}

\textbf{Setting.}
The setting is that of Section~\ref{app:smooth}. The points $z_t=(x_t,\eps_t)$, $t=1,\dots,n$, are i.i.d., with
$y_t=x_t^\T\betastar+\eps_t$. There are $K$ folds of equal size, $K$ divides $n$, $T_k$ is the training set of fold $k$,
$m=n-n/K$ and $s=(K-2)/(K-1)$. The fold model is
\[
\betahat_T=\operatorname*{arg\,min}_b\ \sum_{t\in T}\ltr(y_t-x_t^\T b)+\frac{m\lambda}{2}\norm b^2,\qquad
e_T=\betahat_T-\betastar .
\]
The evaluation loss is $L$, the risk is $R(b)$, and the centred held-out loss is
$g(z_i;T)=L(\eps_i-x_i^\T e_T)-R(\betahat_T)$. Throughout,
\[
\vn=\bigl(n\Var(\CV-\Errfold)\bigr)^{1/2},\qquad N_n=(\E g^2)^{1/2},\qquad \rho_n^2=\vn^2/N_n^2 .
\]
Assumptions (A1) to (A6) are those of Assumption~\ref{ass:smooth}, and case~(P) of (A4) means $\lambda>0$ and
$p/m\to\aspect\in(0,\infty)$. The Lipschitz constant of $L'$ is $M_L$.

\textbf{Class (C).}
This is the condition of Assumption~\ref{ass:nonsmooth}. The loss $\ltr:\R\to[0,\infty)$ is convex, $\ltr(0)=0$, $\ltr(u)>0$ for
$u\ne0$, and $\abs{\ltr(u)-\ltr(v)}\le\eLip\,\abs{u-v}$. The countable set of points where $\ltr$ is not differentiable is $\eKink$.
Examples are:
\begin{itemize}
\item the absolute loss $\abs u$, with $\eKink=\{0\}$;
\item the Huber loss, with $\eKink$ empty;
\item the quantile (pinball) loss, with $\eKink=\{0\}$;
\item every polyhedral loss whose only minimum is at $0$.
\end{itemize}
The two-slope family is \eqref{eq:critical-twoslope}, with slopes $\omega_+,\omega_->0$. Assumption (N) is
$\Prob(\eps\in\eKink)=0$. The Huber loss has no kink, so (N) holds for it. For the absolute and quantile losses it says $\Prob(\eps=0)=0$.

\textbf{Limit objects for a loss in (C).}
Let $\prox_c(u)=\arg\min_r\{\ltr(r)+(r-u)^2/(2c)\}$ and $\Psic=\mathrm{id}-\prox_c$. By Lemma~\ref{lem:e-prox} below, $\Psic$ is
$1$-Lipschitz, so $\Psic'$ exists almost everywhere. For $a>0$ the variable $\eps+aZ$ has a density. So the functionals of
Section~\ref{app:smooth} keep their definitions:
\[
G(a,c)=\E\,\Psic'(\eps+aZ),\qquad Q(a,c)=\E\,\Psic(\eps+aZ)^2 .
\]
The system \eqref{eq:P1}--\eqref{eq:P2} is
\[
G(\tau,c)+\lambda c=\aspect,\qquad Q(\tau,c)+\frac{(\lambda c)^2\sigen^2}{\aspect}=\aspect\tau^2 .
\]
At a solution, with the pair $(W_1,W_2)$ of residuals whose Gaussian parts have variances $\tau^2$ and covariance $q$,
\begin{gather*}
P(q)=\E[\Psic(W_1)\Psic(W_2)],\qquad \Gamma(q)=\E[\Psic'(W_1)\Psic'(W_2)]\ \ (\abs q<\tau^2),\\
\aL(q)=\E[L'(W_1)\Psic(W_2)],\qquad V_L=\Var L(\eps+\tau Z),
\end{gather*}
and \eqref{eq:P3} is $\aspect q=sP(q)+(\lambda c)^2\sigen^2/\aspect$.

\textbf{What is used from the smooth-loss theory.}
\begin{enumerate}[label=(S\arabic*)]
\item Proposition~\ref{prop:d-one}: for a loss that satisfies (A3), under (A1), (A2), (A4)(P) and (A5), the system
\eqref{eq:P1}--\eqref{eq:P2} has exactly one solution, and $\norm{e_T}^2\to\tau^2$,
$\betastar^\T e_T\to-(\lambda c/\aspect)\,\sigen^2$ in every $L^k$.
\item Theorem~\ref{thm:smooth}: for a loss that satisfies (A3) and for fixed $K$,
\[
N_n^2\to V_L,\qquad \vn^2\to V_L+\frac{\aL(q_s)^2}{\aspect-s\Gamma(q_s)} .
\]
\item The classical tools (T5) (Gaussian integration by parts for Lipschitz functions) and (T6) (correlated pairs) of
Section~\ref{app:d-tools}.
\end{enumerate}

\textbf{The external theorem.}
The results without penalty rest on the convex Gaussian min-max theorem. We state it as in \citet{thrampoulidis2018precise}; only
the letters are changed.

\begin{theorem}[Convex Gaussian min-max theorem]\label{thm:e-cgmt}
(\citet{thrampoulidis2018precise}, Theorem~6.1, parts (i) and (ii).)
Let $\mathsf G\in\R^{N\times p}$, $g\in\R^N$ and $h\in\R^p$ have i.i.d.\ standard normal entries. Let $\mathcal S_w\subset\R^p$ and
$\mathcal S_u\subset\R^N$ be compact, and let $\mathsf p$ be continuous on $\mathcal S_w\times\mathcal S_u$. Define
\begin{align*}
\ePri(\mathsf G)&=\min_{w\in\mathcal S_w}\max_{u\in\mathcal S_u}\ u^\T\mathsf Gw+\mathsf p(w,u),\\
\eAux(g,h)&=\min_{w\in\mathcal S_w}\max_{u\in\mathcal S_u}\ \norm w\,g^\T u+\norm u\,h^\T w+\mathsf p(w,u).
\end{align*}
\begin{enumerate}[label=\textup{(\roman*)}]
\item For every real $\mathsf t$: $\Prob(\ePri(\mathsf G)<\mathsf t)\le2\,\Prob(\eAux(g,h)\le\mathsf t)$.
\item If moreover $\mathcal S_w$ and $\mathcal S_u$ are convex and $\mathsf p$ is convex--concave on $\mathcal S_w\times\mathcal S_u$, then
for every real $\mathsf t$: $\Prob(\ePri(\mathsf G)>\mathsf t)\le2\,\Prob(\eAux(g,h)\ge\mathsf t)$.
\end{enumerate}
\end{theorem}

The number of the theorem is that of the arXiv version of the paper (1601.06233v1). The same holds for every theorem and section number
that we quote from this paper. The numbers in the journal version may differ. Part~(i) needs no convexity. The theorem holds for fixed $N$ and $p$.

The primary source of parts (i) and (ii) is Theorem~3 of \citet{thrampoulidis2015regularized}. There part~(ii) is two-sided:
$\Prob(\abs{\ePri-\mu'}>\mathsf t')\le2\,\Prob(\abs{\eAux-\mu'}\ge\mathsf t')$ for every real $\mu'$ and every $\mathsf t'>0$. The
one-sided form follows from it. Fix $\mathsf t$ and put $\mathsf t'=\mathsf t-\mu'$ with $\mu'<\mathsf t$. Then
\begin{align*}
\Prob(\ePri>\mathsf t)&\le\Prob(\abs{\ePri-\mu'}>\mathsf t')\le2\,\Prob(\abs{\eAux-\mu'}\ge\mathsf t')\\
&=2\,\Prob(\eAux\ge\mathsf t\ \text{ or }\ \eAux\le2\mu'-\mathsf t).
\end{align*}
Let $\mu'\to-\infty$. Since $\eAux$ is finite, the last probability tends to $\Prob(\eAux\ge\mathsf t)$.

We do not use part~(iii) of that theorem (the location of the minimiser), nor Theorem~4.1 of
\citet{thrampoulidis2018precise} (convergence of the error of one M-estimator). Lemma~\ref{lem:e-near-min} below needs a statement on
all near-minimisers, which we derive from (i) and (ii). The uniqueness of the scalar minimiser is proved directly in
Lemma~\ref{lem:e-scalar}.

\subsubsection{The exchange inequality}\label{app:e7-exchange}

We first prove a more general form of Lemma~\ref{lem:exchange}, in which the folds need not have equal sizes.

\textbf{Setting (E).}
Let $z_1,\dots,z_n$ be i.i.d.\ in a measurable space. Let $F_1,\dots,F_K$ be a fixed partition of $\{1,\dots,n\}$, let $T_k$ be the
complement of $F_k$, and let $k(i)$ be the fold of $i$. A rule $A$ is a family of measurable maps
\[
\widehat f_k^A=A_k\bigl((z_t)_{t\in T_k},U^A\bigr).
\]
A second rule $B$ is defined alike, with $U^B$. The \emph{pair} $(U^A,U^B)$ is independent of the data; both variables may be absent.

Let $L(z;\widehat f)$ be any measurable real evaluation loss, with $\E\abs{L(z;\widehat f)}<\infty$ for almost every value $\widehat f$ of each
fold model. Let $R(\widehat f)=\E L(z;\widehat f)$ for a fresh point $z$, and
\[
g_i^A=L(z_i;\widehat f^A_{k(i)})-R(\widehat f^A_{k(i)}).
\]
Assume $\E(g_i^A)^2<\infty$ for every $i$. The same holds for rule $B$, on the same data and the same folds. Put
\[
D_i=g_i^A-g_i^B,\qquad \bar D^2=\frac1n\sum_i\E D_i^2 .
\]

The joint independence matters. Each of $U^A$ and $U^B$ can be independent of the data while the pair is not, and then Step~1 below
fails. The rules used in this section are deterministic.

\begin{lemma}[Exchange inequality, general folds]\label{lem:e-exchange}
In setting (E) the following hold.
\begin{enumerate}[label=\textup{(\alph*)}]
\item $n\,\E\bigl[(\frac1n\sum_iD_i)^2\bigr]\le K\bar D^2$.
\item With $v^A=\bigl(n\,\E[(\frac1n\sum_ig_i^A)^2]\bigr)^{1/2}$ and $v^B$ alike, $\abs{v^A-v^B}\le(K\bar D^2)^{1/2}$.
\item With $N^A=\bigl(\frac1n\sum_i\E(g_i^A)^2\bigr)^{1/2}$ and $N^B$ alike, $\abs{N^A-N^B}\le(\bar D^2)^{1/2}$.
\end{enumerate}
\end{lemma}

\begin{proof}
\textbf{Step 1.} Fix a fold $k$. Let $\mathcal H_k$ be the $\sigma$-field of $(z_t)_{t\in T_k}$, $U^A$ and $U^B$. Both fold models are
$\mathcal H_k$-measurable. The points $(z_i)_{i\in F_k}$ are i.i.d.\ and independent of $\mathcal H_k$, because $(U^A,U^B)$ is
independent of the data.

\textbf{Step 2.} So, given $\mathcal H_k$, the variables $D_i$, $i\in F_k$, are independent: each is one fixed function of its own
$z_i$. Moreover
\[
\E[D_i\mid\mathcal H_k]=\bigl[R(\widehat f_k^A)-R(\widehat f_k^A)\bigr]-\bigl[R(\widehat f_k^B)-R(\widehat f_k^B)\bigr]=0 .
\]

\textbf{Step 3.} Hence $\E[D_iD_j]=0$ for $i\ne j$ in $F_k$. So $S_k:=\sum_{i\in F_k}D_i$ has $\E S_k^2=\sum_{i\in F_k}\E D_i^2$.

\textbf{Step 4 (part (a)).} Use Minkowski's inequality in $L^2$, and then the Cauchy--Schwarz inequality over the $K$ folds:
\[
\Bigl\lVert\sum_iD_i\Bigr\rVert_{L^2}\le\sum_k\Lnorm{S_k}{2}\le K^{1/2}\Bigl(\sum_k\E S_k^2\Bigr)^{1/2}
=K^{1/2}\Bigl(\sum_i\E D_i^2\Bigr)^{1/2}.
\]
Square and divide by $n$. This is (a).

\textbf{Step 5 (part (b)).} We have $v^A=n^{-1/2}\lVert\sum_ig_i^A\rVert_{L^2}$. Use the reverse triangle inequality in $L^2$ and (a).

\textbf{Step 6 (part (c)).} $N^A$ is the $L^2$ norm of the function $(i,\omega)\mapsto g_i^A(\omega)$ for the product of the uniform law
on $\{1,\dots,n\}$ and $\Prob$. Use the reverse triangle inequality.
\end{proof}

\begin{proof}\textbf{of Lemma~\ref{lem:exchange}.}
Now the folds have equal sizes and each rule uses the same map on every fold.

\textbf{Step 1.} With equal folds, $\frac1n\sum_iR(\widehat f_{k(i)})=\frac1K\sum_kR(\widehat f_k)=\Errfold$. So
$\frac1n\sum_ig_i^A=\CV^A-\Errfold^A$.

\textbf{Step 2.} By Step~2 of the previous proof, applied to one rule, this variable has mean zero. So $v^A=\vn^A$.

\textbf{Step 3.} The law of $(z_i,\widehat f^A_{k(i)},\widehat f^B_{k(i)})$ does not depend on $i$, because the data are i.i.d., the maps are
the same and the training sizes are equal. So $\E D_i^2=\E D_1^2=\E D^2$ for every $i$, and $\bar D^2=\E D^2$. In the same way
$N^A=N_n^A$.

\textbf{Step 4.} Insert this into Lemma~\ref{lem:e-exchange}(b) and (c). This gives \eqref{eq:critical-exchange}.
\end{proof}

\textbf{What the lemma needs.}
It needs fixed folds (equal ones for Lemma~\ref{lem:exchange}), fold models that depend on their own training set only, and finite second
moments. It does not need permutation invariance, smoothness, a model for the data, or a special evaluation loss. Rule $B$ may be an
``oracle'' rule that knows $\betastar$; this is used in Section~\ref{app:e7-lad}. The factor $K$ is the price of the Cauchy--Schwarz step
over the folds. It is the reason why everything below is for a fixed $K$.

\textbf{Credit.}
For \emph{one} rule, part~(a) is the classical fact that the $K$-fold estimate has no larger moments of its error than one hold-out fold
\citep{blum1999beating}. The small new step is to apply it to the difference of two rules.

\subsubsection{Non-smooth convex losses: tools}\label{app:e7-tools}

\begin{lemma}[Proximal map for class (C)]\label{lem:e-prox}
Let $\ltr$ be in (C) and $c>0$. Put $\prox_0=\mathrm{id}$ and $\Psi_0=0$.
\begin{enumerate}[label=\textup{(\alph*)}]
\item $r=\prox_c(u)$ if and only if $(u-r)/c$ is in the subdifferential $\partial\ltr(r)$. The maps $\prox_c$ and $\Psic$ are
non-decreasing and $1$-Lipschitz, and $\prox_c(0)=\Psic(0)=0$. Moreover $\abs{\Psic(u)}\le\min(\abs u,c\,\eLip)$, $\Psic(u)$ has the sign
of $u$, and $\Psic(u)\ne0$ for $u\ne0$.
\item For $c,c'\ge0$: $\abs{\Psi_c(u)-\Psi_{c'}(u)}\le\eLip\,\abs{c-c'}$, and $\abs{\Psi_c(u)}$ is non-decreasing in $c$.
\item If $\widetilde\ltr$ is also in (C), with score map $\widetilde\Psi_c$, and $\sup\abs{\ltr-\widetilde\ltr}\le\omega$, then
$\abs{\Psi_c(u)-\widetilde\Psi_c(u)}\le(2c\,\omega)^{1/2}$ for every $u$.
\item The envelope $\eEnv_c(w)=\min_r\{\ltr(r)+(w-r)^2/(2c)\}$ is $C^1$ on $\R\times(0,\infty)$, with
\[
\frac{\partial}{\partial w}\eEnv_c(w)=\frac{\Psic(w)}{c},\qquad
\frac{\partial}{\partial c}\eEnv_c(w)=-\frac{\Psic(w)^2}{2c^2}.
\]
Moreover $0\le\eEnv_c(w)\le\ltr(w)$ and $\eEnv_c(w)=\ltr(\prox_c(w))+\Psic(w)^2/(2c)$.
\item For $a>0$ and $0<c<c'$: $Q(a,c)<Q(a,c')$.
\end{enumerate}
\end{lemma}

\begin{proof}
\textbf{Part (a).}
\emph{Step 1.} The function $r\mapsto\ltr(r)+(r-u)^2/(2c)$ is strongly convex. Its minimiser $r$ is characterised by
$0\in\partial\ltr(r)+(r-u)/c$.

\emph{Step 2.} For $u_1,u_2$ put $r_i=\prox_c(u_i)$ and $g_i=(u_i-r_i)/c\in\partial\ltr(r_i)$. Monotonicity of $\partial\ltr$ gives
$(r_1-r_2)(g_1-g_2)\ge0$, that is,
\[
(r_1-r_2)^2\le(r_1-r_2)(u_1-u_2).
\]
So $\prox_c$ is non-decreasing and $1$-Lipschitz, and so is $\Psic=\mathrm{id}-\prox_c$.

\emph{Step 3.} Since $0$ is the minimum, $0\in\partial\ltr(0)$, so $\prox_c(0)=0$. Subgradients are bounded by $\eLip$, so
$\abs{\Psic(u)}=c\,\abs g\le c\,\eLip$. Also $\abs{\Psic(u)}=\abs{\Psic(u)-\Psic(0)}\le\abs u$. If $\Psic(u)=0$, then $0\in\partial\ltr(u)$, so
$u$ minimises $\ltr$ and $u=0$.

\textbf{Part (b).}
\emph{Step 1.} Let $r+cg=u=r'+c'g'$ with $g\in\partial\ltr(r)$ and $g'\in\partial\ltr(r')$. Then $r-r'=c'(g'-g)+(c'-c)g$.

\emph{Step 2.} Multiply by $r-r'$ and use $(g'-g)(r-r')\le0$:
\[
(r-r')^2\le(c'-c)\,g\,(r-r')\le\abs{c'-c}\,\eLip\,\abs{r-r'} .
\]

\emph{Step 3.} Let $u>0$ and $c'>c$. Then $g\ge0$ by (a), so Step~2 forbids $r<r'$. Hence
$\Psi_{c'}(u)=u-r'\ge u-r=\Psi_c(u)\ge0$. The case $u<0$ is the same.

\textbf{Part (c).}
\emph{Step 1.} The functions $h(r)=\ltr(r)+(r-u)^2/(2c)$ and $\widetilde h$ (with $\widetilde\ltr$) are $(1/c)$-strongly convex, with
minimisers $r$ and $\widetilde r$.

\emph{Step 2.} So $h(\widetilde r)\ge h(r)+(r-\widetilde r)^2/(2c)$ and $\widetilde h(r)\ge\widetilde h(\widetilde r)+(r-\widetilde r)^2/(2c)$. Add
the two:
\[
(r-\widetilde r)^2/c\le(\ltr-\widetilde\ltr)(\widetilde r)-(\ltr-\widetilde\ltr)(r)\le2\omega .
\]

\textbf{Part (d).}
\emph{Step 1.} For $c,c'>0$ let $r=\prox_c(w)$ and $r'=\prox_{c'}(w)$. Then
\[
\eEnv_c(w)\le\ltr(r')+\frac{(w-r')^2}{2c}=\eEnv_{c'}(w)+(w-r')^2\Bigl(\frac1{2c}-\frac1{2c'}\Bigr),
\]
and the same holds with the roles exchanged. So
\[
(w-r)^2\Bigl(\frac1{2c}-\frac1{2c'}\Bigr)\le\eEnv_c(w)-\eEnv_{c'}(w)\le(w-r')^2\Bigl(\frac1{2c}-\frac1{2c'}\Bigr).
\]

\emph{Step 2.} Divide by $c-c'$ and let $c'\to c$; then $r'\to r$ by (b). This gives $\partial\eEnv_c(w)/\partial c=-(w-r)^2/(2c^2)$.

\emph{Step 3.} Make the same comparison in $w$, now with $r'=\prox_c(w')$. The difference $\eEnv_c(w)-\eEnv_c(w')$ lies between
\[
\frac{(w-w')(w+w'-2r)}{2c}\qquad\text{and}\qquad\frac{(w-w')(w+w'-2r')}{2c}.
\]
So $\partial\eEnv_c(w)/\partial w=(w-r)/c$. Both partial derivatives are continuous in $(w,c)$ by (a) and (b).

\emph{Step 4.} For the last two claims take $r=w$ and $r=\prox_c(w)$ in the definition of the envelope.

\textbf{Part (e).}
\emph{Step 1.} By (b), $\abs{\Psi_c}\le\abs{\Psi_{c'}}$ pointwise. Suppose that $\Psi_c=\Psi_{c'}$ everywhere. Then
$\prox_c=\prox_{c'}=:\pi$.

\emph{Step 2.} The map $\pi$ is onto $\R$, since $r=\pi(r+cg)$ for any $g\in\partial\ltr(r)$. Take $r\ne0$ outside $\eKink$, and $u$ with
$\pi(u)=r$. Then $(u-r)/c$ and $(u-r)/c'$ both equal $\ltr'(r)$. So $u=r$, hence $\ltr'(r)=0$, and $r$ minimises $\ltr$. This contradicts
$r\ne0$.

\emph{Step 3.} So $\abs{\Psi_{c'}(u_0)}>\abs{\Psi_c(u_0)}$ at some $u_0$, hence on an interval, by continuity. For $a>0$ the variable
$\eps+aZ$ has a positive density. This gives the strict inequality.
\end{proof}

\begin{lemma}[Two losses, one data set]\label{lem:e-two-losses}
Let $\lambda>0$, let $T$ be an index set with $\abs T\le m$, and let $(x_t,y_t)_{t\in T}$ be \emph{any} data.
\begin{enumerate}[label=\textup{(\alph*)}]
\item Let $\ltr_1,\ltr_2$ be finite convex functions, let $\eObj^j(b)=\sum_{t\in T}\ltr_j(y_t-x_t^\T b)+(m\lambda/2)\norm b^2$, and let $b^j$ be
the minimiser of $\eObj^j$. Then, with $\operatorname{osc}(h)=\sup h-\inf h$,
\begin{equation}\label{eq:e7-3-1}
\norm{b^1-b^2}^2\le\frac{\operatorname{osc}(\ltr_1-\ltr_2)\,\abs T}{m\lambda}\le\frac{2\sup\abs{\ltr_1-\ltr_2}}{\lambda}.
\end{equation}
\item If $\ltr$ is in (C), then $\norm{\betahat_T}^2\le\frac{2\eLip}{m\lambda}\sum_{t\in T}\abs{y_t}$. Under (A1), (A2) and (A5) this gives
$\sup_n\E\norm{e_T}^2=:M_e<\infty$, where $M_e$ depends only on $\eLip$, $\lambda$, $\sup\norm{\betastar}$ and $\E\abs\eps$. All moments of $e_T$ are
bounded in the same way.
\end{enumerate}
\end{lemma}

\begin{proof}
\textbf{Part (a).}
\emph{Step 1.} $\eObj^j$ is $(m\lambda)$-strongly convex and continuous. So $b^j$ exists, is unique, and
\begin{align*}
\eObj^1(b^2)&\ge\eObj^1(b^1)+\tfrac{m\lambda}2\norm{b^1-b^2}^2,\\
\eObj^2(b^1)&\ge\eObj^2(b^2)+\tfrac{m\lambda}2\norm{b^1-b^2}^2 .
\end{align*}

\emph{Step 2.} Add the two lines. With $r_t^j=y_t-x_t^\T b^j$,
\[
m\lambda\norm{b^1-b^2}^2\le\sum_{t\in T}\bigl[(\ltr_1-\ltr_2)(r_t^2)-(\ltr_1-\ltr_2)(r_t^1)\bigr].
\]
Here $r_t^2$ is the residual for $j=2$, not a square. Each bracket is at most
$\operatorname{osc}(\ltr_1-\ltr_2)\le2\sup\abs{\ltr_1-\ltr_2}$.

\textbf{Part (b).}
Let $\eObj$ be the objective of $\betahat_T$. The inequality $\eObj(\betahat_T)\le\eObj(0)$ and $\ltr\ge0$ give
\[
\tfrac{m\lambda}2\norm{\betahat_T}^2\le\sum_{t\in T}\ltr(y_t)\le\eLip\sum_{t\in T}\abs{y_t}.
\]
Then use $\norm{e_T}^2\le2\norm{\betahat_T}^2+2\norm{\betastar}^2$, and Jensen's inequality for the moments.
\end{proof}

\begin{lemma}[Difference of centred losses at a fresh point]\label{lem:e-fresh}
Let $L$ satisfy (A6), and let $z=(x,\eps)$ with $x\sim\Normal(0,I_p)$ independent of $\eps$ and $\E\eps^4<\infty$. For fixed $e^A,e^B$ put
\[
D=\bigl[L(\eps-x^\T e^A)-\E L(\eps-x^\T e^A)\bigr]-\bigl[L(\eps-x^\T e^B)-\E L(\eps-x^\T e^B)\bigr].
\]
Then
\begin{equation}\label{eq:e7-3-2}
\begin{gathered}
\E D^2\le C_L\,\norm{e^A-e^B}^2\,\bigl(1+\norm{e^A}^2+\norm{e^B}^2\bigr),\\
C_L=3\sqrt3\,\max\Bigl(\bigl(\abs{L'(0)}+2M_L\Lnorm\eps4\bigr)^2,\ \sqrt3\,M_L^2\Bigr).
\end{gathered}
\end{equation}
For $L(u)=u^2$ and $\E\eps=0$ we have exactly
\begin{align*}
\E D^2&=4\sigma^2\norm{e^A-e^B}^2+2\frob{e^A(e^A)^\T-e^B(e^B)^\T}^2\\
&\le\norm{e^A-e^B}^2\,\bigl(4\sigma^2+2(\norm{e^A}+\norm{e^B})^2\bigr).
\end{align*}
\end{lemma}

\begin{proof}
\textbf{Step 1.} Let $r^A=\eps-x^\T e^A$ and $r^B=\eps-x^\T e^B$. Then
$\E D^2=\Var(L(r^A)-L(r^B))\le\E(L(r^A)-L(r^B))^2$.

\textbf{Step 2.} Since $L'$ is $M_L$-Lipschitz, $\abs{L(u)-L(v)}\le\abs{u-v}\,\bigl(\abs{L'(0)}+M_L(\abs u+\abs v)\bigr)$.

\textbf{Step 3.} Put $\Delta=e^A-e^B$. By the Cauchy--Schwarz inequality,
\[
\E D^2\le\bigl(\E(x^\T\Delta)^4\bigr)^{1/2}\,\Bigl\lVert\abs{L'(0)}+M_L(\abs{r^A}+\abs{r^B})\Bigr\rVert_{L^4}^2 .
\]
Here $\E(x^\T\Delta)^4=3\norm\Delta^4$ and $\Lnorm{r^A}4\le\Lnorm\eps4+3^{1/4}\norm{e^A}$, and the same for $r^B$.

\textbf{Step 4.} Use $(u+v+w)^2\le3(u^2+v^2+w^2)$. This gives \eqref{eq:e7-3-2}.

\textbf{Step 5 (squared loss).} Now $D=-2\eps\,x^\T\Delta+(x^\T Mx-\tr M)$ with
\[
M=e^A(e^A)^\T-e^B(e^B)^\T=e^A\Delta^\T+\Delta(e^B)^\T .
\]
The two terms are uncorrelated, and $\Var(x^\T Mx)=2\frob M^2$.
\end{proof}

\begin{lemma}[Smoothing inside the smooth class]\label{lem:e-smoothing}
Let $\ltr$ be in (C). Let $\mathsf w$ be a $C^\infty$ probability density, positive on $(-1,1)$ and zero outside. For $\eta>0$ put
$\mathsf w_\eta(v)=\mathsf w(v/\eta)/\eta$, and let $\ltr^*_\eta=\ltr*\mathsf w_\eta$ (convolution). Then $(\ltr^*_\eta)'$ has exactly one zero
$u_\eta$, $\abs{u_\eta}<\eta$, and
\[
\ltr_\eta(u):=\ltr^*_\eta(u+u_\eta)-\ltr^*_\eta(u_\eta)
\]
belongs to (C) with the same constant $\eLip$. It satisfies (A3) with $M_1=\eLip\,\lVert\mathsf w'\rVert_{1}/\eta$ and
$M_2=\eLip\,\lVert\mathsf w''\rVert_{1}/\eta^2$, and $\sup_u\abs{\ltr_\eta(u)-\ltr(u)}\le4\,\eLip\,\eta$.
\end{lemma}

\begin{proof}
\textbf{Step 1.} $\ltr^*_\eta$ is convex, because it is an average of translates of $\ltr$. It is $C^\infty$, and its derivatives are
$\psi*\mathsf w_\eta$, $\psi*\mathsf w_\eta'$ and $\psi*\mathsf w_\eta''$ for any selection $\psi$ of $\partial\ltr$. Since $\abs\psi\le\eLip$,
\[
\abs{(\ltr^*_\eta)'}\le\eLip,\qquad 0\le(\ltr^*_\eta)''\le\eLip\,\lVert\mathsf w'\rVert_1/\eta,\qquad
\abs{(\ltr^*_\eta)'''}\le\eLip\,\lVert\mathsf w''\rVert_1/\eta^2 .
\]

\textbf{Step 2.} Every subgradient $g$ of $\ltr$ at $r>0$ is positive, because $gr\ge\ltr(r)-\ltr(0)>0$. At $r<0$ it is negative. So
\[
(\ltr^*_\eta)'(u)=\int\psi(u-v)\,\mathsf w_\eta(v)\,dv
\]
is positive for $u\ge\eta$ and negative for $u\le-\eta$. It is continuous and non-decreasing. So its zero set is an interval
$[u_-,u_+]$ in $(-\eta,\eta)$.

\textbf{Step 3.} Suppose $u_-<u_+$. Then $(\ltr^*_\eta)''(u)=\int\mathsf w_\eta(u-v)\,d\psi(v)$ vanishes on $(u_-,u_+)$. Since
$\mathsf w_\eta>0$ on $(-\eta,\eta)$, the measure $d\psi$ gives no mass to $(u-\eta,u+\eta)$, which is a neighbourhood of $0$. Then $\psi$ is
constant near $0$. This contradicts its change of sign at $0$. So the zero is unique.

\textbf{Step 4.} Hence $\ltr_\eta\ge0=\ltr_\eta(0)$, the derivative $\ltr_\eta'=(\ltr^*_\eta)'(\cdot+u_\eta)$ vanishes only at $0$, and
$\ltr_\eta(u)>0$ for $u\ne0$. So (C) and (A3) hold.

\textbf{Step 5.} We have $\abs{\ltr^*_\eta-\ltr}\le\eLip\,\eta$, because the kernel lives on $[-\eta,\eta]$. So
\begin{align*}
\abs{\ltr_\eta(u)-\ltr(u)}&\le\abs{\ltr^*_\eta(u+u_\eta)-\ltr(u+u_\eta)}+\abs{\ltr(u+u_\eta)-\ltr(u)}\\
&\quad+\abs{\ltr^*_\eta(u_\eta)-\ltr(u_\eta)}+\ltr(u_\eta)\le4\,\eLip\,\eta .
\end{align*}
\end{proof}

For the absolute loss, the explicit pseudo-Huber family $\sqrt{\eta^2+u^2}-\eta$ of Theorem~\ref{thm:e-approach} is also in (C) and (A3), and
its distance to $\abs u$ is between $0$ and $\eta$. Any such family may be used. In what follows $\ltr_\eta$ is a member of a family of this
kind, and the index or superscript $\eta$ marks its objects: $\Psi^\eta_c$, $\tau_\eta$, $c_\eta$, $G_\eta$, $Q_\eta$, $\Gamma_\eta$,
$\aL^\eta$, $V_L^\eta$, $q_s^\eta$.

\begin{proposition}[The limit system of a non-smooth loss]\label{prop:e-system}
Let $\ltr$ be in (C), $\lambda>0$, $\aspect\in(0,\infty)$ and $\sigen\ge0$, and assume (A2).
\begin{enumerate}[label=\textup{(\alph*)}]
\item The system \eqref{eq:P1}--\eqref{eq:P2} for $\ltr$ has at most one solution $(\tau,c)$ in $(0,\infty)^2$.
\item Assume (N). Let $\ltr_\eta$, $\eta\to0$, be in (C) and (A3), with one Lipschitz constant $\eLip$ and with
$\omega_\eta=\sup\abs{\ltr_\eta-\ltr}\to0$. Let $(\tau_\eta,c_\eta)$ be their solutions, which exist by Proposition~\ref{prop:d-one}. Then
$(\tau_\eta,c_\eta)$ converges to a point $(\tau,c)$ of $(0,\infty)^2$, and $(\tau,c)$ solves \eqref{eq:P1}--\eqref{eq:P2} for $\ltr$.
\item At a solution $(\tau,c)$, for every $s\in[0,1]$, \eqref{eq:P3} has exactly one solution $q_s$ in $[-\tau^2,\tau^2]$. It lies in
$[0,\tau^2]$. Moreover $\tau^2-q_s\ge(1-s)\,Q(\tau,c)/\aspect$, and $\aspect-s\Gamma(q)\ge\lambda c$ for $\abs q<\tau^2$.
\end{enumerate}
\end{proposition}

\begin{proof}
\textbf{Part (a).}
The argument is that of Proposition~\ref{prop:d-limit}(a). We write it out for class (C). The idea is that \eqref{eq:P1}--\eqref{eq:P2}
are the equations of a critical point of a function that is convex in two variables and concave in the third.

\emph{Step 1 (the function).} For $a>0$, $t>0$, $\upsilon>0$ and $Z$ standard normal, independent of $\eps$, put
\[
\eSad(a,t,\upsilon)=\frac{\upsilon t}2+\E\,\eEnv_{t/\upsilon}(\eps+aZ)-a\sqrt{\aspect\upsilon^2+\lambda^2\sigen^2}
+\frac\lambda2(a^2+\sigen^2).
\]
By Lemma~\ref{lem:e-prox}(d),
\[
0\le\eEnv_c(w)\le\ltr(w)\le\eLip\abs w,\qquad
\Bigl|\frac{\partial\eEnv_c}{\partial w}\Bigr|=\frac{\abs\Psic}c\le\eLip,\qquad
\Bigl|\frac{\partial\eEnv_c}{\partial c}\Bigr|=\frac{\Psic^2}{2c^2}\le\frac{\eLip^2}2 .
\]
So $\eSad$ is finite and $C^1$, and it may be differentiated under the expectation (dominated convergence).

\emph{Step 2 (its partial derivatives).} Write $c=t/\upsilon$ and $W=\eps+aZ$, so that $\partial c/\partial t=1/\upsilon$ and
$\partial c/\partial\upsilon=-c/\upsilon$. By (T5) for the Lipschitz function $\Psic$, $\E[Z\,\Psic(W)]=a\,G(a,c)$. With
Lemma~\ref{lem:e-prox}(d) this gives
\begin{align*}
\partial_a\eSad&=\frac{a\,G(a,c)}c-\sqrt{\aspect\upsilon^2+\lambda^2\sigen^2}+\lambda a,\\
\partial_t\eSad&=\frac\upsilon2-\frac{Q(a,c)}{2c^2\upsilon},\\
\partial_\upsilon\eSad&=\frac t2+\frac{Q(a,c)}{2c\upsilon}-\frac{a\aspect\upsilon}{\sqrt{\aspect\upsilon^2+\lambda^2\sigen^2}} .
\end{align*}

\emph{Step 3 (a solution gives a critical point).} Let $(\tau,c)\in(0,\infty)^2$ solve \eqref{eq:P1}--\eqref{eq:P2}. The variable
$W=\eps+\tau Z$ has a density, so $W\ne0$ almost surely, and $Q=Q(\tau,c)>0$ by Lemma~\ref{lem:e-prox}(a). Put $a=\tau$, $t=\sqrt Q$ and
$\upsilon=t/c$.

First, $\partial_t\eSad=(\upsilon/2)(1-Q/t^2)=0$, because $c\upsilon=t$.

Second, multiply \eqref{eq:P2} by $\aspect\upsilon^2$. With $c\upsilon=t$ and $Q=t^2$ it reads
\[
t^2(\aspect\upsilon^2+\lambda^2\sigen^2)=\aspect^2a^2\upsilon^2 .
\]
So $\sqrt{\aspect\upsilon^2+\lambda^2\sigen^2}=\aspect a\upsilon/t$, and $\partial_\upsilon\eSad=t/2+t/2-t=0$.

Third, with $\upsilon/t=1/c$, $\partial_a\eSad=(a/c)(G-\aspect+\lambda c)=0$ by \eqref{eq:P1}.

\emph{Step 4 (convex in $(a,t)$, concave in $\upsilon$).} For fixed $\upsilon$, the function
$(w,t,r)\mapsto\ltr(r)+\upsilon(w-r)^2/(2t)$ is jointly convex on $\R\times(0,\infty)\times\R$: it is a convex function plus the perspective
of a square. Minimising over $r$ keeps convexity in $(w,t)$. The argument $w=\eps+aZ$ is affine in $a$, and expectations keep convexity.
The other terms are linear in $(a,t)$ or equal to $(\lambda/2)a^2$.

For fixed $(a,t)$, $\eEnv_{t/\upsilon}(w)$ is a minimum of affine functions of $\upsilon$. The function
$\upsilon\mapsto\sqrt{\aspect\upsilon^2+\lambda^2\sigen^2}$ is convex and enters with the factor $-a<0$.

\emph{Step 5 (a critical point is a saddle point).} Write $v=(a,t)$. If the gradient of $\eSad$ vanishes at $(v_0,\upsilon_0)$, then $v_0$
minimises $\eSad(\cdot,\upsilon_0)$ and $\upsilon_0$ maximises $\eSad(v_0,\cdot)$.

\emph{Step 6 (two saddle points have the same $a$).} Let $(v_1,\upsilon_1)$ and $(v_2,\upsilon_2)$ be saddle points. Then
\[
\eSad(v_1,\upsilon_1)\le\eSad(v_2,\upsilon_1)\le\eSad(v_2,\upsilon_2)\le\eSad(v_1,\upsilon_2)\le\eSad(v_1,\upsilon_1).
\]
All are equal. So $\eSad(\cdot,\upsilon_1)$ is minimal at $v_1$ and at $v_2$, hence constant on the segment between them. But
$\eSad(\cdot,\upsilon_1)$ is a convex function plus $(\lambda/2)a^2$, which is strictly convex along the segment if the two values of $a$
differ. So they are equal.

\emph{Step 7 (the same $c$).} For fixed $\tau$, the function $c\mapsto\aspect Q(\tau,c)+(\lambda c)^2\sigen^2$ is strictly increasing
(Lemma~\ref{lem:e-prox}(e)). By \eqref{eq:P2} it equals $\aspect^2\tau^2$ at a solution. So (a) holds.

\textbf{Part (b).}
\emph{Step 1 (bounds).} Equation \eqref{eq:P1} and $G_\eta\ge0$ give $c_\eta\le\aspect/\lambda$. Equation \eqref{eq:P2} and
$\abs\Psic\le c\,\eLip$ give $\aspect\tau_\eta^2\le c_\eta^2(\eLip^2+\lambda^2\sigen^2/\aspect)$. So
\begin{equation}\label{eq:e7-3-3}
\tau_\eta\le C_1c_\eta\le\frac{C_1\aspect}\lambda,\qquad C_1^2=\frac{\eLip^2+\lambda^2\sigen^2/\aspect}\aspect .
\end{equation}

\emph{Step 2 (coupling).} By Lemma~\ref{lem:e-prox}(b) and (c), for all $u$ and all $c,c'\le\aspect/\lambda$,
\begin{equation}\label{eq:e7-3-4}
\abs{\Psi^\eta_c(u)-\Psi_{c'}(u)}\le(2c\,\omega_\eta)^{1/2}+\eLip\,\abs{c-c'} .
\end{equation}
Assumption (N) is used in Step~5b only. Proposition~\ref{prop:e-atoms} says what is true without it.

\emph{Step 3 (limit points).} Take a sequence $\eta_j\to0$ along which $(\tau_{\eta_j},c_{\eta_j})\to(\tau_\infty,c_\infty)$. By
\eqref{eq:e7-3-3} such a limit exists along a subsequence of any sequence. In the next steps the index $j$ stands for $\eta_j$.

\emph{Step 4 (the case $c_\infty>0$ and $\tau_\infty=0$).} By \eqref{eq:e7-3-4} and the $1$-Lipschitz property,
$\Psi^{\eta_j}_{c_j}(\eps+\tau_jZ)\to\Psi_{c_\infty}(\eps)$ almost surely, and it is bounded by $\aspect\,\eLip/\lambda$. So
\[
Q_{\eta_j}(\tau_j,c_j)\to\E\,\Psi_{c_\infty}(\eps)^2>0,
\]
by Lemma~\ref{lem:e-prox}(a) and $\Prob(\eps\ne0)>0$. But \eqref{eq:P2} gives $Q_{\eta_j}(\tau_j,c_j)\le\aspect\tau_j^2\to0$. This is a
contradiction.

\emph{Step 5 (the case $c_\infty=0$).} Then $\tau_\infty=0$ by \eqref{eq:e7-3-3}. Put
\[
r_j=\prox^{\eta_j}_{c_j}(\eps+\tau_jZ),\qquad \widehat\psi_j=\frac{\Psi^{\eta_j}_{c_j}(\eps+\tau_jZ)}{c_j}=\ltr_{\eta_j}'(r_j).
\]

\emph{Step 5a.} We have $\abs{r_j-\eps}\le\tau_j\abs Z+c_j\eLip\to0$.

\emph{Step 5b.} For all $v$, $\ltr_{\eta_j}(v)\ge\ltr_{\eta_j}(r_j)+\widehat\psi_j(v-r_j)$. Let $\widehat\psi$ be a limit point of the bounded
sequence $\widehat\psi_j$. The uniform convergence $\ltr_{\eta_j}\to\ltr$ gives $\ltr(v)\ge\ltr(\eps)+\widehat\psi\,(v-\eps)$ for all $v$. So
$\widehat\psi\in\partial\ltr(\eps)$. By (N), almost surely $\eps$ is outside $\eKink$. Then $\partial\ltr(\eps)=\{\ltr'(\eps)\}$, and
$\widehat\psi_j\to\ltr'(\eps)$.

\emph{Step 5c.} Since $\abs{\widehat\psi_j}\le\eLip$, dominated convergence gives $\E[Z\widehat\psi_j]\to\E[Z]\,\E[\ltr'(\eps)]=0$ and
$\E\widehat\psi_j^2\to\mathsf v:=\E\,\ltr'(\eps)^2$. Here $\mathsf v>0$, because $\ltr'(\eps)\ne0$ when $\eps\ne0$, and $\Prob(\eps\ne0)>0$.

\emph{Step 5d.} Divide \eqref{eq:P2} by $c_j^2$: $\aspect\tau_j^2/c_j^2\ge\E\widehat\psi_j^2\to\mathsf v$. So $c_j/\tau_j\le(2\aspect/\mathsf v)^{1/2}$ for large
$j$.

\emph{Step 5e.} By \eqref{eq:P1} and (T5),
\[
\aspect-\lambda c_j=\frac{\E[Z\,\Psi^{\eta_j}_{c_j}(\eps+\tau_jZ)]}{\tau_j}=\frac{c_j}{\tau_j}\,\E[Z\widehat\psi_j]\to0 .
\]
But $\aspect-\lambda c_j\to\aspect>0$. This is a contradiction.

\emph{Step 6 (the limit solves the system).} So $\tau_\infty>0$ and $c_\infty>0$. By \eqref{eq:e7-3-4}, (T5) and dominated convergence,
\[
G_{\eta_j}(\tau_j,c_j)=\frac{\E[Z\,\Psi^{\eta_j}_{c_j}(\eps+\tau_jZ)]}{\tau_j}\to G(\tau_\infty,c_\infty),\qquad
Q_{\eta_j}(\tau_j,c_j)\to Q(\tau_\infty,c_\infty).
\]
So $(\tau_\infty,c_\infty)$ solves \eqref{eq:P1}--\eqref{eq:P2} for $\ltr$.

\emph{Step 7 (convergence).} By (a) all limit points coincide. By \eqref{eq:e7-3-3} the family is relatively compact. So it converges.

\textbf{Part (c).}
We work in the variable $\varrho=q/\tau^2$, with $\mathsf P(\varrho):=P(\tau^2\varrho)$, $\varrho\in[-1,1]$. Write $Q=Q(\tau,c)$ and
$G=G(\tau,c)$.

\emph{Step 1.} (T6) with the function $\Psic$ gives $\mathsf P(\varrho)=\sum_k\pi_k\varrho^k$ with $\pi_k\ge0$ and
$\sum_k\pi_k=\mathsf P(1)=Q$. Moreover $\mathsf P'(\varrho)=\tau^2\,\Gamma(\tau^2\varrho)$ for $\abs\varrho<1$.

\emph{Step 2.} Since $0\le\Psic'\le1$, and by \eqref{eq:P1},
\[
\abs{\mathsf P'(\varrho)}\le\mathsf P'(\abs\varrho)\le\tau^2\,\E\,\Psic'(W)=\tau^2G=\tau^2(\aspect-\lambda c).
\]
So $\Gamma(q)\le\aspect-\lambda c$, and hence $\aspect-s\Gamma(q)\ge\lambda c$ for $\abs q<\tau^2$.

\emph{Step 3.} Equation \eqref{eq:P3} reads
\[
\varrho=\mathsf F_s(\varrho):=\frac{s\,\mathsf P(\varrho)+\mathsf b_0}{\aspect\tau^2},\qquad \mathsf b_0=\frac{(\lambda c)^2\sigen^2}\aspect .
\]
By \eqref{eq:P2}, $\abs{\mathsf F_s(\varrho)}\le(Q+\mathsf b_0)/(\aspect\tau^2)=1$, and $\mathsf F_s\ge0$ on $[0,1]$. By Step~2,
\[
\abs{\mathsf F_s'}\le\frac{s(\aspect-\lambda c)}\aspect\le1-\frac{\lambda c}\aspect<1 .
\]
So $\mathsf F_s$ is a contraction of $[-1,1]$ that preserves $[0,1]$. It has one fixed point $\varrho_s$, and $\varrho_s\in[0,1]$. Put
$q_s=\tau^2\varrho_s$.

\emph{Step 4.} Subtract \eqref{eq:P3} from \eqref{eq:P2}: $\aspect(\tau^2-q_s)=Q-sP(q_s)\ge(1-s)Q$.
\end{proof}

\begin{lemma}[Convergence of the pair functionals]\label{lem:e-pair}
In the setting of Proposition~\ref{prop:e-system}(b), let $L$ satisfy (A6), and put $\mathsf a(\varrho):=\aL(\tau^2\varrho)$. The index $\eta$
marks the objects of $\ltr_\eta$, and $\varrho_s=q_s/\tau^2$, $\varrho_s^\eta=q_s^\eta/\tau_\eta^2$. Then, as $\eta\to0$:
\begin{enumerate}[label=\textup{(\roman*)}]
\item $\sup_{\abs\varrho\le1}\abs{\mathsf P_\eta(\varrho)-\mathsf P(\varrho)}\to0$ and
$\sup_{\abs\varrho\le1}\abs{\mathsf a_\eta(\varrho)-\mathsf a(\varrho)}\to0$;
\item $\sup_{s\in[0,1]}\abs{\varrho_s^\eta-\varrho_s}\to0$;
\item for every $s<1$: $\Gamma_\eta(q_s^\eta)\to\Gamma(q_s)$ and $\aL^\eta(q_s^\eta)\to\aL(q_s)$;
\item $V_L^\eta\to V_L$.
\end{enumerate}
\end{lemma}

\begin{proof}
\textbf{Step 1 (coupling).} Let $W_j^\eta=\eps+\tau_\eta Z_j$ and $W_j=\eps+\tau Z_j$ for $j=1,2$, with $(Z_1,Z_2)$ standard normal with
correlation $\varrho$. By \eqref{eq:e7-3-4},
\[
\abs{\Psi^\eta_{c_\eta}(W_j^\eta)-\Psic(W_j)}\le\mathsf u_\eta+\abs{\tau_\eta-\tau}\,\abs{Z_j},\qquad
\mathsf u_\eta:=(2c_\eta\omega_\eta)^{1/2}+\eLip\,\abs{c_\eta-c}\to0,
\]
uniformly in $\varrho$.

\textbf{Step 2 (parts (i) and (iv)).} We have $\abs\Psic\le\aspect\,\eLip/\lambda$, and the same for $\Psi^\eta_{c_\eta}$. So
\[
\abs{\mathsf P_\eta-\mathsf P}\le\frac{2\aspect\,\eLip}\lambda\bigl(\mathsf u_\eta+\abs{\tau_\eta-\tau}\bigr)=:\mathsf d_\eta .
\]
With $\abs{L'(w)}\le\abs{L'(0)}+M_L\abs w$, the same kind of bound holds for $\mathsf a_\eta-\mathsf a$. This is (i). For (iv), $L$ has at most
quadratic growth and $\tau_\eta\to\tau$. Use dominated convergence.

\textbf{Step 3 (part (ii)).} By (i) and the convergence of $(\tau_\eta,c_\eta)$, $\abs{\mathsf F_s^\eta(\varrho)-\mathsf F_s(\varrho)}\to0$ uniformly in
$(s,\varrho)$. The contraction constants are at most $\mathsf h:=1-\lambda\inf_\eta c_\eta/\aspect<1$. So
\[
\abs{\varrho_s^\eta-\varrho_s}\le\frac{\sup\abs{\mathsf F_s^\eta-\mathsf F_s}}{1-\mathsf h}.
\]

\textbf{Step 4 (part (iii), set-up).} Fix $s<1$. Then $\varrho_s<1$ by Proposition~\ref{prop:e-system}(c). Choose
$\varrho_s<\varrho_1<\varrho_2<1$. For small $\eta$, $\varrho_s^\eta\le\varrho_1$. For $f=\mathsf P_\eta$ or $f=\mathsf P$, on $[0,\varrho_2]$,
\[
f''(\varrho)=\sum_kk(k-1)\pi_k\varrho^{k-2}\le Q_{\max}\,\mathsf b(\varrho_2),
\]
where $\mathsf b(\varrho_2)=\sup_kk(k-1)\varrho_2^{k-2}<\infty$ and $Q_{\max}=(\aspect\,\eLip/\lambda)^2$.

\textbf{Step 5 (part (iii), Taylor).} For $\varrho\in[0,\varrho_1]$ and $0<h\le\varrho_2-\varrho_1$,
\[
\Bigl|f'(\varrho)-\frac{f(\varrho+h)-f(\varrho)}h\Bigr|\le\frac{h\,Q_{\max}\,\mathsf b(\varrho_2)}2 .
\]
So $\abs{\mathsf P_\eta'(\varrho)-\mathsf P'(\varrho)}\le h\,Q_{\max}\,\mathsf b(\varrho_2)+2\mathsf d_\eta/h$. Take $h=\mathsf d_\eta^{1/2}$. Then
$\mathsf P_\eta'\to\mathsf P'$ uniformly on $[0,\varrho_1]$.

\textbf{Step 6 (part (iii), conclusion).} $\mathsf P'$ is continuous and $\varrho_s^\eta\to\varrho_s$. So
$\mathsf P_\eta'(\varrho_s^\eta)\to\mathsf P'(\varrho_s)$. Divide by $\tau_\eta^2\to\tau^2$ and use Step~1 of the proof of
Proposition~\ref{prop:e-system}(c). For $\aL$ use (i) and the continuity of $\mathsf a$ on $[-1,1]$ (dominated convergence).
\end{proof}

\subsubsection{Ridge-penalised non-smooth losses at a fixed number of folds}\label{app:e7-ridge}

We prove Theorem~\ref{thm:nonsmooth-ridge} together with the limits for one fit, which are used below.

\begin{proposition}[One fit]\label{prop:e-ridge-fit}
In the setting of Theorem~\ref{thm:nonsmooth-ridge}, let $T=T_n$ be index sets with $m-5\le\abs T\le m$. Then
\[
\norm{e_T}^2\to\tau^2,\qquad \betastar^\T e_T\to-\frac{\lambda c}\aspect\,\sigen^2
\]
in probability and in every $L^k$, where $(\tau,c)$ is the solution of \eqref{eq:P1}--\eqref{eq:P2} for the non-smooth loss.
\end{proposition}

\begin{proof}\textbf{of Theorem~\ref{thm:nonsmooth-ridge} and Proposition~\ref{prop:e-ridge-fit}.}

\textbf{Step 1 (smooth members).} Let $\ltr_\eta$ be the losses of Lemma~\ref{lem:e-smoothing}. They are in (A3) and (C), and
$\omega_\eta=\sup\abs{\ltr_\eta-\ltr}\le4\,\eLip\,\eta$.

\textbf{Step 2 (the fits are close for every data set).} Let $\betahat_T^\eta$ be the fit with $\ltr_\eta$ and
$e_T^\eta=\betahat_T^\eta-\betastar$. By \eqref{eq:e7-3-1}, for every index set $T$ with $\abs T\le m$,
\[
\norm{\betahat_T-\betahat_T^\eta}^2\le\frac{8\,\eLip\,\eta}\lambda .
\]

\textbf{Step 3 (the size of $\E D^2$).} Let $D$ be the difference of the centred held-out losses of the two rules at a point of fold $k$.
Given the training data of fold $k$, Lemma~\ref{lem:e-fresh} applies with $e^A=e_{T_k}$ and $e^B=e^\eta_{T_k}$. With Step~2 and
Lemma~\ref{lem:e-two-losses}(b),
\[
\E D^2\le C_L\,\frac{8\,\eLip\,\eta}\lambda\,(1+2M_e)=:\Delta_\eta\qquad\text{for every }n .
\]

\textbf{Step 4 (exchange).} Let $\vn^\eta$ and $N_n^\eta$ belong to $\ltr_\eta$. By \eqref{eq:critical-exchange},
$\abs{\vn-\vn^\eta}\le(K\Delta_\eta)^{1/2}$ and $\abs{N_n-N_n^\eta}\le\Delta_\eta^{1/2}$, for every $n$.

\textbf{Step 5 (the smooth law).} By Theorem~\ref{thm:smooth} applied to $\ltr_\eta$, as $n\to\infty$,
\[
\vn^\eta\to v^\eta:=\Bigl(V_L^\eta+\frac{\aL^\eta(q_s^\eta)^2}{\aspect-s\Gamma_\eta(q_s^\eta)}\Bigr)^{1/2},\qquad
N_n^\eta\to(V_L^\eta)^{1/2}.
\]

\textbf{Step 6 (the limit objects converge).} By Proposition~\ref{prop:e-system} the solution $(\tau,c)$ for $\ltr$ exists and is unique,
and $(\tau_\eta,c_\eta)\to(\tau,c)$. By part~(c) of that proposition, \eqref{eq:P3} has exactly one solution $q_s$, and
$0\le q_s<\tau^2$. This is the first claim of the theorem.

We have $s<1$, because $K$ is fixed. So Lemma~\ref{lem:e-pair} applies. Moreover
$\aspect-s\Gamma_\eta(q_s^\eta)\ge\lambda c_\eta\ge\lambda\inf_\eta c_\eta>0$. Hence $V_L^\eta\to V_L$ and
\[
v^\eta\to v:=\Bigl(V_L+\frac{\aL(q_s)^2}{\aspect-s\Gamma(q_s)}\Bigr)^{1/2}.
\]

\textbf{Step 7 (conclusion for the variance).} For every $\eta$,
\begin{align*}
\limsup_n\abs{\vn-v}&\le(K\Delta_\eta)^{1/2}+\abs{v^\eta-v},\\
\limsup_n\abs{N_n-V_L^{1/2}}&\le\Delta_\eta^{1/2}+\abs{(V_L^\eta)^{1/2}-V_L^{1/2}} .
\end{align*}
Let $\eta\to0$. Both right sides tend to $0$. Moreover $V_L>0$ by (A6). This is \eqref{eq:critical-ridge-law}.

\textbf{Step 8 (one fit).} By Step~2,
\[
\bigl|\norm{e_T}-\norm{e_T^\eta}\bigr|\le\Bigl(\frac{8\,\eLip\,\eta}\lambda\Bigr)^{1/2},\qquad
\abs{\betastar^\T(e_T-e_T^\eta)}\le\norm\betastar\Bigl(\frac{8\,\eLip\,\eta}\lambda\Bigr)^{1/2}.
\]
Use Proposition~\ref{prop:d-one} for $\ltr_\eta$, and then $\tau_\eta\to\tau$ and $c_\eta\to c$. This proves
Proposition~\ref{prop:e-ridge-fit}.
\end{proof}

\begin{remark}\label{rem:e-ridge}
(1) Steps 1 to 5 do not use (N). Without (N) the limits of $\vn$ and $N_n$ still exist, and they equal $\lim_{\eta\to0}v^\eta$ and
$\lim_{\eta\to0}(V_L^\eta)^{1/2}$; the Cauchy property follows from Step~4. Assumption (N) is used only to identify them, through one line,
Step~5b of the proof of Proposition~\ref{prop:e-system}(b). It is sufficient, not necessary. Proposition~\ref{prop:e-atoms} identifies the
limits without it, including the regime of exact recovery $\tau=0$ (for example, the absolute loss and a large atom of the noise at $0$).

(2) The theorem covers the Huber training loss, which Assumption~\ref{ass:smooth} does not cover.

(3) The bound of Step~4 grows like $K^{1/2}$, and Theorem~\ref{thm:smooth} gives no rate in $n$ for the member $\ltr_\eta$. So the argument
gives no \emph{rate} for $K=K_n\to\infty$, no power of $n$, and nothing at $K=n$. It does give a slowly growing range without a rate. Suppose
that for each fixed $K$ the ratio $p/m$ has a limit in $(0,\infty)$, and let $r_K$ be the limit of $\rho_n^2(K)$. Let $\bar K_n$ be the
largest $J\le n$ such that
\[
\abs{\rho_{n'}^2(K)-r_K}\le1/J\qquad\text{for all $K\le J$ and all multiples $n'\ge n$ of $K$;}
\]
$J=1$ is allowed and is no condition. For each $J$ the condition holds for $n$ large, by the convergence at each fixed $K\le J$. So
$\bar K_n\to\infty$, and the supremum of $\abs{\rho_n^2(K)-r_K}$ over $K\le\bar K_n$, $K\mid n$, tends to $0$. The number $\bar K_n$ is not
computable from the proof.

(4) Convex Lipschitz losses with a flat minimum, for example the $\epsilon$-insensitive loss, are outside (C). They are not treated.

(5) Proposition~\ref{prop:e-ridge-fit} is known in part. For a random signal, the convergence of $\norm{e_T}^2$ is in substance the risk
limit of \citet[Theorem~4.1 and Section~5.2]{thrampoulidis2018precise}. The law \eqref{eq:critical-ridge-law} is what is new.
\end{remark}

\begin{proposition}[Atoms of the noise at the kinks]\label{prop:e-atoms}
Assume everything in Theorem~\ref{thm:nonsmooth-ridge} except (N). Let $\ltr_\eta$ be the losses of Lemma~\ref{lem:e-smoothing} and
$(\tau_\eta,c_\eta)$ their solutions.
\begin{enumerate}[label=\textup{(\alph*)}]
\item If $\Prob(\eps\in\eKink)<\aspect$, then the system \eqref{eq:P1}--\eqref{eq:P2} for $\ltr$ has a solution in $(0,\infty)^2$.
\item If the system has a solution $(\tau,c)$ in $(0,\infty)^2$, then it is the only one, $(\tau_\eta,c_\eta)\to(\tau,c)$, and the
conclusions of Theorem~\ref{thm:nonsmooth-ridge} and Proposition~\ref{prop:e-ridge-fit} hold.
\item If the system has no solution in $(0,\infty)^2$, then $(\tau_\eta,c_\eta)\to(0,0)$, $\norm{e_T}\to0$ in probability and in every
$L^k$, $\E g^2\to\Var L(\eps)$ and $n\Var(\CV-\Errfold)\to\Var L(\eps)$. So if $\Var L(\eps)>0$, then $\rho_n^2\to1$.
\end{enumerate}
\end{proposition}

\begin{proof}
\textbf{Step 1 (limit points).} In the proof of Proposition~\ref{prop:e-system}(b), Steps 1 to 4, 6 and 7 do not use (N). By
\eqref{eq:e7-3-3}, a limit point $(\tau_\infty,c_\infty)$ with $c_\infty=0$ has $\tau_\infty=0$. Step~4 there excludes $c_\infty>0$,
$\tau_\infty=0$. By Step~6 there, a limit point in $(0,\infty)^2$ is a solution. So every limit point of $(\tau_\eta,c_\eta)$, $\eta\to0$, is
either $(0,0)$ or a solution, and there is at most one solution by Proposition~\ref{prop:e-system}(a).

\textbf{Step 2 (the ratio $c/\tau$ at a degenerate limit).} Let $(\tau_\eta,c_\eta)\to(0,0)$ along a sequence. As in Step~5 of the proof of
Proposition~\ref{prop:e-system}(b), put $\widehat\psi_\eta=\Psi^\eta_{c_\eta}(\eps+\tau_\eta Z)/c_\eta$. Then $\abs{\widehat\psi_\eta}\le\eLip$,
and almost surely every limit point of $\widehat\psi_\eta$ is in $\partial\ltr(\eps)$.

When $\eps\ne0$ the compact set $\partial\ltr(\eps)$ does not contain $0$, so $\liminf\widehat\psi_\eta^2>0$. By Fatou's lemma and
$\Prob(\eps\ne0)>0$, $\liminf\E\widehat\psi_\eta^2>0$. Equation \eqref{eq:P2} gives $\aspect\tau_\eta^2/c_\eta^2\ge\E\widehat\psi_\eta^2$. So
$c_\eta/\tau_\eta$ stays bounded.

\textbf{Step 3 (proof of (a)).} Suppose that there is no solution. By Step~1, $(\tau_\eta,c_\eta)\to(0,0)$. Let $\mathcal E=\{\eps\in\eKink\}$.
Use \eqref{eq:P1}, and (T5) given $\eps$ on the complement $\mathcal E^c$; $Z$ is independent of $\eps$. This gives
\[
\aspect-\lambda c_\eta=\E\bigl[(\Psi^\eta_{c_\eta})'(\eps+\tau_\eta Z);\ \mathcal E\bigr]
+\frac{c_\eta}{\tau_\eta}\,\E\bigl[Z\widehat\psi_\eta;\ \mathcal E^c\bigr].
\]
The first term is at most $\Prob(\mathcal E)$, because $0\le(\Psi^\eta_c)'\le1$.

On $\mathcal E^c$, $\partial\ltr(\eps)=\{\ltr'(\eps)\}$ and $\widehat\psi_\eta\to\ltr'(\eps)$. By dominated convergence,
$\E[Z\widehat\psi_\eta;\mathcal E^c]\to\E[Z]\,\E[\ltr'(\eps);\mathcal E^c]=0$. By Step~2 the second term tends to $0$.

The left side tends to $\aspect$. So $\aspect\le\Prob(\mathcal E)$, which contradicts the hypothesis.

\textbf{Step 4 (proof of (b): set-up).} Let $(\tau,c)$ be the solution. By Step~1 it is enough to exclude a sequence with
$(\tau_\eta,c_\eta)\to(0,0)$. Suppose that there is one. Let $\eSad$ be the function of Step~1 of the proof of
Proposition~\ref{prop:e-system}(a) for $\ltr$, and $\eSad_\eta$ the same function for $\ltr_\eta$. Put
\[
t_\eta=Q_\eta(\tau_\eta,c_\eta)^{1/2},\qquad v_\eta=(\tau_\eta,t_\eta),\qquad
\upsilon_\eta=\frac{t_\eta}{c_\eta}=(\E\widehat\psi_\eta^2)^{1/2}.
\]
By Step~2, and passing to a subsequence, $\upsilon_\eta\to\upsilon'$ with $0<\upsilon'\le\eLip$. Also $t_\eta=\upsilon_\eta c_\eta\to0$, so
$v_\eta\to0$.

\textbf{Step 5 ($\eSad$ near $v=0$).} We have $\abs{\eEnv^\eta_c-\eEnv_c}\le\omega_\eta$, so $\abs{\eSad_\eta-\eSad}\le\omega_\eta$ everywhere.
Write $r=w+(r-w)$ in the definition of $\eEnv_c$. Then $\ltr(r)\ge\ltr(w)-\eLip\abs{r-w}$ gives
\[
\ltr(w)-\frac{c\,\eLip^2}2\le\eEnv_c(w)\le\ltr(w).
\]
Moreover $\abs{\ltr(\eps+aZ)-\ltr(\eps)}\le\eLip\,a\,\abs Z$. So, as $v=(a,t)\to0$,
\begin{equation}\label{eq:e7-4-2}
\eSad(v,\upsilon)\to\eSad^0:=\E\,\ltr(\eps)+\frac{\lambda\sigen^2}2,
\end{equation}
uniformly for $\upsilon$ in a compact subset of $(0,\infty)$.

\textbf{Step 6 (the value at $\upsilon'$).} By Steps 3 to 5 of the proof of Proposition~\ref{prop:e-system}(a), $(v_\eta,\upsilon_\eta)$ is a
saddle point of $\eSad_\eta$. So $\eSad_\eta(v_\eta,\upsilon_\eta)\le\eSad_\eta(v,\upsilon_\eta)$ for every $v\in(0,\infty)^2$. Let $\eta\to0$ with
$v$ fixed. The left side tends to $\eSad^0$ by Step~5. The right side tends to $\eSad(v,\upsilon')$, because $\eSad$ is continuous in
$\upsilon$. So $\eSad^0\le\eSad(v,\upsilon')$ for every $v$.

\textbf{Step 7 (comparison with the solution).} Let $v_\star=(\tau,Q(\tau,c)^{1/2})$ and $\upsilon_\star=Q(\tau,c)^{1/2}/c$. Then
$(v_\star,\upsilon_\star)$ is a saddle point of $\eSad$. By Step~6 and the two saddle inequalities, for every $v$,
\[
\eSad^0\le\eSad(v_\star,\upsilon')\le\eSad(v_\star,\upsilon_\star)\le\eSad(v,\upsilon_\star).
\]
Let $v\to0$ and use \eqref{eq:e7-4-2}: $\eSad(v_\star,\upsilon_\star)\le\eSad^0$. So
$\eSad(v_\star,\upsilon_\star)=\eSad^0=\min_v\eSad(v,\upsilon_\star)$.

\textbf{Step 8 (contradiction).} Put $f(x)=\eSad(xv_\star,\upsilon_\star)$ for $x\in(0,1]$ and $f(0)=\eSad^0$. By \eqref{eq:e7-4-2}, $f$ is
continuous on $[0,1]$. By Step~4 of the proof of Proposition~\ref{prop:e-system}(a), $f$ is a convex function plus
$(\lambda/2)\tau^2x^2$. So $f$ is strictly convex. But $f(0)=f(1)=\eSad^0$ and $f\ge\eSad^0$ by Step~7, while strict convexity gives
$f(1/2)<\eSad^0$. This is a contradiction. So $(\tau_\eta,c_\eta)\to(\tau,c)$.

\textbf{Step 9 (end of (b)).} Lemma~\ref{lem:e-pair} and Steps 1 to 8 of the proof of Theorem~\ref{thm:nonsmooth-ridge} use (N) only
through the convergence $(\tau_\eta,c_\eta)\to(\tau,c)$. So they hold.

\textbf{Step 10 (proof of (c): the fit).} By Step~1, $(\tau_\eta,c_\eta)\to(0,0)$. By Step~2 of the proof of
Theorem~\ref{thm:nonsmooth-ridge}, $\bigl|\norm{e_T}-\norm{e_T^\eta}\bigr|\le(8\,\eLip\,\eta/\lambda)^{1/2}$ for every data set. By
Proposition~\ref{prop:d-one}, $\norm{e_T^\eta}\to\tau_\eta$ as $n\to\infty$ in every $L^k$. Let $n\to\infty$, and then $\eta\to0$. So
$\norm{e_T}\to0$ in every $L^k$.

\textbf{Step 11 (proof of (c): the variances).} We have $V_L^\eta=\Var L(\eps+\tau_\eta Z)\to\Var L(\eps)$, because $L$ has at most quadratic
growth. Since $\abs{\Psi^\eta_{c_\eta}}\le c_\eta\eLip$,
\[
\abs{\aL^\eta(q)}\le c_\eta\,\eLip\,\E\abs{L'(\eps+\tau_\eta Z)}\to0,\qquad\text{uniformly in }q .
\]
By Step~2 of the proof of Proposition~\ref{prop:e-system}(c),
\[
\aspect-s\Gamma_\eta(q_s^\eta)\ge\aspect-s(\aspect-\lambda c_\eta)\ge(1-s)\aspect>0,
\]
because $K$ is fixed and so $s<1$. Hence $v^\eta\to(\Var L(\eps))^{1/2}$. The inequalities of Step~7 of the proof of
Theorem~\ref{thm:nonsmooth-ridge}, with $v$ and $V_L$ replaced by $(\Var L(\eps))^{1/2}$ and $\Var L(\eps)$, give the claim.
\end{proof}

In words: for every noise law with $\Prob(\eps\ne0)>0$, the limit of $n\Var(\CV-\Errfold)$ is identified. Either the limit system has a
solution and gives the law, or the ridge fit recovers $\betastar$ exactly in the limit and the folds decouple. A condition on the atom is
needed for the first case. For the absolute loss, $\aspect=0.1$, $\sigen=1$, $\lambda=0.05$ and an atom of mass $0.5$ at $0$, a numerical
search finds no solution of the system.

\subsubsection{The two-slope loss with a small ridge penalty}\label{app:e7-small}

In this part $\ltr$ is the two-slope loss \eqref{eq:critical-twoslope} with slopes $\omega_+,\omega_->0$ (least absolute deviations:
$\omega_+=\omega_-=1$). Moreover $\eps\sim\Normal(0,\sigma^2)$ with $\sigma>0$, $\aspect\in(0,1)$, $\sigen\ge0$ and $\lambda\ge0$. Assumption (N)
holds. The score $\Psic(w)$ is $w$ clipped to $[-c\,\omega_-,c\,\omega_+]$, and $\Psic'$ is the indicator of
$I_c=(-c\,\omega_-,c\,\omega_+)$. The residual is $W=\eps+\tau Z\sim\Normal(0,R)$ with $R=\sigma^2+\tau^2$.

\textbf{The limit objects in closed form.}
Let $z=c/\sqrt R$, let $\Phi$ and $\varphi$ be the standard normal distribution function and density, and let $\clip(Z;-\omega_-z,\omega_+z)$ be
$Z$ clipped to $[-\omega_-z,\omega_+z]$. Put
\[
\mathsf k(z)=\Prob(-\omega_-z<Z<\omega_+z),\qquad \mathsf g(z)=\E\,\clip(Z;-\omega_-z,\omega_+z)^2 .
\]
Then $G(\tau,c)=\mathsf k(z)$ and $Q(\tau,c)=R\,\mathsf g(z)$. For least absolute deviations these are the functions $\mathsf k$ and $\mathsf g$ of
Section~\ref{app:e-approach}.

\begin{lemma}\label{lem:e-kg}
The functions $\mathsf k$ and $\mathsf g$ are continuous and strictly increasing on $[0,\infty)$, $\mathsf k(0)=\mathsf g(0)=0$, both tend to $1$ at
infinity, and
\[
\mathsf g'(z)=2z\bigl[\omega_+^2\Prob(Z>\omega_+z)+\omega_-^2\Prob(Z<-\omega_-z)\bigr].
\]
Moreover $\mathsf k(z)-\mathsf g(z)=z\,\mathsf j(z)>0$ for $z>0$, where
\[
\mathsf j(z):=\sum_{\omega\in\{\omega_+,\omega_-\}}\omega\,\bigl[\varphi(\omega z)-\omega z\,(1-\Phi(\omega z))\bigr],\qquad
\mathsf j'(z)=-\frac{\mathsf g'(z)}{2z},
\]
and the sum has one term for each of the two signs (also when $\omega_+=\omega_-$).
\end{lemma}

\begin{proof}
\textbf{Step 1.} Differentiate under the integral. This gives $\mathsf g'$ and the monotonicity.

\textbf{Step 2.} Since $(x\varphi)'=(1-x^2)\varphi$,
\[
\int_{-A}^{B}(1-x^2)\,\varphi(x)\,dx=B\varphi(B)+A\varphi(A).
\]
So $\mathsf k-\mathsf g=\sum_\omega\bigl[\omega z\,\varphi(\omega z)-(\omega z)^2(1-\Phi(\omega z))\bigr]$.

\textbf{Step 3 (positivity).} Use $\varphi(t)>t\,(1-\Phi(t))$ for $t>0$.

\textbf{Step 4.} Finally, $\frac d{dz}\bigl[\varphi(\omega z)-\omega z(1-\Phi(\omega z))\bigr]=-\omega\,(1-\Phi(\omega z))$.
\end{proof}

\textbf{The system.}
Equation \eqref{eq:P1} is $\mathsf k(z)+\lambda c=\aspect$. Equation \eqref{eq:P2} is
$R\,\mathsf g(z)+(\lambda c)^2\sigen^2/\aspect=\aspect(R-\sigma^2)$. For $\lambda=0$ it has exactly one solution:
\[
z_0=\mathsf k^{-1}(\aspect),\quad R_0=\frac{\aspect\sigma^2}{\aspect-\mathsf g(z_0)},\quad
\tau_0^2=\frac{\sigma^2\,\mathsf g(z_0)}{\aspect-\mathsf g(z_0)},\quad c_0=z_0\sqrt{R_0},
\]
where $\aspect-\mathsf g(z_0)=\mathsf k(z_0)-\mathsf g(z_0)>0$ by Lemma~\ref{lem:e-kg}.

\begin{lemma}[Existence and uniqueness for $\lambda>0$]\label{lem:e-two-slope-system}
For every $\lambda>0$ the system \eqref{eq:P1}--\eqref{eq:P2} of the two-slope loss has exactly one solution $(\tau_\lambda,c_\lambda)$ in
$(0,\infty)^2$.
\end{lemma}

\begin{proof}
\textbf{Step 1.} In the variable $z=c/\sqrt R$, \eqref{eq:P1} is $c=(\aspect-\mathsf k(z))/\lambda$. Since $\mathsf k$ is strictly increasing with
$\mathsf k(z_0)=\aspect$, $c>0$ means $0<z<z_0$. Then $R=c^2/z^2$.

\textbf{Step 2.} Equation \eqref{eq:P2} is $R\,(\aspect-\mathsf g(z))=\aspect\sigma^2+(\lambda c)^2\sigen^2/\aspect$. Divide by
$(\lambda c)^2=(\aspect-\mathsf k(z))^2$ and use $R/(\lambda c)^2=1/(\lambda z)^2$:
\begin{equation}\label{eq:e7-5-0}
\frac{\aspect-\mathsf g(z)}{(\lambda z)^2}=\frac{\aspect\sigma^2}{(\aspect-\mathsf k(z))^2}+\frac{\sigen^2}\aspect,\qquad 0<z<z_0 .
\end{equation}

\textbf{Step 3.} By Lemma~\ref{lem:e-kg}, $\aspect-\mathsf g(z)\ge\aspect-\mathsf g(z_0)>0$ on $(0,z_0)$, and $\mathsf g$ is strictly increasing. So the
left side is continuous and strictly decreasing, from $+\infty$ at $z\to0$ to a finite value at $z_0$. The right side is continuous and
strictly increasing, from a finite value at $z\to0$ to $+\infty$ at $z\to z_0$. So \eqref{eq:e7-5-0} has exactly one root $z$.

\textbf{Step 4.} This root gives $c>0$. By \eqref{eq:P2},
\[
R=\frac{\aspect\sigma^2+(\lambda c)^2\sigen^2/\aspect}{\aspect-\mathsf g(z)}>\sigma^2,
\]
because $0<\mathsf g(z)<\aspect$. So $\tau^2=R-\sigma^2>0$.
\end{proof}

\textbf{Pair objects.}
The pair $(W_1,W_2)$ is centred Gaussian with variances $R$ and covariance $\sigma^2+q$. We have
$\Gamma(q)=\Prob(W_1\in I_c,\,W_2\in I_c)$ and $\Gamma_1=\Gamma(\tau^2)=\mathsf k(z)$. For the squared evaluation loss, Gaussian integration by
parts gives $\aL(q)=2(\sigma^2+q)\,\mathsf k(z)$ and $V_L=2R^2$. So, with $c_{12}=(\sigma^2+q_s)/R$, we have
\begin{equation}\label{eq:e7-5-1}
\infl(\aspect,s;\lambda)=1+\frac{2(\aspect-\lambda c)^2c_{12}^2}{\aspect-s\Gamma(q_s)},\qquad
\infl_0(\aspect,s)=1+\frac{2\aspect^2c_{12}^2}{\aspect-s\Gamma_0(q_s^0)} .
\end{equation}
The second formula is the case $\lambda=0$. For $\omega_+=\omega_-=1$ it is \eqref{eq:lad-formula}, with $\Gamma_0=\Pi_0$. For $\lambda=0$ and
$s<1$, $q_s^0$ is unique: Steps 1 to 3 of the proof of Proposition~\ref{prop:e-system}(c) hold with contraction constant $s$.

\textbf{Notation for the growth in $K$.}
Since $\Gamma_1=\aspect-\lambda c$ by \eqref{eq:P1}, put
\begin{gather*}
\gap=\gap(\lambda)=\frac{\aspect-\Gamma_1}\aspect=\frac{\lambda c}\aspect,\qquad
\calA(s)=\frac\aspect{\aspect-s\Gamma(q_s)},\qquad x_s=1-\frac{q_s}{\tau^2},\\
\eFg(x)=\frac{\Gamma_1-\Gamma(\tau^2(1-x))}\aspect,\qquad a_0=\frac{(\lambda c)^2\sigen^2}{\aspect^2\tau^2},\\
F_1=f_W(c\,\omega_+)+f_W(-c\,\omega_-),\qquad \Cstar(\tau,c)=\frac{2\tau F_1}{3\sqrt\pi\,\aspect},\qquad \Cstar=\Cstar(\tau_0,c_0),
\end{gather*}
where $f_W$ is the density of $\Normal(0,R)$. For least absolute deviations $F_1=2f_W(c)$. The scaling function is that of
\eqref{eq:e-scaling},
\[
\eSc(u)=\frac1{1+\frac32\sqrt{\xi(u)}},\qquad\text{$\xi(u)$ the root of }\ \xi+\xi^{3/2}=u .
\]
It satisfies $\eSc(0)=1$, $\eSc(u)\,\frac32u^{1/3}\to1$ as $u\to\infty$, and $\sup_u\abs{u\,\eSc'(u)}\le1/8$.

To see the last bound, put $y=\sqrt\xi$, so that $u=y^2+y^3$. Then
\[
\frac{du}{dy}=2y\bigl(1+\tfrac32y\bigr),\qquad\frac{d\eSc}{dy}=-\frac{3/2}{(1+\frac32y)^2},\qquad
\abs{u\,\eSc'(u)}=\frac34\,\frac{y(1+y)}{(1+\frac32y)^3}.
\]
This is at most $1/8$, because
\[
\bigl(1+\tfrac32y\bigr)^3-6y(1+y)=1-\tfrac32y+\tfrac34y^2+\tfrac{27}8y^3>0:
\]
the quadratic part has discriminant $\frac94-3<0$.

\begin{lemma}[The two kinks]\label{lem:e-kinks}
Let $(\tau,c)$ range over a compact subset of $(0,\infty)^2$. Let $\varphi_2(y_1,y_2;x')$ be the density at $(y_1,y_2)$ of the centred
Gaussian pair with variances $R$ and covariance $R-\tau^2x'$. Write $u_+=c\,\omega_+$ and $u_-=-c\,\omega_-$. Then for $x\in[0,1]$
\begin{equation}\label{eq:e7-5-2}
\aspect\,\eFg(x)=\tau^2\int_0^x\bigl[\varphi_2(u_+,u_+;x')+\varphi_2(u_-,u_-;x')-2\varphi_2(u_-,u_+;x')\bigr]\,dx',
\end{equation}
and
\begin{gather*}
\eFg(x)=\tfrac32\,\Cstar(\tau,c)\sqrt x\,\bigl(1+\mathsf h(x)\bigr),\qquad
\int_0^x\eFg=\Cstar(\tau,c)\,x^{3/2}\bigl(1+\mathsf h_2(x)\bigr),\\
\abs{\mathsf h(x)},\ \abs{\mathsf h_2(x)}\le C_2\,x,
\end{gather*}
with $C_2$ depending only on the compact set and on $(\sigma,\omega_+,\omega_-)$. Moreover $\eFg$ is non-decreasing on $[0,1]$ and
$\eFg(0)=0$.
\end{lemma}

\begin{proof}
In this proof $C$ is a constant that depends only on the compact set and on $(\sigma,\omega_+,\omega_-)$.

\textbf{Step 1 (Plackett's identity).} The density $\varphi_{(q)}$ of the pair with covariance $\sigma^2+q$ satisfies
$\partial_q\varphi_{(q)}=\partial_{y_1}\partial_{y_2}\varphi_{(q)}$. Indeed, its characteristic function is
$\exp\bigl(-\frac R2(t_1^2+t_2^2)-(\sigma^2+q)t_1t_2\bigr)$, and the $q$-derivative brings the factor $-t_1t_2=(-it_1)(-it_2)$.

\textbf{Step 2.} Integrate over the square $I_c\times I_c$. For $\abs q<\tau^2$,
\[
\frac{d\Gamma}{dq}=\varphi_{(q)}(u_+,u_+)+\varphi_{(q)}(u_-,u_-)-2\varphi_{(q)}(u_-,u_+).
\]
$\Gamma$ is continuous on $[0,\tau^2]$. Integrate from $q=\tau^2(1-x)$ to $\tau^2$, with $q=\tau^2(1-x')$. This is \eqref{eq:e7-5-2}.

\textbf{Step 3 (diagonal terms).} Let $y=\tau^2x'/R$, which is one minus the correlation. Then
\[
\varphi_2(u,u;x')=\frac{\exp\bigl(-\frac{u^2}{R(2-y)}\bigr)}{2\pi R\sqrt{y(2-y)}}=\frac{f_W(u)}{\sqrt{4\pi Ry}}\,\mathsf E_1(y),\qquad
\mathsf E_1(y)=\frac{\exp\bigl(-\frac{u^2}{2R}\,\frac y{2-y}\bigr)}{(1-y/2)^{1/2}},
\]
and $\abs{\mathsf E_1(y)-1}\le\max(1,u^2/(2R))\,y$ for $y\in(0,1]$. Note that $(4\pi Ry)^{-1/2}=1/(2\tau\sqrt{\pi x'})$.

\textbf{Step 4 (off-diagonal term).} Let $w=u_+-u_-$. The exponent of $\varphi_2(u_-,u_+;x')$ is
\[
-\frac{w^2-2y\,\abs{u_-}u_+}{2Ry(2-y)} .
\]
Since $\abs{u_-}u_+\le w^2/4$, it is at most $-w^2/(4Ry)$. So
\[
\varphi_2(u_-,u_+;x')\le\frac1{2\pi R\sqrt y}\,\exp\Bigl(-\frac{w^2}{4Ry}\Bigr)\le C\,y^{1/2},
\]
where we used $\exp(-t)\le1/(e\,t)$, with $e$ the base of the natural logarithm.

\textbf{Step 5 (sum).} The integrand of \eqref{eq:e7-5-2} times $\tau^2$ equals
\[
\frac{\tau F_1}{2\sqrt{\pi x'}}\,\bigl(1+\mathsf h_1(x')\bigr),\qquad\abs{\mathsf h_1}\le Cx'.
\]
Integrate once and twice, with $\Cstar(\tau,c)=2\tau F_1/(3\sqrt\pi\,\aspect)$.

\textbf{Step 6 (monotonicity).} $\Gamma=P'$ is a power series in $q$ with non-negative coefficients on $(-\tau^2,\tau^2)$, by Step~1 of the
proof of Proposition~\ref{prop:e-system}(c), and it is continuous on $[0,\tau^2]$. So it is non-decreasing on $[0,\tau^2]$.
\end{proof}

\begin{proposition}[Two-slope loss with a ridge penalty]\label{prop:e-two-slope}
In the setting of this part the following hold.
\begin{enumerate}[label=\textup{(\alph*)}]
\item (The estimator.) Under (A1), (A5) and (A6), for every $\lambda>0$ and every fixed $K\ge2$,
\[
n\Var(\CV-\Errfold)\to V_L+\frac{\aL(q_s)^2}{\aspect-s\Gamma(q_s)},\qquad\E g^2\to V_L .
\]
For the squared evaluation loss $\lim_n\rho_n^2(K)=\infl(\aspect,s_K;\lambda)$ of \eqref{eq:e7-5-1}. All objects are those of the two-slope loss
with penalty $\lambda$.
\item ($\lambda\to0$ at fixed $s$.) $(\tau_\lambda,c_\lambda)\to(\tau_0,c_0)$, with $z_\lambda\le z_0$ and
$R_\lambda\le\aspect(\sigma^2+\sigen^2)/(\aspect-\mathsf g(z_0))$. For every $s_1<1$, uniformly in $s\in[0,s_1]$:
$q_s\to q_s^0$, $\Gamma(q_s)\to\Gamma_0(q_s^0)$, $\aL(q_s)\to\aL^0(q_s^0)$ and $V_L\to V_L^0$ (for any $L$ in (A6)), and
$\infl(\aspect,s;\lambda)\to\infl_0(\aspect,s)$.
\end{enumerate}
From here on $L$ is the squared loss.
\begin{enumerate}[label=\textup{(\alph*)},start=3]
\item (Distance to criticality.) $\gap(\lambda)=\lambda c_\lambda/\aspect=(\lambda c_0/\aspect)(1+o(1))$. For each $\lambda>0$ the function
$s\mapsto\infl(\aspect,s;\lambda)$ is continuous and non-decreasing on $[0,1]$, and
\begin{align*}
\sup_s\infl(\aspect,s;\lambda)&=\infl(\aspect,1;\lambda)=1+\frac{2(\aspect-\lambda c_\lambda)^2}{\lambda c_\lambda}\\
&=\frac{2\aspect}\gap\,(1+o(1))=\frac{2\aspect^2}{\lambda c_0}\,(1+o(1)).
\end{align*}
\item (Master relation.) There are $\lambda_1>0$, $s_1<1$ and constants $C_3,C_4$, depending only on
$\aspect,\sigma,\sigen,\omega_+,\omega_-$, such that for $\lambda\in(0,\lambda_1]$ and $s\in[s_1,1]$
\begin{equation}\label{eq:e7-5-3}
\begin{gathered}
x_s\le C_3(1-s)^{2/3},\qquad \gap\,\calA(s)=\frac{\eSc\bigl(u(1+r_1)\bigr)}{1+r_2},\qquad u:=\frac{\Cstar^2(1-s)}{\gap^3},\\
\abs{r_1}+\abs{r_2}\le C_4\Bigl(x_s+\Bigl|\frac{\Cstar(\tau_\lambda,c_\lambda)}\Cstar-1\Bigr|+a_0\Bigr).
\end{gathered}
\end{equation}
\item (Two regimes and scaling function.) For every $\vartheta>0$ there are $\varpi>0$, $s_\star<1$ and $\lambda_\star>0$ such that for
$\lambda\le\lambda_\star$ and $s\in[s_\star,1]$:
\begin{align*}
\Bigl|\frac{\calA(s)}{\frac23\Cstar^{-2/3}(1-s)^{-1/3}}-1\Bigr|&\le\vartheta&&\text{if }1-s\ge\gap^3/\varpi\quad\text{(critical growth)},\\
\abs{\gap\,\calA(s)-1}&\le\vartheta&&\text{if }1-s\le\varpi\,\gap^3\quad\text{(saturation)}.
\end{align*}
Moreover $\sup_{s\in[0,1]}\bigl|\gap\,\calA(s)-\eSc\bigl(\Cstar^2(1-s)/\gap^3\bigr)\bigr|\to0$ as $\lambda\to0$. In all cases
$\rho^2-1=2\aspect(1-\gap)^2c_{12}^2\,\calA(s)$ with $1-x_s\le c_{12}\le1$.
\item (The case $\lambda=0$.) Let $\calA_0$ be $\calA$ at $\lambda=0$. As $s\to1$,
\[
\calA_0(s)\,(1-s)^{1/3}\to\tfrac23\,\Cstar^{-2/3},\qquad
\bigl(\infl_0(\aspect,s)-1\bigr)(1-s)^{1/3}\to\frac{4\aspect}3\,\Cstar^{-2/3}.
\]
\end{enumerate}
\end{proposition}

Part~(a) is a statement about the estimator. Parts (b) to (f) are statements about the limit formulas. With (a) they become statements about
limits of the estimator.

\begin{proof}
\textbf{Part (a).}
The two-slope loss is in (C) with $\eLip=\max(\omega_+,\omega_-)$ and $\eKink=\{0\}$. Gaussian noise satisfies (A2) and (N). Apply
Theorem~\ref{thm:nonsmooth-ridge}. For the squared loss use \eqref{eq:e7-5-1}.

\textbf{Part (b).}
\emph{Step 1.} Equation \eqref{eq:P1} gives $\mathsf k(z)=\aspect-\lambda c\le\aspect$. So $z\le z_0$ and $\mathsf g(z)\le\mathsf g(z_0)<\aspect$. Since
$\lambda c\le\aspect$, \eqref{eq:P2} gives
\[
R\,(\aspect-\mathsf g(z))=\aspect\sigma^2+\frac{(\lambda c)^2\sigen^2}\aspect\le\aspect(\sigma^2+\sigen^2).
\]
So $R\le R_{\max}:=\aspect(\sigma^2+\sigen^2)/(\aspect-\mathsf g(z_0))$ and $c=z\sqrt R\le c_{\max}:=z_0\sqrt{R_{\max}}$.

\emph{Step 2.} Hence $\lambda c\le\lambda c_{\max}\to0$. So $\mathsf k(z)\to\aspect$, and $z\to z_0$ by Lemma~\ref{lem:e-kg}. Then
\[
R=\frac{\aspect\sigma^2+(\lambda c)^2\sigen^2/\aspect}{\aspect-\mathsf g(z)}\to R_0,\qquad c=z\sqrt R\to c_0 .
\]

\emph{Step 3.} In the variable $\varrho=q/\tau^2$, the pair $(W_1,W_2)/\sqrt R$ is standard with correlation
$(\sigma^2+\tau^2\varrho)/R$. Consider the maps that send $(z,r)$ to
\[
\Prob\bigl(Z_1,Z_2\in(-\omega_-z,\omega_+z)\bigr)\quad\text{and to}\quad
\E\bigl[\clip(Z_1;-\omega_-z,\omega_+z)\,\clip(Z_2;-\omega_-z,\omega_+z)\bigr],
\]
where $r\in[-1,1]$ is the correlation of $(Z_1,Z_2)$. For general $L$ consider also the analogous expectations that define $\aL$ and $V_L$.
All these maps are continuous in the parameters and in $r$, by dominated convergence; for the indicator, the boundary of the square has
measure zero under every Gaussian law concerned. On a compact set continuity is uniform. So $\mathsf P_\lambda(\varrho):=P(\tau^2\varrho)$,
$\Gamma(\tau^2\varrho)$ and $\aL(\tau^2\varrho)$ converge to the objects at $\lambda=0$, uniformly in $\varrho\in[0,1]$.

\emph{Step 4.} Equation \eqref{eq:P3} is $\varrho=\mathsf F_s(\varrho)=(s\,\mathsf P_\lambda(\varrho)+\mathsf b_0)/(\aspect\tau^2)$ with
$\abs{\mathsf F_s'}\le s$, by Steps 2 and 3 of the proof of Proposition~\ref{prop:e-system}(c), which hold for $\lambda\ge0$. Moreover
$\mathsf b_0\to0$. So for $s\le s_1$ the fixed points satisfy
\[
\abs{\varrho_s^\lambda-\varrho_s^0}\le\frac{\sup_\varrho\abs{\mathsf F_s^\lambda-\mathsf F_s^0}}{1-s_1}\to0 .
\]
The denominators in \eqref{eq:e7-5-1} are at least $\aspect(1-s_1)$, and $V_L\to V_L^0>0$. This proves (b).

\textbf{Part (c).}
\emph{Step 1.} Since $\Psic'$ is an indicator, $\Gamma_1=\E(\Psic')^2=\E\,\Psic'=\mathsf k(z)=\aspect-\lambda c$ by \eqref{eq:P1}. Then use (b). This
is the first claim.

\emph{Step 2.} $q_s$ is continuous and non-decreasing in $s$: it is the fixed point of a contraction that increases with $s$ and is
non-decreasing in $\varrho$ on $[0,1]$. $\Gamma$ is continuous and non-decreasing on $[0,\tau^2]$. So $s\Gamma(q_s)$ and $c_{12}$ are
non-decreasing, and \eqref{eq:e7-5-1} is non-decreasing in $s$.

\emph{Step 3.} At $s=1$: $q_1=\tau^2$, because it solves \eqref{eq:P3} by \eqref{eq:P2}. So $c_{12}=1$ and $\aspect-\Gamma_1=\lambda c$.

\textbf{Part (d).}
Write $C_{\star,\lambda}=\Cstar(\tau_\lambda,c_\lambda)$. By (b) there is $\lambda_1$ such that for $\lambda\le\lambda_1$ the pair
$(\tau_\lambda,c_\lambda)$ stays in a compact subset of $(0,\infty)^2$, $\Cstar/2\le C_{\star,\lambda}\le2\Cstar$, $a_0\le1/4$ and $\gap\le1$. Let
$C_2$ be the constant of Lemma~\ref{lem:e-kinks} on that set, and $x_1:=\min(1/4,1/(2C_2))$. In this part $C$ is a constant that depends only on
the quantities listed in (d).

\emph{Step 1 (integral form).} Subtract \eqref{eq:P3} from \eqref{eq:P2}: $\aspect(\tau^2-q_s)=(1-s)Q+s\,(P(\tau^2)-P(q_s))$. With $x=1-q/\tau^2$,
\[
P(\tau^2)-P(q)=\tau^2\int_0^x\Gamma(\tau^2(1-x'))\,dx',\qquad\Gamma(\tau^2(1-x'))=\aspect\,(1-\gap-\eFg(x')).
\]
Divide by $\aspect\tau^2$ and use $Q=\aspect\tau^2(1-a_0)$, which is \eqref{eq:P2}. This gives
\begin{equation}\label{eq:e7-5-4}
\begin{split}
(1-s)\,x_s+s\,\gap\,x_s+s\int_0^{x_s}\eFg&=(1-s)(1-a_0),\\
\frac1{\calA(s)}&=(1-s)+s\,\gap+s\,\eFg(x_s).
\end{split}
\end{equation}

\emph{Step 2 ($x_s$ is small).} By $\eFg\ge0$ and Lemma~\ref{lem:e-kinks}, $\int_0^x\eFg\ge C_{\star,\lambda}\min(x,x_1)^{3/2}/2$. By
\eqref{eq:e7-5-4},
\[
\tfrac12\,s\,C_{\star,\lambda}\min(x_s,x_1)^{3/2}\le1-s .
\]
Choose $s_1\in[1/2,1)$ with $(8(1-s_1)/\Cstar)^{2/3}<x_1$. Then for $s\ge s_1$, $x_s\le C_3(1-s)^{2/3}<x_1$ with $C_3=(8/\Cstar)^{2/3}$.

\emph{Step 3 ($1-s$ is small against $x_s$).} By \eqref{eq:e7-5-4} and Lemma~\ref{lem:e-kinks},
\[
(1-s)(1-a_0-x_s)=s\,\gap\,x_s+s\int_0^{x_s}\eFg\le\gap\,x_s+\tfrac32\,C_{\star,\lambda}x_s^{3/2}.
\]
Since $1-a_0-x_s\ge1/2$,
\begin{equation}\label{eq:e7-5-5}
1-s\le2x_s\bigl(\gap+\tfrac32\,C_{\star,\lambda}\sqrt{x_s}\bigr)\le2(1+3\Cstar)\,x_s .
\end{equation}

\emph{Step 4 (reduced first equation).} Put $\widehat\xi:=C_{\star,\lambda}^2x_s/\gap^2$ and $\widetilde u:=\widehat\xi+\widehat\xi^{3/2}$, so that
$\widehat\xi=\xi(\widetilde u)$. Multiply the first equation of \eqref{eq:e7-5-4} by $C_{\star,\lambda}^2/\gap^3$:
\[
\frac{C_{\star,\lambda}^2(1-s)}{\gap^3}\,x_s+s\,\widehat\xi+s\,\widehat\xi^{3/2}(1+\mathsf h_2)=\frac{C_{\star,\lambda}^2(1-s)}{\gap^3}\,(1-a_0).
\]
Hence
\[
s\,\widetilde u\,(1+\mathsf h_3)=\Bigl(\frac{C_{\star,\lambda}}\Cstar\Bigr)^2u\,(1-a_0-x_s),\qquad
\mathsf h_3:=\frac{\mathsf h_2\,\widehat\xi^{3/2}}{\widetilde u},\quad\abs{\mathsf h_3}\le C_2x_s .
\]
So $\widetilde u=u(1+r_1)$ with
\[
1+r_1=\Bigl(\frac{C_{\star,\lambda}}\Cstar\Bigr)^2\frac{1-a_0-x_s}{s\,(1+\mathsf h_3)},\qquad
\abs{r_1}\le C\Bigl(x_s+\Bigl|\frac{C_{\star,\lambda}}\Cstar-1\Bigr|+a_0\Bigr),
\]
where the bound uses \eqref{eq:e7-5-5}.

\emph{Step 5 (reduced second equation).} By \eqref{eq:e7-5-4} and Lemma~\ref{lem:e-kinks},
\[
\frac1{\gap\,\calA(s)}=\frac{1-s}\gap+s+\tfrac32\,s\,\sqrt{\widehat\xi}\,(1+\mathsf h).
\]
By the first inequality of \eqref{eq:e7-5-5}, $(1-s)/\gap\le2x_s\bigl(1+\frac32\sqrt{\widehat\xi}\bigr)$. So
\[
\frac1{\gap\,\calA(s)}=\bigl(1+\tfrac32\sqrt{\widehat\xi}\,\bigr)(1+r_2),\qquad\abs{r_2}\le2x_s+2(1-s)+\abs{\mathsf h}\le Cx_s,
\]
again by \eqref{eq:e7-5-5}.

\emph{Step 6.} Since $1+\frac32\sqrt{\widehat\xi}=1/\eSc(\widetilde u)$, Steps 4 and 5 give \eqref{eq:e7-5-3}.

\textbf{Part (e).}
By (b), $\abs{C_{\star,\lambda}/\Cstar-1}+a_0\to0$ as $\lambda\to0$. By (d), $x_s\le C_3(1-s_\star)^{2/3}$ on $[s_\star,1]$. So $r_1$ and $r_2$ are as
small as we wish for $\lambda\le\lambda_\star$ and $s\ge s_\star$.

\emph{Step 1 (critical growth).} Here $u\ge\Cstar^2/\varpi$, so $u(1+r_1)$ is large and
\[
\eSc(u(1+r_1))=\tfrac23\,u^{-1/3}(1+r_1)^{-1/3}(1+o(1))\qquad\text{as }\varpi\to0 .
\]
With $u^{-1/3}/\gap=\Cstar^{-2/3}(1-s)^{-1/3}$,
\[
\calA(s)=\tfrac23\,\Cstar^{-2/3}(1-s)^{-1/3}\,\frac{(1+r_1)^{-1/3}(1+o(1))}{1+r_2}.
\]

\emph{Step 2 (saturation).} Here $u\le\Cstar^2\varpi$, so $\eSc(u(1+r_1))$ lies in $[\eSc(2\Cstar^2\varpi),1]$, and
$\eSc(2\Cstar^2\varpi)\to1$ as $\varpi\to0$.

\emph{Step 3 (scaling function).} Take $s'\in[s_1,1)$ so close to $1$, and then $\lambda$ so small, that
$C_4\bigl(C_3(1-s')^{2/3}+\abs{C_{\star,\lambda}/\Cstar-1}+a_0\bigr)\le1/2$. By \eqref{eq:e7-5-3}, $\abs{r_1},\abs{r_2}\le1/2$ on $[s',1]$. So
$\abs{\log(1+r_1)}\le2\abs{r_1}$ and $\abs{1/(1+r_2)-1}\le2\abs{r_2}$.

On $[s',1]$,
\[
\abs{\eSc(u(1+r_1))-\eSc(u)}\le\sup_v\abs{v\,\eSc'(v)}\,\abs{\log(1+r_1)}\le\frac{\abs{r_1}}2,
\]
and $\eSc\le1$. So
\[
\abs{\gap\,\calA(s)-\eSc(u)}\le\abs{r_1}+2\abs{r_2}\le C\Bigl(C_3(1-s')^{2/3}+\Bigl|\frac{C_{\star,\lambda}}\Cstar-1\Bigr|+a_0\Bigr).
\]

On $[0,s']$, $1/\calA\ge1-s$ by \eqref{eq:e7-5-4}. So $\gap\,\calA\le\gap/(1-s')\to0$, and $\eSc(u)\le\eSc(\Cstar^2(1-s')/\gap^3)\to0$. Let
$\lambda\to0$, and then $s'\to1$.

\emph{Step 4 (the ratio).} We have $\rho^2-1=2(G^2/\aspect)\,c_{12}^2\,\calA$ with $G=\aspect-\lambda c=\aspect(1-\gap)$ and
$c_{12}=(\sigma^2+q_s)/R=1-\tau^2x_s/R$.

\textbf{Part (f).}
For $\lambda=0$, \eqref{eq:e7-5-4} holds with $\gap=0$ and $a_0=0$, by the same derivation. Step~2 of part (d) gives
$x_s\le C_3(1-s)^{2/3}\to0$. The first equation gives
\[
\Cstar x_s^{3/2}(1+\mathsf h_2)=\frac{(1-s)(1-x_s)}s,\qquad\text{so}\qquad x_s=\Bigl(\frac{1-s}\Cstar\Bigr)^{2/3}(1+o(1)).
\]
The second equation gives
\[
\frac1{\calA_0(s)}=(1-s)+\tfrac32\,s\,\Cstar\sqrt{x_s}\,(1+\mathsf h)=\tfrac32\,\Cstar^{2/3}(1-s)^{1/3}(1+o(1)).
\]
Then $\infl_0-1=2\aspect\,c_{12}^2\,\calA_0$ with $c_{12}\to1$.
\end{proof}

\begin{proof}\textbf{of Theorem~\ref{thm:lad-ridge}.}
The limit $r_\lambda(K)=\infl(\aspect,s_K;\lambda)$ exists by Proposition~\ref{prop:e-two-slope}(a).

\textbf{Part (a).} This is Proposition~\ref{prop:e-two-slope}(a) and (b).

\textbf{Part (b).} This is Proposition~\ref{prop:e-two-slope}(c), with $s_K\to1$ and the continuity in $s$.

\textbf{Part (c).} This is Proposition~\ref{prop:e-two-slope}(e) with $1-s_K=1/(K-1)$, together with $c_{12}\to1$ and $\gap\to0$. (The small
constant of the theorem is the number $\varpi$ of the proposition divided by a constant that depends on $\Cstar$ only, because the theorem measures $K-1$
against $K_\star(\lambda)=\Cstar^2/\gap^3$.)
\end{proof}

In words: the limit ratio of ridge-penalised least absolute deviations grows like $(K-1)^{1/3}$, with the constant of the unpenalised
formula, as long as $K$ is much smaller than $K_\star(\lambda)$, which is of order $\lambda^{-3}$. Then it saturates at a level of order
$1/\lambda$. The number $K_\star$ is an order of magnitude: at $K-1=K_\star$ the value of $\gap\,\calA$ is $\eSc(1)=0.469$ in the limit.

The statements are at a fixed limit $\aspect$ of $p/m$, the same for every $K$. In particular, monotonicity in $K$ is claimed at fixed $p/m$
only. At fixed $p/n$, $\aspect$ changes with $K$.

Proposition~\ref{prop:e-two-slope} is the analogue, at $\eta=0$ and for general slopes, of Theorem~\ref{thm:e-approach}, which assumes $\eta>0$. It
is proved here independently.

\subsubsection{Moments of the error of unpenalised fits}\label{app:e7-moments}

\begin{lemma}[The $\ell_1$ norm on the sphere]\label{lem:e-l1}
Let $X$ be an $N\times p$ matrix with i.i.d.\ $\Normal(0,1)$ entries and $p\le\aspect_{\max}N$, $\aspect_{\max}<1$. Put
$\mathsf a_\star=120^{-1/(1-\aspect_{\max})}$ and $\mathsf c_\star=\mathsf a_\star/2$. Then
\[
\Prob\Bigl(\min_{\norm u=1}\norm{Xu}_1<\mathsf c_\star N\Bigr)\le2\exp(-N/2).
\]
\end{lemma}

\begin{proof}
\textbf{Step 1.} By (T3) of Section~\ref{app:d-tools}, $\Prob(\opnorm X\ge\sqrt N+\sqrt p+t)\le\exp(-t^2/2)$
\citep[Theorem~II.13]{davidson2001local}. Take $t=\sqrt N$. So $\Prob(\opnorm X>3\sqrt N)\le\exp(-N/2)$.

\textbf{Step 2 (small ball).} For a fixed unit vector $u$, $Xu\sim\Normal(0,I_N)$. Let $\mathsf a>0$. By Chernoff's bound with parameter
$1/\mathsf a$, and by $\E\exp(-t\abs Z)\le2\varphi(0)/t$,
\[
\Prob(\norm{Xu}_1\le\mathsf aN)\le e^N\Bigl(\sqrt{2/\pi}\,\mathsf a\Bigr)^N=\Bigl(e\,\mathsf a\sqrt{2/\pi}\Bigr)^N\le(2.2\,\mathsf a)^N,
\]
where $e$ is the base of the natural logarithm.

\textbf{Step 3 (net).} Let $\mathsf a=\mathsf a_\star$, and let $\mathsf{Net}$ be an $(\mathsf a/6)$-net of the unit sphere of $\R^p$ with at most
$(18/\mathsf a)^p$ points. Then
\begin{align*}
\Prob\Bigl(\min_{u'\in\mathsf{Net}}\norm{Xu'}_1\le\mathsf aN\Bigr)&\le(18/\mathsf a)^{\aspect_{\max}N}(2.2\,\mathsf a)^N
=\bigl(2.2\cdot18^{\aspect_{\max}}\,\mathsf a^{1-\aspect_{\max}}\bigr)^N\\
&\le(39.6/120)^N\le\exp(-N).
\end{align*}

\textbf{Step 4.} Work on the complement of the events of Steps 1 and 3. For $\norm u=1$ take $u'\in\mathsf{Net}$ with
$\norm{u-u'}\le\mathsf a/6$. Then
\[
\norm{Xu}_1\ge\norm{Xu'}_1-\sqrt N\,\opnorm X\,\norm{u-u'}\ge\mathsf aN-\frac{3N\mathsf a}6=\frac{\mathsf aN}2 .
\]
\end{proof}

\begin{lemma}[Moments of the error for two-slope losses]\label{lem:e-lad-moments}
Let $\ltr$ be a two-slope loss and $\mathsf A:=(\omega_++\omega_-)/\min(\omega_+,\omega_-)$, which is $2$ for least absolute deviations. Let $T$ have
$N$ points, let the $x_t\sim\Normal(0,I_p)$ be i.i.d.\ with $p\le\aspect_{\max}N$ and $\aspect_{\max}<1$, and let the $\eps_t$ be i.i.d.\ with all
moments, independent of the design. There is no assumption on $\betastar$. Let $e=b-\betastar$ for \emph{any} minimiser $b$ of
$\sum_{t\in T}\ltr(y_t-x_t^\T b)$. Then for every integer $k\ge1$ and every $N\ge(6k+6)/(1-\aspect_{\max})$,
\begin{align*}
\E\norm e^k&\le\Bigl(\frac{\mathsf A}{\mathsf c_\star}\Bigr)^k\E\abs\eps^k
+\mathsf A^kN^k\bigl(\E\abs\eps^{3k}\bigr)^{1/3}\Bigl(\frac{2\aspect_{\max}}{1-\aspect_{\max}}\Bigr)^{k/2}\bigl(2\exp(-N/2)\bigr)^{1/3}\\
&\le C\bigl(k,\aspect_{\max},\omega_+,\omega_-,\E\abs\eps^{3k}\bigr).
\end{align*}
The same bound holds for the minimiser of $\sum_{t\in T}\ltr(\eps_t-x_t^\T e)+(m\lambda/2)\norm e^2$, for every $\lambda\ge0$ and $m$, that is, for
a ridge penalty centred at $\betastar$.
\end{lemma}

\begin{proof}
\textbf{Step 1 (a bound for every data set).} The loss $\ltr$ is sublinear. So
$\ltr(-x_t^\T e)\le\ltr(\eps_t-x_t^\T e)+\ltr(-\eps_t)$. Sum over $t$ and use the optimality of $e$ against $0$; the penalty only helps:
\[
\sum_t\ltr(-x_t^\T e)\le\sum_t\bigl[\ltr(\eps_t)+\ltr(-\eps_t)\bigr]=(\omega_++\omega_-)\norm\eps_1 .
\]
Since $\ltr(v)\ge\min(\omega_+,\omega_-)\abs v$, this gives $\norm{Xe}_1\le\mathsf A\,\norm\eps_1$.

\textbf{Step 2 (the good event).} Let $\mathcal G=\{\min_{\norm u=1}\norm{Xu}_1\ge\mathsf c_\star N\}$. On $\mathcal G$,
$\norm e\le\mathsf A\norm\eps_1/(\mathsf c_\star N)$. By Jensen's inequality, $\E[\norm e^k;\mathcal G]\le(\mathsf A/\mathsf c_\star)^k\,\E\abs\eps^k$.

\textbf{Step 3 (the bad event).} Always $\norm{Xe}_1\ge\norm{Xe}\ge\lambda_{\min}(X^\T X)^{1/2}\norm e$. Write $\lambda_{\min}$ for
$\lambda_{\min}(X^\T X)$. By H\"older's inequality with exponents $3,3,3$ and Lemma~\ref{lem:e-l1},
\[
\E[\norm e^k;\mathcal G^c]\le\mathsf A^k\bigl(\E\norm\eps_1^{3k}\bigr)^{1/3}\bigl(\E\lambda_{\min}^{-3k/2}\bigr)^{1/3}\bigl(2\exp(-N/2)\bigr)^{1/3},
\]
and $\E\norm\eps_1^{3k}\le N^{3k}\,\E\abs\eps^{3k}$.

\textbf{Step 4 (negative moments).} We have
\[
\lambda_{\min}^{-1}\le\tr(X^\T X)^{-1}=\sum_{j\le p}\frac1{d_j^2},
\]
where $d_j$ is the distance of column $j$ of $X$ to the span of the others. The variable $d_j^2$ is chi-square with $\nu=N-p+1$ degrees of
freedom. For an integer $\mathsf r$ with $\nu>2\mathsf r$,
\[
\E(\chi^2_\nu)^{-\mathsf r}=\frac1{(\nu-2)(\nu-4)\cdots(\nu-2\mathsf r)}\le(\nu-2\mathsf r)^{-\mathsf r},
\]
and $(\sum_{i\le p}a_i)^{\mathsf r}\le p^{\mathsf r-1}\sum_ia_i^{\mathsf r}$ for $a_i\ge0$. So
\[
\E\lambda_{\min}^{-\mathsf r}\le\Bigl(\frac p{N-p+1-2\mathsf r}\Bigr)^{\mathsf r}.
\]
Let $\mathsf r$ be the smallest integer with $\mathsf r\ge3k/2$, and let $N\ge(6k+6)/(1-\aspect_{\max})$. Then
$N-p+1-2\mathsf r\ge(1-\aspect_{\max})N/2$. Hence
\[
\E\lambda_{\min}^{-3k/2}\le\bigl(\E\lambda_{\min}^{-\mathsf r}\bigr)^{3k/(2\mathsf r)}\le\Bigl(\frac{2\aspect_{\max}}{1-\aspect_{\max}}\Bigr)^{3k/2}.
\]

\textbf{Step 5.} Add Steps 2 and 3. The factor $N^k\exp(-N/6)$ is bounded.
\end{proof}

In particular $k=8$ is covered for $N\ge54/(1-\aspect_{\max})$. This is the first part of the moment hypothesis (M) of
Section~\ref{app:twofold}. The second part, on $x_1^\T e_T$, follows from the fit on $m-1$ points, by the remark on moments for least absolute
deviations at the end of that section. So it needs $m-1\ge54/(1-\aspect_{\max})$.

\textbf{The threshold on $N$.}
It comes from the proof and is not sharp.
\begin{itemize}
\item $\E\norm e^k$ is finite as soon as $N-p+1>k$. By Steps 1 and 3, $\norm e\le\mathsf A\norm\eps_1\lambda_{\min}^{-1/2}$, and $\eps$ is independent of
$X$. By Step~4, $\E\lambda_{\min}^{-k/2}<\infty$, because $\E(\chi^2_\nu)^{-k/2}<\infty$ for $\nu>k$.
\item It can be infinite for $N-p+1\le k$. Take $p=1$, $k\ge N$, and noise with $\Prob(\eps>\mathsf t)>0$ for some $\mathsf t>0$. Consider the event
$\{\eps_t>\mathsf t\text{ and }0<x_t\le h\text{ for all }t\}$. Its probability is at least $\mathrm{const}\cdot h^N$ as $h\to0$. On it, the objective is
strictly decreasing in $e$ on $e<\mathsf t/h$, because every residual $\eps_t-x_te$ is positive there. So $e\ge\mathsf t/h$. Hence
$\Prob(\abs e\ge u)\ge\mathrm{const}\cdot u^{-N}$ for large $u$, and $\E\abs e^k=\infty$.
\item So for $k\ge1/\aspect_{\max}$ some threshold on $N$ is needed (take $p=1$ and $N=k$). For $k<1/\aspect_{\max}$ none is needed. Indeed,
$1\le p\le\aspect_{\max}N$ gives $N-p+1\ge1/\aspect_{\max}>k$. So every moment of order $k$ is finite, and only finitely many pairs $(N,p)$ lie
below the threshold of the lemma.
\end{itemize}

\subsubsection{Least absolute deviations and quantile regression without penalty}\label{app:e7-lad}

In this part the loss is a two-slope loss, $\lambda=0$, $\eps\sim\Normal(0,\sigma^2)$ with $\sigma>0$, $p/m\to\aspect\in(0,1)$, and the design is
isotropic Gaussian. By regression equivariance, $\betahat_T=\betastar+e_T$, where $e_T$ is a minimiser of
\[
\eObj(e):=\frac1m\sum_{t\in T}\ltr(\eps_t-x_t^\T e),\qquad\abs T=m .
\]
So $\betastar$ plays no role. The numbers $\tau_0,c_0,z_0,R_0$ and the functions $\mathsf k,\mathsf g,\mathsf j$ are those of
Section~\ref{app:e7-small}.

\begin{lemma}[The scalar function]\label{lem:e-scalar}
For $a>0$ let $R_a=\sigma^2+a^2$, $W_a\sim\Normal(0,R_a)$, $z(a):=\mathsf g^{-1}(\aspect a^2/R_a)$, $c(a):=z(a)\sqrt{R_a}$, and
$\eLim(a):=\sqrt{R_a}\,\mathsf j(z(a))$. Then the following hold.
\begin{enumerate}[label=\textup{(\alph*)}]
\item $\E\,\Psic(W_a)^2<\aspect a^2$ if and only if $c<c(a)$, and
\[
\eLim(a)=\E\,\ltr\bigl(\prox_{c(a)}(W_a)\bigr)=\E\,\eEnv_{c(a)}(W_a)-\frac{\aspect a^2}{2c(a)} .
\]
\item $\eLim$ is $C^1$ on $(0,\infty)$ and $\eLim'(a)=\dfrac a{c(a)}\bigl(\mathsf k(z(a))-\aspect\bigr)$.
\item $\eLim'<0$ on $(0,\tau_0)$ and $\eLim'>0$ on $(\tau_0,\infty)$. So for every $\vartheta\in(0,\tau_0)$,
$\min\bigl(\eLim(\tau_0-\vartheta),\eLim(\tau_0+\vartheta)\bigr)>\eLim(\tau_0)$.
\end{enumerate}
\end{lemma}

\begin{proof}
\textbf{Part (a).}
$\E\,\Psic(W_a)^2=R_a\,\mathsf g(c/\sqrt{R_a})$ is strictly increasing in $c$ and equals $\aspect a^2$ at $c(a)$. (The number
$\aspect a^2/R_a<\aspect<1$ is in the range of $\mathsf g$.)

Moreover $\ltr(\prox_c(w))=\omega_+\max(w-c\,\omega_+,0)+\omega_-\max(-w-c\,\omega_-,0)$. Its mean at $w=\sqrt{R_a}\,Z$ is $\sqrt{R_a}\,\mathsf j(z)$ with
$z=c/\sqrt{R_a}$. The last equality of (a) is Lemma~\ref{lem:e-prox}(d) and $\E\,\Psi_{c(a)}(W_a)^2=\aspect a^2$.

\textbf{Part (b).}
\emph{Step 1.} Differentiate $\mathsf g(z(a))=\aspect a^2/R_a$: $\mathsf g'(z)\,z'=2\aspect a\sigma^2/R_a^2$.

\emph{Step 2.} We have $\eLim'=(a/\sqrt{R_a})\,\mathsf j(z)+\sqrt{R_a}\,\mathsf j'(z)\,z'$, and $\mathsf j'=-\mathsf g'/(2z)$ by Lemma~\ref{lem:e-kg}. So
$\sqrt{R_a}\,\mathsf j'(z)\,z'=-\aspect a\sigma^2/(R_a^{3/2}z)$.

\emph{Step 3.} With $z\,\mathsf j=\mathsf k-\mathsf g$ and $\mathsf g(z)=\aspect a^2/R_a$,
\begin{align*}
\eLim'&=\frac a{z\sqrt{R_a}}\Bigl[z\,\mathsf j(z)-\frac{\aspect\sigma^2}{R_a}\Bigr]
=\frac a{c(a)}\Bigl[\mathsf k(z)-\mathsf g(z)-\frac{\aspect\sigma^2}{R_a}\Bigr]\\
&=\frac a{c(a)}\bigl[\mathsf k(z)-\aspect\bigr].
\end{align*}

\textbf{Part (c).}
The map $a\mapsto\aspect a^2/R_a$ is strictly increasing. Hence so are $z(a)$ and $\mathsf k(z(a))$. We have $\mathsf k(z(a))=\aspect$ if and only if
$z(a)=z_0$, if and only if $\aspect a^2/(\sigma^2+a^2)=\mathsf g(z_0)$, if and only if $a=\tau_0$.
\end{proof}

\begin{lemma}[Near-minimisers have norm near $\tau_0$; given Theorem~\ref{thm:e-cgmt}]\label{lem:e-near-min}
In the setting of this part, for every $\vartheta\in(0,\tau_0)$ there is $\varpi>0$ such that, as $m\to\infty$,
\begin{equation}\label{eq:e7-7-1}
\Prob\Bigl(\text{there is }e\in\R^p\text{ with }\eObj(e)\le\min\eObj+\varpi\text{ and }\bigl|\norm e-\tau_0\bigr|\ge\vartheta\Bigr)\to0 .
\end{equation}
In particular every minimiser satisfies $\norm{e_T}\to\tau_0$ in probability.
\end{lemma}

\begin{proof}
The proof takes Theorem~\ref{thm:e-cgmt} as given. Let $\mathcal U=[-\omega_-,\omega_+]^m$, $\bar r=2\tau_0+1$,
$\eBall=\{\norm e\le\bar r\}$ and $\eShell=\{e\in\eBall:\bigl|\norm e-\tau_0\bigr|\ge\vartheta\}$.

\textbf{Step 1 (min-max form).} Since $\ltr(r)=\max_{u\in[-\omega_-,\omega_+]}ur$, we have
$m\,\eObj(e)=\max_{u\in\mathcal U}u^\T(\eps_T-Xe)$.

\textbf{Step 2 (the primary problems).} Let $\mathsf G:=-X$, which has i.i.d.\ standard normal entries and is independent of $\eps$, and let
$\mathsf p(e,u):=u^\T\eps_T$. In the notation of Theorem~\ref{thm:e-cgmt}, with $\mathcal S_u=\mathcal U$ and $\mathcal S_w=\eBall$ or $\eShell$,
\[
m\min_{\eBall}\eObj=\ePri_{\eBall}(\mathsf G),\qquad m\min_{\eShell}\eObj=\ePri_{\eShell}(\mathsf G).
\]
The sets $\eBall$ and $\mathcal U$ are convex and compact, $\eShell$ is compact, and $\mathsf p$ is bilinear and continuous.

Theorem~\ref{thm:e-cgmt} is applied conditionally on $\eps$, with $(g,h)$ taken independent of $\eps$. The inequalities are then integrated
over $\eps$. The sets $\eBall$, $\eShell$ and $\mathcal U$ depend neither on $\mathsf G$ nor on $\eps$.

\textbf{Step 3 (the auxiliary problems).} Here
\[
\eAux(g,h)=\min_{e\in\mathcal S_w}\max_{u\in\mathcal U}\ \norm e\,g^\T u+\norm u\,h^\T e+u^\T\eps_T .
\]
For $\norm e=a$ the inner maximum depends on $e$ only through $h^\T e\in[-a\norm h,a\norm h]$, and it is non-decreasing in $h^\T e$, because
$\norm u\ge0$. So its minimum over the sphere of radius $a$ is at $h^\T e=-a\norm h$. Put
\[
m\,\eLim_m(a):=\max_{u\in\mathcal U}\ u^\T(ag+\eps_T)-a\norm h\,\norm u .
\]
Then
\[
\eAux_{\eBall}=m\min_{0\le a\le\bar r}\eLim_m(a),\qquad
\eAux_{\eShell}=m\min_{a\in[0,\bar r],\,\abs{a-\tau_0}\ge\vartheta}\eLim_m(a).
\]

\textbf{Step 4 (dual form of $\eLim_m$).} We have $a\norm h\,\norm u=\max_{\norm v\le a\norm h}v^\T u$. Put $w:=ag+\eps_T$. By von Neumann's minimax
theorem (a bilinear function and two convex compact sets),
\begin{equation}\label{eq:e7-7-2}
m\,\eLim_m(a)=\min_{\norm v\le a\norm h}\max_{u\in\mathcal U}u^\T(w-v)=\min_{\norm v\le a\norm h}\sum_t\ltr(w_t-v_t).
\end{equation}
The function $(a,v)\mapsto\sum_t\ltr(ag_t+\eps_t-v_t)$ is jointly convex, and the set $\{(a,v):\norm v\le a\norm h\}$ is convex. So $\eLim_m$ is convex on
$[0,\infty)$.

\textbf{Step 5 (lower bound for $\eLim_m$).} For $c>0$ and any $v$, $\ltr(w_t-v_t)\ge\eEnv_c(w_t)-v_t^2/(2c)$: take $r=w_t-v_t$ in the definition of
$\eEnv_c$. So by \eqref{eq:e7-7-2},
\[
\eLim_m(a)\ge\frac1m\sum_t\eEnv_c(w_t)-\frac{a^2\norm h^2}{2cm}.
\]
The $w_t$ are i.i.d.\ $\Normal(0,R_a)$, and $\norm h^2/m\to\aspect$. By the weak law of large numbers the right side tends in probability to
$\E\,\eEnv_c(W_a)-\aspect a^2/(2c)$. Take $c=c(a)$ and use Lemma~\ref{lem:e-scalar}(a). So $\Prob(\eLim_m(a)>\eLim(a)-\iota)\to1$ for every $\iota>0$
and $a>0$.

\textbf{Step 6 (upper bound for $\eLim_m$).} Let $c<c(a)$ and $\widehat v_t:=\Psic(w_t)$. Then
$\frac1m\norm{\widehat v}^2\to\E\,\Psic(W_a)^2<\aspect a^2$ by Lemma~\ref{lem:e-scalar}(a), and $a^2\norm h^2/m\to\aspect a^2$. So
$\Prob(\norm{\widehat v}\le a\norm h)\to1$. On this event \eqref{eq:e7-7-2} gives
\[
\eLim_m(a)\le\frac1m\sum_t\ltr(\prox_c(w_t))\to\E\,\ltr(\prox_c(W_a)).
\]
As $c$ increases to $c(a)$ this tends to $\eLim(a)$. So $\Prob(\eLim_m(a)<\eLim(a)+\iota)\to1$ for every $\iota>0$.

\textbf{Step 7 (separation).} Let $4\varpi:=\min\bigl(\eLim(\tau_0-\vartheta),\eLim(\tau_0+\vartheta)\bigr)-\eLim(\tau_0)$, which is positive by
Lemma~\ref{lem:e-scalar}(c). Put
\begin{align*}
\mathcal E_1&:=\{\eLim_m(\tau_0)<\eLim(\tau_0)+\varpi\},\\
\mathcal E_2&:=\{\eLim_m(\tau_0-\vartheta)>\eLim(\tau_0)+3\varpi\ \text{ and }\ \eLim_m(\tau_0+\vartheta)>\eLim(\tau_0)+3\varpi\}.
\end{align*}
By Steps 5 and 6, $\Prob(\mathcal E_1\cap\mathcal E_2)\to1$.

On $\mathcal E_1\cap\mathcal E_2$, convexity of $\eLim_m$ gives $\eLim_m(a)\ge\eLim_m(\tau_0+\vartheta)$ for $a\ge\tau_0+\vartheta$. Indeed, with
$x=\vartheta/(a-\tau_0)$,
\[
\eLim_m(\tau_0+\vartheta)\le(1-x)\,\eLim_m(\tau_0)+x\,\eLim_m(a),\qquad\eLim_m(\tau_0)<\eLim_m(\tau_0+\vartheta).
\]
In the same way $\eLim_m(a)\ge\eLim_m(\tau_0-\vartheta)$ for $a\le\tau_0-\vartheta$. So on $\mathcal E_1\cap\mathcal E_2$
\[
\eAux_{\eShell}>m\,(\eLim(\tau_0)+3\varpi),\qquad\eAux_{\eBall}\le m\,\eLim_m(\tau_0)<m\,(\eLim(\tau_0)+\varpi).
\]

\textbf{Step 8 (transfer).} By Theorem~\ref{thm:e-cgmt}(i) for $(\eShell,\mathcal U)$,
\begin{align*}
\Prob\bigl(\ePri_{\eShell}<m(\eLim(\tau_0)+3\varpi)\bigr)&\le2\,\Prob\bigl(\eAux_{\eShell}\le m(\eLim(\tau_0)+3\varpi)\bigr)\\
&\le2\,\Prob\bigl((\mathcal E_1\cap\mathcal E_2)^c\bigr)\to0 .
\end{align*}
By Theorem~\ref{thm:e-cgmt}(ii) for $(\eBall,\mathcal U)$,
\[
\Prob\bigl(\ePri_{\eBall}>m(\eLim(\tau_0)+\varpi)\bigr)\le2\,\Prob\bigl(\eAux_{\eBall}\ge m(\eLim(\tau_0)+\varpi)\bigr)\le2\,\Prob(\mathcal E_1^c)\to0 .
\]

\textbf{Step 9.} So with probability tending to one, $\min_{\eShell}\eObj\ge\eLim(\tau_0)+3\varpi$ and $\min_{\eBall}\eObj\le\eLim(\tau_0)+\varpi$. On
this event every $e\in\eBall$ with $\eObj(e)\le\min_{\eBall}\eObj+\varpi$ is outside $\eShell$, that is, $\bigl|\norm e-\tau_0\bigr|<\vartheta$.

\textbf{Step 10 (removing the ball).} On the same event a minimiser $\widehat e$ of $\eObj$ over $\eBall$ has $\norm{\widehat e}<\tau_0+\vartheta<\bar r$.
It is a local, hence global, minimiser of the convex function $\eObj$. So $\min_{\eBall}\eObj=\min\eObj$.

Suppose that $\eObj(e)\le\min\eObj+\varpi$ and $\norm e>\bar r$. The segment from $\widehat e$ to $e$ meets the sphere of radius $\bar r$ at a point
$e'$, and $\eObj(e')\le\min\eObj+\varpi$ by convexity. This contradicts Step~9, because $\bar r\ge\tau_0+\vartheta$. So every $e$ with
$\eObj(e)\le\min\eObj+\varpi$ lies in $\eBall$, and Step~9 gives \eqref{eq:e7-7-1}.
\end{proof}

\begin{lemma}[The two fits are close; given Theorem~\ref{thm:e-cgmt}]\label{lem:e-ridge-close}
For $\lambda>0$ let $e_\lambda$ be the minimiser of $\eObj(e)+(\lambda/2)\norm e^2$, and let $e_0$ be a minimiser of $\eObj$. Then for
every data set
\[
\norm{e_\lambda}\le\norm{e_0}\qquad\text{and}\qquad\eObj(e_\lambda)\le\eObj(e_0)+\frac\lambda2\norm{e_0}^2 .
\]

For every $\vartheta\in(0,\tau_0)$, let $\varpi=\varpi(\vartheta)$ be the number of Lemma~\ref{lem:e-near-min} and
$\lambda(\vartheta):=\varpi/(4\tau_0^2)$. Then for every $\lambda\in(0,\lambda(\vartheta)]$,
\[
\Prob\bigl(\norm{e_\lambda-e_0}^2\ge16\,\tau_0\vartheta\bigr)\to0\qquad\text{as }m\to\infty .
\]
Consequently, as $\lambda\to0$,
\begin{equation}\label{eq:e7-7-3}
\Omega(\lambda):=\limsup_m\E\bigl[\norm{e_\lambda-e_0}^2(1+\norm{e_\lambda}^2+\norm{e_0}^2)\bigr]\to0 .
\end{equation}
\end{lemma}

\begin{proof}
\textbf{Step 1.} By optimality, $\eObj(e_\lambda)+(\lambda/2)\norm{e_\lambda}^2\le\eObj(e_0)+(\lambda/2)\norm{e_0}^2$ and
$\eObj(e_0)\le\eObj(e_\lambda)$. Subtract: $\norm{e_\lambda}\le\norm{e_0}$ and $\eObj(e_\lambda)-\eObj(e_0)\le(\lambda/2)\norm{e_0}^2$.

\textbf{Step 2.} Let $\mathcal E$ be the complement of the event in \eqref{eq:e7-7-1}, so $\Prob(\mathcal E)\to1$. On $\mathcal E$,
$\norm{e_0}<\tau_0+\vartheta<2\tau_0$. So for $\lambda\le\lambda(\vartheta)$, $\eObj(e_\lambda)\le\min\eObj+\varpi$. By convexity the midpoint
$\bar e=(e_0+e_\lambda)/2$ has $\eObj(\bar e)\le\min\eObj+\varpi/2$. So $e_0$, $e_\lambda$ and $\bar e$ are $\varpi$-near-minimisers, and their norms lie
in $(\tau_0-\vartheta,\tau_0+\vartheta)$.

\textbf{Step 3 (parallelogram identity).}
\[
\norm{e_\lambda-e_0}^2=2\norm{e_\lambda}^2+2\norm{e_0}^2-4\norm{\bar e}^2<4(\tau_0+\vartheta)^2-4(\tau_0-\vartheta)^2=16\,\tau_0\vartheta .
\]

\textbf{Step 4 (proof of \eqref{eq:e7-7-3}).} On $\mathcal E$ the integrand is at most $16\,\tau_0\vartheta\,(1+8\tau_0^2)$. Off $\mathcal E$ it is at most
$4\norm{e_0}^2(1+2\norm{e_0}^2)$ by Step~1, and
\[
\E\bigl[4\norm{e_0}^2(1+2\norm{e_0}^2);\mathcal E^c\bigr]\le\bigl(\E[16\norm{e_0}^4(1+2\norm{e_0}^2)^2]\bigr)^{1/2}\Prob(\mathcal E^c)^{1/2}\to0,
\]
because $\limsup_m\E\norm{e_0}^8<\infty$ by Lemma~\ref{lem:e-lad-moments}, for $m\ge54/(1-\aspect_{\max})$ with $\aspect<\aspect_{\max}<1$. So
$\Omega(\lambda)\le16\,\tau_0\vartheta\,(1+8\tau_0^2)$ for $\lambda\le\lambda(\vartheta)$, and $\vartheta$ is arbitrary.
\end{proof}

\textbf{Credit.}
The device ``perturb the unpenalised objective by a small ridge penalty and transfer the properties'' is published in
\citet{bellec2025error}, who attribute ridge smoothing to earlier work cited there. Lemma~\ref{lem:e-ridge-close} is an application of it, not a
new method. Lemma~\ref{lem:e-near-min} is an application of the known localisation argument for near-minimisers through the min-max theorem; see
\citet{miolane2021distribution}, \citet{celentano2023lasso} and Theorem~6.1(iii) of \citet{thrampoulidis2018precise}. The proof of Lemma~3 of
\citet{bellec2025error} contains the following sharper inequality. It gives a shorter second proof of \eqref{eq:e7-7-3}.

\begin{lemma}[\citet{bellec2025error}, proof of their Lemma~3]\label{lem:e-ridge-ineq}
For every convex $\eObj$, every $\lambda>0$, every data set and every minimiser $e_0$ of $\eObj$,
\begin{equation}\label{eq:e7-7-5}
\norm{e_\lambda-e_0}^2\le\norm{e_0}^2-\norm{e_\lambda}^2 .
\end{equation}
\end{lemma}

\begin{proof}
\textbf{Step 1.} Put $\mathcal H(e)=\eObj(e)+(\lambda/2)\norm e^2-(\lambda/2)\norm{e-e_\lambda}^2$. It is $\eObj$ plus an affine function, so it is convex.

\textbf{Step 2.} The optimality of $e_\lambda$ gives $-\lambda e_\lambda\in\partial\eObj(e_\lambda)$. So $0\in\partial\mathcal H(e_\lambda)$, and
$e_\lambda$ minimises $\mathcal H$.

\textbf{Step 3.} The inequality $\mathcal H(e_\lambda)\le\mathcal H(e_0)$ reads
\[
\eObj(e_\lambda)+\tfrac\lambda2\norm{e_\lambda}^2\le\eObj(e_0)+\tfrac\lambda2\norm{e_0}^2-\tfrac\lambda2\norm{e_0-e_\lambda}^2 .
\]

\textbf{Step 4.} Use $\eObj(e_0)\le\eObj(e_\lambda)$ and divide by $\lambda/2$.
\end{proof}

\begin{proof}\textbf{(second proof of \eqref{eq:e7-7-3}, given Theorem~\ref{thm:e-cgmt}).}

\textbf{Step 1.} By \eqref{eq:e7-7-5}, $X:=\norm{e_\lambda-e_0}^2$ satisfies $\E X\le\E\norm{e_0}^2-\E\norm{e_\lambda}^2$.

\textbf{Step 2.} $\E\norm{e_0}^2\to\tau_0^2$, by the last sentence of Lemma~\ref{lem:e-near-min} and by Lemma~\ref{lem:e-lad-moments} for uniform
integrability. $\E\norm{e_\lambda}^2\to\tau_\lambda^2$, by Proposition~\ref{prop:e-ridge-fit} with signal $0$. So
$\limsup_m\E X\le\tau_0^2-\tau_\lambda^2$, and this tends to $0$ as $\lambda\to0$, by Proposition~\ref{prop:e-two-slope}(b).

\textbf{Step 3.} Put $w=1+\norm{e_\lambda}^2+\norm{e_0}^2\le1+2\norm{e_0}^2$, and note that $X\le\norm{e_0}^2$. Then
\[
\E[Xw]\le(\E X)^{1/2}(\E[Xw^2])^{1/2}\le(\E X)^{1/2}\bigl(\E[\norm{e_0}^2(1+2\norm{e_0}^2)^2]\bigr)^{1/2},
\]
and the last factor is bounded for large $m$ by Lemma~\ref{lem:e-lad-moments}.
\end{proof}

This route needs only the convergence of $\norm{e_0}$ for minimisers, not \eqref{eq:e7-7-1} for all near-minimisers, and it gives an explicit
bound for the limit. The convergence of $\norm{e_0}$ in probability is also published \citep[Theorem~4.1]{thrampoulidis2018precise}; see
Remark~\ref{rem:e-lad}(2). No proof here uses that theorem.
We keep Lemma~\ref{lem:e-near-min} because it is self-contained given Theorem~\ref{thm:e-cgmt}. The first proof of \eqref{eq:e7-7-3} does not use
Proposition~\ref{prop:d-one}.

\begin{proof}\textbf{of Theorem~\ref{thm:lad}, given Theorem~\ref{thm:e-cgmt}.}
The system \eqref{eq:P1}--\eqref{eq:P3} has exactly one solution at $\lambda=0$ by Section~\ref{app:e7-small}. We prove the limits.

\textbf{Step 1 (two rules).} Rule $A$ is the unpenalised fit. Its error is $e_0$, computed from $(x_t,\eps_t)_{t\in T_k}$, by equivariance.
Rule $B_\lambda$ is the minimiser of the same objective plus $(m\lambda/2)\norm{b-\betastar}^2$. Its error is $e_\lambda$, computed from the same
$(x_t,\eps_t)$.

The held-out losses of $B_\lambda$ are those of the ordinary ridge-penalised fit in the model with $\betastar=0$. So
Proposition~\ref{prop:e-two-slope}(a) applies to $B_\lambda$ with $\sigen=0$:
\[
\vn^{B}\to v(\lambda):=\Bigl(V_L+\frac{\aL(q_s)^2}{\aspect-s\Gamma(q_s)}\Bigr)^{1/2},\qquad N_n^{B}\to V_L(\lambda)^{1/2},
\]
where the objects on the right are those of penalty $\lambda$.

\textbf{Step 2 (second moments).} For $n$ large, $\E\norm{e_0}^8$ is bounded, by Lemma~\ref{lem:e-lad-moments} with $N=m$, and
$\norm{e_\lambda}\le\norm{e_0}$. So $\E(g^A)^2$ and $\E(g^B)^2$ are finite, because $L$ has quadratic growth.

\textbf{Step 3 (the size of $\E D^2$).} Given the training data of a fold, Lemma~\ref{lem:e-fresh} gives
\[
\E[D^2\mid\text{training data}]\le C_L\,\norm{e_\lambda-e_0}^2\,(1+\norm{e_\lambda}^2+\norm{e_0}^2).
\]
So $\limsup_n\E D^2\le C_L\,\Omega(\lambda)$, with $\Omega(\lambda)$ of \eqref{eq:e7-7-3}.

\textbf{Step 4 (exchange).} By \eqref{eq:critical-exchange}, for every $\lambda>0$,
\[
\limsup_n\abs{\vn^A-v(\lambda)}\le(KC_L\Omega(\lambda))^{1/2},\qquad\limsup_n\abs{N_n^A-V_L(\lambda)^{1/2}}\le(C_L\Omega(\lambda))^{1/2}.
\]

\textbf{Step 5 ($\lambda\to0$).} By Proposition~\ref{prop:e-two-slope}(b) with $\sigen=0$, $V_L(\lambda)\to V_L^0>0$ and
\[
v(\lambda)\to v_0:=\Bigl(V_L^0+\frac{\aL^0(q_s^0)^2}{\aspect-s\Gamma_0(q_s^0)}\Bigr)^{1/2}.
\]
By \eqref{eq:e7-7-3}, $\Omega(\lambda)\to0$. Hence $\vn^A\to v_0$ and $N_n^A\to(V_L^0)^{1/2}$. This is \eqref{eq:critical-ridge-law} at $\lambda=0$.

\textbf{Step 6 (squared evaluation loss).} For $L(u)=u^2$ the limit ratio is $\infl_0(\aspect,s)$ of \eqref{eq:e7-5-1}. For least absolute deviations it is
\eqref{eq:lad-formula}.
\end{proof}

The theorem asks for the same selection of the minimiser on every fold. If the selection differs between folds, use
Lemma~\ref{lem:e-exchange} in place of Lemma~\ref{lem:exchange}. The bound on $\E D_i^2$ in Step~3 holds for every selection.

\begin{proposition}[One unpenalised fit; given Theorem~\ref{thm:e-cgmt}]\label{prop:e-lad-fit}
In the setting of Theorem~\ref{thm:lad}, as $m\to\infty$, $\norm{e_T}^2\to\tau_0^2$ in probability and in every $L^k$, and
$\min\eObj\to\eLim(\tau_0)=\sqrt{R_0}\,\mathsf j(z_0)$ in probability.
\end{proposition}

The first limit is known in substance, by the works cited after Lemma~\ref{lem:e-ridge-close}.

\begin{proof}
\textbf{Step 1.} Lemma~\ref{lem:e-near-min} gives convergence in probability. Lemma~\ref{lem:e-lad-moments} gives uniform integrability of every
power.

\textbf{Step 2 (upper bound for the minimum).} By Step~10 of the proof of Lemma~\ref{lem:e-near-min}, $\min\eObj=\ePri_{\eBall}/m$ with probability
tending to one. The upper bound is Step~8 of that proof.

\textbf{Step 3 (lower bound).} On $\mathcal E_1\cap\mathcal E_2$, convexity gives, for $a$ between $\tau_0-\vartheta$ and $\tau_0$,
\[
\eLim_m(a)\ge\eLim_m(\tau_0)-\bigl(\eLim_m(\tau_0+\vartheta)-\eLim_m(\tau_0)\bigr),
\]
and the mirror statement holds on the other side. So
\[
\min_{[0,\bar r]}\eLim_m\ge\eLim_m(\tau_0)-\max_\pm\bigl(\eLim_m(\tau_0\pm\vartheta)-\eLim_m(\tau_0)\bigr).
\]
By Steps 5 and 6 of that proof, the right side tends in probability to
$\eLim(\tau_0)-\max_\pm\bigl(\eLim(\tau_0\pm\vartheta)-\eLim(\tau_0)\bigr)$.

\textbf{Step 4.} Use Theorem~\ref{thm:e-cgmt}(i) for $(\eBall,\mathcal U)$, and let $\vartheta\to0$; $\eLim$ is continuous.
\end{proof}

\begin{proof}\textbf{of Corollary~\ref{cor:lad-growth}, given Theorem~\ref{thm:e-cgmt}.}

\textbf{The case of a fixed $p/m$.}
This is Theorem~\ref{thm:lad} and Proposition~\ref{prop:e-two-slope}(f), with $1-s_K=1/(K-1)$.

\textbf{The case of a fixed $p/n$.}
Let $p/n\to\gamma\in(0,1)$. For $K>1/(1-\gamma)$ put $\aspect_K=\gamma K/(K-1)<1$. Write $\Cstar(\aspect)$ for the constant $\Cstar$ at the aspect ratio
$\aspect$.

\emph{Step 1.} For fixed $K$, $p/m=(p/n)K/(K-1)\to\aspect_K$. By Theorem~\ref{thm:lad}, $\lim_n\rho_n^2(K)=\infl_0(\aspect_K,s_K)$.

\emph{Step 2 (uniformity).} Let $J$ be a compact subinterval of $(0,1)$ with $\gamma$ in its interior. Then $\aspect_K\in J$ for $K$ large. By the
explicit formulas of Section~\ref{app:e7-small}, $z_0$, $R_0$, $\tau_0$, $c_0$ and $\Cstar$ are continuous and positive functions of $\aspect$ on $J$. So
the pairs $(\tau_0,c_0)$, $\aspect\in J$, stay in a compact subset of $(0,\infty)^2$, and the constant $C_2$ of Lemma~\ref{lem:e-kinks} is the same for all
$\aspect\in J$.

\emph{Step 3.} Redo the proof of Proposition~\ref{prop:e-two-slope}(f) with $C_-:=\min_J\Cstar>0$. Step~2 of the proof of part (d) there gives
$x_s\le(8/C_-)^{2/3}(1-s)^{2/3}$ for $s\ge s_1$, with $s_1$ the same for all $\aspect\in J$. The two equations of \eqref{eq:e7-5-4} with
$\gap=a_0=0$ then give, as $s\to1$,
\[
x_s=\Bigl(\frac{1-s}{\Cstar(\aspect)}\Bigr)^{2/3}(1+o(1)),\qquad
\frac1{\calA_0(s)}=\tfrac32\,\Cstar(\aspect)^{2/3}(1-s)^{1/3}(1+o(1)),
\]
with $o(1)$ uniform in $\aspect\in J$. Moreover $c_{12}=1-\tau_0^2x_s/R_0\to1$ uniformly.

\emph{Step 4.} So, as $s\to1$, uniformly in $\aspect\in J$,
\[
\bigl(\infl_0(\aspect,s)-1\bigr)(1-s)^{1/3}-\frac{4\aspect}3\,\Cstar(\aspect)^{-2/3}\to0 .
\]
Put $\aspect=\aspect_K$ and $1-s_K=1/(K-1)$, let $K\to\infty$, and use the continuity of $\Cstar$ at $\gamma$. This is \eqref{eq:growth} with $\gamma$ in place
of $\aspect$ on the right.

\textbf{The supremum.}
In both cases the inner limit grows like $(K-1)^{1/3}$ with a positive constant. So $\sup_K\lim_n\rho_n^2(K)=\infty$.
\end{proof}

No monotonicity in $K$ is claimed at fixed $p/n$.

\begin{proposition}[A slowly growing number of folds; given Theorem~\ref{thm:e-cgmt}]\label{prop:e-slow}
In the setting of Theorem~\ref{thm:lad} with $L(u)=u^2$, there are a sequence $K_n\to\infty$ (no rate is given) and sample sizes $n$, multiples of
$K_n$, with $p=\lfloor\aspect m\rfloor$, along which $\rho_n^2(K_n)\sim\frac{4\aspect}3\,\Cstar^{-2/3}K_n^{1/3}$.
\end{proposition}

\begin{proof}
\textbf{Step 1.} For each $K$ choose $n_K$ with $n_{K+1}\ge n_K+K$ and with $\abs{\rho_n^2(K)-\infl_0(\aspect,s_K)}\le1/K$ for the admissible
$n\ge n_K$, where $p=\lfloor\aspect m\rfloor$.

\textbf{Step 2.} Use $K$ folds for the multiples $n$ of $K$ with $n_K\le n<n_{K+1}$. This interval has length at least $K$, so it contains one.

\textbf{Step 3.} Then use Corollary~\ref{cor:lad-growth}.
\end{proof}

\begin{remark}\label{rem:e-lad}
(1) \emph{General covariance.} Theorem~\ref{thm:lad}, Corollary~\ref{cor:lad-growth} and Proposition~\ref{prop:e-slow} hold verbatim for
$x_t\sim\Normal(0,\Sigma_n)$ with any positive definite $\Sigma_n$ and any $\betastar$. The change of variables is that of
Proposition~\ref{prop:gencov}, and the selection of the minimiser is carried along. Write $x_t=\Sigma_n^{1/2}\zeta_t$, let $b_T$ be the
selected minimiser, and put $u_T=\Sigma_n^{1/2}(b_T-\betastar)$. Then $u_T$ minimises $\sum_{t\in T}\ltr(\eps_t-\zeta_t^\T u)$. It is a
measurable function of $(\zeta_t,\eps_t)_{t\in T}$, the same on every fold. The held-out residuals $\eps_i-\zeta_i^\T u_T$, the risks and the
centred losses are, sample by sample, those of the isotropic model with signal $0$ and this selection. The new selection may depend on
$n$. This is harmless, because Lemmas~\ref{lem:e-near-min}, \ref{lem:e-lad-moments} and~\ref{lem:e-ridge-close} hold for every minimiser,
with bounds that do not depend on the selection.

The selection matters only on a null set. For a Gaussian design with $p\le m$ and noise independent of the design, the minimiser is unique
almost surely. Suppose that it is not unique. The set of minimisers is a compact polyhedron, so it has an edge. In the relative interior of a segment of this edge
exactly $p-1$ residuals vanish, by general position, and the corresponding $x_t$ fix the direction $v$ of the edge. The objective is constant
along the edge. So $\sum_tw_t\,x_t^\T v=0$, where the sum is over the other points and $w_t\in\{\omega_+,-\omega_-\}$. Given $v$ and
fixed numbers $w_t$, this sum is a non-degenerate Gaussian variable, so it vanishes with probability zero. There are finitely many choices of
the $p-1$ points and of the $w_t$.

In Proposition~\ref{prop:e-lad-fit}, $\norm{e_T}^2$ must be replaced by $e_T^\T\Sigma_n e_T$; for $\Sigma_n=4I$, for example,
$\norm{e_T}^2\to\tau_0^2/4$. This concerns the unpenalised fits of this part only. Theorem~\ref{thm:nonsmooth-ridge},
Proposition~\ref{prop:e-two-slope}(a) and Theorem~\ref{thm:lad-ridge}, which have a positive penalty, are for $\Sigma=I$.

(2) \emph{The published theorem on one fitted model.} The conditions of Theorem~4.1 of \citet{thrampoulidis2018precise} hold here, for a
two-slope loss without penalty and Gaussian noise. We check the one that is not immediate, that the minimisers of their scalar problem form a bounded set. For
fixed $a>0$ this problem has the saddle point $\tau_g=a$, $\beta=a/c(a)$ (their letters $\tau_g$ and $\beta$), with value
$\aspect^{-1}(\eLim(a)-\E\,\ltr(\eps))$. By Lemma~\ref{lem:e-scalar}(c), $\tau_0$ is its only minimiser over $a>0$. The scalar problem is convex in $a$, so
$a=0$ is not a minimiser either. So that theorem applies and gives $\norm{e_T}\to\tau_0$ in probability. It does not give the convergence in $L^k$, for which we use
Lemma~\ref{lem:e-lad-moments}, and it says nothing about near-minimisers.

(3) Gaussian noise is used in three places: the closed forms of Section~\ref{app:e7-small} (existence and uniqueness of the solution at
$\lambda=0$), the monotonicity in Lemma~\ref{lem:e-scalar}(c), and Proposition~\ref{prop:e-two-slope}(b). The exchange inequality,
Lemma~\ref{lem:e-lad-moments}, Lemma~\ref{lem:e-ridge-ineq}, and Steps 1 to 4, 9 and 10 of the proof of Lemma~\ref{lem:e-near-min} do not use it.
Steps 5 to 8 of that proof use the function $\eLim$ of Lemma~\ref{lem:e-scalar}, which is a Gaussian closed form.

For another noise law with a density, a proof along the same lines would need three statements:
\begin{enumerate}[label=(\roman*)]
\item the system at $\lambda=0$ has exactly one solution $(\tau_0,c_0)$;
\item the function $a\mapsto\sup_c\bigl[\E\,\eEnv_c(\eps+aZ)-\aspect a^2/(2c)\bigr]$, in the place of $\eLim$, has a strict minimum at $\tau_0$ only;
\item $(\tau_\lambda,c_\lambda)\to(\tau_0,c_0)$ as $\lambda\to0$, for which $(\tau_\lambda,c_\lambda)$ must stay in a compact subset of
$(0,\infty)^2$.
\end{enumerate}
None of the three is proved here beyond the Gaussian case. This is open. We have only indications for (iii). By \eqref{eq:e7-7-5} applied between two
penalties, $\norm{e_\lambda}$ is non-increasing in $\lambda$. So $\tau_\lambda$ is monotone, and it is bounded by Lemma~\ref{lem:e-lad-moments}. The
degenerate limits $\tau\to0$ and $c\to0$ are excluded as in Steps 4 and 5 of the proof of Proposition~\ref{prop:e-system}(b). As $\lambda\to0$ the
bound $c\le\aspect/\lambda$ is lost, so $c_\lambda\to\infty$ must be excluded as well: $c\to\infty$ with $\tau$ bounded gives $G\to1>\aspect$, which
contradicts \eqref{eq:P1}.

(4) Leave-one-out is not reached, because \eqref{eq:critical-exchange} carries the factor $K$. Theorem~\ref{thm:lad} says nothing about $K=n$.
\end{remark}
}{}

\section{Experimental Details}
\label{app:experiments}

This section gives the settings, the estimators, the number of replications and the larger tables and figures behind
Section~\ref{sec:experiments}. It states the criteria of the two registered studies in full and lists every deviation.

\paragraph{Notation.} As in the paper, $m=n(1-1/K)$, $s=(K-2)/(K-1)$ and $\infl$ is the inflation factor, which we also call the variance ratio. ``Closed form''
is the variance estimator~\eqref{eq:V-hat} and ``cross-influence'' is the estimator~\eqref{eq:cross-est}. We write
$z=(\text{simulated}-\text{predicted})/\text{s.e.}$ for a standardised deviation and rms for a root mean square. The smoothing
parameter of the pseudo-Huber loss is written $\eta$, and the threshold of the Huber loss is written $t$. ``Limit formula'' means the limit of $\infl$ for a fixed number of folds.
For least absolute deviations and squared evaluation it is~\eqref{eq:lad-formula}. For another training loss or another evaluation loss it is the
expression~\eqref{eq:smooth-ratio}, with the effective score of that training loss and $\lambda=0$. Theorem~\ref{thm:lad} proves this limit for the absolute and the quantile
loss in training, with a smooth evaluation loss such as the square. It does not cover the absolute or the quantile loss as evaluation loss, and there we use the expression without a theorem. At $K=n$ the
formula is evaluated at $\aspect=p/(n-1)$ and $s=(n-2)/(n-1)$. There it is an extrapolation and not a limit.
In the parts on real data the letters $R$ and $B$ are those of the registration files. There $R$ is not a risk: it is the variance of $\CV-\Errfold$ over the resamples
divided by the mean variance that a method assumes. And $B$ is a set of settings, not the bias energy.

\paragraph{Hardware and software.} All runs were made on one laptop with an eight-core Intel Core i7-11800H processor, 34 GB of memory and
an NVIDIA GeForce RTX 3070 Laptop GPU. The machine was shared with other jobs. The code is written in Python with NumPy,
SciPy, scikit-learn \citep{pedregosa2011scikit} and PyTorch. All reported results use double precision. Run times are given below
where they were recorded. Because the machine was shared, they overstate what is needed.

\subsection{Synthetic Ridge Regression}
\label{app:exp-ridge}

\paragraph{Settings.} The model is $x=\Sigma^{1/2}\zeta$, $y=x^\T\betastar+\eps$ with $\sigma^2=1$. The entries of $\zeta$
are Gaussian, Rademacher, or Student with five or three degrees of freedom, scaled to unit variance. The spectrum of
$\Sigma$ has mean one and is isotropic, spiked (five eigenvalues equal to $20$ times the others), or proportional to $1/k$
or $1/\sqrt{k}$. The noise is Gaussian, Laplace, or Student with $5$ or $4.5$ degrees of freedom. The signal strength
$(\betastar^\T\Sigma\betastar)^{1/2}$ is $0$, $1$ or $3$. The ratio $p/n$ takes the values $0.05$, $0.1$, $0.2$, $0.5$,
$0.8$, $1$, $1.5$ and $3$, with a finer grid near $p=m$. The sample sizes are $40$, $60$, $100$, $200$, $400$, $800$ and
$1600$ ($201$, $402$, $801$ and $1602$ for $K=3$), so that all folds have equal size. The grid is not a full product. It has
$200$ cells: $185$ were run at the five penalties $10^{-4}$, $10^{-2}$, $0.1$, $1$ and $10$, and $15$ at the three
middle ones. A cell has between $250$ and $12{,}000$ replications, $721{,}450$ in total.

\paragraph{Estimators.} The risk of a fold model $b$ is $\sigma^2+(b-\betastar)^\T\Sigma(b-\betastar)$ and is computed
exactly; $\Errfold$ is the average over the $K$ models. Leave-one-out uses the exact hat-matrix identity. The simulator
agrees with a direct implementation to $10^{-13}$. The simulated $\infl$ is $n$ times the mean of $(\CV-\Errfold)^2$
divided by the mean sample variance of the losses, with a standard error from the delta method. The kurtosis term of
Corollary~\ref{cor:ratio} is evaluated before the run as $k_r=c_4(\eps)/R^2$, that is, without the design term $\calK$.
The computing time of the grid was estimated beforehand at about $19$ processor hours.

\paragraph{Predictions fixed before the run.} We wrote down seven qualitative predictions and the numerical value of every
setting. Three parts of them were wrong and a fourth was partly wrong. We expected errors above ten percent near the interpolation threshold for tiny
penalties at $n=400$; the ratio of simulated to predicted $\infl$ there stayed between $0.92$ and $1.04$ for
$K=2$, $5$ and $10$. One cell with $K=20$ and $p=n$ gave $0.86$ $(0.06)$. We expected errors up to twenty percent for
$n\le100$; they are within about five percent for $\lambda\ge0.01$. We expected the small excess at $p/n=0.05$ to be invisible at $n=800$;
it was visible. And we expected a moderate deviation for Student designs with five degrees of freedom, but saw none.

\paragraph{Agreement.} In the $201$ settings of Section~\ref{sec:exp-ridge} (Gaussian isotropic design, $n\ge400$, $K\ge3$,
$0.01\le\lambda\le1$, $\delta\le0.9$, at least $300$ replications) the root mean square of the standardised deviation is $1.03$, and $94$ percent are within two standard
errors. These settings come from $67$ cells. The penalties of a cell share their samples, so the settings are not independent.

For Laplace noise the mean ratio of simulated to predicted $\infl$ over all $27$ settings is $0.91$ with the Gaussian form and
$1.005$ with the kurtosis term. For Student noise with five degrees of freedom the two values are $0.83$ and $0.996$
($36$ settings). Rademacher designs, and Student designs with five degrees of freedom, gave no visible deviation.

\begin{figure}[t]
\centering
\includegraphics[width=\textwidth]{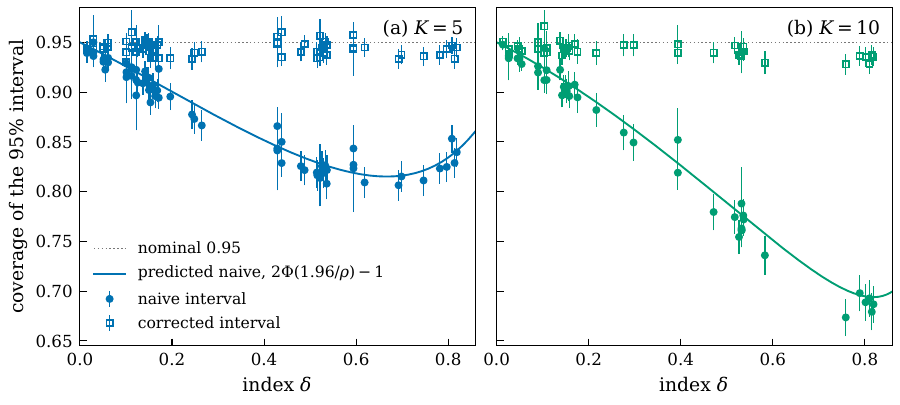}
\caption{Coverage of $\Errfold$ by the naive interval (filled circles) and by the corrected interval (open squares) at
nominal level $0.95$ (dotted line), against the index $\delta$: (a) the $63$ settings with $K=5$ and (b) the $42$ settings with $K=10$ of Figure~\ref{fig:ridge-law}\ifarxiv\else\ of the paper\fi. The corrected
interval uses the theoretical $\delta$. The solid curve is the predicted coverage of the naive interval, $2\Phi(1.96/\rho)-1$. Bars show
$\pm2$ binomial standard errors.}
\label{fig:ridge-coverage}
\end{figure}

\paragraph{Coverage.} Figure~\ref{fig:ridge-coverage} shows the consequence for intervals. Over its $105$ settings the
naive interval covers $0.862$ on average and $0.674$ at worst. This is on average $0.6$ percentage points below the
prediction of Theorem~\ref{thm:coverage}. The interval corrected with the theoretical
$\delta$ covers $0.943$ on average, between $0.928$ and $0.966$. The remaining shortfall is larger for small samples: with $K\ge3$ the average
is $0.894$ at $n=40$, $0.924$ at $n=100$ and $0.937$ at $n=200$. Estimating the index does not change the picture. In $31$ further Gaussian
settings, run with new code, the interval with estimated index and kurtosis covered $0.944$ on average and the naive one $0.840$.

\paragraph{The two variance estimators.} The estimators of Section~\ref{sec:inference} were also checked directly, for the squared and for the
absolute evaluation loss ($n=400$, $K=5$ and $10$, $\delta$ near $0.2$, $0.4$ and $0.6$, $5000$ replications). The mean
estimated variance divided by the measured variance lies between $0.976$ and $1.048$ in all $12$ cases for the closed
form, and between $0.980$ and $1.038$ for the cross-influence estimator. The largest
deviation is $2.3$ standard errors. The values are in Table~\ref{tab:app-phase0}.

\begin{table}[t]
\centering
\footnotesize
\begin{tabular}{@{}llcccccc@{}}
\toprule
 & & & \multicolumn{2}{c}{Gaussian form} & \multicolumn{2}{c}{with kurtosis} & \\
\cmidrule(lr){4-5}\cmidrule(lr){6-7}
Design, spectrum & Noise & Settings & ratio & rms $z$ & ratio & rms $z$ & Coverage \\
\midrule
Gaussian, isotropic & Gaussian & $174$ & $1.005$ & $1.03$ & & & $0.942$ \\
Rademacher, isotropic & Gaussian & $9$ & $1.001$ & $0.66$ & & & $0.944$ \\
Student (5), isotropic & Gaussian & $18$ & $1.017$ & $0.96$ & & & $0.941$ \\
Student (3), isotropic & Gaussian & $9$ & $0.835$ & $3.71$ & & & $0.944$ \\
Gaussian, spiked & Gaussian & $9$ & $1.015$ & $1.34$ & & & $0.939$ \\
Gaussian, $1/\sqrt{k}$ & Gaussian & $9$ & $1.017$ & $0.93$ & & & $0.940$ \\
Gaussian, $1/k$ & Gaussian & $18$ & $0.972$ & $1.27$ & & & $0.946$ \\
Gaussian, isotropic & Laplace & $18$ & $0.901$ & $3.42$ & $1.016$ & $0.71$ & $0.933$ \\
Gaussian, isotropic & Student (5) & $18$ & $0.821$ & $5.63$ & $0.988$ & $0.84$ & $0.924$ \\
Gaussian, isotropic & Student (4.5) & $9$ & $0.789$ & $5.29$ & $1.006$ & $1.68$ & $0.907$ \\
Rademacher, spiked & Laplace & $9$ & $0.917$ & $3.60$ & $0.983$ & $0.67$ & $0.943$ \\
Student (5), $1/k$ & Student (5) & $18$ & $0.830$ & $5.87$ & $1.004$ & $1.50$ & $0.914$ \\
\bottomrule
\end{tabular}
\caption{Synthetic ridge regression at $n=400$, $0.01\le\lambda\le1$, $\delta\le0.9$. ``Ratio''
is the mean of simulated over predicted $\infl$. The last column is the mean coverage of the nominal $0.95$ interval
corrected with the theoretical $\delta$, and with the kurtosis term where the noise is not Gaussian.}
\label{tab:app-ridge-variants}
\end{table}

\paragraph{Variants.} Table~\ref{tab:app-ridge-variants} pools the settings with $n=400$ by design, spectrum and noise.
Heavy-tailed noise lowers the coverage of the corrected interval to $0.91$ to $0.93$ although the variance is right,
because the sample variance of the losses is itself unstable.

\begin{table}[t]
\centering
\footnotesize
\begin{tabular}{@{}lcccccc@{}}
\toprule
 & & \multicolumn{5}{c}{simulated $\infl$ divided by the law (s.e.)} \\
\cmidrule(l){3-7}
$\lambda=10^{-4}$ & $\delta$ & $n=40$ & $n=60$ & $n=100$ & $n=200$ & $n=400$ \\
\midrule
$K=10$, $p=n$ & $0.90$ & $0.62$ $(0.02)$ & $0.74$ $(0.02)$ & $0.87$ $(0.02)$ & $0.93$ $(0.02)$ & $0.97$ $(0.03)$ \\
$K=5$, $p=n$ & $0.80$ & $0.89$ $(0.02)$ & $0.92$ $(0.02)$ & $0.96$ $(0.02)$ & $0.99$ $(0.02)$ & $0.98$ $(0.03)$ \\
$K=2$, $p=n/2$ & $0.98$ & $0.82$ $(0.04)$ & $0.92$ $(0.04)$ & $0.92$ $(0.04)$ & $1.00$ $(0.03)$ & $0.92$ $(0.03)$ \\
$K=n$, $p=n$ & $0.97$--$0.98$ & $0.93$ $(0.04)$ & $1.11$ $(0.05)$ & $1.15$ $(0.04)$ & $1.12$ $(0.04)$ & $1.01$ $(0.06)$ \\
\bottomrule
\end{tabular}
\caption{Finite-sample error of the law for a tiny penalty and an index close to one (Gaussian isotropic design).}
\label{tab:app-ridge-threshold}
\end{table}

\paragraph{Settings where the law is inaccurate.} Four failures were found at the sizes simulated.

\emph{First}, a tiny penalty near the interpolation threshold needs large samples. Table~\ref{tab:app-ridge-threshold} gives the
numbers. For $K=10$ the relative shortfall is close to $14/n$ at every size; we have no derivation of
this constant. At leave-one-out the error has the other sign. The runs at $n=100$ and $n=200$ have $\infl=34.8$ $(1.1)$ and $57.4$ $(1.9)$, where the law gives
$30.2$ and $51.2$, and the naive interval covers $0.18$ and $0.16$.

\emph{Second}, a design with infinite fourth moments breaks the law. For Student entries with three degrees of freedom,
$p/n=0.5$, $K=5$ and $\lambda=0.1$ we measured $1.27$ $(0.14)$ against $1.90$. The standard error is itself unreliable
here, since a few samples dominate the average. Coverage suffers less: $0.842$ for the naive and $0.945$ for the
corrected interval.

\emph{Third}, for the slowly decaying spectrum with eigenvalues proportional to $1/k$ the simulated ratio is about three
percent below the prediction (mean ratio $0.972$ over $18$ settings at $n=400$). We tried no other sample size for this spectrum.

\emph{Fourth}, the cross term is too large when a large signal sits on one coordinate and the design has heavy tails. In two such settings it is
$26$ to $35$ percent above its limit at $n=200$ and $6$ to $8$ percent above at $n=800$. The numbers come from separate runs of the exact components of the variance. They use $p=n/2$, $\lambda=1$, a design with
centred exponential entries and $\betastar=3e_1$. For $\Sigma=I$ and $K=5$ the cross term at $n=200$ is $11.75$
$(0.08)$, against $9.30$ for the simple limit and $12.16$ for the refined term of Proposition~\ref{prop:refined}. At
$n=800$ the three numbers are $9.89$ $(0.07)$, $9.30$ and $10.01$. With one eigenvalue equal to $50$ and the others equal to
one, they are $1.44$ $(0.01)$, $1.07$ and $1.35$ at $n=200$, and $1.108$ $(0.008)$, $1.025$ and $1.095$ at $n=800$. The
naive term is also above its limit in these settings, by $6$ and $13$ percent at $n=200$; we have no correction for it.
The refined cross term is not always as accurate as in these two settings. For entries with a two-point law (the value $3$ with probability $0.1$ and $-1/3$ otherwise),
eigenvalues $3k^{-2}$, $\lambda=0.5$, $p=n/2$, $K=5$, $\betastar=3e_1$ and $\sigma=1$, the simulated cross term is $168$ $(4)$, $51$ $(1)$ and $22$ $(1)$ percent
above it at $n=100$, $200$ and $400$.

\paragraph{Independent check.} The law was tested again with a second simulator, written without use of the first. Over
$31$ Gaussian settings ($1000$ to $4000$ replications each) the pooled relative deviation is $+0.6$ percent $(0.5)$, and
$27$ settings are within two standard errors. For leave-one-out at $n=400$ both terms of the identity were computed from
exact leave-two-out fits, which reduces the noise. The simulated and predicted ratios are $2.138$ $(0.018)$ and $2.137$ for
$p=200$, $\lambda=0.1$; $2.871$ $(0.035)$ and $2.849$ for $p=200$, $\lambda=0.01$; $3.303$ $(0.049)$ and $3.262$ for $p=400$,
$\lambda=0.1$; and $10.13$ $(0.34)$ and $9.74$ for $p=400$, $\lambda=0.01$.

\begin{table}[t]
\centering
\footnotesize
\begin{tabular}{@{}lcccc@{}}
\toprule
 & \multicolumn{2}{c}{$\lambda=0.1$ ($\delta=0.43$)} & \multicolumn{2}{c}{$\lambda=0.01$ ($\delta=0.59$)} \\
\cmidrule(lr){2-3}\cmidrule(l){4-5}
Interval & coverage & half-width & coverage & half-width \\
\midrule
Naive & $0.842$ & $0.347$ & $0.818$ & $0.481$ \\
Fold means, Student quantile & $0.833$ & $0.418$ & $0.840$ & $0.631$ \\
Nadeau and Bengio & $0.940$ & $0.627$ & $0.932$ & $0.946$ \\
Closed form with estimated kurtosis & $0.937$ & $0.484$ & $0.938$ & $0.712$ \\
Cross-influence & $0.938$ & $0.481$ & $0.942$ & $0.710$ \\
Nested, centred at $\CV$ & $0.995$ & $0.765$ & $0.988$ & $1.075$ \\
Nested, as published & $0.978$ & $0.765$ & $0.540$ & $1.075$ \\
True standard deviation & $0.952$ & $0.491$ & $0.957$ & $0.719$ \\
\bottomrule
\end{tabular}
\caption{Nominal $0.95$ intervals for $\Errfold$ on synthetic data: ridge regression, Gaussian isotropic design, $n=200$,
$p=100$, $K=5$, $600$ replications (binomial standard error about $0.01$ near $0.94$). Nested cross-validation uses $30$
repetitions.}
\label{tab:app-intervals}
\end{table}

\paragraph{Intervals on synthetic data.} Table~\ref{tab:app-intervals} compares intervals when the truth is known. The
nested interval of \citet{bates2024crossvalidation} is centred at a bias-corrected value, because its target is the risk of the
model fitted on all the data and not $\Errfold$. This explains the low coverage in the last column; it is not a defect of
the method. For the risk of the refitted model the comparison is reversed: at $\lambda=0.01$ the published nested interval covers it
in $0.920$ of the replications and the corrected interval in $0.682$.

\subsection{Smooth and Non-Smooth Losses}
\label{app:exp-nonsmooth}

\begin{table}[t]
\centering
\footnotesize
\setlength{\tabcolsep}{4.5pt}
\begin{tabular}{@{}lccllccr@{}}
\toprule
Training loss, $\lambda$, $\sigen^2$ & $p$ & $K$ & Noise & Evaluation loss & Simulated (s.e.) & Law & Repl. \\
\midrule
pH(1), $0.1$, $1$ & $120$ & $2$ & Gaussian & squared & $1.249$ $(0.034)$ & $1.278$ & $3000$ \\
pH(1), $0.1$, $1$ & $120$ & $5$ & Gaussian & squared & $1.312$ $(0.034)$ & $1.358$ & $3000$ \\
pH(1), $0.1$, $1$ & $120$ & $10$ & Gaussian & squared & $1.430$ $(0.055)$ & $1.347$ & $1500$ \\
pH(0.5), $0.1$, $1$ & $120$ & $5$ & Laplace & squared & $1.080$ $(0.027)$ & $1.104$ & $3000$ \\
pH(0.5), $0.1$, $0$ & $120$ & $5$ & exponential & squared & $1.050$ $(0.027)$ & $1.066$ & $3000$ \\
pH(0.5), $0.1$, $1$ & $120$ & $5$ & two-point & squared & $1.831$ $(0.048)$ & $1.887$ & $3000$ \\
pH(0.5), $0.1$, $1$ & $120$ & $10$ & uniform & squared & $1.581$ $(0.058)$ & $1.566$ & $1500$ \\
pH(0.5), $0.1$, $1$ & $120$ & $5$ & Gaussian & pH(1) & $1.363$ $(0.035)$ & $1.343$ & $3000$ \\
pH(0.5), $0.1$, $1$ & $120$ & $5$ & Laplace & Huber (1) & $1.143$ $(0.029)$ & $1.179$ & $3000$ \\
pH(0.5), $0.1$, $1$ & $120$ & $5$ & Gaussian & Welsch & $1.399$ $(0.037)$ & $1.363$ & $3000$ \\
pH(0.3), $0.05$, $2$ & $240$ & $5$ & Gaussian & squared & $1.598$ $(0.060)$ & $1.632$ & $1500$ \\
mixture, $0$, $0$ & $120$ & $5$ & Gaussian & squared & $1.574$ $(0.042)$ & $1.532$ & $3000$ \\
mixture, $0$, $0$ & $120$ & $10$ & Gaussian & squared & $1.526$ $(0.054)$ & $1.536$ & $1500$ \\
pH(0.3), $0$, $0$ & $120$ & $5$ & Gaussian & squared & $1.481$ $(0.040)$ & $1.553$ & $3000$ \\
pH(0.3), $0$, $0$ & $120$ & $10$ & Laplace & squared & $1.171$ $(0.045)$ & $1.192$ & $1500$ \\
log-cosh, $0.3$, $1$ ($n=400$) & $480$ & $5$ & Gaussian & squared & $1.632$ $(0.069)$ & $1.676$ & $1200$ \\
mixture, $0$, $0$ ($n=200$) & $50$ & $n$ & Gaussian & squared & $1.700$ & $1.702$ & $2\times500$ \\
pH(0.5), $0.1$, $1$ ($n=400$) & $100$ & $n$ & Gaussian & squared & $1.480$ & $1.354$ & $2\times200$ \\
pH(0.5), $0.1$, $1$ ($n=200$) & $50$ & $n$ & Gaussian & squared & $1.324$ $(0.028)$ & $1.354$ & $8\times500$ \\
\bottomrule
\end{tabular}
\caption{Variance ratio for smooth training losses against the law~\eqref{eq:smooth-law}; $n=600$ unless stated. ``pH'' is the pseudo-Huber loss and
the number after it its scale $\eta$; ``mixture'' is $0.2\,u^2/2$ plus $0.8$ times the pseudo-Huber loss with $\eta=0.5$. The rows with $\lambda=0$ are covered by Theorem~\ref{thm:smooth-unpen}, and the others by Theorem~\ref{thm:smooth}. The two
values without standard error are means of two runs: $1.807$ $(0.114)$ and $1.593$ $(0.100)$; $1.624$ $(0.147)$ and $1.336$ $(0.150)$.}
\label{tab:app-smooth}
\end{table}

\paragraph{Smooth losses.} Table~\ref{tab:app-smooth} lists all settings. Designs are Gaussian and isotropic, and noise has
unit variance. Fits are Newton fits to gradient tolerance $10^{-11}$, and the risk of a fold model is computed by
quadrature or in closed form. The law is evaluated by solving the system \eqref{eq:P1}--\eqref{eq:P3} on a grid. In the last row the first run gave $1.162$
$(0.071)$, which is $2.7$ standard errors low; seven further runs with other seeds gave values from $1.262$ to $1.415$.

\paragraph{Accuracy of the cross term.} An independent implementation compared the cross term, computed with exact refits, with its limit. It used $18$ settings, with and without a
penalty, with $\aspect$ from $0.25$ to $3$ and $K$ from $2$ to $n$. At $n=400$ ($11$ settings) and $n=800$ ($5$ settings) the root mean
square of the deviations, in units of their standard errors, was $0.70$ and $0.79$. This is no more than simulation noise. At $n=200$ (all $18$ settings)
it was $2.02$. In three of these settings the simulated cross term was more than three standard errors above the limit, by $3$, $4$ and
$16$ percent. The last one is close to interpolation.

\paragraph{Huber loss at fixed $K$.} The Huber loss has a kinked score, and it was fitted without a penalty. Theorem~\ref{thm:nonsmooth-ridge} needs a penalty, Theorem~\ref{thm:smooth-unpen} needs a
smoother score, and Theorem~\ref{thm:lad} is for two-slope losses, so no theorem of the paper covers these runs. The formula still describes them. The runs have $n=500$, pure-noise labels, squared evaluation loss and
$500$ to $800$ replications. The simulated and theoretical ratios are, for $t=0.5$: $1.551$ $(0.057)$ and $1.552$ ($p=100$, $K=5$),
$1.584$ $(0.071)$ and $1.597$ ($p=100$, $K=10$), $1.961$ $(0.088)$ and $1.981$ ($p=200$, $K=5$). For $t=1.5$, $p=100$ and $K=5$
they are $1.513$ $(0.068)$ and $1.528$. For $t=0.2$ and $p=100$ they are $1.510$ $(0.068)$ and $1.556$ ($K=5$), and
$1.633$ $(0.082)$ and $1.662$ ($K=10$). All six are within one standard error.

\begin{figure}[t]
\centering
\includegraphics[width=\textwidth]{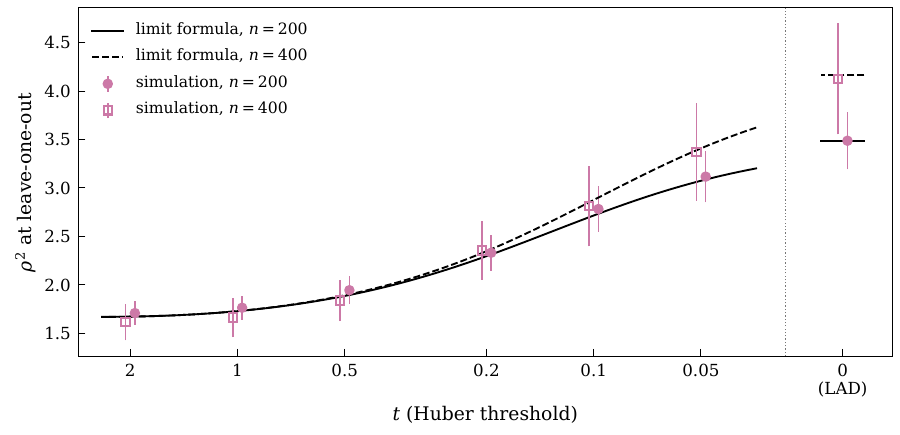}
\caption{Leave-one-out variance ratio for the Huber loss as its threshold $t$ decreases
towards least absolute deviations (LAD), for $p=n/4$, $n=200$ and $n=400$. The horizontal axis is logarithmic in $t$ and decreases to the right; $t=0$ is placed beyond the dotted line.
Symbols are simulations on common data across thresholds, with bars of $\pm2$ standard errors; they are shifted horizontally for legibility. Lines are the limit formula at $K=n$:
the expression~\eqref{eq:smooth-ratio} for the Huber loss, and~\eqref{eq:lad-formula} at the right end.}
\label{fig:huber-lad}
\end{figure}

\paragraph{From Huber to least absolute deviations.} Figure~\ref{fig:huber-lad} follows the Huber loss as its threshold
shrinks. The ratio rises steadily towards the value for least absolute deviations, and all $14$ simulated values
are within $0.9$ standard errors of the formula. At $n=400$ and on common data, the ratio for $t=0.1$ is $1.74$
$(0.13)$ times that for $t=2$; for least absolute deviations the factor is $2.55$ $(0.20)$. The contrast between a
bounded and a growing ratio is asymptotic: at $t=0.05$ the formula is still rising at $n=25{,}600$, far beyond the
sizes simulated.

\paragraph{Least absolute deviations and quantile regression.} The design is Gaussian and isotropic, labels are pure
noise with unit variance, there is no penalty and no intercept, and $p=n/4$ unless stated. Fits are exact vertex solutions
obtained by simplex pivots; they were compared with a general linear-programme solver, and no fit failed. For $60$ data sets
at each of the levels $0.25$ and $0.1$ the whole statistic $\CV-\Errfold$ was recomputed with one linear programme per fit; the
two values agree to $3\cdot10^{-14}$. The risk of a fold model with error $e$ is exact: $1+\norm{e}^2$ for the squared loss,
$(2(1+\norm{e}^2)/\pi)^{1/2}$ for the absolute loss, and $((1+\norm{e}^2)/(2\pi))^{1/2}$ for the quantile loss; with Student noise it is
computed by one-dimensional quadrature. The runs with Student noise use $K=5$, $10$ and $n$ at $n=200$ and $400$, with $1000$ to $3000$ replications. Standard errors come from $2000$ bootstrap resamples of the replications. The main
batch took $88$ minutes. Without an intercept, quantile regression at a level other than $0.5$ does not
estimate the conditional quantile. The formulas apply to the problem as posed. The version with an intercept was not
simulated.

\paragraph{Heavy-tailed noise.} With Student noise with three degrees of freedom and the absolute evaluation loss, least
absolute deviations agree with the limit formula within $0.7$ standard errors in six settings, if the theoretical variance of
the loss is used as denominator. With the sample variance, which converges slowly here, one setting is off by $2.4$.

\paragraph{Fixed $K$.} Table~\ref{tab:app-lad} gives the direct simulations for least absolute deviations. Its left block is the content of Figure~\ref{fig:lad-growth}(a)\ifarxiv\else\ of the paper\fi. Quantile regression at levels $0.25$ and $0.1$ behaves in the same way
for $K\le50$: of $24$ comparisons with the limit formula, one deviates by $3.0$ standard errors and the others by less than $1.8$.

Some runs are not in the table. Five further cells with the squared evaluation loss ($n=300$ with $K=2$, $5$ and, for two values of $p$, $K=10$; $n=600$ with $p=108$ and $K=10$) lie within $1.9$ standard errors of the
formula. The largest deviation is $1.264$ $(0.035)$ against $1.199$, at $n=300$, $p=60$ and $K=2$. Early short runs of the four cells at $n=300$ were within two standard errors.
At leave-one-out with $p=n/4$, set~2 of Figure~\ref{fig:lad-growth}(b)\ifarxiv\else\ of the paper\fi\ consists of two series: $3.515$ $(0.084)$, $4.396$ $(0.156)$ and $4.765$ $(0.219)$ at
$n=200$, $400$ and $800$, and $3.487$ $(0.148)$ and $4.126$ $(0.287)$ at $n=200$ and $400$.

\begin{table}[t]
\centering
\footnotesize
\begin{tabular}{@{}cccccc@{\hspace{2em}}ccccc@{}}
\toprule
\multicolumn{6}{c}{Squared evaluation loss, $n=600$, $p=120$} & \multicolumn{5}{c}{Absolute evaluation loss, $p=n/4$} \\
\cmidrule(r{2em}){1-6}\cmidrule{7-11}
$K$ & Repl. & Simulated (s.e.) & Limit & LS & & $n$ & $K$ & Repl. & Simulated (s.e.) & Limit \\
\midrule
$2$ & $3000$ & $1.229$ $(0.028)$ & $1.199$ & $1.288$ & & $200$ & $5$ & $4000$ & $1.716$ $(0.038)$ & $1.737$ \\
$3$ & $1000$ & $1.342$ $(0.056)$ & $1.398$ & $1.479$ & & $200$ & $10$ & $4000$ & $2.105$ $(0.048)$ & $2.116$ \\
$5$ & $2000$ & $1.537$ $(0.051)$ & $1.535$ & $1.524$ & & $200$ & $n$ & $4000$ & $5.068$ $(0.112)$ & $5.041$ \\
$10$ & $1000$ & $1.671$ $(0.066)$ & $1.676$ & $1.520$ & & $400$ & $5$ & $3000$ & $1.720$ $(0.046)$ & $1.737$ \\
$20$ & $1000$ & $1.814$ $(0.079)$ & $1.837$ & $1.511$ & & $400$ & $10$ & $3000$ & $2.052$ $(0.053)$ & $2.116$ \\
$50$ & $600$ & $2.050$ $(0.116)$ & $2.129$ & $1.505$ & & $400$ & $n$ & $2000$ & $6.396$ $(0.218)$ & $6.236$ \\
$150$ & $600$ & $2.559$ $(0.149)$ & $2.648$ & $1.502$ & & $800$ & $n$ & $800$ & $7.348$ $(0.328)$ & $7.720$ \\
$600$ & $300$ & $3.922$ $(0.370)$ & $3.654$ & $1.500$ & & & & & & \\
\bottomrule
\end{tabular}
\caption{Least absolute deviations by direct simulation of cross-validation. ``Limit'' is the limit formula, extrapolated in the rows with $K=n$, and
``LS'' is the value for least squares.}
\label{tab:app-lad}
\end{table}

\paragraph{Estimating the cross term alone.} A more precise method fixes the points
common to a pair of training sets, draws additional points, computes the exact change of the fit caused by each of them, and
averages the products of cross-influences in~\eqref{eq:identity} over all ordered pairs of additional points. This is an
unbiased estimate of the cross term. Table~\ref{tab:app-ustat} gives the results. The nine cells with
$2\le K\le50$ agree with the limit formula within $1.6$ standard errors. At $n=600$ the least-squares value is excluded by more than ten standard errors for $K=10$, $20$ and $50$.

\begin{table}[t]
\centering
\footnotesize
\begin{tabular}{@{}cccccccc@{}}
\toprule
$p/n$ & $n$ & $K$ & Base sets & Cross term (s.e.) & Limit & Ratio (s.e.) & $\infl$ (s.e.) \\
\midrule
$0.20$ & $300$ & $2$ & $3343$ & $1.533$ $(0.076)$ & $1.600$ & $0.958$ $(0.047)$ & $1.187$ $(0.009)$ \\
$0.20$ & $600$ & $2$ & $1304$ & $1.663$ $(0.136)$ & $1.600$ & $1.039$ $(0.085)$ & $1.204$ $(0.017)$ \\
$0.20$ & $300$ & $5$ & $160$ & $2.565$ $(0.193)$ & $2.442$ & $1.050$ $(0.079)$ & $1.543$ $(0.041)$ \\
$0.20$ & $600$ & $5$ & $1193$ & $2.457$ $(0.069)$ & $2.442$ & $1.006$ $(0.028)$ & $1.535$ $(0.015)$ \\
$0.20$ & $1200$ & $5$ & $286$ & $2.591$ $(0.189)$ & $2.442$ & $1.061$ $(0.078)$ & $1.563$ $(0.041)$ \\
$0.18$ & $600$ & $10$ & $1249$ & $2.338$ $(0.052)$ & $2.314$ & $1.011$ $(0.022)$ & $1.606$ $(0.013)$ \\
$0.18$ & $1200$ & $10$ & $295$ & $2.128$ $(0.121)$ & $2.314$ & $0.920$ $(0.052)$ & $1.554$ $(0.032)$ \\
$0.19$ & $600$ & $20$ & $892$ & $2.953$ $(0.070)$ & $3.016$ & $0.979$ $(0.023)$ & $1.771$ $(0.018)$ \\
$0.20$ & $600$ & $50$ & $742$ & $4.324$ $(0.098)$ & $4.245$ & $1.019$ $(0.023)$ & $2.125$ $(0.025)$ \\
\addlinespace
$0.10$ & $800$ & $n$ & $4782$ & $3.105$ $(0.030)$ & $3.102$ & $1.001$ $(0.010)$ & $2.125$ $(0.011)$ \\
$0.25$ & $100$ & $n$ & $4300$ & $9.201$ $(0.105)$ & $8.956$ & $1.027$ $(0.012)$ & $2.965$ $(0.022)$ \\
$0.25$ & $200$ & $n$ & $4400$ & $11.524$ $(0.106)$ & $11.393$ & $1.011$ $(0.009)$ & $3.484$ $(0.023)$ \\
$0.25$ & $400$ & $n$ & $2015$ & $14.071$ $(0.160)$ & $14.469$ & $0.972$ $(0.011)$ & $4.058$ $(0.035)$ \\
$0.25$ & $800$ & $n$ & $3029$ & $17.733$ $(0.168)$ & $18.338$ & $0.967$ $(0.009)$ & $4.877$ $(0.037)$ \\
$0.25$ & $1600$ & $n$ & $635$ & $22.087$ $(0.428)$ & $23.200$ & $0.952$ $(0.018)$ & $5.823$ $(0.093)$ \\
$0.50$ & $400$ & $n$ & $2041$ & $104.07$ $(1.28)$ & $112.70$ & $0.923$ $(0.011)$ & $9.27$ $(0.10)$ \\
$0.50$ & $800$ & $n$ & $434$ & $135.18$ $(3.71)$ & $144.13$ & $0.938$ $(0.026)$ & $11.82$ $(0.30)$ \\
\bottomrule
\end{tabular}
\caption{Least absolute deviations, squared evaluation loss: the cross term $m\,\E[\Dinf{j}g(z_i)\Dinf{i}g(z_j)]$ estimated
directly, and its value from the limit formula~\eqref{eq:lad-formula}. In the rows with $K=n$ the formula is an extrapolation, and
Conjecture~\ref{conj:lad-loo} predicts that the ratio tends to $\chi=0.978$, $0.946$ and $0.892$ for $p/n=0.10$, $0.25$ and $0.50$.}
\label{tab:app-ustat}
\end{table}

\subsubsection{The Factor for Leave-One-Out}
\label{app:exp-chi}

\paragraph{Definition.} The factor $\chi_L$ of~\eqref{eq:exp-chi} is defined in~\eqref{eq:critical-chi}. For least absolute deviations and $L(u)=u^2$ it is the factor $\chi(\aspect)$ of
Conjecture~\ref{conj:lad-loo}. It is derived and not proved; Section~\ref{sec:critical-loo} gives the reasoning. In short, two leave-one-out models differ by two points only. How far these two points move the fit
depends on their own scores, through $\Psic(W)^2+\Psic(W')^2$. For folds of many points the corresponding sum is close to its mean, which is a multiple of $\E\Psic(W)^2=\aspect\tau_0^2$. For two single points
it is random and correlated with the weights $a$ and $a'$.

For $p=n/4$ and Gaussian noise, $\chi_L$ has the following values. With the quantile loss of the fit as evaluation loss it is $0.972$, $0.842$, $0.767$ and $0.756$ at the levels $0.5$, $0.25$, $0.1$ and $0.05$. With the squared
evaluation loss it is $0.946$, $0.879$, $0.784$ and $0.746$.

For folds of $f$ points, with $K=n/f$ large, the same derivation applies with the sum of $\Psic^2$ over $2f$ independent points in place of the two, and with $2f\aspect\tau_0^2$ in place of $2\aspect\tau_0^2$. The corresponding factor is closer to one. At level $0.1$
with the quantile loss it is $0.862$ for $f=2$ and $0.927$ for $f=4$.

\begin{table}[t]
\centering
\footnotesize
\begin{tabular}{@{}cccccc@{\hspace{2em}}ccc@{}}
\toprule
 & & & \multicolumn{3}{c}{Quantile evaluation loss} & \multicolumn{3}{c}{Squared evaluation loss} \\
\cmidrule(r{2em}){4-6}\cmidrule{7-9}
Level & $n$, $K$ & Repl. & Simulated (s.e.) & Limit & with $\chi_L$ & Simulated (s.e.) & Limit & with $\chi_L$ \\
\midrule
$0.25$ & $400$, $50$ & $1000$ & $2.967$ $(0.120)$ & $2.917$ & $2.872$ & $2.545$ $(0.104)$ & $2.443$ & $2.416$ \\
$0.25$ & $400$, $100$ & $1500$ & $3.366$ $(0.118)$ & $3.520$ & $3.403$ & $2.823$ $(0.105)$ & $2.850$ & $2.783$ \\
$0.25$ & $400$, $200$ & $1500$ & $3.860$ $(0.138)$ & $4.282$ & $3.991$ & $3.253$ $(0.125)$ & $3.367$ & $3.204$ \\
$0.25$ & $100$, $n$ & $6000$ & $3.149$ $(0.059)$ & $3.520$ & $3.123$ & $2.766$ $(0.059)$ & $2.850$ & $2.625$ \\
$0.25$ & $200$, $n$ & $2000$ & $3.750$ $(0.125)$ & $4.282$ & $3.764$ & $3.158$ $(0.114)$ & $3.367$ & $3.079$ \\
$0.25$ & $400$, $n$ & $1000$ & $4.399$ $(0.204)$ & $5.233$ & $4.566$ & $3.556$ $(0.175)$ & $4.016$ & $3.650$ \\
$0.25$ & $800$, $n$ & $200$ & $6.282$ $(0.674)$ & $6.420$ & $5.565$ & $5.149$ $(0.554)$ & $4.828$ & $4.364$ \\
\addlinespace
$0.10$ & $400$, $50$ & $1000$ & $3.004$ $(0.132)$ & $2.822$ & $2.753$ & $2.478$ $(0.108)$ & $2.347$ & $2.297$ \\
$0.10$ & $400$, $100$ & $1500$ & $3.183$ $(0.109)$ & $3.360$ & $3.188$ & $2.655$ $(0.100)$ & $2.731$ & $2.604$ \\
$0.10$ & $400$, $200$ & $1500$ & $3.615$ $(0.132)$ & $4.042$ & $3.623$ & $2.855$ $(0.122)$ & $3.219$ & $2.921$ \\
$0.10$ & $100$, $n$ & $6000$ & $2.792$ $(0.051)$ & $3.360$ & $2.810$ & $2.439$ $(0.051)$ & $2.731$ & $2.356$ \\
$0.10$ & $200$, $n$ & $2000$ & $3.198$ $(0.097)$ & $4.042$ & $3.334$ & $2.714$ $(0.088)$ & $3.219$ & $2.739$ \\
$0.10$ & $400$, $n$ & $1000$ & $3.770$ $(0.168)$ & $4.898$ & $3.991$ & $3.039$ $(0.144)$ & $3.832$ & $3.219$ \\
$0.10$ & $800$, $n$ & $200$ & $4.945$ $(0.475)$ & $5.970$ & $4.812$ & $4.272$ $(0.388)$ & $4.599$ & $3.820$ \\
\bottomrule
\end{tabular}
\caption{Quantile regression with many folds ($p=n/4$, Gaussian noise), direct simulation of cross-validation. ``Limit'' is the limit formula. ``With $\chi_L$'' is~\eqref{eq:exp-chi}, with the factor for folds of $n/K$ points.}
\label{tab:app-quantile}
\end{table}

\paragraph{The comparison in full.} Table~\ref{tab:app-quantile} contains the experiment behind Figure~\ref{fig:blind-test}\ifarxiv\else\ of the paper\fi. The limit formula is too high at leave-one-out. With the quantile loss the
simulated values are $11$, $12$ and $16$ percent below it at level $0.25$, and $17$, $21$ and $23$ percent at level $0.1$, for $n=100$, $200$ and $400$. This is between $4$ and $11$ standard errors. With the squared
evaluation loss they are $3$ to $11$ percent and $11$ to $21$ percent below it. At $n=400$ the gap opens gradually with $K$: it is absent up to $K=50$ and clear at $K=200$.

The values with the factor remove the gap. With the quantile loss they are within $1.4$ standard errors for $n\le400$. With the squared loss the largest deviation is $2.4$ standard errors, at level $0.25$ and $n=100$. The eight
values at $K=100$ and $200$ are within $1.0$ standard error. At $n=800$ there are only $200$ replications per level, and these rows do not discriminate.

This is not a blind test. For the quantile loss the simulated values were known when the prediction was written down. The factor for least absolute deviations and the squared loss had been derived before the experiment was finished. What was added later is the weight $L'(W)\Psic(W)$
for a general evaluation loss. No constant was fitted at any stage.

\paragraph{The dashed curve of Figure~\ref{fig:lad-growth}(b)\ifarxiv\else\ of the paper\fi.} For least absolute deviations the figure shows the limit formula twice. The solid curve is $\infl_{\mathrm{lim}}-1$, the excess of~\eqref{eq:lad-formula} at $K=n$. The dashed
curve is $0.946\,(\infl_{\mathrm{lim}}-1)$, that is, the variance ratio $1+0.946\,(\infl_{\mathrm{lim}}-1)$ of~\eqref{eq:exp-chi}. It uses the limiting value $\chi=0.946$ for $p=n/4$ at every $n$. It is not computed from separate finite-sample values. The
direct simulations in the figure are not precise enough to separate the two curves.

\begin{table}[t]
\centering
\footnotesize
\begin{tabular}{@{}llcccccc@{}}
\toprule
 & & & \multicolumn{5}{c}{$(\infl-1)/(\infl_{\mathrm{lim}}-1)$ (s.e.)} \\
\cmidrule(l){4-8}
Level & Evaluation & $\chi_L$ & $n=100$ & $n=200$ & $n=400$ & $n=800$ & $n=1600$ \\
\midrule
$0.5$ & squared & $0.946$ & $1.041$ $(0.009)$ & $1.014$ $(0.010)$ & $0.977$ $(0.010)$ & $0.990$ $(0.013)$ & $0.938$ $(0.022)$ \\
$0.5$ & absolute & $0.972$ & $0.994$ $(0.006)$ & $0.995$ $(0.007)$ & $0.981$ $(0.007)$ & $0.988$ $(0.009)$ & $0.953$ $(0.015)$ \\
$0.25$ & quantile & $0.842$ & $0.831$ $(0.006)$ & $0.835$ $(0.007)$ & $0.841$ $(0.007)$ & $0.845$ $(0.011)$ & \\
$0.25$ & squared & $0.879$ & $0.949$ $(0.009)$ & $0.927$ $(0.009)$ & $0.913$ $(0.009)$ & $0.906$ $(0.014)$ & \\
$0.1$ & quantile & $0.767$ & $0.783$ $(0.007)$ & $0.762$ $(0.006)$ & $0.763$ $(0.006)$ & $0.751$ $(0.010)$ & $0.786$ $(0.024)$ \\
$0.1$ & squared & $0.784$ & $0.872$ $(0.010)$ & $0.841$ $(0.009)$ & $0.818$ $(0.009)$ & $0.783$ $(0.012)$ & $0.816$ $(0.032)$ \\
\bottomrule
\end{tabular}
\caption{Leave-one-out, $p=n/4$, Gaussian noise: excess of the variance ratio over one, divided by the excess of the limit formula. Estimates of the cross term alone, with a second program that was written without use of the first.}
\label{tab:app-chi}
\end{table}

\paragraph{A second program.} Table~\ref{tab:app-chi} repeats the comparison with new code and with the precise method that estimates the cross term alone. For the quantile loss at levels $0.25$ and $0.1$ the measured ratio is close to $\chi_L$ at every sample size,
and at $n=800$ a ratio of one is excluded by $14$ and $26$ standard errors. With the squared loss the ratio starts above $\chi_L$ and falls towards it. Four reservations apply.
\begin{itemize}[leftmargin=1.6em,itemsep=1pt,topsep=3pt]
\item At level $0.1$ with the quantile loss, the values extrapolated to infinite $n$ are $0.730$ $(0.015)$ to $0.747$ $(0.008)$, depending on the assumed order of the finite-sample error. This is about $2.5$ standard errors below $0.767$.
\item For least absolute deviations the effect is small. The extrapolated ratio for $p=n/4$ is between $0.90$ and $0.96$, again depending on the assumed order. For $p=n/2$ and $n=400$ the second program gives $0.926$ $(0.013)$, where $\chi=0.892$.
\item For $p=n/10$ and $n=800$ it gives $1.030$ $(0.013)$, and the first program gives $1.001$ $(0.010)$ (Table~\ref{tab:app-ustat}), where $\chi=0.978$. This aspect ratio gives no support for the factor.
\item For $p=n/4$ and the squared loss as evaluation loss, the ratio is $8$ to $11$ percent above the factor at $n=100$, and within about five percent of it at the largest size simulated. For $p=n/4$ and the absolute and quantile losses as evaluation loss, it is within about five percent of the factor at every size. We do not claim that the factor is exact.
\end{itemize}

\paragraph{Direct measurement of the mechanism.} For least absolute deviations the factor can also be seen in the trace that couples two fold models. We measured it for pairs of added points that are not interpolated by the fit, which carry $93$ percent of the limit for $p=n/4$. The
measured trace divided by the one that enters the limit formula is $0.946$ $(0.008)$ for $p=n/4$ and $n=800$, where the derivation gives $0.941$, and $0.873$ $(0.007)$ for $p=n/2$ and $n=400$, where it gives $0.869$.

\paragraph{The exponent.} The five values of $\infl-1$ for $p=n/4$ in Table~\ref{tab:app-ustat} were fitted by several curves. A power law has exponent $0.324$ $(0.006)$. The less precise direct simulations for $n$ from $100$ to $800$ give $0.36$ $(0.05)$, and the limit formula has slope $0.35$ over that range. With a free offset, exponents from about $0.25$ to $0.40$ fit almost equally well, while $0.15$ and
$0.50$ are rejected. A curve $a+b\log n$ is rejected, but $a+b\log n+c\log^2n$ is not. Five sample sizes cannot exclude a ratio that levels off at a much larger $n$, as the limit formula does for a Huber loss with a small threshold. The exponent $1/3$ therefore rests on the derivation, and the data are consistent with it.

\begin{table}[t]
\centering
\footnotesize
\begin{tabular}{@{}cccccc@{}}
\toprule
$n$ & Repl. & Naive & Theoretical $\rho$ & Estimated $\rho$ & Value of $\rho$; mean (s.d.) of estimate \\
\midrule
$200$ & $4000$ & $0.688$ $(0.007)$ & $0.945$ $(0.004)$ & $0.901$ $(0.005)$ & $1.867$; $1.753$ $(0.256)$ \\
$400$ & $2000$ & $0.663$ $(0.011)$ & $0.940$ $(0.005)$ & $0.882$ $(0.007)$ & $2.041$; $1.889$ $(0.292)$ \\
$800$ & $800$ & $0.606$ $(0.017)$ & $0.966$ $(0.006)$ & $0.901$ $(0.011)$ & $2.239$; $2.053$ $(0.334)$ \\
\bottomrule
\end{tabular}
\caption{Coverage of $\Errfold$ at nominal level $0.95$ for least absolute deviations at leave-one-out (squared
evaluation loss, $p=n/4$, Gaussian noise), with standard errors.}
\label{tab:app-lad-coverage}
\end{table}

\subsubsection{Coverage at Leave-One-Out}

Table~\ref{tab:app-lad-coverage} gives coverages for least absolute deviations with squared evaluation loss. The naive coverage falls as $n$
grows, as a growing ratio implies. Widening the interval by the theoretical factor $\rho$, computed from the limit
formula under Gaussian noise and without the factor $\chi$, brings it to between $0.940$ and $0.966$. A factor computed from
the residuals gives only $0.88$ to $0.90$, because it underestimates $\rho$ by
$6$ to $8$ percent. The
theoretical $\rho$ depends only on $\aspect$ and $s$ once the noise is assumed Gaussian. The factor from the residuals estimates the scale
of the held-out residuals by their median absolute value, reads $c$ from their $\aspect$-quantile, and evaluates the
Gaussian formula at the resulting $\tau^2$. It is a simple device, not an estimator with a guarantee. At $n=200$, $400$ and $800$ the misses with $\CV$ below
$\Errfold$ are $2.8$, $1.8$ and $1.3$ times as frequent as those above. The error is skewed to the right. In the runs of the table the skewness is $0.49$, $0.57$ and $0.40$ at $n=200$, $400$ and $800$.
In the runs of the other program (set~1 of Figure~\ref{fig:lad-growth}\ifarxiv\else\ of the paper\fi) it is $0.60$ $(0.09)$, $0.56$ $(0.07)$, $0.50$ $(0.15)$ and $0.26$ $(0.14)$ at $n=100$, $200$, $400$ and $800$.
So a symmetric normal interval has no justification here beyond these numbers.

\subsection{Real Data: Data Sets and First Round}
\label{app:exp-data}

\begin{table}[t]
\centering
\footnotesize
\setlength{\tabcolsep}{3pt}
\begin{tabular}{@{}llrrrlr@{}}
\toprule
Name & Source & OpenML & Rows & Feat. & Target & Kurt. \\
\midrule
\multicolumn{7}{@{}l}{\emph{First round}}\\
California & \citet{pace1997sparse} & --- & $20{,}640$ & $8$ & price, log & \\
covertype & \citet{blackard1999comparative} & --- & $150{,}000$ & $54$ & class $2$ or $1$ & \\
MNIST & \citet{lecun1998gradient} & --- & $70{,}000$ & $784$ & digit $\ge5$ & \\
CIFAR-10 & \citet{krizhevsky2009learning} & --- & $60{,}000$ & $384$ & animal or vehicle & \\
\addlinespace
\multicolumn{7}{@{}l}{\emph{First registered study}}\\
year & \citet{bertinmahieux2011year} & $44027$ & $515{,}345$ & $90$ & year & $4.0$ \\
supercond & \citet{hamidieh2018data} & $44964$ & $21{,}263$ & $81$ & critical\_temp & $1.7$ \\
house16H & OpenML page & $574$ & $22{,}784$ & $16$ & price, $\log_{10}(1+y)$ & $117.8$ \\
sarcos & \citet{vijayakumar2000locally} & $44976$ & $48{,}933$ & $21$ & V22 & $3.4$ \\
protein & \citet{rana2013physicochemical} & $42903$ & $45{,}730$ & $9$ & RMSD & $-0.4$ \\
diamonds & OpenML page & $42225$ & $53{,}940$ & $9$ & price, $\log_{10}y$ & $80.8$ \\
sgemm & \citet{paredes2017sgemm} & $44961$ & $241{,}600$ & $14$ & Run1, $\log_{10}y$ & $-0.1$ \\
\addlinespace
\multicolumn{7}{@{}l}{\emph{Second registered study}}\\
fps & \citet{peeters2021performance} & $44992$ & $24{,}624$ & $27$ & FPS & $1.6$ \\
news & \citet{fernandes2015proactive} & $42724$ & $39{,}644$ & $59$ & shares & $219.9$ \\
video & \citet{deneke2014video} & $44974$ & $68{,}784$ & $17$ & utime, slog & $-0.3$ \\
wave & \citet{neshat2018wave} & $44975$ & $72{,}000$ & $48$ & energy\_total & $0.9$ \\
allstate & OpenML page & $42571$ & $188{,}318$ & $14$ & loss, slog & $-0.4$ \\
taxi & OpenML page & $44143$ & $581{,}835$ & $9$ & tipamount, slog & $9.98$ \\
buzz & \citet{kawala2013predictions} & $4549$ & $583{,}250$ & $77$ & Annotation & $39.2$ \\
zurich & OpenML page & $45034$ & $5{,}465{,}575$ & $8$ & delay, slog & $-0.7$ \\
\bottomrule
\end{tabular}
\caption{Data sets. ``Feat.'' is the number of features used. ``slog'' is $\operatorname{sign}(y)\log_{10}(1+\abs{y})$. The targets of the last three data sets of the first round are coded as $\pm1$. The
last column is the excess kurtosis of the residuals of a linear ridge fit: on the reservoir after training on $10{,}000$
rows (first study), and cross-fitted on $2000$ pilot rows (second study). In the second study at most $512{,}000$ rows of a data set were used.
``OpenML page'' means that the page with the given identifier is the reference.}
\label{tab:app-data}
\end{table}

\paragraph{Data sets.} Table~\ref{tab:app-data} lists all data sets. Those of the registered studies come from OpenML
\citep{vanschoren2014openml}, where the page of a data set is \texttt{https://www.openml.org/d/} followed by the identifier. The sgemm data were also described by \citet{nugteren2015cltune}. The other torques of
sarcos and the other run times of sgemm were not used as features.

The eight data sets of the second study were selected by a rule written before the lists were queried. The candidates are all data sets of three OpenML suites: the CTR23 regression suite (\citealp{fischer2023openml}, a workshop paper without formal proceedings), the
numerical regression suite of \citet{grinsztajn2022why}, and the regression suite of the AutoML benchmark
\citep{gijsbers2024amlb}. Data sets used before were excluded. A data set is eligible if it has a numeric target, at least
$22{,}000$ rows, at least eight numeric features and a file in the parquet format. The eligible data sets were put in increasing order of the
number of rows, and the first eight whose total download stays under one gigabyte were taken. Nominal columns were dropped.
In fps, $45{,}072$ missing feature entries were replaced by medians. The taxi data keep a feature that contains the tip, as the
benchmark defines them.

\paragraph{First round.} The four data sets are in the first block of Table~\ref{tab:app-data}. ``California'' is the California housing data. From covertype we used classes one and two. The features of CIFAR-10
are the output of a DINOv2 network \citep{oquab2024dinov2}. We used $n\in\{200,500\}$, $K\in\{5,10\}$ and $300$
resamples. The ridge-type learners are ridge on raw features ($\lambda=0.1$), ridge on $300$ random Fourier features
\citep{rahimi2007random} with $\lambda\in\{10^{-3},3\cdot10^{-2}\}$, kernel ridge ($\lambda=3\cdot10^{-3}$) and, for the
classification data, ridge-penalised logistic regression ($\lambda=0.03$). The risk of a fold model was measured on a
reservoir of $10{,}000$ rows never used for training.

Over the $76$ ridge-type settings the measured $\infl$ was on average $1.03$ times the
value of the Gaussian formula with the estimated index. In the $38$ settings where the formula predicts $\infl>1.15$,
coverage rose from $0.878$ to $0.929$. We then reran most of the $n=200$ settings with new code and new
samples. The main pattern was reproduced, but the average turned out to hide a misfit. The standardised
deviations of the $76$ settings have root mean square $1.49$, where $1$ is expected. For raw CIFAR-10 features ($n=200$,
$K=5$) the Gaussian formula gives $1.95$ against a remeasured $1.522$ $(0.070)$. The form~\eqref{eq:V-hat}, which needs no
kurtosis, gives $1.49$ there. Over the $60$ rerun results ($30$ settings, each under two resampling designs) the root mean square of its standardised deviations is $1.22$, against $3.13$ for the Gaussian
formula. This comparison was made after seeing the data. For that reason we tested~\eqref{eq:V-hat} on fresh data with
criteria fixed in advance.

Of the $76$ settings, $63$ are within two standard errors of the Gaussian formula, which is fewer than the $95$ percent
expected. The predictions for the $64$ settings without logistic regression were written before any labelled run; the
index for logistic regression uses the fitted model, so its $12$ settings had no prior prediction. When the formula predicts almost no
excess ($\infl<1.05$, $18$ settings) the measured ratio is $1.15$ on average. Twelve of these settings have labels $\pm1$ and
heavily penalised fits, so their residuals have an excess kurtosis near $-1.8$ and the Gaussian constant is wrong. For these twelve the mean ratio
of measured to predicted $\infl$ falls from $1.19$ with the Gaussian formula to $1.06$ with~\eqref{eq:V-hat}. The rerun used $1200$ resamples ($600$ at $n=500$) and new random seeds, in two designs: with the risk computed exactly on the whole table, and with a reservoir as before.
The single values quoted here are from the first design.
For covertype with random features and $\lambda=0.03$ it gave $1.377$ $(0.065)$, against $1.032$ from the Gaussian formula and $1.282$
from~\eqref{eq:V-hat}. The rerun covers $n=200$ for the four data sets and $n=500$ for CIFAR-10 only.

\subsection{The First Registered Study}
\label{app:exp-prereg1}

Coverage in both studies is computed after removing the mean of $\CV-\Errfold$ over the resamples, as registered, because the finite reservoir shifts all resamples together.

\paragraph{Registration.} The registration file was closed on 24 December 2026 at 07:56:35 local time. Its SHA-256 hash is\\
\texttt{\footnotesize 859c5a7db0062b86049e34571f1db796004e40e05c2db94e776e716c68d18324}.\\
The registration is a local file, hashed and time-stamped on the day. It was not deposited with a third party, so a reader has to trust the time
stamp. Before the registration the targets had been read only to store them, to check that they are finite and to
check their sign, which decides whether the logarithm is taken. The features had been used for a pilot of the index. The
last run ended at 10:57 on the same day.

\paragraph{Protocol.} Features are standardised on the whole table, without use of the labels. A random permutation gives a
reservoir of $10{,}000$ rows, and the remaining rows form the pool. The target is centred and scaled by its mean and standard deviation on the
reservoir. The objective is $\frac1m\sum(y-f)^2+\lambda\norm{\beta}^2$ with an unpenalised intercept. The learners are ridge
on the standardised features (penalties $10^{-3}$ and $1$), ridge on $300$ and on $1000$ random Fourier features, and
kernel ridge with a Gaussian kernel and the median rule for the bandwidth (penalties $10^{-5}$ and $10^{-2}$ for the last
three). A penalty tuned on the same folds, over eight values, was run as well and is reported apart, because the theory does not cover
it. For each data set and each $n\in\{200,500,1000\}$ there are $400$ resamples from the pool, shared by all learners. Leave-one-out was
run at $n=200$ and $500$ with the risk of the model fitted on all the data as target.

The index is estimated by~\eqref{eq:delta-hat} without labels, with a correction for the intercept, and averaged over folds. The closed form is~\eqref{eq:V-hat}.
The multiplicative form is $s_n^2\{1+4\deltahat(1-\deltahat)^2/((2+\widehat{k})(1-s\deltahat)^3)\}$, where $\widehat{k}$ is
the excess kurtosis of the held-out residuals, bounded below by $-1.5$. The cross-influence estimator is \eqref{eq:cross-est} with exact
leave-one-point-out formulas, bounded below by $0.1\,s_n^2$. The interval of Nadeau and Bengio uses the variance
$(1/K+1/(K-1))$ times the variance of the fold means and a Student quantile with $K-1$ degrees of freedom. Nested
cross-validation uses $K=5$ and $20$ repetitions, for raw ridge and $300$ random features at $n=200$ and $500$, and is
centred at $\CV$.

\paragraph{Registered criteria.} Primary settings are all combinations of data set, learner, fixed penalty, $n$ and
$K\in\{5,10\}$; leave-one-out is judged separately with the same criteria. $B$ is the set of primary settings where the
naive $95$ percent interval covers less than $0.92$.
\begin{itemize}[leftmargin=2.6em,itemsep=1pt,topsep=3pt]
\item[C1] (main) On $B$ the mean coverage of the closed form is within two points of nominal at both levels: in $[0.93,0.97]$
and in $[0.88,0.92]$. The same is judged for the multiplicative and the cross-influence form.
\item[C2] (variance) Over all primary settings the geometric mean of $R$ for the closed form is in $[0.90,1.10]$ and the root mean square of $R-1$
is at most $0.15$. The same is judged for the other two forms.
\item[C3] (width) On $B$ the mean width of the closed form, relative to the interval with the true standard deviation, is in $[0.90,1.10]$.
\item[C4] (no harm) Where the naive coverage is at least $0.93$, the mean coverage of the closed form is in $[0.93,0.98]$ and $[0.88,0.93]$.
\item[C5] (competitors) On $B$ (for nested cross-validation: on the part of $B$ where it was run) the mean of
$\abs{\text{coverage}-0.95}$ of the closed form is not larger than that of Nadeau and Bengio and of nested
cross-validation, and its mean width is smaller.
\item[C6] (form of the correction) The root mean square of $\log R$ is smaller for the closed form than for the multiplicative form.
\end{itemize}
The registration also fixed a screen for violated assumptions. A data set is flagged if the residual excess kurtosis exceeds $3$, if a linear fit
has more than $1.5$ times the error of boosted trees, or if the median excess kurtosis of the features exceeds $10$. It fixed the
order of reductions if time ran short: fewer resamples for nested cross-validation, then no runs at $n=2000$ for $300$ random features, then no runs at $n=2000$ at all.

\paragraph{Deviations.} Nested cross-validation used $100$ resamples instead of $200$. The sample size $n=2000$ was dropped for lack of time, which is the last reduction on the list. Its first run, on the data set year, had been started, and it was stopped after at least ten of the $400$ resamples. No result was stored. The second
reduction of the list was skipped because it would have saved almost no time. A single-precision solver was tried on labelled samples after the
registration, gave wrong values for kernel ridge at the small penalty, and was discarded. All seven data sets were flagged by the
screen. The closed form and the multiplicative form are nearly the same formula, since $s_n^2\approx(2+\widehat{k})\CV^2$ when the
residuals have mean zero. As registered C6 is met, but it is vacuous. This is a flaw of our registration that we overlooked when the criteria were written. The lower bound of the cross-influence estimator was active in one of the $268{,}800$ cases of a setting and a resample. Since the screen flagged every data set, it separated nothing.

\paragraph{Further results.} In the first study coverage without centring is $0.843$, $0.866$
and $0.870$ for the naive, closed and cross-influence intervals over all settings. This is about half a point below the centred values. On $B$ the three values are $0.783$, $0.817$ and $0.824$. The registration also asked for the settings with a mean estimated index of at least $0.2$. In these $105$ settings the centred coverages
are $0.819$, $0.877$ and $0.882$, and $0.914$ for the interval of Nadeau and Bengio. At
leave-one-out the coverages on $B$ are $0.748$, $0.804$ and $0.811$. On $B$, the gain from the closed form is smallest for raw ridge ($0.727$ to
$0.740$), whose index is small, and larger for kernel ridge ($0.807$ to $0.850$).

With the tuned penalty the naive, closed and
cross-influence intervals cover $0.904$, $0.928$ and $0.934$ on the five data sets other than house16H and diamonds. On these
two they cover $0.635$, $0.645$ and $0.654$. The tuned penalty gives a small index, with median $0.11$. On the five data sets the geometric mean of $R$ is $1.29$, $1.10$ and $1.04$ for the three formulas,
against $1.22$, $1.03$ and $1.00$ with a fixed penalty. The split by house16H and diamonds was made after the results were seen. Nested cross-validation was
run in $56$ settings, $36$ of them in $B$.

\subsection{The Second Registered Study}
\label{app:exp-prereg2}

\paragraph{Registration.} The selection rule for the data was fixed at 11:05:35 and the registration at 11:08:28 local time on 24 December 2026. Its SHA-256 hash is\\
\texttt{\footnotesize 4ea42b6355428a119bc495af0151fa3d8a3e7fbae9a83095e34262f0402c7c2b}.\\
It was written after the results of the first study were known, on data sets not used before. It was not deposited with a
third party either. Target values had been read only for storage and, on $2000$ pilot rows excluded from the study, for the
tail screen.

\paragraph{Protocol.} The learners, penalties, sample sizes and number of resamples are those of the first study. The
pool is capped at $500{,}000$ rows. Every fit is evaluated with the squared loss and with the absolute loss. For the absolute
loss the closed form is $s_n^2+\CV^2\deltahat(1-\deltahat)^2/(1-s\deltahat)^3$, which is the general form of~\eqref{eq:V-hat}
since $L'(r)r=\abs{r}$. Intervals are formed on the normal scale, $\CV\pm z\,\mathrm{se}$, and on the logarithmic scale,
from $\CV\exp(-z\,\mathrm{se}/\CV)$ to $\CV\exp(z\,\mathrm{se}/\CV)$. A data set is heavy-tailed if the residual excess kurtosis of a
cross-fitted linear ridge fit on the pilot rows exceeds $10$. This flags news and buzz; taxi, at $9.98$, is just below
the threshold. The computations took about $1.7$ hours.

\paragraph{Registered criteria.} All are means over primary settings with fixed penalties and $K\in\{5,10\}$, with centred
coverage. $B$ is defined for each loss as in the first study, on the normal scale.
\begin{itemize}[leftmargin=2.6em,itemsep=1pt,topsep=3pt]
\item[Q1] (variance, squared loss, all data sets) For the cross-influence estimator the geometric mean of $R$ is in $[0.93,1.07]$ and the root mean square of $R-1$ is at
most $0.15$; for the closed form the bounds are $[0.90,1.10]$ and $0.20$.
\item[Q2] (variance, absolute loss, all data sets) The same bounds.
\item[Q3] (coverage, squared loss, data sets not heavy-tailed, set $B$) On the logarithmic scale the cross-influence interval covers at least $0.93$ and
$0.875$ at the two levels. A preliminary analysis of the first study gave $0.932$, below a limit of $0.935$ fixed for this purpose, so Q3 was registered as
descriptive and expected to miss.
\item[Q4] (coverage, absolute loss, all data sets, set $B$) On the normal scale the cross-influence interval covers at least $0.93$ and $0.875$.
\item[Q5] (no harm, both losses) Where the naive coverage is at least $0.93$, the cross-influence interval covers between $0.935$ and $0.97$.
\item[Q6] (efficiency, both losses, set $B$) The mean width of the cross-influence interval is at most $1.15$ and smaller than that of Nadeau and Bengio; both coverages are reported.
\end{itemize}
For heavy-tailed data sets with the squared loss the registered expectation was that no method reaches $0.90$. This was so:
the largest pooled coverage is $0.70$, for the interval of Nadeau and Bengio on the logarithmic scale.

\begin{table}[t]
\centering
\footnotesize
\begin{tabular}{@{}cccccc@{\hspace{2em}}ccc@{}}
\toprule
 & & \multicolumn{4}{c}{Squared loss} & \multicolumn{3}{c}{Absolute loss} \\
\cmidrule(r{2em}){3-6}\cmidrule{7-9}
$K$, $p$ & $\delta$ & $\infl$ (s.e.) & law & \multicolumn{2}{c}{closed, cross} & $\infl$ (s.e.) & law & closed, cross \\
\midrule
$5$, $72$ & $0.199$ & $1.420$ $(0.028)$ & $1.415$ & \multicolumn{2}{c}{$0.999$, $1.004$} & $1.365$ $(0.026)$ & $1.363$ & $1.001$, $1.005$ \\
$5$, $152$ & $0.401$ & $1.869$ $(0.037)$ & $1.841$ & \multicolumn{2}{c}{$0.988$, $0.990$} & $1.783$ $(0.035)$ & $1.737$ & $0.976$, $0.980$ \\
$5$, $432$ & $0.600$ & $2.083$ $(0.042)$ & $2.154$ & \multicolumn{2}{c}{$1.048$, $1.037$} & $1.943$ $(0.039)$ & $2.011$ & $1.041$, $1.038$ \\
$10$, $82$ & $0.201$ & $1.475$ $(0.029)$ & $1.464$ & \multicolumn{2}{c}{$0.997$, $1.003$} & $1.435$ $(0.028)$ & $1.407$ & $0.982$, $0.987$ \\
$10$, $170$ & $0.399$ & $2.100$ $(0.043)$ & $2.071$ & \multicolumn{2}{c}{$0.994$, $0.999$} & $1.961$ $(0.040)$ & $1.939$ & $0.993$, $0.999$ \\
$10$, $486$ & $0.600$ & $2.911$ $(0.058)$ & $2.889$ & \multicolumn{2}{c}{$1.012$, $0.996$} & $2.652$ $(0.053)$ & $2.655$ & $1.010$, $1.005$ \\
\bottomrule
\end{tabular}
\caption{Synthetic check before the second study: ridge regression, Gaussian isotropic design, $n=400$, $\lambda=0.05$, $5000$
replications. ``Closed, cross'' is the mean estimated variance divided by the measured variance for the two estimators.}
\label{tab:app-phase0}
\end{table}

\paragraph{Deviations.} The study was to be stopped if two or more of the cells of the synthetic check in Table~\ref{tab:app-phase0} deviated by more than three standard
errors. The runs on real data began when five of the six combinations of $K$ and $p$ had passed, so that the rule could no longer be
triggered. The sixth passed as well. Nothing else that was registered was dropped or changed.
The analysis script was written while the runs were in progress and before any result was read. Afterwards only the display of the tables and figures was changed.
The lower bound of the cross-influence estimator was active in six cases of a resample and a loss.

One detail of the analysis departs from the wording of the registration. The naive coverage is exactly $0.92$ in nine settings with the squared loss and in six with the absolute loss. Through rounding in the
floating-point arithmetic, six and two of them were counted in $B$. Without them $B$ has $223$ and $193$ settings, and the cross-influence interval covers $0.710$ and $0.906$ there, instead of $0.716$ and $0.906$.
No verdict changes.

\paragraph{Further results.} The interval with the true standard deviation covers $0.953$ on $B$ for both losses. Without centring, which matters more here than in the first study, the naive, closed and cross-influence
intervals cover $0.641$, $0.673$ and $0.678$ on $B$ for the squared loss, against $0.678$, $0.709$ and $0.716$ after centring. For the absolute loss they cover $0.850$, $0.889$ and $0.890$, against $0.866$, $0.904$ and $0.906$.
The difference comes from news and buzz. With the squared loss the cross-influence interval covers $0.373$ there without centring and $0.464$ after it. On the logarithmic scale the cross-influence interval covers
$0.741$ (squared loss, all data sets), $0.907$ (squared loss, without the heavy-tailed sets) and $0.915$ (absolute loss) on $B$, against
$0.716$, $0.898$ and $0.906$ on the normal scale. In a subgroup that was not a criterion, the absolute loss on the six data sets that passed the screen, the
cross-influence interval covers $0.944$ on $B$ ($99$ settings). The six settings of raw ridge with the small penalty on wave have a skewness of
$\CV-\Errfold$ of up to $18$ and coverages from $0.06$ to $0.64$ for the squared loss, although their variance ratio $R$ is between $1.01$ and $1.16$. Without them, which is a
post hoc exclusion, the log-scale coverage in Q3 would be $0.936$ and $0.882$ over $127$ settings. A screen based on one linear fit to $2000$ rows does not
certify the tails for every learner.

For the data sets that passed the screen we also looked at settings outside the criteria where the naive coverage is below $0.92$. At leave-one-out the naive, closed and
cross-influence intervals cover $0.812$, $0.888$ and $0.900$ for the squared loss ($50$ settings) and $0.858$, $0.947$ and $0.948$ for the
absolute loss ($41$ settings). With a tuned penalty they cover $0.820$, $0.852$ and $0.858$ ($59$ settings), and $0.894$, $0.940$ and $0.939$ ($32$ settings).
Over all settings with a tuned penalty on these six data sets the median index is $0.02$. The geometric mean of $R$ for the closed form is $1.05$ for the squared and $1.02$ for the absolute loss, against $1.03$ and $1.00$ with a fixed penalty.

\subsection{Both Studies: Outcome of the Criteria, Coverage and Comparisons}
\label{app:exp-outcome}

Table~\ref{tab:app-criteria} gives every registered criterion with its numbers. Tables~\ref{tab:app-real-main} and~\ref{tab:app-real-datasets} give the results by method and by data set.

\begin{table}[t]
\centering
\footnotesize
\setlength{\tabcolsep}{4pt}
\begin{tabular}{@{}l>{\raggedright\arraybackslash}p{0.335\textwidth}>{\raggedright\arraybackslash}p{0.375\textwidth}l@{}}
\toprule
 & Registered requirement & Result & Verdict \\
\midrule
\multicolumn{4}{@{}l}{\emph{First study, squared loss, $K=5,10$ ($336$ settings, $207$ in $B$)}}\\
C1 & Coverage on $B$ in $[0.93,0.97]$ and, at level $0.90$, in $[0.88,0.92]$ & closed form $0.824$, $0.782$; multiplicative
$0.824$, $0.782$; cross-influence $0.831$, $0.790$ & \textbf{fail} (all) \\
C2 & Geometric mean of $R$ in $[0.90,1.10]$ and rms of $R-1$ at most $0.15$ & closed form $1.037$, $0.146$; multiplicative
$1.037$, $0.146$; cross-influence $1.005$, $0.100$ & pass (all) \\
C3 & Mean width on $B$ in $[0.90,1.10]$ & closed form $0.834$ & \textbf{fail} \\
C4 & Where naive $\ge0.93$: coverage in $[0.93,0.98]$ and $[0.88,0.93]$ & closed form $0.949$, $0.901$ & pass \\
C5 & On $B$: mean $\abs{\text{coverage}-0.95}$ not larger than that of the competitor, and narrower &
$0.127$ against $0.096$ (Nadeau--Bengio); $0.162$ against $0.146$ (nested) & \textbf{fail} (both) \\
C6 & rms of $\log R$ smaller for the closed form than for the multiplicative form & $0.13141$ against $0.13144$ & met, but vacuous \\
\addlinespace
\multicolumn{4}{@{}l}{\emph{First study, the same criteria at leave-one-out ($112$ settings, $72$ in $B$)}}\\
C1 & as above & $0.804$, $0.804$, $0.811$ at level $0.95$ & \textbf{fail} (all) \\
C2 & as above & rms $0.209$, $0.209$, $0.114$ & \textbf{fail}, \textbf{fail}, pass \\
C3, C4 & as above & width $0.825$; coverage $0.952$, $0.903$ & \textbf{fail}; pass \\
C5 & as above & no competitor was run at leave-one-out & not defined \\
C6 & as above & $0.19700$ against $0.19708$ & met, but vacuous \\
\addlinespace
\multicolumn{4}{@{}l}{\emph{Second study, $K=5,10$ ($384$ settings per loss; $229$ in $B$ for squared, $195$ for absolute loss)}}\\
Q1 & Squared loss: geometric mean of $R$ in $[0.93,1.07]$, rms of $R-1$ at most $0.15$ (closed form: $[0.90,1.10]$, $0.20$) &
cross-influence $1.020$, $0.430$; closed form $1.051$, $0.455$ & \textbf{fail} (both) \\
Q2 & Absolute loss: the same bounds & cross-influence $0.985$, $0.084$; closed form $0.993$, $0.098$ & pass (both) \\
Q3 & Squared loss, light tails, $B$, log scale: coverage at least $0.93$ and $0.875$ (descriptive, expected to miss) &
cross-influence $0.907$, $0.852$ & missed \\
Q4 & Absolute loss, $B$: coverage at least $0.93$ and $0.875$ & cross-influence $0.906$, $0.857$ & \textbf{fail} \\
Q5 & Where naive $\ge0.93$: coverage in $[0.935,0.97]$ & cross-influence $0.952$ (squared), $0.952$ (absolute) & pass (both) \\
Q6 & On $B$: width at most $1.15$ and below Nadeau--Bengio & $0.71$ against $1.13$ (squared); $0.92$ against $1.39$ (absolute)
& pass (both) \\
\bottomrule
\end{tabular}
\caption{Every registered criterion of the two studies, with the numbers. ``Closed form'' is~\eqref{eq:V-hat} (for the absolute loss,~\eqref{eq:inf-general}), ``cross-influence'' is
\eqref{eq:cross-est}, ``multiplicative'' is the naive variance times the ratio of Corollary~\ref{cor:ratio} with estimated
index and kurtosis. Pairs of coverages refer to nominal levels $0.95$ and $0.90$. Widths are relative to the interval with
the true standard deviation. C6 is vacuous because the two forms are almost the same formula. Q6 is a criterion on width
only: the narrower interval also covers less (Table~\ref{tab:app-real-main}).}
\label{tab:app-criteria}
\end{table}

\begin{figure}[t]
\centering
\includegraphics[width=\textwidth]{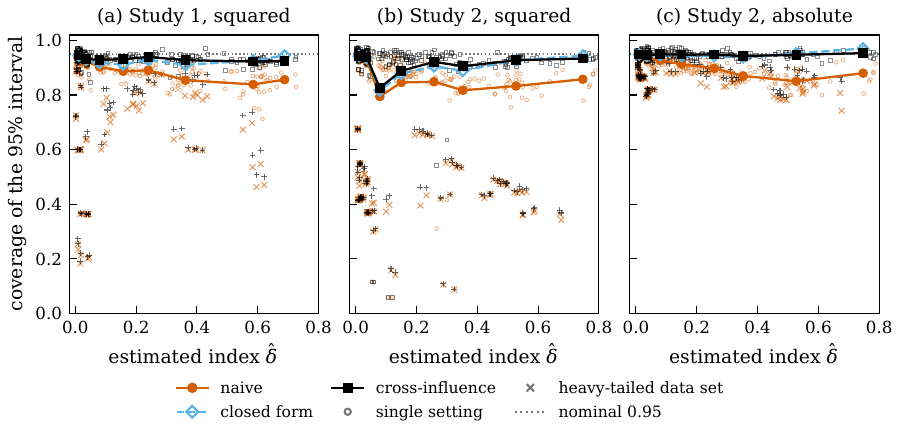}
\caption{Coverage of $\Errfold$ at nominal level $0.95$, after removing the mean offset, against the estimated index, for every setting with fixed
penalty and $K=5,10$: (a) first study, (b) and (c) second study with the squared and the absolute loss. Small orange circles are naive intervals and small black squares cross-influence intervals. On heavy-tailed
data sets they are drawn as orange crosses and black plus signs. These data sets were marked after seeing the results in the first study, and by the registered screen in the second. Lines are means over bins of $\deltahat$ for the
other data sets, with the closed form added in blue. The dotted line is the nominal level.}
\label{fig:real-coverage}
\end{figure}

\begin{table}[t]
\centering
\footnotesize
\begin{tabular}{@{}lccccc@{\hspace{2em}}ccccc@{}}
\toprule
 & \multicolumn{5}{c}{All primary settings} & \multicolumn{5}{c}{Set $B$} \\
\cmidrule(r{2em}){2-6}\cmidrule{7-11}
Method & $0.90$ & $0.95$ & width & $R$ & rms & $0.90$ & $0.95$ & width & $R$ & rms \\
\midrule
\multicolumn{11}{@{}l}{\emph{First study, squared loss ($336$ settings, $207$ in $B$)}}\\
Naive & $0.798$ & $0.848$ & $0.84$ & $1.174$ & $0.359$ & $0.740$ & $0.789$ & $0.75$ & $1.279$ & $0.453$ \\
Closed form & $0.826$ & $0.870$ & $0.89$ & $1.037$ & $0.146$ & $0.782$ & $0.824$ & $0.83$ & $1.063$ & $0.180$ \\
Cross-influence & $0.832$ & $0.875$ & $0.91$ & $1.005$ & $0.100$ & $0.790$ & $0.831$ & $0.85$ & $1.019$ & $0.118$ \\
Nadeau--Bengio & $0.889$ & $0.916$ & $1.54$ & $0.536$ & $0.477$ & $0.840$ & $0.872$ & $1.36$ & $0.600$ & $0.423$ \\
True s.d. & $0.912$ & $0.951$ & $1.00$ & & & $0.916$ & $0.951$ & $1.00$ & & \\
\addlinespace
\multicolumn{11}{@{}l}{\emph{Second study, squared loss ($384$ settings, $229$ in $B$)}}\\
Naive & $0.735$ & $0.784$ & $0.76$ & $1.179$ & $0.557$ & $0.628$ & $0.678$ & $0.62$ & $1.295$ & $0.718$ \\
Closed form & $0.760$ & $0.805$ & $0.81$ & $1.051$ & $0.455$ & $0.666$ & $0.709$ & $0.69$ & $1.096$ & $0.587$ \\
Cross-influence & $0.766$ & $0.809$ & $0.83$ & $1.020$ & $0.430$ & $0.674$ & $0.716$ & $0.71$ & $1.051$ & $0.553$ \\
Nadeau--Bengio & $0.833$ & $0.866$ & $1.40$ & $0.545$ & $0.504$ & $0.741$ & $0.785$ & $1.13$ & $0.616$ & $0.473$ \\
True s.d. & $0.915$ & $0.952$ & $1.00$ & & & $0.923$ & $0.953$ & $1.00$ & & \\
\addlinespace
\multicolumn{11}{@{}l}{\emph{Second study, squared loss, without news and buzz ($288$ settings, $133$ in $B$)}}\\
Naive & $0.838$ & $0.893$ & $0.88$ & $1.200$ & $0.382$ & $0.775$ & $0.838$ & $0.76$ & $1.438$ & $0.556$ \\
Closed form & $0.871$ & $0.920$ & $0.95$ & $1.033$ & $0.123$ & $0.838$ & $0.890$ & $0.89$ & $1.087$ & $0.164$ \\
Cross-influence & $0.878$ & $0.924$ & $0.96$ & $0.993$ & $0.085$ & $0.850$ & $0.898$ & $0.92$ & $1.013$ & $0.093$ \\
Nadeau--Bengio & $0.934$ & $0.962$ & $1.62$ & $0.542$ & $0.468$ & $0.895$ & $0.933$ & $1.39$ & $0.666$ & $0.358$ \\
\addlinespace
\multicolumn{11}{@{}l}{\emph{Second study, absolute loss ($384$ settings, $195$ in $B$)}}\\
Naive & $0.849$ & $0.904$ & $0.89$ & $1.146$ & $0.334$ & $0.808$ & $0.866$ & $0.81$ & $1.259$ & $0.457$ \\
Closed form & $0.878$ & $0.926$ & $0.96$ & $0.993$ & $0.098$ & $0.855$ & $0.904$ & $0.91$ & $1.001$ & $0.115$ \\
Cross-influence & $0.880$ & $0.928$ & $0.96$ & $0.985$ & $0.084$ & $0.857$ & $0.906$ & $0.92$ & $0.993$ & $0.092$ \\
Nadeau--Bengio & $0.935$ & $0.966$ & $1.57$ & $0.577$ & $0.439$ & $0.909$ & $0.948$ & $1.39$ & $0.663$ & $0.370$ \\
True s.d. & $0.909$ & $0.952$ & $1.00$ & & & $0.915$ & $0.953$ & $1.00$ & & \\
\bottomrule
\end{tabular}
\caption{The two registered studies, $K=5$ and $10$, fixed penalties, intervals on the normal scale. Columns: coverage at nominal levels $0.90$ and $0.95$; mean
half-width relative to the interval with the true standard deviation; geometric mean of $R$; root mean square of $R-1$.}
\label{tab:app-real-main}
\end{table}

\begin{table}[t]
\centering
\footnotesize
\begin{tabular}{@{}lccccccccc@{}}
\toprule
 & & & \multicolumn{3}{c}{Geometric mean of $R$} & \multicolumn{4}{c}{Coverage at nominal level $0.95$} \\
\cmidrule(lr){4-6}\cmidrule(l){7-10}
Data set & in $B$ & $\deltahat$ & naive & closed & cross & naive & closed & cross & N.--B. \\
\midrule
\multicolumn{10}{@{}l}{\emph{First study, squared loss}}\\
year & $25$ & $0.26$ & $1.21$ & $0.97$ & $1.00$ & $0.897$ & $0.931$ & $0.930$ & $0.967$ \\
supercond & $22$ & $0.18$ & $1.18$ & $1.00$ & $0.99$ & $0.912$ & $0.939$ & $0.940$ & $0.977$ \\
sarcos & $26$ & $0.17$ & $1.18$ & $1.07$ & $0.98$ & $0.908$ & $0.923$ & $0.935$ & $0.973$ \\
protein & $23$ & $0.09$ & $1.16$ & $1.08$ & $0.98$ & $0.908$ & $0.921$ & $0.931$ & $0.967$ \\
sgemm & $28$ & $0.17$ & $1.36$ & $1.04$ & $1.03$ & $0.898$ & $0.941$ & $0.942$ & $0.968$ \\
house16H & $48$ & $0.17$ & $1.10$ & $1.08$ & $1.06$ & $0.648$ & $0.656$ & $0.658$ & $0.700$ \\
diamonds & $35$ & $0.10$ & $1.05$ & $1.02$ & $0.99$ & $0.765$ & $0.780$ & $0.792$ & $0.861$ \\
\addlinespace
\multicolumn{10}{@{}l}{\emph{Second study, squared loss}}\\
fps & $19$ & $0.13$ & $1.11$ & $0.96$ & $0.93$ & $0.917$ & $0.937$ & $0.938$ & $0.978$ \\
video & $20$ & $0.13$ & $1.23$ & $1.06$ & $1.00$ & $0.908$ & $0.936$ & $0.942$ & $0.973$ \\
wave & $24$ & $0.26$ & $1.26$ & $1.04$ & $1.04$ & $0.810$ & $0.848$ & $0.853$ & $0.899$ \\
allstate & $22$ & $0.14$ & $1.27$ & $1.02$ & $1.02$ & $0.904$ & $0.942$ & $0.941$ & $0.974$ \\
taxi & $30$ & $0.10$ & $1.16$ & $1.09$ & $1.00$ & $0.904$ & $0.917$ & $0.925$ & $0.971$ \\
zurich & $18$ & $0.09$ & $1.18$ & $1.04$ & $0.98$ & $0.916$ & $0.939$ & $0.946$ & $0.977$ \\
news (heavy) & $48$ & $0.22$ & $1.17$ & $1.15$ & $1.16$ & $0.379$ & $0.383$ & $0.383$ & $0.495$ \\
buzz (heavy) & $48$ & $0.15$ & $1.07$ & $1.06$ & $1.05$ & $0.535$ & $0.536$ & $0.546$ & $0.663$ \\
\addlinespace
\multicolumn{10}{@{}l}{\emph{Second study, absolute loss}}\\
fps & $13$ & $0.13$ & $1.14$ & $0.96$ & $0.96$ & $0.927$ & $0.950$ & $0.950$ & $0.980$ \\
video & $18$ & $0.13$ & $1.16$ & $0.98$ & $0.97$ & $0.925$ & $0.950$ & $0.952$ & $0.980$ \\
wave & $20$ & $0.26$ & $1.28$ & $1.00$ & $1.03$ & $0.911$ & $0.948$ & $0.947$ & $0.981$ \\
allstate & $21$ & $0.14$ & $1.27$ & $1.02$ & $1.03$ & $0.908$ & $0.942$ & $0.941$ & $0.975$ \\
taxi & $16$ & $0.10$ & $1.13$ & $1.03$ & $1.00$ & $0.928$ & $0.942$ & $0.944$ & $0.980$ \\
zurich & $11$ & $0.09$ & $1.16$ & $1.01$ & $0.99$ & $0.929$ & $0.951$ & $0.953$ & $0.974$ \\
news (heavy) & $48$ & $0.22$ & $1.04$ & $0.94$ & $0.96$ & $0.848$ & $0.869$ & $0.867$ & $0.918$ \\
buzz (heavy) & $48$ & $0.15$ & $1.01$ & $1.00$ & $0.96$ & $0.856$ & $0.859$ & $0.867$ & $0.940$ \\
\bottomrule
\end{tabular}
\caption{Results by data set over all $48$ primary settings of each; ``in $B$'' is the number of settings where the naive interval covers less than $0.92$, and
$\deltahat$ is the mean estimated index. ``Heavy'' refers to the registered screen of the second study.}
\label{tab:app-real-datasets}
\end{table}

\paragraph{Coverage.} Figure~\ref{fig:real-coverage} shows coverage setting by setting. The failure is
concentrated in data sets with heavy-tailed residuals, and Table~\ref{tab:app-real-datasets} gives the numbers for each data set. Heavy tails do not
explain everything. In the first study, the $124$ settings of $B$ outside house16H and diamonds cover $0.917$ (closed
form) and $0.925$ (cross-influence), against $0.869$ for the naive interval. This split was made after seeing the results,
and it still misses the bar. The data set wave passed the tail screen, yet raw ridge with the small penalty has six
settings there with coverage between $0.06$ and $0.64$. Where the naive interval already covers at least $0.93$, the corrected ones
cover $0.95$ in both studies.

\paragraph{Why coverage fails (post hoc).} The diagnosis of Section~\ref{sec:exp-real} was made after the results of the first study. The numbers are those of the first study: the interval built with the true
standard deviation covers $0.951$, and the correlation between $\CV-\Errfold$ and the closed-form standard error is $0.88$ on
house16H and diamonds and $0.67$ on the other five data sets. An interval on the logarithmic scale does not repair the failure. On set $B$ of
the first study it raises the coverage of the cross-influence interval from $0.831$ to $0.837$. In the second study, where
the logarithmic scale was registered next to the normal one, the gain on $B$ is between one and three percentage points.

\paragraph{Comparison with wider intervals.} The interval of \citet{nadeau2003inference} covers better than ours and is
wider (Table~\ref{tab:app-real-main}). Nested cross-validation, centred at $\CV$, covers $0.826$ in its $36$ settings of $B$, against $0.788$
for the closed form and $0.797$ for the cross-influence interval there; the widths are $1.02$, $0.75$ and $0.78$. On
average none of the methods reaches the nominal level on $B$ in the first study. A user who needs coverage more than a short interval should
prefer the interval of Nadeau and Bengio on such data. Our corrections estimate the variance itself, which the wider
interval does not: its $R$ has geometric mean $0.54$ in the first study.

\paragraph{Limits of both studies.} Settings that share a data set also share resamples, and this dependence is not modelled. The number of settings
therefore overstates the evidence: there are $15$ data sets. The variance ratio of a single setting has a relative
standard error of about $0.07$. We did not try intervals that correct for skewness or that use a studentised bootstrap.

\subsection{Two Models}
\label{app:exp-two}

The extension in this section is derived and simulated. It is \emph{not} proved. The starting point is exact: the difference of two losses is again a
loss, so Proposition~\ref{prop:identity} applies to the difference of the two cross-validation errors, with the
difference of the two cross-influences in the cross term.

\paragraph{Formula.} For two ridge fits with penalties $\lambda_1,\lambda_2$ and
Gaussian data, a leading-order computation in the manner of Section~\ref{sec:ridge} gives the ratio
\begin{equation}
\label{eq:two-models}
\infl_{\mathrm{diff}}
=1+\frac{2\,(X_{11}+X_{22}-2X_{12})}{Q_{11}^2+Q_{22}^2-2Q_{12}^2},
\qquad
X_{ab}=\frac{(\sigma^2+B_{ab})^2\,\delta_{ab}}{(1-s\,\delta_{ab})^3},
\qquad
Q_{ab}=\frac{\sigma^2+B_{ab}}{1-\delta_{ab}} .
\end{equation}
Let $\mu_a$ be the solution of~\eqref{eq:fixed-point} at penalty $\lambda_a$, for $a\in\{1,2\}$. The
quantities in~\eqref{eq:two-models} are
\begin{align*}
\delta_{ab}&=\frac1m\tr\bigl[\Sigma^2(\Sigma+\mu_aI)^{-1}(\Sigma+\mu_bI)^{-1}\bigr],\\
B_{ab}&=\mu_a\mu_b\,\betastar^\T\Sigma(\Sigma+\mu_aI)^{-1}(\Sigma+\mu_bI)^{-1}\betastar .
\end{align*}
For $a=b$ these are the index and the bias energy of Section~\ref{sec:ridge}. The number $Q_{ab}$ is the limit of the covariance between the
residuals of the two models, fitted on the same training set, at a fresh point. The term $4X_{ab}$ is the limit of
$n(1-1/K)\,\E[\Dinf{j}g_a(z_i)\,\Dinf{i}g_b(z_j)]$, where $g_a$ is the centred loss of model $a$. Two facts give~\eqref{eq:two-models}. The cross-influence of a difference
of losses is the difference of the cross-influences, so the cross terms enter with signs $+$, $+$ and twice $-$. For Gaussian
residuals the variance of the paired difference is $2(Q_{11}^2+Q_{22}^2-2Q_{12}^2)$. For one model alone the expression reduces to
the Gaussian form of Corollary~\ref{cor:ratio}. The derivation keeps leading-order terms only and has no error bound. A nested or a disjoint set of
features is treated as an infinite penalty on the excluded features.

For two penalties that are close to each other the ratio is \emph{larger} than for
either model alone: for $p/n=0.5$ and $K=10$ it is $3.24$ $(0.13)$ in simulation for $\lambda=0.01$ against $\lambda=0.1$,
where the formula gives $3.50$ and each single model has a ratio below $2.6$. Pairing removes variance, but it does not
remove the understatement.

\begin{figure}[t]
\centering
\includegraphics[width=\textwidth]{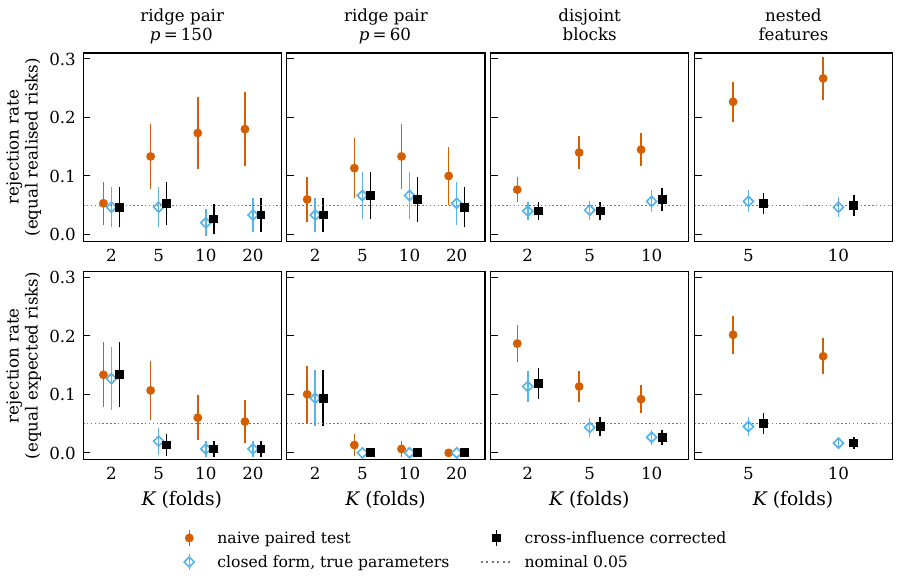}
\caption{Rejection rates of paired tests at nominal level $0.05$ for four families of model pairs ($n=300$): the naive
test (circles), the test corrected with~\eqref{eq:two-models} at the true parameters (diamonds), and the test corrected with the
cross-influence estimator (squares). Top: the null hypothesis of equal realised risks of the fold models. Bottom: equal expected
risks, for which the correction was not designed. The dotted line is the nominal level. Bars show $\pm2$ binomial standard errors ($150$ replications for the ridge
pairs, $600$ for the others).}
\label{fig:two-models}
\end{figure}

\paragraph{Rejection rates.} Figure~\ref{fig:two-models} shows the size of three paired tests at nominal level $0.05$. The null hypothesis in the top
row is that the fold models of the two learners have equal realised risks on average, which is the hypothesis that
matches $\Errfold$. The naive test rejects too often, and the cross-influence estimator brings the rate to between $2.7$ and $6.7$ percent in all $13$ cells. The Monte Carlo error is not
small: near $5$ percent the standard error is $1.8$ points for the ridge pairs and $0.9$ points for the other families, and at the largest rate, $6.7$ percent, it is $2.0$ points. The null hypothesis in the bottom row is that the \emph{expected} risks are equal. The corrected test is not valid for it. That
hypothesis involves the variance of the realised risk difference, which formula~\eqref{eq:two-models} does not contain.

\begin{table}[t]
\centering
\footnotesize
\setlength{\tabcolsep}{4.5pt}
\begin{tabular}{@{}lccccccccccc@{}}
\toprule
 & & \multicolumn{2}{c}{$\infl_{\mathrm{diff}}$} & \multicolumn{4}{c}{Equal realised risks} & \multicolumn{4}{c}{Equal expected risks} \\
\cmidrule(lr){3-4}\cmidrule(lr){5-8}\cmidrule(l){9-12}
Pair & $K$ & sim. & \eqref{eq:two-models} & naive & closed & cross & N.--B. & naive & closed & cross & N.--B. \\
\midrule
ridge, $p=150$ & $2$ & $1.08$ & $1.06$ & $0.053$ & $0.047$ & $0.047$ & $0.020$ & $0.133$ & $0.127$ & $0.133$ & $0.033$ \\
 & $5$ & $1.75$ & $1.78$ & $0.133$ & $0.047$ & $0.053$ & $0.020$ & $0.107$ & $0.020$ & $0.013$ & $0.013$ \\
 & $10$ & $2.00$ & $2.16$ & $0.173$ & $0.020$ & $0.027$ & $0.047$ & $0.060$ & $0.007$ & $0.007$ & $0.000$ \\
 & $20$ & $2.08$ & $2.34$ & $0.180$ & $0.033$ & $0.033$ & $0.033$ & $0.053$ & $0.007$ & $0.007$ & $0.000$ \\
\addlinespace
ridge, $p=60$ & $2$ & $1.15$ & $1.22$ & $0.060$ & $0.033$ & $0.033$ & $0.020$ & $0.100$ & $0.093$ & $0.093$ & $0.027$ \\
 & $5$ & $1.58$ & $1.51$ & $0.113$ & $0.067$ & $0.067$ & $0.013$ & $0.013$ & $0.000$ & $0.000$ & $0.007$ \\
 & $10$ & $1.78$ & $1.54$ & $0.133$ & $0.067$ & $0.060$ & $0.013$ & $0.007$ & $0.000$ & $0.000$ & $0.000$ \\
 & $20$ & $1.64$ & $1.54$ & $0.100$ & $0.053$ & $0.047$ & $0.020$ & $0.000$ & $0.000$ & $0.000$ & $0.000$ \\
\addlinespace
disjoint blocks & $2$ & $1.19$ & $1.34$ & $0.077$ & $0.040$ & $0.040$ & $0.028$ & $0.187$ & $0.113$ & $0.118$ & $0.033$ \\
 & $5$ & $1.75$ & $1.78$ & $0.140$ & $0.042$ & $0.040$ & $0.033$ & $0.113$ & $0.043$ & $0.045$ & $0.032$ \\
 & $10$ & $1.88$ & $1.81$ & $0.145$ & $0.057$ & $0.060$ & $0.040$ & $0.092$ & $0.027$ & $0.027$ & $0.020$ \\
\addlinespace
nested features & $5$ & $2.49$ & $2.42$ & $0.227$ & $0.057$ & $0.053$ & $0.052$ & $0.202$ & $0.045$ & $0.050$ & $0.058$ \\
 & $10$ & $3.18$ & $3.18$ & $0.267$ & $0.047$ & $0.050$ & $0.090$ & $0.165$ & $0.017$ & $0.017$ & $0.060$ \\
\bottomrule
\end{tabular}
\caption{Paired tests at nominal level $0.05$, $n=300$: variance ratio of the difference and rejection rates. ``Closed'' uses~\eqref{eq:two-models}
at the true parameters, ``cross'' the cross-influence estimator, ``N.--B.'' the test of Nadeau and Bengio. The ridge pairs have $150$ replications, the
others $600$.}
\label{tab:app-two}
\end{table}

\paragraph{Simulations.} All use a Gaussian isotropic design, $\sigma=1$, $\betastar^\T\Sigma\betastar=3$ for the ridge pairs, and exact risks. In a ridge
pair one penalty is $0.03$ and the other is chosen so that the limit risks of the two fold models are equal; the simulated mean risk difference is within
$0.02$ of zero. The disjoint blocks are the two halves of $150$ features with equal signal. In the nested pair the first $75$ features carry the signal
and the larger model adds $75$ noise features; the two risks differ, so the null hypothesis is imposed by centring. ``Equal realised
risks'' means that the difference is centred at its realised value, ``equal expected risks'' that it is centred at the mean over replications.
Table~\ref{tab:app-two} gives all $13$ cells. The formula is between $14$ percent below and $13$ percent above the simulated ratio, whose standard error is $6$ to $12$
percent. In $14$ further settings with $1200$ replications the formula was above the simulation in $10$, by up to about $8$ percent. We ran no larger sample
size, so we cannot say whether this small excess vanishes.

\subsection{Reproducibility}
\label{app:exp-repro}

The code consists of the scripts of all simulations and studies with their random seeds, the result tables by setting, the stored inputs of the figures and the scripts that draw them, the two registration files with their hashes, and a program that downloads the data of the
registered studies. The files with the results of single replications are not included for the larger studies, because of their size. The data sets are not included either. The file \texttt{README.md} lists what is left out, with the sizes and the scripts that regenerate it.
\ifarxiv The code is available at \url{https://github.com/EmmanuelPintelas/cv-variance}.
\else All of this is available at \url{https://github.com/EmmanuelPintelas/cv-variance}. Because of the size limit for submissions, the folder \texttt{code\_light} of the submission archive holds a light version: the scripts, the \texttt{README.md}, the two registration files with their hashes, and the logs and result files of at most $100$ kB each, except the binary \texttt{.npz} files.
\fi

The data sets are public. Those of the registered studies can be downloaded from OpenML by the identifiers in Table~\ref{tab:app-data}.

\vskip 0.2in
\bibliography{refs}

\end{document}